%% file: main.tex
\RequirePackage{fix-cm}
\documentclass[12pt,a4paper,oneside]{report}

\PassOptionsToPackage{dvipsnames,table}{xcolor}
\input{preamble}
\usepackage{pdfpages}
\hypersetup{pdfauthor={Théo Uscidda},pdftitle={Advances in Neural Optimal Transport}}

\hypersetup{pageanchor=false}
\begin{document}
\setstretch{1.15}

\includepdf[pages=1,fitpaper=true,pagecommand={\thispagestyle{empty}}]{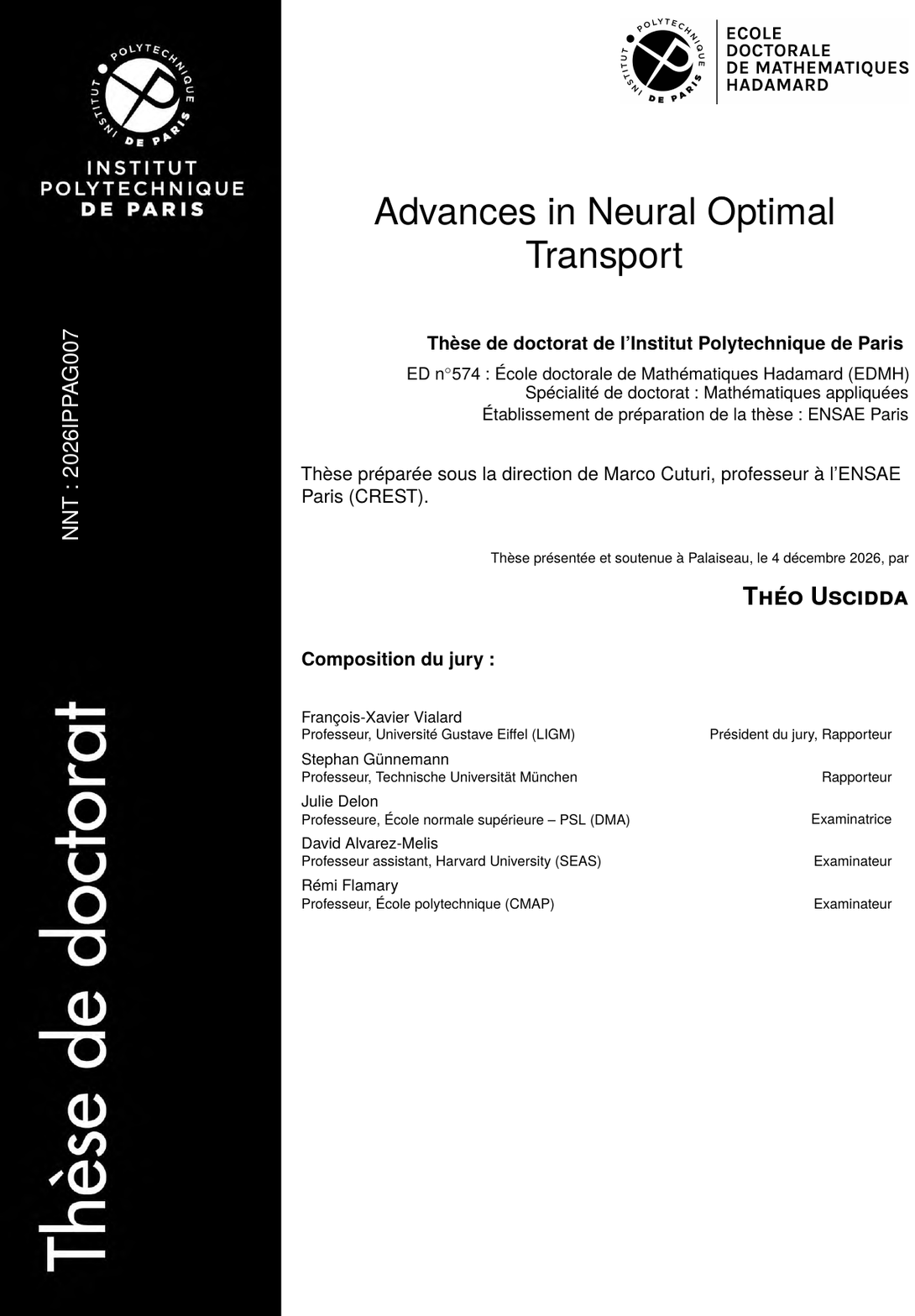}

\thispagestyle{empty}
\vspace*{0.3\textheight}
\begin{flushright}
{\fontfamily{ppl}\selectfont\fontsize{16}{20}\selectfont\itshape\color{MidnightBlue} \`A ma grand-m\`ere\par}
\end{flushright}
\vfill
\clearpage

\pagenumbering{roman}
\hypersetup{pageanchor=true}

\chapter*{Abstract}
\markboth{Abstract}{}
\addcontentsline{toc}{chapter}{Abstract}

\begin{abstractframe}
Optimal Transport (OT) provides a mathematically principled framework for comparing, aligning, and transforming probability distributions.
By formalizing the task of moving mass from a source distribution to a target at minimal cost, OT offers both a metric on distributions and---crucially---\emph{solutions} in the form of transport maps and couplings that can serve as models for domain translation, trajectory inference, and generation.
Despite its conceptual appeal, deploying OT in modern machine-learning pipelines remains challenging: exact solvers are costly in high dimensions, classical structural results (e.g., Brenier's theorem) impose restrictive assumptions, and real-world data frequently violate idealized conditions such as exact mass preservation or the availability of a meaningful cross-domain cost.
This thesis investigates how to \emph{learn} OT solutions---both deterministic maps and stochastic plans---using neural networks, with the overarching goal of making OT scalable, flexible, and applicable to contemporary problems in single-cell biology, generative modeling, and representation learning. It makes four main contributions, developed in a progressive sequence.

First, we introduce the \emph{Monge gap}, a regularizer defined for any ground cost that measures how far a candidate map deviates from OT optimality conditions.
By combining the Monge gap with a distributional fitting loss, we obtain a simple learning principle that allows \emph{any} neural architecture to represent an OT map, without requiring convex-potential parameterizations or specific cost structures.
This yields a scalable method that performs strongly on benchmarks including large-scale single-cell perturbation prediction.

Second, we extend neural Monge-map learning to \emph{unbalanced} settings, where source and target measures may differ in total mass.
The key theoretical insight is that unbalanced OT can be reformulated as a classical Monge problem between optimally reweighted measures.
This yields an algorithm that jointly learns reweighting functions and a transport map, producing robust transports under outliers and class imbalance, with applications to biology and image translation.

Third, we move from deterministic maps to \emph{stochastic} transport by learning the conditional distributions of OT couplings via conditional flow matching.
We connect this learning problem to entropically regularized OT and extend it to Gromov--Wasserstein objectives, enabling transport between incomparable spaces by aligning intrinsic geometry.
The resulting method, GENOT, provides (to our knowledge) the first neural estimator of Gromov--Wasserstein couplings, with applications to cross-modality single-cell alignment and drug-response prediction.

Fourth, we show that OT-inspired geometry preservation can be used not only as an alignment tool, but as a \emph{learning objective}.
We introduce the Gromov--Monge gap, a regularizer that encourages geometry-preserving mappings between distributions, and demonstrate that it enables unsupervised disentanglement of latent factors without reconstruction losses.
This suggests that geometry preservation alone can drive structured representation learning, bridging OT theory and modern representation-learning practice.

Across these contributions, the thesis demonstrates that encoding OT structure in the \emph{training objective} rather than the network architecture---through gap-based regularizers, learned reweightings, and geometry-driven objectives---yields neural OT methods that are both principled and practical.
\end{abstractframe}

\begin{otherlanguage}{french}
\chapter*{R\'esum\'e}
\markboth{R\'esum\'e}{}
\addcontentsline{toc}{chapter}{R\'esum\'e}

\begin{abstractframe}
Cette th\`ese d\'eveloppe des m\'ethodes \`a base de r\'eseaux de neurones pour apprendre des solutions de Transport Optimal (TO) --- applications et plans de transport --- qui soient scalables, flexibles et applicables \`a des probl\`emes contemporains en biologie computationnelle, mod\'elisation g\'en\'erative et apprentissage de repr\'esentations. Le TO fournit un cadre math\'ematique rigoureux pour comparer et transformer des distributions de probabilit\'e en formalisant la t\^ache de d\'eplacer de la masse d'une source vers une cible \`a co\^ut minimal. Malgr\'e son attrait th\'eorique, les solveurs classiques sont prohibitifs en grande dimension et les r\'esultats structurels comme le th\'eor\`eme de Brenier imposent des hypoth\`eses limitant leur d\'eploiement pratique. Cette th\`ese r\'epond \`a ces d\'efis par quatre contributions, d\'evelopp\'ees de mani\`ere progressive.

Premi\`erement, nous introduisons le \emph{Monge gap}, un r\'egulariseur d\'efini pour tout co\^ut mesurant l'\'ecart d'une application candidate aux conditions d'optimalit\'e du TO. En le combinant avec une perte d'ajustement distributionnel, nous obtenons un principe d'apprentissage permettant \`a toute architecture neuronale de repr\'esenter une application de transport optimale, sans recourir \`a des param\'etrisations de potentiels convexes. Cela \'etend le TO neuronal \`a des co\^uts arbitraires au-del\`a du co\^ut euclidien quadratique. Nous d\'emontrons la non-n\'egativit\'e, la caract\'erisation de l'optimalit\'e et la convexit\'e du Monge gap, avec d'excellentes performances sur des benchmarks synth\'etiques, l'estimation de Wasserstein-2 en grande dimension et la pr\'ediction de perturbations cellulaires.

Deuxi\`emement, nous \'etendons cet apprentissage au cadre d\'es\'equilibr\'e, o\`u source et cible peuvent diff\'erer en masse totale. Nous prouvons que le TO d\'es\'equilibr\'e se reformule comme un TO classique entre mesures optimalement repond\'er\'ees, les fonctions de repond\'eration \'etant d\'eriv\'ees des potentiels duaux. L'algorithme r\'esultant apprend conjointement repond\'erations et application de transport, traitant outliers, d\'es\'equilibres de classes et changements de populations. Les repond\'erations apprises sont interpr\'etables, r\'ev\'elant quelles r\'egions des donn\'ees participent au transport. Applications~: inf\'erence de trajectoires sur des donn\'ees de RNA-seq, mod\'elisation de perturbations, et traduction d'images non appari\'ees.

Troisi\`emement, nous passons des applications d\'eterministes au transport stochastique avec GENOT, un cadre apprenant les distributions conditionnelles de couplages de TO via le flow matching. GENOT couvre le TO entropique, Gromov--Wasserstein et les objectifs fusionn\'es, fournissant le premier estimateur neuronal de couplages de Gromov--Wasserstein. Cela permet le transport stochastique entre espaces incomparables en alignant leur g\'eom\'etrie intrins\`eque, avec des applications \`a l'alignement cellulaire cross-modal et \`a la pr\'ediction de r\'eponses m\'edicamenteuses.

Quatri\`emement, nous introduisons le \emph{Gromov--Monge gap}, un r\'egulariseur promouvant les applications pr\'eservant la g\'eom\'etrie en comparant la distorsion d'une application \`a la distorsion optimale atteignable. Contrairement aux p\'enalit\'es na\"ives, il corrige la distorsion in\'evitable lors de projections entre espaces de dimensions diff\'erentes. Nous prouvons sa convexit\'e faible et montrons que son int\'egration dans l'entra\^inement d'autoencodeurs variationnels am\'eliore le d\'em\^elage non supervis\'e, d\'emontrant que la pr\'eservation g\'eom\'etrique inspir\'ee du TO peut guider l'apprentissage de repr\'esentations structur\'ees.

L'ensemble de ces travaux montre qu'encoder la structure du TO dans l'\emph{objectif d'entra\^inement} plut\^ot que dans l'architecture du r\'eseau --- via des r\'egulariseurs de type gap, des repond\'erations apprises et des objectifs g\'eom\'etriques --- produit des m\'ethodes de TO neuronal fond\'ees th\'eoriquement et efficaces en pratique. Toutes les m\'ethodes sont impl\'ement\'ees en logiciel libre et valid\'ees sur des applications en biologie cellulaire, traduction d'images et apprentissage de repr\'esentations.
\end{abstractframe}
\end{otherlanguage}

\tableofcontents

\include{chapters/01_introduction}


\chapter*{Notation}
\markboth{Notation}{}
\fancyhead[L]{\small\scshape Notation}
\addcontentsline{toc}{chapter}{Notation}
\label{chap:notation}

The following table summarizes the main notation used throughout the thesis.
Chapter-specific notation is introduced where needed.

\vspace{0.5cm}

\newcommand{\notationgroup}[1]{%
  \rowcolor{MidnightBlue!12}%
  \multicolumn{2}{@{} l @{}}{\bfseries\color{MidnightBlue}\rule{0pt}{12pt}#1}%
  \\[2pt]%
}

\rowcolors{2}{MidnightBlue!3}{white}

\begin{longtable}{@{} p{3.8cm} >{\raggedright\arraybackslash}p{10cm} @{}}
\toprule
\rowcolor{white}%
\bfseries\color{MidnightBlue} Symbol & \bfseries\color{MidnightBlue} Description \\
\midrule
\endfirsthead
\toprule
\rowcolor{white}%
\bfseries\color{MidnightBlue} Symbol & \bfseries\color{MidnightBlue} Description \\
\midrule
\endhead
\bottomrule
\endfoot

\notationgroup{Sets and spaces}
$\R$, $\Rd$ & Real numbers; $d$-dimensional Euclidean space \\
$\mathcal{X}$, $\mathcal{Y}$, $\mathcal{Z}$ & Polish spaces (typically compact subsets of $\Rd$) \\
$\mathcal{P}(\mathcal{X})$ & Set of Borel probability measures on $\mathcal{X}$ \\
$\mathcal{M}^+(\mathcal{X})$ & Set of finite nonneg.\ measures on $\mathcal{X}$ \\
$\Pi(\mu,\nu)$ & Set of couplings on $\mathcal{X}\times\mathcal{Y}$ with marginals $\mu$, $\nu$ \\[4pt]

\notationgroup{Measures and maps}
$\mu$, $\nu$ & Source and target probability measures \\
$\rho$ & Reference measure (used in gap regularizers) \\
$\pi$ & Coupling (transport plan) in $\mathcal{M}^+(\mathcal{X}\times\mathcal{Y})$ \\
$\pi_1$, $\pi_2$ & First and second marginals of $\pi$ \\
$|\mu|$ & Total mass: $|\mu| = \int_{\mathcal{X}} \diff\mu$ \\
$T\sharp\mu$ & Push-forward of $\mu$ by map $T$: $(T\sharp\mu)(B) = \mu(T^{-1}(B))$ \\
$T_\theta$, $v_{t,\theta}$ & Neural transport map; neural vector field (parameterized by $\theta$) \\[4pt]

\notationgroup{Costs and objectives}
$c(x,y)$ & Ground (cross-domain) cost function \\
$c_\mathcal{X}$, $c_\mathcal{Y}$ & Intra-domain cost functions (used in Gromov--Wasserstein) \\
$\varepsilon$ & Entropic regularization strength \\
$\lambda$, $\lambda_1$, $\lambda_2$ & Unbalanced penalty parameters \\
$\D_\phi(\alpha \mid \beta)$ & $\phi$-divergence between measures $\alpha$ and $\beta$ \\
$\phi$, $\phi^\star$ & Entropy function and its convex conjugate (unbalanced OT) \\
$\tau$, $\tau_1$, $\tau_2$ & Reparameterized unbalanced parameters: $\tau_i = \lambda_i/(\lambda_i + \varepsilon)$ \\
$\mathrm{KL}(\cdot\mid\cdot)$ & Kullback--Leibler divergence \\
$\mathrm{KL}^\otimes(\alpha \mid \beta)$ & Tensorized KL: $\mathrm{KL}(\alpha\otimes\alpha \mid \beta\otimes\beta)$ (unbalanced GW) \\
$H(\mathbf{P})$ & Discrete entropy: $H(\mathbf{P}) = -\sum_{ij} \mathbf{P}_{ij}\log\mathbf{P}_{ij}$ \\
$\mathbf{C}$, $\mathbf{P}$ & Cost matrix and transport matrix (discrete setting) \\
$\mathbf{K}$ & Gibbs kernel: $\mathbf{K} = e^{-\mathbf{C}/\varepsilon}$ \\
$\mathbf{u}$, $\mathbf{v}$ & Sinkhorn scaling vectors \\[4pt]

\notationgroup{OT quantities}
$W_c(\mu,\nu)$ & Optimal transport cost between $\mu$ and $\nu$ w.r.t.\ cost $c$ \\
$W_{c,\varepsilon}(\mu,\nu)$ & Entropic OT cost with regularization $\varepsilon$ \\
$W_p(\mu,\nu)$ & $p$-Wasserstein distance \\
$UW_{\lambda}(\mu,\nu)$ & Unbalanced OT cost with $\lambda = (\lambda_1, \lambda_2)$ marginal penalties \\
$GW_{c_\mathcal{X},c_\mathcal{Y}}(\mu,\nu)$ & Gromov--Wasserstein cost w.r.t.\ intra-domain costs $c_\mathcal{X},c_\mathcal{Y}$ \\
$GW_{c_\mathcal{X},c_\mathcal{Y},\varepsilon}(\mu,\nu)$ & Entropic Gromov--Wasserstein cost with regularization $\varepsilon$ \\
$GW_p(\mu,\nu)$ & $p$-Gromov--Wasserstein distance \\
$FGW_{c_\mathcal{X},c_\mathcal{Y}}^\alpha(\mu,\nu)$ & Fused Gromov--Wasserstein cost with trade-off $\alpha\in[0,1]$ \\
$UGW_{c_\mathcal{X},c_\mathcal{Y},\lambda}(\mu,\nu)$ & Unbalanced Gromov--Wasserstein cost with $\lambda$ marginal penalties \\
$S_{c,\varepsilon}(\mu,\nu)$ & Sinkhorn divergence (debiased entropic OT) \\
$\varphi$, $\varphi^c$ & Kantorovich potential and its $c$-transform \\[4pt]

\notationgroup{Thesis-specific quantities}
$\mathcal{M}_\rho^c(T)$ & Monge gap of map $T$ w.r.t.\ cost $c$ and reference $\rho$ \\
$\mathcal{D}_\rho^{c_\mathcal{X},c_\mathcal{Y}}(T)$ & Distortion of map $T$ w.r.t.\ reference $\rho$ (pairwise cost mismatch) \\
$\mathcal{GM}_\rho^{c_\mathcal{X},c_\mathcal{Y}}(T)$ & Gromov--Monge gap of map $T$ \\
$[x,y]_t$ & Linear interpolant: $[x,y]_t = (1-t)\,x + t\,y$ \\
$\eta(x)$, $\xi(y)$ & Learned reweighting functions (unbalanced OT) \\[4pt]

\notationgroup{General notation}
$\Id$ & Identity map \\
$\jac$ & Jacobian \\
$\diff$ & Differential / integration measure \\
$\argmin$, $\argmax$ & Argument of the minimum / maximum \\
$\langle \cdot, \cdot \rangle$ & Inner product or Frobenius inner product \\
$\|\cdot\|$ & Euclidean norm (unless otherwise specified) \\
$\mathbf{1}$ & Vector of ones \\
$\theta$, $\phi$ & Neural network parameters \\
\end{longtable}

\rowcolors{1}{}{}

\clearpage
\fancyhead[L]{\small\scshape\nouppercase{\leftmark}}
\pagenumbering{arabic}

\include{chapters/02_ot_background}

\part{Neural Monge and Kantorovich Optimal Transport}
\label{part:neural-monge-maps}

\include{chapters/03_monge_gap}

\include{chapters/04_unbalanced_monge}

\part{Neural Gromov-Monge and Gromov-Wasserstein Optimal Transport}
\label{part:neural-couplings}

\include{chapters/05_genot}
\include{chapters/06_gromov_monge_gap}

\include{chapters/08_conclusion}


\bibliographystyle{plainnat}
\bibliography{references}

\appendix
\include{appendices/A_monge_gap}

\include{appendices/B_unbalanced_monge}

\include{appendices/C_genot}

\include{appendices/D_gromov_monge_gap}

\end{document}

%% file: preamble.tex
\usepackage[utf8]{inputenc}
\usepackage[T1]{fontenc}
\usepackage[numbers,sort]{natbib}
\usepackage[main=english,french]{babel}
\usepackage{XCharter}

\usepackage{microtype}
\usepackage{setspace}
\usepackage{geometry}
\usepackage{fancyhdr}
\renewcommand{\headrulewidth}{0.4pt}
\renewcommand{\headrule}{\hbox to\headwidth{\color{MidnightBlue!40}\leaders\hrule height \headrulewidth\hfill}}
\fancypagestyle{plain}{%
  \fancyhf{}%
  \fancyfoot[C]{\small\thepage}%
  \renewcommand{\headrulewidth}{0pt}%
}

\usepackage{titlesec}

\titleformat{\chapter}[display]
  {\normalfont\bfseries}
  {\raggedleft
   {\color{MidnightBlue!12}\fontsize{80}{80}\selectfont\thechapter}%
   \hspace{14pt}%
   {\color{MidnightBlue}\rule[-4pt]{1.6pt}{60pt}}%
   \hspace{14pt}%
   {\color{MidnightBlue}\large\scshape\chaptertitlename}%
  }
  {20pt}
  {\color{MidnightBlue!40}\titlerule[0.8pt]\vspace{8pt}\LARGE\raggedright\hyphenpenalty=10000}

\titleformat{name=\chapter,numberless}[display]
  {\normalfont\bfseries}
  {}
  {0pt}
  {\color{MidnightBlue!40}\titlerule[0.8pt]\vspace{8pt}\LARGE\raggedright\hyphenpenalty=10000}

\titlespacing*{\chapter}{0pt}{-10pt}{36pt}

\titleformat{\section}
  {\normalfont\Large\bfseries}
  {\color{MidnightBlue}\thesection}{1em}{}

\titleformat{\subsection}
  {\normalfont\large\bfseries}
  {\color{MidnightBlue}\thesubsection}{1em}{}

\titleformat{\subsubsection}
  {\normalfont\normalsize\bfseries}
  {\color{MidnightBlue}\thesubsubsection}{1em}{}

\titleformat{\part}[display]
  {\thispagestyle{empty}\centering\normalfont}
  {\vspace*{4cm}%
   {\color{MidnightBlue!15}\fontsize{120}{120}\selectfont\bfseries\thepart}%
   \\[12pt]%
   {\color{MidnightBlue}\large\scshape\partname}%
  }
  {20pt}
  {\color{MidnightBlue!40}\rule{0.4\textwidth}{0.8pt}\\[14pt]\huge\bfseries\color{black}}

\titlespacing*{\part}{0pt}{0pt}{60pt}

\usepackage{amsmath,amssymb,mathtools,amsfonts}
\usepackage{bm}
\usepackage{bbm}
\usepackage{amsthm}
 
\usepackage[xcharter,bigdelims,vvarbb]{newtxmath}

\usepackage{graphicx}
\usepackage{tikz}
\usetikzlibrary{positioning, arrows.meta, calc, fit, backgrounds, shapes.geometric}
\usepackage{subcaption}
\usepackage{booktabs}
\usepackage{longtable}
\usepackage{multirow}
\usepackage{array}
\usepackage{siunitx}
\usepackage{adjustbox}
\usepackage{float}

\usepackage[
  font=small,
  labelfont={bf,color=MidnightBlue},
  labelsep=endash,
  format=plain,
  justification=justified,
  position=below,
]{caption}
\DeclareCaptionFormat{thesis}{%
  {\color{MidnightBlue!25}\rule{\linewidth}{0.3pt}}\par\vspace{3pt}%
  #1#2#3%
}
\input{fonts/visual-times/setup}

\usepackage{listings}
\lstnewenvironment{python}{\lstset{language=Python}}{}

\usepackage{algorithm}
\usepackage{algpseudocode}
\providecommand{\SetAlgoLined}{}

\providecommand{\REQUIRE}{\State\textbf{Require:} }

\providecommand{\STATE}{\State }
\providecommand{\FOR}[1]{\For{#1}}
\providecommand{\ENDFOR}{\EndFor}
\providecommand{\WHILE}[1]{\While{#1}}
\providecommand{\ENDWHILE}{\EndWhile}

\providecommand{\RETURN}[1]{\State\Return #1}

\usepackage[dvipsnames,table]{xcolor}
\definecolor{Teal}{RGB}{0,128,128}
\usepackage{xurl}
\usepackage[hypertexnames=false,colorlinks=true,linkcolor=MidnightBlue,citecolor=MidnightBlue,urlcolor=MidnightBlue,backref=page]{hyperref}
\makeatletter
\let\thesis@EveryPageAnchor\Hy@EveryPageAnchor
\renewcommand*{\Hy@EveryPageAnchor}{%
  \begingroup\Hy@hypertexnamestrue
  \thesis@EveryPageAnchor
  \endgroup
}
\makeatother
\renewcommand*{\backref}[1]{}
\renewcommand*{\backrefalt}[4]{%
  \ifcase #1 %
  \or {\small\color{MidnightBlue!50}(cited on p.\,#2)}%
  \else {\small\color{MidnightBlue!50}(cited on pp.\,#2)}%
  \fi
}
\usepackage[capitalize,noabbrev]{cleveref}

\usepackage{titletoc}
\titlecontents{part}[0pt]
  {\addvspace{18pt}\large\bfseries\color{MidnightBlue}}
  {\partname\ \thecontentslabel\quad}
  {}
  {}
  [\addvspace{4pt}]
\titlecontents{chapter}[0pt]
  {\addvspace{8pt}\bfseries}
  {\color{MidnightBlue}\chaptername\ \thecontentslabel\quad}
  {\color{MidnightBlue}}
  {\titlerule*[6pt]{.}\contentspage}
  [\addvspace{2pt}]
\titlecontents{section}[24pt]
  {\addvspace{2pt}}
  {\thecontentslabel\quad}
  {}
  {\titlerule*[6pt]{.}\contentspage}
\titlecontents{subsection}[48pt]
  {}
  {\thecontentslabel\quad}
  {}
  {\titlerule*[6pt]{.}\contentspage}

\usepackage[most]{tcolorbox}

\tcbset{lines before break=4}
\usepackage{needspace}
\AddToHook{cmd/paragraph/before}{\Needspace{4\baselineskip}}
\apptocmd{\thebibliography}{\clubpenalty=10000\widowpenalty=10000}{}{\PackageError{thesis}{Bibliography pagination patch failed}{}}

\usepackage{import}

\usepackage{paralist}
\usepackage{enumitem}
\usepackage{marginnote}

\usepackage{lettrine}
\setlist[itemize]{noitemsep, topsep=2pt}
\setlist[enumerate]{noitemsep, topsep=2pt}

\usepackage{thmtools, thm-restate}

\usepackage[toc,page]{appendix}

\theoremstyle{plain}
\newtheorem{theorem}{Theorem}[chapter]
\newtheorem{proposition}[theorem]{Proposition}
\newtheorem{lemma}[theorem]{Lemma}
\newtheorem{corollary}[theorem]{Corollary}

\theoremstyle{definition}
\newtheorem{definition}[theorem]{Definition}

\theoremstyle{remark}
\newtheorem{remark}[theorem]{Remark}

\tcolorboxenvironment{theorem}{
  enhanced, unbreakable,
  colback=MidnightBlue!5, colframe=MidnightBlue!40,
  boxrule=0pt, leftrule=2pt, rightrule=0pt, toprule=0pt, bottomrule=0pt,
  rounded corners, left=8pt, right=8pt, top=6pt, bottom=6pt,
}
\tcolorboxenvironment{proposition}{
  enhanced, unbreakable,
  colback=MidnightBlue!5, colframe=MidnightBlue!40,
  boxrule=0pt, leftrule=2pt, rightrule=0pt, toprule=0pt, bottomrule=0pt,
  rounded corners, left=8pt, right=8pt, top=6pt, bottom=6pt,
}
\tcolorboxenvironment{lemma}{
  enhanced, unbreakable,
  colback=MidnightBlue!5, colframe=MidnightBlue!40,
  boxrule=0pt, leftrule=2pt, rightrule=0pt, toprule=0pt, bottomrule=0pt,
  rounded corners, left=8pt, right=8pt, top=6pt, bottom=6pt,
}
\tcolorboxenvironment{corollary}{
  enhanced, unbreakable,
  colback=MidnightBlue!5, colframe=MidnightBlue!40,
  boxrule=0pt, leftrule=2pt, rightrule=0pt, toprule=0pt, bottomrule=0pt,
  rounded corners, left=8pt, right=8pt, top=6pt, bottom=6pt,
}

\tcolorboxenvironment{definition}{
  enhanced, unbreakable,
  colback=BurntOrange!6, colframe=BurntOrange!40,
  boxrule=0pt, leftrule=2pt, rightrule=0pt, toprule=0pt, bottomrule=0pt,
  rounded corners, left=8pt, right=8pt, top=6pt, bottom=6pt,
}
\tcolorboxenvironment{assumption}{
  enhanced, unbreakable,
  colback=BurntOrange!6, colframe=BurntOrange!40,
  boxrule=0pt, leftrule=2pt, rightrule=0pt, toprule=0pt, bottomrule=0pt,
  rounded corners, left=8pt, right=8pt, top=6pt, bottom=6pt,
}

\tcolorboxenvironment{remark}{
  enhanced, unbreakable,
  colback=OliveGreen!6, colframe=OliveGreen!40,
  boxrule=0pt, leftrule=2pt, rightrule=0pt, toprule=0pt, bottomrule=0pt,
  rounded corners, left=8pt, right=8pt, top=6pt, bottom=6pt,
}

\usepackage{etoolbox}
\BeforeBeginEnvironment{restatable}{%
  \begin{restateresult}%
}
\AfterEndEnvironment{restatable}{%
  \end{restateresult}%
}

\newtcolorbox{restateresult}{
  enhanced, unbreakable,
  colback=MidnightBlue!5, colframe=MidnightBlue!40,
  boxrule=0pt, leftrule=2pt, rightrule=0pt, toprule=0pt, bottomrule=0pt,
  rounded corners, left=8pt, right=8pt, top=6pt, bottom=6pt,
}
\newtcolorbox{restatedefinition}{
  enhanced, unbreakable,
  colback=BurntOrange!6, colframe=BurntOrange!40,
  boxrule=0pt, leftrule=2pt, rightrule=0pt, toprule=0pt, bottomrule=0pt,
  rounded corners, left=8pt, right=8pt, top=6pt, bottom=6pt,
}
\newtcolorbox{restateremark}{
  enhanced, unbreakable,
  colback=OliveGreen!6, colframe=OliveGreen!40,
  boxrule=0pt, leftrule=2pt, rightrule=0pt, toprule=0pt, bottomrule=0pt,
  rounded corners, left=8pt, right=8pt, top=6pt, bottom=6pt,
}

\newtcolorbox{chapterattribution}{
  enhanced, breakable,
  colback=MidnightBlue!3,
  colframe=MidnightBlue!25,
  boxrule=0.5pt,
  left=10pt, right=10pt, top=6pt, bottom=6pt,
  fontupper=\small\itshape,
  rounded corners,
  before skip=0pt, after skip=1.5em,
}

\newtcolorbox{chapterproblems}{
  enhanced, breakable,
  colback=BurntOrange!4,
  colframe=BurntOrange!30,
  boxrule=0.5pt,
  left=10pt, right=10pt, top=6pt, bottom=6pt,
  fontupper=\small,
  rounded corners,
  before skip=0pt, after skip=1.5em,
}

\newtcolorbox{chapterimpact}{
  enhanced, breakable,
  colback=OliveGreen!4,
  colframe=OliveGreen!30,
  boxrule=0.5pt,
  left=10pt, right=10pt, top=6pt, bottom=6pt,
  fontupper=\small,
  rounded corners,
  before skip=1.5em, after skip=1.5em,
}

\newtcolorbox{keytakeaways}{
  enhanced, breakable,
  colback=MidnightBlue!3,
  colframe=MidnightBlue!60,
  boxrule=0.6pt,
  title={\small\bfseries Key Takeaways},
  fonttitle=\color{white},
  coltitle=white,
  colbacktitle=MidnightBlue!70,
  rounded corners,
  left=10pt, right=10pt, top=6pt, bottom=6pt,
  before skip=1.5em, after skip=1.5em,
  attach boxed title to top left={yshift=-2mm, xshift=4mm},
  boxed title style={rounded corners, boxrule=0pt},
}

\newtcolorbox{challengebox}[1][]{
  enhanced, breakable,
  colback=MidnightBlue!4,
  colframe=MidnightBlue!40,
  boxrule=0pt,
  leftrule=2.5pt,
  rightrule=0pt,
  toprule=0pt,
  bottomrule=0pt,
  left=10pt, right=10pt, top=8pt, bottom=8pt,
  before skip=1em, after skip=1em,
}

\newcommand{\challengequestion}[1]{%
  \vspace{6pt}%
  {\centering\color{MidnightBlue!30}\hrule height 0.4pt\par}%
  \vspace{6pt}%
  \noindent\emph{#1}%
  \vspace{6pt}%
  {\centering\color{MidnightBlue!30}\hrule height 0.4pt\par}%
  \vspace{6pt}%
}

\newcommand{\challengeanswer}[1]{%
  \noindent #1%
}

\newtcolorbox{contribheader}[2][]{
  enhanced,
  colback=MidnightBlue!4,
  colframe=MidnightBlue!30,
  boxrule=0.4pt,
  left=10pt, right=10pt, top=6pt, bottom=6pt,
  rounded corners,
  before skip=0.5em, after skip=0.8em,
  fontupper=\small,
}

\newcommand{\introdivider}{%
  \vspace{1.2em}%
  \begin{center}%
    {\color{MidnightBlue!25}\rule{0.3\textwidth}{0.4pt}}%
  \end{center}%
  \vspace{0.6em}%
}

\newtcolorbox{abstractframe}{
  enhanced, breakable,
  colback=MidnightBlue!2,
  colframe=MidnightBlue!40,
  boxrule=0.5pt,
  rounded corners,
  left=14pt, right=14pt, top=12pt, bottom=12pt,
  before skip=1em, after skip=1em,
  shadow={0.5mm}{-0.5mm}{0mm}{black!8},
}

\newtcolorbox{runningexample}[1][]{
  enhanced, unbreakable,
  colback=Rhodamine!6,
  colframe=Rhodamine!40,
  boxrule=0pt,
  leftrule=2.5pt,
  rightrule=0pt,
  toprule=0pt,
  bottomrule=0pt,
  left=12pt, right=12pt, top=8pt, bottom=8pt,
  before skip=1.2em, after skip=1.2em,
  title={\bfseries\color{black}Running example\ifx&#1& \else{} --- \textit{#1}\fi},
  attach title to upper={\par\smallskip},
}

\input{macros}

\makeatletter
\renewcommand{\@pnumwidth}{3em}
\renewcommand{\@tocrmarg}{4em}
\makeatother

\usepackage{placeins}

%% file: fonts/visual-times/setup.tex
\pdfmapline{+tnr-r TimesNewRomanPSMT "ECEncoding ReEncodeFont" <fonts/visual-times/ec.enc <fonts/visual-times/regular.ttf}
\pdfmapline{+tnr-b TimesNewRomanPS-BoldMT "ECEncoding ReEncodeFont" <fonts/visual-times/ec.enc <fonts/visual-times/bold-pdftex.ttf}
\pdfmapline{+tnr-i TimesNewRomanPS-ItalicMT "ECEncoding ReEncodeFont" <fonts/visual-times/ec.enc <fonts/visual-times/italic.ttf}
\pdfmapline{+tnr-bi TimesNewRomanPS-BoldItalicMT "ECEncoding ReEncodeFont" <fonts/visual-times/ec.enc <fonts/visual-times/bolditalic.ttf}
\DeclareFontFamily{T1}{visualtimes}{}
\DeclareFontShape{T1}{visualtimes}{m}{n}{<-> fonts/visual-times/tnr-r}{}
\DeclareFontShape{T1}{visualtimes}{b}{n}{<-> fonts/visual-times/tnr-b}{}
\DeclareFontShape{T1}{visualtimes}{bx}{n}{<-> ssub * visualtimes/b/n}{}
\DeclareFontShape{T1}{visualtimes}{m}{it}{<-> fonts/visual-times/tnr-i}{}
\DeclareFontShape{T1}{visualtimes}{b}{it}{<-> fonts/visual-times/tnr-bi}{}
\DeclareFontShape{T1}{visualtimes}{bx}{it}{<-> ssub * visualtimes/b/it}{}
\DeclareCaptionFont{visualtimes}{\fontfamily{visualtimes}\selectfont}
\newcommand{\visualcaptionstyle}{\captionsetup{font={small,visualtimes},labelfont={bf,color=MidnightBlue},skip=7pt}}

%% file: macros.tex
\DeclareMathOperator*{\argmin}{arg\,min}
\DeclareMathOperator*{\argmax}{arg\,max}
\DeclareMathOperator*{\arginf}{arg\,inf}

\newcommand{\R}{\mathbb{R}}
\newcommand{\Rd}{\R^d}
\newcommand{\Id}{\mathrm{Id}}
\newcommand{\I}{\mathrm{I}}
\newcommand{\supp}{\mathrm{Spt}}
\newcommand{\kl}{\mathrm{KL}}
\newcommand{\jac}{\mathrm{Jac}}

\newcommand*\diff{\mathop{}\!\mathrm{d}}
\newcommand*{\eqdef}{\vcentcolon =}

\def\*#1{\mathbf{#1}}
\def\+#1{\mathcal{#1}}
\def\emp*#1{\hat{#1}_n}

\newcommand{\tu}[1]{}
\newcommand{\dk}[1]{}
\newcommand{\lu}[1]{}
\newcommand{\kr}[1]{}

\newcommand\myul[2]{#2} 

\newcommand{\ERED}[1]{\boldsymbol{\textcolor{red}{#1}}}
\newcommand{\EBGE}[1]{\boldsymbol{\textcolor{blue}{#1}}}
\newcommand{\EORG}[1]{\boldsymbol{\textcolor{orange}{#1}}}
\definecolor{ForestGreen}{RGB}{34, 139, 34}
\newcommand{\EGGE}[1]{\boldsymbol{\textcolor{ForestGreen}{#1}}}

\newcommand*{\op}{\mathrm{op}}
\newcommand*\simiid{\sim_{\mathrm{i.i.d}}}
\DeclareMathOperator*{\supinf}{sup\,\,\,\,\,\,inf}
\newcommand*\D{\mathrm{D}}
\newcommand{\mI}{\bm{I}}

\newcommand{\teal}[1]{\textcolor{teal}{#1}}

\newcommand{\dst}{DST}
\newcommand{\gmg}{GMG}

\input{papers/genot_neurips/maths_expressions.tex}

\newcommand{\todo}[1]{}

%% file: papers/genot_neurips/maths_expressions.tex
\newcommand{\vx}{\ensuremath{\bm{x}}}



%% file: chapters/01_introduction.tex
\chapter*{Introduction}
\addcontentsline{toc}{chapter}{Introduction}
\label{chap:introduction}
\markboth{Introduction}{}

\section*{List of Contributions}
\phantomsection
\addcontentsline{toc}{section}{List of Contributions}
\label{sec:list-contributions}

This thesis is based on \textbf{four conference papers} on neural approaches to optimal transport and their applications. Each paper forms one chapter of the manuscript.

\begin{contribheader}{}
\raggedright
{\color{MidnightBlue}\bfseries Chapter~\ref{chap:monge-gap}\hfill ICML 2023}\par\smallskip
    \textbf{The Monge Gap: A Regularizer to Learn All Transport Maps.}\\
    \underline{Th\'eo Uscidda}, Marco Cuturi.\\
    \emph{International Conference on Machine Learning (ICML)}, 2023.
\end{contribheader}

\begin{contribheader}{}
\raggedright
{\color{MidnightBlue}\bfseries Chapter~\ref{chap:unbalanced-monge}\hfill ICLR 2024}\par\smallskip
    \textbf{Unbalancedness in Neural Monge Maps Improves Unpaired Domain Translation.}\\
    Luca Eyring$^*$, Dominik Klein$^*$, \underline{Th\'eo Uscidda}$^*$, Giovanni Palla, Niki Kilbertus, Zeynep Akata, Fabian Theis.\\
    \emph{International Conference on Learning Representations (ICLR)}, 2024.
\end{contribheader}

\begin{contribheader}{}
\raggedright
{\color{MidnightBlue}\bfseries Chapter~\ref{chap:genot}\hfill NeurIPS 2024}\par\smallskip
    \textbf{GENOT: Entropic (Gromov) Wasserstein Flow Matching with Applications to Single-Cell Genomics.}\\
    Dominik Klein$^*$, \underline{Th\'eo Uscidda}$^*$, Fabian Theis, Marco Cuturi.\\
    \emph{Advances in Neural Information Processing Systems (NeurIPS)}, 2024.
\end{contribheader}

\begin{contribheader}{}
\raggedright
{\color{MidnightBlue}\bfseries Chapter~\ref{chap:gromov-monge-gap}\hfill ICLR 2025}\par\smallskip
    \textbf{Disentangled Representation Learning with the Gromov--Monge Gap.}\\
    \underline{Th\'eo Uscidda}$^*$, Luca Eyring$^*$, Dominik Klein, Karsten Roth, Fabian Theis, Zeynep Akata, Marco Cuturi.\\
    \emph{International Conference on Learning Representations (ICLR)}, 2025.
\end{contribheader}

\noindent Authors marked with $^*$ contributed equally to the work.

\subsection*{Other publications and preprints}

Further collaborations led to the following conference papers, journal articles and preprints.

\subsubsection*{Conference papers}

\begin{itemize}[itemsep=4pt,topsep=3pt]
\raggedright
    \item \begin{minipage}[t]{\linewidth}\raggedright
    \textbf{Mirror and Preconditioned Gradient Descent in Wasserstein Space.}\\
    Cl\'ement Bonet, \underline{Th\'eo Uscidda}, Adam David, Pierre-Cyril Aubin-Frankowski, Anna Korba.\\
    \emph{Advances in Neural Information Processing Systems (NeurIPS)}, 2024. \texttt{arXiv:2406.08938}.
    \end{minipage}

    \item \begin{minipage}[t]{\linewidth}\raggedright
    \textbf{VGGRPO: Towards World-Consistent Video Generation with 4D Latent Reward.}\\
    Zhaochong An, Orest Kupyn, \underline{Th\'eo Uscidda}, Andrea Colaco, Karan Ahuja, Serge Belongie, Mar Gonzalez-Franco, Marta Tintore Gazulla.\\
    \emph{European Conference on Computer Vision (ECCV)}, 2026. \texttt{arXiv:2603.26599}.
    \end{minipage}

    \item \begin{minipage}[t]{\linewidth}\raggedright
    \textbf{The Art of Interrogation: Consistency Amplifies Factuality in Spatial Reasoning.}\\
    \underline{Th\'eo Uscidda}, Marta Tintore Gazulla, Maks Ovsjanikov, Federico Tombari, Leonidas Guibas.\\
    \emph{International Conference on Machine Learning (ICML)}, 2026.
    \end{minipage}

\end{itemize}

\subsubsection*{Journal articles}

\begin{itemize}[itemsep=4pt,topsep=3pt]
\raggedright
    \item \begin{minipage}[t]{\linewidth}\raggedright
    \textbf{CellFlow Enables Generative Single-Cell Phenotype Modeling with Flow Matching.}\\
    Dominik Klein, Jonas Simon Fleck, Daniil Bobrovskiy, Lea Zimmermann, S\"oren Becker, Alessandro Palma, Leander Dony, Alejandro Tejada-Lapuerta, Guillaume Huguet, Hsiu-Chuan Lin, Nadezhda Azbukina, F\'atima Sanch\'is-Calleja, \underline{Th\'eo Uscidda}, Artur Szalata, Manuel Gander, Aviv Regev, Barbara Treutlein, J.~Gray Camp, Fabian J.~Theis.\\
    \emph{Nature Methods}, 2026. \texttt{bioRxiv:2025.04.11.648220}.
    \end{minipage}

    \item \begin{minipage}[t]{\linewidth}\raggedright
    \textbf{GeOT: A Spatially Explicit Framework for Evaluating Spatio-Temporal Predictions.}\\
    Nina Wiedemann, \underline{Th\'eo Uscidda}, Martin Raubal.\\
    \emph{International Journal of Geographical Information Science}, 39(10), 2236--2266, 2025. \texttt{arXiv:2410.11709}.
    \end{minipage}

    \item \begin{minipage}[t]{\linewidth}\raggedright
    \textbf{Epipolar Geometry Improves Video Generation Models.}\\
    Orest Kupyn, \underline{Th\'eo Uscidda}, Marta Tintore Gazulla, Fabian Manhardt, Federico Tombari, Christian Rupprecht.\\
    \emph{Transactions on Machine Learning Research (TMLR)}, 2026. \texttt{arXiv:2510.21615}.
    \end{minipage}

\end{itemize}

\subsubsection*{Preprints}

\begin{itemize}[itemsep=4pt,topsep=3pt]
\raggedright
    \item \begin{minipage}[t]{\linewidth}\raggedright
    \textbf{LATTS: Locally Adaptive Test-Time Scaling.}\\
    \underline{Th\'eo Uscidda}, Matthew Trager, Michael Kleinman, Aditya Chattopadhyay, Wei Xia, Stefano Soatto.\\
    Technical report (under review), 2025. \texttt{arXiv:2509.20368}.
    \end{minipage}

    \item \begin{minipage}[t]{\linewidth}\raggedright
    \textbf{Generalized Discrete Diffusion from Snapshots.}\\
    Oussama Zekri, \underline{Th\'eo Uscidda}, Nicolas Boull\'e, Anna Korba.\\
    Technical report (under review), 2026. \texttt{arXiv:2603.21342}.
    \end{minipage}

\end{itemize}

\section*{Outline and Contributions}
\phantomsection
\addcontentsline{toc}{section}{Outline and Contributions}
\label{sec:outline-contributions}


\subsection*{Why optimal transport?}
\label{sec:ot-background}

Consider a simple question: given two clouds of points in high-dimensional space, what is the \emph{cheapest} way to match them?
This question---deceptively simple to state, rich in structure---is the starting point of optimal transport, and the central theme of this thesis.

The ability to compare, align, and transform probability distributions is a central task in modern machine learning.
In supervised learning, training amounts to minimizing a discrepancy between predicted and true conditional distributions---the cross-entropy loss in classification, the mean squared error under Gaussian assumptions in regression, and more generally the KL divergence in maximum likelihood estimation.
In generative modeling, the goal is to learn a map from a simple reference distribution---typically a Gaussian---to the complex data distribution.
Variational autoencoders~\citep{Kingma2014} learn a latent variable model by maximizing a lower bound on the log-likelihood, which involves a KL divergence between the approximate posterior and a prior.
Generative adversarial networks~\citep{goodfellow2014generative} learn to generate samples by comparing, in an adversarial manner, the generated distribution with the data distribution.
Normalizing flows~\citep{rezende2015variational} provide exact likelihood computation by learning invertible maps between a base distribution and the data.
Diffusion models~\citep{ho2020denoising,song2021scorebased} transform a simple distribution into the data distribution using a sequence of denoising steps, measuring sequential errors using KL divergences.
All these generative paradigms, at their core, solve a \emph{transport problem}: rearranging one distribution into another.
A second, equally important class of problems involves \emph{unpaired domain translation}: mapping between two data distributions (e.g., satellite images to maps, MRI to CT scans, untreated to treated cells) without paired examples.
Here, the task is not to map noise to data, but to transport one empirical distribution to another---a problem that maps directly onto optimal transport.

The need to compare distributions also arises in statistical testing~\citep{gretton2012kernel}, domain adaptation~\citep{courty2017optimal}, causal discovery, and representation learning.
Perhaps the most striking recent example is the transformer architecture~\citep{vaswani2017attention}, which treats inputs---images, sentences, audio---as discrete distributions of tokens or patches; operations such as attention can be interpreted as soft alignments between these distributions.
In natural language processing, \citet{kusner2015word} proposed the Word Mover's Distance, using OT between word-embedding distributions to compare documents---a method that achieved state-of-the-art text classification by leveraging the geometric structure of the embedding space.
In all these settings, data is accessed through \emph{empirical distributions}---finite collections of samples from unknown processes---and the central task is to learn maps, alignments, or correspondences between them.

The statistics literature provides a rich class of divergences for comparing distributions---the Kullback--Leibler divergence, the total variation, and more generally the family of $f$-divergences~\citep{csiszar1967information}.
These divergences have a long and successful history, but they share a fundamental limitation: they compare density functions pointwise.
The KL divergence is infinite whenever the supports are disjoint.
The total variation saturates at its maximum value of $2$ for any two non-overlapping measures, regardless of their geometric proximity.
The Jensen--Shannon divergence, while always finite, still provides no information about \emph{how far} the supports are from each other.
Two distributions supported on parallel lines are ``infinitely far'' in KL (since supports are disjoint) and maximally distant in total variation, but only a finite rigid shift apart in any geometry-aware metric.
This limitation is particularly problematic in generative modeling, where the generator's support evolves during training and may not overlap with the real data support at early iterations---leading to uninformative gradients and training instabilities.

\emph{Optimal transport} (OT) resolves this by incorporating the geometry of the underlying space into the comparison.
Starting from a cost function on the space (e.g., a distance), OT seeks the cheapest way to rearrange one distribution into another.
The result is not just a scalar discrepancy, but a \emph{solution}---a transport map or a coupling---that describes who is matched to whom.
A coupling $\pi^\star$ specifies a joint distribution: $\pi^\star(A \times B)$ is the amount of mass moved from region $A$ to region $B$.
A transport map $T^\star$ prescribes where each input point lands: $T^\star(\*x)$ is the predicted output for input $\*x$.
These are \emph{reusable objects}---they summarize the structure of the relationship between distributions rather than collapsing it to a single number.
The coupling itself has found numerous applications: aligning word embeddings across languages~\citep{alvarez2018gromov}, reconstructing cell trajectories from snapshot data~\citep{schiebinger2019optimal}, performing domain adaptation by transporting source features to match target distributions~\citep{courty2017optimal}, and encoding discrete distributions via barycentric projections.
The transport map has found applications in generative modeling~\citep{arjovsky2017wasserstein}, unpaired image-to-image translation~\citep{korotin2021wasserstein}, and biological prediction~\citep{bunne2021learning}.
This combination of geometric sensitivity and reusable structure is what makes OT uniquely suited to machine learning, and what motivates this thesis.

\subsection*{A brief history}

In 1781, Gaspard Monge asked how rubble dug from mines should be moved to fortifications so that the total hauling effort is minimized~\citep{Monge1781}---a question that pins OT to the physical intuition of matching supply to demand under a cost.
Leonid Kantorovich reformulated the problem in 1942 as a linear program over probabilistic couplings rather than deterministic maps, resolving the feasibility issues of Monge's formulation and connecting OT to resource allocation and linear programming~\citep{kantorovich1942transfer}.
The scientific community later recognized the depth of this contribution with the Nobel Prize in Economic Sciences.

From this point onward, OT lived in two worlds at once: as a tool for planners and as a chapter of convex analysis.
The mid-twentieth century turned that convex structure into something a computer could evaluate, and specialized algorithms from operations research exploited network structure~\citep{peyre2019computational}.

The late twentieth century transformed OT into a central area of modern mathematics.
\citet{brenier1991polar} proved that optimal maps for quadratic costs are gradients of convex functions, providing a bridge between OT and the theory of convex analysis.
McCann introduced displacement interpolation, showing that the Wasserstein space has a rich geometric structure.
The Jordan--Kinderlehrer--Otto scheme linked Wasserstein gradients to partial differential equations~\citep{jordan1998variational,ambrosio2006gradient}, and the Benamou--Brenier dynamical formulation recast optimal displacement as a continuity equation with minimal kinetic energy~\citep{benamou2000computational}---a perspective that directly connects to the flow matching methods used in this thesis.
Regularity of optimal maps connects the Monge problem to the Monge--Amp\`ere equation~\citep{villani2009optimal}, and Fields Medals to Villani (2010) and Figalli (2018) cemented OT's place at the center of analysis, geometry, and dynamics.

But can deep mathematical theory become a practical computational tool?
The algorithmic wave reached machine learning with \citeauthor{cuturi2013sinkhorn}'s 2013 observation~\citep{cuturi2013sinkhorn} that adding an entropic penalty to the Kantorovich problem turns it into a smooth, strictly convex problem solvable by the Sinkhorn algorithm~\citep{sinkhorn1964relationship} in quadratic time---parallelizable on GPUs and differentiable end-to-end.
This computational breakthrough opened the door to embedding OT inside deep learning training loops, and launched a wave of applications across machine learning (see \citealt{peyre2019computational} for a comprehensive survey).

\paragraph{OT in machine learning.}
What followed was a wave of applications.
\citet{arjovsky2017wasserstein} used the Wasserstein distance as a loss for generative adversarial networks, addressing the training instabilities caused by KL-based losses when generator and real data supports do not overlap---a landmark contribution that brought OT to the attention of the broader deep learning community.
\citet{courty2017optimal} applied OT to domain adaptation, aligning source and target distributions while preserving class structure, and subsequent work extended this to multi-source and multi-task settings.
In computer graphics, \citet{solomon2015convolutional} introduced a convolutional Wasserstein distance on meshes, and \citet{bonneel2015sliced} used sliced Wasserstein distances for efficient color transfer and texture synthesis.
In natural language processing, beyond the Word Mover's Distance~\citep{kusner2015word}, OT has been used for cross-lingual word embedding alignment~\citep{alvarez2018gromov} and document summarization.

In single-cell biology, OT has become a central computational tool---and for a fundamental reason.
All current single-cell measurement technologies are \emph{destructive}: sequencing a cell requires lysing it, so the act of measuring destroys the cell.
One can observe a population of cells before a drug treatment and a population after, but never the \emph{same} cell in both conditions.
The data is therefore inherently \emph{unpaired}: two snapshots of distributions, with no ground-truth correspondences between individual samples.
This is precisely the setting where OT excels---it infers the most likely correspondences between two distributions without requiring paired observations.
\citet{schiebinger2019optimal} introduced Waddington-OT, using unbalanced transport to reconstruct developmental trajectories from time-course snapshot data while accounting for cell proliferation and death.
\citet{bunne2021learning} learned neural transport maps for predicting cellular responses to drug perturbations using input-convex neural networks.
Beyond the unpaired nature of the data, these biological applications are particularly demanding because the data is high-dimensional ($\sim 20{,}000$ genes) and subject to mass imbalance (cells die and proliferate between time points).

In parallel, the OT framework itself expanded beyond the linear setting.
The Gromov--Wasserstein (GW) framework~\citep{memoli2011gromov} extended OT to incomparable spaces by comparing within-space geometry rather than requiring a cross-domain cost, with efficient entropic solvers~\citep{peyre2016gromov} and fused variants~\citep{vayer2020fused} making it practical for graph matching, cross-lingual alignment~\citep{alvarez2018gromov}, and multi-modal biological data~\citep{demetci2022scot,klein2023mapping}.
Unbalanced OT~\citep{chizat2018scaling,LieroMielkeSavareLong,sejourne2023the-unbalanced-gromov} relaxed the mass-conservation assumption, and partial OT~\citep{chapel2020partial} offered a complementary perspective.
Most recently, flow matching~\citep{lipman2023flow} and rectified flows~\citep{liu2023flow} connected OT to simulation-free training of continuous normalizing flows, unifying transport-based and diffusion-based generative modeling; OT-guided variants~\citep{tong2024improving,pooladian2023multisample} use mini-batch entropic OT to select training pairs, producing straighter trajectories and faster convergence.
The Schr\"odinger bridge problem~\citep{leonard2013survey}---finding the stochastic process of minimum path entropy connecting two marginals---provides the dynamic counterpart to entropic OT, further bridging the two communities.
These extensions---to incomparable spaces, unbalanced masses, and dynamic formulations---form the technical substrate of this thesis.

\subsection*{The two foundational problems}

We now set up the basic formalism that will recur throughout the thesis, and introduce the two problems---due to Monge and Kantorovich---on which all subsequent formulations build.
Although these problems are treated rigorously in the background chapter (\Cref{chap:ot-background}), we state them here to make the introduction self-contained and to ground the discussion of neural methods that follows.

We work throughout with compact subsets $\mathcal{X}$ and $\mathcal{Y}$ of $\Rd$.
We write $\mathcal{P}(\mathcal{X})$ for the set of Borel probability measures on $\mathcal{X}$ and $\mathcal{M}^+(\mathcal{X})$ for finite nonnegative Borel measures.
For a measurable map $T:\mathcal{X}\to\mathcal{Y}$ and $\mu\in\mathcal{P}(\mathcal{X})$, the \emph{push-forward} $T\sharp\mu\in\mathcal{P}(\mathcal{Y})$ satisfies $(T\sharp\mu)(B)=\mu(T^{-1}(B))$ for every Borel $B\subseteq\mathcal{Y}$.%
\refstepcounter{definition}\label{def:pushforward}
A \emph{coupling} between $\mu\in\mathcal{P}(\mathcal{X})$ and $\nu\in\mathcal{P}(\mathcal{Y})$ is a joint law whose marginals agree with $\mu$ and $\nu$:
\begin{equation}
\label{def:coupling-set}
\Pi(\mu,\nu) := \bigl\{\pi \in \mathcal{P}(\mathcal{X}\times\mathcal{Y}) : p_1\sharp\pi = \mu,\; p_2\sharp\pi = \nu\bigr\},
\end{equation}
where $p_1$ and $p_2$ are the canonical projections.
A comprehensive notation table appears at the beginning of the thesis (page~\pageref{chap:notation}).
All results in this introduction are stated without proof; \Cref{chap:ot-background} provides a systematic reference including existence and duality theorems, discrete solver algorithms, and statistical properties.

\paragraph{The Monge problem.}
\label{subsec:monge}
Given a measurable ground cost $c:\mathcal{X}\times\mathcal{Y}\to\R$, the Monge problem seeks the cheapest deterministic rearrangement of $\mu$ into $\nu$:
\begin{equation}
\label{eq:ot-monge}
W_c^{\mathrm{M}}(\mu,\nu) \;:=\; \inf_{T:\,T\sharp\mu=\nu}\;\int_{\mathcal{X}} c\bigl(\*x,T(\*x)\bigr)\,\diff\mu(\*x).
\end{equation}
\label{def:monge}
The deterministic constraint $T\sharp\mu = \nu$ is a strength and a limitation.
It is a strength because a map provides a concrete prediction for each input point---exactly what is needed when predicting the post-treatment state of a cell from its baseline measurement.
It is a limitation because the feasible set may be empty: if $\mu$ is a Dirac mass and $\nu$ is not, no deterministic map can split the single atom.
Even when a Monge map exists, the constraint is highly non-convex, making the problem analytically and computationally challenging.
Learning Monge maps from data for general costs, without imposing restrictive architectural priors, remains a central challenge in neural OT; Chapter~\ref{chap:monge-gap} develops tools specifically for that setting.

\paragraph{The Kantorovich relaxation.}
\label{subsec:kantorovich}
The Monge formulation forces each source mass atom to move to a single destination.
But what if splitting mass is necessary?
A progenitor cell early in development does not have a unique fate: it may differentiate into several lineages with different probabilities.
In such regimes mass should be allowed to \emph{split}, and Kantorovich's relaxation does exactly that by optimizing over couplings rather than maps:
\begin{equation}
\label{eq:ot-kantorovich}
W_c(\mu,\nu) \;:=\; \inf_{\pi\in\Pi(\mu,\nu)}\;\int_{\mathcal{X}\times\mathcal{Y}} c(\*x,\*y)\,\diff\pi(\*x,\*y).
\end{equation}
\label{def:kantorovich}
This is a linear program over the convex set $\Pi(\mu,\nu)$, and minimizers always exist under our compactness assumptions.
When $\mathcal{X}=\mathcal{Y}$ and $c(\*x,\*y)=d(\*x,\*y)^p$, the optimal value defines the $p$-Wasserstein distance
\begin{equation}
\label{def:wasserstein}
W_p(\mu,\nu) := \Bigl(\inf_{\pi\in\Pi(\mu,\nu)} \int d(\*x,\*y)^p \,\diff\pi(\*x,\*y)\Bigr)^{1/p},
\end{equation}
which metrizes weak convergence and provides geometry-aware gradients even when supports are disjoint.
Unlike KL divergence or total variation, $W_p$ is sensitive to the geometry of the ambient space: small rigid shifts of mass incur small cost.
This geometric sensitivity explains the central role of Wasserstein distances in generative modeling---where the loss landscape must remain smooth even as the generator's support evolves during training~\citep{arjovsky2017wasserstein}---and in geometric data analysis, where preserving metric structure is essential.

Under mild structural assumptions, Kantorovich minimizers collapse back to maps with an explicit form.
A celebrated result due to Brenier~\citep{brenier1991polar} shows that when $\mu \in \mathcal{P}(\Rd)$ is absolutely continuous, both measures have finite second moments, and $c(\*x,\*y) = \|\*x-\*y\|^2$, there exists a unique optimal transport map $T^\star$, and it is the gradient of a convex function: $T^\star = \nabla u$ for some convex $u:\Rd\to\R$.%
\refstepcounter{theorem}\label{thm:brenier}
More generally, for translation-invariant costs $c(\*x,\*y) = h(\*x-\*y)$ with $h$ strictly convex, the optimal map admits an explicit formula involving the gradient of a dual potential (see \Cref{chap:ot-background}).
Brenier's theorem has directly shaped the neural OT literature: it motivates parameterizing the potential with an input-convex neural network (ICNN) and setting $T_\theta = \nabla u_\theta$, as we discuss below.

\subsection*{From discrete solvers to neural transport}
\label{sec:neural-ot-paradigm}
\label{sec:neural-ot-paradigm-motivation}

Given two distributions, how do we actually compute the transport?
In practice, we only have access to finite samples from $\mu$ and $\nu$, not the distributions themselves.
The Monge and Kantorovich formulations above are stated for general (possibly continuous) measures; computing transport from data therefore requires solving a \emph{discrete} approximation and lifting the result to a continuous estimator.
Given $n$ i.i.d.\ samples $\hat\mu_n = \frac{1}{n}\sum_{i=1}^n \delta_{\*x_i}$ and $\hat\nu_n = \frac{1}{n}\sum_{j=1}^n \delta_{\*y_j}$, discrete OT is a linear program over coupling matrices $\mathbf{P}\in\R^{n\times n}_+$ with row and column sums equal to $\tfrac{1}{n}\mathbf{1}$, solvable in $\mathcal{O}(n^3)$---expensive and non-differentiable.

Entropic regularization~\citep{cuturi2013sinkhorn} resolves both issues.
At the population level, it adds a KL penalty to the Kantorovich objective:
\begin{equation}
\label{eq:ot-entropic}
W_{c,\varepsilon}(\mu,\nu) \;:=\; \inf_{\pi\in\Pi(\mu,\nu)}\; \int c(\*x,\*y)\,\diff\pi(\*x,\*y) \;+\; \varepsilon\,\mathrm{KL}(\pi \mid \mu\otimes\nu),
\end{equation}
\label{def:entropic-ot}
\label{subsec:entropic}
yielding a strictly convex problem with a unique minimizer.
Large $\varepsilon$ yields smooth, diffuse couplings; sending $\varepsilon\downarrow 0$ sharpens transport toward the unregularized optimum at the price of conditioning and runtime.
On discrete measures $\hat\mu_n, \hat\nu_n$, this reduces to optimizing over coupling matrices $\mathbf{P}\in\R^{n\times n}_+$: the minimizer factorizes as $\mathbf{P}^\varepsilon = \mathrm{diag}(\mathbf{u})\,\mathbf{K}\,\mathrm{diag}(\mathbf{v})$ with Gibbs kernel $\mathbf{K} = e^{-\mathbf{C}/\varepsilon}$ (where $\mathbf{C}_{ij} = c(\*x_i, \*y_j)$), computed by iterative row and column normalizations---the Sinkhorn algorithm---in $\mathcal{O}(n^2)$ per iteration, parallelizable on GPUs and differentiable end-to-end.
The raw entropic value is biased ($W_{c,\varepsilon}(\mu,\mu) > 0$).
The \emph{Sinkhorn divergence}~\citep{genevay2018learning,feydy2019interpolating} corrects this:
\begin{equation}
\label{eq:sinkhorn-divergence}
S_{c,\varepsilon}(\mu,\nu) := W_{c,\varepsilon}(\mu,\nu) - \tfrac{1}{2}W_{c,\varepsilon}(\mu,\mu) - \tfrac{1}{2}W_{c,\varepsilon}(\nu,\nu),
\end{equation}
\label{def:sinkhorn-div}
which is nonnegative, vanishes if and only if $\mu = \nu$ (when $c$ induces a positive definite kernel $e^{-c}$), metrizes weak convergence under the same condition~\citep{feydy2019interpolating}, and interpolates between exact OT and kernel-based discrepancies.
We rely on $S_{c,\varepsilon}$ as a differentiable distributional loss throughout this thesis.

\paragraph{Computational and statistical challenges.}
Despite the improvements brought by entropic regularization, applying OT at scale in machine learning remains challenging along two axes: computation and statistics.

On the computational side, the Sinkhorn algorithm costs $\mathcal{O}(n^2)$ per iteration (two matrix-vector products with the $n \times n$ Gibbs kernel), which becomes prohibitive for datasets with millions of points.
Low-rank factorizations~\citep{scetbon2021low,scetbon2022linear} reduce memory from $\mathcal{O}(n^2)$ to $\mathcal{O}(nr)$ for rank $r$, but the quadratic cost per iteration remains.
In practice, neural OT methods run the discrete solver on mini-batches rather than the full dataset, introducing systematic biases~\citep{fatras2020learning}: the entropic coupling matrix $\mathbf{P}^\varepsilon$ computed on a batch of $n$ samples is a noisy, finite-dimensional estimate of the population coupling $\pi^\varepsilon$, not the population coupling itself.
This is precisely the gap that neural OT bridges: the discrete solver provides a training signal on each mini-batch, and the neural network learns a continuous map or conditional distribution that generalizes to unseen data.

On the statistical side, the quality of this estimate depends on both the sample size $n$ and the regularization $\varepsilon$.
Unregularized OT suffers from a curse of dimensionality: estimating $W_c(\mu,\nu)$ from $n$ samples incurs $\mathcal{O}(n^{-1/d})$ rates~\citep{weed2017sharp}---in dimension $d = 20{,}000$ (a typical scRNA-seq dataset), this is essentially no convergence at all.
Entropic regularization removes this dependence on $d$, yielding parametric $\mathcal{O}(n^{-1/2})$ rates~\citep{genevay2019sample}, but at the price of an approximation bias: $W_{c,\varepsilon} - W_c = \mathcal{O}(\varepsilon)$, since the entropic penalty is bounded by $\varepsilon$ times the relative entropy of the unregularized optimal coupling.
This reveals a fundamental \emph{bias--variance trade-off in $\varepsilon$}: larger $\varepsilon$ yields better estimation constants (lower variance) but introduces approximation bias (the entropic coupling is smoother than the true one); smaller $\varepsilon$ reduces bias but degrades the constant.
All entropic solvers in this thesis---including those embedded inside neural training loops---operate at moderate fixed $\varepsilon$ to balance this trade-off on mini-batches.
For small $\varepsilon$, log-domain stabilization~\citep{schmitzer2019stabilized} prevents numerical overflow in the Gibbs kernel.

This thesis does not address the design of improved discrete solvers (low-rank methods, sliced OT, multiscale approaches); these are treated in the background chapter.
Instead, we focus on the \emph{neural} layer: how to train networks that approximate OT solutions and generalize to unseen data.

\subsection*{Beyond linear OT: unbalanced transport and incomparable spaces}

The Monge, Kantorovich, and entropic formulations above form the core of \emph{linear} OT: they require a cross-domain cost $c(\*x,\*y)$ and exact mass conservation.
Real-world applications often violate both assumptions.
We now introduce two extensions that are central to the second half of this thesis.

\paragraph{Unbalanced transport.}
\label{subsec:unbalanced-intro}
All formulations so far require that the entire source mass reaches the target: $\pi_1 = \mu$ and $\pi_2 = \nu$.
But between two developmental time points, some cell populations expand while others die; a dataset of drug-treated cells and a dataset of controls may have fundamentally different compositions.
Forcing balanced transport on such data distorts the learned coupling, wasting capacity on spurious correspondences.

\emph{Unbalanced} OT~\citep{chizat2018scaling,LieroMielkeSavareLong} relaxes exact marginal constraints by penalizing---rather than enforcing---deviations of the coupling's marginals from $\mu$ and $\nu$:
\begin{equation}
\label{eq:ot-uleot}
UW_{\lambda,\varepsilon}(\mu,\nu) := \min_{\pi \in \mathcal{M}^+(\mathcal{X}\times\mathcal{Y})} \int c(\*x,\*y)\,\diff\pi(\*x,\*y) + \varepsilon\,\mathrm{KL}(\pi \mid \mu\otimes\nu) + \lambda_1\,\mathrm{KL}(\pi_1 \mid \mu) + \lambda_2\,\mathrm{KL}(\pi_2 \mid \nu).
\end{equation}
\label{def:unbalanced-ot}
Letting $\lambda_i \to \infty$ recovers balanced transport; finite penalties let the coupling create or destroy mass.
The penalty strength $\lambda_1, \lambda_2$ controls the trade-off: larger values enforce tighter marginal fidelity, while smaller values permit greater mass imbalance.
The unbalanced Sinkhorn algorithm~\citep{chizat2018scaling} is a minimal modification of the balanced one: hard row and column normalizations are replaced by soft normalizations with an exponent $\tau_i = \lambda_i/(\lambda_i + \varepsilon) \in (0,1]$.
This means any codebase implementing balanced Sinkhorn can be extended to the unbalanced case by changing a single exponent.
The statistical and geometric properties of unbalanced OT, including debiased divergences and metrization of weak convergence, are developed in~\citet{sejourne2021unbalanced,sejourne2022unbalanced}.

\paragraph{Gromov--Wasserstein: transport between incomparable spaces.}
\label{subsec:gromov-wasserstein-intro}
All linear OT formulations require a cross-domain cost $c(\*x,\*y)$ that directly compares source and target points.
But what if the two domains live in fundamentally different feature spaces?
RNA-seq profiles cells in $\R^{20{,}000}$, protein measurements live in $\R^{200}$, and there is no canonical way to compare a gene-expression vector to a protein vector.
Yet the underlying cellular state is shared, and one would like to align these views.

The \emph{Gromov--Wasserstein} (GW) framework~\citep{memoli2011gromov} bypasses the need for a cross-domain cost by comparing \emph{within-space} geometry.
Fixing intra-domain costs $c_\mathcal{X}:\mathcal{X}\times\mathcal{X}\to\R$ and $c_\mathcal{Y}:\mathcal{Y}\times\mathcal{Y}\to\R$ encoding distances or similarities inside each modality, GW seeks the coupling that best preserves pairwise structure:
\begin{equation}
\label{eq:gromov-wasserstein-problem}
GW_{c_\mathcal{X}, c_\mathcal{Y}}(\mu,\nu) := \inf_{\pi\in\Pi(\mu,\nu)}\; \int_{(\mathcal{X}\times\mathcal{Y})^2} \tfrac{1}{2}\bigl|c_\mathcal{X}(\*x,\*x') - c_\mathcal{Y}(\*y,\*y')\bigr|^2 \,\diff\pi(\*x,\*y)\,\diff\pi(\*x',\*y').
\end{equation}
The coupling $\pi$ appears twice in the integrand, making the objective quadratic rather than linear---a quadratic assignment problem, NP-hard in general.
In practice, \citet{peyre2016gromov} showed that GW can be solved tractably via \emph{alternating linearization}: one fixes the current coupling $\pi^{(k)}$ in one copy of the integrand and optimizes over the other, reducing each iteration to an entropic linear OT problem solvable by Sinkhorn (\Cref{chap:ot-background}).
This alternating Sinkhorn scheme is the discrete solver used in Chapters~\ref{chap:genot} and~\ref{chap:gromov-monge-gap}.
Intuitively, GW asks that pairs of points close within the source remain close within the target, even though no direct cross-domain comparison is possible.
When the intra-domain costs are themselves metrics (i.e., $c_\mathcal{X} = d_\mathcal{X}$ and $c_\mathcal{Y} = d_\mathcal{Y}$ for metrics $d_\mathcal{X}, d_\mathcal{Y}$), $GW^{1/2}$ defines a metric on the space of metric measure spaces, up to measure-preserving isometries~\citep{memoli2011gromov}.
For general costs, GW still provides a meaningful dissimilarity that captures how well pairwise structure can be preserved across domains.

When partial cross-domain measurements exist---say shared cell-type labels alongside incomparable modality-specific features---\emph{fused GW}~\citep{vayer2020fused} blends a linear OT term on the shared features with a GW term on the modality-specific structure, interpolating between Kantorovich OT ($\alpha=0$) and pure GW ($\alpha=1$).
\label{eq:fused-gw}%
\label{def:fused-gw}%
GW inherits the same mass-balance limitations as linear OT, so \emph{unbalanced GW}~\citep{sejourne2023the-unbalanced-gromov} introduces tensorized KL penalties that match the quadratic structure of the GW integrand.
\label{eq:ot-uqeot}%
\label{def:unbalanced-gw}%

For deterministic maps, the \emph{Gromov--Monge} problem minimizes the pairwise-distance mismatch (the \emph{distortion}) over all measure-preserving maps:
\begin{equation}
\label{eq:gromov-monge-problem}
\inf_{T:\,T\sharp\mu=\nu}\; \int_{\mathcal{X}\times\mathcal{X}} \tfrac{1}{2}\bigl|c_\mathcal{X}(\*x,\*x') - c_\mathcal{Y}(T(\*x),T(\*x'))\bigr|^2 \,\diff\mu(\*x)\,\diff\mu(\*x').
\end{equation}
These GW formulations are central to GENOT (Chapter~\ref{chap:genot}) for learning stochastic couplings across incomparable spaces, and to the Gromov--Monge gap (Chapter~\ref{chap:gromov-monge-gap}) for measuring the quality of geometry-preserving maps.
\label{sec:single-cell-bio-intro}

All formulations above---Monge, Kantorovich, entropic, unbalanced, and Gromov--Wasserstein---are defined for general (possibly continuous) measures.
In practice, we observe only finite samples $\hat\mu_n$ and $\hat\nu_n$, and efficient discrete solvers exist: Sinkhorn for entropic OT, unbalanced Sinkhorn for unbalanced OT, and alternating linearization with Sinkhorn for GW.
These solvers return coupling matrices $\mathbf{P}^\star \in \R^{n\times n}_+$ defined on the training samples---but they do not generalize to new data.

\paragraph{The amortization problem.}
Consider a biologist who sequences 10,000 cells before and after drug treatment.
Single-cell sequencing is \emph{destructive}: measuring a cell destroys it, so the same cell cannot be observed both before and after treatment.
The two populations are therefore unpaired, and the biologist seeks to understand \emph{who could have become who}---which pre-treatment cell transitions to which post-treatment state.
She runs Sinkhorn and obtains a coupling $\mathbf{P}^\star \in \R^{10^4 \times 10^4}$ on her training data.
The next day, she sequences 500 new untreated cells.
To predict their post-treatment states, she needs a \emph{function} that transports new points, not a matrix defined on yesterday's data.
Re-solving from scratch is expensive; heuristic out-of-sample extensions such as barycentric projection offer no optimality guarantee.
The same amortization problem appears elsewhere: image-to-image translation trains on finite unpaired sets but must map new test images at inference; generative pipelines learn a distribution once and then draw fresh samples at test time.

What she needs is an \emph{amortized} solution: a neural network $T_\theta$ (or a conditional generator $\pi_\theta(\cdot \mid \*x)$) that, once trained on the original data, transports any new point at negligible cost.
This is the \emph{neural OT paradigm}: train a neural network to approximate the solution of an OT problem so that transport generalizes to unseen data.

\paragraph{Single-cell biology as a running example.}
\label{sec:single-cell-bio}
Single-cell biology serves as the primary application domain for three of the four thesis contributions, and we will use it as a running example throughout this introduction.
Modern single-cell technologies measure the molecular state of individual cells at unprecedented resolution, but each technology produces a different feature space: scRNA-seq yields gene-expression vectors in $\R^{20{,}000}$, CITE-seq yields protein-abundance vectors in $\R^{200}$, and ATAC-seq yields chromatin-accessibility profiles in $\R^{100{,}000}$.
The data are high-dimensional, inherently unpaired (since sequencing destroys the cell), and subject to mass imbalance (cells die and proliferate between conditions)---a combination that exercises every OT formulation discussed above.
As we move through the challenges below, each new complication (general costs, mass imbalance, incomparable spaces, geometry preservation) will be grounded in a concrete biological scenario.

\paragraph{Three design choices.}
Three questions follow immediately for the neural OT paradigm.

The first is \emph{what to parameterize}.
A deterministic map $T_\theta : \mathcal{X} \to \mathcal{Y}$ is appropriate when a single output suffices---for instance, predicting the most likely post-treatment cell state from its baseline measurement.
A stochastic conditional $\pi_\theta(\cdot \mid \*x)$ is needed when the transport is genuinely multi-modal---a progenitor cell that may differentiate into several descendant types.
A dual potential $\varphi_\theta$ from which the transport is recovered via $T_\theta = \nabla \varphi_\theta$ is the approach taken by ICNN-based methods, but it restricts both the cost function and the network architecture.
This thesis uses all three: direct maps in Chapters~\ref{chap:monge-gap} and~\ref{chap:unbalanced-monge}, conditional flows in Chapter~\ref{chap:genot}, and direct maps again (as VAE encoders/decoders) in Chapter~\ref{chap:gromov-monge-gap}.

The second is \emph{what loss to optimize}.
A Kantorovich dual objective leverages the variational formulation of OT but requires saddle-point optimization, which is notoriously unstable in high dimensions.
A distributional matching loss (such as the Sinkhorn divergence $S_{c,\varepsilon}$) combined with a regularity penalty is more stable but may not enforce OT optimality on its own.
A flow-matching regression against pre-computed coupling conditionals is simulation-free and scalable, but requires a discrete solver call at each training step to produce the coupling.
Each choice entails a different computational trade-off.

The third, and most consequential for this thesis, is \emph{what inductive bias to enforce}---how to ensure the network produces solutions that respect the structure of optimal transport, rather than merely fitting the data distribution.
Most existing methods enforce OT structure through the \emph{architecture}---for instance, constraining the network to be input-convex so that Brenier's theorem applies.
This thesis pursues the alternative: \emph{encode OT structure in the objective, not the architecture.}

\introdivider

\subsection*{The challenges and the thesis approach}

This thesis develops neural methods that address four progressively harder challenges in learning OT solutions.
In each case, we encode the relevant OT constraint in the \emph{training objective} rather than the architecture, yielding methods that are flexible, modular, and applicable to a broad class of problems.

\begin{challengebox}
\paragraph{Challenge 1: Learning Monge maps for any cost.}
\label{subsec:brenier}
The first challenge is the most fundamental: given two distributions $\mu$ and $\nu$, learn a transport map $T_\theta$ for any ground cost $c$, using any neural architecture.
The dominant approach in neural OT is to enforce structure through the \emph{architecture}: Brenier's theorem motivates parameterizing the potential with an input-convex neural network (ICNN)~\citep{amos2017input,makkuva2020optimal,korotin2021wasserstein,bunne2021learning}, but this ties the method to the quadratic cost, restricts expressivity, and introduces optimization pathologies.
The Kantorovich dual%
\label{eq:ot-kantorovich-dual}%
\label{prop:kantorovich-dual}%
\label{subsec:duality}%
\ provides an alternative~\citep{korotin2022wasserstein}, but min-max optimization is unstable in high dimensions.
Regularization-based approaches~\citep{rout2022generative,fan2022scalable} push neural maps toward OT optimality but lack a precise variational characterization.
In practice, a biologist predicting drug responses for cells profiled by a novel assay needs a method that works for any cost function reflecting the biology---not just the squared Euclidean.

\challengequestion{Can we learn Monge maps for any ground cost, with any architecture, without the instability of saddle-point optimization?}
\challengeanswer{Chapter~\ref{chap:monge-gap} answers this with the \emph{Monge gap}: a single regularizer, defined for any ground cost, that is nonnegative and vanishes when the map is an optimal Monge map---with optimality transferring from the reference measure to any measure with smaller support.}
\end{challengebox}

\begin{challengebox}
\paragraph{Challenge 2: Handling mass imbalance.}
Suppose our biologist applies the Monge gap to predict drug responses.
The map looks reasonable---but 10\% of the pre-treatment cells are dying and have no biological counterpart in the post-treatment population.
Balanced OT forcibly matches these dying cells to the nearest available targets, distorting the transport for the remaining 90\%.
The Monge gap solves the first challenge, but it assumes balanced transport: $T\sharp\mu = \nu$.
In the biological setting described above, this assumption fails: cells die and proliferate between conditions, so forcing balanced transport distorts the learned map by wasting capacity on spurious correspondences.
Prior neural methods for unbalanced transport~\citep{yang2019scalable,korotin2023neural} add penalty terms to their respective losses but lack a clean theoretical connection between unbalanced and balanced formulations.
None provide a theoretical reduction that would allow \emph{any} balanced neural OT method---be it based on ICNNs, dual potentials, gap regularizers, or flow matching---to handle unbalancedness without modification to its core algorithm.

\challengequestion{Is there a way to wrap unbalancedness around any existing balanced method?}
\challengeanswer{Chapter~\ref{chap:unbalanced-monge} proves that unbalanced OT reduces to balanced OT between optimally reweighted measures---a modular result that wraps around any balanced solver without modification.}
\end{challengebox}

\begin{challengebox}
\paragraph{Challenge 3: Stochastic transport across incomparable spaces.}
\label{sec:neural-param-ot}
The first two challenges learn deterministic maps in comparable spaces.
Now suppose our biologist upgrades her experiment: pre-treatment cells are profiled by RNA-seq ($\R^{20{,}000}$), while post-treatment cells are characterized by a different technology---protein abundance in $\R^{200}$.
One cannot subtract a protein vector from a gene-expression vector, so the cost $c(\*x,\*y) = \|\*x-\*y\|^2$ is no longer meaningful and the Gromov--Wasserstein formulation~\eqref{eq:gromov-wasserstein-problem} is needed.
Moreover, a progenitor cell may differentiate into multiple descendant types---capturing this branching requires a \emph{distribution} $\pi_\theta(\cdot \mid \*x)$ rather than a point prediction $T_\theta(\*x)$.
No prior neural method learned GW couplings, let alone stochastic ones with per-source-point uncertainty.
All existing flow-matching and bridge-matching methods learn a \emph{single} flow from source to target; they do not learn the per-source-point conditional distributions of the OT coupling.

\challengequestion{Can we build a single neural framework that handles the entire OT family, produces genuine stochastic transport, and generalizes to unseen inputs?}
\challengeanswer{Chapter~\ref{chap:genot} answers this with GENOT: conditional flow matching driven by entropic OT and GW solvers, covering balanced, unbalanced, linear, and quadratic formulations in a single codebase.}
\end{challengebox}

\begin{challengebox}
\paragraph{Challenge 4: Geometry preservation as a learning signal.}
At this point, the thesis has developed tools for learning flexible maps (Chapter~\ref{chap:monge-gap}), handling mass imbalance (Chapter~\ref{chap:unbalanced-monge}), and learning stochastic couplings across incomparable spaces (Chapter~\ref{chap:genot}).
In each case, OT was used as a \emph{tool} for aligning distributions: given two distributions, find the transport between them.
The final challenge shifts perspective entirely.
What if the geometry-preserving principle that underlies Gromov--Wasserstein could itself serve not as an alignment tool, but as a stand-alone \emph{learning signal} for representation learning?

The motivation comes from a recent theoretical insight: \citet{horan2021when} proved that if an encoder from data space to latent space preserves distances and angles locally (is a local isometry), the resulting representation is disentangled under mild assumptions on the data-generative process.
This suggests that OT-based geometry preservation---which formalizes how well a map respects pairwise structure---could serve as a learning signal for discovering structured representations.
Prior work operationalized this through Jacobian regularizers~\citep{lee2022regularized} or naive distortion penalties~\citep{nakagawa2023gromovwasserstein}.
But naive distortion assumes that a perfectly geometry-preserving map exists---unrealistic when projecting from $\R^{20{,}000}$ to $\R^{10}$.
Worse, when the distortion penalty is too strong, it conflicts with prior matching in the VAE: the encoder cannot simultaneously match a factorized Gaussian prior and preserve all pairwise distances from the data manifold.

\challengequestion{Can OT-inspired geometry preservation drive the discovery of structured representations?}
\challengeanswer{Chapter~\ref{chap:gromov-monge-gap} introduces the Gromov--Monge gap: a debiased distortion regularizer that penalizes only the \emph{excess} distortion above the optimal baseline, resolving the conflict with prior matching.}
\end{challengebox}

\paragraph{The common thread.}
In each contribution, the key principle is the same: \emph{encode OT structure in the training objective, not the architecture.}
The Monge gap penalizes deviation from transport optimality for any cost.
The unbalanced reduction encodes mass reweighting in a learned objective that wraps around any balanced solver.
GENOT uses entropic OT couplings as the training signal for conditional flows, handling the full family of OT formulations.
The Gromov--Monge gap penalizes excess distortion above the optimal baseline, providing a geometry-preservation signal for representation learning.
This loss-level approach is more flexible than architectural constraints: it applies to arbitrary costs, arbitrary networks, and can be combined with any fitting loss or training paradigm.

\subsection*{The OT problem landscape}
\label{subsec:ot-landscape}
\label{sec:contributions}

The OT formulations introduced above span a rich landscape along three axes: \emph{map versus plan} (deterministic transport via Monge~\eqref{eq:ot-monge} versus stochastic coupling via Kantorovich~\eqref{eq:ot-kantorovich}), \emph{balanced versus unbalanced} marginals (exact mass preservation versus soft penalties~\eqref{eq:ot-uleot}), and \emph{comparable versus incomparable} spaces (cross-domain cost versus intra-domain geometry alignment~\eqref{eq:gromov-wasserstein-problem}).
\Cref{tab:ot-landscape} maps each formulation to the thesis chapter that develops a neural solver for it.

Two computational tools are shared across contributions.
The \emph{Sinkhorn divergence} $S_{c,\varepsilon}$~\eqref{eq:sinkhorn-divergence} serves as the distributional fitting loss in the Monge gap and unbalanced chapters.
\emph{Flow matching}~\citep{lipman2023flow}---a simulation-free training paradigm for continuous normalizing flows, where a neural velocity field is regressed against target velocities along linear interpolants between paired samples---provides the generative backbone for GENOT and is used as a balanced solver in the unbalanced chapter.
When the training pairs $(\*x_0, \*x_1)$ are selected via a mini-batch OT coupling, \emph{OT-guided} flow matching~\citep{tong2024improving,pooladian2023multisample} produces shorter training paths and smoother velocity fields, leading to faster convergence.
\label{sec:flow-matching}
\label{sec:computational-ot-practice}
\label{eq:flow-matching-loss-intro}

We now describe each contribution in detail.

\begin{table}[t]
\centering
\rowcolors{2}{MidnightBlue!4}{white}
\begin{tabular*}{\textwidth}{@{\extracolsep{\fill}} l c c c l c @{}}
\toprule
\textbf{OT formulation} & \textbf{Output} & \textbf{Balanced} & \textbf{Spaces} & \textbf{Neural solver} & \textbf{Ch.} \\
\midrule
Monge & Map & Yes & Same & Monge Gap & \ref{chap:monge-gap} \\
Entropic Kantorovich & Plan & Yes & Same & GENOT & \ref{chap:genot} \\
Unbalanced Monge & Map & No & Same & Learned reweight. & \ref{chap:unbalanced-monge} \\
Unbalanced Kantorovich & Plan & No & Same & U-GENOT & \ref{chap:genot} \\
Gromov--Wasserstein & Plan & Both & Cross & GENOT & \ref{chap:genot} \\
Fused GW & Plan & Both & Cross & GENOT & \ref{chap:genot} \\
Gromov--Monge & Map & -- & Cross & GMG & \ref{chap:gromov-monge-gap} \\
\bottomrule
\end{tabular*}
\rowcolors{0}{}{}
\caption[The OT problem landscape and neural solvers developed in this thesis]{The OT problem landscape and the neural solvers developed in this thesis.}
\label{tab:ot-landscape}
\end{table}


\introdivider

\paragraph{Contributions at a glance.}
The thesis makes four contributions, developed in a progressive sequence (see \Cref{tab:ot-landscape} for a summary of the OT landscape and the neural solvers each contribution develops).
First, we introduce the \emph{Monge gap} (Chapter~\ref{chap:monge-gap}), a cost-agnostic regularizer for learning Monge maps with any neural architecture.
Second, we extend neural Monge maps to \emph{unbalanced} settings (Chapter~\ref{chap:unbalanced-monge}) via a modular reduction to balanced transport between learned reweighted measures.
Third, we move from deterministic maps to \emph{stochastic} couplings with GENOT (Chapter~\ref{chap:genot}), a conditional flow-matching framework that handles the full family of (fused, unbalanced) entropic OT and GW formulations.
Fourth, we show that OT-inspired \emph{geometry preservation} can drive unsupervised disentangled representation learning via the Gromov--Monge gap (Chapter~\ref{chap:gromov-monge-gap}).

\subsection*{Chapter~\ref{chap:monge-gap}. The Monge gap: flexible Monge maps for any cost}

\begin{contribheader}{}{}
\textbf{The Monge Gap: A Regularizer to Learn All Transport Maps.}\quad
\underline{T.~Uscidda}, M.~Cuturi.\quad \emph{ICML 2023.}\quad
\textnormal{A cost-agnostic regularizer for learning Monge maps with any neural architecture, without convexity constraints or saddle-point optimization.}
\end{contribheader}

The Monge problem~\eqref{eq:ot-monge} has two parts: (i) fitting the marginal constraint $T\sharp\mu \approx \nu$, and (ii) minimizing the averaged displacement cost.
A natural approach is to dualize the marginal constraint with a Lagrange multiplier $\lambda$ and solve $\min_T \lambda\,\Delta(T\sharp\mu, \nu) + \int c(\*x, T(\*x))\,\diff\mu(\*x)$.
But this creates an intrinsic trade-off: as $\lambda$ decreases to focus on displacement cost, the marginal fit degrades; only $\lambda \to \infty$ recovers the Monge problem exactly~\citep{gazdieva2022unpaired}.
The displacement cost term itself provides no incentive to fit the marginals---it merely encourages the map to move mass as little as possible, which can collapse the output distribution.

The Monge gap resolves this trade-off by replacing the raw displacement cost with a \emph{debiased} version.
\label{def:monge-gap-intro}For a ground cost $c$ and a reference measure $\rho$, the \emph{Monge gap} of a map $T$ is the difference between the cost $T$ incurs and the cheapest cost achievable by any map with the same marginals:
\begin{equation}
\label{eq:monge-gap-intro}
\mathcal{M}_\rho^c(T) \;:=\; \int_\mathcal{X} c\bigl(\*x, T(\*x)\bigr)\,\diff\rho(\*x) \;-\; W_c(\rho, T\sharp\rho).
\end{equation}
The Monge gap is nonnegative by construction (since $T$ itself is a feasible map from $\rho$ to $T\sharp\rho$), and vanishes when $T$ is an optimal Monge map between $\rho$ and $T\sharp\rho$.
In the discrete setting, it reduces to the violation of $c$-cyclical monotonicity measured on sampled point pairs.
For the quadratic cost $c(\*x,\*y) = \|\*x-\*y\|^2$, the Monge gap is convex and Lipschitz continuous on $L_2(\rho)$, with constants depending on the second-moment structure of $\rho$.
When $\rho$ is absolutely continuous, its zero set is precisely the set of gradients of convex functions---recovering Brenier's theorem as a special case.

The learning principle combines any distributional divergence $\mathcal{D}$ (we use the Sinkhorn divergence $S_{c,\varepsilon}$) with the Monge gap as a regularizer:
\begin{equation}
\label{eq:monge-gap-learning-intro}
\min_\theta \quad S_{c,\varepsilon}(T_\theta\sharp\mu, \nu) \;+\; \lambda\,\mathcal{M}_\rho^c(T_\theta),
\end{equation}
where $\lambda > 0$ controls the regularization strength.
The first term pushes the neural map $T_\theta$ to transport $\mu$ to $\nu$; the second ensures it does so cost-efficiently.
Any neural architecture can be used---no convexity constraints, no ICNNs, no cost-specific structure.
The Monge gap can be estimated from samples using entropic OT, yielding a differentiable estimator suitable for gradient-based training.

What happens at the level of gradients?
The gradient of the entropic Monge gap reveals an intuitive mechanism: it involves the optimal coupling between $\rho$ and $T_\theta\sharp\rho$, so that gradient steps push the induced assignment toward cyclical monotonicity one mini-batch at a time~\citep{uscidda2023monge}.

For translation-invariant costs $c(\*x,\*y) = h(\*x-\*y)$ with $h$ strictly convex, the optimal map has the explicit form $T^\star(\*x) = \*x - \nabla h^\star(\nabla\varphi^\star(\*x))$ (see \Cref{chap:ot-background}).
The Monge gap exploits this by parameterizing $T_\theta(\*x) = \*x - \nabla h^\star(F_\theta(\*x))$ with a neural network $F_\theta$ and adding a conservativity penalty that encourages $F_\theta$ to approximate a gradient field.
This structured parameterization interpolates between the fully flexible approach (arbitrary MLP) and the fully constrained one (ICNN with enforced convexity).

On the benchmark suite of~\citet{korotin2021wasserstein}---Gaussian mixtures in dimensions $2$ through $256$---the Monge gap matches ICNN-based methods in unexplained variance ($\mathrm{BW\text{-}UVP}$) while using a standard MLP with no convexity constraints, eliminating the need for expensive projected-gradient or penalized training.
On nine single-cell scRNA-seq perturbation prediction tasks from~\citet{bunne2021learning}---where the goal is to predict each cell's post-treatment state from its baseline gene-expression profile---the Monge gap outperforms all baselines including ICNNs, demonstrating that the added architectural flexibility translates to improved biological predictions.
The approach also handles non-Euclidean ground costs---geodesic distances on the sphere, $\ell_p$ norms with $p\neq 2$---that ICNN methods cannot address, since the Brenier characterization is specific to the quadratic cost.
A biologist predicting how each untreated cell will respond to a drug needs exactly this: a map from the pre-treatment distribution to the post-treatment distribution, evaluated at new cells not seen during training.
The Monge gap provides such a map for any ground cost, not just the squared Euclidean.
This work establishes the core principle of the thesis: \emph{encode OT structure in the loss, not the architecture}.

\subsection*{Chapter~\ref{chap:unbalanced-monge}. Unbalanced neural Monge maps via learned reweighting}

\begin{contribheader}{}{}
\textbf{Unbalancedness in Neural Monge Maps Improves Unpaired Domain Translation.}\quad
L.~Eyring$^*$, D.~Klein$^*$, \underline{T.~Uscidda}$^*$, G.~Palla, N.~Kilbertus, Z.~Akata, F.~Theis.\quad \emph{ICLR 2024.}\quad
\textnormal{A modular reduction from unbalanced to balanced transport via learned reweighting, wrapping around any existing balanced neural solver.}
\end{contribheader}

\label{subsec:unbalanced}
The Monge gap from the preceding chapter provides a flexible, cost-agnostic regularizer for learning transport maps.
But it assumes balanced transport: $T_\theta\sharp\mu = \nu$ up to the tolerance of the fitting loss.
What happens when mass is not conserved?
Cell populations grow and die between time points, datasets contain class imbalance, and outliers contaminate real data.
Forcing balanced transport on such data distorts the learned map: the transport wastes capacity on spurious correspondences, mapping outlier source points to arbitrary targets rather than acknowledging that they have no counterpart.

In single-cell biology, unbalancedness is the norm: \citet{schiebinger2019optimal} used unbalanced transport to model cell proliferation and death during developmental trajectories, and perturbation experiments routinely exhibit differential survival across cell populations.
Prior neural methods~\citep{yang2019scalable,korotin2023neural} add ad-hoc penalty terms to their respective losses but provide no theoretical reduction that would allow \emph{any} balanced neural OT method to handle unbalancedness without modification to its core algorithm.

The key theoretical insight is that the optimal unbalanced coupling equals the optimal \emph{balanced} coupling between optimally reweighted measures $\tilde\mu = \eta \cdot \mu$ and $\tilde\nu = \xi \cdot \nu$, where the reweighting functions are determined by the dual potentials of the unbalanced problem.%
\label{prop:unbalanced-rebalancing-intro}
This is a clean, modular result: it reduces unbalanced Monge map learning to balanced Monge map learning between reweighted measures.
The resulting algorithm \emph{jointly} learns two components: the reweighting functions $\eta_\theta, \xi_\theta$ (estimated from the discrete unbalanced Sinkhorn solver) and a balanced transport map between $\eta_\theta\cdot\mu$ and $\xi_\theta\cdot\nu$ (using any existing method---the Monge gap, ICNNs, flow matching, or any future balanced method):
\begin{equation}
\label{eq:unbalanced-learning-intro}
\min_{\theta,\, \eta,\, \xi} \quad \mathcal{D}\bigl(T_\theta\sharp (\eta\cdot\mu),\; \xi\cdot\nu\bigr) + \lambda\,\mathcal{R}(T_\theta) + \text{marginal penalties on } \eta, \xi.
\end{equation}
The learned reweightings are interpretable: they assign low weights to outliers and high weights to well-matched regions, revealing which parts of the data participate in transport.
The approach wraps around \emph{any} balanced neural OT method---including the Monge gap, ICNNs, and flow matching---making it fully modular~\citep{eyring2024unbalancednessneuralmongemaps}.
In the experiments, the reweighting scheme is combined with three different balanced solvers: OT-ICNN for trajectory inference, OT-MG (the Monge gap) for perturbation prediction, and OT-FM (flow matching) for image translation.
The fact that the same reduction improves all three solvers, without any solver-specific modification, confirms the modularity of the approach.

What does the reweighting look like in practice?
We demonstrate this on three experimental settings that illustrate different failure modes of balanced transport.
On pancreatic $\beta$-cell development trajectory inference from scRNA-seq data, UOT-ICNN correctly predicts cell lineage transitions that balanced OT-ICNN misclassifies, particularly for the Ngn3 EP progenitor population---an intermediate state with high proliferation and death rates that violate mass conservation.
On CelebA $256\times 256$ unpaired image translation with deliberate class imbalance (e.g., male-to-female translation where one class is artificially under-represented), UOT-FM preserves identity-specific attributes---glasses, hair color, facial structure---that balanced FM distorts by attempting to match out-of-class examples.
The learned reweighting functions provide interpretable diagnostics: they assign near-zero weights to out-of-distribution samples, effectively performing soft outlier detection as a byproduct of the transport optimization.
On single-cell perturbation prediction, the reweighting down-weights unresponsive cell types that would otherwise act as distractors for the transport map.
The biological interpretation is clear: not all cell populations participate equally in the drug response, and the learned reweighting recovers this heterogeneity as a byproduct of transport optimization.
In all settings, the unbalanced extension improves both quantitative metrics and qualitative interpretability, confirming that accounting for mass imbalance is essential for faithful transport.

\subsection*{Chapter~\ref{chap:genot}. GENOT: stochastic transport across different spaces}

\begin{contribheader}{}{}
\textbf{GENOT: Entropic (Gromov) Wasserstein Flow Matching with Applications to Single-Cell Genomics.}\quad
D.~Klein$^*$, \underline{T.~Uscidda}$^*$, F.~Theis, M.~Cuturi.\quad \emph{NeurIPS 2024.}\quad
\textnormal{Conditional flow matching driven by entropic OT and GW (unbalanced) solvers, notably providing the first neural estimator of Gromov--Wasserstein couplings.}
\end{contribheader}

\label{sec:flow-matching-ch}
Challenge~3 identified the twin limitations of the preceding contributions: deterministic maps cannot capture branching cell fates, and cross-domain costs do not exist when source and target live in incomparable feature spaces.
Discrete GW solvers~\citep{peyre2016gromov} return coupling matrices on training data but do not generalize to new inputs.
Standard flow matching~\citep{lipman2023flow} and bridge matching~\citep{shi2023diffusion} learn a single global flow---they do not learn the per-source-point conditional distributions that the coupling encodes.

GENOT addresses both limitations simultaneously by learning the \emph{conditional distributions} of entropic OT couplings using conditional flow matching~\citep{klein2024genotentropicgromovwasserstein}.

\paragraph{The GENOT framework.}
GENOT builds on flow matching (\Cref{sec:flow-matching}) but differs fundamentally from OT-paired flow matching and from bridge matching.
OT-paired flow matching~\citep{tong2024improving,pooladian2023multisample} uses mini-batch OT to select training pairs $(\*x_0, \*x_1)$ and then applies standard (unconditional) flow matching---it learns a single flow from source to target.
GENOT uses the \emph{full entropic coupling}---including its conditional distributions $\pi^\star_\varepsilon(\cdot \mid \*x)$---as the training signal.
For each source point $\*x$, GENOT trains a \emph{conditional} flow that maps noise to samples from $\pi^\star_\varepsilon(\cdot \mid \*x)$.
This enables three capabilities beyond standard OT-paired flow matching: (i)~learning genuinely stochastic transport with multimodal conditionals, (ii)~handling Gromov--Wasserstein objectives where source and target live in incomparable spaces, and (iii)~extending to unbalanced settings where mass is not conserved.

Concretely, for each source point $\*x$, a neural vector field $v_{t,\theta}(\cdot \mid \*x)$ defines a conditional flow $\phi_1(\cdot \mid \*x)$ that maps noise $\*z \sim \rho$ to a sample from the coupling conditional $\pi^\star_\varepsilon(\cdot \mid \*x)$.
While $\*x \in \mathcal{X} \subset \R^p$, the flow operates on the target space $\R^q \supset \mathcal{Y}$---meaning GENOT can map across spaces of different dimensions, which is essential for the GW setting where $p \neq q$.
The training objective is simulation-free:
\begin{equation}
\label{eq:genot-loss-intro}
\mathcal{L}_{\mathrm{GENOT}}(\theta) = \mathbb{E}_{t,\, Z\sim\rho,\, (X,Y)\sim\pi^\star_\varepsilon}\bigl[\|v_{t,\theta}\bigl([Z,Y]_t \mid X\bigr) - (Y - Z)\|^2\bigr],
\end{equation}
where $(X,Y)$ are sampled from the discrete entropic coupling computed on each mini-batch.
By swapping the discrete solver, GENOT instantiates neural versions of balanced and unbalanced entropic OT (GENOT, U-GENOT), Gromov--Wasserstein~\eqref{eq:gromov-wasserstein-problem}, and fused GW---providing the first neural estimator of (fused) GW couplings.

A key property is coupling preservation: since GENOT learns each conditional $\pi^\star_\varepsilon(\cdot \mid \*x)$ independently via flow matching, it preserves the coupling structure for \emph{any} cost and \emph{any} OT formulation.
This stands in contrast to OT-paired flow matching~\citep{tong2024improving,pooladian2023multisample}, which learns a single unconditional flow and only preserves couplings that are optimal for a convex translation-invariant cost $c(\*x,\*y) = h(\*x-\*y)$~\citep{liu2023flow}.
GENOT's coupling-preservation guarantee holds for arbitrary costs---including the intra-domain costs that define the GW problem---because the conditional flow is trained on samples from the discrete coupling without assuming any specific cost structure.

The framework is general: by swapping the discrete solver, GENOT instantiates all four formulations from a single codebase.
Crucially, GENOT extends to the unbalanced setting by leveraging the rebalancing principle from Chapter~\ref{chap:unbalanced-monge}: the unbalanced entropic coupling is decomposed into reweighting functions and a balanced coupling, and the conditional flow is trained on the balanced part while the reweightings are learned jointly.
This yields U-GENOT, which handles mass creation and destruction in the stochastic, potentially cross-domain setting---combining the insights of Chapters~\ref{chap:unbalanced-monge} and~\ref{chap:genot}.
It covers four rows of \Cref{tab:ot-landscape} at once and provides (to our knowledge) the first neural estimator of (fused) Gromov--Wasserstein couplings.
Moreover, the method handles non-differentiable costs (e.g., geodesic distances on data manifolds estimated via shortest paths), since only the discrete solver needs to evaluate the cost function, not the neural flow.

We evaluate GENOT on four experimental settings that exercise different formulations.
On the entropic OT benchmark of~\citet{gushchin2024entropic}---Gaussian mixtures in dimensions $2$ to $128$ at three regularization levels---GENOT ranks first in both $\mathrm{BW\text{-}UVP}$ and conditional $\mathrm{BW\text{-}UVP}$ metrics across all settings, confirming that the conditional flow faithfully reproduces the entropic coupling structure.
For cross-modality single-cell alignment (ATAC-seq to RNA-seq), the fused GW variant GENOT outperforms discrete GW baselines while generalizing to unseen cells at test time.
On drug-response prediction, GENOT provides built-in uncertainty quantification through the spread of the conditional distribution: the variance of $\pi_\theta(\cdot \mid \*x)$ correlates with prediction difficulty, offering a principled confidence estimate without auxiliary calibration.
The stochastic conditionals naturally capture branching cell fates---a progenitor cell differentiating into multiple descendant types---with the coupling conditional quantifying the uncertainty over outcomes, which deterministic maps cannot represent.

The OT-guided flow matching framework developed in this chapter has had significant downstream impact.
\citet{klein2025cellflow} extended it into CellFlow, a large-scale biological tool published in \emph{Nature Methods} (2026), that models single-cell phenotypic responses to complex perturbations by conditioning on perturbation embeddings---enabling virtual screening of thousands of conditions from limited training data.

\subsection*{Chapter~\ref{chap:gromov-monge-gap}. The Gromov--Monge gap: geometry preservation as a learning signal}

\begin{contribheader}{}{}
\textbf{Disentangled Representation Learning with the Gromov--Monge Gap.}\quad
\underline{T.~Uscidda}$^*$, L.~Eyring$^*$, D.~Klein, K.~Roth, F.~Theis, Z.~Akata, M.~Cuturi.\quad \emph{ICLR 2025.}\quad
\textnormal{A debiased distortion regularizer for VAEs that penalizes excess geometry distortion, improving disentanglement without conflicting with prior matching.}
\end{contribheader}

\label{sec:key-tools}
The Monge gap, its unbalanced extension, and GENOT all use OT as a \emph{tool}: given two distributions, find the transport between them.
Each addresses a different aspect of the problem---flexible map learning, mass imbalance, stochastic coupling estimation---but the goal is always to transport one distribution to another.
The final contribution shifts perspective entirely: rather than using geometry preservation to align known distributions, we ask whether it can itself drive \emph{representation learning}.

The motivation comes from a recent theoretical insight.
\citet{horan2021when} proved that if an encoder from data space to latent space preserves distances and angles locally (is a local isometry), the resulting representation inherits the factorial structure of the data-generative process---in other words, local isometry is a sufficient condition for disentanglement under mild assumptions.
This suggests that OT-based geometry preservation, which formalizes how well a map respects pairwise structure, could serve as a learning signal for discovering structured representations.

The connection between geometry preservation and representation quality has been explored from several angles.
\citet{lee2022regularized} proposed Jacobian-based regularizers that encourage local isometry in autoencoders.
\citet{nakagawa2023gromovwasserstein} introduced a global distortion loss inspired by GW distances.
Contrastive learning methods~\citep{chen2020simple} promote geometry preservation implicitly by encouraging nearby points to remain nearby in representation space, but without the variational structure that OT provides.
The OT perspective provides a complementary, variational formalization with provable convexity properties and a well-characterized set of minimizers.

But there is a subtlety: projecting from $\R^{20{,}000}$ to $\R^{10}$ necessarily introduces distortion.
Naive distortion penalties~\citep{nakagawa2023gromovwasserstein} assume that a perfectly geometry-preserving map exists, which is generally false.
We need a \emph{debiased} notion of distortion that corrects for the unavoidable baseline.

\label{def:gmg-intro}The \emph{Gromov--Monge gap} (GMG) of a map $T$, for intra-domain costs $c_\mathcal{X}, c_\mathcal{Y}$ and reference measure $\rho$, measures the excess distortion above the optimal baseline:
\begin{equation}
\label{eq:gmg-intro}
\mathcal{GM}_\rho^{c_\mathcal{X}, c_\mathcal{Y}}(T) \;:=\; \mathcal{D}_\rho(T) \;-\; GW_{c_\mathcal{X}, c_\mathcal{Y}}(\rho, T\sharp\rho),
\end{equation}
where $\mathcal{D}_\rho(T)$ is the distortion of $T$ and $GW_{c_\mathcal{X}, c_\mathcal{Y}}(\rho, T\sharp\rho)$ is the minimum distortion achievable by any coupling between $\rho$ and $T\sharp\rho$.
The GMG is nonnegative (since the coupling $(\mathrm{Id}, T)\sharp\rho$ is feasible for the GW problem between $\rho$ and $T\sharp\rho$) and vanishes when $T$ is a Gromov--Monge map between $\rho$ and $T\sharp\rho$---not when $T$ is perfectly isometric, but when no other map (or coupling) with the same output distribution achieves lower distortion.
It operates as a \emph{debiased distortion}: when a zero-distortion map exists, the GMG equals the raw distortion; when it does not, the GMG subtracts the unavoidable baseline, avoiding the over-penalization that plagues naive distortion regularization~\citep{uscidda2025disentangledrepresentationlearninggromovmonge}.

We prove that the GMG is weakly convex for the squared Euclidean and cosine-similarity costs, with explicit weak-convexity constants.
A surprising feature of these constants is that they \emph{decrease} in high dimensions: the weak-convexity modulus scales inversely with the ambient dimension, so the GMG becomes a better-behaved regularizer precisely when the dimensionality gap between data and latent space is large---the regime where geometry preservation is most difficult and most needed.
We also establish a support monotonicity property: if the GMG vanishes on a reference measure $\rho$, it vanishes on any measure $s$ with $\mathrm{Spt}(s)\subseteq\mathrm{Spt}(\rho)$, so that optimality on a sufficiently rich reference implies optimality on all sub-distributions.

Does the GMG actually improve disentanglement in practice?
Integrated into VAE training as an encoder or decoder regularizer, it consistently improves disentanglement metrics (DCI-D) across four standard benchmarks---dSprites, Shapes3D, SmallNORB, and Cars3D.
A notable finding is the role of the intra-domain cost: angle preservation (cosine similarity) outperforms distance preservation (squared Euclidean), confirming that weaker geometric constraints---preserving directions rather than exact distances---are more effective for disentanglement, where the relative orientation of factors matters more than their absolute scale.
Regularizing the decoder yields better disentanglement than regularizing the encoder, aligning with the intuition that the decoder's geometry directly shapes the latent manifold structure.
The GMG and KL regularization target complementary aspects: KL ensures distributional alignment with the prior, while the GMG ensures geometric fidelity of the mapping.
This complementarity suggests that geometry preservation is not merely an alternative to distributional regularization but a genuinely orthogonal learning signal---one rooted in the structure of the transport problem rather than the statistics of the marginals.

The GMG mirrors the structure of the Monge gap from Chapter~\ref{chap:monge-gap}: both are suboptimality gaps that compare a map's cost against the optimal cost for the same marginals.
The Monge gap measures excess displacement cost; the GMG measures excess distortion.
Both are nonnegative by construction, vanish at Monge (resp.\ Gromov--Monge) optimality, and can be estimated from samples using entropic solvers.
This structural parallel confirms the thesis's overarching principle: encoding variational OT gaps in the training loss provides principled, cost-agnostic regularizers for neural network training.
A surprising finding is that the GMG enables decoder-free disentanglement: replacing the reconstruction loss with a GMG regularizer on the encoder alone can achieve competitive disentanglement without any decoder, suggesting that geometry preservation carries sufficient information about the latent structure.


\introdivider

\subsection*{Summary and thesis organization}
\label{sec:organization}

Across these four contributions, the thesis demonstrates that explicitly encoding the variational and geometric principles of OT---through gap-based regularizers, learned reweightings, and geometry-driven objectives---yields neural OT methods that are both principled and practical.
The Monge gap and the Gromov--Monge gap provide cost-agnostic regularizers with provable non-negativity and well-characterized zero sets.
The unbalanced reduction provides a modular wrapper that extends any balanced method to handle mass creation and destruction.
GENOT provides the first neural estimator of Gromov--Wasserstein couplings with per-source uncertainty quantification.
All methods are implemented in open-source libraries---the Monge gap in OTT-JAX~\citep{cuturi2022optimal}, GENOT in moscot~\citep{klein2023mapping} (see also POT~\citep{flamary2021pot} for a comprehensive OT library)---and validated on problems spanning single-cell biology, image translation, and representation learning.

\Cref{tab:progression} summarizes the key modeling dimensions along which the four contributions progress.

\begin{table}[ht]
\centering
\rowcolors{2}{MidnightBlue!4}{white}
\begin{tabular}{l c c c}
\toprule
\textbf{Chapter} & \textbf{Output} & \textbf{Marginals} & \textbf{Cost structure} \\
\midrule
Monge Gap (Ch.~\ref{chap:monge-gap}) & Map $T_\theta$ & Balanced & Cross-domain \\
Unbal.\ Monge (Ch.~\ref{chap:unbalanced-monge}) & Map $T_\theta$ & Unbalanced & Cross-domain \\
GENOT (Ch.~\ref{chap:genot}) & Plan $\pi_\theta(\cdot|\*x)$ & Both & Both \\
GMG (Ch.~\ref{chap:gromov-monge-gap}) & Map $T_\theta$ & Balanced & Intra-domain \\
\bottomrule
\end{tabular}
\rowcolors{0}{}{}

\vspace{6pt}

\rowcolors{2}{MidnightBlue!4}{white}
\begin{tabular}{l c c}
\toprule
\textbf{Chapter} & \textbf{OT role} & \textbf{Inductive bias} \\
\midrule
Monge Gap (Ch.~\ref{chap:monge-gap}) & Tool & Regularizer \\
Unbal.\ Monge (Ch.~\ref{chap:unbalanced-monge}) & Tool & Regularizer + reweighting \\
GENOT (Ch.~\ref{chap:genot}) & Tool & Flow matching \\
GMG (Ch.~\ref{chap:gromov-monge-gap}) & Signal & Regularizer \\
\bottomrule
\end{tabular}
\rowcolors{0}{}{}
\caption[Progression of modeling choices across contributions]{Progression of modeling choices across the four thesis contributions.}
\label{tab:progression}
\end{table}

The remainder of the thesis is organized as follows.
\Cref{chap:ot-background} provides the OT background: Monge, Kantorovich, entropic, unbalanced, Gromov--Wasserstein, and flow matching formulations with their discrete solvers and statistical properties.
Part~I (Neural Monge and Kantorovich Optimal Transport) develops neural methods for transport in comparable spaces: Chapter~\ref{chap:monge-gap} introduces the Monge gap and Chapter~\ref{chap:unbalanced-monge} extends it to unbalanced settings.
Part~II (Neural Gromov-Monge and Gromov-Wasserstein Optimal Transport) moves to incomparable spaces: Chapter~\ref{chap:genot} presents GENOT and Chapter~\ref{chap:gromov-monge-gap} introduces the Gromov--Monge gap.
Each chapter is self-contained and includes related work, method, theory, and experiments.
Appendices~\ref{app:monge-gap}--\ref{app:gromov-monge-gap} collect proofs, algorithms, and additional experiments.

\begin{figure}[tbp]
\centering
\includegraphics[width=\linewidth]{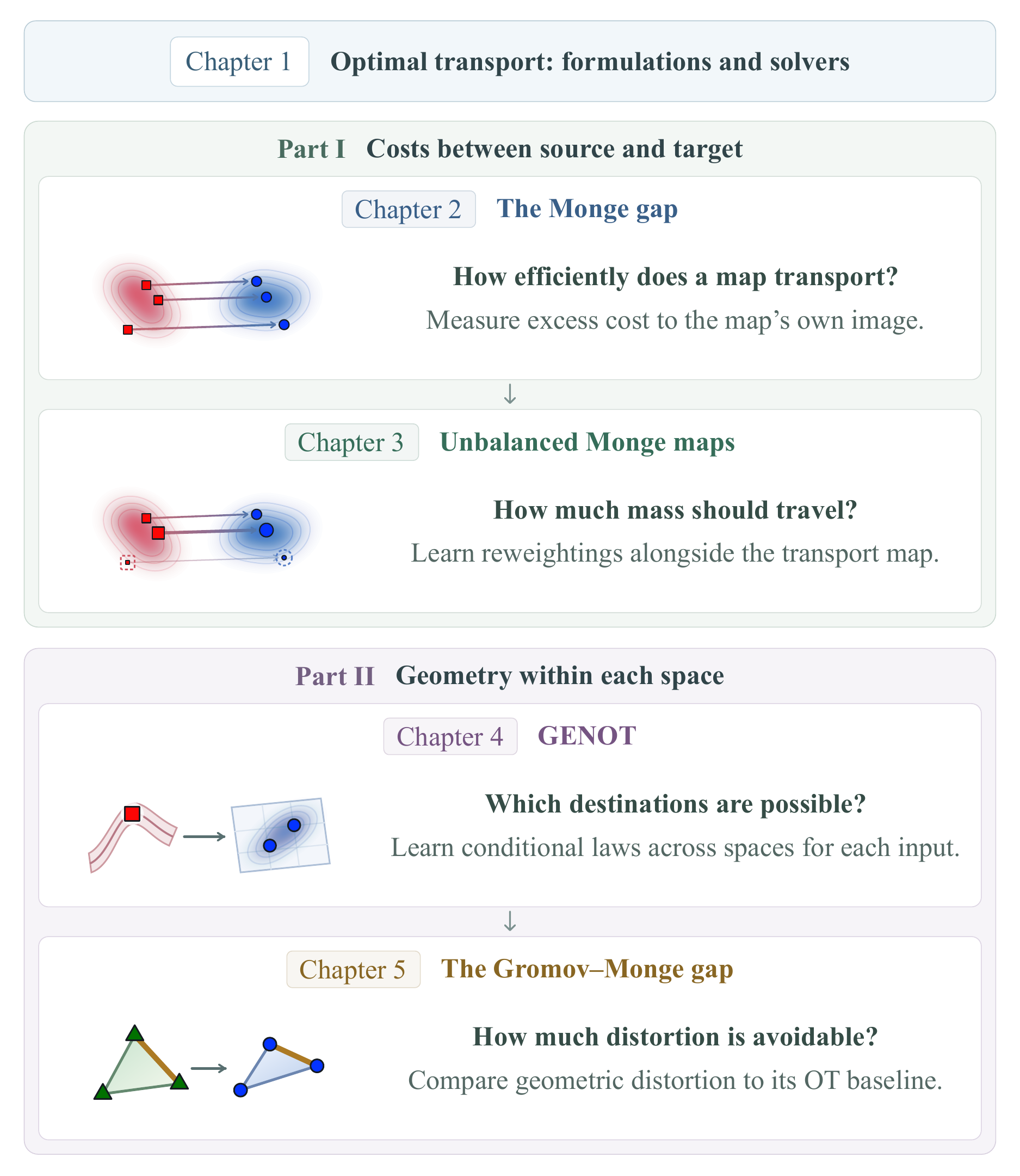}
\caption[A visual guide to the four thesis contributions]{\textbf{Four contributions, organized into two complementary parts.} Chapter~\ref{chap:ot-background} supplies the transport formulations and discrete solvers used throughout the thesis. Reading from top to bottom, the first two cards group the contributions of Part~I: the Monge gap compares the cost of a candidate map with the optimal cost to its own image (Chapter~\ref{chap:monge-gap}), while the unbalanced construction learns how the source and target masses should be reweighted before transport (Chapter~\ref{chap:unbalanced-monge}). Smaller markers and dashed outlines illustrate a reduction in transported mass. The next two cards group Part~II: GENOT learns conditional distributions of destinations, including between different spaces (Chapter~\ref{chap:genot}), and the Gromov--Monge gap measures avoidable distortion when learning representations (Chapter~\ref{chap:gromov-monge-gap}). Red squares denote source points, blue disks denote target or image points, and green triangles denote reference points. The highlighted edges indicate relations compared across spaces.}
\label{fig:visual-thesis-overview}
\end{figure}

Figure~\ref{fig:visual-thesis-overview} summarizes this organization, linking each chapter to its modeling question and the transport object it learns.

\paragraph{Perspectives.}
Several directions remain open.
On the methodological side, the Monge gap and GMG regularizers rely on mini-batch entropic estimates of the OT baseline, inheriting any bias the finite-sample solver introduces; removing or tightly controlling this bias would sharpen the regularizer and could improve convergence.
On the modeling side, the unbalanced reduction is currently limited to KL marginal penalties; extending it to general $\varphi$-divergences or to partial OT would broaden the class of mass-imbalance patterns the framework can handle.
On the application side, the conditional flow-matching framework of GENOT has already been extended to large-scale perturbation modeling~\citep{klein2025cellflow}; applying the same architecture to spatial transcriptomics, where both location and gene expression must be jointly transported, is a natural next step.
Finally, all four contributions treat the intra-domain cost as a fixed input; \emph{learning} the cost jointly with the transport---a metric learning perspective on OT---could unify the geometry-preservation principle with data-driven feature selection.

%% file: chapters/02_ot_background.tex
\chapter{Optimal Transport: Formulations and Solvers}
\label{chap:ot-background}

In 1781, Gaspard Monge asked how to move earth from excavation sites to fortifications so as to minimize the total hauling effort---a question that gave birth to the field now called \emph{Optimal Transport} (OT).
A century and a half later, Leonid Kantorovich reformulated the problem as a linear program over probabilistic couplings, resolving the feasibility issues of Monge's deterministic formulation and laying the mathematical foundations of the field~\citep{kantorovich1942transfer}.
Today, the four contributions of this thesis all reduce, at their core, to the same challenge that Monge and Kantorovich formalized: given two probability distributions $\mu$ and $\nu$, find an assignment between them that is optimal in a precise sense.
Depending on the application, the output might be a deterministic map (for cell-state prediction), a stochastic coupling (for trajectory inference with branching fates), or a geometry-preserving encoder (for disentangled representation learning).
This chapter establishes the OT formulations and discrete solvers that formalize these problems.

The chapter follows a systematic progression: each section either relaxes a constraint of the preceding formulation or extends it to a harder setting.
We begin with Monge and Kantorovich transport (\Cref{sec:bg-monge-kantorovich}), which require a cross-domain cost and exact mass conservation.
We then add entropic regularization (\Cref{sec:bg-entropic}), which makes the problems computationally tractable and statistically well behaved.
Next, we relax mass conservation with unbalanced transport (\Cref{sec:bg-unbalanced}), needed when source and target have different compositions.
We then remove the cross-domain cost entirely via the Gromov--Wasserstein family (\Cref{sec:bg-gromov-wasserstein}), which aligns distributions by comparing their internal geometry.
Finally, we present flow matching (\Cref{sec:bg-flow-matching}), the generative backbone that turns OT couplings into learnable velocity fields.

The chapter contains no original contributions; all results are cited from the literature.
The presentation follows~\citet{villani2009optimal}, \citet{santambrogio2015optimal}, and~\citet{peyre2019computational} for the classical theory, \citet{memoli2011gromov} for Gromov--Wasserstein, and~\citet{sejourne2022unbalanced} for unbalanced extensions.
\Cref{tab:ot-formulations-map} provides a quick reference: which formulation is used in which thesis chapter.

\begin{table}[ht]
\centering
\begin{tabular}{@{} l c c c c @{}}
\toprule
\textbf{OT formulation} & \textbf{Ch.~\ref{chap:monge-gap}} & \textbf{Ch.~\ref{chap:unbalanced-monge}} & \textbf{Ch.~\ref{chap:genot}} & \textbf{Ch.~\ref{chap:gromov-monge-gap}} \\
\midrule
Monge & \checkmark & \checkmark & & \\
Kantorovich & \checkmark & & & \\
Entropic Kantorovich & \checkmark & \checkmark & \checkmark & \\
Unbalanced Kantorovich & & \checkmark & \checkmark & \\
Gromov--Monge & & & & \checkmark \\
Gromov--Wasserstein & & & \checkmark & \checkmark \\
Fused GW & & & \checkmark & \\
Unbalanced (Fused) GW & & & \checkmark & \\
\bottomrule
\end{tabular}
\caption[OT formulations used in each thesis chapter]{OT formulations introduced in this chapter and the thesis chapters that use them.}
\label{tab:ot-formulations-map}
\end{table}

\section{Monge and Kantorovich transport}
\label{sec:bg-monge-kantorovich}

Throughout this chapter, $\mathcal{X}$ and $\mathcal{Y}$ are compact metric spaces and $c:\mathcal{X}\times\mathcal{Y}\to\R$ is a continuous cost function unless stated otherwise.
We write $\mathcal{P}(\mathcal{X})$ for the set of Borel probability measures on $\mathcal{X}$ and $\mathcal{M}^+(\mathcal{X})$ for finite nonnegative Borel measures.
For a measurable map $T:\mathcal{X}\to\mathcal{Y}$ and $\mu\in\mathcal{P}(\mathcal{X})$, the \emph{push-forward} $T\sharp\mu\in\mathcal{P}(\mathcal{Y})$ satisfies $(T\sharp\mu)(B)=\mu(T^{-1}(B))$ for every Borel $B\subseteq\mathcal{Y}$.

\begin{runningexample}
A biologist studies how cells respond to a drug.
She sequences $n=5{,}000$ cells \emph{before} treatment (source $\mu$) and $m=5{,}000$ cells \emph{after} treatment (target $\nu$), each represented as a gene-expression vector in $\R^{20{,}000}$.
Crucially, single-cell sequencing is \emph{destructive}: measuring a cell destroys it, so the same cell cannot be observed both before and after treatment.
The two populations are therefore \emph{unpaired}, and the biologist's question is: \emph{who could have become who?}---i.e., which post-treatment state does each pre-treatment cell transition to?
Using $c(\*x,\*y)=\|\*x-\*y\|^2$, the Monge problem seeks a deterministic answer---a single map $T^\star$ assigning each cell to one fate.
The Kantorovich problem relaxes this to allow a progenitor cell to split its mass across several descendant types, reflecting genuine biological stochasticity.
Figure~\ref{fig:bg-particles-matching} illustrates this unpaired matching question with particles; Figure~\ref{fig:bg-population-monge} then contrasts a single destination with a distribution over destinations.
Each subsequent section will introduce a new complication, and a corresponding OT formulation that addresses it.
While we use this biological scenario for concreteness, the same formulations apply throughout the thesis to image generation and representation learning.
The figures follow this example with red source and blue target particles. Densities show the corresponding population view; both atomic and continuous measures fall within the formulations below.
\end{runningexample}

\subsection{The Monge problem}
\label{subsec:bg-monge}

The oldest formulation of optimal transport, due to~\citet{Monge1781}, asks for a deterministic rearrangement of one distribution into another at minimal cost.
Given a ground cost $c:\mathcal{X}\times\mathcal{Y}\to\R$, Monge's problem seeks a single map that moves every unit of mass to exactly one destination.

\begin{definition}[Monge problem]
\label{def:bg-monge}
Among all measurable maps $T:\mathcal{X}\to\mathcal{Y}$ that push $\mu$ forward to $\nu$, the Monge problem seeks the one minimizing the integrated transport cost:
\begin{equation}
\label{eq:bg-monge}
\tag{M}
W_c^{\mathrm{M}}(\mu,\nu) \;:=\; \inf_{T:\,T\sharp\mu=\nu}\;\int_{\mathcal{X}} c\bigl(\*x,T(\*x)\bigr)\,\diff\mu(\*x).
\end{equation}
When it exists, an optimal map is called a \emph{Monge map}.
\end{definition}

For the unpaired populations in the running example, minimizing the ground cost selects among possible correspondences. Figure~\ref{fig:bg-particles-matching} compares two assignments of the same source and target particles.
\par
\input{figures/ot_background/matching}
\par

The deterministic constraint $T\sharp\mu = \nu$ is a strength and a limitation.
It is a strength because a map provides a concrete prediction for each input point---exactly what is needed when predicting the post-treatment state of a cell from its baseline measurement.
It is a limitation because the feasible set may be empty: if $\mu$ is a Dirac mass and $\nu$ is not, no deterministic map can split the single atom.
Even when a Monge map exists, the constraint is highly non-convex, making the problem analytically and computationally challenging.

\subsection{The Kantorovich relaxation}
\label{subsec:bg-kantorovich}

Kantorovich's insight~\citep{kantorovich1942transfer} was to allow mass to \emph{split}: rather than requiring each source point to go to exactly one target, one optimizes over \emph{couplings}---joint distributions whose marginals match the source and target.

\begin{definition}[Coupling set]
\label{def:bg-couplings}
A \emph{coupling} between $\mu\in\mathcal{P}(\mathcal{X})$ and $\nu\in\mathcal{P}(\mathcal{Y})$ is a joint measure encoding a probabilistic assignment: $\pi(A \times B)$ is the total mass transported from region $A\subseteq\mathcal{X}$ to region $B\subseteq\mathcal{Y}$.
Formally:
\begin{equation}
\Pi(\mu,\nu) := \bigl\{\pi \in \mathcal{P}(\mathcal{X}\times\mathcal{Y}) : p_1\sharp\pi = \mu,\; p_2\sharp\pi = \nu\bigr\}.
\end{equation}
\end{definition}

\begin{definition}[Kantorovich problem]
\label{def:bg-kantorovich}
Among all couplings in $\Pi(\mu,\nu)$, the Kantorovich problem seeks the one with minimum expected transport cost $c(\*x,\*y)$:
\begin{equation}
\label{eq:bg-kantorovich}
\tag{K}
W_c(\mu,\nu) \;:=\; \inf_{\pi\in\Pi(\mu,\nu)}\;\int_{\mathcal{X}\times\mathcal{Y}} c(\*x,\*y)\,\diff\pi(\*x,\*y).
\end{equation}
The optimal value $W_c(\mu,\nu)$ is the \emph{optimal transport cost} between $\mu$ and $\nu$.
\end{definition}

Figure~\ref{fig:bg-particles-splitting} makes the relaxation concrete: one source particle can divide its mass among several targets. The weighted links and the table describe the same coupling, and their totals recover the source and target masses.
\par
\input{figures/ot_background/splitting}
\par

This relaxation resolves the feasibility issues of the Monge formulation: $\Pi(\mu,\nu)$ is always nonempty (it contains $\mu\otimes\nu$), and under our compactness and continuity assumptions, optimal couplings always exist.

\begin{theorem}[Existence of optimal couplings {\citep[Theorem~1.7]{santambrogio2015optimal}}]
\label{thm:bg-kantorovich-existence}
For $\mu\in\mathcal{P}(\mathcal{X})$, $\nu\in\mathcal{P}(\mathcal{Y})$, and continuous $c$ on compact $\mathcal{X}\times\mathcal{Y}$, the Kantorovich problem~\eqref{eq:bg-kantorovich} admits a minimizer.
\end{theorem}

When the ground cost is a power of a metric, the Kantorovich value lifts to a distance between distributions.

\begin{definition}[Wasserstein distances]
\label{def:bg-wasserstein}
When $\mathcal{X}=\mathcal{Y}$ and $c(\*x,\*y)=d(\*x,\*y)^p$ for a metric $d$ and $p\ge 1$, the Kantorovich value defines the \emph{$p$-Wasserstein distance}:
\begin{equation}
\label{eq:bg-wasserstein}
W_p(\mu,\nu) := \Bigl(\inf_{\pi\in\Pi(\mu,\nu)} \int_{\mathcal{X}\times\mathcal{X}} d(\*x,\*y)^p \,\diff\pi(\*x,\*y)\Bigr)^{1/p}.
\end{equation}
\end{definition}

\begin{theorem}[Metrization of weak convergence {\citep[Theorem~5.11]{santambrogio2015optimal}}]
\label{thm:bg-wasserstein-metric}
$W_p$ defines a metric on $\mathcal{P}(\mathcal{X})$ and metrizes weak convergence: $\mu_n \rightharpoonup \mu$ if and only if $W_p(\mu_n, \mu) \to 0$.
\end{theorem}

$W_p$ is geometrically sensitive: it reflects how far mass must travel, not just whether the supports overlap.
In contrast, the KL divergence is infinite whenever the supports are disjoint, and the total variation saturates at its maximum value of $2$ for any two non-overlapping measures regardless of their geometric proximity.
$W_p$ remains finite and informative in both regimes, which is why Wasserstein distances became the canonical loss for Wasserstein GANs~\citep{arjovsky2017wasserstein} and related generative models.

\subsection{Existence and characterization of Monge maps}
\label{subsec:bg-monge-maps}

A key structural question is: when does the Kantorovich problem reduce to a Monge map, i.e., when does the optimal coupling concentrate on the graph of a function?

\begin{theorem}[Existence and structure for translation-invariant costs {\citep[Theorem~1.17]{santambrogio2015optimal}}]
\label{thm:bg-monge-existence}
\label{prop:bg-optimal-map-convex}
Let $\mu \in \mathcal{P}(\mathcal{X})$ be absolutely continuous and $c(\*x,\*y) = h(\*x-\*y)$ with $h$ strictly convex and differentiable, so that $\nabla h$ is invertible with inverse $\nabla h^\star$ (the gradient of the convex conjugate).
Then there exist a unique Monge map $T^\star$ and a unique optimal coupling $\pi^\star = (\Id, T^\star)\sharp\mu$.
Moreover, $T^\star$ can be written explicitly from an optimal dual potential~$\varphi^\star$:
\begin{equation}
\label{eq:optimal-map-convex-costs}
T^\star(\*x)=\*x-\nabla h^\star\bigl(\nabla\varphi^\star(\*x)\bigr).
\end{equation}
\end{theorem}

This formula provides the structural basis for the parameterization $T_\theta(\*x) = \*x - \nabla h^\star(F_\theta(\*x))$ used for structured costs in Chapter~\ref{chap:monge-gap}.

The quadratic cost $c(\*x,\*y) = \|\*x-\*y\|^2$ is a central special case of \Cref{thm:bg-monge-existence} and admits the celebrated structural characterization due to Brenier.

\begin{theorem}[Brenier {\citep{brenier1991polar}; \citep[Theorem~1.22]{santambrogio2015optimal}}]
\label{thm:bg-brenier}
Let $\mu \in \mathcal{P}(\Rd)$ be absolutely continuous and $c(\*x,\*y) = \|\*x - \*y\|^2$.
Then~\ref{eq:bg-monge} admits a unique solution $T^\star = \nabla\varphi$ for a convex function $\varphi:\Rd\to\R$.
\end{theorem}

Indeed, for the quadratic cost $h(\*z)=\tfrac12\|\*z\|_2^2$, one has $\nabla h^\star = \mathrm{Id}$, and \Cref{thm:bg-monge-existence} reduces to $T^\star(\*x) = \*x - \nabla\varphi^\star(\*x) = \nabla f^\star(\*x)$ for a convex $f^\star = \tfrac12\|\cdot\|^2 - \varphi^\star$.

\begin{corollary}[{\citep[Corollary~1.23]{santambrogio2015optimal}}]
\label{cor:bg-brenier-pushforward}
Under the conditions of \Cref{thm:bg-brenier}, for any convex $\varphi:\Rd\to\R$, the map $\nabla\varphi$ is the unique optimal Monge map from $\mu$ to $(\nabla\varphi)\sharp\mu$.
\end{corollary}

\begin{remark}[Equivalence of Monge and Kantorovich values]
\label{rem:bg-monge-kantorovich-equality}
When a Monge map $T^\star$ exists, the two formulations agree: $W_c^{\mathrm{M}}(\mu,\nu) = W_c(\mu,\nu)$.
Indeed, the coupling $\pi^\star = (\Id, T^\star)\sharp\mu$ is feasible for~\eqref{eq:bg-kantorovich} and achieves the Monge cost.
\Cref{thm:bg-monge-existence} and its special case \Cref{thm:bg-brenier} provide the conditions under which such a map exists.
\end{remark}

Brenier's theorem has directly shaped the neural OT literature: it motivates parameterizing the potential $u_\theta$ with an input-convex neural network (ICNN)~\citep{amos2017input} and setting $T_\theta = \nabla u_\theta$.
However, this approach has two fundamental limitations.
First, it only applies to the quadratic cost $c=\|\*x-\*y\|^2$; for geodesic costs, $\ell_p$ norms with $p\ne 2$, or domain-specific metrics, Brenier's characterization does not hold and ICNNs lose their theoretical anchor.
Second, enforcing convexity constrains the network architecture and introduces optimization pathologies.
The Monge gap introduced in Chapter~\ref{chap:monge-gap} resolves both limitations: it replaces the architectural constraint with a loss-level regularizer that works for any ground cost and any neural architecture.

\subsection{Kantorovich duality}
\label{subsec:bg-duality}

The Kantorovich problem admits a dual formulation that underpins both theory and algorithms.
Instead of optimizing over couplings, one maximizes over a single potential function and its $c$-transform.

\begin{definition}[$c$-transform]
\label{def:bg-c-transform}
For a function $\varphi:\mathcal{X}\to\R$, its \emph{$c$-transform} is the function $\varphi^c:\mathcal{Y}\to\R$ defined by
\begin{equation}
\varphi^c(\*y) \;:=\; \inf_{\*x\in\mathcal{X}}\;\bigl\{c(\*x,\*y) - \varphi(\*x)\bigr\}.
\end{equation}
\end{definition}

\begin{theorem}[Kantorovich duality {\citep[Theorem~1.46]{santambrogio2015optimal}}]
\label{thm:bg-kantorovich-dual}
Under our standing assumptions, strong duality holds:
\begin{equation}
\label{eq:bg-kantorovich-dual}
W_c(\mu,\nu) \;=\; \sup_{\varphi\in C(\mathcal{X})}\;\left(\int_{\mathcal{X}} \varphi\,\diff\mu \;+\; \int_{\mathcal{Y}} \varphi^c\,\diff\nu\right).
\end{equation}
Any maximizer $\varphi^\star$ is a \emph{Kantorovich potential}.
\end{theorem}

The dual also reveals the geometric structure of optimal couplings via the notion of $c$-cyclical monotonicity.

\begin{definition}[$c$-cyclical monotonicity]
\label{def:bg-cyclical-monotonicity}
A set $\Gamma \subset \mathcal{X}\times\mathcal{Y}$ is \emph{$c$-cyclically monotone} if for any $k \in \mathbb{N}$, any collection $\{(\*x_i, \*y_i)\}_{i=1}^k \subset \Gamma$, and any permutation $\sigma \in \mathcal{S}_k$,
\begin{equation}
\label{eq:bg-cyclical-monotonicity}
\sum_{i=1}^k c(\*x_i, \*y_i) \;\le\; \sum_{i=1}^k c(\*x_i, \*y_{\sigma(i)}).
\end{equation}
\end{definition}

\begin{theorem}[Characterization of optimal couplings {\citep[Theorems~1.38 and~1.49]{santambrogio2015optimal}}]
\label{thm:bg-cyclical-monotonicity}
Under our standing assumptions, a coupling $\pi \in \Pi(\mu,\nu)$ is optimal for~\eqref{eq:bg-kantorovich} if and only if its support $\mathrm{Spt}(\pi)$ is $c$-cyclically monotone.
\end{theorem}

This characterization is the theoretical backbone of the Monge gap regularizer introduced in Chapter~\ref{chap:monge-gap}: the gap measures, in a quantitative sense, how far a candidate map deviates from $c$-cyclical monotonicity.

\subsection{Discrete formulation}
\label{subsec:bg-discrete}

In practice, distributions are accessed through finite samples.
For empirical measures $\mu = \sum_{i=1}^n a_i\,\delta_{\*x_i}$ and $\nu = \sum_{j=1}^m b_j\,\delta_{\*y_j}$ with weight vectors $\mathbf{a}\in\Delta_n$, $\mathbf{b}\in\Delta_m$, the Kantorovich problem reduces to a finite-dimensional linear program over the \emph{transportation polytope}.
Throughout this chapter, algorithm comments state complexities in terms of $n$ and $m$; prose complexity statements assume $n = m$ for readability.
\begin{equation}
\label{eq:bg-discrete-ot}
\tag{D-OT}
W_c(\mu,\nu) = \min_{\mathbf{P}\in U(\mathbf{a},\mathbf{b})}\; \langle \mathbf{P}, \mathbf{C}\rangle, \qquad U(\mathbf{a},\mathbf{b}) = \bigl\{\mathbf{P}\in\R_+^{n\times m} : \mathbf{P}\mathbf{1} = \mathbf{a},\; \mathbf{P}^\top\mathbf{1} = \mathbf{b}\bigr\},
\end{equation}
where $\mathbf{C}_{ij} = c(\*x_i, \*y_j)$ is the $n \times m$ cost matrix and $\langle \mathbf{P}, \mathbf{C}\rangle = \sum_{ij} \mathbf{P}_{ij}\mathbf{C}_{ij}$ is the Frobenius inner product.
This linear program can be solved exactly by the network simplex algorithm in $\mathcal{O}(n^3\log n)$ time (for $n = m$)~\citep[Remark~3.1]{peyre2019computational}, which becomes prohibitive for the sample sizes encountered in modern machine learning.

In the uniform case, the structure of the optimal coupling simplifies.

\begin{proposition}[Birkhoff {\citep{birkhoff1946tres}; \citep[Proposition~2.1]{peyre2019computational}}]
\label{prop:bg-birkhoff}
When $n = m$ and $\mathbf{a} = \mathbf{b} = \frac{1}{n}\mathbf{1}$, the vertices of $U(\mathbf{a},\mathbf{b})$ are the $n\times n$ permutation matrices.
Since the linear program~\eqref{eq:bg-discrete-ot} attains its minimum at a vertex, the optimal coupling is a permutation matrix $\mathbf{P}^\star_{ij} = \frac{1}{n}\delta_{j,\sigma(i)}$, and the corresponding Monge map sends $\*x_i$ to $\*y_{\sigma(i)}$ for an optimal permutation~$\sigma$.
\end{proposition}

Figure~\ref{fig:bg-population-monge} summarizes the formulations introduced so far: the upper panels use particles, while the lower panels show maps and couplings between populations. For a new source input, a map predicts one destination; a conditional law describes several possible outcomes. Learning these predictions is the subject of Chapters~\ref{chap:monge-gap} and~\ref{chap:genot}.
\input{figures/ot_background/population_monge}

\FloatBarrier

Beyond its cubic complexity, the linear program~\eqref{eq:bg-discrete-ot} is non-differentiable with respect to the input data, making it unsuitable for end-to-end training.
Entropic regularization, presented next, resolves both issues.

\section{Entropic optimal transport}
\label{sec:bg-entropic}

Entropic regularization~\citep{cuturi2013sinkhorn} resolves both the computational and differentiability limitations of~\eqref{eq:bg-discrete-ot} at once.
By adding a Kullback--Leibler penalty to the Kantorovich objective, the resulting problem becomes strictly convex---guaranteeing a unique solution---and admits the Sinkhorn algorithm, a simple iterative procedure that runs in $\mathcal{O}(n^2)$ time per iteration, is fully parallelizable on GPUs, and differentiable end-to-end.

\subsection{Entropic Kantorovich problem}
\label{subsec:bg-entropic-ot}

The regularization uses the Kullback--Leibler (KL) divergence between measures: for $\alpha$ absolutely continuous with respect to $\beta$, $\mathrm{KL}(\alpha \mid \beta) = \int \log\bigl(\frac{\diff\alpha}{\diff\beta}\bigr)\diff\alpha$, with $\mathrm{KL}(\alpha \mid \beta) = +\infty$ otherwise.

\begin{definition}[Entropic optimal transport]
\label{def:bg-entropic-ot}
For $\varepsilon > 0$, the \emph{entropic Kantorovich problem} penalizes deviations of the coupling $\pi$ from the independent reference $\mu\otimes\nu$ via a KL term:
\begin{equation}
\label{eq:bg-entropic-ot}
\tag{EOT}
W_{c,\varepsilon}(\mu,\nu) \;:=\; \inf_{\pi\in\Pi(\mu,\nu)}\; \int_{\mathcal{X}\times\mathcal{Y}} c(\*x,\*y)\,\diff\pi(\*x,\*y) \;+\; \varepsilon\,\mathrm{KL}(\pi \mid \mu\otimes\nu).
\end{equation}
The penalty $\varepsilon\,\mathrm{KL}(\pi \mid \mu\otimes\nu)$ encourages $\pi$ to remain diffuse, smoothing the optimal coupling and making the problem strictly convex.
\end{definition}

\begin{runningexample}[deterministic or stochastic fate?]
The biologist now faces a modeling choice: should each cell be assigned a \emph{single} post-treatment fate, or a \emph{distribution} over fates?
The parameter $\varepsilon$ controls this.
Large $\varepsilon$ spreads each cell's mass broadly across the post-treatment population---useful when a progenitor type genuinely gives rise to multiple descendant types.
Small $\varepsilon$ sharpens the coupling toward a deterministic assignment, approaching the Monge map.
In GENOT (Chapter~\ref{chap:genot}), moderate $\varepsilon > 0$ is a deliberate choice: the stochastic conditionals $\pi^\star_\varepsilon(\cdot \mid \*x)$ capture the genuine uncertainty about a cell's fate, enabling multi-modal prediction and uncertainty quantification.
\end{runningexample}

In Figure~\ref{fig:bg-particles-entropic}, the highlighted source particle plays the role of a cell whose fate is uncertain: increasing regularization spreads its conditional mass across more target states.
\par
\input{figures/ot_background/entropic}
\par

\FloatBarrier

The regularization parameter $\varepsilon$ interpolates between exact OT ($\varepsilon\to 0$) and the independent coupling ($\varepsilon\to\infty$).
\begin{remark}[Connection to Schrödinger bridges]
\label{rem:bg-schrodinger-bridge}
The entropic OT problem~\eqref{eq:bg-entropic-ot} is equivalent to the \emph{static Schrödinger bridge} (SB) problem~\citep{leonard2013survey}.
The static SB seeks the coupling $\pi \in \Pi(\mu,\nu)$ closest in KL divergence to a reference measure:
\[
\pi^\star_{\mathrm{SB}} = \argmin_{\pi \in \Pi(\mu,\nu)} \mathrm{KL}(\pi \mid \pi_{\mathrm{ref}}).
\]
When $\pi_{\mathrm{ref}} \propto e^{-c/\varepsilon}\,(\mu\otimes\nu)$, this coincides with~\eqref{eq:bg-entropic-ot}.
There is also a \emph{dynamic} formulation: the dynamic SB seeks the stochastic process on $[0,1]$ with marginals $\mu$ at $t=0$ and $\nu$ at $t=1$ that is closest in KL to a reference diffusion (e.g., Brownian motion).
The static problem determines the optimal coupling at the endpoints; the dynamic problem determines the full trajectory distribution.
We return to this connection in the flow matching section (\Cref{rem:bg-bridge-matching}).
\end{remark}

\begin{remark}[Choice of reference measure and relation to Shannon entropy]
\label{rem:bg-entropic-reference}
The formulation~\eqref{eq:bg-entropic-ot} regularizes with $\mathrm{KL}(\pi \mid \mu\otimes\nu)$, using the product of the marginals as reference measure.
An alternative is to use the negative Shannon entropy $H(\mathbf{P}) = -\sum_{ij}\mathbf{P}_{ij}\log\mathbf{P}_{ij}$, which corresponds to taking the uniform measure as reference.
In the discrete setting, the two are related by
\[
\mathrm{KL}(\mathbf{P} \mid \mathbf{a}\mathbf{b}^\top) \;=\; -H(\mathbf{P}) - \sum_i a_i \log a_i - \sum_j b_j \log b_j,
\]
where the last two terms depend only on the marginals $\mathbf{a}, \mathbf{b}$.
Since the constraint $\mathbf{P} \in U(\mathbf{a}, \mathbf{b})$ fixes the marginals, the two regularizers yield the \emph{same optimal coupling}---only the optimal value differs by a constant (see~\citep[Proposition~4.2]{peyre2019computational} for a detailed discussion).
Both choices appear in this thesis: we state all entropic formulations with $\mathrm{KL}(\pi \mid \mu\otimes\nu)$ as the regularizer, but in the gap-based chapters (Chapters~\ref{chap:monge-gap} and~\ref{chap:gromov-monge-gap}) we use the Shannon entropy $H(\mathbf{P})$ to ensure positivity of the gap regularizer.
The equivalence above guarantees that the solvers and optimal couplings are identical in both cases.
\end{remark}

\begin{proposition}[Existence and uniqueness {\citep[Proposition~4.1]{peyre2019computational}}]
\label{thm:bg-entropic-existence}
For $\varepsilon > 0$ and continuous cost $c$ on compact $\mathcal{X}\times\mathcal{Y}$, the entropic problem~\eqref{eq:bg-entropic-ot} admits a unique minimizer $\pi^\star_\varepsilon$.
\end{proposition}

\subsection{Entropic duality}
\label{subsec:bg-entropic-dual}

The structure of the entropic problem becomes transparent through its dual.

\begin{proposition}[Entropic dual {\citep[Proposition~4.4]{peyre2019computational}}]
\label{thm:bg-entropic-dual}
Strong duality holds for~\eqref{eq:bg-entropic-ot}:
\begin{equation}
\label{eq:bg-entropic-dual}
W_{c,\varepsilon}(\mu,\nu) = \sup_{f,g}\; \int_\mathcal{X} f\,\diff\mu + \int_\mathcal{Y} g\,\diff\nu - \varepsilon\int_{\mathcal{X}\times\mathcal{Y}} e^{(f(\*x)+g(\*y) - c(\*x,\*y))/\varepsilon}\,\diff(\mu\otimes\nu)(\*x,\*y) + \varepsilon,
\end{equation}
where the supremum is over continuous $f$ on $\mathcal{X}$ and $g$ on $\mathcal{Y}$.
\end{proposition}

The key consequence of the dual is a closed-form expression for the optimal coupling in terms of the optimal potentials.

\begin{proposition}[Structure of the optimal entropic coupling {\citep[Proposition~4.3]{peyre2019computational}}]
\label{prop:bg-entropic-coupling-form}
Let $(f^\star, g^\star)$ be optimal dual potentials for~\eqref{eq:bg-entropic-dual}.
Then the unique optimal coupling of~\eqref{eq:bg-entropic-ot} has a Gibbs form:
\begin{equation}
\label{eq:bg-entropic-coupling-form}
\diff\pi^\star_\varepsilon(\*x,\*y) \;=\; e^{(f^\star(\*x) + g^\star(\*y) - c(\*x,\*y))/\varepsilon}\,\diff(\mu\otimes\nu)(\*x,\*y).
\end{equation}
\end{proposition}

This expression shows that the entropic coupling is a reweighted version of the product measure $\mu \otimes \nu$: pairs $(\*x,\*y)$ with low transport cost $c(\*x,\*y)$ relative to the potential values $f^\star(\*x) + g^\star(\*y)$ receive higher weight.
The parameter $\varepsilon$ controls the sharpness of this reweighting: as $\varepsilon \to 0$, the exponential concentrates on the cheapest pairs, recovering the unregularized optimal coupling.

\subsection{Discrete case and the Sinkhorn algorithm}
\label{subsec:bg-sinkhorn}

In the discrete setting with empirical measures $\mu = \sum_i a_i\,\delta_{\*x_i}$ and $\nu = \sum_j b_j\,\delta_{\*y_j}$, the closed form~\eqref{eq:bg-entropic-coupling-form} takes a matrix factorization form.
Writing $\mathbf{K}_{ij} = e^{-\mathbf{C}_{ij}/\varepsilon}$ for the \emph{Gibbs kernel} and $u_i = e^{f^\star(\*x_i)/\varepsilon}$, $v_j = e^{g^\star(\*y_j)/\varepsilon}$ for the exponentiated dual potentials, equation~\eqref{eq:bg-entropic-coupling-form} becomes
\begin{equation}
\label{eq:bg-sinkhorn-factorization}
\mathbf{P}^\star \;=\; \mathrm{diag}(\mathbf{u})\,\mathbf{K}\,\mathrm{diag}(\mathbf{v}),
\end{equation}
where $\mathbf{u} \in \R_+^n$ and $\mathbf{v} \in \R_+^m$ are the \emph{Sinkhorn scaling vectors}.
This factorization is the discrete counterpart of~\eqref{eq:bg-entropic-coupling-form}: the Gibbs kernel encodes the cost, and the scalings enforce the marginal constraints.


To find $\mathbf{u}$ and $\mathbf{v}$, one imposes the marginal constraints $\mathbf{P}^\star\mathbf{1} = \mathbf{a}$ and $\mathbf{P}^{\star\top}\mathbf{1} = \mathbf{b}$ on the factorization~\eqref{eq:bg-sinkhorn-factorization}:
\begin{equation}
\mathrm{diag}(\mathbf{u})\,\mathbf{K}\,\mathbf{v} = \mathbf{a}, \qquad \mathrm{diag}(\mathbf{v})\,\mathbf{K}^\top\mathbf{u} = \mathbf{b}.
\end{equation}
Solving each equation for the corresponding scaling vector while holding the other fixed yields the alternating updates
\begin{equation}
\label{eq:bg-sinkhorn-updates}
\mathbf{u} \gets \mathbf{a} \oslash (\mathbf{K}\mathbf{v}), \qquad \mathbf{v} \gets \mathbf{b} \oslash (\mathbf{K}^\top\mathbf{u}),
\end{equation}
where $\oslash$ denotes elementwise division.
These are the \emph{Sinkhorn iterations}~\citep{cuturi2013sinkhorn}, and they can equivalently be read as coordinate ascent on the discrete entropic dual~\citep[Remark~4.8]{peyre2019computational}: each update maximizes the dual objective over one set of potentials while fixing the other.

\begin{algorithm}[H]
\caption[Sinkhorn algorithm]{Sinkhorn algorithm~\citep{cuturi2013sinkhorn}.}
\label{alg:sinkhorn}
\begin{algorithmic}[1]
\State{\textbf{Input:} cost matrix $\mathbf{C}\in\R^{n\times m}$, marginals $\mathbf{a}\in\Delta_n$, $\mathbf{b}\in\Delta_m$, regularization $\varepsilon > 0$.}
\State{$\mathbf{K} \gets e^{-\mathbf{C}/\varepsilon}$} \Comment{Gibbs kernel, $\mathcal{O}(nm)$}
\State{$\mathbf{v} \gets \mathbf{1}_m$} \Comment{Initialize scaling, $\mathcal{O}(m)$}
\While{not converged}
    \State $\mathbf{u} \gets \mathbf{a} \oslash (\mathbf{K}\mathbf{v})$ \Comment{Row normalization, $\mathcal{O}(nm)$}
    \State $\mathbf{v} \gets \mathbf{b} \oslash (\mathbf{K}^\top\mathbf{u})$ \Comment{Column normalization, $\mathcal{O}(nm)$}
\EndWhile
\State{$\mathbf{P} \gets \mathrm{diag}(\mathbf{u})\,\mathbf{K}\,\mathrm{diag}(\mathbf{v})$} \Comment{$\mathcal{O}(nm)$}
\State{\textbf{return} $\mathbf{P}$, $W_{c,\varepsilon} = \langle\mathbf{P}, \mathbf{C}\rangle + \varepsilon\,\mathrm{KL}(\mathbf{P} \mid \mathbf{a}\mathbf{b}^\top)$} \Comment{$\mathcal{O}(nm)$}
\end{algorithmic}
\end{algorithm}

Each iteration costs $\mathcal{O}(nm)$ (two matrix-vector products with $\mathbf{K}$), and the algorithm is fully parallelizable on GPUs and differentiable end-to-end via automatic differentiation.
For a fixed regularization $\varepsilon > 0$, Sinkhorn converges linearly (geometrically) to $\pi^\star_\varepsilon$, so a small number of iterations suffices in practice.
When the goal is instead to approximate the \emph{unregularized} cost $W_c$ to additive accuracy $\delta$---which requires setting $\varepsilon = \mathcal{O}(\delta / \log n)$ and driving the marginal violation to zero---the total complexity is $\tilde{\mathcal{O}}(n^2 / \delta^2)$~\citep{dvurechensky2018computational}.
In this thesis, all entropic solvers operate at moderate fixed $\varepsilon$, so the linear-convergence regime applies.
For small $\varepsilon$, the entries of $\mathbf{K}$ become numerically negligible, but log-domain stabilization~\citep{schmitzer2019stabilized, cuturi2022optimal} prevents the resulting overflow.

\subsection{Sinkhorn divergence}
\label{subsec:bg-sinkhorn-div}

While $W_{c,\varepsilon}$ is computationally attractive, it has a fundamental drawback as a loss function: the entropy penalty introduces a positive bias, so that $W_{c,\varepsilon}(\mu,\mu) > 0$ for any $\varepsilon > 0$.
A model trained to minimize $W_{c,\varepsilon}(\mu, T\sharp\mu)$ does not reach zero loss even when $T\sharp\mu = \mu$, which can distort gradient-based optimization. The Sinkhorn divergence removes this bias by subtracting the self-transport terms.

\begin{definition}[Sinkhorn divergence {\citep{genevay2018learning,feydy2019interpolating}}]
\label{def:bg-sinkhorn-div}
The Sinkhorn divergence debiases the entropic cost by subtracting self-transport terms:
\begin{equation}
\label{eq:bg-sinkhorn-div}
S_{c,\varepsilon}(\mu,\nu) := W_{c,\varepsilon}(\mu,\nu) - \tfrac{1}{2}W_{c,\varepsilon}(\mu,\mu) - \tfrac{1}{2}W_{c,\varepsilon}(\nu,\nu).
\end{equation}
This correction removes the positive bias introduced by the KL regularization; in particular $S_{c,\varepsilon}(\mu,\mu) = 0$ by construction.
\end{definition}

\begin{theorem}[Properties of Sinkhorn divergences {\citep[Theorem~1]{feydy2019interpolating}}]
\label{prop:bg-sinkhorn-div}
When $c$ induces a positive definite kernel $e^{-c}$, the Sinkhorn divergence satisfies $S_{c,\varepsilon}(\mu,\nu) \ge 0$ with equality if and only if $\mu = \nu$, is convex in each argument, and metrizes weak convergence.
\end{theorem}

The Sinkhorn divergence is thus a proper divergence that retains the geometric sensitivity of OT while being computable via the Sinkhorn algorithm.
It serves as the distributional fitting loss throughout Chapters~\ref{chap:monge-gap} and~\ref{chap:unbalanced-monge}.
In particular, $S_{c,\varepsilon}$ replaces the Wasserstein distance $W_p$ as the training objective in this thesis: the underlying linear program for $W_p$ (\Cref{subsec:bg-discrete}) costs $\mathcal{O}(n^3\log n)$, making it prohibitive for large-scale training, whereas $S_{c,\varepsilon}$ retains the same metrization property while admitting the $\mathcal{O}(n^2)$ Sinkhorn algorithm.

\subsection{Sample complexity}
\label{subsec:bg-entropic-stats}

\begin{remark}[Approximation bias of entropic OT]
\label{rem:bg-entropic-approx}
The price of regularization is an approximation bias: $W_{c,\varepsilon}(\mu,\nu) \ge W_c(\mu,\nu)$, with the gap vanishing as~\citep[Theorem~1]{genevay2019sample}
\[
W_{c,\varepsilon}(\mu,\nu) - W_c(\mu,\nu) \;=\; \mathcal{O}(\varepsilon\log(1/\varepsilon)),
\]
where the constant depends on the ambient dimension, the diameter of the supports, and the Lipschitz constant of $c$.
Both the optimal value and the optimal coupling converge to their unregularized counterparts as $\varepsilon \to 0$~\citep[Theorem~4.1]{peyre2019computational}.
\end{remark}

Entropic regularization also improves statistical behavior.
Unregularized OT suffers from a curse of dimensionality: estimating $W_c(\mu,\nu)$ from $n$ samples incurs $\mathcal{O}(n^{-1/d})$ rates~\citep{weed2017sharp}, which degrade rapidly in high dimensions.
Entropic regularization removes this dependence on $d$, yielding a parametric $n^{-1/2}$ rate.

\begin{theorem}[Sample complexity of entropic OT {\citep[Theorem~3]{genevay2019sample}}]
\label{thm:bg-sinkhorn-sample}
\label{thm:bg-entropic-sample}
Let $c$ be $L$-Lipschitz and $C^\infty$ on bounded domains $\mathcal{X},\mathcal{Y} \subset \Rd$, and let $\varepsilon > 0$.
For empirical measures $\hat\mu_n$, $\hat\nu_n$ on $n$ i.i.d.\ samples, the entropic OT cost satisfies
\begin{equation}
\mathbb{E}\bigl[|W_{c,\varepsilon}(\hat\mu_n, \hat\nu_n) - W_{c,\varepsilon}(\mu,\nu)|\bigr] \;=\; \mathcal{O}\left(\frac{e^{\kappa/\varepsilon}}{\sqrt{n}}\right),
\end{equation}
where $\kappa$ depends on $L$, the diameter of the domains, and $\|c\|_\infty$.
\end{theorem}

Since the Sinkhorn divergence $S_{c,\varepsilon}(\mu,\nu) = W_{c,\varepsilon}(\mu,\nu) - \tfrac{1}{2}W_{c,\varepsilon}(\mu,\mu) - \tfrac{1}{2}W_{c,\varepsilon}(\nu,\nu)$ is a linear combination of three entropic OT costs, the triangle inequality immediately gives
\[
\mathbb{E}\bigl[|S_{c,\varepsilon}(\hat\mu_n, \hat\nu_n) - S_{c,\varepsilon}(\mu,\nu)|\bigr] \;=\; \mathcal{O}\left(\frac{e^{\kappa/\varepsilon}}{\sqrt{n}}\right),
\]
with the same rate and the same dependence on $\varepsilon$.

The rate is $n^{-1/2}$ regardless of the dimension $d$, but the constant grows \emph{exponentially} in $1/\varepsilon$.
For the squared Euclidean cost, \citet[Theorem~2]{mena2019statistical} improve this to \emph{polynomial} dependence on $1/\varepsilon$ under subgaussian assumptions on $\mu$ and $\nu$.

This reveals a \textbf{bias--variance trade-off in $\varepsilon$}: larger $\varepsilon$ yields better estimation constants but introduces approximation bias (since $W_{c,\varepsilon} \neq W_c$); smaller $\varepsilon$ reduces bias but degrades the constant. All entropic solvers in this thesis operate at moderate $\varepsilon$ to balance this trade-off on mini-batches.

\begin{remark}[Sample complexity of entropic plans]
\label{rem:bg-entropic-plan-sample}
These rates extend beyond optimal values to optimal \emph{plans}.
\citet[Theorem~1]{rigollet2022sample} show that the entropic dual potentials $(f^\star, g^\star)$ converge at rate $\mathcal{O}(n^{-1/2})$ in $L^2$, with polynomial-in-$1/\varepsilon$ constants for the squared Euclidean cost.
Since the optimal coupling has the Gibbs form $\pi^\star_\varepsilon \propto e^{(f^\star + g^\star - c)/\varepsilon}\,(\mu\otimes\nu)$ (\Cref{prop:bg-entropic-coupling-form}), the plan inherits the same parametric rate by Lipschitz stability of the exponential.
This justifies computing entropic couplings on mini-batches and using them as training targets, as done in GENOT (Chapter~\ref{chap:genot}).
\end{remark}

\section{Unbalanced optimal transport}
\label{sec:bg-unbalanced}

All formulations so far require that the entire source mass reaches the target: $\pi_1 = \mu$ and $\pi_2 = \nu$.
In many applications, this assumption is unrealistic.

\begin{runningexample}[dying cells and outliers]
A new complication: 10\% of the pre-treatment cells are dying and have no biological counterpart in the post-treatment population.
Balanced OT forcibly matches these outliers to the nearest available target cells, distorting the transport for the remaining 90\%.
Unbalanced OT resolves this by allowing mass to be \emph{created or destroyed}: with small $\tau$ (defined below), the solver assigns near-zero weight to the dying cells---effectively soft-removing them without any manual filtering.
Figure~\ref{fig:bg-particles-unbalanced} shows the analogous situation on the target side. This mechanism is central to Chapter~\ref{chap:unbalanced-monge}.
\end{runningexample}

Formally, unbalanced OT relaxes the hard marginal constraints $\pi_1 = \mu$, $\pi_2 = \nu$ by replacing them with soft penalties that measure how far the coupling's marginals deviate from the input measures.

\subsection{Unbalanced Kantorovich problem}
\label{subsec:bg-unbalanced-kantorovich}

The marginal penalties use $\phi$-divergences, a broad class of convex integral functionals that generalize the Kullback--Leibler divergence.

\begin{definition}[$\phi$-divergence]
\label{def:bg-phi-div}
For a convex entropy function $\phi:(0,+\infty)\to[0,+\infty]$ with $\phi(1)=0$, the \emph{$\phi$-divergence} between measures $\alpha$ and $\beta$ is $\D_\phi(\alpha \mid \beta) = \int \phi\bigl(\frac{\diff \alpha}{\diff \beta}\bigr)\diff \beta$.
Important special cases include the KL divergence ($\phi(t) = t\log t - t + 1$) and the $\chi^2$ divergence ($\phi(t) = (t-1)^2$).
\end{definition}

\begin{definition}[Unbalanced Kantorovich problem {\citep{LieroMielkeSavareLong}}]
\label{def:bg-unbalanced-ot}
For $\lambda_1, \lambda_2 > 0$, the unbalanced optimal transport problem replaces the hard marginal constraints of~\eqref{eq:bg-kantorovich} with $\phi$-divergence penalties:
\begin{equation}
\label{eq:bg-unbalanced-ot-noeps}
UW_{\lambda}(\mu,\nu) := \min_{\pi \in \mathcal{M}^+(\mathcal{X}\times\mathcal{Y})} \int_{\mathcal{X}\times\mathcal{Y}} c(\*x,\*y)\,\diff\pi(\*x,\*y) + \lambda_1\,\D_\phi(\pi_1 \mid \mu) + \lambda_2\,\D_\phi(\pi_2 \mid \nu),
\end{equation}
where $\pi_1 = p_1\sharp\pi$ and $\pi_2 = p_2\sharp\pi$ are the marginals of $\pi$.
Larger $\lambda_i$ enforces tighter adherence to the marginals; $\lambda_i \to \infty$ recovers the balanced Kantorovich problem~\eqref{eq:bg-kantorovich}.
\end{definition}

Note that the optimization is over $\mathcal{M}^+(\mathcal{X}\times\mathcal{Y})$---all finite nonnegative measures, not just probability measures---so the coupling may have total mass different from $1$.

\subsection{Duality for the unbalanced problem}
\label{subsec:bg-unbalanced-dual}

The unbalanced problem admits a dual analogous to the Kantorovich dual~\eqref{eq:bg-kantorovich-dual}, where the hard constraint $f \oplus g \le c$ is replaced by soft penalties mediated by the convex conjugate $\phi^\star$.

\begin{theorem}[Unbalanced Kantorovich duality {\citep[Theorem~4.11]{LieroMielkeSavareLong}}]
\label{prop:bg-dual-uot}
Strong duality holds for~\eqref{eq:bg-unbalanced-ot-noeps}:
\begin{equation}
\label{eq:bg-dual-uot}
UW_{\lambda}(\mu,\nu) = \sup_{f,g}\;
\int_\mathcal{X} -\lambda_1\,\phi^\star\bigl(-f(\*x)/\lambda_1\bigr)\,\diff\mu(\*x)
+
\int_\mathcal{Y} -\lambda_2\,\phi^\star\bigl(-g(\*y)/\lambda_2\bigr)\,\diff\nu(\*y),
\end{equation}
where the supremum is over continuous $f$ on $\mathcal{X}$, $g$ on $\mathcal{Y}$ satisfying $f(\*x) + g(\*y) \le c(\*x,\*y)$.
\end{theorem}

Compared to the balanced dual (\Cref{thm:bg-kantorovich-dual}), the integrals $\int f\,\diff\mu$ and $\int g\,\diff\nu$ are replaced by $\phi^\star$-softened versions.
For KL penalties, $\phi^\star(s) = e^s - 1$, so the dual integrands become $\lambda_i(1 - e^{-f/\lambda_i})\,\diff\mu$---smooth approximations to the linear terms that recover them as $\lambda_i \to \infty$.

A key structural consequence of this duality is that the optimal unbalanced coupling equals the optimal \emph{balanced} coupling between optimally reweighted marginals.
We prove and exploit this result in Chapter~\ref{chap:unbalanced-monge} (Theorem~\ref{prop:rebalancing-monge-problem}).

\subsection{Entropic unbalanced OT and the unbalanced Sinkhorn algorithm}
\label{subsec:bg-unbalanced-sinkhorn}

As in the balanced case (\Cref{sec:bg-entropic}), adding entropic regularization to~\eqref{eq:bg-unbalanced-ot-noeps} makes the problem strictly convex and computationally tractable.

\begin{definition}[Entropic unbalanced Kantorovich problem]
\label{def:bg-entropic-unbalanced-ot}
For $\varepsilon > 0$ and $\lambda_1, \lambda_2 > 0$, the entropic unbalanced OT problem is:
\begin{multline}
\label{eq:bg-unbalanced-ot}
\tag{UOT}
UW_{\lambda,\varepsilon}(\mu,\nu) := \min_{\pi \in \mathcal{M}^+(\mathcal{X}\times\mathcal{Y})}\;
  \int_{\mathcal{X}\times\mathcal{Y}} c(\*x,\*y)\,\diff\pi(\*x,\*y)
  + \varepsilon\,\mathrm{KL}(\pi \mid \mu\otimes\nu) \\
  + \lambda_1\,\D_\phi(\pi_1 \mid \mu) + \lambda_2\,\D_\phi(\pi_2 \mid \nu).
\end{multline}
Setting $\varepsilon = 0$ recovers the non-entropic problem~\eqref{eq:bg-unbalanced-ot-noeps}; $\lambda_i \to \infty$ recovers the balanced entropic problem~\eqref{eq:bg-entropic-ot}.
\end{definition}

Figure~\ref{fig:bg-particles-unbalanced} returns to the outlier problem, here with an isolated target rather than a source cell. Relaxing the marginals reduces the mass assigned to this unmatched population while retaining the nearby correspondences.
\par
\input{figures/ot_background/unbalanced}
\par

This problem admits a dual analogous to the balanced entropic dual (\Cref{thm:bg-entropic-dual}), where the linear terms $\int f\,\diff\mu$ and $\int g\,\diff\nu$ are replaced by $\phi^\star$-softened versions.

\begin{proposition}[Entropic unbalanced dual {\citep[Proposition~2]{chizat2018scaling}}]
\label{prop:bg-entropic-unbalanced-dual}
Strong duality holds for~\eqref{eq:bg-unbalanced-ot}:
\begin{multline}
\label{eq:bg-entropic-unbalanced-dual}
UW_{\lambda,\varepsilon}(\mu,\nu) = \sup_{f,g}\;
  \int_\mathcal{X} -\lambda_1\,\phi^\star\bigl(-f(\*x)/\lambda_1\bigr)\,\diff\mu(\*x)
  + \int_\mathcal{Y} -\lambda_2\,\phi^\star\bigl(-g(\*y)/\lambda_2\bigr)\,\diff\nu(\*y) \\
  - \varepsilon\int_{\mathcal{X}\times\mathcal{Y}} e^{(f(\*x)+g(\*y)-c(\*x,\*y))/\varepsilon}\,\diff(\mu\otimes\nu)(\*x,\*y) + \varepsilon.
\end{multline}
As $\lambda_i \to \infty$, the $\phi^\star$ terms reduce to the linear integrals of the balanced dual~\eqref{eq:bg-entropic-dual}.
\end{proposition}

In practice, the most common choice is KL marginal penalties ($\phi(t) = t\log t - t + 1$), for which $\phi^\star(s) = e^s - 1$.
The dual integrands then become $\lambda_i(1 - e^{-f/\lambda_i})\,\diff\mu$---smooth approximations to $\int f\,\diff\mu$ that allow mass creation and destruction.
The optimality conditions yield the same Gibbs-type factorization as in the balanced case (\Cref{prop:bg-entropic-coupling-form}): in the discrete setting, $\mathbf{P}^\star = \mathrm{diag}(\mathbf{u})\,\mathbf{K}\,\mathrm{diag}(\mathbf{v})$ with $\mathbf{K} = e^{-\mathbf{C}/\varepsilon}$.
The difference lies in the fixed-point equations for the scaling vectors: the KL penalties replace exact normalization with a \emph{damped} normalization involving the exponent $\tau_i = \lambda_i / (\lambda_i + \varepsilon) \in (0,1]$.

\begin{remark}[The $\tau$ reparameterization]
\label{rem:bg-tau-convention}
In practice, we specify the degree of unbalancedness via $\tau_i \in (0,1]$ rather than $\lambda_i \in (0,\infty)$.
The $\tau$ parameterization lives on a bounded interval with an intuitive scale: $\tau_i = 1$ is fully balanced, $\tau_i \to 0$ is fully unbalanced, and intermediate values interpolate smoothly.
This convention is adopted by OTT-JAX~\citep{cuturi2022optimal} and throughout this thesis.
\end{remark}

The resulting algorithm is identical to balanced Sinkhorn (\Cref{alg:sinkhorn}) except that each normalization step is raised to the power $\tau_i$:

\begin{equation}
\label{eq:bg-unbalanced-sinkhorn-updates}
\mathbf{u} \gets \bigl(\mathbf{a} \oslash (\mathbf{K}\mathbf{v})\bigr)^{\tau_1}, \qquad \mathbf{v} \gets \bigl(\mathbf{b} \oslash (\mathbf{K}^\top\mathbf{u})\bigr)^{\tau_2}.
\end{equation}

When $\tau_i = 1$, the exponent has no effect and we recover balanced Sinkhorn.
When $\tau_i < 1$, the normalization is damped: the marginals are only partially enforced, allowing the coupling to create or destroy mass.
This can equivalently be read as coordinate ascent on the entropic unbalanced dual~\citep{chizat2018scaling}.

\begin{algorithm}[H]
\caption[Unbalanced Sinkhorn algorithm]{Unbalanced Sinkhorn algorithm~\citep{chizat2018scaling}.}
\label{alg:unbalanced-sinkhorn}
\begin{algorithmic}[1]
\State{\textbf{Input:} cost matrix $\mathbf{C}\in\R^{n\times m}$, marginals $\mathbf{a}\in\R_+^n$, $\mathbf{b}\in\R_+^m$, regularization $\varepsilon > 0$, unbalanced parameters $\tau_1, \tau_2 \in (0,1]$.}
\State{$\mathbf{K} \gets e^{-\mathbf{C}/\varepsilon}$} \Comment{Gibbs kernel, $\mathcal{O}(nm)$}
\State{$\mathbf{v} \gets \mathbf{1}_m$} \Comment{Initialize scaling, $\mathcal{O}(m)$}
\While{not converged}
    \State $\mathbf{u} \gets \bigl(\mathbf{a} \oslash (\mathbf{K}\mathbf{v})\bigr)^{\tau_1}$ \Comment{Soft row normalization, $\mathcal{O}(nm)$}
    \State $\mathbf{v} \gets \bigl(\mathbf{b} \oslash (\mathbf{K}^\top\mathbf{u})\bigr)^{\tau_2}$ \Comment{Soft column normalization, $\mathcal{O}(nm)$}
\EndWhile
\State{$\mathbf{P} \gets \mathrm{diag}(\mathbf{u})\,\mathbf{K}\,\mathrm{diag}(\mathbf{v})$} \Comment{$\mathcal{O}(nm)$}
\State{\textbf{return} $\mathbf{P}$}
\end{algorithmic}
\end{algorithm}

The per-iteration cost is the same as balanced Sinkhorn: $\mathcal{O}(nm)$.
At convergence, the marginal weights $\mathbf{a}_\pi = \mathbf{P}\mathbf{1}$ and $\mathbf{b}_\pi = \mathbf{P}^\top\mathbf{1}$ consistently estimate the optimal reweighting functions at the sample points---providing an interpretable diagnostic of which data regions participate in the transport.

\begin{remark}[Sample complexity of unbalanced entropic OT]
\label{rem:bg-unbalanced-sample}
The parametric sample complexity results from \Cref{subsec:bg-entropic-stats} extend to the unbalanced setting.
\citet[Theorem~7]{sejourne2019sinkhorn} show that, for smooth $\phi^\star$ and $c$ on compact domains, the entropic unbalanced cost satisfies $\mathbb{E}[|UW_{\lambda,\varepsilon}(\hat\mu_n, \hat\nu_n) - UW_{\lambda,\varepsilon}(\mu,\nu)|] = \mathcal{O}(n^{-1/2})$ with constants that depend polynomially on $1/\varepsilon$.
See~\citet[Theorem~4]{sejourne2022unbalanced} for a survey of these results.
\end{remark}

\section{Gromov--Wasserstein transport}
\label{sec:bg-gromov-wasserstein}

All formulations so far require a cross-domain cost $c(\*x,\*y)$ that directly compares source and target points.
In many applications, no such cost is available.

\begin{runningexample}[incomparable measurement spaces]
The biologist upgrades her experiment: pre-treatment cells are profiled by RNA-seq (gene expression in $\R^{20{,}000}$), but post-treatment cells are characterized by a different technology---protein abundance in $\R^{200}$.
The cost $c(\*x,\*y) = \|\*x - \*y\|^2$ is no longer meaningful: one cannot subtract a protein vector from a gene-expression vector.
Yet the underlying cellular state is shared across modalities, and the biologist wants to align the two views.
Figure~\ref{fig:bg-particles-gromov} shows the geometric relations used for this alignment; Figure~\ref{fig:bg-population-gromov} carries the same idea from observed particles to population-level prediction.
\end{runningexample}

The Gromov--Wasserstein framework~\citep{memoli2011gromov} bypasses the need for a cross-domain cost by aligning \emph{intra-domain} geometry: it asks that pairs of points that are close within the source remain close within the target.
We fix intra-domain costs $c_\mathcal{X}:\mathcal{X}\times\mathcal{X}\to\R$ and $c_\mathcal{Y}:\mathcal{Y}\times\mathcal{Y}\to\R$ encoding distances or similarities inside each modality.

We follow the same pattern as Section~\ref{sec:bg-monge-kantorovich}: we first introduce the deterministic Gromov--Monge problem, then relax to the stochastic Gromov--Wasserstein problem, and finally add entropic regularization and unbalanced extensions.

\subsection{The Gromov--Monge problem}
\label{subsec:bg-gromov-monge}

Just as the Monge problem seeks a deterministic transport map for linear OT, one can ask for a deterministic geometry-preserving map between incomparable spaces.

\begin{definition}[Gromov--Monge problem {\citep{memoli2011gromov,dumont2022existence}}]
\label{def:bg-gromov-monge}
Let $\mathcal{D}_\rho^{c_\mathcal{X},c_\mathcal{Y}}(T) := \int_{\mathcal{X}\times\mathcal{X}} \tfrac{1}{2}\bigl|c_\mathcal{X}(\*x,\*x') - c_\mathcal{Y}(T(\*x),T(\*x'))\bigr|^2\,\diff\rho(\*x)\,\diff\rho(\*x')$ denote the \emph{distortion} of map $T$ with respect to reference $\rho$.
The Gromov--Monge problem minimizes distortion over all measure-preserving maps:
\begin{equation}
\label{eq:bg-gromov-monge}
\tag{GM}
\inf_{T:\,T\sharp\mu=\nu}\; \int_{\mathcal{X}\times\mathcal{X}} \tfrac{1}{2}\bigl|c_\mathcal{X}(\*x,\*x') - c_\mathcal{Y}(T(\*x),T(\*x'))\bigr|^2 \,\diff\mu(\*x)\,\diff\mu(\*x') \;=\; \inf_{T:\,T\sharp\mu=\nu} \mathcal{D}_\mu^{c_\mathcal{X},c_\mathcal{Y}}(T).
\end{equation}
\end{definition}

\begin{remark}[Existence of Gromov--Monge maps]
\label{rem:bg-gm-existence}
Unlike the linear Monge problem, where Brenier's theorem (\Cref{thm:bg-brenier}) gives a clean existence and uniqueness result under absolute continuity, the Gromov--Monge problem is considerably more delicate.
The quadratic nature of the objective and the absence of a cross-domain cost make the analysis harder.
\citet{dumont2022existence} established existence in the setting where $c_\mathcal{X} = c_\mathcal{Y}$ (source and target use the same type of intra-domain cost) for two important cases.
For the inner product cost, $c_\mathcal{X} = c_\mathcal{Y} : (\*z,\*z') \mapsto \langle \*z,\*z'\rangle$, an optimal Gromov--Monge map exists whenever $\mu$ is absolutely continuous---an analogue of Brenier's theorem for the geometry-preserving setting.
For the squared Euclidean cost, $c_\mathcal{X} = c_\mathcal{Y} : (\*z,\*z') \mapsto \|\*z-\*z'\|^2$, the situation is more complex: optimal solutions may be \emph{2-maps} (a partition of the source into two regions, each transported by a different map) rather than single maps, and this cannot be strengthened in general.
For other cost choices, existence of Gromov--Monge maps is not guaranteed.
This motivates seeking maps that \emph{approximate} Gromov--Monge optimality without requiring existence---an approach we develop in Chapter~\ref{chap:gromov-monge-gap} through the Gromov--Monge gap regularizer.
\end{remark}

\subsection{The Gromov--Wasserstein problem}
\label{subsec:bg-gw}

Relaxing the deterministic constraint, as Kantorovich did for Monge, leads to the Gromov--Wasserstein problem over couplings.

\begin{definition}[Gromov--Wasserstein problem {\citep{memoli2011gromov}}]
\label{def:bg-gw}
The Gromov--Wasserstein problem seeks the coupling that minimizes the mismatch between intra-domain distances---a coupling $\pi$ has low GW cost if pairs $(\*x,\*x')$ close under $c_\mathcal{X}$ are matched to pairs $(\*y,\*y')$ equally close under $c_\mathcal{Y}$:
\begin{equation}
\label{eq:bg-gw}
\tag{GW}
GW_{c_\mathcal{X}, c_\mathcal{Y}}(\mu,\nu) := \inf_{\pi\in\Pi(\mu,\nu)}\; \int_{(\mathcal{X}\times\mathcal{Y})^2} \tfrac{1}{2}\bigl|c_\mathcal{X}(\*x,\*x') - c_\mathcal{Y}(\*y,\*y')\bigr|^2 \,\diff\pi(\*x,\*y)\,\diff\pi(\*x',\*y').
\end{equation}
\end{definition}

Returning to the two measurement spaces, Figure~\ref{fig:bg-particles-gromov} compares within-space distances for two proposed correspondences, without directly subtracting source and target vectors.
\par
\input{figures/ot_background/gromov}
\par

The coupling $\pi$ appears \emph{twice} in the integrand, making the objective quartic in $\pi$ rather than linear.
This turns GW into a quadratic assignment problem---NP-hard in general---but tractable in practice via the alternating linearization scheme described in \Cref{subsec:bg-entropic-gw}.

\begin{proposition}[Existence of GW couplings {\citep[Proposition~2]{memoli2011gromov}}]
\label{prop:bg-gw-existence}
On compact metric measure spaces, the GW problem~\eqref{eq:bg-gw} admits a minimizer.
\end{proposition}

Beyond providing optimal couplings, the GW value defines a genuine metric on the space of metric measure spaces.

\begin{theorem}[GW as a metric {\citep[Theorem~5]{memoli2011gromov}}]
\label{thm:bg-gw-metric}
$GW_{c_\mathcal{X}, c_\mathcal{Y}}^{1/2}$ defines a metric on the space of compact metric measure spaces, up to measure-preserving isometries:
$GW \ge 0$; $GW(\mu,\nu) = 0$ iff $(\mathcal{X}, c_\mathcal{X}, \mu)$ and $(\mathcal{Y}, c_\mathcal{Y}, \nu)$ are isomorphic as metric measure spaces; and the triangle inequality holds.
\end{theorem}

The GW distance captures a notion of shape similarity: two spaces are at GW distance zero if and only if one can be mapped to the other by a measure-preserving isometry---a map that perfectly preserves all pairwise distances.
Unlike the Wasserstein distance, GW does not require $\mathcal{X}$ and $\mathcal{Y}$ to share an ambient metric; it is therefore applicable whenever only internal structure (pairwise distances, similarities) is known.
This makes GW the natural transport distance for comparing molecular graphs in cheminformatics, point clouds in different dimensions, and---crucially for this thesis---multi-modal biological measurements such as RNA and protein profiles.

The price of this flexibility is computational: GW is a quartic program (NP-hard in the discrete setting), compared to the linear Kantorovich program.
Entropic regularization and alternating linearization (\Cref{alg:entropic-gw}) recover tractability.

The population view in Figure~\ref{fig:bg-population-gromov} separates matching the observed particles from predicting a target distribution for a source input. This is the conditional prediction problem developed in Chapter~\ref{chap:genot}; Chapter~\ref{chap:gromov-monge-gap} instead learns maps using a distortion-based regularizer.
\input{figures/ot_background/population_gromov}

\subsection{Fused Gromov--Wasserstein}
\label{subsec:bg-fgw}

The pure GW formulation assumes that the two domains are entirely incomparable: no cross-domain cost exists.
In many applications, however, the source and target are only \emph{partially} incomparable---some information is shared across domains, while the rest is modality-specific.
For instance, two single-cell measurement technologies may produce different molecular readouts (RNA expression in $\R^p$ vs.\ protein abundance in $\R^q$, which cannot be compared directly) but share auxiliary metadata such as cell-type annotations or spatial coordinates.
Similarly, in graph classification, two molecular graphs may have incomparable topologies but share node-level attributes such as atom types~\citep{titouan2019optimal}.

\begin{runningexample}[partially incomparable spaces]
The biologist's RNA-seq and protein measurements live in incomparable spaces (\Cref{subsec:bg-gromov-monge}), but she also has \emph{cell-type labels} for both modalities---a shared feature that can be compared directly.
Pure GW would align the two modalities using only their internal geometry, ignoring the labels.
But when two cells share the same label, they should be matched preferentially.
The two-point example in Figure~\ref{fig:visual-fused-geometry} illustrates how a shared feature distinguishes correspondences that geometry alone cannot separate.
FGW exploits both signals: it uses GW to align the modality-specific structure (RNA pairwise similarities vs.\ protein pairwise similarities), while simultaneously penalizing label mismatches via a standard OT term on the shared features.
\end{runningexample}

Fused Gromov--Wasserstein (FGW)~\citep{vayer2020fused} handles this by combining a linear OT term on the shared features with a GW term on the modality-specific structure.
Concretely, suppose data points decompose as $(\*u, \*x) \in \Omega \times \mathcal{X}$ on the source side and $(\*v, \*y) \in \Omega \times \mathcal{Y}$ on the target side, where $\*u, \*v \in \Omega$ are comparable features and $\*x \in \mathcal{X}$, $\*y \in \mathcal{Y}$ are modality-specific.
FGW has found applications in graph classification~\citep{titouan2019optimal,vayer2020fused}, brain-imaging alignment~\citep{thual2023aligning}, and single-cell multi-omics integration~\citep{demetci2022scot}; Chapter~\ref{chap:genot} uses it for cross-modality cell-profile generation.

\begin{definition}[Fused Gromov--Wasserstein {\citep{vayer2020fused}}]
\label{def:bg-fgw}
Given a cross-domain cost $c:\Omega\times\Omega\to\R$ on the shared features, intra-domain costs $c_\mathcal{X}$, $c_\mathcal{Y}$ on the modality-specific components, and a trade-off parameter $\alpha\in[0,1]$:
\begin{multline}
\label{eq:bg-fgw}
\tag{FGW}
FGW_{c_\mathcal{X},c_\mathcal{Y}}^\alpha(\mu,\nu) := \inf_{\pi\in\Pi(\mu,\nu)}\;
  (1-\alpha)\int c(\*u,\*v)\,\diff\pi\bigl((\*u,\*x),(\*v,\*y)\bigr) \\
  +\; \alpha\int \tfrac{1}{2}\bigl|c_\mathcal{X}(\*x,\*x') - c_\mathcal{Y}(\*y,\*y')\bigr|^2
    \,\diff\pi\bigl((\*u,\*x),(\*v,\*y)\bigr)\,\diff\pi\bigl((\*u',\*x'),(\*v',\*y')\bigr).
\end{multline}
Setting $\alpha=0$ recovers Kantorovich OT on the shared features; $\alpha=1$ recovers pure GW on the modality-specific structure.
\end{definition}

The linear term penalizes displacement in the shared feature space: matched points $(\*u,\*v)$ should have similar features.
The quadratic term penalizes distortion of the modality-specific geometry: pairs that are close within the source modality should remain close within the target modality.
The parameter $\alpha$ controls the relative importance of these two objectives.

\begin{remark}[The fused term as a tiebreaker]
\label{rem:bg-fgw-tiebreaker}
Unlike the linear Kantorovich problem, the GW problem ($\alpha = 1$) generally admits multiple optimal couplings.
The fused term ($\alpha < 1$) acts as a tiebreaker: among couplings that achieve similar GW cost, it selects the one that also aligns the shared features.
This significantly improves stability in practice, as demonstrated in the GENOT experiments (Chapter~\ref{chap:genot}).
\end{remark}

\subsection{Entropic Gromov--Wasserstein}
\label{subsec:bg-entropic-gw}

Just as entropic regularization transforms linear OT into a smooth problem solvable by Sinkhorn (\Cref{sec:bg-entropic}), it plays the same role for GW.

\begin{definition}[Entropic GW {\citep{peyre2016gromov}}]
\label{def:bg-entropic-gw}
For $\varepsilon > 0$, the entropic GW problem adds a KL penalty to~\eqref{eq:bg-gw}:
\begin{multline}
\label{eq:bg-entropic-gw}
GW_{c_\mathcal{X}, c_\mathcal{Y}, \varepsilon}(\mu,\nu) := \inf_{\pi\in\Pi(\mu,\nu)}\;
  \int_{(\mathcal{X}\times\mathcal{Y})^2} \tfrac{1}{2}\bigl|c_\mathcal{X}(\*x,\*x') - c_\mathcal{Y}(\*y,\*y')\bigr|^2
    \,\diff\pi(\*x,\*y)\,\diff\pi(\*x',\*y') \\
  +\; \varepsilon\,\mathrm{KL}(\pi \mid \mu\otimes\nu).
\end{multline}
As in entropic linear OT, the KL term smooths the coupling, guarantees uniqueness for a fixed linearization, and makes the problem tractable.
The entropic FGW problem adds the fused linear term analogously.
\end{definition}

\paragraph{Discrete solver: alternating linearization.}
The GW objective is quartic in $\pi$ and cannot be minimized directly.
The key idea is to \emph{linearize}: fix $\pi$ in one of its two occurrences and optimize over the other.
In the discrete setting with cost matrices $\mathbf{C}_\mathcal{X} \in \R^{n\times n}$, $\mathbf{C}_\mathcal{Y} \in \R^{m\times m}$ and marginals $\mathbf{a}, \mathbf{b}$, expanding $\frac{1}{2}(\mathbf{C}_{\mathcal{X},ii'} - \mathbf{C}_{\mathcal{Y},jj'})^2$ and noting that the terms depending only on the marginals are constant w.r.t.\ $\mathbf{P}$, the entropic GW objective reduces to
\[
Q_\varepsilon(\mathbf{P}) = \mathrm{const} - \langle \mathbf{C}_\mathcal{X}\mathbf{P}\mathbf{C}_\mathcal{Y},\, \mathbf{P}\rangle_F + \varepsilon\,\mathrm{KL}(\mathbf{P} \mid \mathbf{a}\mathbf{b}^\top).
\]
Fixing the current iterate $\mathbf{P}^{(t)}$ in one copy and optimizing over the other, the objective becomes linear in $\mathbf{P}$:
\[
\mathbf{P}^{(t+1)} = \argmin_{\mathbf{P} \in U(\mathbf{a},\mathbf{b})}\; \langle \mathbf{L}^{(t)},\, \mathbf{P}\rangle + \varepsilon\,\mathrm{KL}(\mathbf{P} \mid \mathbf{a}\mathbf{b}^\top), \qquad \mathbf{L}^{(t)} := -\mathbf{C}_\mathcal{X}\,\mathbf{P}^{(t)}\,\mathbf{C}_\mathcal{Y}.
\]
This is exactly an entropic linear OT problem with cost $\mathbf{L}^{(t)}$, solvable by Sinkhorn (\Cref{alg:sinkhorn}).
Alternating between the linearization and Sinkhorn steps defines \Cref{alg:entropic-gw} and converges to a stationary point of the quartic objective~\citep{peyre2016gromov}.

\begin{algorithm}[H]
\caption[Entropic (fused) GW solver]{Entropic (fused) Gromov--Wasserstein solver~\citep{peyre2016gromov,scetbon2022linear}.}
\label{alg:entropic-gw}
\begin{algorithmic}[1]
\State{\textbf{Input:} cost matrices $\mathbf{C}_\mathcal{X}\in\R^{n\times n}$, $\mathbf{C}_\mathcal{Y}\in\R^{m\times m}$, marginals $\mathbf{a}$, $\mathbf{b}$, regularization $\varepsilon > 0$, fused cost $\mathbf{C}$ (optional), $\alpha \in [0,1]$.}
\State{$\mathbf{P} \gets \mathbf{a}\mathbf{b}^\top$} \Comment{Initialize with independent coupling, $\mathcal{O}(nm)$}
\While{not converged}
    \State $\mathbf{L} \gets -\mathbf{C}_\mathcal{X}\,\mathbf{P}\,\mathbf{C}_\mathcal{Y}$ \Comment{Linearized GW cost, $\mathcal{O}(n^2m + nm^2)$; {\color{Teal}$\mathcal{O}(nm(d_\mathcal{X}+d_\mathcal{Y}))$ for structured costs}}
    \If{fused}
        \State $\mathbf{L} \gets \alpha\,\mathbf{L} + (1-\alpha)\,\mathbf{C}$ \Comment{Blend with linear cost, $\mathcal{O}(nm)$}
    \EndIf
    \State $\mathbf{P} \gets \textsc{Sinkhorn}(\mathbf{L}, \mathbf{a}, \mathbf{b}, \varepsilon)$ \Comment{\Cref{alg:sinkhorn}, $\mathcal{O}(nm)$ per inner iter.}
\EndWhile
\State{\textbf{return} $\mathbf{P}$}
\end{algorithmic}
\end{algorithm}

\begin{figure}[tbp]
\centering
\visualcaptionstyle
\includegraphics[width=\linewidth]{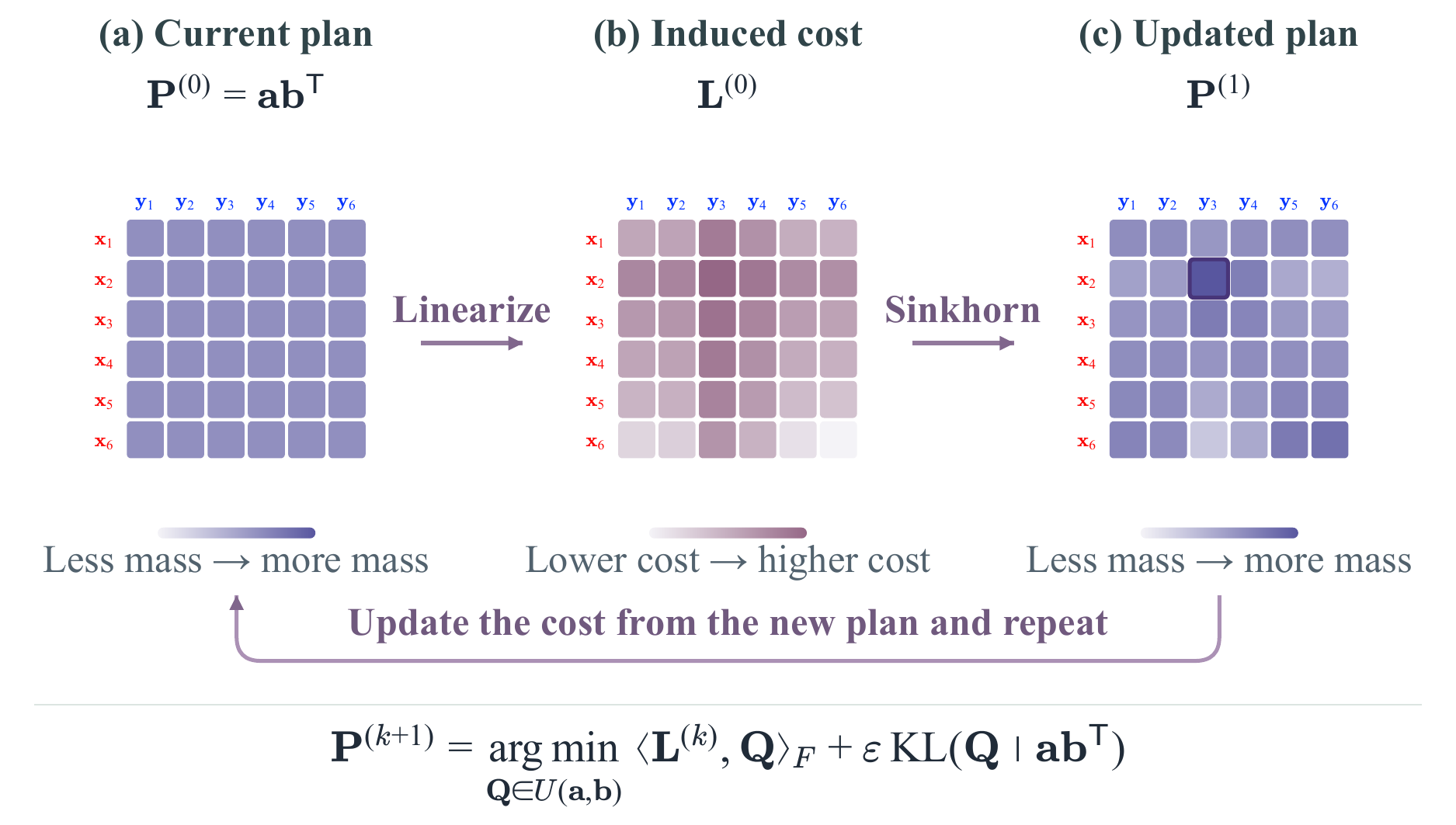}
\caption[Alternating cost updates and Sinkhorn steps for entropic GW]{\textbf{The coupling determines the next transport cost.} The three matrices show the first update of a synthetic six-by-six example, following the alternating procedure in Algorithm~\ref{alg:entropic-gw}. \textbf{(a)} The initial plan $\mathbf P^{(0)}=\mathbf a\mathbf b^\top$ is the independent coupling of uniform marginals. \textbf{(b)} Its induced cost $\mathbf L^{(0)}$ is constructed using the linearization given above. For display only, the smallest cost is subtracted from all entries, so the cost colors encode relative values without changing the entropic OT minimizer. \textbf{(c)} Sinkhorn returns $\mathbf P^{(1)}$; the outlined entry is its largest mass. The two plan panels share one color scale, whereas the cost panel has a separate scale: darker cells denote larger values in each panel. The return arrow feeds the updated plan into the next cost computation, and the formula below states the generic inner step.}
\label{fig:visual-gw-solver}
\end{figure}

Figure~\ref{fig:visual-gw-solver} follows one iteration of this procedure: the current coupling determines a linearized cost, a Sinkhorn step updates the coupling, and the new plan supplies the next cost.

Each outer iteration reduces to a standard Sinkhorn problem with a data-dependent cost.

\paragraph{Reduced complexity for structured costs.}
The computational bottleneck is the linearization $\mathbf{L} \gets -\mathbf{C}_\mathcal{X}\,\mathbf{P}\,\mathbf{C}_\mathcal{Y}$, which naively requires two dense matrix multiplications at $\mathcal{O}(n^2m + nm^2)$ (cubic when $n = m$).
This is the dominant cost per outer iteration and determines whether the GW solver is practical at scale.
\citet{scetbon2022linear} observed that for the two cost families most commonly used in practice, the cost matrices admit low-rank factorizations that reduce the linearization to \emph{quadratic} complexity.

\begin{enumerate}
\item \textbf{Inner product cost} ($c_\mathcal{X}(\*x,\*x') = \langle \*x, \*x'\rangle$).
The cost matrix is the Gram matrix $\mathbf{C}_\mathcal{X} = \mathbf{X}\mathbf{X}^\top$, which has rank at most $d_\mathcal{X}$.
The linearization decomposes as $\mathbf{L} = -(\mathbf{X}\mathbf{X}^\top)\mathbf{P}(\mathbf{Y}\mathbf{Y}^\top) = -\mathbf{X}(\mathbf{X}^\top\mathbf{P}\mathbf{Y})\mathbf{Y}^\top$, computed right-to-left:
the inner product $\mathbf{X}^\top\mathbf{P}\mathbf{Y} \in \R^{d_\mathcal{X}\times d_\mathcal{Y}}$ costs $\mathcal{O}(nmd_\mathcal{X})$, left-multiplication by $\mathbf{X}$ costs $\mathcal{O}(nd_\mathcal{X}d_\mathcal{Y})$, and right-multiplication by $\mathbf{Y}^\top$ costs $\mathcal{O}(nmd_\mathcal{Y})$.
Total: $\mathcal{O}(nm(d_\mathcal{X}+d_\mathcal{Y}))$.

\item \textbf{Squared Euclidean cost} ($c_\mathcal{X}(\*x,\*x') = \|\*x - \*x'\|^2$).
Writing $z_i = \|\mathbf{x}_i\|^2$, the cost matrix decomposes as
\[
\mathbf{C}_\mathcal{X} = z\mathbf{1}^\top + \mathbf{1}z^\top - 2\mathbf{X}\mathbf{X}^\top = \mathbf{A}_1\mathbf{A}_2^\top, \quad \text{with } \mathbf{A}_1 = [z,\,\mathbf{1}_n,\,-\sqrt{2}\mathbf{X}], \; \mathbf{A}_2 = [\mathbf{1}_n,\,z,\,\sqrt{2}\mathbf{X}],
\]
which has rank $d_\mathcal{X} + 2$.
The same right-to-left multiplication strategy applies, giving total cost $\mathcal{O}(nm(d_\mathcal{X}+d_\mathcal{Y}))$~\citep{scetbon2022linear}.
\end{enumerate}

In both cases, the linearization drops from cubic to \emph{quadratic} in $n$ when $d \ll n$---a condition satisfied in virtually all ML applications.
The reduced complexity is indicated in \Cref{alg:entropic-gw}.

\begin{remark}[Approximation bias of entropic GW]
\label{rem:bg-egw-approx}
As in the linear case (\Cref{rem:bg-entropic-approx}), entropic regularization introduces an approximation bias~\citep[Proposition~1]{zhang2023gromovwasserstein}:
\[
\bigl|GW_{c_\mathcal{X},c_\mathcal{Y},\varepsilon}(\mu,\nu) - GW_{c_\mathcal{X},c_\mathcal{Y}}(\mu,\nu)\bigr| \;=\; \mathcal{O}(\varepsilon\log(1/\varepsilon)),
\]
where the constant depends on the dimensions and the fourth moments of $\mu$ and $\nu$ (for squared Euclidean intra-domain costs).
Both the optimal value and the optimal coupling converge to their unregularized counterparts as $\varepsilon \to 0$~\citep[Proposition~2]{zhang2023gromovwasserstein}.
\end{remark}

\begin{remark}[Sample complexity of entropic GW]
\label{thm:bg-gw-sample}
\label{rem:bg-egw-sample}
Entropic GW enjoys parametric sample complexity analogous to entropic linear OT.
\citet[Theorem~2]{zhang2023gromovwasserstein} show that, for fixed $\varepsilon > 0$ and sub-Weibull measures,
\[
\mathbb{E}\bigl[|GW_{c_\mathcal{X},c_\mathcal{Y},\varepsilon}(\hat\mu_n,\hat\nu_n) - GW_{c_\mathcal{X},c_\mathcal{Y},\varepsilon}(\mu,\nu)|\bigr] \;=\; \mathcal{O}(n^{-1/2}),
\]
with constants depending polynomially on $1/\varepsilon$ and the dimensions.
In contrast, the unregularized GW cost suffers from a curse of dimensionality: the rate degrades to $\mathcal{O}(n^{-2/\max(d,4)})$~\citep[Theorem~3]{zhang2023gromovwasserstein}.
This justifies the use of mini-batch entropic GW solvers in Chapters~\ref{chap:genot} and~\ref{chap:gromov-monge-gap}.
\end{remark}

\subsection{Unbalanced Gromov--Wasserstein}
\label{subsec:bg-unbalanced-gw}
\label{subsec:bg-unbalanced-gw-solver}

Extending GW to the unbalanced setting requires more care than in the linear case.
In linear unbalanced OT (\Cref{def:bg-entropic-unbalanced-ot}), one replaces the marginal constraints with standard KL penalties $\mathrm{KL}(\pi_1 \mid \mu)$.
For GW, this approach breaks down: because the GW objective is \emph{quadratic} in $\pi$, using standard (linear) KL penalties on the marginals destroys the conic structure needed for the problem to be well posed~\citep{sejourne2023the-unbalanced-gromov}.

\begin{definition}[Tensorized KL divergence {\citep{sejourne2023the-unbalanced-gromov}}]
\label{def:bg-tensorized-kl}
The \emph{tensorized} KL divergence operates on the product space $(\mathcal{X}\times\mathcal{Y})^2$, matching the quadratic structure of the GW integrand:
\[
\mathrm{KL}^\otimes(\alpha \mid \beta) \;:=\; \mathrm{KL}(\alpha\otimes\alpha \mid \beta\otimes\beta).
\]
When $\alpha$ is a product measure, $\mathrm{KL}^\otimes$ reduces to twice the standard KL; for non-product couplings, it is strictly weaker---a necessary concession for preserving the conic structure of the quadratic objective.
\end{definition}

\begin{definition}[Unbalanced (fused) entropic GW {\citep{sejourne2023the-unbalanced-gromov}}]
\label{def:bg-unbalanced-gw}
For $\varepsilon \ge 0$ and $\lambda_1, \lambda_2 > 0$, the unbalanced (entropic) GW problem is:
\begin{multline}
\label{eq:bg-unbalanced-gw}
\tag{UGW}
\min_{\pi\in\mathcal{M}^+(\mathcal{X}\times\mathcal{Y})}
  \int_{(\mathcal{X}\times\mathcal{Y})^2} \tfrac{1}{2}\bigl|c_\mathcal{X}(\*x,\*x') - c_\mathcal{Y}(\*y,\*y')\bigr|^2
    \,\diff\pi(\*x,\*y)\,\diff\pi(\*x',\*y') \\
  + \varepsilon\,\mathrm{KL}^\otimes(\pi \mid \mu\otimes\nu)
  + \lambda_1\,\mathrm{KL}^\otimes(\pi_1 \mid \mu)
  + \lambda_2\,\mathrm{KL}^\otimes(\pi_2 \mid \nu).
\end{multline}
Setting $\varepsilon = 0$ gives the non-entropic unbalanced GW; $\lambda_i\to\infty$ recovers balanced (entropic) GW.
The fused variant replaces the quadratic integrand with the combined linear--quadratic cost weighted by $\alpha$.
\end{definition}

Figure~\ref{fig:bg-particles-unbalanced_gromov} combines the two complications of the running example: incomparable measurement spaces and a population with no counterpart. It shows how marginal relaxation retains the shared geometric structure without forcing every atom to participate.
\par
\input{figures/ot_background/unbalanced_gromov}
\par

\paragraph{Solver.}
The unbalanced variant follows the same alternating linearization template as \Cref{alg:entropic-gw}, but replaces the inner Sinkhorn call with unbalanced Sinkhorn (\Cref{alg:unbalanced-sinkhorn}).
The same structured-cost complexity reduction from \Cref{alg:entropic-gw} applies here.

\begin{algorithm}[H]
\caption[Unbalanced entropic (fused) GW solver]{Unbalanced entropic (fused) Gromov--Wasserstein solver.}
\label{alg:unbalanced-entropic-gw}
\begin{algorithmic}[1]
\State{\textbf{Input:} cost matrices $\mathbf{C}_\mathcal{X}$, $\mathbf{C}_\mathcal{Y}$, marginals $\mathbf{a}$, $\mathbf{b}$, $\varepsilon > 0$, unbalanced penalties $\lambda_1, \lambda_2 > 0$, fused cost $\mathbf{C}$ (optional), $\alpha \in [0,1]$.}
\State{$\tau_1 \gets \lambda_1/(\lambda_1 + \varepsilon)$, \; $\tau_2 \gets \lambda_2/(\lambda_2 + \varepsilon)$} \Comment{Reparameterize, $\mathcal{O}(1)$}
\State{$\mathbf{P} \gets \mathbf{a}\mathbf{b}^\top$} \Comment{$\mathcal{O}(nm)$}
\While{not converged}
    \State $\mathbf{L} \gets -\mathbf{C}_\mathcal{X}\,\mathbf{P}\,\mathbf{C}_\mathcal{Y}$ \Comment{Linearized GW cost, $\mathcal{O}(n^2m + nm^2)$; {\color{Teal}$\mathcal{O}(nm(d_\mathcal{X}+d_\mathcal{Y}))$ for structured costs}}
    \If{fused}
        \State $\mathbf{L} \gets \alpha\,\mathbf{L} + (1-\alpha)\,\mathbf{C}$ \Comment{Blend with linear cost, $\mathcal{O}(nm)$}
    \EndIf
    \State $\mathbf{P} \gets \textsc{UnbalancedSinkhorn}(\mathbf{L}, \mathbf{a}, \mathbf{b}, \varepsilon, \lambda_1, \lambda_2)$ \Comment{\Cref{alg:unbalanced-sinkhorn}, $\mathcal{O}(nm)$ per iter.}
\EndWhile
\State{\textbf{return} $\mathbf{P}$}
\end{algorithmic}
\end{algorithm}

\section{Flow matching}
\label{sec:bg-flow-matching}

The OT formulations above define \emph{what} to optimize---which coupling or map to learn.
They do not directly answer \emph{how} to parameterize and train a neural network to approximate the solution.
The simplest approach is to parameterize a transport map directly as a neural network $T_\theta$ and train it with an OT-derived loss---this is the strategy used in the Monge gap (Chapter~\ref{chap:monge-gap}) and Gromov--Monge gap (Chapter~\ref{chap:gromov-monge-gap}) chapters.

An alternative, inspired by diffusion models~\citep{ho2020denoising,song2021scorebased}, is to parameterize the transport \emph{implicitly} via a neural velocity field that is integrated at inference time.
Flow matching~\citep{lipman2023flow} takes this approach: it turns an OT coupling into a simulation-free regression objective for a velocity field.
The key advantage over direct parametrization is \emph{iterative refinement}: the ODE integration produces the output through many small steps, giving the network more capacity to represent complex, multi-modal transport maps~\citep{lipman2023flow,liu2023flow}.
This separation of concerns---OT defines the target, flow matching defines the training---is the architectural principle underlying GENOT (Chapter~\ref{chap:genot}).

\begin{runningexample}[generalizing to new cells]
The biologist has computed an optimal coupling on her $5{,}000 \times 5{,}000$ training cells using one of the solvers above.
But she now wants to predict the fate of a \emph{new} cell $\*x$ not in the training set.
The discrete coupling $\pi^\star$ does not generalize: it assigns mass only to the training points.
This is the passage from observed particles to population predictions depicted in Figures~\ref{fig:bg-population-monge} and~\ref{fig:bg-population-gromov}.
Flow matching closes this gap: it trains a neural velocity field on pairs drawn from $\pi^\star$ and, at inference time, integrates the learned ODE starting from any input $\*x$ to generate a predicted post-treatment state---turning the discrete coupling into a continuous, generalizing model.
\end{runningexample}

\subsection{Flow matching}
\label{subsec:bg-fm}
\label{subsec:bg-cnf}

A \emph{continuous normalizing flow} (CNF)~\citep{chen2018neural} defines a time-dependent diffeomorphism via a neural ODE: given a velocity field $v_t : \Rd \to \Rd$, the flow $\phi_t$ satisfies $\frac{\diff}{\diff t}\phi_t(\*x) = v_t(\phi_t(\*x))$ with $\phi_0(\*x) = \*x$, and the push-forward $(\phi_t)\sharp\mu$ traces a continuous path from a source $\mu$ at $t=0$ to a target $\nu \approx (\phi_1)\sharp\mu$ at $t=1$.

Training a CNF by backpropagating through the ODE solver is expensive.
Flow matching~\citep{lipman2023flow} sidesteps this with a simulation-free regression objective.
Given a coupling $\pi$ between source and target and a pair $(X_0, X_1) \sim \pi$, one forms the linear interpolant $[X_0, X_1]_t = (1-t)X_0 + tX_1$ and trains a neural velocity field $v_{t,\theta}$ to predict the displacement:
\begin{equation}
\label{eq:bg-fm-loss}
\mathcal{L}_{\mathrm{FM}}(\theta) = \mathbb{E}_{t\sim\mathcal{U}([0,1]),\,(X_0,X_1)\sim\pi}\bigl[\|v_{t,\theta}([X_0, X_1]_t) - (X_1 - X_0)\|^2\bigr].
\end{equation}
This is a standard regression loss---no ODE integration is needed during training, only at inference time.

Figure~\ref{fig:bg-particles-flow_matching} completes the running example: panel~(a) follows particles through the learned velocity field, and panel~(b) shows the regression target used to train that field from paired endpoints.
\par
\input{figures/ot_background/flow_matching}
\par

\begin{theorem}[Marginal preservation {\citep[Theorem~1]{lipman2023flow}}]
\label{thm:bg-fm-marginal}
In the infinite-capacity limit, the flow generated by the optimal velocity field $v_t^\star$ satisfies $(\phi_1^\star)\sharp\mu = \nu$: the learned flow preserves the marginal distributions of the target coupling.
\end{theorem}

\begin{remark}[Flow matching preserves marginals but not couplings]
\label{rem:bg-fm-coupling}
\Cref{thm:bg-fm-marginal} guarantees that the learned flow preserves the \emph{marginal} distributions, but it does \emph{not} in general preserve the \emph{coupling} structure of $\pi$.
Concretely, if $(X_0, X_1) \sim \pi$ and the flow maps $X_0 \mapsto \phi_1(X_0)$, the induced coupling $(\Id, \phi_1)\sharp\mu$ may differ from $\pi$.
\citet{liu2023flow} showed that coupling preservation holds when $\pi$ is the optimal coupling for a \emph{convex} cost $c(\*x,\*y) = h(\*x - \*y)$ with $h$ strictly convex---in that case, the optimal map is unique (\Cref{thm:bg-monge-existence}) and the flow recovers it.
For non-convex costs (e.g., the Coulomb cost $c(\*x,\*y) = 1/\|\*x-\*y\|$), standard flow matching fails to preserve the coupling signal from mini-batches; see~\citet{debortoli2023augmented} and the experimental illustration in \Cref{app:genot} (Figure~\ref{fig:coulomb_cost}).
GENOT (Chapter~\ref{chap:genot}) resolves this by learning \emph{conditional} flows $\phi_1(\cdot \mid \*x)$ for each source point, which preserve the full conditional structure $\pi(\cdot \mid \*x)$ by construction.
\end{remark}

\subsection{OT-guided flow matching}
\label{subsec:bg-ot-fm}

The choice of coupling $\pi$ in the FM loss~\eqref{eq:bg-fm-loss} profoundly affects the quality and efficiency of the learned trajectories~\citep{tong2024improving,pooladian2023multisample}.
When $\pi = \pi^\star$ is an optimal OT coupling for~\eqref{eq:bg-kantorovich}, the loss becomes:
\begin{equation}
\label{eq:bg-ot-fm-loss}
\mathcal{L}_{\mathrm{OT-FM}}(\theta) = \mathbb{E}_{t\sim\mathcal{U}[0,1],\,(X_0,X_1)\sim\pi^\star}\bigl[\|v_{t,\theta}([X_0, X_1]_t) - (X_1 - X_0)\|^2\bigr].
\end{equation}
The only difference from standard FM is the distribution over training pairs.

In practice, the population coupling $\pi^\star$ is unavailable in closed form and must be approximated on each mini-batch.
Two strategies are used:
\begin{itemize}
  \item \textbf{Sinkhorn pairing}: sample $\{X_0^{(i)}\} \sim \mu$ and $\{X_1^{(j)}\} \sim \nu$, compute $\hat{\mathbf{P}} = \textsc{Sinkhorn}(\mathbf{C},\allowbreak \mathbf{a},\allowbreak \mathbf{b},\allowbreak \varepsilon)$ (\Cref{alg:sinkhorn}) with a small $\varepsilon$, and draw pairs $(X_0^{(i)}, X_1^{(j)})$ with probability proportional to $\hat{\mathbf{P}}_{ij}$. Here Sinkhorn serves as a fast approximation $\mathcal{O}(n^2)$ routine for the true OT coupling; the entropic regularization is a computational device, not a modeling choice. Sinkhorn pairing dominates in practice due to its quadratic cost and GPU-friendliness.
  \item \textbf{Discrete matching} ($\varepsilon = 0$): find the optimal permutation via the Hungarian algorithm in $\mathcal{O}(n^3)$ and pair each source point deterministically with its matched target~\citep{pooladian2023multisample}.
\end{itemize}

\paragraph{Why OT-pairing helps.}
The choice of coupling determines the lengths of the training paths $[X_0, X_1]_t$.
With the independent coupling $\mu\otimes\nu$, source and target points are paired at random, producing long paths that the velocity field must learn to navigate.
OT pairing shortens these paths by matching each $X_0$ to a nearby $X_1$ under cost $c$.
For the Euclidean cost $c(\*x,\*y) = \|\*x - \*y\|$, the optimal pairing produces \emph{non-crossing} paths: if two linear interpolants $[X_0, X_1]_t$ and $[X_0', X_1']_t$ were to cross, swapping the targets would strictly reduce the total cost by the triangle inequality.
For the squared Euclidean cost $c(\*x,\*y) = \|\*x - \*y\|^2$, paths may cross, but OT pairing minimizes the total kinetic energy $\int_0^1 \|X_1 - X_0\|^2\,\diff t$---the objective of the Benamou--Brenier dynamical formulation~\citep{benamou2000computational},\ref{rem:bg-benamou-brenier}.
In both cases, the resulting velocity field is smoother and easier to regress, leading to faster convergence and fewer neural function evaluations at inference~\citep{tong2024improving,pooladian2023multisample}.
In the limit of many samples with $c(\*x,\*y)=\|\*x-\*y\|^2$, OT-paired FM converges to the Monge map~\citep{pooladian2023multisample}.

\begin{remark}[Connection to the Benamou--Brenier formulation]
\label{rem:bg-benamou-brenier}
The Benamou--Brenier formulation~\citep{benamou2000computational} recasts OT as a \emph{dynamical} problem: find a velocity field $v_t$ and a time-dependent density $\rho_t$ minimizing the kinetic energy subject to the continuity equation and endpoint constraints:
\begin{equation}
\label{eq:bg-benamou-brenier}
\inf_{v_t,\rho_t}\; \int_0^1 \int_{\Rd} \|v_t(\*x)\|^2\,\rho_t(\*x)\,\diff \*x\,\diff t, \qquad \text{s.t.}\quad \partial_t \rho_t + \mathrm{div}(\rho_t v_t) = 0,\quad \rho_0 = \mu,\; \rho_1 = \nu.
\end{equation}
For the squared Euclidean cost, the optimal value of~\eqref{eq:bg-benamou-brenier} equals $W_2^2(\mu,\nu)$, and the optimal velocity field generates the displacement interpolation between $\mu$ and $\nu$~\citep{benamou2000computational}.
OT-paired flow matching with $c(\*x,\*y) = \|\*x-\*y\|^2$ can be seen as a discrete, sample-based approximation to this dynamical problem: the linear interpolants $[X_0, X_1]_t$ between OT-paired samples approximate the geodesic paths of~\eqref{eq:bg-benamou-brenier}, and the FM loss trains a velocity field to follow them.
\end{remark}


\begin{remark}[Bridge matching]
\label{rem:bg-bridge-matching}
Flow matching uses the \emph{deterministic} linear interpolant $[X_0, X_1]_t = (1-t)X_0 + tX_1$ as the training path.
An alternative, \emph{bridge matching}~\citep{shi2023diffusion,debortoli2023augmented}, replaces this with a \emph{stochastic} bridge---a Brownian motion conditioned on starting at $X_0$ and ending at $X_1$:
\[
X_t \;\sim\; \mathcal{N}\bigl((1-t)X_0 + tX_1,\;\sigma^2 t(1-t)\, I\bigr),
\]
where $\sigma > 0$ controls the noise level.
The noise schedule $\sigma^2 t(1-t)$ vanishes at $t \in \{0,1\}$ (pinned to the endpoints) and is maximal at $t = 1/2$.
When pairs $(X_0, X_1)$ are drawn from the entropic OT coupling $\pi^\star_\varepsilon$ with $\varepsilon = 2\sigma^2$, bridge matching approximates the solution of the \emph{dynamic} Schrödinger bridge (\Cref{rem:bg-schrodinger-bridge})~\citep{shi2023diffusion}---just as OT-paired flow matching with discrete couplings approximates the Benamou--Brenier geodesic (\Cref{rem:bg-benamou-brenier}).

Like flow matching, standard bridge matching preserves marginals but not couplings.
\emph{Augmented} bridge matching~\citep{debortoli2023augmented} resolves this by conditioning the bridge on the source point, so that the learned process preserves the full conditional structure $\pi(\cdot \mid \*x)$---an idea introduced concurrently with GENOT's conditional flow approach (Chapter~\ref{chap:genot}).
This thesis relies exclusively on flow matching for its simplicity and simulation-free training.
\end{remark}

%% file: figures/ot_background/matching.tex
\begin{figure}[!htb]
\centering
\includegraphics[width=\linewidth]{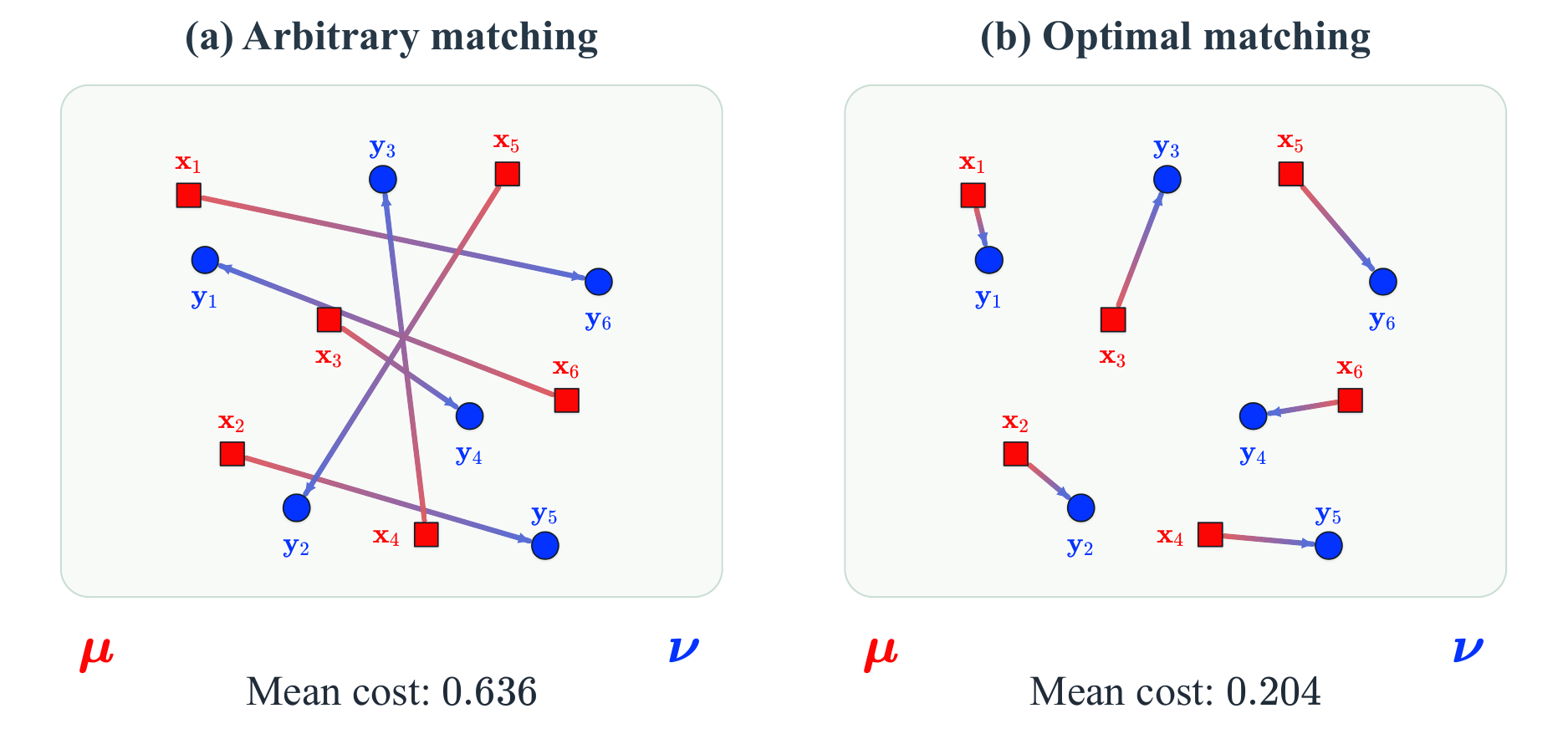}
\visualcaptionstyle
\caption[Feasible and optimal matchings of the same particles]{\textbf{Feasibility does not imply optimality.} The two panels show the same six source particles (${\color[HTML]{FC0605}\mu}$, red) and six target particles (${\color[HTML]{0433FF}\nu}$, blue), each of mass $1/6$, in a common two-dimensional space. Each link carries one source particle's entire mass to a distinct target, so both assignments preserve the prescribed marginals. With ground cost $c(\*x,\*y)=\|\*x-\*y\|_2$, the arbitrary assignment in (a) has mean cost $0.636$, whereas the optimal assignment in (b) has mean cost $0.204$. The coordinates, assignments and costs are taken from the presentation's six-particle example; the optimum is verified over all $6!$ permutations. Links indicate correspondences.}
\label{fig:bg-particles-matching}
\end{figure}

%% file: figures/ot_background/splitting.tex
\begin{figure}[!htb]
\centering
\includegraphics[width=\linewidth]{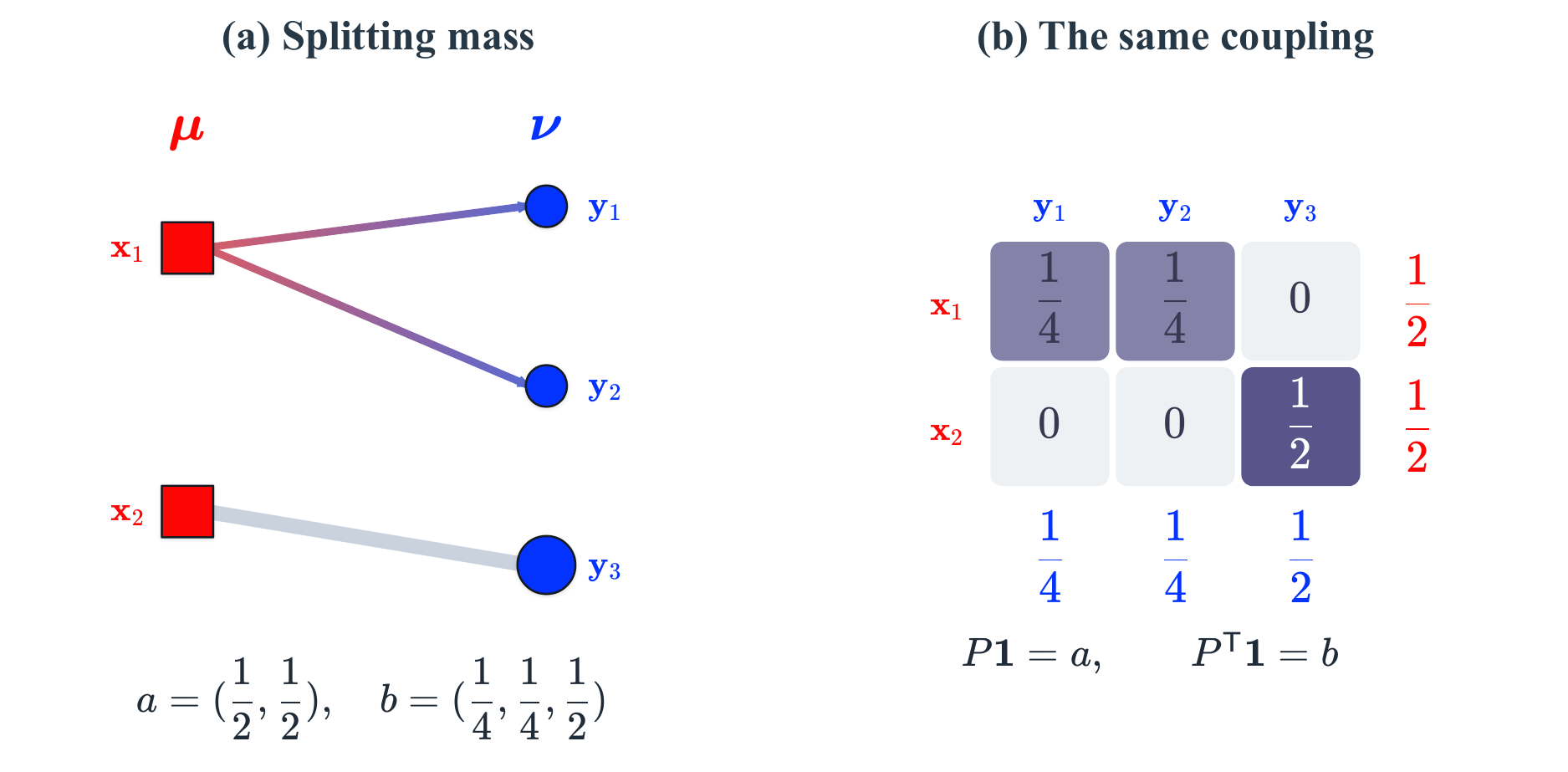}
\visualcaptionstyle
\caption[A coupling can split the mass of a source particle]{\textbf{A coupling can split mass while preserving both marginals.} In this two-dimensional configuration, the red source measure has two atoms of mass $1/2$ each; the blue target measure has three atoms of masses $1/4$, $1/4$ and $1/2$. (a) The first source atom divides its mass equally between two targets, while the second sends all its mass to the third. Marker areas represent atom masses and link widths represent transported masses. (b) The same coupling is written as a matrix $P$: entry $P_{ij}$ is the mass sent from $\*x_i$ to $\*y_j$, the red values to its right are the row sums $a$, and the blue values below are the column sums $b$. The same red and blue labels identify the source rows and target columns; purple cells identify positive transported masses. No deterministic map can realize these marginals, since an atom of mass $1/2$ cannot be divided by a map.}
\label{fig:bg-particles-splitting}
\end{figure}

%% file: figures/ot_background/population_monge.tex
\begin{figure}[!htbp]
\centering
\visualcaptionstyle
\includegraphics[width=\linewidth]{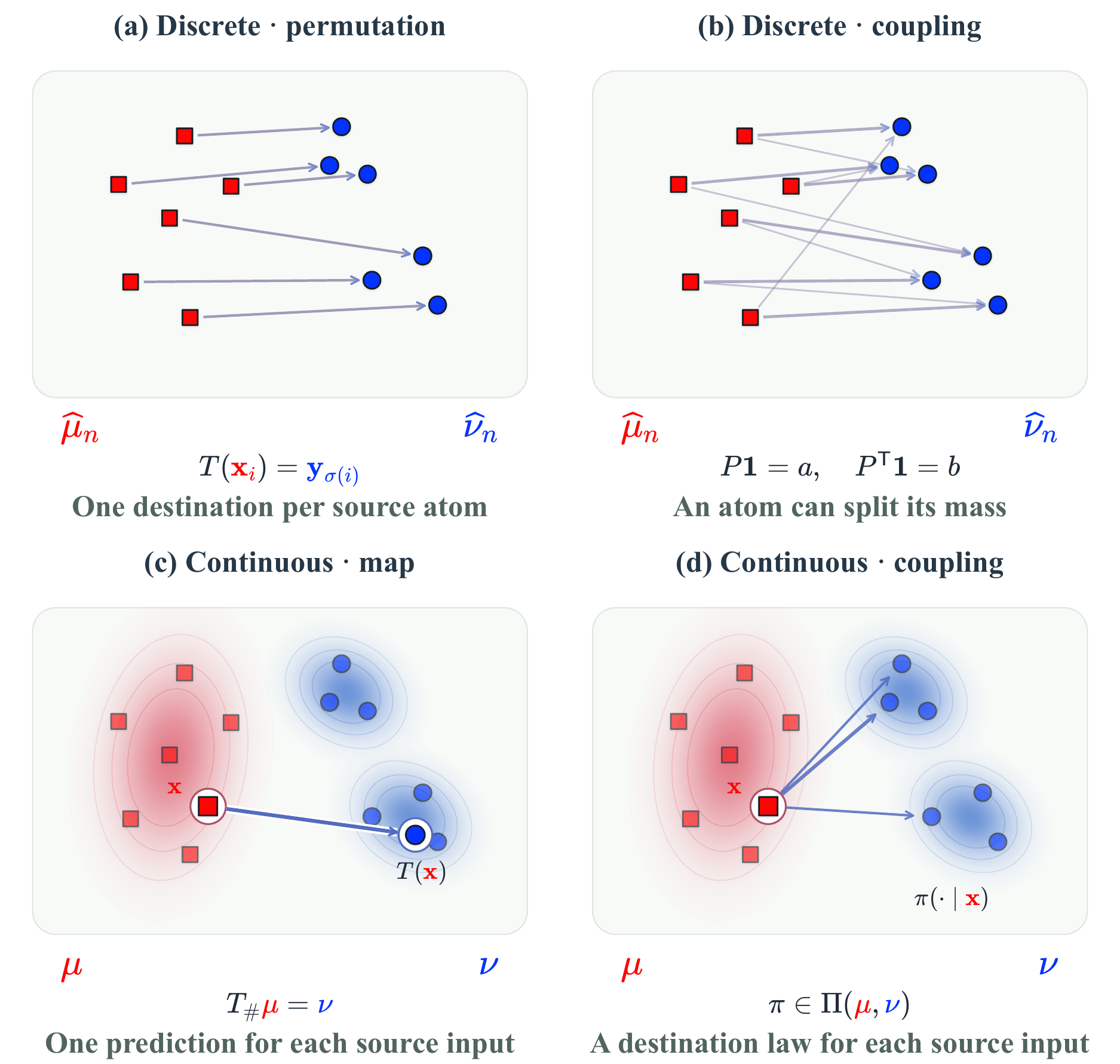}
\caption[Monge and Kantorovich transport, from particles to distributions]{\textbf{Deterministic maps and mass-splitting couplings in the discrete and continuous settings.} The same red source particles and blue target particles appear in all four panels. (a) For equally weighted empirical measures with the same number of atoms, a permutation sends each source atom to exactly one target atom. (b) A coupling matrix $P$ can distribute a source atom's mass among several targets while preserving both marginal weight vectors, $P\mathbf 1=a$ and $P^{\mathsf T}\mathbf 1=b$; link thickness represents transported mass. These are the deterministic and mass-splitting feasible assignments of the discrete formulation. (c) The particles are now observations from continuous source and target densities. A Monge map acts on the whole source space, satisfies $T_\sharp\mu=\nu$, and gives one destination $T(\mathbf x)$ for a new source input. (d) A Kantorovich coupling $\pi\in\Pi(\mu,\nu)$ instead associates a conditional destination law $\pi(\cdot\mid\mathbf x)$ with each input. The highlighted branches show several possible destinations from that law. The density contours and observed particles are shared between the lower panels, so the comparison concerns the assignment rule.}
\label{fig:bg-population-monge}
\end{figure}

%% file: figures/ot_background/entropic.tex
\begin{figure}[!htb]
\centering
\includegraphics[width=\linewidth]{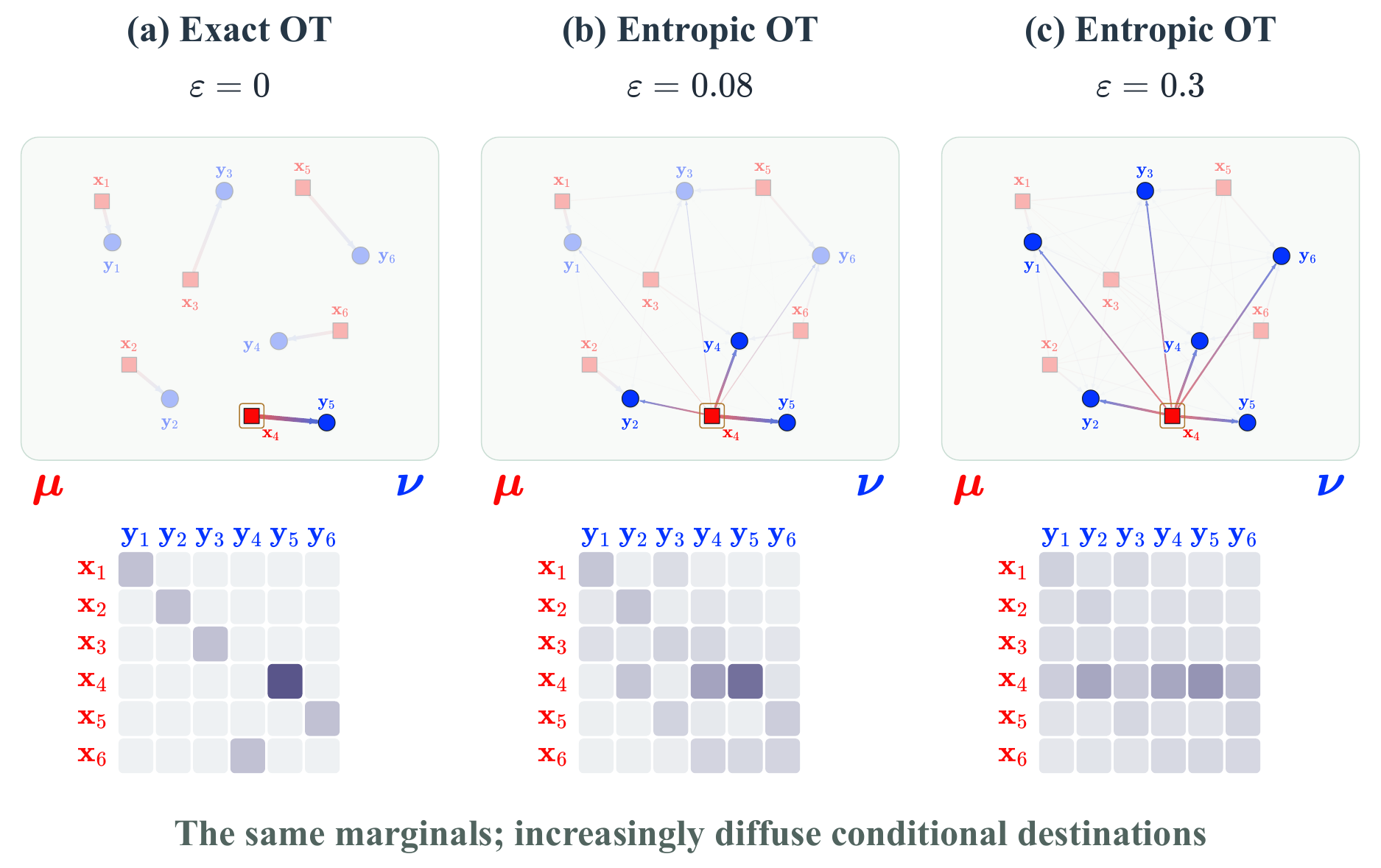}
\visualcaptionstyle
\caption[Entropic regularization spreads mass across destinations]{\textbf{Entropic regularization spreads a source atom's mass over several destinations.} All three panels use the same six red source particles (${\color[HTML]{FC0605}\mu}$) and six blue target particles (${\color[HTML]{0433FF}\nu}$) as Figure~\ref{fig:bg-particles-matching}, with uniform weights $1/6$ and Euclidean ground cost. The gold outline singles out the same source atom in every panel. Its outgoing links are colored, while the other rows of the coupling are shown in pale gray; thicker links carry more mass. (a) Exact OT assigns the highlighted atom to one target. (b,c) Increasing $\varepsilon$ spreads its conditional distribution across more distant targets, while preserving both marginals. The two regularized plans are computed with Sinkhorn; very small background links are omitted for legibility, while all outgoing links of the highlighted source are retained. The coupling becomes more diffuse over the target endpoints.}
\label{fig:bg-particles-entropic}
\end{figure}

%% file: figures/ot_background/unbalanced.tex
\begin{figure}[!htb]
\centering
\includegraphics[width=\linewidth]{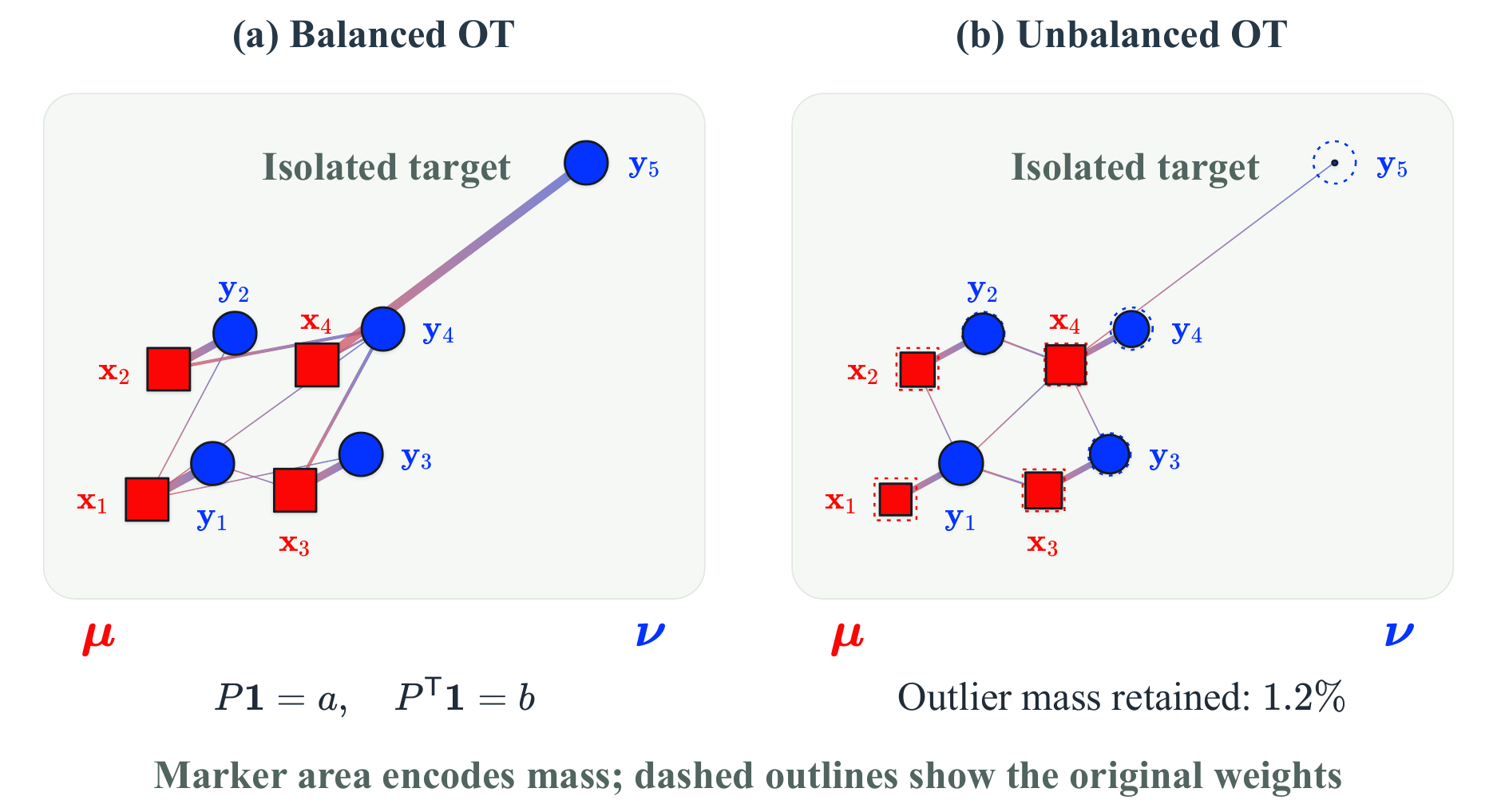}
\visualcaptionstyle
\caption[Unbalanced transport reduces the mass assigned to an outlier]{\textbf{Relaxing the marginals can suppress a costly correspondence.} Both panels use the same points in a common two-dimensional space: four red source atoms, initially of mass $1/4$, and five blue target atoms, initially of mass $1/5$, including an isolated target at the upper right. (a) Balanced entropic OT must supply every target, including the outlier. (b) Unbalanced entropic OT adjusts both marginals, leaving the isolated target with very little transported mass. Filled marker areas are proportional to the coupling's actual marginal masses; dashed outlines in (b) show the original masses, on the same scale. Link widths encode transported mass; entries below $0.002$ are omitted for legibility. The plans use $c(\*x,\*y)=\tfrac12\|\*x-\*y\|_2^2$, $\varepsilon=0.012$, and, in (b), $\lambda_1=\lambda_2=0.04$.}
\label{fig:bg-particles-unbalanced}
\end{figure}

%% file: figures/ot_background/gromov.tex
\begin{figure}[!htb]
\centering
\includegraphics[width=\linewidth]{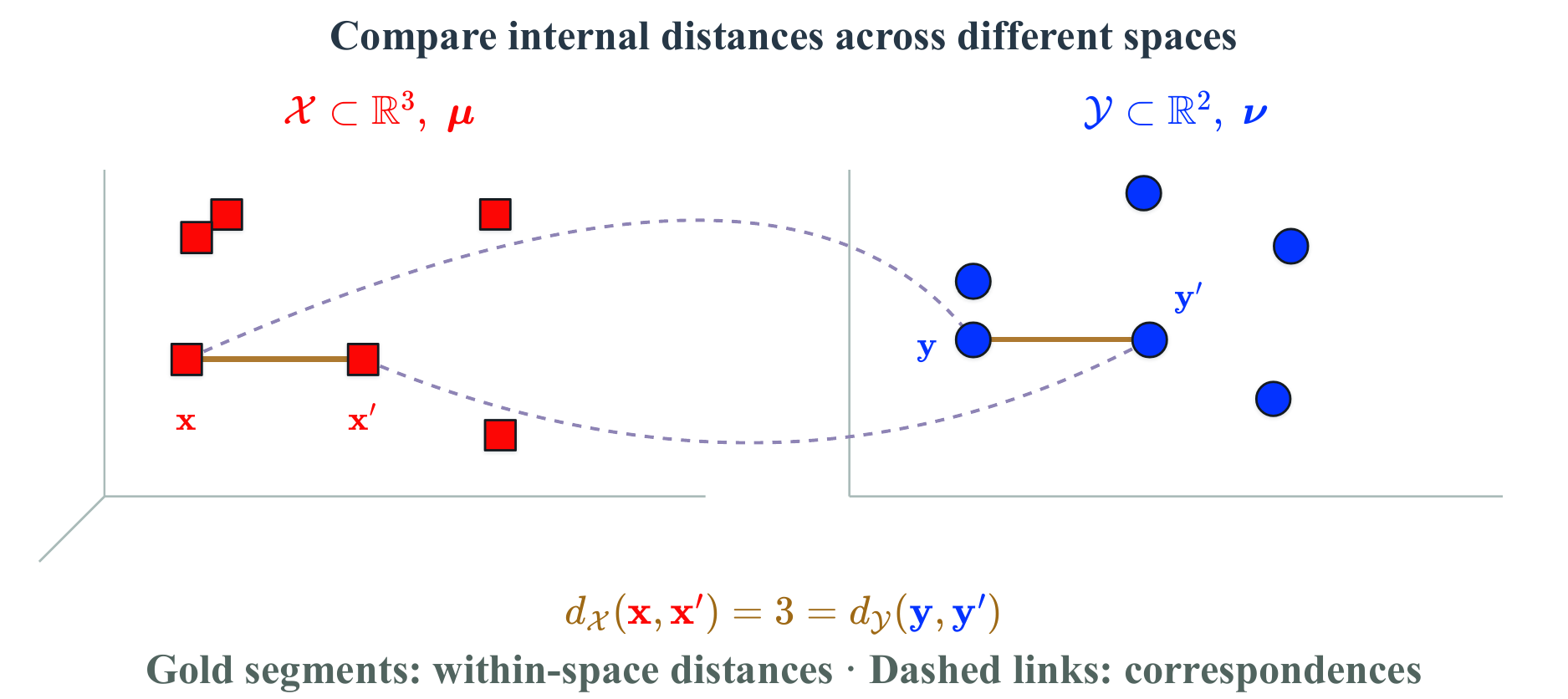}
\visualcaptionstyle
\caption[Gromov transport compares distances within each space]{\textbf{Gromov transport compares relations rather than coordinates across domains.} Red particles represent a source measure in a three-dimensional space, shown in an oblique projection; blue particles represent a target measure in a separate two-dimensional space. The dashed links propose two correspondences, $(\*x,\*y)$ and $(\*x',\*y')$. Their geometric compatibility is assessed through the two gold segments: the source distance $d_{\mathcal X}(\*x,\*x')$ and the target distance $d_{\mathcal Y}(\*y,\*y')$ are both $3$ in the original coordinates. The displayed lengths need not coincide after projection. GW aggregates such within-space comparisons over pairs of matches drawn from the coupling.}
\label{fig:bg-particles-gromov}
\end{figure}

%% file: figures/ot_background/population_gromov.tex
\begin{figure}[!htbp]
\centering
\visualcaptionstyle
\includegraphics[width=\linewidth]{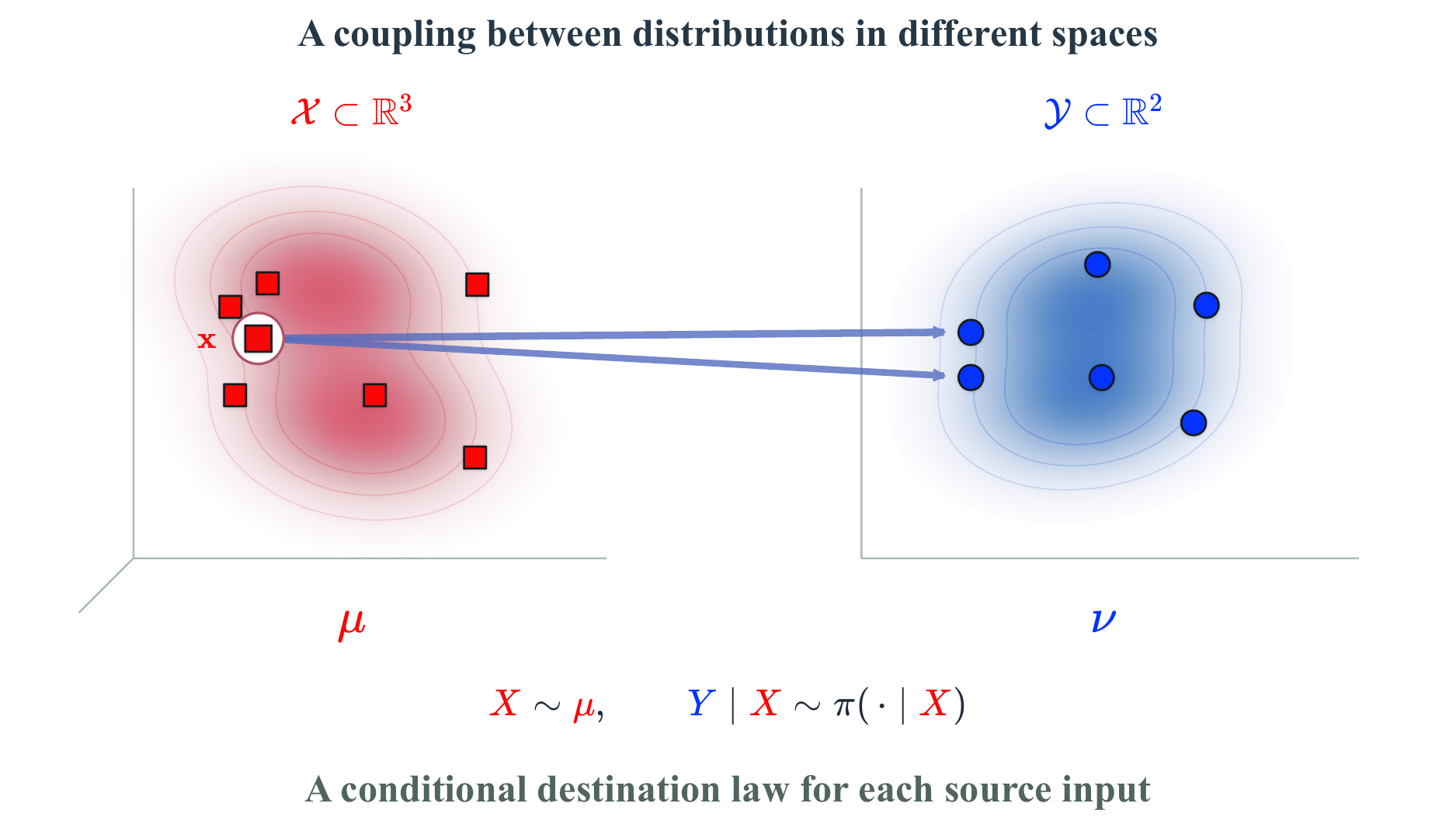}
\caption[A population coupling across different spaces]{\textbf{A coupling between source and target populations.} Red source points lie in a three-dimensional space and blue target points in a two-dimensional space. Smooth density contours represent their respective populations $\mu$ and $\nu$. The highlighted source input $\mathbf x$ selects a conditional destination law $\pi(\cdot\mid\mathbf x)$; the weighted arrows show possible target destinations. Sampling $X\sim\mu$, then $Y\mid X\sim\pi(\cdot\mid X)$, gives a pair with joint law $\pi$. The geometric criterion was illustrated in Figure~\ref{fig:bg-particles-gromov}; here the emphasis is on the population coupling and its predictions for source inputs.}
\label{fig:bg-population-gromov}
\end{figure}

%% file: figures/ot_background/unbalanced_gromov.tex
\begin{figure}[!htb]
\centering
\includegraphics[width=\linewidth]{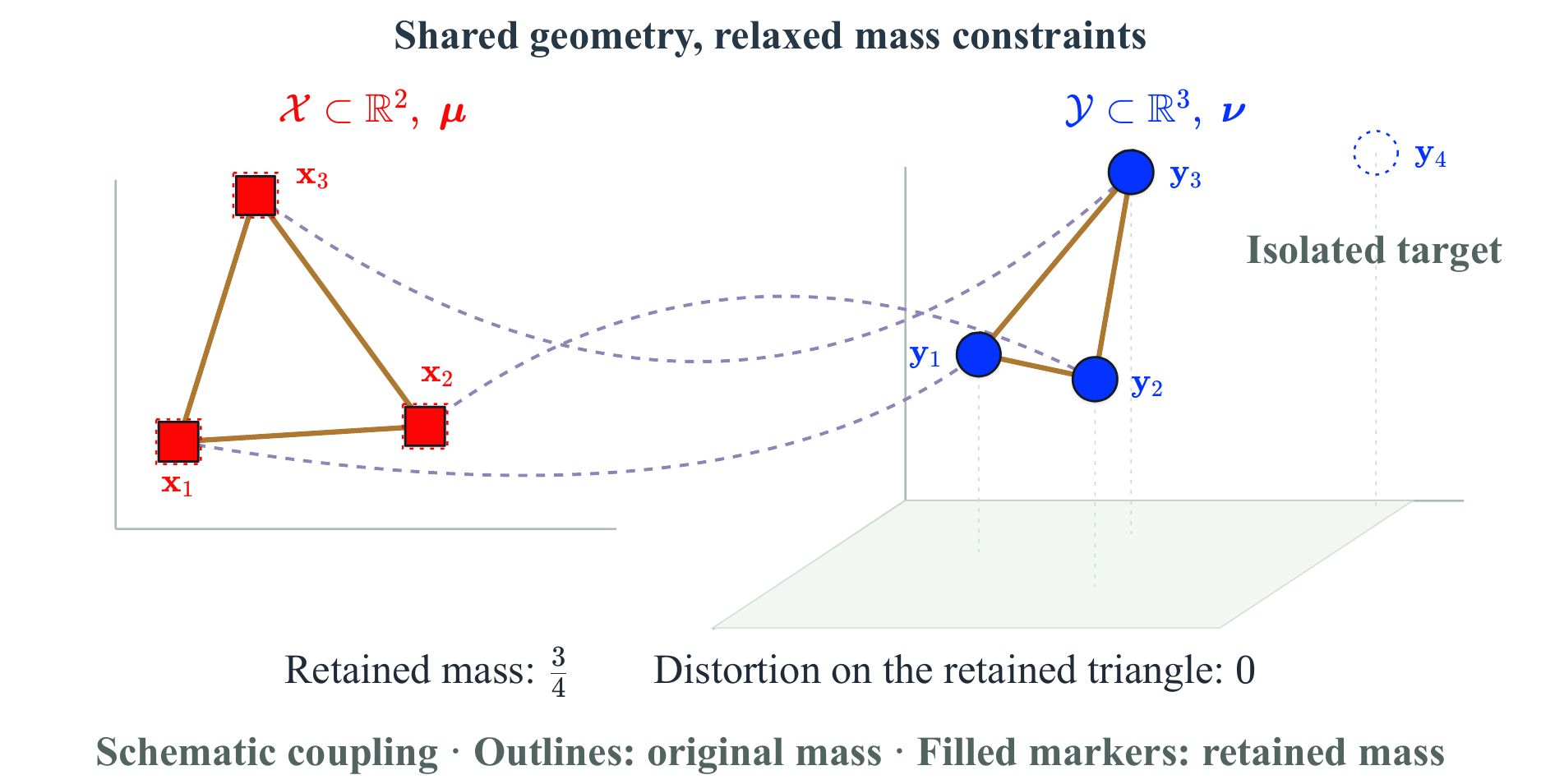}
\visualcaptionstyle
\caption[Unbalanced Gromov transport can retain shared geometry and relax unmatched mass]{\textbf{Unbalanced Gromov transport can retain shared geometry while relaxing unmatched mass.} The red source has three atoms of mass $1/3$ in a two-dimensional space. The blue target has four atoms of mass $1/4$ in a three-dimensional space, shown in oblique projection. The particles are lifted above a lightly shaded coordinate plane; thin vertical guides locate their projections on that plane. Three target atoms reproduce the source triangle's internal distances; the fourth has no counterpart in this shared structure. The dashed purple links show a coupling that transports mass $1/4$ along each of the three correspondences and none to the isolated target. Its total mass is therefore $3/4$. Filled marker areas encode the retained marginal masses, and dashed outlines indicate the original ones. The gold triangles have equal corresponding distances in their original coordinates, so the displayed coupling has zero geometric distortion.}
\label{fig:bg-particles-unbalanced_gromov}
\end{figure}

%% file: figures/ot_background/flow_matching.tex
\begin{figure}[!htbp]
\centering
\includegraphics[width=\linewidth]{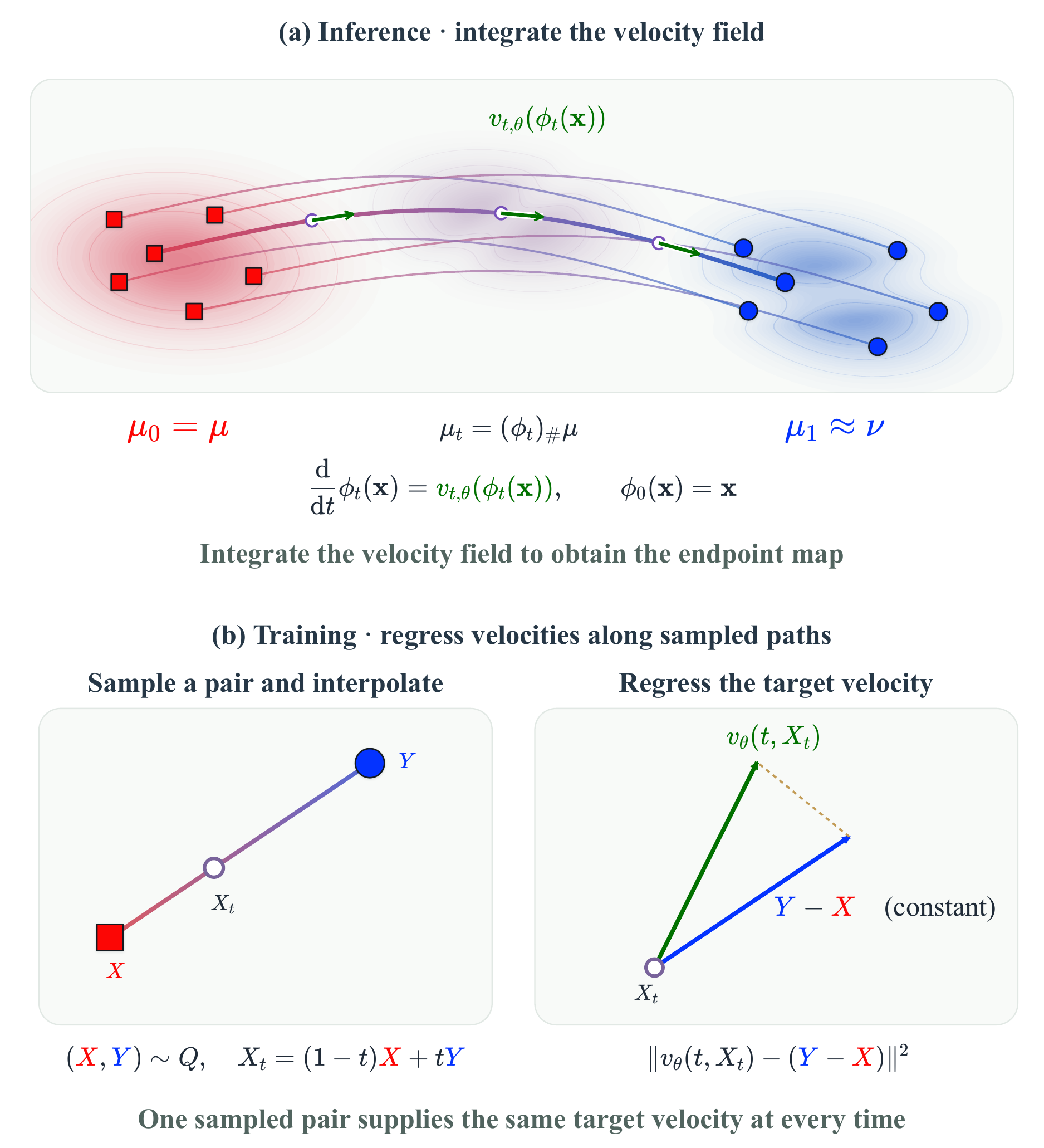}
\visualcaptionstyle
\caption[Flow matching: integrating a field and learning its velocities]{\textbf{Flow matching connects velocity regression during training to transport by integration at inference.} (a) Red source particles follow trajectories induced by the learned field $v_{t,\theta}$. Green tangent arrows show local velocities; the intermediate purple density represents $(\phi_t)_\sharp\mu$, and blue endpoints represent the transported population. Integrating the field with $\phi_0(\mathbf x)=\mathbf x$ gives the endpoint map. (b) Training samples a source--target pair $(X,Y)\sim Q$ and a time $t\sim\mathcal U([0,1])$. The point $X_t=(1-t)X+tY$ lies on their straight interpolant. In~\eqref{eq:bg-fm-loss}, $(X,Y)=(X_0,X_1)$ and $Q=\pi$. The pair supplies the constant target velocity $Y-X$, shown in blue; the model prediction is green, and the gold segment between the arrow tips represents the residual. Averaging its squared norm over pairs and times yields the regression objective. These sampled straight training paths and the integrated trajectories in (a) play distinct roles. Choosing an OT coupling changes the training pairs while retaining the same objective.}
\label{fig:bg-particles-flow_matching}
\label{fig:bg-velocity-flow}
\end{figure}

%% file: chapters/03_monge_gap.tex
\chapter{Learning Monge Maps with the Monge Gap}
\label{chap:monge-gap}

\begin{chapterattribution}
This chapter is based on: \citet{uscidda2023monge}, ``The Monge Gap: A Regularizer to Learn All Transport Maps,'' ICML 2023.
\end{chapterattribution}

\lettrine{T}{he previous chapter} introduced the OT framework and the landscape of neural OT methods.
A recurring theme is the tension between \emph{structural guarantees} (ensuring the learned map is truly optimal) and \emph{flexibility} (allowing expressive architectures and general costs).
Existing neural Monge-map methods resolve this tension by constraining the architecture---typically via input-convex neural networks motivated by Brenier's theorem---but this limits them to the squared Euclidean cost and introduces optimization challenges.

This chapter takes a different approach.
Rather than constraining the architecture, we propose to constrain the \emph{objective} by introducing the \emph{Monge gap}: a regularizer that quantifies how far a candidate map deviates from OT optimality for a given cost.
The Monge gap is non-negative, vanishes exactly when the map is optimal, and can be estimated from samples using entropic OT.
Combined with a distributional fitting loss (e.g., Sinkhorn divergence), it yields a simple learning principle: any neural network can represent the map, and OT optimality is softly enforced through the regularizer.

The key advantage is generality.
The approach applies to \emph{any} ground cost $c$ (not just the squared Euclidean), to \emph{any} neural architecture (not just ICNNs), and retains strong empirical performance on benchmarks including synthetic data, high-dimensional Wasserstein-2 estimation, and single-cell perturbation prediction.

The remainder of this chapter presents the method in detail.
We define the Monge gap, study its properties, describe the learning procedure for both generic and structured costs, and present experiments on synthetic data, high-dimensional benchmarks, and single-cell perturbation prediction.
The optimality conditions that motivate the regularizer---$c$-cyclical monotonicity (\Cref{def:bg-cyclical-monotonicity}) and the map structure for translation-invariant costs (\Cref{thm:bg-monge-existence})---are established in \Cref{chap:ot-background}.

\subimport{papers/monge_gap_icml/}{sections/monge_gap.tex}

\subimport{papers/monge_gap_icml/}{sections/learning_MG_generic_costs.tex}
\subimport{papers/monge_gap_icml/}{sections/learning_MG_convex_costs.tex}
\subimport{papers/monge_gap_icml/}{sections/related_work.tex}
\subimport{papers/monge_gap_icml/}{sections/Experiments.tex}

\paragraph{Reproducibility and software.}
Proofs and additional experimental details are provided in Appendix~\ref{app:monge-gap}.
The Monge gap regularizer and the \texttt{MapEstimator} solver are implemented in the OTT-JAX library~\citep{cuturi2022optimal}, available at \url{https://github.com/ott-jax/ott}.
A \href{https://ott-jax.readthedocs.io/tutorials/neural/200_Monge_Gap.html}{Monge-gap tutorial} is provided in the OTT-JAX documentation.

%% file: papers/monge_gap_icml/sections/monge_gap.tex
\section{The Monge Gap}
The Monge gap of a map $T$ quantifies its sub-optimality as a transport map, and serves as a regularizer to estimate optimal transport maps with any ground cost $c$.  
Unless stated otherwise, we work throughout this chapter with continuous maps $T : \Omega \rightarrow \Omega$, which is the natural regime for the neural parameterizations considered later on.
 \begin{definition}[The Monge Gap]
\label{def:convexity-regularization}
Given a cost $c$ and a reference measure $\rho \in \mathcal{P}$, the Monge gap of a measurable vector field $T : \Omega \rightarrow \Omega$ is defined as:
\begin{align}
\begin{split}
\mathcal{M}^c_{\rho}(T) \eqdef & \int_\Omega c(\*x, T(\*x)) \diff \rho(\*x) - W_c(\rho, T \sharp \rho)\,.
\end{split}
\end{align}
\end{definition}

By definition of Eq.~\eqref{eq:bg-monge}, the Monge problem between $\rho$ and $T \sharp \rho$ is feasible for any measure, notably discrete, since there exists at least one map, $T$ itself, that satisfies the push-forward constraint. With this in mind, because the Monge gap is simply the optimality gap of the Monge problem, one can deduce immediately the following properties.

\begin{proposition}[Basic properties of the Monge gap]
\label{prop:monge-gap-basic}
For any measurable vector field $T : \Omega \rightarrow \Omega$:
\begin{itemize}
\item \textit{(Non-negativity)} $\mathcal{M}^c_{\rho}(T) \geq 0$.
\item \textit{(Characterization of optimality)} $T$ is a $c$-OT map between $\rho$ and $T\sharp\rho \Leftrightarrow \mathcal{M}^c_{\rho}(T)=0$.
\end{itemize}
\end{proposition}

\begin{figure}[ht]
     \centering
     \vspace{2mm}
     \includegraphics[width=.5\columnwidth]{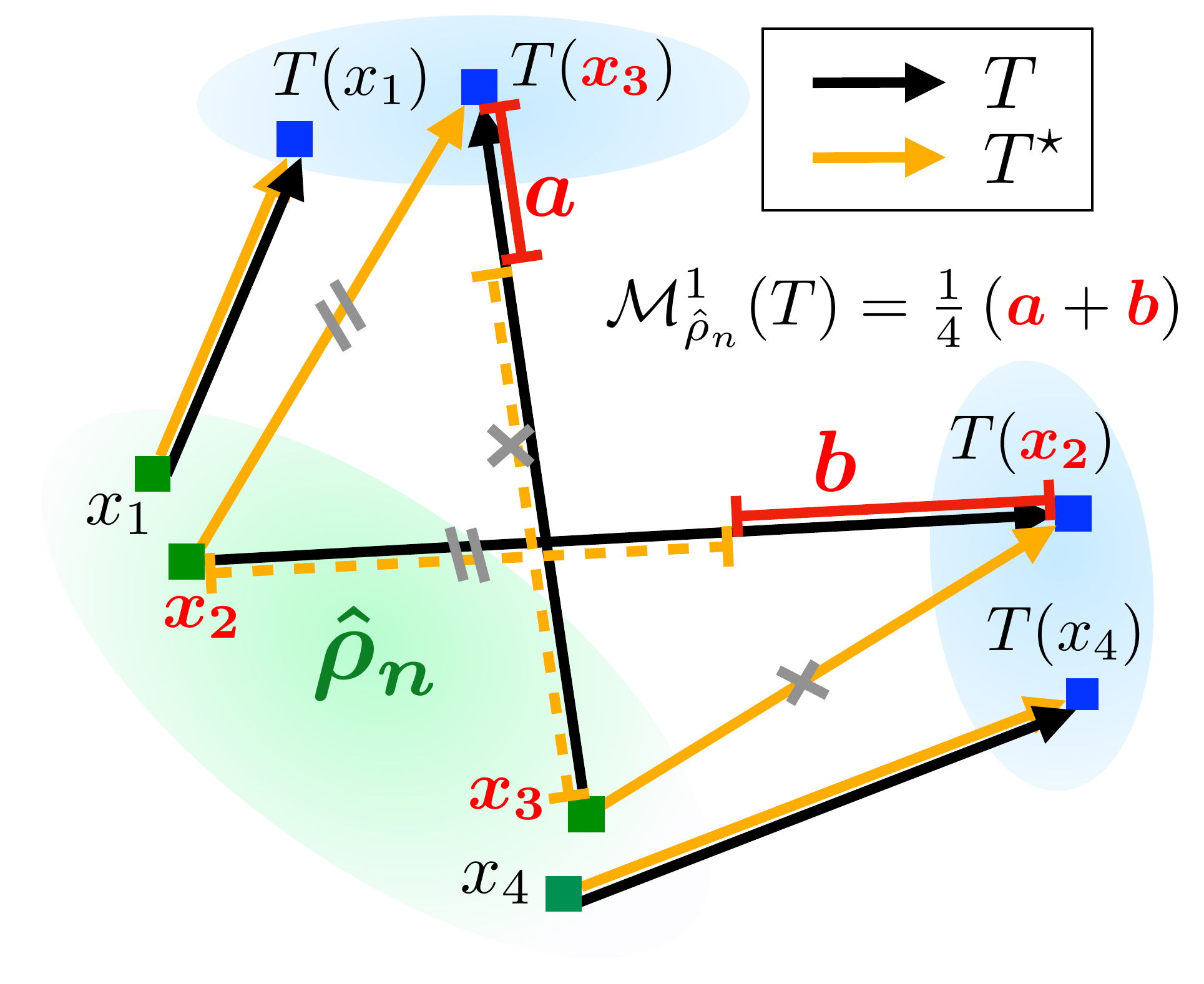}
     \vspace{0mm}
     \caption[Sketch of the Monge gap with Euclidean cost]{
     Sketch of the Monge Gap $\mathcal{M}_{\hat\rho_n}^1(T)$ instantiated with the euclidean cost $c(\cdot, \cdot) = \|\cdot - \cdot\|_2$, where $\hat\rho_n$ is a discrete measure supported on four points. Because the OT map $T^\star$ between $\hat\rho_n$ and $T\sharp{\hat\rho_n}$ does not coincide with $T$ (notably on points ${\color{red}x_2,x_3}$), the Monge gap here is positive, and equal to differences in lengths that amount to $({\color{red}a}+{\color{red}b})/4$ in the plot.
     }
     \label{fig:sketch}
\end{figure}

Intuitively, the Monge gap $\mathcal{M}^c_{\rho}$ measures the gap between the cost incurred when moving from $\rho$ to $T\sharp\rho$ using $T$, to the optimal one (not necessarily $T$) realized by a $c$-OT map $T^\star$. See Figure~\ref{fig:sketch} for a simple illustration.

\subsection{Estimation from Samples.}
In practice, we estimate the Monge gap using i.i.d. samples $\*x_1, ..., \*x_n$ from $\rho$. Given the empirical measures $\emp*\rho \eqdef \frac{1}{n} \sum_{i=1}^n \delta_{\*x_i}$ and $T\sharp\emp*\rho = \frac{1}{n} \sum_{i=1}^n \delta_{T(\*x_i)}$, we consider the plug-in estimator $\mathcal{M}^c_{\emp*\rho}(T)$, which is consistent: $\mathcal{M}^c_{\emp*\rho}(T) \to \mathcal{M}^c_{\rho}(T)$ almost surely (see Appendix~\ref{sec:consistency} for the proof).
\begin{restatable}[Consistency of the empirical Monge gap]{proposition}{PropConsistencyMG}
\label{prop:consistency}
Let $\Omega$ be compact, $c:\Omega\times\Omega\to\R$ be continuous, and $T:\Omega\to\Omega$ be continuous. For i.i.d.\ samples from $\rho\in\mathcal{P}(\Omega)$, the empirical Monge gap converges almost surely to its population counterpart:
\[
\mathcal{M}^c_{\hat\rho_n}(T)\longrightarrow\mathcal{M}^c_\rho(T).
\]
\end{restatable}
Evaluating $\mathcal{M}^c_{\emp*\rho}(T)$ requires solving an OT problem. To make the estimator both computationally tractable and \emph{differentiable} with respect to the map parameters, we use entropic regularization (\Cref{subsec:bg-entropic-ot}):
\begin{definition}[Entropic Monge gap]
\label{def:entropic-monge-gap}
The \emph{entropic Monge gap} replaces the exact OT cost in the Monge gap with its entropically regularized counterpart:
\begin{align}
\label{eq:monge-gap-estimator}
\mathcal{M}^c_{\emp*\rho, \varepsilon}(T) \eqdef \tfrac{1}{n} \sum_{i=1}^n c(\*x_i, T(\*x_i)) - W_{c, \varepsilon}(\emp*\rho, T \sharp \emp*\rho)\,.
\end{align}
\end{definition}

The estimator in Eq.~\eqref{eq:monge-gap-estimator}, while being far more effective to compute, retains many of the appealing properties of the unregularized Monge gap.

\begin{proposition}[Properties of the entropic Monge gap]
\label{prop:entropic-mg-properties}
The entropic Monge gap satisfies:
\begin{itemize}
\item \textit{(Recovery)} Choosing $\varepsilon = 0$, one recovers $\mathcal{M}^c_{\emp*\rho, 0}(T) = \mathcal{M}^c_{\emp*\rho}(T)$. 
\item \textit{(Strict positivity)} If $n \geq 2$ and $\varepsilon > 0$, one has $\mathcal{M}^c_{\emp*\rho, \varepsilon}(T) >0$ (see Appendix~\ref{sec:positivity}). 
\item \textit{(Differentiability)} Entropic regularization makes the estimator differentiable everywhere in its inputs.
\end{itemize}
\end{proposition}

\begin{remark}[Quantitative entropic bias]
\label{rem:entropic-bias}
The bias introduced by the strict positivity can be quantified. Since $\mathcal{M}^c_{\emp*\rho, \varepsilon}(T) - \mathcal{M}^c_{\emp*\rho}(T) = W_c(\emp*\rho, T\sharp\emp*\rho) - W_{c,\varepsilon}(\emp*\rho, T\sharp\emp*\rho)$, the entropic bias of the Monge gap equals the entropic approximation gap of the OT cost, which is $\mathcal{O}(\varepsilon\log(1/\varepsilon))$ (\Cref{rem:bg-entropic-approx}), vanishing as $\varepsilon \to 0$.
\end{remark}

The complete computation of the entropic Monge gap from samples is summarized in Algorithm~\ref{algo:entropic-mg}.

\begin{algorithm}[tbp]
\visualcaptionstyle
\caption[Computation of the entropic Monge gap]{\textnormal{MG}$(\*x_1,\dots,\*x_n, T, c, \varepsilon)$.}
\label{algo:entropic-mg}
\begin{algorithmic}[1]
    \State{\textbf{Require:} $\*x_1,\dots,\*x_n \sim \rho$; map $T$; cost $c$; entropic regularization $\varepsilon \geq 0$.}
    \State{$\*t_1,\dots,\*t_n \gets T(\*x_1),\dots,T(\*x_n)$. \Comment{\teal{$\mathcal{O}(n \cdot \mathrm{cost}(T))$}}}
    \State{$\*C \gets [c(\*x_i, \*t_j)]_{1 \leq i,j \leq n}$ \Comment{\teal{$\mathcal{O}(n^2 d)$}}}
    \State{$\textsc{Disp} \gets \tfrac{1}{n}\sum_{i=1}^n \*C_{ii}$ \Comment{displacement cost, \teal{$\mathcal{O}(n)$}}}
    \State{$\textsc{OT} \gets \texttt{Sinkhorn}(\*C, \varepsilon)$ (\Cref{alg:sinkhorn}) \Comment{entropic OT cost, \teal{$\mathcal{O}(n^2)$ per iter.}}}
    \State{{\bfseries return}{ $\textsc{Disp} - \textsc{OT}$}}
\end{algorithmic}
\end{algorithm}

See Section~\ref{sec:gradient-flow} for more insights on the Monge gap gradient. 

\subsection{Relation to Cyclical Monotonicity.}
\label{sec:cyclical-monotonicity}
To gain intuition about what $\mathcal{M}^c_{\emp*\rho}$ quantifies, recall the notion of $c$-cyclical monotonicity (\Cref{def:bg-cyclical-monotonicity}), which characterizes optimal transport supports (\Cref{thm:bg-cyclical-monotonicity}).
The Monge gap provides a quantitative measure of how far a map deviates from this condition.
\begin{remark}[Monge gap as cyclical monotonicity violation]
\label{rem:cm-violation}
Setting $\*y_i:=T(\*x_i)$, the Monge gap estimator using permutations (\Cref{prop:bg-birkhoff}) is:
\begin{equation*}
\mathcal{M}^c_{\emp*\rho}(T) = \frac{1}{n}\sum_{i=1}^n c(\*x_i, T(\*x_i)) -  \min_{\sigma \in \mathcal{S}_n} \frac{1}{n}\sum_{i=1}^n c(\*x_i, T(\*x_{\sigma(i)}))\,,
\end{equation*}
and can therefore be interpreted as a quantification of the violation of the cyclical monotonicity of the set $\Gamma \eqdef \supp \left( (\mathrm{Id}, T) \sharp \rho \right)$, measured on sampled points $\{(\*x_1,T(\*x_1)), ...,  ..., (\*x_n,T(\*x_n))\} \subset \Gamma$. Under the assumptions made on $c$ and $\Omega$, the cyclical monotonicity of that set is equivalent to the optimality of $T$ (\Cref{thm:bg-cyclical-monotonicity}).
\end{remark}

\begin{figure}
         \visualcaptionstyle
\centering
         \includegraphics[width=1.\columnwidth]{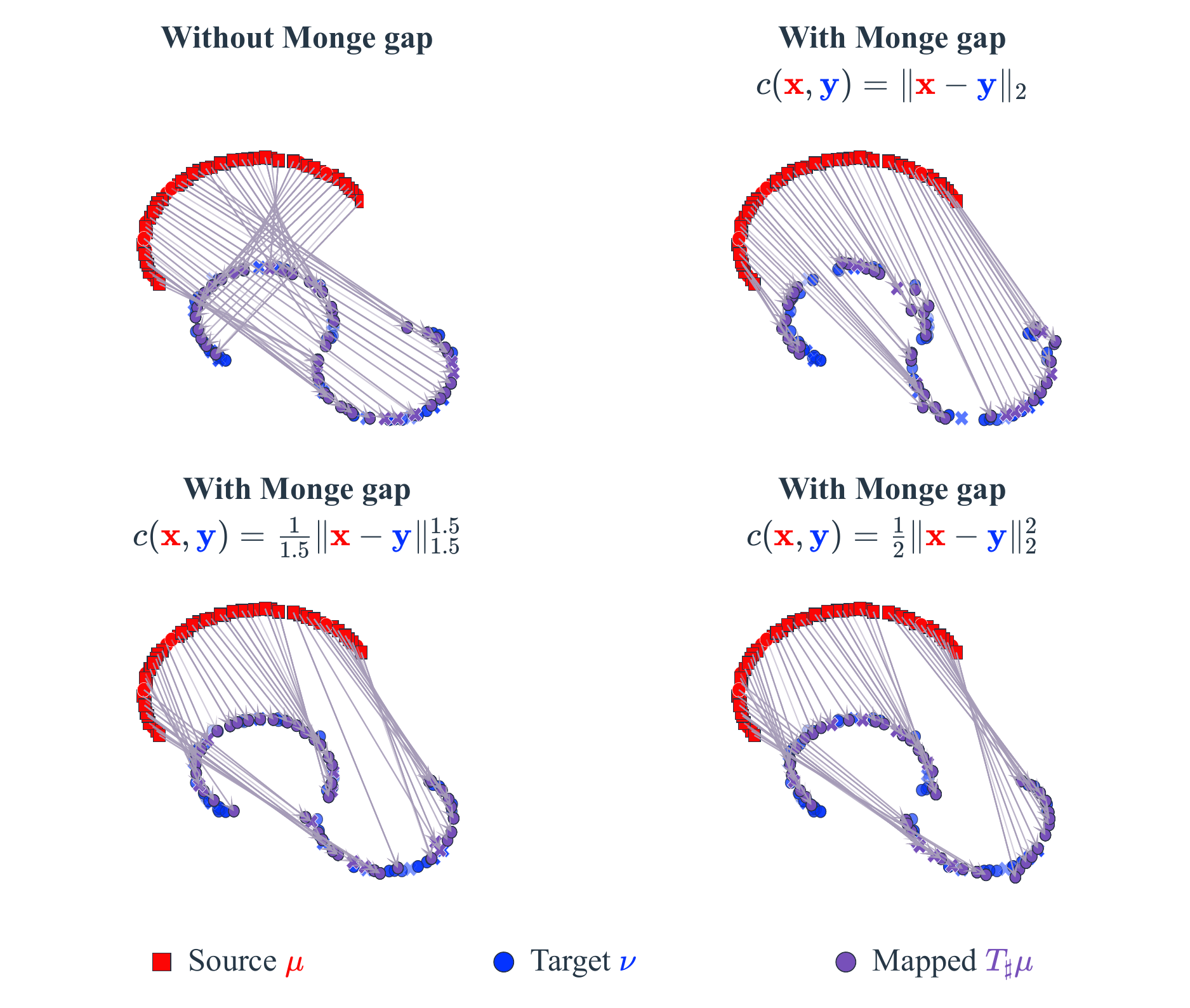}
         
         \caption[Fitted transport maps on 2D data with various costs]{Fitting of transport maps between measures $\mu$, $\nu$ in dimension $d=2$, with the same fitting loss $\Delta = W_{2, \varepsilon}$ but Monge gap  $\mathcal{M}_\mu^c$ instantiated with various costs $c$. The upper-left panel fits an MLP without Monge gap, minimizing only the fitting loss. The other three panels use the costs shown above each plot. Red squares denote source points, blue disks target points, and purple points their mapped images. For $c(\*x, \*y) = \|\*x - \*y\|_2$, we use the method for generic costs (Section~\ref{subsec:gen}), directly parameterizing $T_\theta$ as an MLP and using $\lambda_{\mathrm{MG}} = 5$. For strictly convex costs $c(\*x, \*y) = \tfrac{1}{1.5}\|\*x - \*y\|_{1.5}^{1. 5}$ and $c(\*x, \*y) = \tfrac{1}{2}\|\*x - \*y\|_2^2$, we use the method for costs with structure (Section~\ref{subsec:struc}). Accordingly, we parameterize $T_\theta = \Id - \nabla h^* \circ F_\theta$ with an MLP $F_\theta$ and penalize lack of conservativity with $\mathcal{C}_\mu$. Moreover, we use $\lambda_{\mathrm{MG}} = 1$ and $\lambda_{\mathrm{cons}} = 0.01$. 
         }
         \label{fig:lpq_costs}
\end{figure}

Figure~\ref{fig:lpq_costs} compares the assignments learned under several ground costs. It provides a visual counterpart to the cost-dependent optimality criterion above and anticipates the learning procedures introduced next.

\subsection{Properties of the Monge Gap.}
\label{subsec:properties}
When the Monge gap w.r.t. $\rho$ of a map $T$ is zero, optimality can be transferred from $\rho$ to other measures under mild additional assumptions. This is a crucial property of our regularizer and a natural extension of \citep{Brenier1987}'s result (\Cref{thm:bg-brenier}) for the $\ell_2^2$ cost, which states that a map is optimal between $\rho$ onto $T\sharp \rho$, if and only if it is the gradient of a convex potential; assuming that is true, that map will therefore move optimally any measure whose support is contained in that of $\rho$.

\begin{restatable}[Optimality transfer under support or absolute continuity assumptions]{proposition}{PropMoreDoLessMG}
\label{prop:more-do-less} 
Let $\mu,\nu\in\mathcal{P}(\Omega)$ and a map $T$ such that $T\sharp \mu = \nu$. Assume moreover that either
\begin{itemize}
\item $\supp(\mu)\subset\supp(\rho)$, or
\item $\mu \ll \rho$.
\end{itemize}
Then $\mathcal{M}_\rho^c(T) = 0$ implies that $T$ is a $c$-OT map between $\mu$ and $\nu$. 
\end{restatable}
\begin{proof}[Proof sketch]
If $\mathcal{M}_\rho^c(T) = 0$, then $T$ is an optimal map between $\rho$ and $T\sharp\rho$.
The induced coupling $(\Id,T)\sharp\rho$ therefore has $c$-cyclically monotone support. If $\supp(\mu)\subset\supp(\rho)$, continuity of $T$ together with the standing assumption of the chapter yields $\supp((\Id,T)\sharp\mu)\subset\supp((\Id,T)\sharp\rho)$. If instead $\mu\ll\rho$, then $(\Id,T)\sharp\mu \ll (\Id,T)\sharp\rho$, hence the same support inclusion. In both cases, $\supp((\Id,T)\sharp\mu)$ is therefore $c$-cyclically monotone, which implies the optimality of $(\Id,T)\sharp\mu$ between its marginals $\mu$ and $\nu$.
See Appendix~\ref{sec:more-do-less} for the full proof.
\end{proof}

\begin{remark}[The converse does not hold]
\label{rem:converse-more-do-less}
The converse of Proposition~\ref{prop:more-do-less} is false: a map $T$ can be a $c$-OT map from $\mu$ to $\nu$ while having $\mathcal{M}_\rho^c(T) > 0$, because $T$ may behave sub-optimally on $\supp(\rho) \setminus \supp(\mu)$. For instance, in $\R$, take $\mu = \delta_0$, $\rho = \tfrac{1}{2}(\delta_{-1} + \delta_1)$, and $T : x \mapsto -x$. Then $T$ is trivially optimal from $\mu$ to $T\sharp\mu = \delta_0$, yet $T$ is not optimal from $\rho$ to $T\sharp\rho = \rho$ (the identity is cheaper), so $\mathcal{M}_\rho^c(T) > 0$. This asymmetry is by design: the Monge gap tests optimality on the \emph{entire} reference measure $\rho$, which is what allows the optimality-transfer property of Proposition~\ref{prop:more-do-less} to hold.
\end{remark}

\paragraph{The quadratic case.} We now focus on the Monge gap when $c(\cdot, \cdot) = \tfrac{1}{2}\|\cdot - \cdot \|_2^2$, abbreviated as $\mathcal{M}_\rho^2$. We study the properties of $\mathcal{M}_\rho^2$ and its empirical (entropic) counterpart $\mathcal{M}_{\emp*\rho, \varepsilon}^2$, for $\varepsilon \geq 0$, on $L_2(\rho)$ and $L_2(\emp*\rho)$ respectively. In particular, both enjoy useful convexity properties, while the population version additionally inherits a norm-like structure.

\begin{restatable}[Convexity of the quadratic Monge gap]{proposition}{PropConvexityMG}
\label{prop:convexity}
The population quadratic Monge gap $\mathcal{M}^2_{\rho}$ is convex, sub-additive and positively homogeneous. Its empirical entropic counterpart $\mathcal{M}^2_{\emp*\rho, \varepsilon}$ is convex and sub-additive for any $\varepsilon \geq 0$, and positively homogeneous when $\varepsilon = 0$.
\end{restatable}
\begin{proof}[Proof sketch]
The key idea is to reformulate the empirical Monge gap $\mathcal{M}_{\emp*\rho, \varepsilon}^2$ as a function of the matrix $\*T \in \R^{n\times d}$ of mapped values. Expanding the squared cost and using the dual formulation of entropic OT, one can write
\begin{align}
\label{eq:empirical-monge-gap-as-max}
    r(\*T) = \max_{\*P \in U_n} \langle \*T, ( \*P - \tfrac{1}{n}I_n )^\top \*X \rangle + \varepsilon H(\*P)\,,
\end{align}
which is a pointwise maximum of affine functions in $\*T$, hence convex~\citep[\S 3.2.3]{boyd2004convex}. Since $\varepsilon H(\*P) \geq 0$, the same representation also yields sub-additivity. When $\varepsilon = 0$, the affine pieces become linear, which further gives positive homogeneity.
The population-level result follows by pointwise convergence using Proposition~\ref{prop:consistency}. See Appendix~\ref{sec:details-convexity} for the full derivation.
\end{proof}

\begin{figure}[!hbp]
\centering
\visualcaptionstyle
\includegraphics[width=\linewidth]{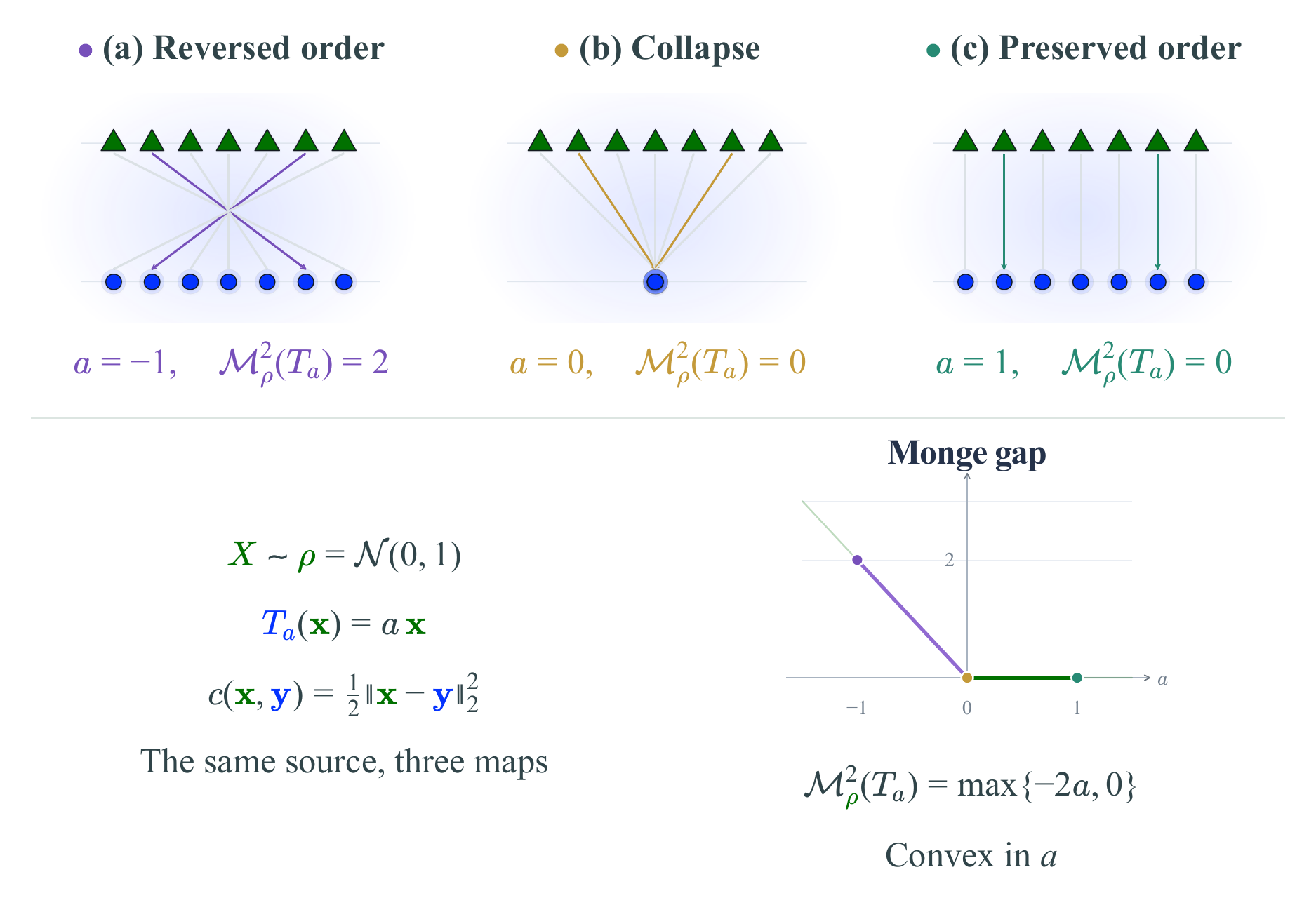}
\caption[Convexity of the quadratic Monge gap along a one-dimensional family]{\textbf{Reversing, collapsing, and restoring order.} Consider the standard Gaussian reference $\rho=\mathcal N(0,1)$, the affine family $T_a(\mathbf x)=a\mathbf x$, and the quadratic cost $c(\mathbf x,\mathbf y)=\tfrac12\|\mathbf x-\mathbf y\|_2^2$. Green points represent reference locations and blue points their images. \textbf{(a)} At $a=-1$, the map reverses order and its Monge gap equals $2$. \textbf{(b)} At $a=0$, all images coincide, and the gap vanishes. \textbf{(c)} At $a=1$, the map preserves order and also has zero gap. Purple, gold, and green markers link the three panels to their respective points on the curve. The common plot below shows the population value $\mathcal M^2_\rho(T_a)=2\max\{-a,0\}$ over the whole parameter interval: it decreases linearly in the reversed-order regime and remains zero for nonnegative slopes. The curve shows the convexity in the map stated in Proposition~\ref{prop:convexity}. The change from a constant map to an order-preserving map also illustrates that zero gap does not select a unique image distribution.}
\label{fig:visual-monge-convexity}
\end{figure}

Figure~\ref{fig:visual-monge-convexity} follows a one-dimensional family of maps through reversed, collapsed, and preserved order. The three assignments locate concrete examples on the convex gap curve, connecting the proposition to the matching viewpoint of Chapter~\ref{chap:ot-background}.

\begin{remark}[Convexity is specific to the quadratic cost]
\label{rem:convexity-quadratic-specific}
The max-of-affine representation in Eq.~\eqref{eq:empirical-monge-gap-as-max} relies on the squared Euclidean cost: expanding $\tfrac{1}{2}\|\*x_i - \*t_j\|^2$ produces cross-terms $\langle \*x_i, \*t_j \rangle$ that are linear in $\*T$, while the $\|\*t_j\|^2$ terms cancel between the displacement cost and the OT cost. For a generic cost $c$, this cancellation does not occur, and $\mathcal{M}^c_\rho$ is not convex in $T$ in general.
\end{remark}

The insights of Proposition~\ref{prop:convexity} are twofold. First, the convexity supports using $\mathcal{M}^2_\rho$ as a regularizer to gain Monge optimality. Furthermore, combining Proposition~\ref{prop:monge-gap-basic} with Brenier's theorem (\Cref{thm:bg-brenier}) yields a precise characterization of the zero set.

\begin{corollary}[Zero set of the quadratic Monge gap]
\label{cor:zero-set-quadratic}
If $\rho \ll \mathcal{L}_d$, then $\mathcal{M}^2_\rho(F) = 0$ if and only if $F = \nabla f$ $\rho$-a.e.\ for some convex function $f : \Omega \rightarrow \R$. In other words, $\mathcal{M}_\rho^{2}$ behaves like a norm ``up to the gradient of convex functions.''
\end{corollary}

\paragraph{Closed-form for affine maps.} The above characterization can be made fully explicit for quadratic potentials. Consider $\phi_{\*A,\*b}(\*x) = \tfrac{1}{2}\*x^\top \*A\*x + \*b^\top \*x$, where, without loss of generality, $\*A \in \R^{d \times d}$ is symmetric. Indeed, only the symmetric part of $\*A$ contributes to the quadratic form. Its Hessian is therefore $\nabla^2 \phi_{\*A,\*b} = \*A$, so the potential is convex if and only if $\*A \in S_d^+(\R)$. The associated affine map is $T_{\*A,\*b}(\*x) = \nabla \phi_{\*A,\*b}(\*x) = \*A\*x + \*b$. By Brenier's theorem (\Cref{thm:bg-brenier}), $T_{\*A,\*b}$ is optimal from $\rho$ to $T_{\*A,\*b}\sharp\rho$ if and only if $\phi_{\*A,\*b}$ is convex. When $\rho = \mathcal{N}(0, \*I_d)$, the Monge gap therefore quantifies directly the lack of convexity of the quadratic potential through the spectrum of its Hessian.

\begin{proposition}[Monge gap of affine maps under Gaussian reference]
\label{prop:monge-gap-affine}
Let $\rho = \mathcal{N}(0, \*I_d)$ and $T_{\*A, \*b} : \*x \mapsto \*A\*x + \*b$ with $\*A \in S_d(\R)$ and $\*b \in \R^d$. If $\lambda_1,\ldots,\lambda_d$ are the eigenvalues of $\*A$, then:
\begin{equation}
\label{eq:monge-gap-affine}
\mathcal{M}^2_\rho(T_{\*A, \*b}) = 2\sum_{i=1}^d (\lambda_i)_-,
\end{equation}
where $(\lambda_i)_- \eqdef \max(-\lambda_i,0)$ denotes the negative part. In particular:
\begin{itemize}
\item The Monge gap of $T_{\*A,\*b}$ is independent of $\*b$.
\item $\mathcal{M}^2_\rho(T_{\*A,\*b}) = 0 \Leftrightarrow \*A \in S_d^+(\R)$.
\end{itemize}
\end{proposition}

\begin{proof}[Proof sketch]
Since $\rho = \mathcal{N}(0, \*I_d)$ and $\*A$ is symmetric, the pushforward is $T_{\*A,\*b} \sharp\, \rho = \mathcal{N}(\*b, \*A^2)$. The Brenier map (\Cref{thm:bg-brenier}) from $\mathcal{N}(0, \*I_d)$ to $\mathcal{N}(\*b, \*A^2)$ is $T^\star(\*x) = |\*A|\*x + \*b$, where $|\*A| = (\*A^2)^{1/2}$. Thus $W_c(\rho, T_{\*A,\*b}\sharp\rho) = \int c(\*x, T^\star(\*x)) \diff\rho(\*x)$, and the Monge gap reduces to the difference of two quadratic expectations under $\rho$:
\begin{align*}
\mathcal{M}^2_\rho(T_{\*A,\*b}) &= \tfrac{1}{2}\mathbb{E}_\rho\left[\|(I_d - \*A)\*x - \*b\|^2\right] - \tfrac{1}{2}\mathbb{E}_\rho\left[\|(I_d - |\*A|)\*x - \*b\|^2\right].
\end{align*}
Using $\mathbb{E}_\rho[\*x] = 0$ and $\mathbb{E}_\rho[\*x\*x^\top] = \*I_d$, the $\|\*b\|^2$ terms cancel and the computation yields $\mathcal{M}^2_\rho(T_{\*A,\*b}) = \mathrm{tr}(|\*A|) - \mathrm{tr}(\*A)$. Since $\*A$ is symmetric with eigenvalues $\lambda_1,\ldots,\lambda_d$, the eigenvalues of $|\*A|$ are $|\lambda_1|,\ldots,|\lambda_d|$, so
\begin{align*}
\mathrm{tr}(|\*A|) - \mathrm{tr}(\*A)
= \sum_{i=1}^d (|\lambda_i|-\lambda_i)
= 2\sum_{i=1}^d (\lambda_i)_-,
\end{align*}
which is the claimed formula. See Appendix~\ref{sec:monge-gap-affine} for the full proof.
\end{proof}

Proposition~\ref{prop:monge-gap-affine} provides an explicit window into how the quadratic Monge gap penalizes non-convex quadratic potentials. The quantity~\eqref{eq:monge-gap-affine} vanishes exactly when all eigenvalues are non-negative, and otherwise it accumulates the negative part of the spectrum. The independence from $\*b$ is natural: translations do not affect the optimality of a transport map, since they only shift the barycenters of source and target.

\begin{remark}[Distance to the PSD cone]
For a symmetric matrix $\*A$, let $\*A_+$ denote the matrix obtained by clipping the negative eigenvalues of $\*A$ to zero. Standard results on nearest positive semidefinite approximations imply that $\*A_+ \in S_d^+(\R)$ realizes the nuclear-norm distance to the PSD cone, namely $\mathrm{dist}_{\|\cdot\|_*}(\*A, S_d^+(\R)) = \|\*A-\*A_+\|_* = \sum_{i=1}^d (\lambda_i)_-$; see, e.g., \citet{higham_nearest_psd_1988}. Since $\*A = \nabla^2 \phi_{\*A,\*b}$, Proposition~\ref{prop:monge-gap-affine} can therefore be rewritten as
\begin{equation*}
\mathcal{M}^2_\rho(T_{\*A,\*b}) = 2\,\mathrm{dist}_{\|\cdot\|_*}(\nabla^2 \phi_{\*A,\*b}, S_d^+(\R)).
\end{equation*}
In other words, for quadratic potentials, the Monge gap is exactly twice the nuclear-norm distance from the Hessian of the potential to the PSD cone.
\end{remark}

\begin{figure}[tbp]
\visualcaptionstyle
\centering

\includegraphics[width=\linewidth]{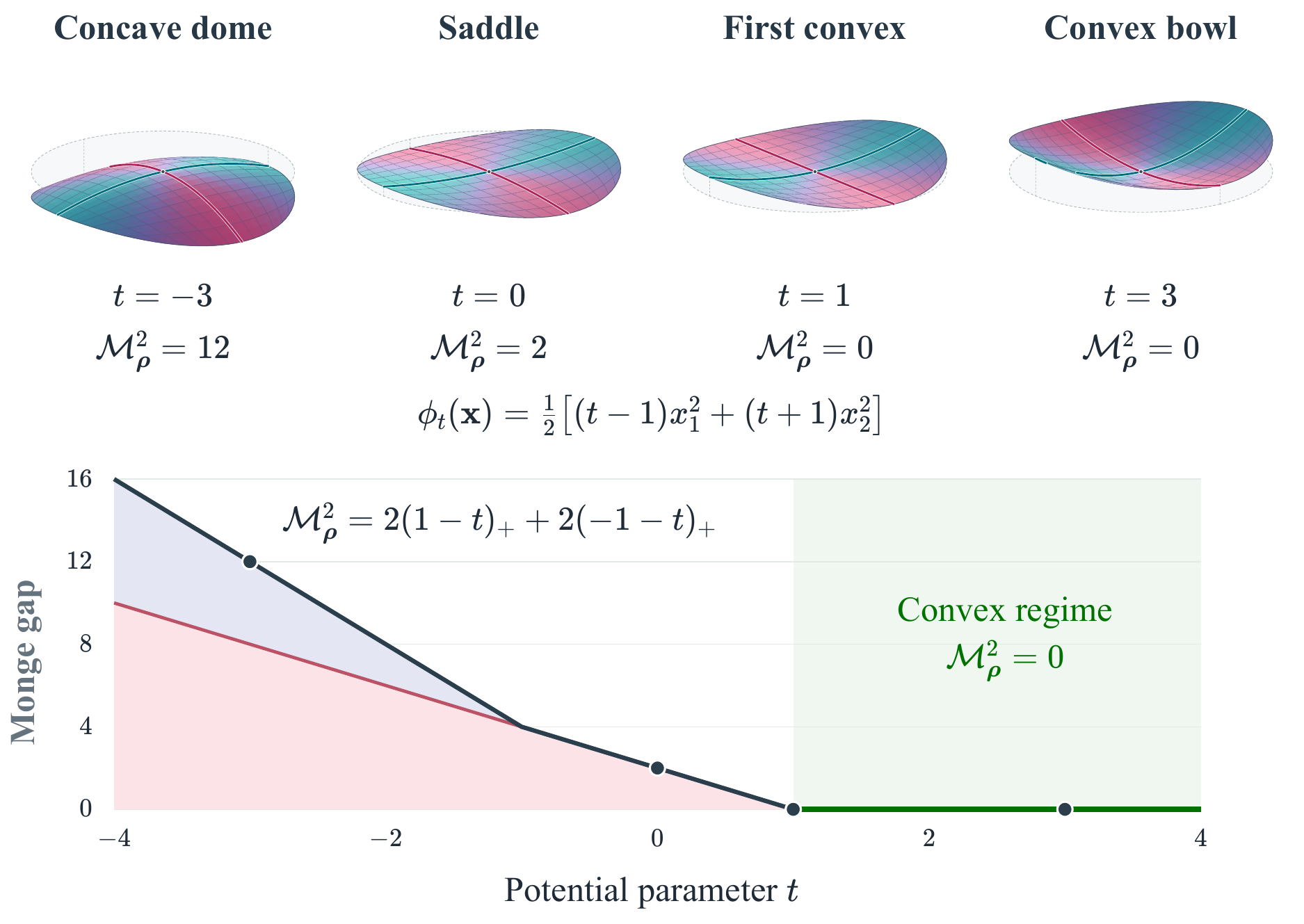}
\caption[From a concave potential to a convex potential through the Monge gap]{\textbf{From negative curvature to zero Monge gap.} For $\bm{\rho}=\mathcal N(0,\mathbf{I}_2)$ and $\phi_t(\*x)=\tfrac12[(t-1)x_1^2+(t+1)x_2^2]$, Proposition~\ref{prop:monge-gap-affine} gives $\mathcal M^2_{\bm{\rho}}(\nabla\phi_t)=2(1-t)_++2(-1-t)_+$. The four surfaces use the same domain and vertical scale. The lower plot separates the contribution of the first negative eigenvalue (rose) from the additional contribution of the second (blue); the dark curve is their sum. At $t=1$ the Hessian first becomes positive semidefinite. Further increases in curvature leave the gap at zero.}
\label{fig:visual-potential}
\end{figure}

Figure~\ref{fig:visual-potential} makes this spectral interpretation visible along a one-parameter family of potentials. The gap decreases as the negative eigenvalues of the Hessian disappear, then stays at zero throughout the convex regime. Thus it measures a lack of convexity in this quadratic example, rather than the strength of convexity once the potential is convex.

The quadratic Monge gap also admits a controlled Lipschitz constant, which clarifies how the choice of reference measure trades off regularity against the optimality-transfer property above.

\begin{restatable}[Lipschitz continuity of the quadratic Monge gap]{proposition}{PropLipschitznessMG}
\label{prop:lipschitzness}
For any $\gamma \in \mathcal{P}(\Omega)$, we note $
C(\gamma) 
:= 2\left(\lambda_{\max}\left(\mathbb{E}_\gamma[XX^\top]\right)\right)^{1/2}
$. Then, $\mathcal{M}^2_\rho$ and $\mathcal{M}^2_{\emp*\rho, \varepsilon}$ are respectively $C(\rho)$ and $C(\emp*\rho)$ Lipschitz continuous.
\end{restatable}
\begin{proof}[Proof sketch]
We study the Lipschitz continuity of the affine functions over which maximization is performed in Equation \eqref{eq:empirical-monge-gap-as-max}. The key bound is that each affine piece has Lipschitz constant at most $\tfrac{2}{n}\|\*X\|_\op$, which translates to $C(\emp*\rho)$ in $L_2(\emp*\rho)$ norm. Since the pointwise maximum of functions with the same Lipschitz constant inherits that constant, this yields the Lipschitz continuity of $\mathcal{M}^2_{\emp*\rho, \varepsilon}$. We then extend the result to $\mathcal{M}_\rho^2$ with respect to $\|\cdot\|_{L_2(\rho)}$ using the consistency result of Proposition~\ref{prop:consistency}. See Appendix~\ref{sec:details-lipschitzness} for the full proof.
\end{proof}

Since $C(\rho) \geq 2 \left( \lambda_{\max}(\mathrm{Cov}_\rho[X]) \right)^{1/2}$, Proposition~\ref{prop:lipschitzness} provides insights about the choice of the reference measure $\rho$. It exhibits the expected trade-off with respect to Proposition~\ref{prop:more-do-less}: by choosing a larger $\rho$, we trade the regularity of $\mathcal{M}^2_\rho$. 

Having established the theoretical properties of the Monge gap---non-negativity, optimality characterization, cyclical monotonicity interpretation, convexity, and Lipschitz continuity---we now show how to use it as a regularizer in a practical learning framework.

%% file: papers/monge_gap_icml/sections/learning_MG_generic_costs.tex
\section{Learning with the Monge Gap}

We show how the Monge gap can be used to learn approximately $c$-optimal parameterized maps, for any $c$. 

\subsection{The Monge gap as a regularizer for generic costs}\label{subsec:gen}
We seek to learn a $c$-OT map between $\mu$, $\nu \in \mathcal{P}(\Omega)$. The Monge Problem~\eqref{eq:bg-monge} has two parts:\textit{ (i)} fitting the marginal constraint $T \sharp \mu \approx \nu$, while \textit{(ii)} minimizing the averaged $c$-cost of this displacement, i.e.\ achieving the $c$-optimality.

\subsubsection{The weaknesses of naive dualization} Because of the difficulty of handling the constraints in \textit{(i)}, previous works have proposed to \textit{dualize} that constraint, through a regularizer~\citep{lu2020largescale, xie2019scalable, bousquet2017optimal, balaji2020robust}. This consists, for simplicity, in introducing a fitting loss defined through any divergence $\Delta$ and a Lagrange multiplier $\lambda$; then solving:
\begin{align}
\label{prob:naive-approach}
\min_{T : \R^d \rightarrow \R^d} \underbrace{\lambda \, \Delta(T \sharp \mu, \nu)}_{\textrm{fitting}} + \underbrace{\int c(\*x, T(\*x)) \diff \mu(\*x)}_{\textrm{c-optimality}}\,.
\end{align}
Problem~\eqref{prob:naive-approach} coincides with the OT Problem~\eqref{eq:bg-monge} only if $\lambda \rightarrow +\infty$. Furthermore, suppose that a minimizer $T_{\lambda}$ of Problem~\eqref{prob:naive-approach} exists, then we can show that $T_{\lambda}$ is optimal between $\mu$ and $T_{\lambda}\sharp \mu$. On the other hand, \citet[Theorem 1.]{gazdieva2022unpaired} states that $T_{\lambda} \sharp \mu \ne \nu$ and this bias increases drastically as $\lambda$ decreases, so as we focus on the minimization of the displacement cost. Therefore, we have an intrinsic trade-off that prevents us from jointly: \textit{(i)} fitting the marginal constraint while \textit{(ii)} achieving the $c$-optimality. 

\subsubsection{The Monge gap as a debiased displacement cost}
\label{par:choice_lambda_mg} On the other hand, the Monge gap is a regularizer that can handle the $c$-optimality constraint elegantly.

\begin{proposition}[Monge gap minimizers are $c$-OT maps]
\label{prop:mg-debiased}
Let $\Delta$ be a non-negative functional on probability measures such that
\(
\Delta(\alpha,\beta)=0 \Longleftrightarrow \alpha=\beta.
\)
Assume that $c$-OT maps between $\mu$ and $\nu$ exist, and that for every admissible map $T$ under consideration, the hypotheses of Proposition~\ref{prop:more-do-less} are satisfied. Then the minimizers of
\begin{align}
\label{prob:monge-gap-approach}
\min_{T : \R^d \rightarrow \R^d} \mathcal{L}(T) := \underbrace{\Delta(T \sharp \mu, \nu)}_{\textrm{fitting}} + \, \underbrace{\mathcal{M}_\rho^c(T)}_{\textrm{c-optimality}}\,
\end{align}
are exactly the $c$-OT maps from $\mu$ to $\nu$.
\end{proposition}
\begin{proof}[Proof sketch]
Since $\Delta$ and $\mathcal{M}_\rho^c$ are both non-negative, one has $\mathcal{L}(T)\geq 0$. If $T$ is a $c$-OT map from $\mu$ to $\nu$, then $\Delta(T\sharp\mu,\nu)=0$ and $\mathcal{M}_\rho^c(T)=0$, so $\mathcal{L}(T)=0$. Conversely, if $T$ minimizes \eqref{prob:monge-gap-approach}, then necessarily $\mathcal{L}(T)=0$, hence $\Delta(T\sharp\mu,\nu)=0$ and $\mathcal{M}_\rho^c(T)=0$. The first identity gives $T\sharp\mu=\nu$, and the second implies, by Proposition~\ref{prop:more-do-less}, that $T$ is a $c$-OT map between $\mu$ and $\nu$.
\end{proof}

According to the discussion in the background chapter, the Sinkhorn divergence is a valid discrepancy whenever the cost satisfies the assumptions of \Cref{prop:bg-sinkhorn-div}. In particular, with the squared Euclidean cost, one can choose $\Delta = S_{c,\varepsilon}$, abbreviated $S_{\ell_2^2,\varepsilon}$, as a fitting loss to learn transport maps.

For this reason, $\mathcal{M}^c_\rho$ can be seen as a ``debiased'' displacement cost that is 0 only when $c$-optimality is observed.

\subsubsection{Monge gap-based learning} 
Introducing a family of parameterized maps $\{T_\theta\}_{\theta \in \R^p}$ and a regularization weight $\lambda_\mathrm{MG}$, we formalize the learning objective as follows.
\begin{definition}[Monge gap learning objective]
\label{def:mg-learning}
Given a fitting divergence $\Delta$, a reference measure $\rho$ with $\supp(\mu) \subset \supp(\rho)$, and a regularization weight $\lambda_\mathrm{MG} > 0$, the \emph{Monge gap learning objective} reads
\begin{align}
\label{eq:monge-gap-only}
\min_{\theta \in \R^p} \mathcal{L}(\theta) := \Delta(T_\theta \sharp \mu, \nu) + \lambda_\mathrm{MG} \, \mathcal{M}_\rho^c(T_\theta)\,.
\end{align}
\end{definition}
The introduction of $\lambda_\mathrm{MG}$ is purely related to practical considerations: balancing each objective function term and hence stabilizing training. In theory and according to the above discussion, any $\lambda_\mathrm{MG} > 0$ allows recovering a $c$-OT map. Usually, one can simply set $\Delta = W_c$ and $\lambda_\mathrm{MG} = 1$, so that $\Delta$ and $\lambda_\mathrm{MG}\mathcal{M}_\rho^c$ are naturally homogeneous. Therefore, $\lambda_\mathrm{MG}$ is easy to tune by construction.

\begin{figure}[ht]
\visualcaptionstyle
\centering
\includegraphics[width=\linewidth]{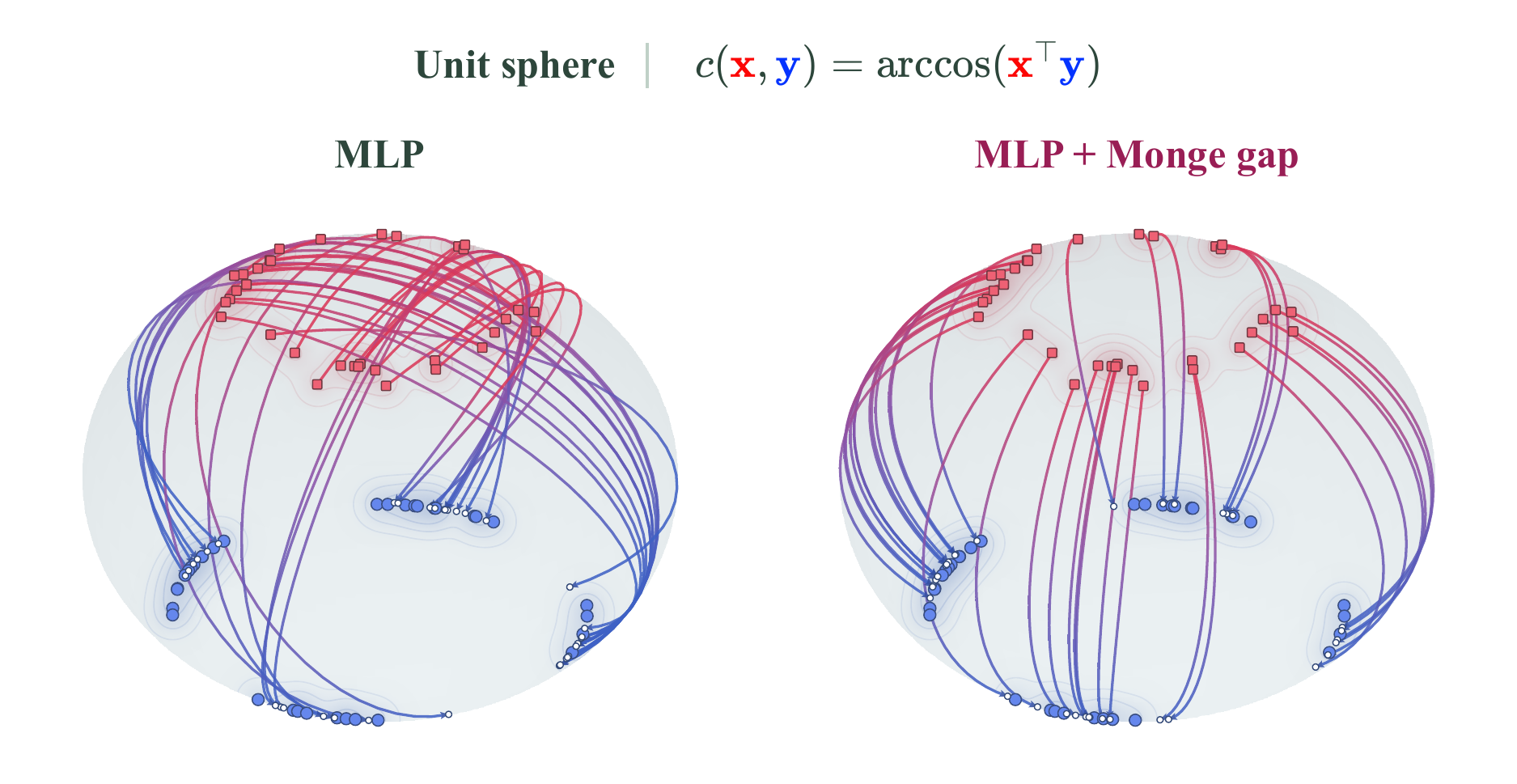}
\caption[Transport maps on the 2-sphere with and without Monge gap]{\textbf{Learning cost-aware assignments on the sphere.} Rose source squares $\mu$ and blue target circles $\nu$ lie on the unit sphere; small white-centered markers are the mapped samples $T_\sharp\mu$, with colored paths linking sources to their images. The map is parameterized by $T_\theta=F_\theta/\|F_\theta\|_2$ for an MLP $F_\theta$. Both panels use the same entropic squared-Euclidean fitting loss. The left map is unregularized; the right adds the Monge gap for spherical geodesic cost $c(\*x,\*y)=\arccos(\*x^\top\*y)$. The right-hand assignment exhibits the shortening behavior expected of a cost-optimal map, illustrating the role of the regularizer beyond matching the target distribution.}
\label{fig:spherical-fitted-map-arccos}
\end{figure}

Figure~\ref{fig:spherical-fitted-map-arccos} applies this separation between marginal fitting and cost-optimality on the sphere: the two maps use the same fitting loss, while the regularized map also accounts for the geodesic cost.

\subsection{How the Monge Gap Shapes Learning}
\label{sec:gradient-flow}
To see how the Monge gap shapes the optimization landscape, we next derive the gradient of its entropic plug-in estimator with respect to the map parameters.

\begin{proposition}[Gradient of the entropic Monge gap]
\label{prop:gradient-entropic-mg}
The gradient of the entropic Monge gap with respect to the network parameters $\theta$ takes the form
$$\nabla_\theta \mathcal{M}^c_{\emp*\rho, \varepsilon} (T_\theta) 
= \sum_{i,j=1}^n  \left( \tfrac{1}{n} \delta_{ij} - \*P^\varepsilon_{ij} \right) \nabla_\theta c(\*x_i, T_\theta(\*x_j)),$$
where $\*P^\varepsilon$ is the optimal entropic coupling between $\emp*\rho$ and $T_\theta\sharp\emp*\rho$.
\end{proposition}
\begin{proof}[Proof sketch]
The diagonal displacement term differentiates directly. For the entropic OT term, one applies Danskin's theorem to the optimization problem defining $W_{c,\varepsilon}(\emp*\rho, T_\theta\sharp\emp*\rho)$: because $\varepsilon>0$, the entropic objective is strongly convex in the coupling and therefore admits a unique optimizer $\*P^\varepsilon$. The derivative of the optimum value is then obtained by differentiating the objective at $\*P^\varepsilon$, which yields the off-diagonal contribution weighted by $\*P^\varepsilon_{ij}$. Subtracting this term from the diagonal displacement contribution gives the stated formula. See Appendix~\ref{sec:gradient-entropic-mg} for the full proof.
\end{proof}

\begin{figure}[t]
         \visualcaptionstyle
\centering
         \includegraphics[width=1\columnwidth]{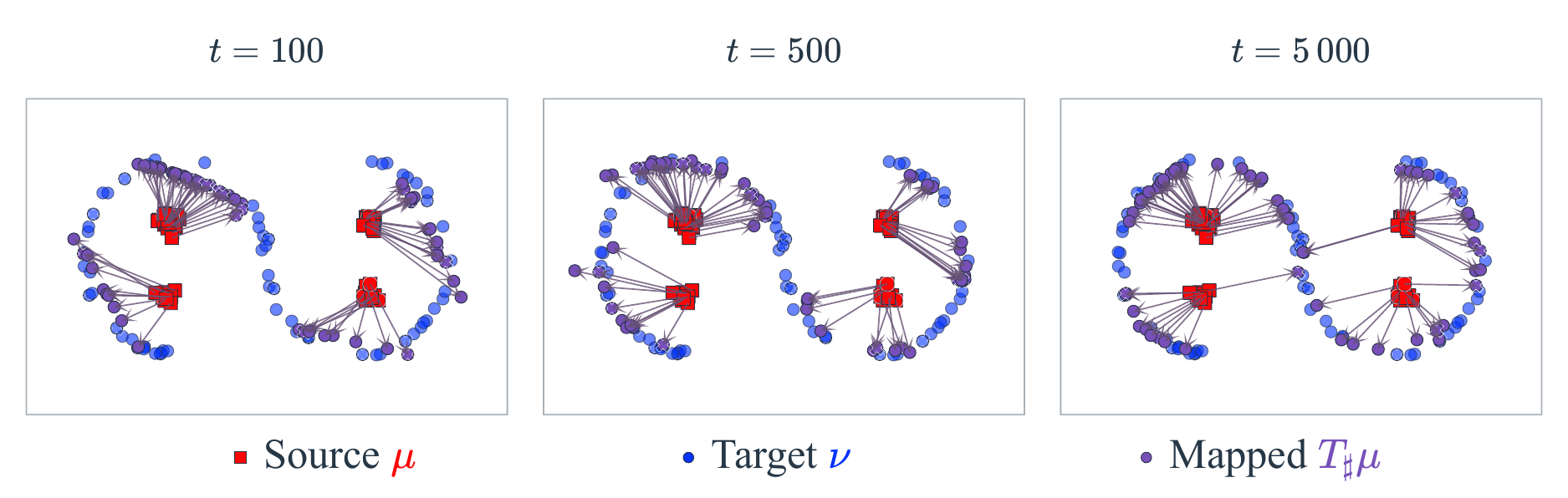}
         \caption[Gradient flow of the transport map on synthetic 2D data]{\textbf{Evolution of a Monge-gap-regularized map.} The three framed panels show optimization iterations $t=100$, $500$, and $5{,}000$ for $\mathcal L(\theta)=W_{\ell_2^2,\varepsilon}(T_{\theta\sharp}\mu,\nu)+\mathcal M^1_\mu(T_\theta)$. The Monge gap uses Euclidean cost $c(\*x,\*y)=\|\*x-\*y\|_2$. Red squares and blue circles are the fixed source $\mu$ and target $\nu$; purple points are the current mapped samples. Each segment joins a source point to its current image. As training proceeds, the assignments become consistent with the Monge--Mather shortening principle, removing the crossing pattern visible earlier. Panel coordinates represent the same two-dimensional data space.}
         \label{fig:gradient-flow}
\end{figure}

Gradient steps drive $\*P^\varepsilon$ toward the identity assignment---decreasing the diagonal cost $c(\*x_i, T_\theta(\*x_i))$ while increasing off-diagonal terms---pushing $T_\theta$ toward cyclical monotonicity (\Cref{sec:cyclical-monotonicity}).
\Cref{fig:gradient-flow} illustrates this on synthetic 2D data: as training progresses, the assignment respects the Monge--Mather shortening principle.

\begin{figure}[t]
         \visualcaptionstyle
\centering
         \includegraphics[width=1\columnwidth]{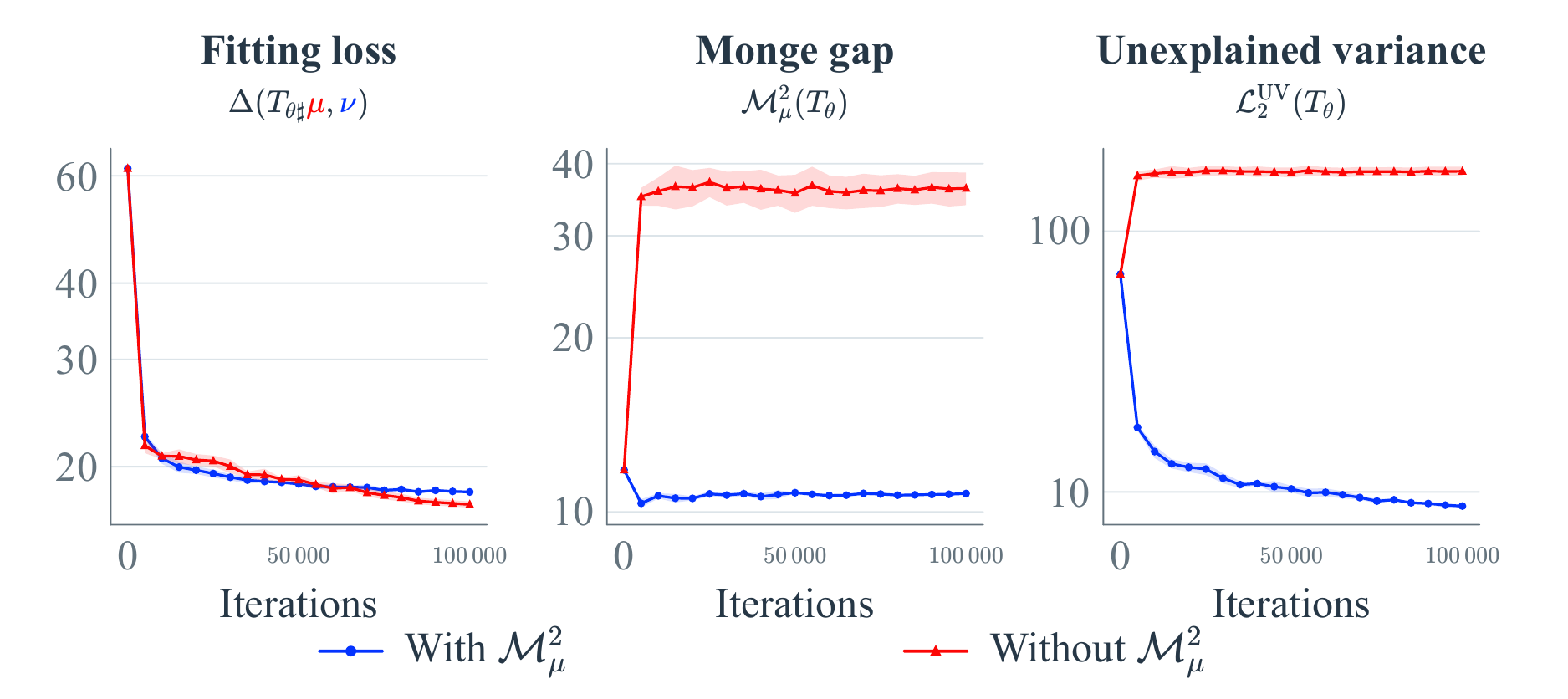}
         \caption[Learning dynamics with and without Monge gap on 128D data]{\textbf{Marginal fit does not ensure recovery of the Monge map.} On the $d=128$ Gaussian-mixture benchmark, the three panels track fitting loss, quadratic Monge gap, and unexplained variance against the known optimal map $T^\star$ over training iterations. Blue circles use Monge-gap weight $\lambda_{\mathrm{MG}}=1$; red triangles use $\lambda_{\mathrm{MG}}=0$. Lower values indicate improvement in each metric, and the vertical scales are logarithmic. Without the regularizer, the fitting loss can decrease while pointwise error against $T^\star$ increases. Comparing all three panels therefore distinguishes distribution matching, cost-optimality of the assignment, and accuracy of the learned map.}
         \label{fig:fitting-with-wthout}
\end{figure}

To quantify this, we compare the training dynamics with ($\lambda_\mathrm{MG} = 1$) and without ($\lambda_\mathrm{MG} = 0$) the Monge gap on the $d = 128$ benchmark pair of \citet{korotin2021do}.
\Cref{fig:fitting-with-wthout} shows the evolution of the fitting loss, the Monge gap, and the unexplained variance throughout training.
With the Monge gap, all three decrease substantially over training.
Without it, the fitting loss decreases but the Monge gap and unexplained variance \emph{grow}---the network finds an arbitrary push-forward without $c$-optimality.

When the cost has additional structure---specifically, when it is translation-invariant and strictly convex---the learning procedure can be refined by incorporating structural knowledge into the map parametrization.

%% file: papers/monge_gap_icml/sections/learning_MG_convex_costs.tex
\subsection{Exploiting cost structure for translation-invariant convex costs}
\label{subsec:struc}

\textbf{Adapting the Map's Parametrization.} The method described in Section~\ref{subsec:gen} can be refined when the cost introduces structure in the optimal map. As established in \Cref{prop:bg-optimal-map-convex} of the background chapter, when $c(\*x, \*y) = h(\*x - \*y)$ with $h$ strictly convex, one has:
\begin{align}
\label{eq:map_structure_ti_cost}
T^\star : \*x \mapsto \*x - \nabla h^* \circ \nabla\varphi^\star(\*x)
\end{align}
where $\varphi^\star$ is a dual potential.
Accordingly, we can adapt the map's parameterization, introducing a parametrized vector field $F_\theta$ to model directly the dual potential gradient $\nabla \varphi^\star$:
\begin{align}
\label{eq:map_parametrization_ti_cost}
T_\theta : \*x \mapsto \*x - \nabla h^* \circ F_\theta(\*x).
\end{align}
This case includes notably all $h = \frac{1}{p} \|\cdot\|_p^p$ with $p \geq 1$ and $q$ such that $\frac{1}{p} + \frac{1}{q} = 1$, for which $h^* = \frac{1}{q} \|\cdot\|_q^q$. 

\paragraph{Penalizing lack of conservativity.}
By construction, $F_\theta$ intends to mimic a conservative vector field (i.e.\ a gradient field) $\nabla \varphi^\star$. To leverage this conservativity prior, we could impose the parameterization $F_\theta = \nabla f_\theta$. However, this hard gradient constraint can make training unstable and is one of the reasons why ICNNs are challenging to train \cite{saremi2019approximating, richter-power2021input, amos2022amortizing}. Instead, we use a regularization to penalize a lack of conservativity~\cite{chao2023investigating}.

\begin{definition}[Conservativity regularizer]
\label{def:conservativity-regularizer}
Given a reference measure $\rho \in \mathcal{P}(\Omega)$ and a differentiable vector field $F : \Omega \rightarrow \Omega$, the conservativity regularizer penalizes the asymmetry of the Jacobian $\jac_\*x F$ on the support of $\rho$:
\begin{align}
\mathcal{C}_\rho(F) \eqdef \mathbb{E}_{X \sim \rho} \left[\|\jac_X F - \jac_X^T F \|_F^2\right]\,.
\end{align}
\end{definition}

The rationale is the following: by the Poincar\'e lemma~\citep[Theorem 4.1, Chap.\ V]{lang2001fundamental}, on a star-shaped domain $\Omega$, a differentiable vector field $F$ is the gradient of some scalar potential if and only if its Jacobian is symmetric everywhere. The regularizer $\mathcal{C}_\rho$ therefore penalizes exactly the deviation from this characterization, providing a soft enforcement of conservativity. It is convex on differentiable vector fields (Proposition~\ref{prop:convexity-conservativity}).

\begin{remark}[The Hutchinson trace estimator]
\label{rem:hutchinson}
The \citet{hutchinson1990stochastic} trace estimator is a standard tool to estimate traces without forming a full matrix explicitly. For a symmetric matrix $\*A \in S_d(\mathbb{R})$, it relies on the identity
\begin{align*}
\mathrm{Tr}(\*A) = \mathbb{E}_{V\sim\mathcal{N}(0,\Id)}[V^\top \*A V],
\end{align*}
which follows from $\mathbb{E}[VV^\top]=\Id$ for $V\sim\mathcal{N}(0,\Id)$ together with the linearity and cyclic property of the trace (see Appendix~\ref{sec:conservativity} for full derivations). This turns the trace of a $d\times d$ matrix into an expectation over quadratic forms, so it can be estimated using only matrix-vector products. In particular, the matrix itself does not need to be instantiated explicitly: it only needs to be defined implicitly through its action on vectors.
\end{remark}

In our setting, we apply this identity to the positive semidefinite matrix $(\jac_\*x F - \jac_\*x^\top F)^\top(\jac_\*x F - \jac_\*x^\top F)$. Writing $B_\*x \eqdef \jac_\*x F - \jac_\*x^\top F$, one has
\begin{align*}
\mathcal{C}_\rho(F) = \|B_\*x\|_F^2 = \mathrm{Tr}(B_\*x^\top B_\*x) = \mathbb{E}_{V\sim\mathcal{N}(0,\Id)}[\|B_\*xV\|_2^2]
= \mathbb{E}_{V\sim\mathcal{N}(0,\Id)}[\|\jac_\*x F\,V - \jac_\*x^\top F\,V\|_2^2].
\end{align*}
This avoids computing the full $d\times d$ Jacobian at each sample point and instead reduces the estimator to Jacobian-vector products (JVPs) and vector-Jacobian products (VJPs), which can be evaluated efficiently in JAX via \texttt{jax.jvp} and \texttt{jax.vjp}. See Appendix~\ref{sec:conservativity} for the full derivation and the resulting empirical estimator.

Combining the parametrization trick and the conservativity regularizer, we then seek to solve:
\begin{align}
\label{eq:optimization-problem-monge-gap-conservative-regularizer}
\begin{split}
\min_{\theta\in\R^p} & \mathcal{L}(\theta) 
 := \Delta((\Id - \nabla h^* \circ F_\theta) \sharp \mu, \nu)
\\ & + \lambda_\textrm{MG} \, \mathcal{M}_\rho^c(\Id - \nabla h^* \circ F_\theta) 
 + \lambda_\textrm{cons} \, \mathcal{C}_\rho(F_\theta)
\end{split}
\end{align}
Note that the Monge gap and the conservative regularizer are not applied to the same vector field. While $\mathcal{M}^c_\rho$ is applied to $T_\theta := \Id - \nabla h^* \circ F_\theta$, $\mathcal{C}_\rho$ is evaluated on $ F_\theta$, to mimic the gradient of a dual potential $\nabla \varphi^\star$. Since $\varphi^\star$ can always be taken $c$-concave \citep[Remark 1.13]{santambrogio2015optimal}, $F_\theta$ can be thought as a \textit{soft} Input $c$-concave Gradient Network.
We emphasize that the conservativity term is an optional refinement of this parameterization, not a prerequisite for the Monge-gap formulation itself.

\begin{remark}[Role of the conservativity regularizer]
\label{rem:conservativity-optional}
The main ingredient of our method is the Monge gap. The conservative regularizer is, in theory, \textit{not necessary}: using $\lambda_\mathrm{cons} = 0$ and any $\lambda_\mathrm{MG} >0$ in Problem~\eqref{eq:optimization-problem-monge-gap-conservative-regularizer} is enough to recover a $c$-OT map. We propose to use it to stabilize training and reach better local minima. We test its influence in detail in the experiments below. 
\end{remark}

We now evaluate the proposed methods---both the generic-cost and structured-cost variants---on synthetic data, high-dimensional benchmarks, and a real-world single-cell perturbation prediction task.

%% file: papers/monge_gap_icml/sections/related_work.tex
\section{Positioning within the literature}
\label{sec:related-work}

The broader landscape of neural OT methods is surveyed in the introduction.
Here we briefly position the Monge gap relative to the most directly related approaches.

The dominant paradigm for learning Monge maps parameterizes the convex potential $u$ via an ICNN and recovers the map as $T_\theta = \nabla u_\theta$~\citep{makkuva2020optimal,korotin2021wasserstein,bunne2021learning}.
This approach is grounded in Brenier's theorem (\Cref{thm:bg-brenier}) but restricted to the squared Euclidean cost and can be difficult to optimize.
An alternative line of work~\citep{fan2020scalable} dualizes the marginal constraint, yielding a saddle-point problem that trades off a displacement cost against a fitting loss.
However, as we will show in Section~\ref{subsec:gen}, this naive dualization introduces an inherent trade-off between fitting and optimality that cannot be resolved at finite $\lambda$.

The Monge gap takes a fundamentally different approach: rather than constraining the architecture (ICNNs) or dualizing the constraint (saddle-point), it adds a regularizer that directly measures deviation from optimality.
This regularizer has a natural scale (it is a difference of costs, like the fitting loss), which makes the trade-off between fitting and optimality easy to balance in practice.
Beyond deterministic maps, a recent line of work~\citep{yang2019scalable,korotin2022neural,korotin2022general} learns stochastic couplings via conditional generators---a direction that Chapter~\ref{chap:genot} will pursue.

%% file: papers/monge_gap_icml/sections/Experiments.tex
\section{Experiments}
\label{sec:experiments}

We evaluate the ability of our method to recover OT maps on both synthetic (Sections~\ref{sec:synthetic-data} and~\ref{sec:korotin-benchmark}) and real (Section~\ref{sec:single-cell-genomics}) datasets.

\subsection{Experimental setup} 
\label{sec:experimental-setting}

\subsubsection{Reference measure} Choosing the reference measure $\rho$ is the first step in our construction.
On low-dimensional synthetic data, the choice has little impact: different reasonable choices---$\rho = \mu$, uniform distributions, Gaussians with varying covariance---all yield similar performance (see \Cref{subsec:ablation}).
On higher-dimensional single-cell data, the choice matters more: the closer $\rho$ is to $\mu$, the better the performance.
We therefore recommend the default $\rho = \mu$ in practice, and verify this recommendation in the ablation study (\Cref{subsec:ablation}).

\Needspace{7\baselineskip}
\subsubsection{Model terminology} We refer to our models using this terminology: 
\begin{itemize}
\item The prefix refers to the map's parameterization. \texttt{vanilla-MLP} indicates that we directly parameterize the map with an MLP and solve Problem~\eqref{eq:monge-gap-only}, with Algorithm~\ref{alg:gen}. \texttt{struct-MLP} indicates that we use the parameterization trick and solve Problem~\eqref{eq:optimization-problem-monge-gap-conservative-regularizer}, see Algorithm~\ref{alg:struct}. The latter works for strictly convex costs.
\item The suffix refers to the employed regularizers. We add $+\,\mathcal{M}_\mu^c$ to the name when we use the Monge gap, and $+\,\mathcal{C}_\mu$ when we use the conservative regularizer.
\end{itemize}
For strictly convex costs $c(\*x, \*y) = h(\*x - \*y)$, such as the quadratic cost, we use \texttt{struct-MLP}$\, + \, \mathcal{M}^c_\mu + \mathcal{C}_\mu$ by default. For generic costs, we use \texttt{vanilla-MLP}$\, + \, \mathcal{M}^c_\mu$. With or without regularizers, we fit our models with $\Delta = S_{\ell_2^2, \varepsilon}$. We adapt \citet{bunne2022supervised} to define both Gaussian (for the quadratic cost) and Identity initialization schemes for our neural transport maps (see Appendix \ref{sec:initializers}). See Appendix \ref{sec:numerical_details} for other details about hyperparameters.

\subsubsection{Metrics} To measure the predictive performances of an estimator $\hat{T}$ of $T^\star$,
 we rely on (i) the Sinkhorn divergence between the target and the fitted target measures, namely $S_{\ell_2^2, \varepsilon}(\nu, \hat{T} \sharp \mu)$, and, when $T^\star$ is known, (ii) the unexplained variance, a standard metric in the neural OT literature~\citep{makkuva2020optimal,korotin2020wasserstein,korotin2021do}.
\begin{definition}[Unexplained variance]
\label{def:unexplained-variance}
The \emph{$\mathcal{L}_2$ unexplained variance percentage} of an estimator $\hat{T}$ of an optimal map $T^\star$ is
\begin{align}
\label{eq:unexplained_variance}
\mathcal{L}_2^{\mathrm{UV}}(\hat{T}) \eqdef 100 \cdot \frac{\mathbb{E}_\mu[\|\hat{T}(X) - T^*(X)\|^2_2]}{\mathrm{Var}_\nu(X)}\,.
\end{align}
\end{definition}
$S_{\ell_2^2, \varepsilon}(\nu, \hat{T} \sharp \mu)$ quantifies the generative power of the method as a valid divergence between the reconstructed and the actual target. For all experiments, we use $\varepsilon = 0.1$. The unexplained variance $\mathcal{L}_2^{\mathrm{UV}}(\hat{T})$ quantifies not only this generative power but the Monge optimality, measuring the deviation of $\hat{T}$ from $T^\star$. This deviation is normalized by the variance of $\nu$, so that the constant baseline $\hat{T}_0 = \mathbb{E}_\nu[Y]$ provides $\mathcal{L}_2^\mathrm{UV}(\hat{T}_0) = 100 \%$. 

\subsubsection{Baselines} We compare our methods to (i) a \texttt{vanilla-MLP} fitted without regularization, (ii) the ICNN neural dual formulation with Gaussian initializer \cite{bunne2022supervised}, (iii) an MLP trained via the saddle point problem \cite{fan2020scalable}, (iv) the entropic map \cite{pooladian2021entropic} and (v) the constant map $\hat{T}_0 = \mathbb{E}_\nu[Y]$. 

\subsection{Synthetic data}
\label{sec:synthetic-data}

\subsubsection{$\ell_p^q$ costs} We evaluate both the generic-cost method of Section~\ref{subsec:gen} and the structured-cost method of Section~\ref{subsec:struc} on $(\ell_p^q)_{p,q \geq 1}$ costs, see Figure \ref{fig:lpq_costs}. For $c(\*x, \*y) = \|\*x - \*y\|_2$, We obtain a "needle" alignment (without crossing lines) because $c$ is a distance: this is known as the Monge Mather shortening principle \citet[Chap. 8]{villani2009optimal}. Thus, the Monge gap allows to recover of OT maps when $c$ is a distance.

\subsubsection{Costs on the sphere} We consider measures supported on the $2$-sphere along with $c(\*x, \*y) = \arccos(\*x^\top \*y)$, see Figure \ref{fig:spherical-fitted-map-arccos}. Since $c$ is the geodesic distance, we still observe the Monge Mather shortening principle (see above paragraph), which assesses the $c$-optimality of the fitted map. 

\subsubsection{Transport on the positive 2-sphere}
\begin{figure}[t]
         \visualcaptionstyle
\centering
         \includegraphics[width=\columnwidth]{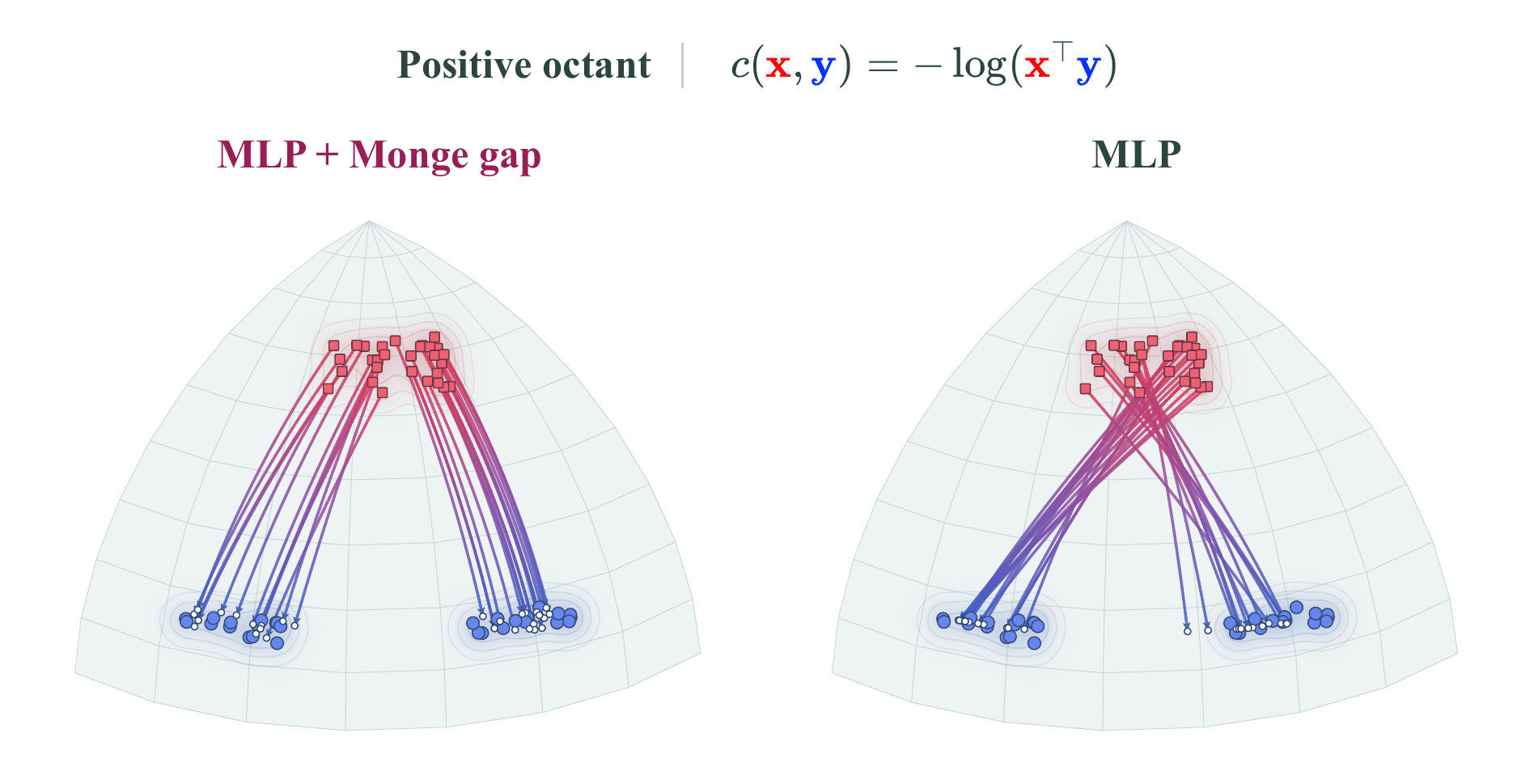}
         \caption[Transport maps on the positive 2-sphere with and without Monge gap]{\textbf{Transport with a logarithmic cost on the positive sphere.} Source samples $\mu$ (rose) and target samples $\nu$ (blue) lie on $\R_{++}^3\cap\mathbb S^2$; small white-centered markers indicate their mapped positions $T_\sharp\mu$. Segments connect each source sample to its image. Both maps use a normalized MLP and the same distribution-fitting loss. The left model additionally penalizes the Monge gap for $c(\*x,\*y)=-\log(\*x^\top\*y)$, whereas the right model uses no Monge-gap regularization. The different assignment patterns show why matching the target distribution is insufficient to identify a cost-optimal map: the regularized solution avoids the crossing assignments visible in the unregularized example.}
         \label{fig:fitted-map-receptor}
\end{figure}

To further demonstrate the generality of the approach, we also fit transport maps on the positive octant of the unit sphere, $\Omega = \R_{++}^3 \cap \mathbb{S}^2$, using the cost $c(\*x, \*y) = -\log(\*x^\top \*y)$.
\Cref{fig:fitted-map-receptor} compares maps fitted with and without the Monge gap.
With the Monge gap, the assignment respects the Monge--Mather shortening principle (non-crossing lines); without it, the source mode is split and sent to the wrong targets.

\subsection{High-dimensional benchmark pairs}
\label{sec:korotin-benchmark}

\begin{figure}[t]
         \visualcaptionstyle
\centering
         \includegraphics[width=1\columnwidth]{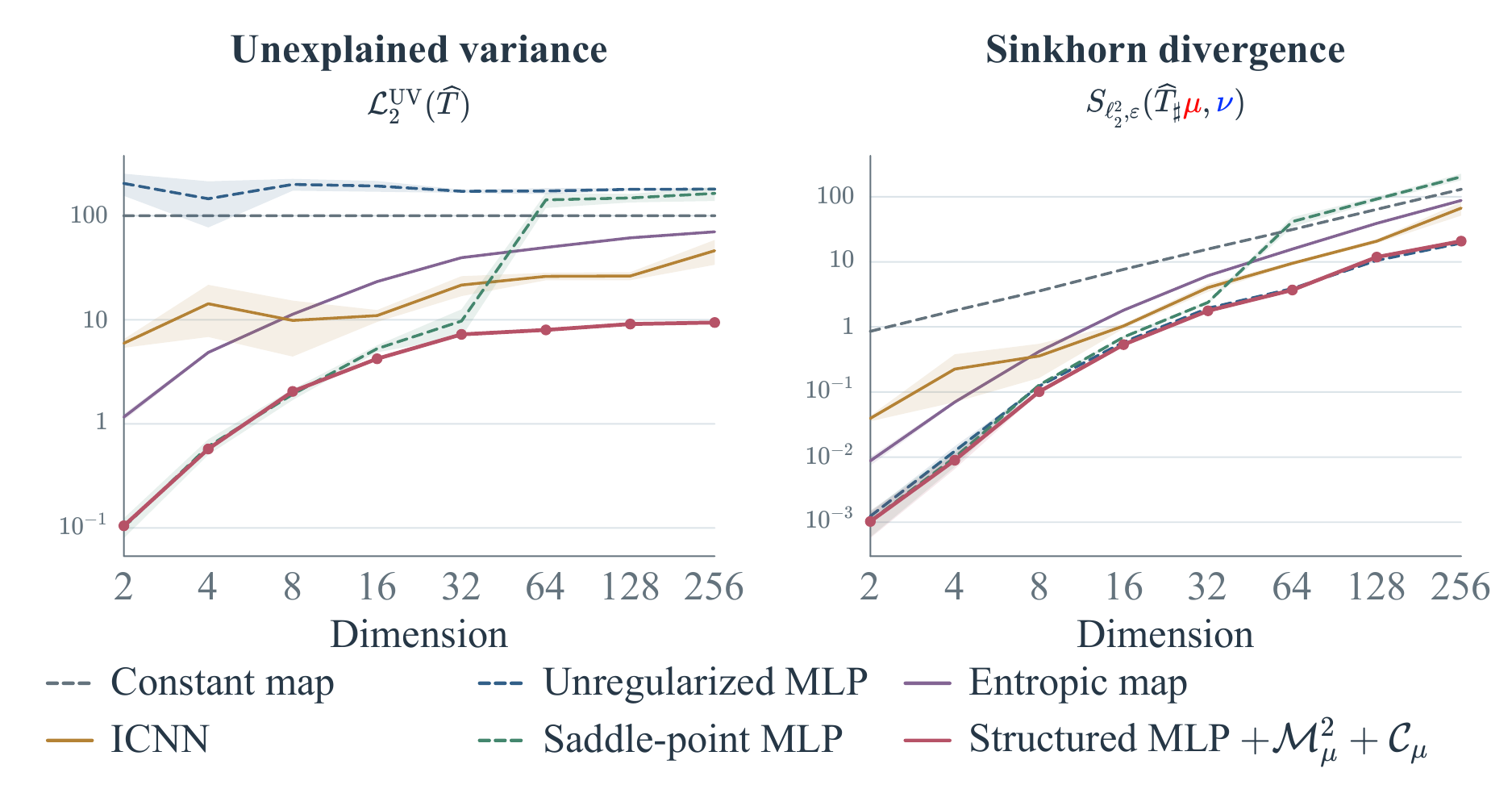}
         \caption[OT map estimation on high-dimensional benchmark pairs]{\textbf{Map recovery and marginal fit across dimensions.} Methods are compared on the Gaussian-mixture benchmark of \citet{korotin2021do}, where the ground-truth quadratic-cost Monge map is known. The horizontal axis ranges over $d=2,4,8,16,32,64,128,256$. Left: unexplained variance $\mathcal L_2^{\mathrm{UV}}(\widehat T)$ measures normalized error against that map. Right: Sinkhorn divergence measures the discrepancy between the mapped source and target distributions. Lower values are better in both panels, whose vertical axes are logarithmic. Curves average five runs evaluated on held-out samples. The two metrics distinguish learning the correct pointwise correspondence from merely fitting the target marginal.}
         \label{fig:all_dimensions_plot}
\end{figure}

\subsubsection{Experimental setting} To assess that our method allows us to recover Monge maps, we use the ICNN based \citet{korotin2021do}'s benchmark, providing pairs of Gaussians mixtures $\mu$, $\nu$ in dimension $\{2, 4, 8, ..., 256\}$, with known Monge map for the squared Euclidean cost. We fix $\lambda_{\mathrm{cons}}=0.01$, then $\lambda_{\mathrm{MG}} = 1$ for $d \leq 16$ and $\lambda_{\mathrm{MG}} = 10$ for $d \geq 32$. See Section~\ref{subsec:ablation} for details on the influence of hyperparameters.

\subsubsection{Results} Results are shown in Figure \ref{fig:all_dimensions_plot}. A \texttt{vanilla-MLP} exhibits good generative power but, as expected, does not learn the Monge map $T^\star$. Our method performs uniformly better for $d \geq 16$. For $d \geq 64$, the \citet{fan2020scalable} estimator yields poor results, worse than the constant baseline. The ICNNs provide unstable and moderate performances, despite the \citet{bunne2022supervised}'s Gaussian initializer, highlighting the difficulty of their training, even when the ground truth is explicitly known as the gradient of an ICNN. 

\subsection{Single-cell perturbation prediction}
\label{sec:single-cell-genomics}

\begin{figure}[t]
         \visualcaptionstyle
\centering
         \includegraphics[width=1.\columnwidth]{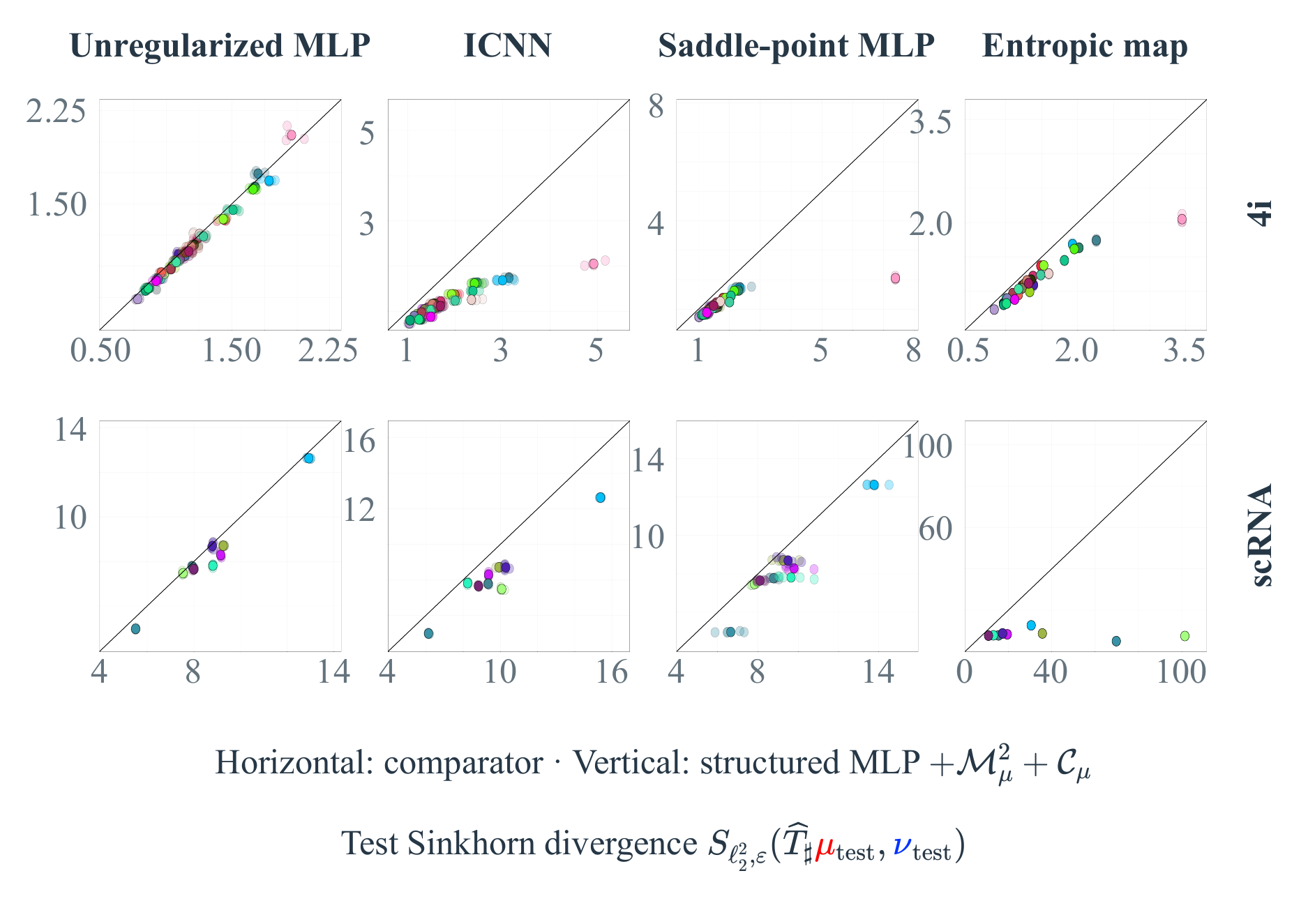}
         \caption[Predicting cell responses to cancer treatments on 4i and scRNA data]{Fitting of a transport map $\hat{T}$ to predict the responses of cell populations to cancer treatments on 4i (upper plot) and scRNA (lower plot) datasets, providing respectively 34 and 9 treatment responses. For each profiling technology and each treatment, we compare the predictions provided by our method to those of the baselines listed in Section~\ref{sec:experimental-setting}. We measure predictive performance using the Sinkhorn divergence between a batch of unseen (test) treated cells and a batch of unseen control cells mapped with $\hat{T}$, namely $S_{\ell_2^2, \varepsilon}(\hat{T}\sharp\mu_\mathrm{test}, \nu_\mathrm{test})$; see Section~\ref{sec:single-cell-genomics} and Appendix~\ref{sec:numerical_details_single_cell_genomics} for details. Each scatter plot displays points $z_i = (x_i, y_i)$ where $y_i$ is the divergence obtained by our method and $x_i$ that of the other baseline on all treatments. A point below the diagonal $y=x$ refers to an experiment in which our methods outperform the baseline. We assign a color to each treatment and plot five runs, along with their mean (the brighter point). 
         For a given color, a higher variability of points along the $x$ axis means that our method is more stable than the baseline, and vice versa. 
         }
         \label{fig:diagonal-plot-single-cell}
\end{figure}

\subsubsection{Experimental setting} Predicting the response of cells to a perturbation is a central question in biology. In this context, feature descriptions of control and treated cells can be treated as probability measures $\mu$ and $\nu$, and perturbation fitted as a transport map $\hat{T}$. Following~\cite{schiebinger2019}, the use of OT theory to recover this map $\hat{T}$ has been used~\cite{bunne2022proximal, bunne2021learning, bunne2022supervised, lubeck2022neural, eyring2022modelling}. We predict responses of cell populations to cancer treatments (perturbations) using the proteomic dataset used in~\citep{bunne2021learning}, consisting of two melanoma cell lines. Patient data is analyzed using (i) 4i \cite{gut2018multiplexed}, and scRNA sequencing \cite{tang2009mrna}. For each profiling technology, the response to respectively (i) 34 and (ii) 9 treatments are provided. As in \cite{bunne2021learning}, (i) training is performed with the quadratic cost, in the data space for the 4i data and in a latent space learned by the scGen autoencoder \cite{lotfollahi2019scgen} for the scRNA data and (ii) both evaluations are carried in data space, selecting the top 50 marker genes for scRNA data using the \texttt{scanpy} \cite{wolf2018scanpy} package. We fix $\lambda_{\mathrm{cons}}=0.01$, then set $\lambda_{\mathrm{MG}} = 1$ for 4i data and $\lambda_{\mathrm{MG}} = 10$ for scRNA data. See \Cref{subsec:ablation} for details on the influence of hyperparameters.

\subsubsection{Results} Results are shown in Figure~\ref{fig:diagonal-plot-single-cell}. On both 4i and scRNA data, our method gives the best prediction among all models. These results also show that standard MLPs trained without regularization should not be discarded as poor contenders since they perform consistently better than ICNNs. We believe this illustrates the rigidity of the ICNN architecture~\citep{korotin2021do, amos2022amortizing}.

\subsection{Ablation study}
\label{subsec:ablation}
We study the influence of each component of our models on single-cell genomic data and on synthetic benchmarks.

\subsubsection{Influence of $\mathcal{M}_\mu^2$ and $\mathcal{C}_\mu$} 
\begin{figure}[ht]
         \visualcaptionstyle
\centering
         \includegraphics[width=1.\columnwidth]{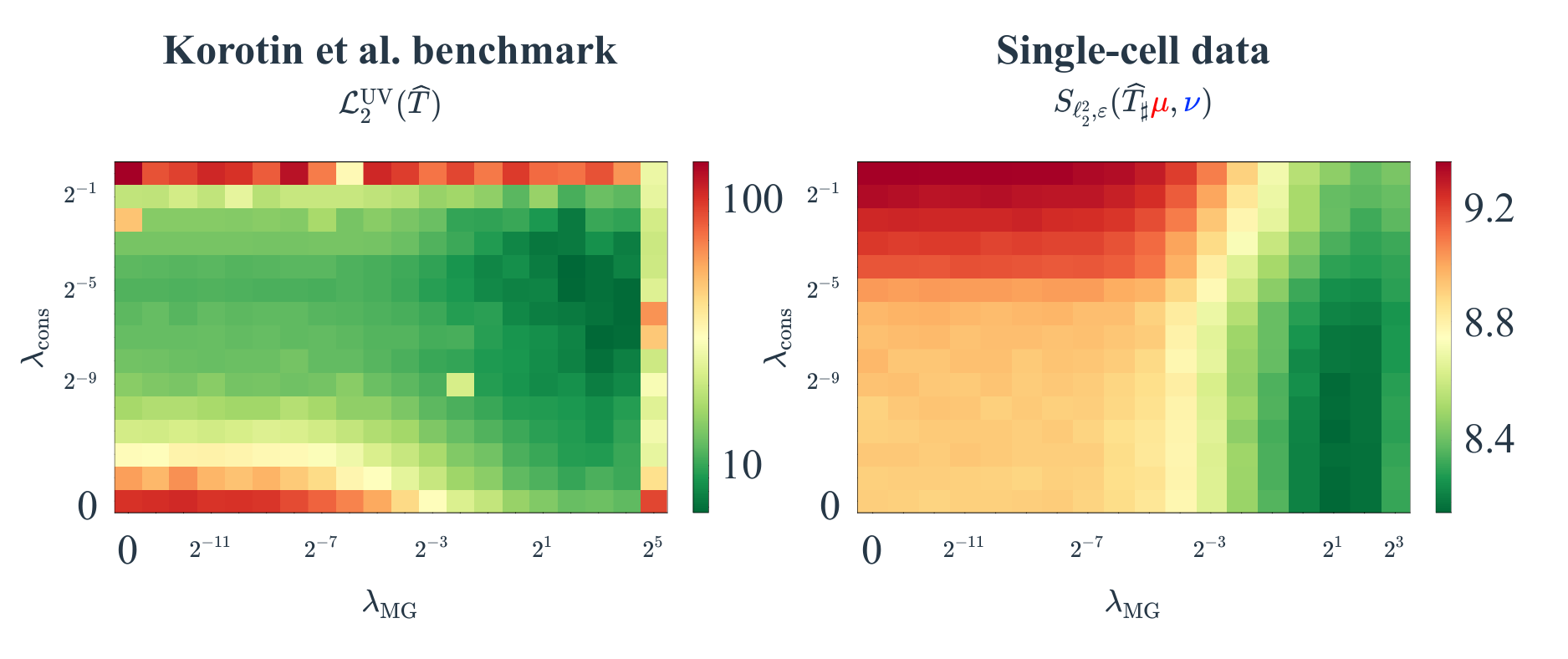}
         
         \caption[Influence of regularization weights on model performance]{\textbf{Sensitivity to Monge-gap and conservativity penalties.} The structured MLP is trained with weights $\lambda_{\mathrm{MG}}$ (horizontal axis) and $\lambda_{\mathrm{cons}}$ (vertical axis). Each heatmap cell represents one weight pair, with the colorbar reporting prediction error; lower is better. Left: a $d=32$ Gaussian-mixture benchmark from \citet{korotin2021do}, evaluated by unexplained variance relative to the known Monge map. Right: prediction of the single-cell RNA response to abexinostat, evaluated by Sinkhorn divergence between mapped held-out control cells and observed treated cells. Each panel has its own error metric and color scale. Zero-weight entries show what happens when the corresponding penalty is removed.}
         \label{fig:heatmap}
\end{figure}

We assess the impact of $\mathcal{M}_\rho^2$ and $\mathcal{C}_\mu$ on the two following tasks: (i) learning the Monge map between the \citet{korotin2021do} benchmark pair of dimension $d=32$ and (ii) predict the responses of cells populations to \textit{abexinostat} drug with scRNAseq data. For each task, we report the performances induced by each pair of regularization weights $(\lambda_\mathrm{MG}, \lambda_\mathrm{cons})$ on a regular grid. Results are shown in Figure \ref{fig:heatmap}. First, on both tasks, the $\lambda_\mathrm{MG}$ regime providing the best performances is wide and corresponds to $\lambda_\mathrm{MG} \in [1, 10]$. This aligns with the discussion in Section~\ref{par:choice_lambda_mg} and highlights that $\lambda_\mathrm{MG}$ is, by construction, easy to tune. However, the regularizers' influence on each task is very different. On the \citet{korotin2021do}'s benchmark, where the ground truth is explicitly known as the gradient of a convex potential, both $\mathcal{M}_\mu^2$ and $\mathcal{C}_\mu$ improve performance. However, on single-cell genomic data, performances only improve as we give greater importance to the Monge gap. 

\subsubsection{Ablation study on single-cell genomic data} We conduct an ablation study of our models on single-cell genomic data, evaluating the effect of: (i) the parameterization trick, (ii) the Monge gap $\mathcal{M}^2_\mu$, and (iii) the conservative regularizer $\mathcal{C}_\mu$ (see Problem~\eqref{eq:optimization-problem-monge-gap-conservative-regularizer}). The performances with and without $\mathcal{C}_\mu$ are globally aligned. Therefore, it first shows that the performance gains visible in Figure \ref{fig:diagonal-plot-single-cell} are obtained thanks to the Monge gap. These results thus differ from those obtained on the \citet{korotin2021do}'s benchmark, where $\mathcal{C}_\mu$ clearly helps since we explicitly target the gradient of a convex function. Therefore, while it helps with synthetic data, it is unclear whether leveraging the conservativity prior systematically helps with real data. This aspect explains, in particular, the poor performance of approaches parameterizing $T_\theta = \nabla f_\theta$ with $f_\theta$ ICNN on real data since they explicitly enforce the "gradient of a convex function" constraint. These results suggest that soft regularization with adjustable weights ($\lambda_\mathrm{MG}$, $\lambda_\mathrm{cons}$) is more appropriate than hard architectural constraints when Monge optimality is a modeling assumption rather than a ground truth.

\subsubsection{Influence of the reference measure}
\begin{figure}[!htbp]
         \visualcaptionstyle
\centering
         \includegraphics[width=1\columnwidth]{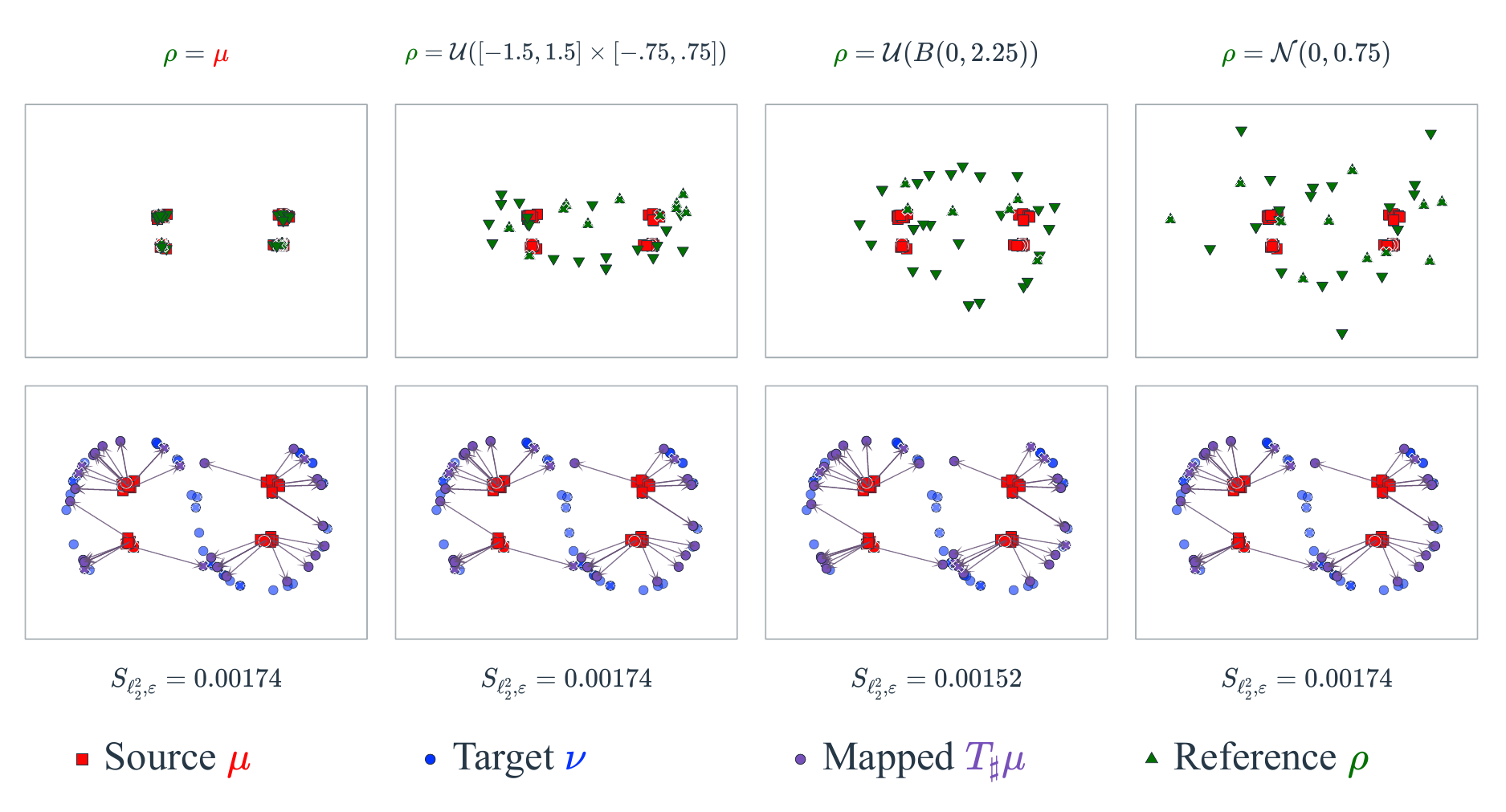}
         \caption[Influence of the reference measure on synthetic 2D OT fitting]{\textbf{Changing the reference measure in the Monge gap.} Each column trains a map between the same two-dimensional source $\mu$ (red squares) and target $\nu$ (blue circles), with Euclidean transport cost $c(\*x,\*y)=\|\*x-\*y\|_2$. The upper framed panels show the reference samples $\rho$ (green triangles): the source itself, a uniform rectangle, a uniform disk, and a Gaussian, as specified above the columns. The lower panels show mapped samples $T_\sharp\mu$ (purple) and segments joining sources to their images. The value below each column is the final squared-Euclidean Sinkhorn divergence to the target, with lower values indicating better marginal fit. Similar values here show limited sensitivity to these reference choices on this synthetic example.}
         \label{fig:reference-measure}
\end{figure}

\begin{figure}[!htb]
         \visualcaptionstyle
\centering
         \includegraphics[width=.95\columnwidth]
         {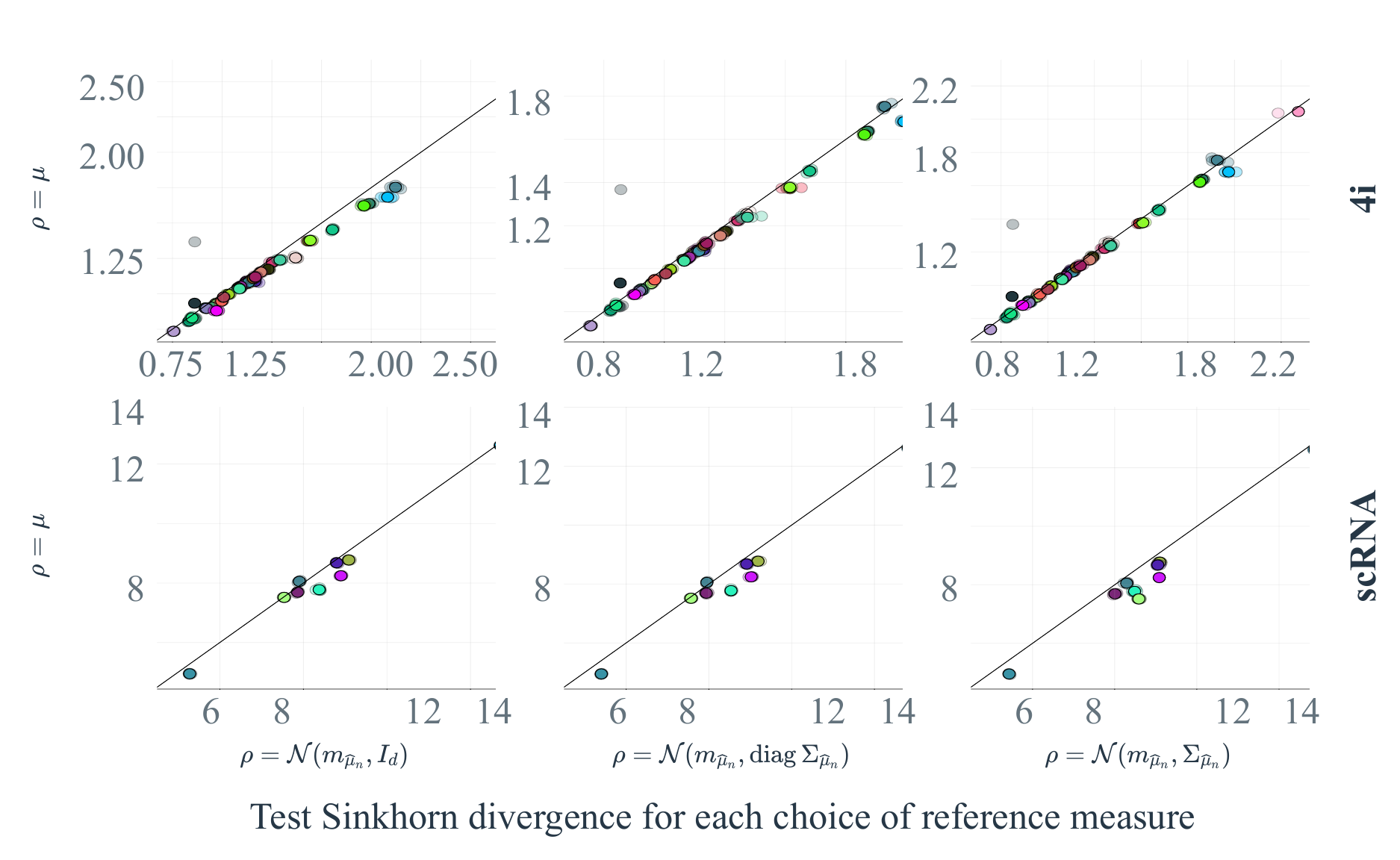}
         \caption[Influence of the reference measure on single-cell data]{\textbf{Reference-measure ablation on cell perturbation prediction.} Each scatterplot compares the default Monge-gap reference $\rho=\mu$ (vertical axis) with a Gaussian reference (horizontal axis). From left to right, the Gaussian uses the empirical source mean with identity, diagonal empirical, or full empirical covariance. Rows show 4i and scRNA data. Coordinates are test Sinkhorn divergences between predicted and observed treated-cell distributions; lower is better. Colors identify treatments, with repeated runs retaining the same color. Points below the diagonal favor the source-distribution reference. The comparison separates the choice of reference used to regularize the map from the held-out target-fitting metric used to evaluate it.}
         \label{fig:single-cell-reference-measure}
\end{figure}

We verify that the choice of reference measure $\rho$ has limited impact on performance.
On low-dimensional synthetic data (\Cref{fig:reference-measure}), four reference measures with $\supp(\rho) \supset \supp(\mu)$ yield similar performance.
On higher-dimensional single-cell data (\Cref{fig:single-cell-reference-measure}), more adaptive reference measures yield better performance, with $\rho=\mu$ consistently best, motivating our default choice.

%% file: chapters/04_unbalanced_monge.tex
\chapter{Learning Monge Maps between Measures with Different Masses}
\label{chap:unbalanced-monge}

\begin{chapterattribution}
This chapter is based on: \citet{eyring2024unbalancednessneuralmongemaps}, ``Unbalancedness in Neural Monge Maps,'' ICLR 2024.
\end{chapterattribution}

\lettrine{T}{he previous chapter} showed how the Monge gap enables flexible neural Monge-map learning for arbitrary costs.
However, the balanced constraint $T\sharp\mu = \nu$---requiring that the map preserves mass exactly---is a fundamental assumption that is frequently violated in practice.
Cell populations proliferate and die between measurement time points; datasets contain outliers that should not be forcibly matched to a target; classes present in one distribution may be absent from the other.
Applying balanced methods to such data leads to distorted transport maps that waste capacity matching noise to signal.

This chapter removes the balanced-transport assumption by developing a theory and algorithm for \emph{unbalanced} neural Monge maps.
The central theoretical insight is that the unbalanced OT problem can be reformulated as a \emph{balanced} Monge problem between optimally reweighted measures.
The reweighting functions---which determine how much mass each region should send or receive---are derived from the dual potentials of the unbalanced problem and can be parameterized as neural networks.

This leads to a practical algorithm that \emph{jointly} learns the reweighting functions and the transport map, combining any balanced neural OT method (including the Monge gap from Chapter~\ref{chap:monge-gap}) with learned reweightings.
The learned reweighting functions are interpretable: they assign low weights to outlier regions and high weights to well-matched populations, providing insight into the structure of the data.

We demonstrate the approach on single-cell trajectory inference, perturbation response modeling, and unpaired image translation under deliberate class imbalance.

\subimport{papers/unbalanced_monge_iclr/}{sections/introduction.tex}
\subimport{papers/unbalanced_monge_iclr/}{sections/background.tex}
\subimport{papers/unbalanced_monge_iclr/}{sections/method.tex}
\subimport{papers/unbalanced_monge_iclr/}{sections/practical_considerations.tex}
\subimport{papers/unbalanced_monge_iclr/}{sections/related_work.tex}

\subimport{papers/unbalanced_monge_iclr/}{sections/experiments.tex}

\subimport{papers/unbalanced_monge_iclr/}{sections/reproducibility.tex}

%% file: papers/unbalanced_monge_iclr/sections/introduction.tex

\begin{figure}[tbp]
\centering
\visualcaptionstyle
\includegraphics[width=\linewidth]{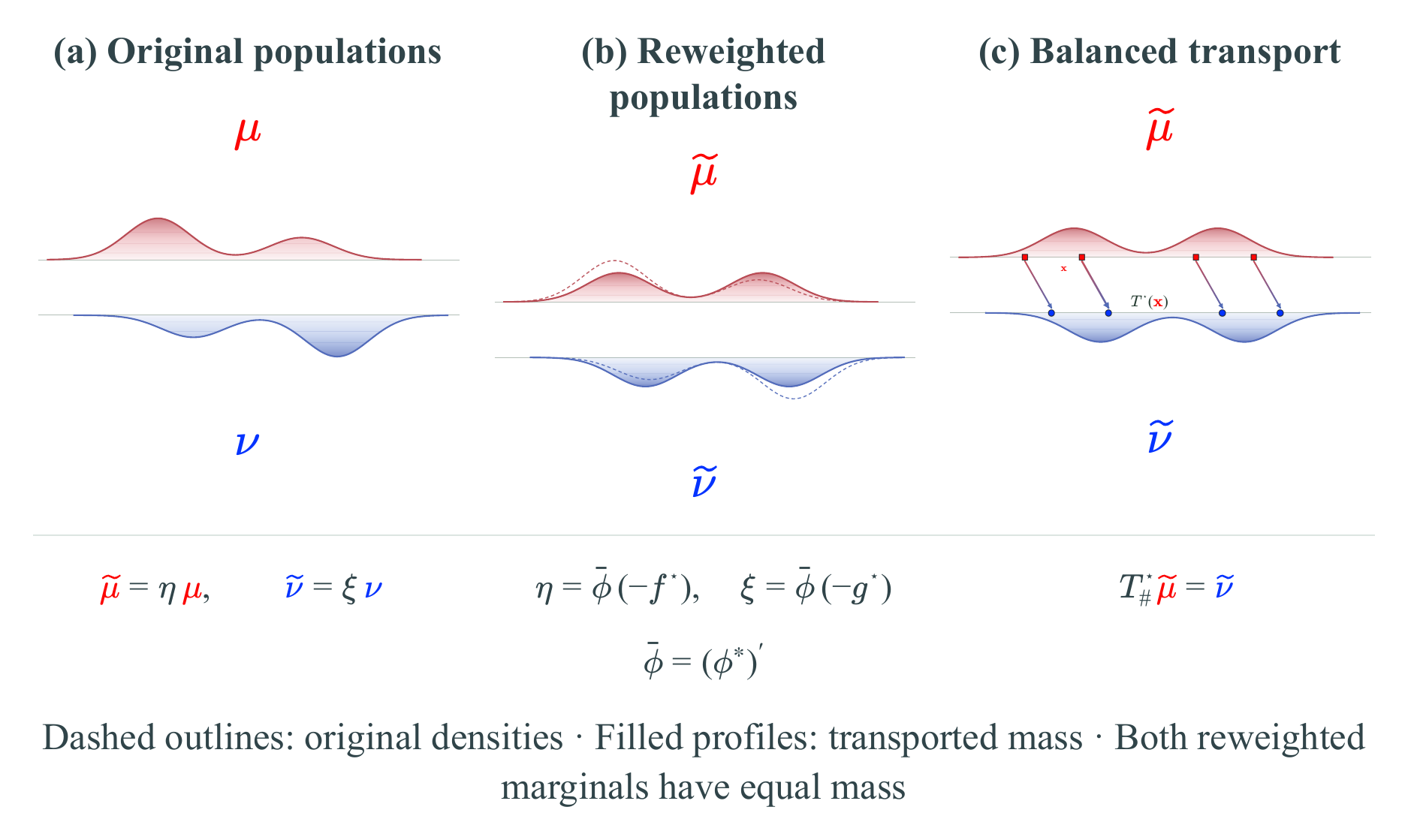}
\caption[Reweighting the marginals before balanced transport]{\textbf{Unbalanced transport as reweighting followed by balanced transport.} The three panels illustrate the two-step interpretation of Theorem~\ref{prop:rebalancing-monge-problem} for general $\phi$-divergences, using one-dimensional density profiles. \textbf{(a)} Red and blue profiles represent the original source and target densities. \textbf{(b)} Solid filled profiles show their reweighted versions $\widetilde\mu=\eta\mu$ and $\widetilde\nu=\xi\nu$; dashed outlines retain the original densities for comparison. The optimal dual potentials determine the relative densities $\eta=\bar\phi(-f^\star)$ and $\xi=\bar\phi(-g^\star)$, with $\bar\phi=(\phi^*)^{\prime}$ as in the theorem. Some regions lose mass while others gain it. \textbf{(c)} Arrows connect representative locations under the balanced optimal map between the reweighted profiles. These two profiles have the same total mass because they are the marginals of one coupling; neither needs to have unit mass.}
\label{fig:visual-uot-reweighting}
\end{figure}

\Cref{fig:visual-uot-reweighting} introduces the chapter's central mechanism: first reweight the source and target populations, then transport between the reweighted measures. This mechanism addresses two related difficulties: unequal class proportions and isolated observations that are expensive to match. The two situations are compared through independent, balanced and unbalanced flow-matching pairs in \Cref{fig:visual-uot-shared-example}.

The remainder of this chapter is organized as follows.
We first recall the unbalanced OT formulation and its dual structure, then present the rebalancing proposition that underpins our approach and define unbalanced Monge maps.
We describe how to instantiate this framework with three different estimators (OT-ICNN, Monge gap, and flow matching), and present experiments on trajectory inference, perturbation prediction, and unpaired image translation.

%% file: papers/unbalanced_monge_iclr/sections/background.tex
\section{Unbalanced OT with \texorpdfstring{$\phi$}{phi}-divergences}

This section builds on the unbalanced OT framework introduced in \Cref{sec:bg-unbalanced}.
We use the unbalanced Kantorovich problem with general $\phi$-divergence penalties (\Cref{def:bg-unbalanced-ot,def:bg-phi-div}), its dual formulation (\Cref{prop:bg-dual-uot}), and the $\tau$ reparameterization (\Cref{rem:bg-tau-convention}).
We consider strictly convex, differentiable entropy functions $\phi$ (e.g.\ KL, Jensen--Shannon, $\chi^2$).

The key insight of this chapter is that the optimal dual potentials $(f^\star, g^\star)$ of the unbalanced dual (\Cref{prop:bg-dual-uot}) determine not only the optimal coupling, but also the \emph{optimal reweighting functions} that transform the unbalanced problem into a balanced one.

%% file: papers/unbalanced_monge_iclr/sections/method.tex
\section{Unbalanced Neural Monge Maps}

\label{subsec:rebalancing-monge}
Although the \citeauthor{kantorovich1942transfer} formulation has an unbalanced extension, deriving an analogous \citeauthor{Monge1781} formulation that relaxes the mass conservation constraint is more challenging. Indeed, by adopting the same strategy of replacing the marginal constraint $T\sharp\mu = \nu$ with a penalty $\D_\phi(T\sharp\mu, \nu)$, we would allow the distribution of transported mass $T\sharp\mu$ to shift away from $\nu$, but the total amount of transported mass would still remain the same. Instead, we can follow a different approach and consider a two-step procedure where (i) we re-weight $\mu$ and $\nu$ into measures $\tilde{\mu} = \eta \cdot \mu$ and $\tilde{\nu} = \xi \cdot \nu$ having the same total mass using $\eta:\Omega\to\R^+$ and $\xi:\Omega\to\R^+$, and (ii) then compute a (balanced) Monge map between $\tilde{\mu}$ and $\tilde{\nu}$. Hence, it remains to define the re-weighted measures $\tilde{\mu},\,\tilde{\nu}$. Therefore, we seek to achieve two goals: \textbf{[i]} create or destroy mass to minimize the cost of transporting measure $\tilde{\mu}$ to $\tilde{\nu}$, while \textbf{[ii]} being able to control the deviation of the latter from the input measures $\mu$ and $\nu$. To that end, we can show that computing $\pi_{UW}$ between $\mu$ and $\nu$ implicitly amounts to following this re-balancing procedure. Additionally, $\tilde{\mu}$ and $\tilde{\nu}$ can be characterized precisely.

\begin{restatable}
[Re-balancing the UOT problem]
{theorem}{PropReBalance}
\label{prop:rebalancing-monge-problem}
Let $\pi_{UW}$ be the solution of problem~\eqref{eq:bg-unbalanced-ot-noeps} between $\mu, \nu \in \+M^+(\Omega)$, for $\tau_1,\tau_2 >0$. Then, the following holds:
\begin{enumerate}
    \item~\label{prop:rebalancing-monge-problem-1} $\pi_{UW}$ solves the balanced problem~\eqref{eq:bg-kantorovich} between its marginal $\tilde{\mu} = p_1\sharp\pi_{UW}$ and $\tilde{\nu} = p_2\sharp\pi_{UW}$, which are re-weighted versions of $\mu$ and $\nu$ that have the same total mass. Indeed, $\tilde{\mu} = \bar{\phi} (-f^\star)\cdot\mu$ and $\tilde{\nu} = \bar{\phi}(-g^\star) \cdot\nu$, where $\bar{\phi} = (\phi^*)'$ and $f^\star, g^\star:\Omega\to\R$ are solutions of~\eqref{eq:bg-dual-uot}.
    \item~\label{prop:rebalancing-monge-problem-2} If we additionally assume that $\mu \ll \mathcal{L}_d$ and that the cost $c(\*x, \*y) = h(\*x - \*y)$ with $h$ strictly convex, then $\pi_{UW}$ is unique and deterministic: $\pi_{UW} = (\I_d,T^\star)\sharp\tilde{\mu}$, where $T^\star = \Id - \nabla h^* \circ f^\star$ is the Monge map between $\tilde{\mu}$ and $\tilde{\nu}$ for cost $c$. 
\end{enumerate}
\end{restatable}

\begin{proof}[Proof sketch]
For point~\ref{prop:rebalancing-monge-problem-1}: the optimality conditions (KKT) of the unbalanced problem~\eqref{eq:bg-unbalanced-ot-noeps} imply that $\pi_{UW}$ has marginals $\tilde\mu = \bar\phi(-f^\star) \cdot \mu$ and $\tilde\nu = \bar\phi(-g^\star) \cdot \nu$, where $(f^\star, g^\star)$ are optimal dual potentials.
The equal-mass property of the re-weighted marginals follows from Fubini's theorem applied to the joint measure $\pi_{UW}$.
One then verifies that $\pi_{UW}$ satisfies the complementary slackness conditions of the \emph{balanced} dual between $\tilde\mu$ and $\tilde\nu$, and is therefore optimal for the balanced problem.
For point~\ref{prop:rebalancing-monge-problem-2}: since $\tilde\mu \ll \mu \ll \mathcal{L}_d$ and $c$ is strictly convex, classical results~\citep{santambrogio2015optimal} guarantee that the balanced optimal coupling is deterministic and given by a Monge map. The map formula $T^\star = \Id - \nabla h^* \circ \nabla f^\star$ follows from the structure of optimal maps for translation-invariant strictly convex costs.
See Appendix~\ref{app:ub-proofs} for the full proof.
\end{proof}

The rebalancing result applies broadly beyond the quadratic cost.

\begin{remark}[Applicability to general strictly convex costs]
    All the cost functions $c(\*x,\*y) = \|\*x - \*y\|_2^p$ with $p>1$ can be dealt with via point \ref{prop:rebalancing-monge-problem-2} of Prop. \ref{prop:rebalancing-monge-problem}. For $p=2$, we recover an unbalanced counterpart of \citet{Brenier1987} Theorem stating that $\pi_{UW}$ is supported on the graph of $T = \nabla\varphi^\star$ where $\varphi^\star : \R^d \to \R$ is convex.
\end{remark}

\begin{remark}[Closed form of the KL reweighting]
\label{rem:explicit-reweighting}
Theorem~\ref{prop:rebalancing-monge-problem} gives the reweighting $\eta = \bar\phi(-f^\star)$ in terms of the derivative of the convex conjugate $\bar\phi = (\phi^\star)'$. In the KL case, $\phi(t) = t\log t - t + 1$, so $\phi'(t) = \log t$, $(\phi')^{-1}(s) = e^s$, and therefore
\[
\eta(\*x) = \exp(-f^\star(\*x)/\lambda_1),
\qquad
\xi(\*y) = \exp(-g^\star(\*y)/\lambda_2).
\]
In particular, KL-based reweighting is always strictly positive, so all mass is transported with varying intensity rather than being removed sharply.
\end{remark}

\begin{remark}[Dual potentials as transport prices]
\label{rem:dual-transport-price}
The reweighting $\eta(\*x) = \bar\phi(-f^\star(\*x)/\lambda)$ has an intuitive interpretation: the dual potential $f^\star(\*x)$ quantifies the marginal cost of transporting mass at $\*x$. Where $f^\star$ is large (transport is expensive), $\eta$ is small and mass is downweighted. Conversely, where $f^\star$ is small (transport is cheap), $\eta$ is close to $1$ and mass is preserved. This provides a spatially varying ``importance weight'' that the unbalanced procedure assigns automatically, explaining the outlier-removal behavior observed in Figure~\ref{fig:simulated_data}.
\end{remark}

Prop.~\ref{prop:rebalancing-monge-problem} highlights that the optimal re-weighting procedure relies on setting $\tilde{\mu}=p_1\sharp\pi_{UW}$ and $\tilde{\nu}=p_2\sharp\pi_{UW}$, where we directly control the deviation to the input measures $\mu$ and $\nu$ with $\tau_1$ and $\tau_2$. This enables us to define \textit{unbalanced Monge maps} formally. The reweighting interpretation is illustrated in Figure~\ref{fig:visual-uot-reweighting}, and its effects on class imbalance and an isolated target are shown in Figure~\ref{fig:visual-uot-shared-example}.

\begin{definition}[Unbalanced Monge maps]
\label{def:unbalanced-monge-map}
Provided that it exists, we define the \textit{unbalanced Monge map} between $\mu, \nu \in \+M^+(\Omega)$ as the Monge map $T^\star$ between the marginals $\tilde{\mu}$ and $\tilde{\nu}$ of $\pi_{UW}$ between $\mu$ and $\nu$. From point \ref{prop:rebalancing-monge-problem-2} of Prop.~\ref{prop:rebalancing-monge-problem}, it satisfies $\pi_{UW} = (\Id, T^\star)\sharp\tilde{\mu}$. 
\end{definition}

The deviation from the input measures is controlled by the penalty weights.

\begin{remark}[Quantitative control on mass variation]
\label{rem:mass-variation-bound}
The total reweighting cost is bounded by the unbalanced OT value. Indeed, since the transport cost $\int c\,\diff\pi_{UW} \geq 0$, the optimality of $\pi_{UW}$ in~\ref{eq:bg-unbalanced-ot-noeps} implies:
$$\lambda_1\,\D_\phi(\tilde\mu \mid \mu) + \lambda_2\,\D_\phi(\tilde\nu \mid \nu) \leq UW_c(\mu, \nu)\,.$$
This provides a budget: larger penalty weights $\lambda_i$ (i.e., $\tau_i$ closer to $1$) allow less deviation from the input measures, eventually forcing $\tilde\mu \approx \mu$ and $\tilde\nu \approx \nu$.
\end{remark}

A natural question is whether unbalanced Monge maps differ from their balanced counterparts when the measures happen to have equal mass.

\begin{remark}[Unbalanced vs.\ balanced Monge maps]
\label{rem:unbalanced-vs-balanced}
Even when $\mu$ and $\nu$ have the same mass, the unbalanced Monge map does not coincide with the classical Monge map as defined in~\eqref{eq:bg-monge}. Indeed, $\tilde{\mu}\ne\mu$ and $\tilde{\nu}\ne\nu$ unless we impose $\tau_1 = \tau_2=1$ to recover each marginal constraint.
\end{remark}


\subsection{Estimation of Unbalanced Monge Maps} 
\label{subsec:estimating_umm}

\begin{remark}[Modularity of the reweighting procedure]
\label{rem:modularity}
Theorem~\ref{prop:rebalancing-monge-problem} reduces unbalanced map estimation to two decoupled steps: (i) compute the reweighting functions $\eta, \xi$ from the UOT dual potentials, then (ii) learn a balanced map between $\tilde\mu = \eta\cdot\mu$ and $\tilde\nu = \xi\cdot\nu$. Step~(ii) is agnostic to the balanced estimator used---any method that learns Monge maps (ICNNs, Monge gap, flow matching, or future methods) can be ``upgraded'' to the unbalanced setting by prepending step~(i). This modularity is the main practical benefit of the rebalancing formulation.
\end{remark}

Learning an unbalanced Monge map between $\mu$, $\nu$ reduces to learning a balanced Monge map between $\tilde{\mu} = \eta\cdot\mu,\, \tilde{\nu}=\xi\cdot\nu$. Provided that we can sample from $\tilde{\mu}$ and $\tilde{\nu}$, this can be done with any Monge map estimator. In practice, we can produce approximate samples from the re-weighted measures using samples from the input measure $X_1 \dots X_n \sim\mu$ and $Y_1 \dots Y_n \sim\nu$ \citep{fatras2021learning}. First, \textbf{[i]} we compute $\hat{\pi}_{UW} \in \R_+^{n\times n}$ the solution of problem~\eqref{eq:bg-unbalanced-ot-noeps} between $\hat{\mu}_n = \frac{1}{n}\sum_{i=1}^n\delta_{\*x_i}$ and $\hat{\nu}_n = \frac{1}{n}\sum_{i=1}^n\delta_{\*y_i}$, then \textbf{[ii]} we sample $(\tilde{X}_1, \tilde{Y}_1), \dots, (\tilde{X}_n, \tilde{Y}_n) \sim \hat{\pi}_{UW}$. Indeed, if we set $\*a := \hat{\pi}_{UW}\*1_n$ and $\*b := \hat{\pi}_{UW}^\top\*1_n$, and define  $\tilde{\mu}_n := \sum_{i=1}^n a_i \delta_{\*x_i}=p_1\sharp\hat{\pi}_{UW}$ and $\tilde{\nu}_n := \sum_{i=1}^n b_i \delta_{\*y_i} = p_2\sharp\hat{\pi}_{UW}$, these are empirical approximation of $\tilde{\mu}$ and $\tilde{\nu}$, and $\tilde{X}_1 \dots\tilde{X}_n  \sim\tilde{\mu}$ and $\tilde{Y}_1 \dots\tilde{Y}_n \sim\tilde{\nu}$. Such couplings $\hat{\pi}_{UW}$ can be estimated efficiently using entropic regularization~\citep{cuturi2013sinkhorn,sejourne2022unbalanced} (Appendix~\ref{app:entropic-regularization}). Moreover, we can learn the re-weighting functions as we have access to estimates of their pointwise evaluation: $u(\*x_i) \approx n\cdot a_i = (\diff\tilde{\mu}_n / \diff\hat{\mu}_n)(\*x_i)$ and $v(\*y_i) \approx n\cdot b_i = (\diff\tilde{\nu}_n / \diff\hat{\nu}_n)(\*y_i)$. The complete procedure is summarized in Algorithm~\ref{alg:unbalanced-monge-maps}. We note that UOT introduces the hyperparameter $\tau$, which controls the level of unbalancedness as visualized in Figure \ref{fig:simulated_data}. The main limitation of our proposed framework revolves around the choice of $\tau$, which as discussed in \citet{séjourné2023unbalanced} is not always evident and thereby facilitates a grid search (Appendix~\ref{app:ub-limitations}).

For fitting the reweighting functions, we use the generalized scalar Kullback--Leibler divergence
\begin{equation}\label{eq:reweighting-kl}
D_{\mathrm{KL}}(w\|q)=w\log\frac{w}{q}-w+q,
\qquad w\geq 0,\quad q>0,
\end{equation}
with $0\log(0/q)=0$. The first argument is the weight supplied by the discrete coupling, and the second is its neural prediction. Thus, the source and target fitting terms are $D_{\mathrm{KL}}(n a_i\|\eta_\theta(X_i))$ and $D_{\mathrm{KL}}(n b_i\|\xi_\theta(Y_i))$. Positive output parameterizations, such as softplus, ensure that these losses are finite.

\begin{algorithm}[tbp]
\begin{algorithmic}[1]
\caption[Learning unbalanced Monge maps]{Learning unbalanced Monge maps. \label{alg:unbalanced-monge-maps}}
\STATE \textbf{Require parameters:} Batch size $n$; entropic regularization $\varepsilon$; unbalancedness parameter $\tau = (\tau_1, \tau_2)$; balanced Monge map loss $\mathcal{L}_W$.
\STATE \textbf{Require network:} Transport map $T_\theta : \R^d \to \R^d$; re-weighting functions $\eta_\theta: \R^d\to (0,\infty)$, $\xi_\theta:\R^d \to (0,\infty)$.
\FOR{$t = 1,\dots,T_\mathrm{iter}$}
    \STATE Sample $X_1,\dots,X_n\sim\mu$ and $Y_1,\dots,Y_n \sim \nu$.
    \STATE $\*P_{\varepsilon,\tau} \gets \mathrm{Sinkhorn}_{\varepsilon,\tau} \left(\{X_i\}_{i=1}^n, \{Y_i\}_{i=1}^n\right) \in \R_+^{n \times n}$ (\Cref{alg:unbalanced-sinkhorn}).
    \STATE $\*a \gets \*P_{\varepsilon,\tau}\mathrm{1}_n$ and $\*b \gets \*P_{\varepsilon,\tau}^\top\mathrm{1}_n$.
    \STATE Sample $(i_1, j_1), \dots, (i_n, j_n) \sim \*P_{\varepsilon,\tau}$.
    \STATE $\begin{aligned}[t]
    \mathcal{L}(\theta)\gets{}&\mathcal{L}_W(\theta;\,\{X_{i_k}\}_{k=1}^n,\,\{Y_{j_k}\}_{k=1}^n)\\
    &+\sum_{k=1}^n\bigl[D_{\mathrm{KL}}(n\*a_k\|\eta_\theta(X_k))
    +D_{\mathrm{KL}}(n\*b_k\|\xi_\theta(Y_k))\bigr].
    \end{aligned}$
    \STATE $\theta \gets \textrm{Update}(\theta, \tfrac{1}{n}\nabla\mathcal{L}(\theta))$.
\ENDFOR
\end{algorithmic}
\end{algorithm}

\subsubsection{Merits of unbalancedness.} In addition to removing outliers and addressing class imbalances across the entire dataset, as mentioned in the chapter opening, the batch-wise training approach employed by many neural Monge map estimators makes unbalancedness a particularly favorable characteristic. Specifically, the distribution within a batch is likely not reflective of the complete source and target distributions, leading to a class imbalance at the batch level. Similarly, a data point considered normal in the overall distribution may be treated as an outlier within a batch. Consequently, the use of unbalanced Monge maps serves to mitigate the risk of suboptimal pairings within individual batches, which can help to stabilize training and speed up convergence~\citep{fatras2021unbalanced,choi2023generative}. Next, we introduce the three estimators that we employ to compute unbalanced Monge maps.

\subsubsection{OT-ICNN}
The first balanced Monge map estimator we consider builds on Brenier's theorem (\Cref{thm:bg-brenier}). When $c(\*x,\*y) = \|\*x - \*y \|_2^2$, the optimal map takes the form $T^\star = \nabla \varphi^\star$, where $\varphi^\star : \Omega \to \R$ is convex. The potential $\varphi^\star$ solves the semi-dual formulation of the Kantorovich problem~\eqref{eq:bg-kantorovich-dual}:
\begin{equation}
\label{eq:semi-dual-kantorovich}
    \varphi^\star \in \arginf_{\varphi\text{ convex}} \int_\Omega \varphi(\*x) \diff\mu(\*x) + \int_\Omega \varphi^*(\*y) \diff\nu(\*y),
\end{equation}
where $\varphi^*(\*y) = \sup_{\*z\in\Omega}\{\langle \*y, \*z \rangle - \varphi(\*z)\}$ denotes the convex conjugate (Fenchel dual) of $\varphi$. \citet{makkuva2020optimal} propose to solve this problem using Input Convex Neural Networks (ICNNs)~\citep{amos2017input}, which are neural networks architecturally constrained to represent convex functions $\*x \mapsto \varphi_\theta(\*x)$. Computing $\varphi_\theta^*$ exactly is intractable since it requires a global optimization for each $\*y$. Instead, one can leverage the Fenchel--Young identity: for convex $\varphi$ and its conjugate $\varphi^*$, the supremum $\varphi^*(\*y) = \sup_{\*z}\{\langle \*y, \*z \rangle - \varphi(\*z)\}$ is attained at $\*z^\star = \nabla \varphi^*(\*y)$. Substituting into the semi-dual~\eqref{eq:semi-dual-kantorovich}:
\begin{equation}
\label{eq:semi-dual-expanded}
    \inf_{\varphi\text{ convex}} \int_\Omega \varphi(\*x)\,\diff\mu(\*x) + \int_\Omega \sup_{\*z \in \Omega}\left\{\langle \*y, \*z \rangle - \varphi(\*z)\right\}\diff\nu(\*y)\,.
\end{equation}
Approximating the inner supremum with a second ICNN $\eta_\theta \approx \varphi_\theta^*$ (so that $\nabla\eta_\theta \approx \nabla\varphi_\theta^* = (\nabla\varphi_\theta)^{-1}$) yields a min-max problem. Using the identity $\varphi(\*x) = \langle \*x, \nabla\varphi(\*x)\rangle - \varphi^*(\nabla\varphi(\*x))$ to rewrite the first integral, one arrives at the OT-ICNN loss.

\begin{definition}[OT-ICNN objective]
\label{def:ot-icnn}
The \emph{OT-ICNN loss} is defined as
\begin{equation}\label{eq:neural_ot}
    \supinf_{\eta_\theta \, \text{ICNN} \ \varphi_\theta \, \text{ICNN}} \mathcal{L}_\textrm{OT-ICNN}(\theta) := \int_{\Omega \times \Omega} \left(\eta_\theta(\nabla \varphi_\theta(\*x)) - \langle \*x, \nabla \varphi_\theta(\*x) \rangle -  \eta_\theta(\*y) \right) \diff\mu(\*x)\diff\nu(\*y),
\end{equation}
where the Monge map estimate is recovered as $T_\theta=\nabla \varphi_\theta$.
\end{definition}
This approach is grounded in Brenier's theorem but inherits two limitations: it is restricted to the squared Euclidean cost, and the min-max optimization over two ICNNs can be difficult to stabilize in practice~\citep{korotin2021wasserstein,amos2023amortizing}. We use OT-ICNN as a baseline and extend it to the unbalanced setting (UOT-ICNN) in Section~\ref{subsec:trajectory}.

\subsubsection{Monge Gap}
ICNN-based methods leverage \citet{Brenier1987}'s Theorem (\Cref{thm:bg-brenier}), which requires $c(\*x, \*y) = \|\*x - \*y\|_2^2$. The Monge gap, introduced in Chapter~\ref{chap:monge-gap}, removes this restriction by defining a regularizer $\smash{\mathcal{M}_\mu^c}$ that quantifies the lack of Monge optimality of a map $T : \R^d \to \R^d$ for any differentiable cost. Specifically,
\begin{equation}
    \mathcal{M}_\mu^c(T) = \int_\Omega c(\*x, \*y) \diff \mu(\*x) - W_c(\mu,T\sharp\mu).
\end{equation}
From the definition, $\mathcal{M}_\mu^c(T) \geq 0$ with equality i.f.f.\ $T$ is a Monge map between $\mu$ and $T\sharp\mu$ for the cost $c$. Then, the Monge gap can be used with any divergence $\Delta$ to define the loss
\begin{equation}
    \mathcal{L}_\textrm{OT-MG}(\theta) := \Delta(T_\theta\sharp\mu,\nu) +  \mathcal{M}_\mu^c(T_\theta)
\end{equation}
which is 0 i.f.f.\ $T_\theta$ is a Monge map between $\mu$ and $\nu$ for cost $c$. We refer to the estimation procedure minimizing this loss as OT-MG and use it to learn unbalanced Monge maps (UOT-MG) in Section~\ref{subsec:perturbation}.

\subsubsection{Flow Matching}
\label{subsec:rebalancing-fm}
Continuous Normalizing Flows (CNFs)~\citep{chen2018neural} construct a probability path between $\mu$ and $\nu$ using the flow $(\phi_t)_{t\in[0,1]}$ induced by a neural velocity field $(v_{t,\theta})_{t\in[0,1]}$, as introduced in \Cref{subsec:bg-fm}, defined by the ODE
\begin{equation}
\label{eq:neural-ode}
\frac{\diff}{\diff t} \phi_t(z) = v_{t,\theta}(\phi_t(z)), \quad \phi_0(z) = z,
\end{equation}
which pushes a prior $\rho_0$ forward in time: $p_t = \phi_t \sharp \rho_0$.
Flow Matching (FM)~\citep{lipman2023flow,liu2022flow,albergo2023building} trains such flows without simulation by constructing linear interpolations between paired samples and minimizing a regression objective.

The flow matching loss (cf.~\eqref{eq:bg-fm-loss}) regresses the neural velocity field onto targets derived from these interpolations.
\begin{definition}[Flow matching objective]
\label{def:ot-fm}
Given a coupling $\pi \in \mathcal{M}^+(\mathcal{X} \times \mathcal{Y})$, the \emph{flow matching loss} is defined as
\begin{equation}
\label{eq:fm-loss}
    \mathcal{L}_{\mathrm{FM}}(\theta) = \mathbb{E}_{t \sim \mathcal{U}([0,1]),\, (X_0, X_1) \sim \pi}\bigl[\|v_{t,\theta}([X_0, X_1]_t) - (X_1 - X_0)\|_2^2\bigr],
\end{equation}
where $[X_0, X_1]_t = (1-t)X_0 + tX_1$ is the linear interpolant between the paired samples.
\end{definition}

In its standard form, FM uses the independent coupling $\pi = \mu \otimes \nu$: source and target samples are paired uniformly at random. When this loss reaches zero, \citet[Theorem 1]{lipman2023flow} show that the induced flow $\phi_1$ satisfies $\phi_1\sharp\mu = \nu$ (\Cref{thm:bg-fm-marginal}), but $\phi_1$ is not a Monge map. OT-FM~\citep{pooladian2023multisample, tong2023improving} (see \Cref{subsec:bg-ot-fm}) replaces the independent coupling with a (mini-batch) OT coupling $\pi_{W}$ in the FM loss, yielding straighter trajectories; \citet[Theorem 4.2]{pooladian2023multisample} show that the resulting map approximates a Monge map asymptotically.

Thanks to Theorem~\ref{prop:rebalancing-monge-problem}, we extend OT-FM to the unbalanced setting (UOT-FM) by replacing the coupling in Definition~\ref{def:ot-fm} with the unbalanced coupling $\pi_{UW}$. Both the unbalanced rescaling and the coupling computation are performed in a single step by leveraging $\pi_{UW}$, which is approximated batch-wise. The full algorithm is described in Appendix~\ref{app:algorithms}.

Thanks to Theorem~\ref{prop:rebalancing-monge-problem}, UOT-FM reduces to balanced OT-FM on the reweighted measures. Since \citet[Theorem 4.2]{pooladian2023multisample} show that balanced OT-FM converges to the Monge map as the batch size $n \to \infty$, this suggests that UOT-FM should converge to the unbalanced Monge map $T^\star$ in the large-batch limit.

\begin{figure}[tbp]
\centering
\visualcaptionstyle
\includegraphics[width=\linewidth]{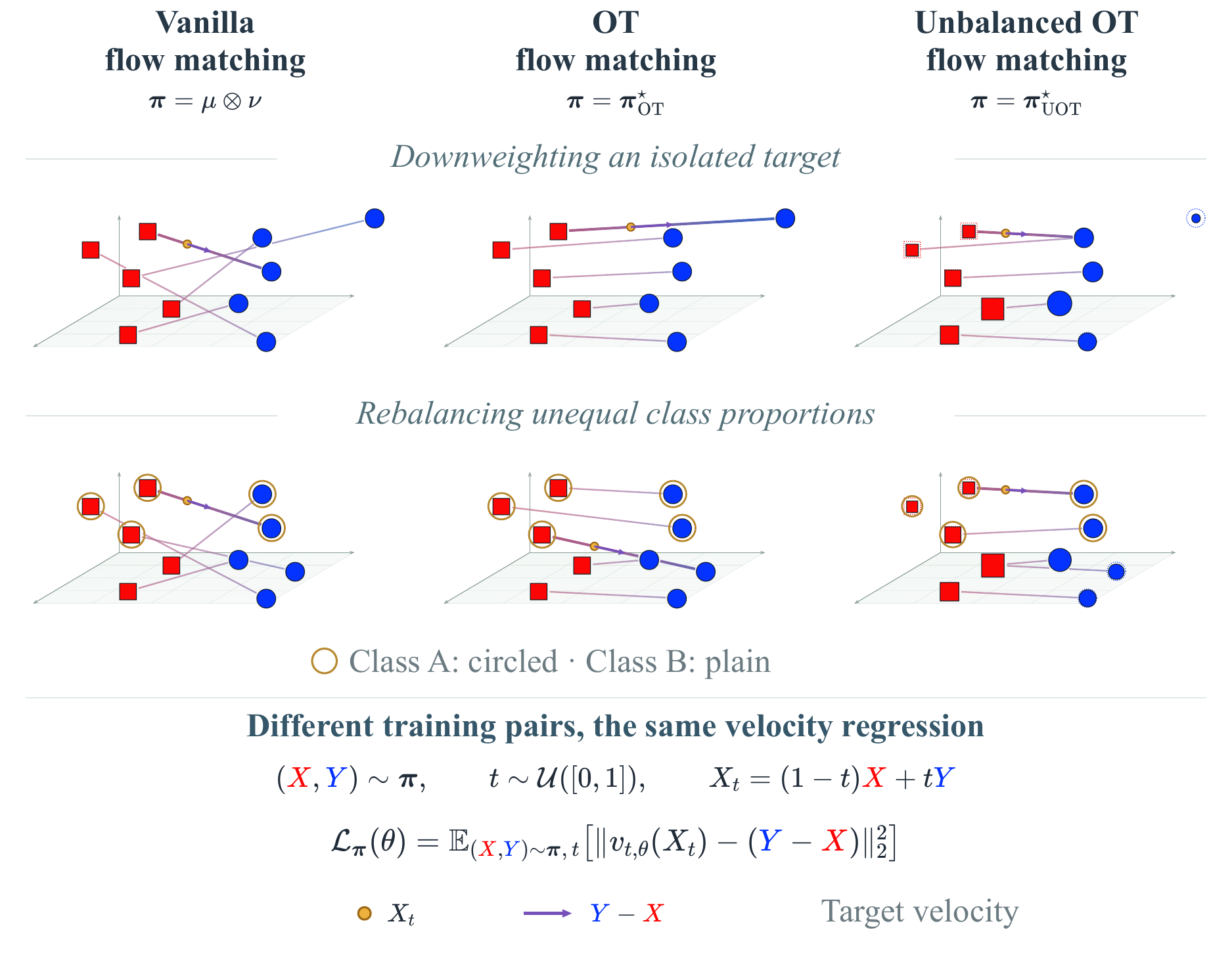}
\caption[FM, OT-FM and UOT-FM under outliers and class imbalance]{\textbf{Different pairing laws, the same velocity-regression objective.} Columns compare independent-pair flow matching (FM), OT-FM and UOT-FM on the same two five-point examples. Straight segments show batches of five training pairs from $\boldsymbol\pi$. The gold point and purple arrow mark $X_t=(1-t)X+tY$ and its target velocity $Y-X$, with a common arrow scale. The shared loss averages the velocity-regression error over pairs and uniformly sampled times. \textbf{Top: isolated target.} Independent FM ignores geometry; OT-FM favors low-cost pairs but retains the outlier's probability of $20\%$. UOT-FM reduces it to $3.9\%$. The outlier is absent from the displayed UOT-FM batch, although its probability remains positive. \textbf{Bottom: class imbalance.} The isolated target is moved into the lower group. Source class proportions are $60\%/40\%$, versus $40\%/60\%$ in the target. Independent pairing ignores the A/B labels and gives probability $52\%$ to unlike-class pairs; balanced and unbalanced entropic OT reduce this probability to $20.0\%$ and $4.8\%$ in this example. Gold outer rings identify class A; unringed markers identify class B. The displayed UOT-FM batch repeats one source and contains no unlike-class pair. Red squares and blue circles denote source and target observations. Areas encode normalized marginal probabilities; hollow outlines show the original equal weights. OT and UOT use the quadratic cost $\frac12\|\mathbf x-\mathbf y\|_2^2$ and $\varepsilon=0.6$; UOT uses two KL penalties of weight $2.8$.}
\label{fig:visual-uot-shared-example}
\end{figure}

Figure~\ref{fig:visual-uot-shared-example} illustrates UOT-FM in two settings: an isolated target and unequal class proportions. Each coupling defines a law of training pairs, from which the same interpolant and velocity-regression loss are constructed. The first column shows independent pairing, which ignores both geometry and class labels.

%% file: papers/unbalanced_monge_iclr/sections/practical_considerations.tex
\subsubsection{Practical considerations.}
\label{sec:unbalanced-practical}
The unbalancedness parameter $\tau = (\tau_1, \tau_2)$ is the main additional hyperparameter of the framework.
To make its choice independent of data scale, we normalize the cost matrix by its mean in all experiments.
A second consideration is that UOT implicitly downweights outliers: as $\tau$ decreases, data pairs with high transport cost receive less mass.
While this is generally desirable~\citep{choi2023generative}, practitioners should be aware that aggressive reweighting (very low $\tau$) may discard relevant data points.
In practice, a small grid search over $\tau$ is sufficient~\citep{séjourné2023unbalanced}, and we find that $\tau \in [0.9, 0.99]$ works well across all our experiments.

\begin{remark}[Support preservation vs.\ support shrinkage]
\label{rem:support-preservation}
For KL penalties, the reweighting function $\eta = \bar\phi(-f^\star/\lambda)$ is strictly positive everywhere, since $\bar\phi = \exp$. Therefore $\supp(\tilde\mu) = \supp(\mu)$: all mass is transported, albeit with varying intensity. In practice with entropic solvers, KL-based reweighting can still assign very small (but nonzero) weights to outlier regions, achieving an effective ``soft'' truncation of the support.
\end{remark}

%% file: papers/unbalanced_monge_iclr/sections/related_work.tex
\section{Positioning within the literature}\label{sec:related_work}

The broader landscape of unbalanced OT methods and neural Monge-map estimation is surveyed in the introduction.
Here we highlight the key differences between our approach and the most directly related methods.

Most neural OT methods operate in the balanced setting~\citep{makkuva2020optimal,korotin2021do,tong2023improving}, including the Monge gap (Chapter~\ref{chap:monge-gap}).
Among the few that address unbalancedness, \citet{gazdieva2023partial} consider partial OT (a less general setting), \citet{yang2019scalable} propose a GAN-based approach for unbalanced plans (not maps), and \citet{lubeck2022neural} incorporate unbalancedness into ICNN-based OT.
Our approach differs from \citet{lubeck2022neural} in three ways: (i)~it applies to \emph{any} neural Monge-map estimator, not just ICNNs; (ii)~it rescales based on the coupling between source and target directly, yielding provably optimal marginals (Prop.~\ref{prop:rebalancing-monge-problem}); and (iii)~it requires only one discrete OT solve per iteration instead of two.
Task-specific related work for each application domain is discussed in the appendix.

%% file: papers/unbalanced_monge_iclr/sections/experiments.tex
\section{Experiments}
We demonstrate the importance of learning unbalanced Monge maps on three different domain translation tasks leveraging three different (balanced) Monge map estimators, which showcases the flexibility of the proposed framework. To start with, we demonstrate the necessity of incorporating unbalancedness when performing trajectory inference on single-cell RNAseq data, which we use ICNN-OT for. Subsequently, we improve the predictive performance of modeling cellular responses to perturbations with an unbalanced Monge map building upon MG-OT. Both of these tasks can be formulated as an unpaired single-cell to single-cell translation task. Finally, we show in Section~\ref{subsec:image-translation} that OT-FM performs competitively on unpaired image-to-image translation tasks, while its unbalanced formulation (UOT-FM) further improves performance and helps to preserve characteristic input features. We utilize entropy-regularized UOT with $\varepsilon=0.01$ (Appendix~\ref{app:entropic-regularization}) and perform a small grid search over $\tau$. Note that while we train estimators to learn an unbalanced Monge map, i.e. Monge maps between the rescaled distribution $\Tilde{\mu}$ and $\Tilde{\nu}$, we evaluate them on balanced distributions $\mu$ and $\nu$.

\begin{figure}[t]
\centering
\begin{subfigure}{1\textwidth}
    \centering
    \includegraphics[width=0.6\linewidth]{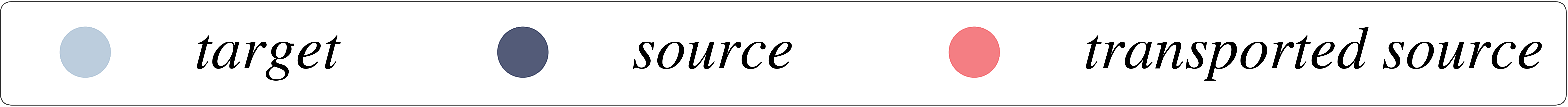}
\end{subfigure}
\begin{subfigure}{.24\textwidth}
  \centering
  \includegraphics[width=1\linewidth]{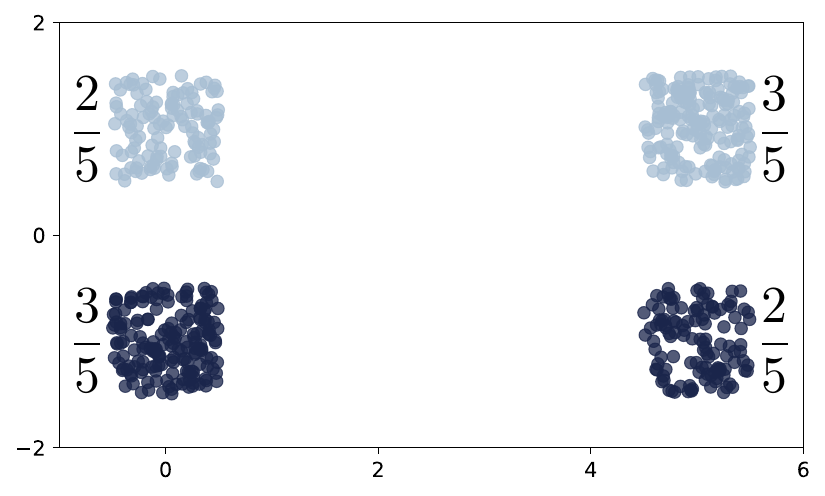}
  \caption[Unbalanced data]{"Unbalanced" data}
  \label{subfig:unbalanced_data}
\end{subfigure}
\begin{subfigure}{.24\textwidth}
  \centering
  \includegraphics[width=1.0\linewidth]{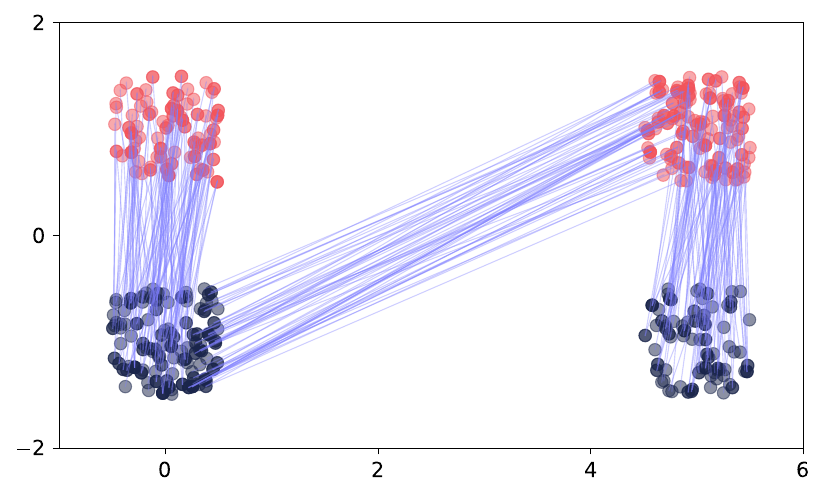}
  \caption[Discrete OT ($\tau=1.0$)]{Discrete OT ($\tau=1.0$)}
  \label{subfig:standard_ot}
\end{subfigure}
\begin{subfigure}{.24\textwidth}
  \centering
  \includegraphics[width=1.0\linewidth]{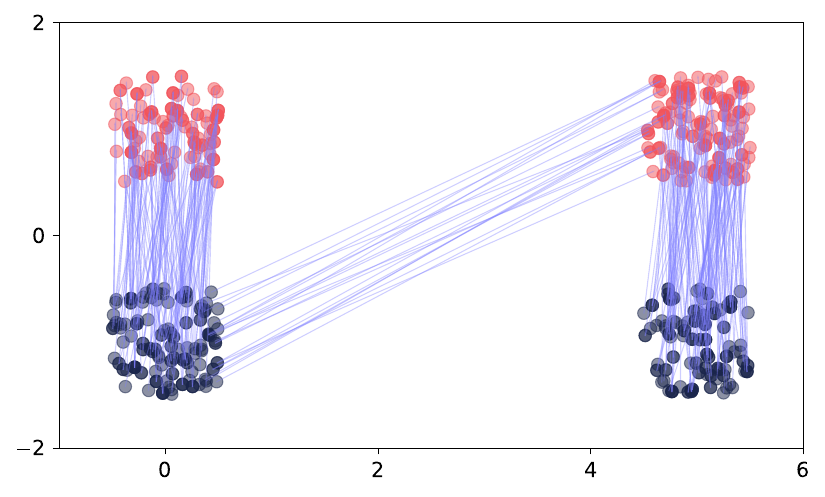}
  \caption[Disc.\ UOT ($\tau=0.99$)]{Disc. UOT ($\tau=0.99$)}
  \label{subfig:standard_ot_tau0.99}
\end{subfigure}
\begin{subfigure}{.24\textwidth}\label{subfig:standard_ot_tau}
  \centering
  \includegraphics[width=1.0\linewidth]{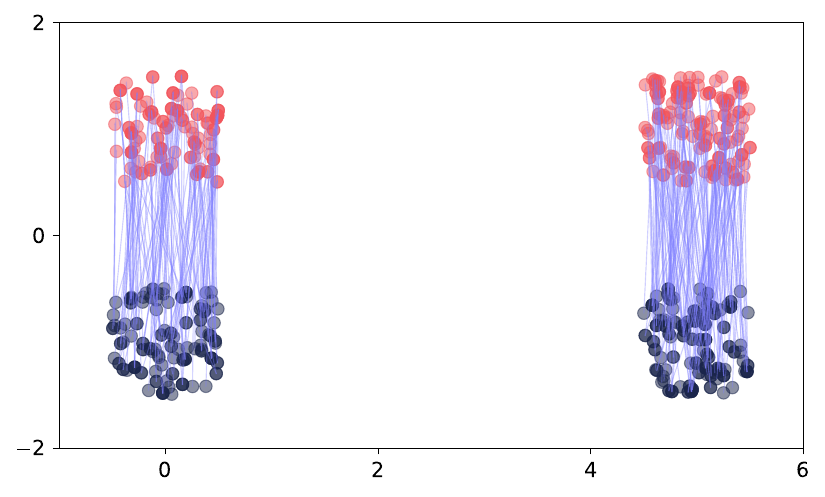}
  \caption[Disc.\ UOT ($\tau=0.9$)]{Disc. UOT ($\tau=0.9$)}
  \label{subfig:standard_ot_tau0.9}
\end{subfigure}
\begin{subfigure}{.24\textwidth}
  \centering
  \includegraphics[width=1.0\linewidth]{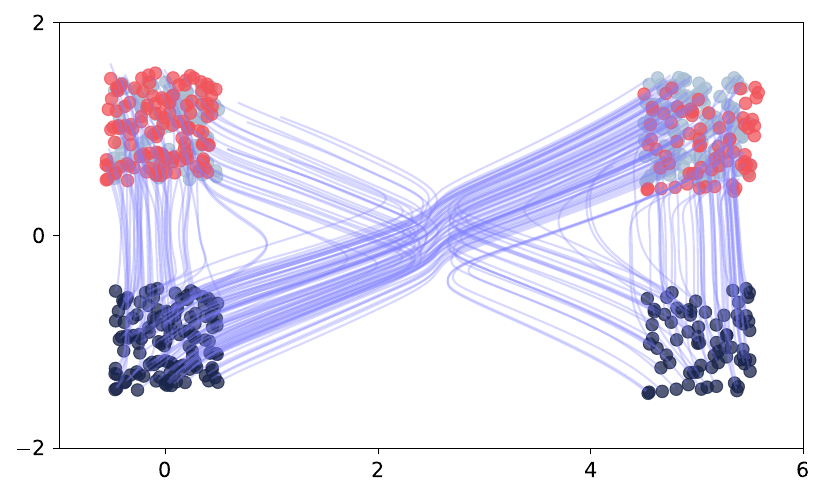}
  \caption[Flow Matching]{Flow Matching}
  \label{subfig:uniform_fm}
\end{subfigure}
\begin{subfigure}{.24\textwidth}
  \centering
  \includegraphics[width=1.0\linewidth]{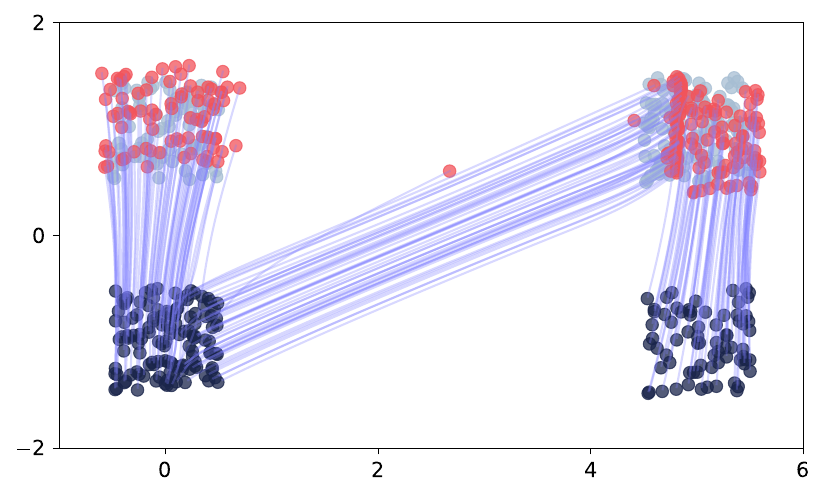}
  \caption[OT-FM ($\tau=1.0$)]{OT-FM ($\tau=1.0$)}
  \label{subfig:uniform_ot-fm}
\end{subfigure}
\begin{subfigure}{.24\textwidth}
  \centering
  \includegraphics[width=1.0\linewidth]{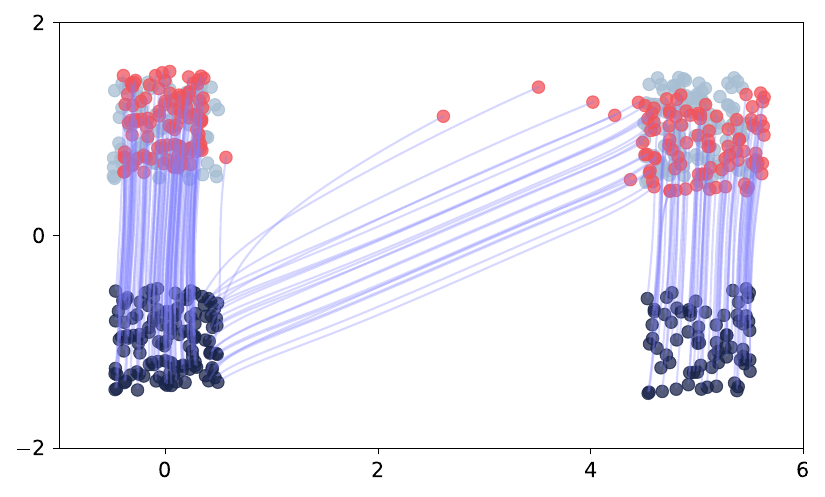}
  \caption[UOT-FM ($\tau=0.99$)]{UOT-FM ($\tau=0.99$)}
  \label{subfig:uniform_uot-fm_099}
\end{subfigure}
\begin{subfigure}{.24\textwidth}
  \centering
  \includegraphics[width=1.0\linewidth]{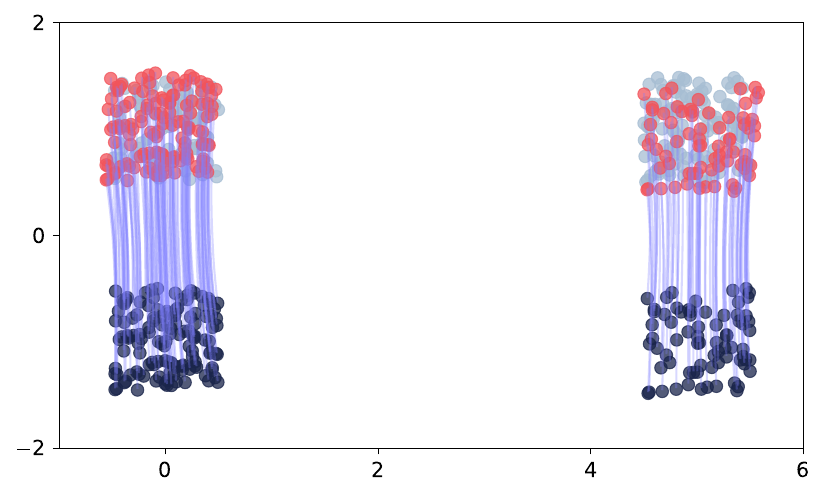}
  \caption[UOT-FM ($\tau=0.9$)]{UOT-FM ($\tau=0.9$)}
  \label{subfig:uniform_uot-fm_09}
\end{subfigure}
\caption[Transport maps on simulated data from mixtures of uniform distributions]{\textbf{Population imbalance changes both couplings and learned maps.} Source and target each mix two uniform square distributions, with proportions $3/5$ and $2/5$ reversed between the left and right clusters. The top row shows the data, a balanced discrete OT coupling, and unbalanced couplings at $\tau=0.99$ and $0.9$; segments indicate paired points. The bottom row shows the maps learned using independent-pair flow matching, balanced OT-FM, and the two corresponding UOT-FM settings. Balanced OT must move excess mass between distant clusters. Decreasing $\tau$ allows the marginals to be reweighted, reducing this cross-cluster transport. The comparison distinguishes the discrete training pairs from the neural maps fitted to them.}
\label{fig:simulated_data}
\end{figure}

\paragraph{Illustration on synthetic data.} Figure~\ref{fig:simulated_data} applies the preceding flow-matching construction to mixtures with unequal class proportions. The upper row shows the discrete couplings used for training; the lower row shows the resulting learned maps.

\subsection{Single-Cell Trajectory Inference}
\label{subsec:trajectory}

\begin{figure}[t]
\centering
    \centering
    \begin{subfigure}{0.35\textwidth}\label{subfig:ot-icnn}
      \centering
      \includegraphics[width=1\linewidth]{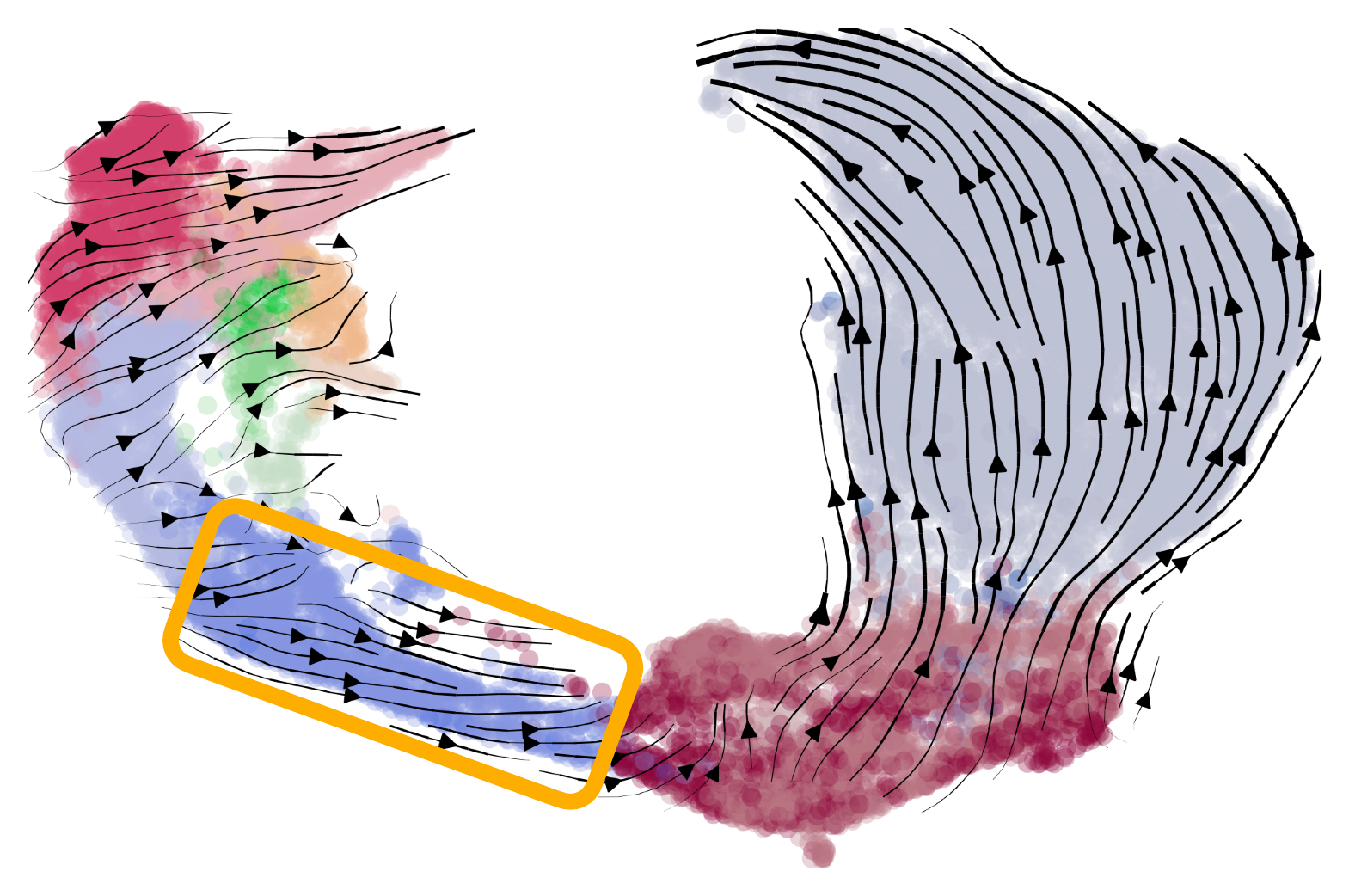}
      \caption[OT-ICNN]{OT-ICNN}
      \label{subfig:velstream_not}
    \end{subfigure}
    \begin{subfigure}{0.35\textwidth}\label{subfig:uot-icnn}
      \centering
      \includegraphics[width=1\linewidth]{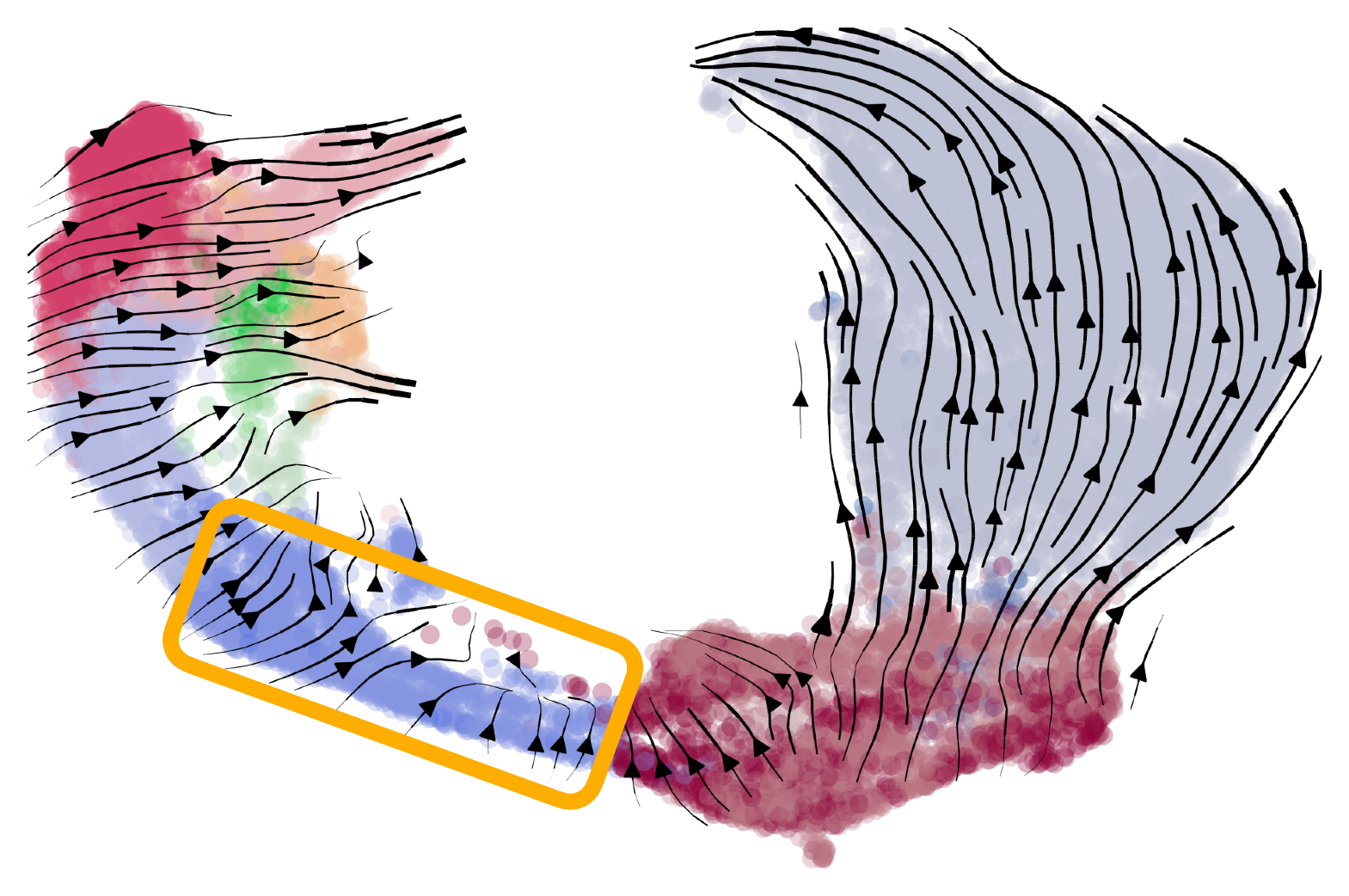}
      \caption[UOT-ICNN]{UOT-ICNN}
      \label{subfig:velstream_bnot}
    \end{subfigure}
    \caption[Velocity stream embeddings for OT-ICNN and UOT-ICNN]{\textbf{Balanced and unbalanced pancreas trajectory fields.} OT-ICNN (left) and UOT-ICNN (right) map single-cell RNA profiles from embryonic day 14.5 to day 15.5. The learned displacements are projected onto a UMAP embedding and summarized as streamlines; colored cell clusters provide the biological context. The orange box highlights Ngn3 endocrine progenitors. The balanced field points these cells toward the non-endocrine branch on the right, whereas unbalanced mass reweighting produces directions more consistent with endocrine development. This addresses the change in cell-population proportions between time points. Streamlines visualize inferred expression-space displacements.}
    \label{fig:velstreams}
\end{figure}
OT has been successfully applied to model cell trajectories in the discrete setting \citep{schiebinger2019}.
The need for scalability motivates the use of neural Monge maps. Hence, we leverage OT-ICNN to model the evolution of cells on a single-cell RNA-seq dataset comprising measurements of the developing mouse pancreas at embryonic days 14.5 and 15.5  (Appendix~\ref{app:pancreas_data}). To evaluate how accurately OT-ICNN recovers biological ground truth,  we rely on the established single-cell trajectory inference tool CellRank~\citep{lange2022cellrank}.

The developing pancreas can be divided into two major cell lineages, the endocrine branch (EB), and the non-endocrine branch (NEB) (Appendix~\ref{app:cell_type_transitions}). 
It is known that once a cell has committed to either of these lineages, it won't develop into a cell belonging to the other lineage \citep{bastidas2019comprehensive}. The Ngn3 EP cluster is a population of early development in the EB, and hence cells belonging to this population are similar in their gene expression profile to cells in the NEB branch. Thus, when measuring the performance of OT-ICNN, we consider this cell population isolatedly. We evaluate OT-ICNN and UOT-ICNN by considering the predicted evolution of a cell.

\begin{table}[t]
\centering
	\begin{tabular}{cccc}
            \toprule
            & \multicolumn{3}{c}{Correct transitions}                   \\
            \cmidrule(lr){2-4}
            Model  & EB & \textbf{Ngn3 EP} & NEB\\
		\toprule
		  OT-ICNN & 54\% &7\%  & 67\%\\[0.3em]
		UOT-ICNN & {\textbf{57\%}} & \textbf{69\%} & {\textbf{85\%}}\\
		\bottomrule
    \end{tabular}
        \caption[Cell type transition accuracy for OT-ICNN vs.\ UOT-ICNN]{Evaluation of unbalancedness in OT-ICNN based on correct cell type transitions.}
        
	\label{table:transition_probs}
\end{table}
We report the mean percentage of correct cell transitions for each lineage in Table~\ref{table:transition_probs}. While UOT-ICNN consistently outperforms its balanced counterpart, the effect of the unbalanced neural Monge map estimator is particularly significant in the Ngn3 EP population. This improvement is visually confirmed in Figure~\ref{fig:velstreams}.

To contextualize these results, we compare OT-ICNN and UOT-ICNN against established trajectory inference baselines: scVelo~\citep{bergen2019generalizing}, TrajectoryNet~\citep{tong2020trajectorynet}, and Waddington OT (WOT)~\citep{schiebinger2019}.
As shown in \Cref{apptable:transition_probs}, UOT-ICNN achieves the best performance on the EB and NEB lineage branches and ranks second on the Ngn3 EP cells.
Across all thirteen cell-type transitions (\Cref{apptable:transitionprobs}), UOT-ICNN improves or matches OT-ICNN in ten cases, confirming that accounting for mass changes between developmental time points leads to more biologically faithful trajectory predictions.

\begin{table}[t]
	\centering
	\begin{tabular}{lccc}
            \toprule
            & \multicolumn{3}{c}{Correct transitions}                   \\
            \cmidrule(lr){2-4}
            Model  & EB & Ngn3 EP & NEB\\
		\midrule
            TrajectoryNet  & $0.33$ & $0.01$  & $0.71$\\[0.3em]
		scVelo & $0.44$ & {\textbf{0.99}}  & $0.39$\\[0.3em]
		WOT & $0.45$ & $0.50$  & {\underline{0.72}}\\[0.3em]
		  OT-ICNN & {\underline{0.53}} & $0.07$  & $0.67$\\[0.3em]
		UOT-ICNN & {\textbf{0.57}} & \underline{0.69} & {\textbf{0.85}}\\
		\bottomrule
    \end{tabular}
        \caption[Trajectory inference methods compared by cell type transitions]{Comparison of trajectory inference methods by correct cell-type transitions.}
	\label{apptable:transition_probs}
\end{table}

\newcommand{\rot}[1]{\rotatebox{55}{\small #1}}
\begin{table}[t]
	\centering
	\begin{tabular*}{\textwidth}{@{\extracolsep{\fill}} l ccccccc @{}}
	\toprule
	& \rot{FA$\to$A} & \rot{A$\to$A} & \rot{FB$\to$B} & \rot{B$\to$B} & \rot{FD$\to$D} & \rot{D$\to$D} & \rot{FE$\to$E} \\
		\midrule
		TrajectoryNet    & .07  & .46 & .07  & .39 & .11  & \myul{SkyBlue}{\textbf{.75}} & .10 \\[3pt]
		scVelo & \myul{BlueViolet}{\textbf{.79}} & \myul{BlueViolet}{\textbf{.80}} & \myul{BlueViolet}{\textbf{.30}} & \myul{SkyBlue}{\textbf{.61}} & .03  & .52 & .04 \\[3pt]
		WOT    & \myul{SkyBlue}{\textbf{.37}}  & \myul{SeaGreen}{\textbf{.62}} & \myul{SkyBlue}{\textbf{.18}}  & .44 & \myul{SkyBlue}{\textbf{.19}}  & .74 & \myul{BlueViolet}{\textbf{.55}} \\[3pt]
		OT-ICNN & \myul{SeaGreen}{\textbf{.51}}  & .54 & .11  & \myul{SeaGreen}{\textbf{.70}} & \myul{SeaGreen}{\textbf{.39}}  & \myul{SeaGreen}{\textbf{.94}} & \myul{SeaGreen}{\textbf{.48}} \\[3pt]
		UOT-ICNN    & .25  & \myul{SkyBlue}{\textbf{.60}} & \myul{SeaGreen}{\textbf{.29}}  & \myul{BlueViolet}{\textbf{.75}} & \myul{BlueViolet}{\textbf{.78}}  & \myul{BlueViolet}{\textbf{.99}} & \myul{SkyBlue}{\textbf{.36}} \\
		\bottomrule
	\end{tabular*}

	\vspace{6pt}

	\begin{tabular*}{\textwidth}{@{\extracolsep{\fill}} l cccccc @{}}
	\toprule
	& \rot{E$\to$E} & \rot{NE$\to$ED} & \rot{NL$\to$ED} & \rot{DU$\to$DU} & \rot{T$\to$AC} & \rot{AC$\to$AC} \\
		\midrule
		TrajectoryNet    & .52 & .00  & .01 & \myul{SkyBlue}{\textbf{.32}} & \myul{SkyBlue}{\textbf{.79}} & \myul{SkyBlue}{\textbf{.99}} \\[3pt]
		scVelo & \myul{SkyBlue}{\textbf{.56}} & \myul{BlueViolet}{\textbf{.98}} & \myul{BlueViolet}{\textbf{1.0}} & .32 & .04 & .90 \\[3pt]
		WOT    & .49 & \myul{SkyBlue}{\textbf{.50}}  & \myul{SkyBlue}{\textbf{.50}} & \myul{BlueViolet}{\textbf{.82}} & .48 & .84 \\[3pt]
		OT-ICNN & \myul{BlueViolet}{\textbf{.62}} & .07  & .08 & .01 & \myul{BlueViolet}{\textbf{1.0}} & \myul{BlueViolet}{\textbf{1.0}} \\[3pt]
		UOT-ICNN    & \myul{SeaGreen}{\textbf{.55}} & \myul{SeaGreen}{\textbf{.65}}  & \myul{SeaGreen}{\textbf{.73}} & \myul{SeaGreen}{\textbf{.59}} & \myul{BlueViolet}{\textbf{1.0}} & \myul{BlueViolet}{\textbf{1.0}} \\
		\bottomrule
	\end{tabular*}
	\caption[Detailed cell type transition probabilities across methods]{Full cell-type transition probabilities. Best in \myul{BlueViolet}{purple}, second in \myul{SeaGreen}{green}, third in \myul{SkyBlue}{blue}.}
	\label{apptable:transitionprobs}
\end{table}

\begin{figure}[t]
\centering
    \centering
    \includegraphics[width=0.92\linewidth]{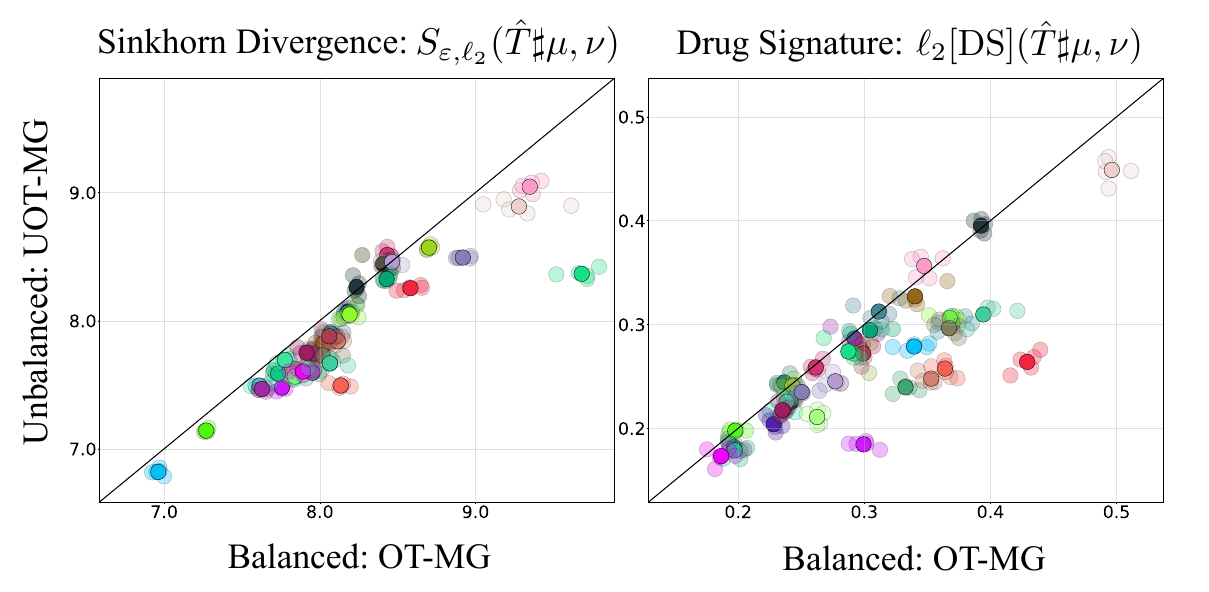}
    
    \caption[Perturbation response prediction with OT-MG vs.\ UOT-MG on 4i data]{\textbf{Balanced versus unbalanced prediction of drug responses.} Monge-gap-based maps predict the responses of 4i-profiled cells to 35 treatments. Each point compares balanced OT-MG (horizontal axis) with unbalanced UOT-MG (vertical axis). The left panel uses Sinkhorn divergence between mapped held-out control cells and observed treated cells; the right uses the $\ell_2$ drug-signature error. Lower is better for both metrics, so points below the diagonal favor UOT-MG. Colors identify treatments; five repeated runs and their highlighted mean are shown for each treatment. The panels assess distributional agreement and the average drug response.}
    \label{fig:perturbation}
\end{figure}

\subsection{Modeling Perturbation Responses}
\label{subsec:perturbation}

In-silico prediction of cellular responses to drug perturbations is a promising approach to accelerate the development of drugs. Neural Monge maps have shown promising results in predicting the reaction of cells to different drugs~\citep{bunne2021learning}. Since OT-MG outperforms OT-ICNN in this task (Chapter~\ref{chap:monge-gap}), we continue this line of research by applying unbalanced OT-MG (UOT-MG) to predict cellular responses to 35 drugs from data profiled with 4i technology~\citep{gut2018multiplexed}. We leverage distribution-level metrics to measure the performance of a map $\smash{\hat{T}}$ modeling the effect of a drug. More precisely, given a metric $\Delta$, we keep for each drug a batch of unseen control cells $\mu_\textrm{test}$ and unseen treated cells $\nu_\textrm{test}$ and compute $\smash{\Delta(\hat{T}\sharp\mu_\textrm{test}, \nu_\textrm{test})}$.

We measure the predictive performances using the Sinkhorn divergence~\citep{feydy2018interpolating} and the L2 drug signature~\citep[Sec. 5.1]{bunne2021learning}. Figure~\ref{fig:perturbation} shows that adding unbalancedness through UOT-MG improves the performances for almost all 35 drugs, w.r.t.\ both metrics. Each scatter plot displays points $z_i = (x_i, y_i)$ where $y_i$ is the performance obtained with UOT-MG and $x_i$ that of OT-MG, on a given treatment and for a given metric. A point below the diagonal $y=x$ refers to an experiment in which using an unbalanced Monge map improves performance. We assign a color to each treatment and plot five runs, along with their mean (the brighter point). For a given color, higher variability of points along the $x$ axis means that UOT-MG is more stable than OT-MG, and vice versa.

We also benchmark UOT-ICNN against the alternative unbalancedness approaches of \citet{lubeck2022neural} and \citet{yang2019scalable} on the sciPlex perturbation dataset~\citep{srivatsan2020massively}.
As shown in \Cref{tab:sink_div_sciplex}, UOT-ICNN achieves the lowest Sinkhorn divergence across all values of $\tau$.
Notably, \citet{lubeck2022neural} performs comparably at $\tau = 0.95$ but diverges sharply for more aggressive reweighting, validating our single-coupling approach as both simpler and more robust.

\begin{table}[t]
\begin{center}
\begin{adjustbox}{max width=\linewidth}
\begin{tabular}{lcccccc}
\toprule
&  \multicolumn{6}{c}{\it Sinkhorn Divergence}\\
\cmidrule(r){2-7}
\bf Method  & $\tau=0.95$  & $\tau=0.9$  & $\tau=0.85$  & $\tau=0.8$  & $\tau=0.75$  & $\tau=0.7$
\\ \midrule
UOT-ICNN             & \textbf{25.95} & \textbf{28.05} & \textbf{29.60}& \textbf{30.68}& \textbf{31.42}& \textbf{32.15}\\
\citet{lubeck2022neural}        & \underline{26.39} & 1286.48 & 1841.31 & 3758.46 & 12913.06 & 27031.94\\
\citet{yang2019scalable}           &37.40 &\underline{37.79} &\underline{37.84} &\underline{38.03} &\underline{38.09} &\underline{37.83}\\
\bottomrule
\end{tabular}
\end{adjustbox}
\end{center}
\caption[Sinkhorn divergence on sciPlex data across models]{Mean Sinkhorn divergence on sciPlex perturbation data. \textbf{Best} and \underline{second best} highlighted.}
\label{tab:sink_div_sciplex}
\end{table}

\begin{figure}[p]
\centering
\includegraphics[width=.94\linewidth]{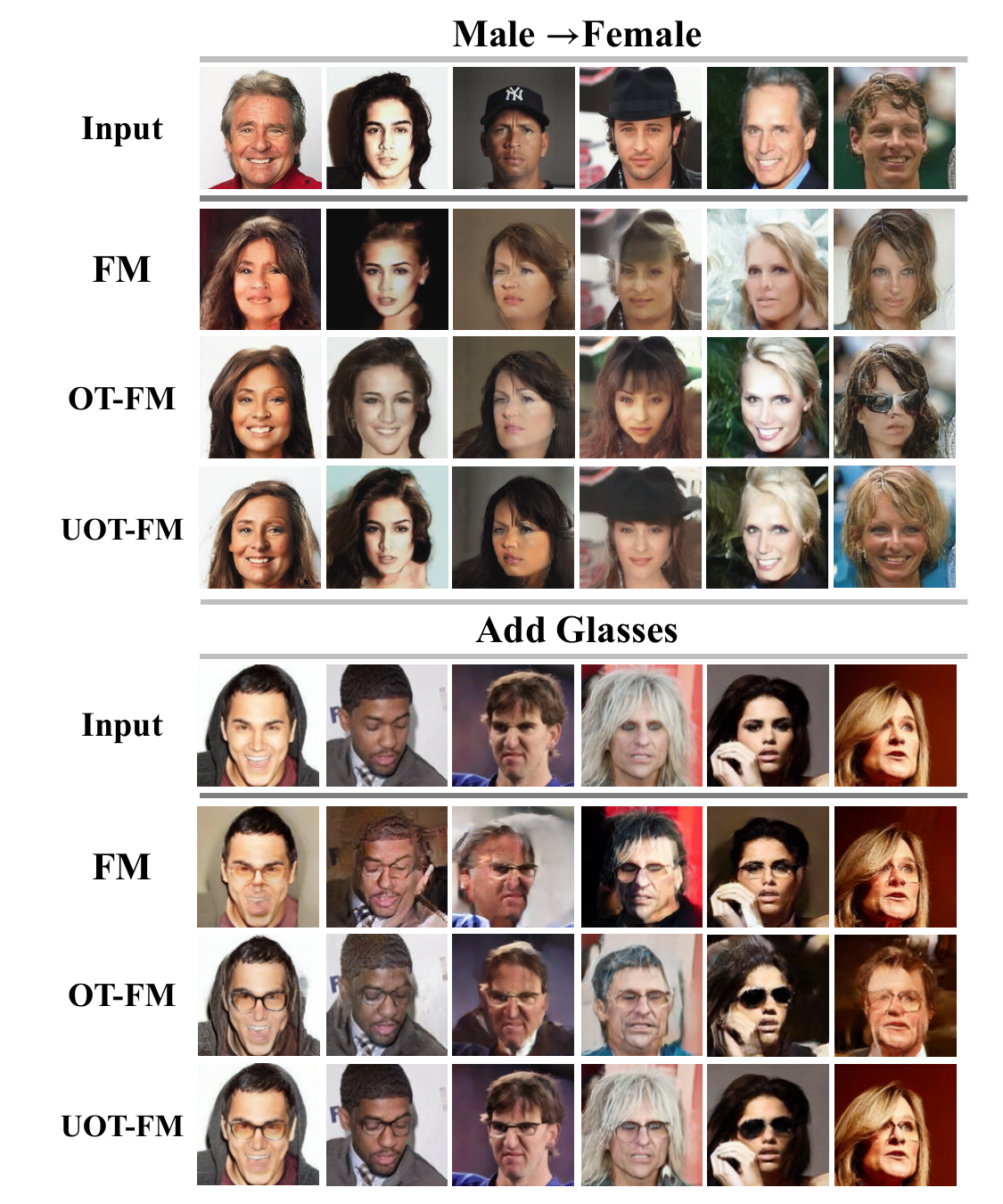}
\caption[CelebA 256x256 translated samples with FM, OT-FM, and UOT-FM]{\textbf{Unpaired face translation on CelebA.} The two panels show male-to-female, female-to-male, adding-glasses, and removing-glasses tasks at $256\times256$ resolution. The first panel shows male-to-female and adding-glasses tasks. Within each block, columns track the same held-out input image: the first row is the input, followed by outputs from independent-pair flow matching (FM), balanced OT-FM, and unbalanced UOT-FM. Models operate in the latent space of a pretrained image autoencoder. Reading down a column shows both the requested attribute change and preservation or loss of other visible attributes. These examples complement FID and attribute-wise evaluations.}
\label{fig:celeba-samples}
\end{figure}

\begin{figure}[p]
\ContinuedFloat
\centering
\includegraphics[width=.94\linewidth]{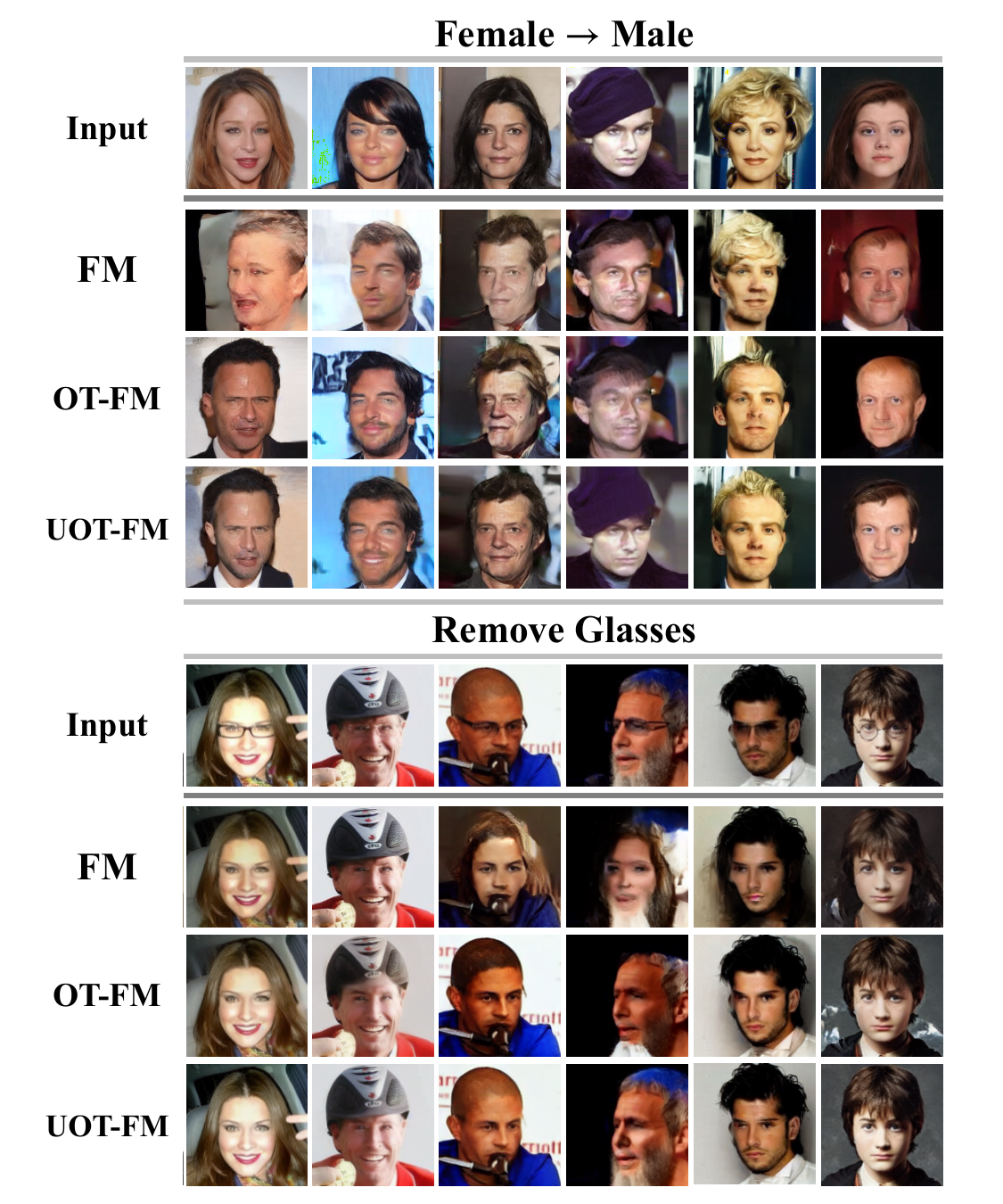}
\caption[]{\textbf{Unpaired face translation on CelebA (continued).} The second panel shows female-to-male and removing-glasses tasks. Each column follows the same held-out input through FM, OT-FM and UOT-FM, with the same row order and $256\times256$ image resolution as in the first panel.}
\label{fig:celeba-samples-continued}
\end{figure}

\subsection{Unpaired Image Translation}
\label{subsec:image-translation}

\subsubsection{Metrics} To evaluate the generative performance in the image translation settings, we employ the Fréchet inception distance (FID)~\citep{heusel2018gans}.
In image translation, it is generally desirable to preserve certain attributes across the learned mapping. However, FID computed on the whole dataset does not take this into account. Hence, we also compute FID attribute-wise to evaluate how well relevant input features are preserved.
\begin{table}[t]
\centering
\begin{adjustbox}{width=0.5\textwidth}
\begin{tabular}{lcccc}
\toprule
\bf Method &\bf \textit{0 $\rightarrow$ O}  &\bf \textit{1 $\rightarrow$ I}  &\bf \textit{8 $\rightarrow$ B} &\bf Average\\
\midrule
FM       &30.1     &21.2              &122.8              & 58.0\\ 
OT-FM       &\textbf{9.2}     &18.6              &83.1              & 36.9\\ 
UOT-FM      &12.5              &\textbf{13.9}     &\textbf{42.6}     & \textbf{23.0}\\
\bottomrule
\end{tabular}
\end{adjustbox}
\caption[FID on EMNIST digits to letters]{FID on EMNIST \textit{digits $\rightarrow$ letters}}\label{tab:emnist}
\end{table} Moreover, we consider the transport cost (T-Cost) $\|\psi_1(\*x_0) - \*x_0\|_2$ induced by the learned flow $\psi_1$. Full details are described in Appendix~\ref{app:image-metrics}.

\subsubsection{EMNIST} 
\begin{figure}[t]
\centering
\includegraphics[width=1\linewidth]{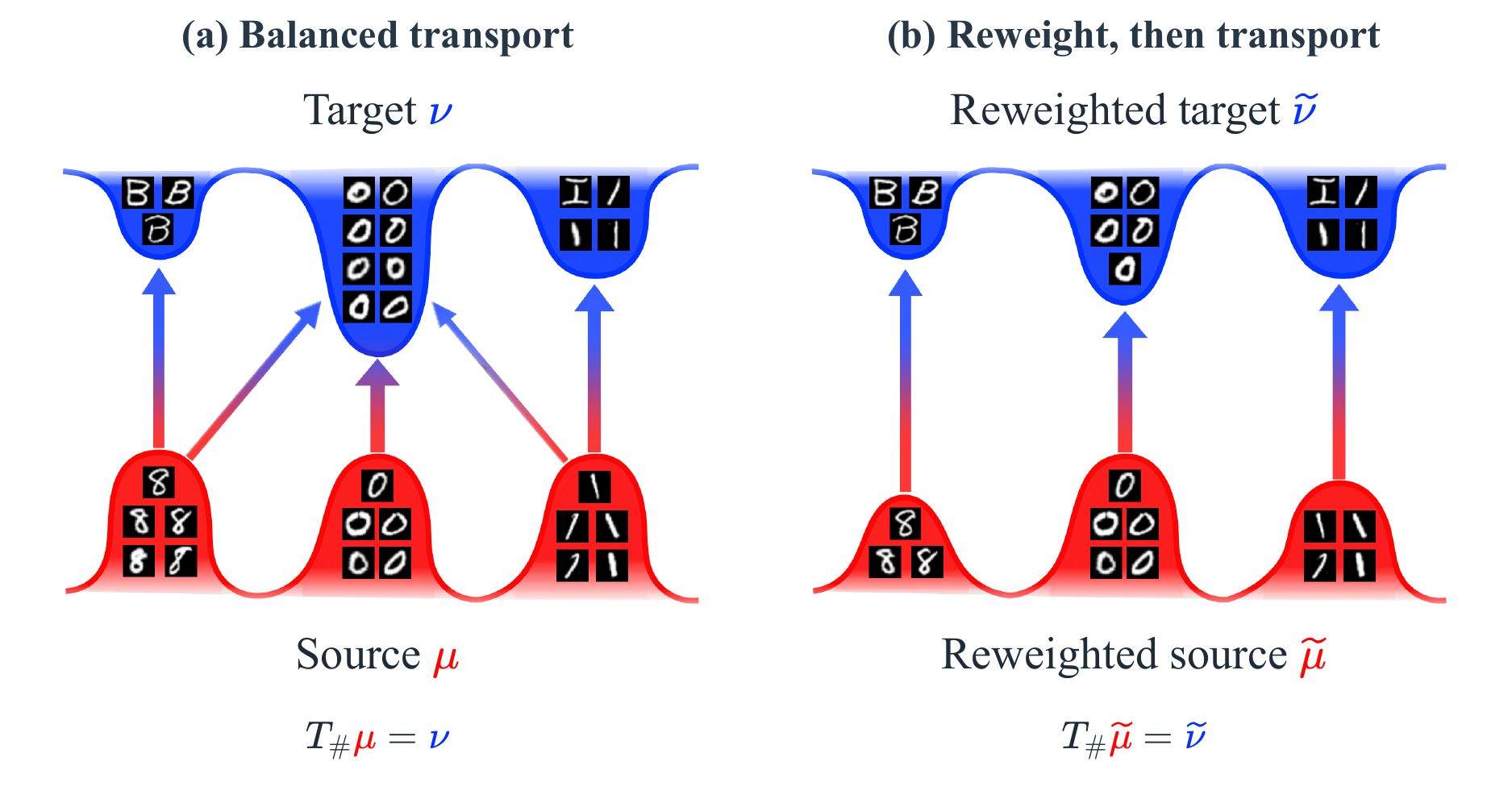}
\caption[Balanced vs.\ unbalanced Monge maps on EMNIST digits to letters]{\textbf{Why mass balance can conflict with semantic matching.} The EMNIST example translates digits $\{0,1,8\}$ into visually corresponding letters $\{O,I,B\}$. Their class proportions differ, so a balanced Monge map must send some $8$ images to $O$ and some $1$ images to $O$ to satisfy the target marginal. The unbalanced construction first reweights the source and target using an unbalanced OT coupling, then fits a balanced map between the reweighted measures. This allows the intended $8\mapsto B$ and $1\mapsto I$ correspondences in the illustrated example.}
\label{fig:emnist-concept}
\end{figure}

\begin{figure}[t]
\centering
    \centering
    \includegraphics[width=0.65\textwidth]{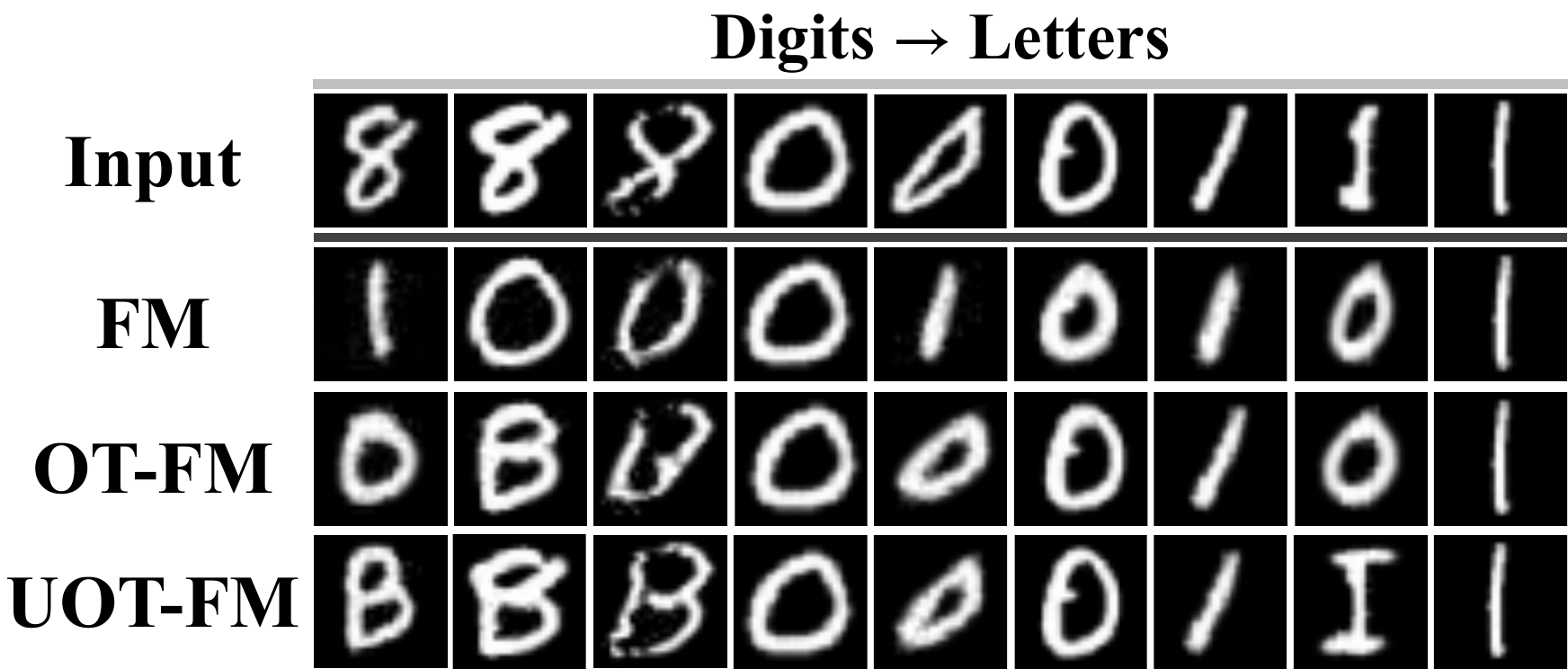}
    \caption[EMNIST digit-to-letter samples with different FM methods]{\textbf{Preserving digit identity during unpaired letter translation.} Each column starts with an EMNIST source image and shows the outputs of independent-pair flow matching (FM), balanced OT-FM, and unbalanced UOT-FM in the rows below. The intended correspondences are $0\mapsto O$, $1\mapsto I$, and $8\mapsto B$. Because the digit and letter class proportions differ, a balanced coupling can assign some inputs to an unintended letter class. UOT-FM relaxes these mass constraints before fitting the flow. Reading down columns reveals the effect on class identity and handwriting appearance; the examples supplement the class-wise FID scores in Table~\ref{tab:emnist}.}
    \label{fig:emnist-samples}
\end{figure}

To illustrate why unbalancedness can be crucial in unpaired image translation, we compare the performance of FM, OT-FM, and UOT-FM on the EMNIST~\citep{cohen2017emnist} dataset translating the $digits \ \{0, 1, 8\}$  to $letters \ \{O, I, B\}$. We select this subset to obtain a desired class-wise mapping $\{0 {\rightarrow} O,1{\rightarrow} I, 8{\rightarrow} B\}$. As seen in Appendix~\ref{app:img-datasets} samples of class $B$ and $I$ are underrepresented in the target distribution.
Because of this class imbalance, not all digits can be mapped to the correct corresponding class of letters. The class-imbalance mechanism illustrated in the bottom row of Figure~\ref{fig:visual-uot-shared-example} motivates reweighting here. Figure~\ref{fig:emnist-concept} illustrates this mechanism on digits and letters, and Figure~\ref{fig:emnist-samples} shows the corresponding model outputs.

Indeed, Table~\ref{tab:emnist} confirms this behavior numerically, while Figure~\ref{fig:emnist-samples} visually corroborates the results. The difference is especially striking for mapping class $8$ to $B$, where the largest distribution shift between source and target occurs. 
While this class imbalance is particularly noticeable in the considered task, these distribution-level discrepancies can be present in any image translation task, making unbalancedness crucial to obtain meaningful mappings with OT-FM.

\subsubsection{CelebA} To demonstrate the applicability of our method on more complex tasks in computer vision, we benchmark on four translation tasks in the CelebA dataset \citep{liu2015deep}, namely $Male \rightarrow Female$, $Female \rightarrow Male$, \textit{Remove Glasses}, and \textit{Add Glasses}. Here, the distribution shift occurs between image attributes. For example, when translating from $Male$ to $Female$, samples of males with hats ($10.1\%$) significantly outnumber female ones ($3.1\%$). Roughly speaking, this implies that when satisfying the mass conservation constraint, over half of the males with hats will be mapped to females without one. To compare to established methods, we use a common setup in high-dimensional image translation \citep{torbunov2022uvcgan, nizan2020breaking, zhao2021unpaired} where images are cropped and reshaped to 256x256. Due to computational reasons, we employ latent FM~\citep{dao2023flow} leveraging a pretrained Stable Diffusion~\citep{rombach2022} variational auto-encoder (VAE), which compresses images from $H\times W\times C$ to $\frac{H}{8}\times \frac{W}{8}\times4$. We run FM, OT-FM, and UOT-FM in latent space, based on which we also compute the minibatch OT couplings. We compare UOT-FM against FM, OT-FM, CycleGAN~\citep{CycleGAN2017}, and UVCGAN~\citep{torbunov2022uvcgan}, which achieves current state-of-the-art results. While UOT-FM only requires training one network and the selection of one hyperparameter, established methods require more complex model and network choices as described in Appendix~\ref{app:related_work_imgtranslation}.

We report generative performance as well as transport cost results in Table~\ref{tab:celeba256}. UOT-FM outperforms CycleGAN and OT-FM across all tasks with respect to the FID score while lowering the learned transport cost. Table~\ref{tab:celeba256-attribute} reports the attribute-wise FID between different FM methods. As expected, unbalancedness improves performance substantially. To confirm the superior performance of UOT-FM qualitatively, Figure~\ref{fig:celeba-samples} visualizes translated samples for FM, OT-FM, and UOT-FM. To demonstrate the strong performance of UOT holding in pixel space, we follow \citet{korotin2022neural} and downsample images to 64x64 to evaluate FM, OT-FM, and UOT-FM translating $Male \rightarrow Female$. We benchmark UOT against two principled approaches for unpaired image translation, namely NOT~\citep{korotin2022neural} and CycleGAN. Appendix~\ref{app:celeba-pixel-space} confirms the superiority of UOT-FM over OT-FM. These results demonstrate UOT-FM as a competitive approach for unpaired image translation. Lastly, UOT-FM also improves performance with a low-cost solver and fewer function evaluations, which allows for higher translation quality on a compute budget (Appendix \ref{app:celeba-nfe}).

\begin{table}[t]
\centering
\begin{tabular}{lcccccccc}
\toprule
Method  & \bf FID & \bf T-Cost  & \bf FID &\bf T-Cost  & \bf FID & \bf T-Cost  & \bf FID &\bf T-Cost\\
\midrule
&   \multicolumn{2}{c}{\textit{Male $\rightarrow$ Female}}&   \multicolumn{2}{c}{\textit{Female $\rightarrow$ Male}}&   \multicolumn{2}{c}{\textit{Remove Glasses}}&   \multicolumn{2}{c}{\textit{Add Glasses}}\\
\cmidrule(lr){2-3} \cmidrule(lr){4-5} \cmidrule(lr){6-7} \cmidrule(lr){8-9}
UVCGAN          & \ \ {\textbf{9.6}}\mbox{$^\ast$}                  &-          & \ \ \textbf{13.9}\mbox{$^\ast$}                &-          & \ \ \textbf{14.4}\mbox{$^\ast$}                  &-          & \ \textbf{13.6}\mbox{$^\ast$}                 &-\\
CycleGAN        & \ \ 15.2\mbox{$^\ast$}                  &-        & \ \ 22.2\mbox{$^\ast$}                    &-        & \ \ 24.2\mbox{$^\ast$}                    &-        & \ 19.8\mbox{$^\ast$}                  &-\\
FM        &17.5                  &89.2       &18.6                  &91.2     &25.6                  &74.0        &30.5                  &73.9\\
OT-FM           &14.6          &59.3           &14.8         &59.7     &20.9       &47.1        &20.1                  &45.7\\
UOT-FM          &\underline{13.9}          &\textbf{56.8}          &\underline{14.3}        &\textbf{56.4} &\underline{18.5}                  &\textbf{44.3}        &\underline{18.3}                  &\textbf{42.0}\\
\bottomrule
\end{tabular}
\caption[FID and transport cost on CelebA 256x256 translation tasks]{Comparison of results on CelebA 256x256 measured by FID and transport cost (T-Cost) over different tasks. Results marked with $\ast$ are taken from \citet{torbunov2022uvcgan}.}\label{tab:celeba256}
\end{table}

\begin{table}[!htbp]
\centering
\begin{adjustbox}{width=1.0\textwidth}
\begin{tabular}{cccccccccccccccccccccccc|cccccccccccccccccccc}
\toprule
\multicolumn{4}{p{0.5cm}@{}}{} & \multicolumn{20}{c}{\centering \textit{Male $\rightarrow$ Female}} & \multicolumn{20}{|c}{\centering \textit{Female $\rightarrow$ Male}}\\
\cmidrule(lr){5-24} \cmidrule(lr){25-44}
\multicolumn{4}{c}{Method} &\multicolumn{5}{c}{Glasses}  &\multicolumn{5}{c}{Hat}  &\multicolumn{5}{c}{Gray hair} &\multicolumn{5}{c}{\bf Average} &\multicolumn{5}{|c}{Glasses}  &\multicolumn{5}{c}{Hat}  &\multicolumn{5}{c}{Gray hair} &\multicolumn{5}{c}{\bf Average}\\
\midrule
\multicolumn{4}{l}{FM} &\multicolumn{5}{c}{66.6}         &\multicolumn{5}{c}{117.0}          &\multicolumn{5}{c}{71.7}          &\multicolumn{5}{c}{85.1}         &\multicolumn{5}{|c}{40.2}         &\multicolumn{5}{c}{86.2}          &\multicolumn{5}{c}{60.5}          &\multicolumn{5}{c}{62.3}\\ 
\multicolumn{4}{l}{OT-FM}       &\multicolumn{5}{c}{63.1}      &\multicolumn{5}{c}{111.5}     &\multicolumn{5}{c}{64.6}      &\multicolumn{5}{c}{79.7}      &\multicolumn{5}{|c}{38.8}      &\multicolumn{5}{c}{74.1}     &\multicolumn{5}{c}{54.0}      &\multicolumn{5}{c}{55.6}\\
\multicolumn{4}{l}{UOT-FM}      &\multicolumn{5}{c}{\textbf{62.6}}      &\multicolumn{5}{c}{\textbf{108.5}}      &\multicolumn{5}{c}{\textbf{62.7}}      &\multicolumn{5}{c}{\textbf{77.9}}      &\multicolumn{5}{|c}{\textbf{38.2}}      &\multicolumn{5}{c}{\textbf{72.4}}     &\multicolumn{5}{c}{\textbf{51.1}}     &\multicolumn{5}{c}{\textbf{53.9}}\\
\midrule
\multicolumn{4}{p{0.3cm}@{}}{} &   \multicolumn{20}{c}{\textit{Remove Glasses}} & \multicolumn{20}{|c}{\textit{Add Glasses}}\\
\cmidrule(lr){5-24} \cmidrule(lr){25-44}
\multicolumn{4}{p{0.5cm}@{}}{} &\multicolumn{4}{c}{Male}  &\multicolumn{4}{c}{Female} &\multicolumn{4}{c}{Hat}  &\multicolumn{4}{c}{Gray hair} &\multicolumn{4}{c}{\bf Average} &\multicolumn{4}{|c}{Male}  &\multicolumn{4}{c}{Female} &\multicolumn{4}{c}{Hat}  &\multicolumn{4}{c}{Gray hair} &\multicolumn{4}{c}{\bf Average}\\
\midrule
\multicolumn{4}{l}{FM}          &\multicolumn{4}{c}{46.9}          &\multicolumn{4}{c}{47.7}          &\multicolumn{4}{c}{110.6}          &\multicolumn{4}{c}{89.1}                    &\multicolumn{4}{c}{74.3}    &\multicolumn{4}{|c}{19.6}          &\multicolumn{4}{c}{43.2}          &\multicolumn{4}{c}{46.6}          &\multicolumn{4}{c}{39.7}          &\multicolumn{4}{c}{37.3}\\
\multicolumn{4}{l}{OT-FM}          &\multicolumn{4}{c}{42.3}          &\multicolumn{4}{c}{40.3}          &\multicolumn{4}{c}{99.5}          &\multicolumn{4}{c}{83.1}          &\multicolumn{4}{c}{66.3}          &\multicolumn{4}{|c}{12.0}          &\multicolumn{4}{c}{36.9}          &\multicolumn{4}{c}{44.4}          &\multicolumn{4}{c}{27.4}          &\multicolumn{4}{c}{30.2}\\
\multicolumn{4}{l}{UOT-FM}          &\multicolumn{4}{c}{\textbf{40.5}}          &\multicolumn{4}{c}{\textbf{37.3}}          &\multicolumn{4}{c}{\textbf{89.6}}          &\multicolumn{4}{c}{\textbf{77.0}}          &\multicolumn{4}{c}{\textbf{61.1}}          &\multicolumn{4}{|c}{\textbf{11.4}}          &\multicolumn{4}{c}{\textbf{35.0}}          &\multicolumn{4}{c}{\textbf{39.7}}          &\multicolumn{4}{c}{\textbf{25.5}}          &\multicolumn{4}{c}{\textbf{27.9}}\\
\bottomrule
\end{tabular}
\end{adjustbox}
\caption[CelebA 256x256 attribute-wise FID for FM methods]{CelebA 256x256 attribute-wise FID on different tasks for different FM methods.}\label{tab:celeba256-attribute}
\end{table}

\begin{table}[!htbp]
\centering
\begin{adjustbox}{width=0.4\textwidth}
\begin{tabular}{lcc}
\toprule
\bf Method & \textbf{FID}  & \textbf{T-Cost}\\
\midrule
OT-FM                    &3.59     &104.53\\ 
UOT-FM ($\tau=0.99$)     &\underline{3.47}              &103.99 \\
UOT-FM ($\tau=0.97$)     &\textbf{3.42}              &\underline{102.98} \\
UOT-FM ($\tau=0.95$)     &3.79              &\textbf{102.17} \\
\bottomrule
\end{tabular}
\end{adjustbox}
\caption[OT-FM vs.\ UOT-FM on CIFAR-10 by FID and transport cost]{OT-FM compared to UOT-FM with different $\tau$ on CIFAR-10 measure by FID and transport cost.}\label{tab:cifar10}
\end{table}

\textbf{Sensitivity to $\tau$.}
\label{sec:celeba-tau}
\Cref{sample-table} evaluates UOT-FM with several values of $\tau$ on CelebA 256$\times$256 (\textit{male $\rightarrow$ female}).
Introducing unbalancedness consistently reduces the learned transport cost, and the best FID is achieved at $\tau = 0.95$, with graceful degradation for more aggressive reweighting.

\begin{table}[!htbp]
\begin{center}
\begin{tabular}{lccc}
& \bf  FID & \bf T-Cost &\bf FID Average\\
\midrule
OT-FM          &14.58          &59.31 &79.7\\
$\tau=0.99$          &14.75	&58.94 &80.3\\
$\tau=0.98$          &\underline{14.23}	&57.63 &79.8\\
$\tau=0.95$          &\textbf{13.94}   &\underline{56.78} & \textbf{77.9}\\
$\tau=0.90$          &14.30	&\textbf{55.24} &\underline{78.8}\\
\end{tabular}
\end{center}
\caption[CelebA UOT-FM results for different $\tau$]{CelebA 256$\times$256 \textit{male $\rightarrow$ female}: UOT-FM with varying unbalancedness $\tau=\tau_1=\tau_2$.}
\label{sample-table}
\end{table}

\subsubsection{CIFAR-10 image generation}
\label{subsec:img-gen}
The experiments above show that unbalanced neural Monge maps are mostly favorable over their balanced counterpart when translating between two data distributions.
When translating from a source \textit{noise}, i.e. a parameterized distribution that is easy to sample from, this task is referred to as \textit{generative modeling}. Hence, we investigate whether UOT-FM also improves upon OT-FM in an image generation task. We benchmark on the CIFAR-10~\citep{cifar10} dataset using the hyperparameters reported in ~\citet{tong2023improving} and show that also here UOT-FM improves upon OT-FM w.r.t. FID score. Moreover, we plot FID and transport cost convergence over training in Appendix~\ref{app:cifar-conv} and generated samples (\ref{app:cifar-generated}).

%% file: papers/unbalanced_monge_iclr/sections/reproducibility.tex
\subsection{Reproducibility and software}
Proofs are provided in Appendix~\ref{app:ub-proofs}, algorithms in Appendix~\ref{app:algorithms}, and full implementation details in Appendix~\ref{app:implementation_details}.
The code to reproduce the experiments of this chapter is available at \url{https://github.com/ExplainableML/uot-fm}.

%% file: chapters/05_genot.tex
\chapter{Learning Stochastic Transport across Different Spaces}
\label{chap:genot}

\begin{chapterattribution}
This chapter is based on: \citet{klein2024genotentropicgromovwasserstein}, ``GENOT: Entropic (Gromov-)Wasserstein Flow Matching with Applications to Single-Cell Genomics,'' NeurIPS 2024.
\end{chapterattribution}

\lettrine{T}{he previous two chapters} developed methods for learning deterministic Monge maps: Chapter~\ref{chap:monge-gap} introduced flexible learning via the Monge gap, and Chapter~\ref{chap:unbalanced-monge} extended this to unbalanced settings.
These methods produce a single predicted output $T(x)$ for each input $x$, which is appropriate when the transport is unimodal and a cross-domain cost $c(x,y)$ is available.

However, many applications call for \emph{stochastic} transport.
In single-cell biology, a progenitor cell type may give rise to multiple descendant types; capturing this branching requires a conditional distribution $\pi(\cdot\mid x)$ rather than a point prediction.
More fundamentally, when the source and target live in \emph{incomparable} spaces---for instance, gene expression measurements in $\R^p$ and protein abundance measurements in $\R^q$ with $p \ne q$---no cross-domain cost $c(x,y)$ exists, and standard OT is inapplicable.
In such settings, the Gromov--Wasserstein (GW) framework aligns intrinsic geometry rather than relying on a cross-domain metric, but previous GW methods produce discrete couplings on the training data and do not generalize to new samples.

This chapter introduces GENOT (\textbf{G}romov-\textbf{E}ntropic \textbf{N}eural \textbf{O}ptimal \textbf{T}ransport), a method that learns neural couplings and their conditional distributions via a flow-matching objective.
For each source point $x$, GENOT trains a conditional normalizing flow whose terminal distribution approximates $\pi^\star(\cdot \mid x)$, where $\pi^\star$ is the entropic OT (or entropic GW) coupling.
This approach inherits the strengths of flow matching (simulation-free training, fast sampling) while being grounded in OT theory.

GENOT is applicable to four settings:
(i) balanced entropic OT,
(ii) unbalanced entropic OT (using the reweighting principle from Chapter~\ref{chap:unbalanced-monge}),
(iii) entropic Gromov--Wasserstein (for incomparable spaces),
and (iv) fused Gromov--Wasserstein (combining cross-domain and intra-domain costs).
We demonstrate its effectiveness on synthetic benchmarks, single-cell trajectory inference, cross-modality alignment, and drug-response prediction.

\subimport{papers/genot_neurips/}{sections/introduction.tex}
\subimport{papers/genot_neurips/}{sections/background.tex}

\subimport{papers/genot_neurips/}{sections/genot.tex}

\subimport{papers/genot_neurips/}{sections/related_work.tex}
\subimport{papers/genot_neurips/}{sections/metrics_general.tex}
\subimport{papers/genot_neurips/}{sections/experiements.tex}

\paragraph{Reproducibility and software.}
Proofs, dataset descriptions, and additional experimental results are provided in Appendix~\ref{app:genot}.
GENOT is implemented in \href{https://github.com/theislab/moscot}{\texttt{moscot}}~\citep{klein2023mapping}; the \href{https://github.com/MUCDK/genot}{experiment code} is also available.

\begin{chapterimpact}
\textbf{Further development: CellFlow.}
The framework developed in this chapter led to \textbf{CellFlow}~\citep{klein2025cellflow}, a large-scale biological tool published in \emph{Nature Methods}, 2026.
CellFlow is a conditional flow matching framework that models single-cell phenotypic responses to complex perturbations.
It trains a neural velocity field conditioned on perturbation embeddings (e.g., drug identity, gene knockout targets, morphogen concentrations), learning to map a reference cell population to the perturbed distribution.
Whereas GENOT learns from entropic OT couplings between observed source and target distributions, CellFlow generalizes to \emph{unseen perturbation conditions} by conditioning on learned perturbation representations---enabling virtual screening of thousands of conditions from limited training data.
CellFlow was applied to predicting expression responses to cytokine stimulation, drug treatments, and gene knockouts; modeling whole-embryo developmental perturbations; guiding cell fate engineering by predicting heterogeneous cell populations from combinatorial morphogen treatments; and performing virtual organoid protocol screening.
\end{chapterimpact}

%% file: papers/genot_neurips/sections/introduction.tex

To be applicable to the full range of problems encountered in single-cell genomics, a neural OT method must satisfy several requirements simultaneously: it should model transport stochastically (to capture cell-fate uncertainty), support flexible cost functions (to handle non-Euclidean data geometry), allow for unbalanced transport (to account for cellular growth and death), and enable mapping across incomparable spaces (to align different measurement modalities).
GENOT is designed to address all of these requirements within a single, modular framework built on flow matching.

The remainder of this chapter introduces the GENOT method, its extensions, and experimental evaluation.

%% file: papers/genot_neurips/sections/background.tex
\section{Conditional flows for stochastic transport}
\label{sec:genot-background}

We adopt the unified OT notation from \Cref{chap:ot-background} and focus on the \emph{learning machinery} that is specific to GENOT.
In particular, the entropically regularized OT objectives that GENOT aims to approximate are introduced in \Cref{chap:ot-background} (Eqs.~\eqref{eq:bg-entropic-ot} and~\eqref{eq:bg-entropic-gw}), as well as their unbalanced counterparts (Eqs.~\eqref{eq:bg-unbalanced-ot} and~\eqref{eq:bg-unbalanced-gw}).
For the corresponding definitions and algorithmic background, see \Cref{def:bg-entropic-ot} and \Cref{sec:bg-unbalanced} in \Cref{chap:ot-background}.

\subsubsection{Flow matching.}
\label{par:FM}
Chapter~\ref{chap:unbalanced-monge} introduced flow matching (Definition~\ref{def:ot-fm}): given a coupling $\pi$, the FM loss (Equation~\ref{eq:fm-loss}) trains a neural velocity field $v_{t,\theta}$ to regress onto linear interpolation targets between paired samples, producing a continuous normalizing flow $\phi_t$ (Equation~\ref{eq:neural-ode}) that pushes a prior $\rho_0$ toward the target distribution.

GENOT adapts this framework by conditioning on the source point $x$: instead of learning a single global flow, we learn a \emph{conditional} flow for each $x$ in the source domain, whose terminal distribution matches the conditional $\pi(\cdot\mid x)$ of an OT coupling.
\label{def:cfm}%
Concretely, given a source point $x$, we instantiate the FM loss with the conditional coupling $\pi(\cdot \mid x)$: noise samples $Z_0 \sim \rho_0$ are paired with conditional target samples $Z_1 \sim \pi(\cdot \mid x)$, and the velocity field $v_{t,\theta}(\cdot \mid x)$ is trained to regress onto the interpolation targets $Z_1 - Z_0$ along the path $[Z_0, Z_1]_t = (1-t)Z_0 + tZ_1$.
\label{eq:conditional-flow-matching-loss}%

%% file: papers/genot_neurips/sections/genot.tex
\section{Generative Entropic Neural OT}
We introduce GENOT, a method to learn EOT couplings by learning their conditional distributions, with arbitrary cost functions. 
In \S~\ref{subsec:neural-entropic-balanced}, we focus on balanced OT, 
and show that GENOT approximates linear or quadratic EOT couplings, solutions to~\eqref{eq:bg-entropic-ot} or~\eqref{eq:bg-entropic-gw} respectively. 
Then, in \S~\ref{subsec:extension-unbalanced}, we extend GENOT to the unbalanced setting by loosening the conservation of mass constraint. We define U-GENOT, which approximates solutions to~\eqref{eq:bg-unbalanced-ot} and~\eqref{eq:bg-unbalanced-gw}. In \S~\ref{subsec:fused-genot}, we highlight that GENOT also adresses a fused problem, combining~\eqref{eq:bg-entropic-ot} and~\eqref{eq:bg-entropic-gw}. Finally, we demonstrate in \S~\ref{subsec:genot-alg} the GENOT algorithm, that allows to flexibly adapt to different OT formulations, which is key for easy usability for single-cell genomics analysts.

\subsection{Learning Entropic Couplings with GENOT}
\label{subsec:neural-entropic-balanced}

Let $\mu \in \+M_1^+(\+X)$, $\nu \in \+M_1^+(\+Y)$ and $\pi^\star_\varepsilon$ be an EOT coupling  between $\mu$ and $\nu$, which can be a solution of problem \eqref{eq:bg-entropic-ot} or \eqref{eq:bg-entropic-gw}. 
By the measure disintegration theorem, we get
\begin{equation*}
\label{eq:balanced-measure-desintegration}
\diff \pi^\star_\varepsilon(\*x, \*y) 
= \diff \mu(\*x) \diff \pi^\star_\varepsilon(\*y | \*x)\,.
\end{equation*}
Knowing $\mu$, we can hence fully describe $\pi^\star_\varepsilon$ via the conditional distributions $(\pi^\star_\varepsilon(\cdot | \*x))_{\*x \in \+X}$. The latter are of great practical interest, as they provide a way to transport a point $X$ sampled from $\mu$ to the target domain $\+Y$; either \textit{stochastically} by sampling $Y_1, \dots, Y_n$ from $\pi^\star_\varepsilon(\cdot | \*x)$, or \textit{deterministically} via the conditional mean.

\begin{definition}[Conditional mean transport map]
\label{def:conditional-mean}
Given an entropic coupling $\pi^\star_\varepsilon$, the \emph{conditional mean transport map} is
$T_\varepsilon(\*x) := \mathbb{E}_{Y \sim \pi^\star_\varepsilon(\cdot | \*x)}[Y]$.
\end{definition}

The conditional mean is not an arbitrary summary of the coupling: it is the optimal deterministic predictor.

\begin{proposition}[Conditional mean as barycentric projection]
\label{prop:barycentric-projection}
The conditional mean map $T_\varepsilon$ is the unique minimizer of the expected squared prediction error over all measurable maps:
$$T_\varepsilon \in \argmin_{T : \+X \to \+Y}\; \mathbb{E}_{(X,Y) \sim \pi^\star_\varepsilon}\|T(X) - Y\|_2^2\,.$$
\end{proposition}
\begin{proof}
By the tower property, $\mathbb{E}\|T(X) - Y\|^2 = \mathbb{E}_X\bigl[\mathbb{E}[\|T(X) - Y\|^2 \mid X]\bigr]$. For each $\*x$, the inner expectation is minimized uniquely by $T(\*x) = \mathbb{E}[Y \mid X = \*x] = T_\varepsilon(\*x)$.
\end{proof}

\begin{remark}[Uncertainty decomposition]
\label{rem:uncertainty-decomposition}
The barycentric projection yields a clean bias--variance decomposition. For any measurable map $T : \+X \to \+Y$:
$$\mathbb{E}_{(X,Y)\sim\pi^\star_\varepsilon}\|T(X) - Y\|_2^2 = \mathbb{E}\|T(X) - T_\varepsilon(X)\|_2^2 + \mathbb{E}\,\mathrm{Tr}\bigl(\mathrm{Cov}(Y \mid X)\bigr)\,.$$
The first term measures how far $T$ deviates from the conditional mean; the second is the irreducible conditional variance---a measure of the intrinsic stochasticity of the coupling. In the single-cell context, a large conditional variance at $\*x$ signals that the cell at state $\*x$ has multiple plausible fates, making deterministic prediction inherently uncertain.
\end{remark}

\begin{figure}[tbp]
\centering
\visualcaptionstyle
\includegraphics[width=\linewidth]{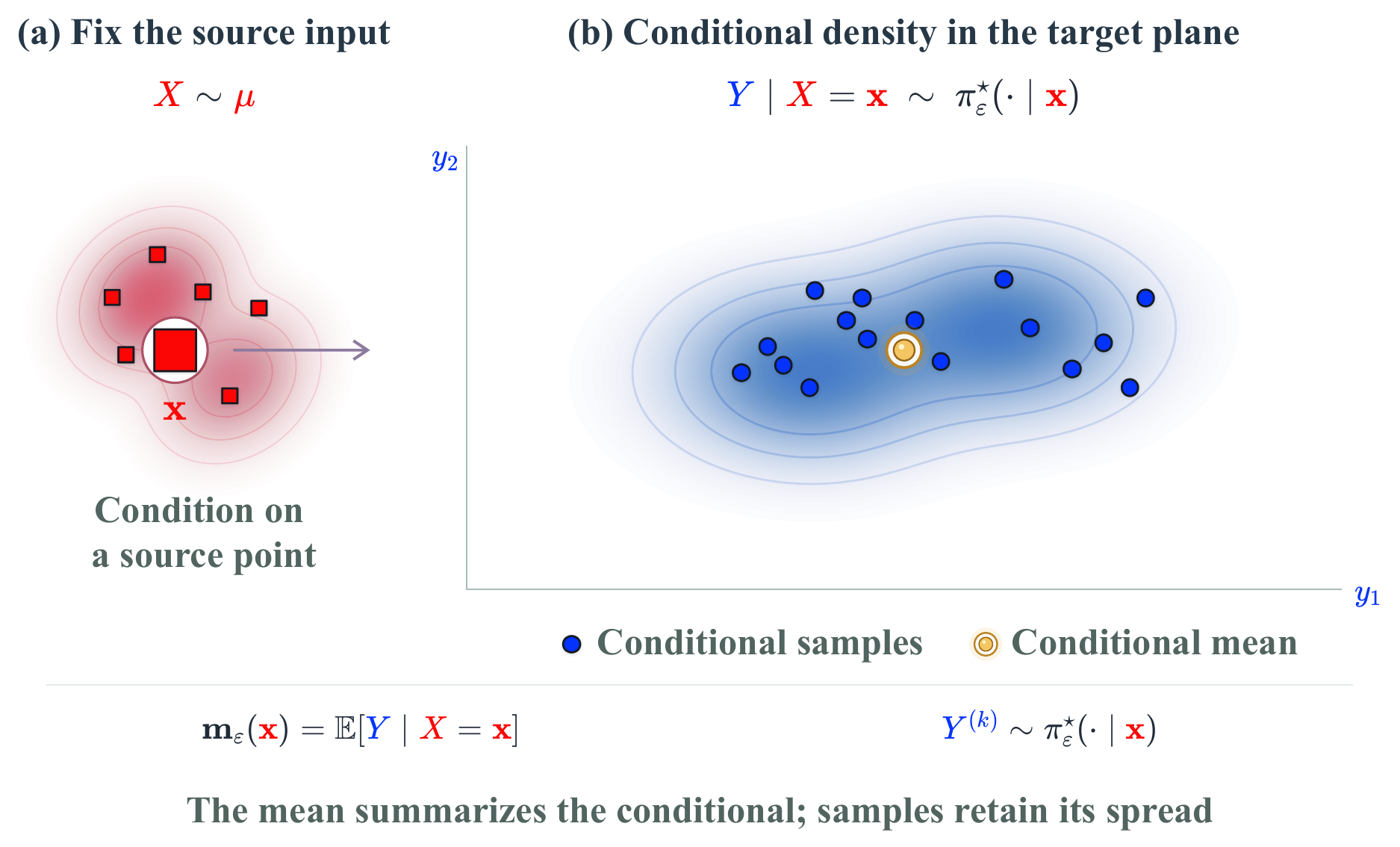}
\caption[A two-dimensional conditional transport density, its mean, and samples]{\textbf{A conditional mean does not describe all possible destinations.} The red cloud represents the source distribution $X\sim\mu$; the circled red square selects an input $\mathbf x$ from this population. Conditioning an entropic OT coupling on this input leaves a conditional law $\pi^\star_\varepsilon(\cdot\mid\mathbf x)$ over the target plane. Blue shading and contours visualize this law in a computed two-dimensional example with two overlapping modes. The gold ringed marker with a soft halo marks its mean $\mathbf m_\varepsilon(\mathbf x)=\mathbb E[Y\mid X=\mathbf x]$; here symmetry places the mean in the central region, where the overlapping modes retain substantial density. Sixteen blue disks illustrate draws from the same conditional law, shown at their sampled coordinates $(y_1,y_2)$. The density is visualized from a normalized row of a discrete entropic OT plan on a fine target grid, dividing the conditional masses by the grid-cell area. With source mass $a_i$, the conditional probabilities are $P_{ij}/a_i$. The example uses $c(\mathbf x,\mathbf y)=\tfrac12\|\mathbf x-\mathbf y\|_2^2$ and $\varepsilon=1.2$. The figure contrasts the conditional distribution, its mean, and samples drawn from it.}
\label{fig:visual-genot-conditional}
\end{figure}

\definecolor{BurntOrange}{HTML}{eb892d}
Figure~\ref{fig:visual-genot-conditional} distinguishes a conditional distribution, its mean, and independent samples for a fixed source input. The mean provides one deterministic summary, whereas conditional sampling retains the variability and possible multiple modes of the destinations.

\textbf{Learning the Conditional Distributions.} Let $\rho = \mathcal{N}(0, I_q)$ be the standard Gaussian on the target space $\R^q \supset \+Y$. By the noise outsourcing lemma~\citep{kallenberg2002foundation}, for each $\*x$ in the support of $\mu$, there exists a map $T^\star(\cdot | \*x) : \R^q \rightarrow \R^q$ such that $\pi^\star_\varepsilon(\cdot | \*x) = T^\star(\cdot | \*x)\sharp\rho$, i.e., if $Z \sim \rho$, then $T^\star(Z | \*x) \sim \pi^\star_\varepsilon(\cdot | \*x)$. Our goal is to learn a neural approximation $T_\theta(\cdot | \*x)$ of each such conditional generator, satisfying $T_\theta(\cdot | \*x) \sharp \rho \approx \pi^\star_\varepsilon(\cdot | \*x)$ for every $\*x$ in the support of $\mu$.

We employ the FM framework (\S~\ref{sec:genot-background}) and parameterize each $T_\theta(\cdot|\*x)$ implicitly as the time-$1$ flow induced by a neural vector field $v_{t,\theta}(\cdot|\*x) : \R^q \rightarrow \R^q$. Namely, $T_{\theta}(\cdot | \*x) = \phi_1(\cdot|\*x) : \R^q \to \R^q$ where $\phi_t(\cdot|\*x)$ solves
\begin{equation}
\label{eq:conditional-neural-ode}
\frac{\diff}{\diff t} \phi_t(\*z | \*x) = v_{t, \theta}(\phi_t(\*z | \*x) | \*x), \quad \phi_0(\*z | \*x) = \*z.
\end{equation}
While $\*x \in \+X \subset \R^d$, the flow $\phi_1(\cdot|\*x)$ from $\rho$ to $\pi^\star_\varepsilon(\cdot | \*x)$ is defined on the target space $\R^q \supset \+Y$. This means we can map samples \textit{within} the same space when $p=q$, but also \textit{across} incomparable spaces when $p\ne q$---in particular, enabling the quadratic OT problem~\eqref{eq:bg-entropic-gw}. We now derive the training objective in three steps. 

\begin{figure}[p]
\centering
\includegraphics[width=.98\linewidth]{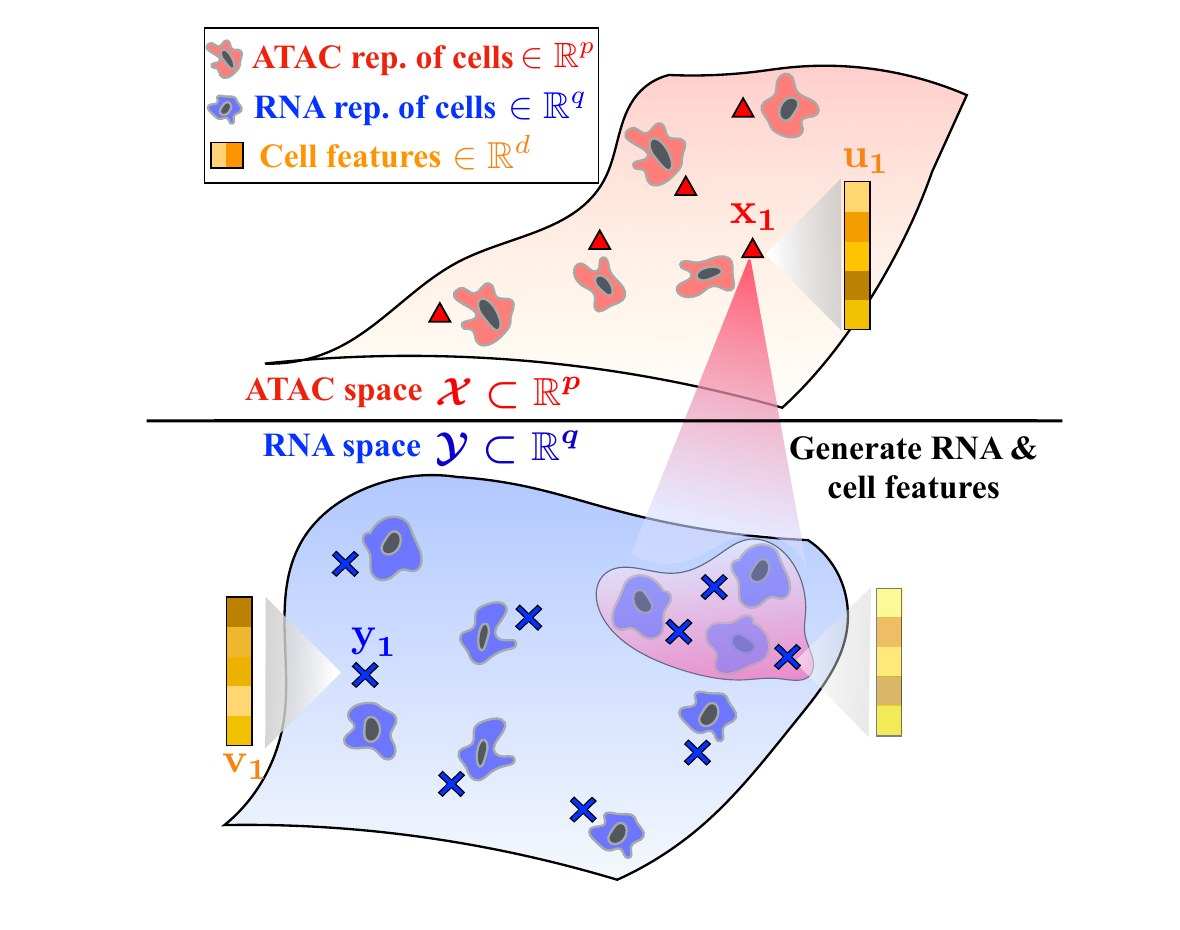}
\caption[GENOT concept figure for cross-modality cell profile generation]{\textbf{(a) Application to multimodal cell profiles.} One task we consider is generating \textcolor{blue}{RNA} cell profiles from \textcolor{red}{ATAC} measurements and an additional \textcolor{BurntOrange}{cell feature}. This is explained in \S~\ref{subsec:genot_gw}, and demonstrated in Fig.~\ref{fig:joint_umap_both_spaces}. As the cells live on manifolds in two (partially) incomparable spaces, we rely on the Fused Gromov-Wasserstein (FGW) formulation, as described in \S~\ref{subsec:fused-genot}. Here, the incomparable structural information is contained in the \textcolor{red}{ATAC} and the \textcolor{blue}{RNA} measurements, while the comparable information are the cell features.}
\label{fig:concept_fig}
\end{figure}

\begin{figure}[p]
\ContinuedFloat
\centering
\includegraphics[width=.98\linewidth]{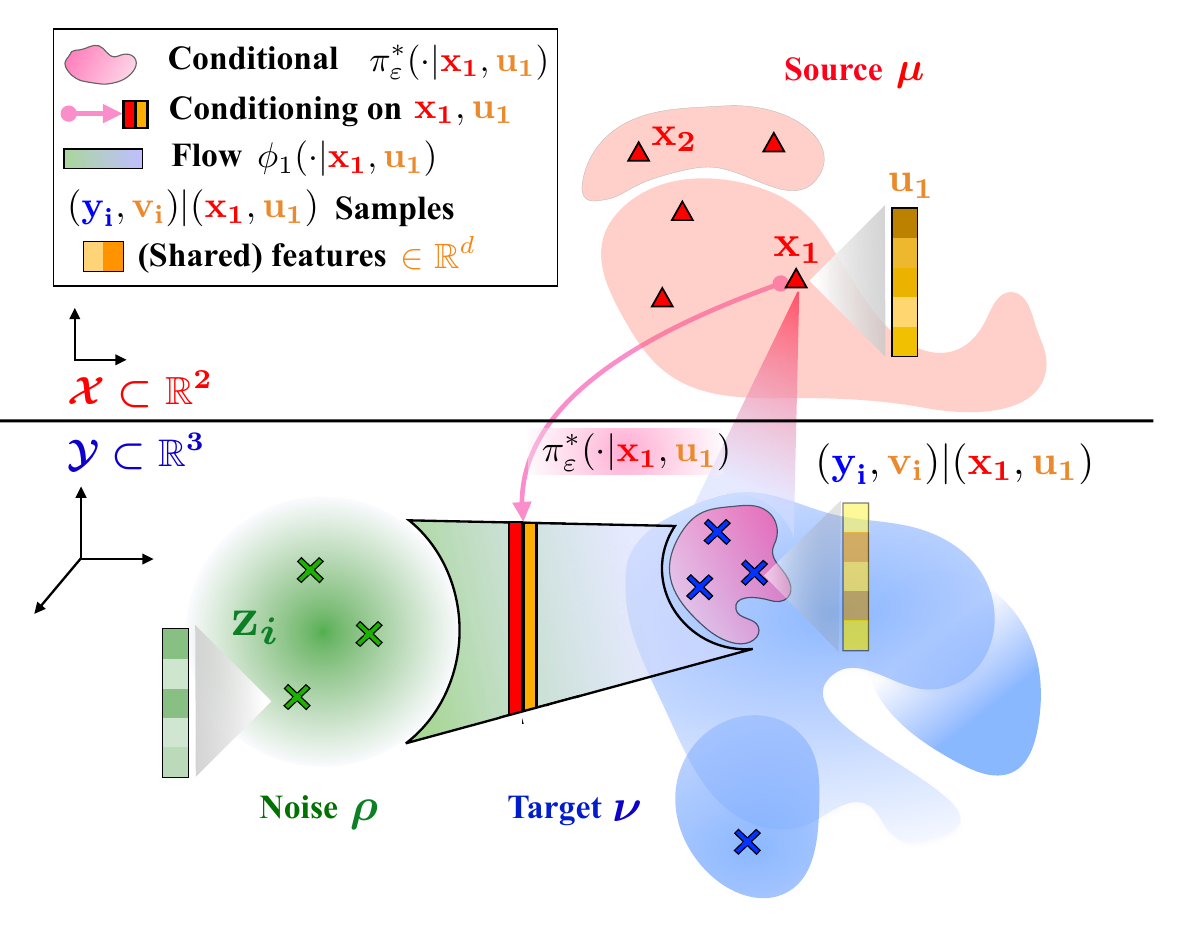}
\caption[]{\textbf{(b) Learning conditional flows.} For each $(\textcolor{red}{\*x}, \textcolor{BurntOrange}{\*u})$ in the support of the source $\textcolor{red}{\bm{\mu}}$, we learn a flow $\phi_1(\cdot|\textcolor{red}{\*x}, \textcolor{BurntOrange}{\*u})$ from the noise $\textcolor{ForestGreen}{\bm{\rho}}$ to the conditional $\pi^\star_\varepsilon(\cdot|\textcolor{red}{\*x}, \textcolor{BurntOrange}{\*u})$, whose support lies in that of the target $\bm{\textcolor{blue}{\nu}}$. The flow is multi-modal: It allows sampling structural information \textcolor{blue}{$Y$}, as well as features \textcolor{BurntOrange}{$V$} simultaneously. We highlight this procedure for a specific pair (\textcolor{red}{$X_1$}, \textcolor{BurntOrange}{$U_1$}), with \textcolor{red}{$\boldsymbol{p}=2$} and \textcolor{blue}{$\boldsymbol{q}=3$}.}
   \label{fig:concept-flow-detail}
\end{figure}

\textbf{Step 1: per-source loss.} For a \textit{fixed} source point $\*x$, the task reduces to a standard flow-matching problem: learn the velocity field that transports the noise $\rho$ to the conditional $\pi^\star_\varepsilon(\cdot | \*x)$. Drawing $Z\sim\rho$ and $Y\sim\pi^\star_\varepsilon(\cdot|\*x)$ independently, forming the linear interpolant $[Z, Y]_t = (1-t)Z + tY$, and regressing on the velocity $Y - Z$ gives the per-source loss
\begin{equation} 
\label{eq:cfm_loss_per_x}
\ell_{\*x}(\theta) \eqdef \mathbb{E}_{t, Z \sim \rho, Y \sim \pi^\star_\varepsilon(\cdot | \*x)}[\|v_{t,\theta}\left([Z, Y]_t | \*x\right) - (Y - Z)\|_2^2]\,.
\end{equation}
\textbf{Step 2: averaging over the source.} To learn the full family of conditionals at once, we average over all $\*x$ in the support of $\mu$:
\begin{equation*}
\mathcal{L}(\theta) = \mathbb{E}_{X \sim \mu}\bigl[\ell_X(\theta)\bigr] = \mathbb{E}_{X \sim \mu}\;\mathbb{E}_{t,\, Z \sim \rho,\, Y \sim \pi^\star_\varepsilon(\cdot | X)}\bigl[\|v_{t,\theta}([Z, Y]_t | X) - (Y - Z)\|_2^2\bigr].
\end{equation*}
\textbf{Step 3: Fubini's theorem.} Since $\pi^\star_\varepsilon$ decomposes as $\diff\pi^\star_\varepsilon(\*x,\*y) = \diff\pi^\star_\varepsilon(\*y|\*x)\,\diff\mu(\*x)$, Fubini's theorem collapses the nested expectation into a single draw from the joint coupling:
\begin{definition}[GENOT loss]
\label{def:genot-loss}
The \emph{GENOT loss} reads:
\begin{equation}
\label{eq:genot-matching-loss}
\mathcal{L}_\mathrm{GENOT}(\theta) \eqdef \mathbb{E}_{t, Z \sim \rho, (X,Y) \sim \pi^\star_\varepsilon}
[\| v_{t,\theta}
\left([Z, Y]_t | X \right) - (Y - Z)\|_2^2] \,.
\end{equation}
\end{definition}
This final form depends on $\pi^\star_\varepsilon$ only through joint samples $(X,Y)$, which can be drawn from a discrete entropic coupling estimated on each mini-batch---no stratified sampling of the conditionals is required.

In practice, we optimize a \textit{sample-based} GENOT loss by estimating $\pi^n_\varepsilon = \sum_{i,j}\*P_\varepsilon^{ij}\delta_{(X_i,Y_j)}$, from $X_1,\dots,X_n\sim\mu$ and $Y_1,\dots,Y_n\sim\nu$, with a \textit{discrete} EOT solver, see Alg.~\ref{alg:u-genot-main}.

\begin{remark}[Statistical justification of the sample-based coupling]
\label{rem:sample-coupling-rates}
Replacing the population coupling $\pi^\star_\varepsilon$ by its mini-batch estimate $\pi^n_\varepsilon$ is not only computationally convenient but also statistically well motivated. For fixed $\varepsilon > 0$, entropic OT costs and couplings enjoy parametric-in-$n$ empirical rates of order $O(n^{-1/2})$~\citep{genevay2019sample, mena2019statistical}, in contrast to the $O(n^{-1/d})$ curse of dimensionality suffered by unregularized OT (see \Cref{thm:bg-entropic-sample,rem:bg-entropic-plan-sample} in the background chapter for a detailed discussion). The key improvement is therefore in the exponent of $n$, while the hidden constants still depend on $\varepsilon$ and other problem parameters. In the quadratic (Gromov--Wasserstein) setting, \citet{zhang2023gromovwasserstein} established analogous $O(n^{-1/2})$ rates for entropic GW, again with nontrivial constants (see \Cref{rem:bg-egw-sample}). Thus, entropic regularization makes the finite-sample coupling a better behaved proxy for the population one than in the unregularized setting.
\end{remark}



A key property of GENOT is that, unlike standard flow matching methods, it preserves the full structure of the target coupling.
Standard FM only preserves straight couplings~\citep{liu2022flow}, while bridge matching only preserves the linear EOT coupling for $c(\*x, \*y) = \|\*x - \*y\|_2^2$~\citep{debortoli2023augmented}.
\begin{proposition}[GENOT preserves couplings]
\label{prop:genot-preserves}
Assume access to the ground truth entropic OT (or GW) coupling $\pi^\star_\varepsilon$ for any cost $c$ (or pair of intra-domain costs $c_\+X, c_\+Y$) and regularization $\varepsilon > 0$.
Then, in the infinite-capacity limit, the coupling learned by GENOT equals $\pi^\star_\varepsilon$.
\end{proposition}
\begin{proof}
GENOT is a conditional flow matching model: for each source point $\*x$, it trains an independent flow $\phi_1(\cdot \mid \*x)$ mapping the noise distribution $\rho$ to the conditional $\pi^\star_\varepsilon(\cdot \mid \*x)$. By the marginal preservation property of flow matching (\Cref{thm:bg-fm-marginal}), each conditional flow satisfies $\phi_1(\cdot \mid \*x)\sharp\rho = \pi^\star_\varepsilon(\cdot \mid \*x)$ at convergence. Since the joint coupling is fully determined by its conditionals, $\pi_\theta = \int \pi^\star_\varepsilon(\cdot \mid \*x)\,\diff\mu(\*x) = \pi^\star_\varepsilon$, and the full coupling structure is preserved---for any cost and in both linear and quadratic settings.
\end{proof}

GENOT always captures the signal carried out by the mini-batch couplings. We highlight this property in Fig.~\ref{fig:coulomb_cost}, comparing GENOT to other OT-based FM approaches~\citep{tong2023conditional,tong2023simulation,pooladian2023multisample}.

\begin{remark}[GENOT handles any cost]
\label{rem:genot-any-cost}
GENOT approximates linear or quadratic EOT couplings without assumptions on the cost functions: it only needs to evaluate them on samples to estimate $\pi^\star_\varepsilon$ using a discrete solver (Alg.~\ref{alg:u-genot-main}, line~\ref{alg:call_to_discrete}). In particular, we can use implicitly defined costs whose evaluation requires a non-differentiable sub-routine. For instance, the geodesic distance on the data manifold can be approximated from the shortest path distance on the $k$-nn graph induced by the Euclidean distance~\citep{crane2013geodesics,solomon2015convolutional}. This approach has demonstrated its effectiveness in single-cell genomics tasks relying on discrete OT~\citep{demetci2022scot,huguet2022geodesic,klein2023mapping}. We use it with GENOT for both linear (\S~\ref{subsec:genot_k}) and quadratic OT (\S~\ref{subsec:genot_gw}).
\end{remark}

\begin{figure}[tbp]
\centering
\visualcaptionstyle
\includegraphics[width=\linewidth]{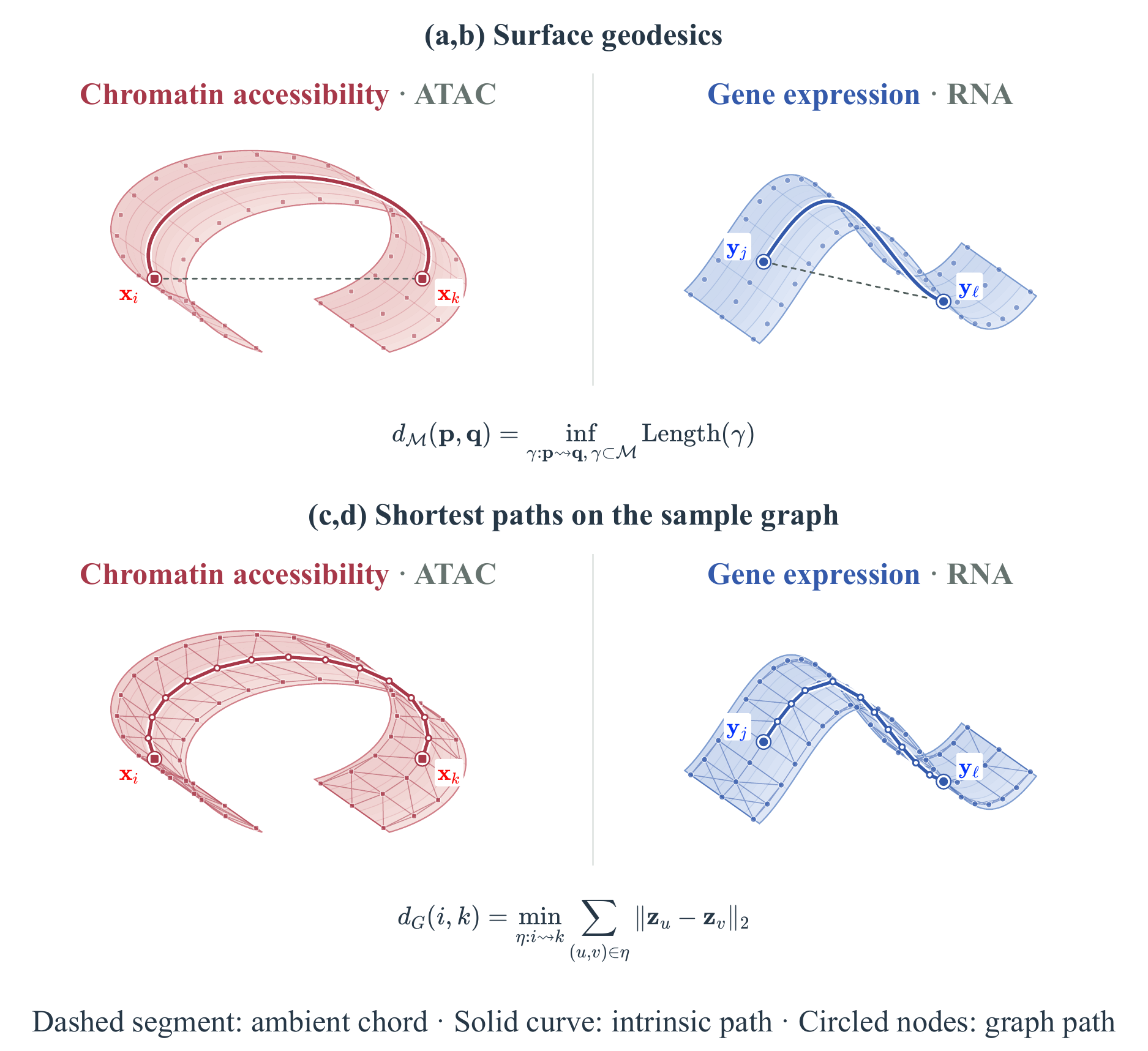}
\caption[From surface geodesics to graph-based intrinsic costs]{\textbf{From manifolds to computable intrinsic costs.} Two synthetic ribbons illustrate the source and target geometries. \textbf{(a,b)} The colored centerlines are surface geodesics between the marked endpoints; dashed chords give ambient Euclidean shortcuts. \textbf{(c,d)} On the same surfaces, 63 samples form a symmetrized four-nearest-neighbor graph, with edge weights computed in the native three-dimensional coordinates. The highlighted shortest paths approximate the corresponding geodesics. Distances are computed in the native three-dimensional coordinates. This shortest-path construction explains the geometric principle; the graph costs used in the experiments employ the heat-kernel approximation described in Appendix~\ref{app:implementation}.}
\label{fig:visual-geodesic-graphs}
\end{figure}

Figure~\ref{fig:visual-geodesic-graphs} makes the construction of intrinsic costs explicit: a path constrained to a surface is approximated by local steps between samples. The two domains keep their own geometry throughout.

\begin{remark}[Conditional density approximation]
\label{rem:conditional-density}
Beyond sampling, GENOT also enables pointwise evaluation of the learned conditional densities. For each $\*x$, GENOT builds a CNF $p_t(\cdot|\*x) = \phi_t(\cdot|\*x)\sharp\rho$ between $p_0 = \rho$ and $p_1 = \pi^\star_\varepsilon(\cdot | \*x)$. From the instantaneous change of variables formula~\citep{chen2018neural}, GENOT can then approximate the conditional density $\pi^\star_\varepsilon(\*y|\*x)$ at an arbitrary point $\*y \in \+Y$.
\end{remark}
This proves useful to evaluate the likelihood of one-to-one matches between cells, see Fig.~\ref{fig:FGW_modality_translation_cond_density}.

\begin{remark}[Deterministic limit as $\varepsilon \to 0$]
\label{rem:deterministic-limit}
When the unregularized OT coupling is induced by a unique Monge map $T^\star$, the entropic conditionals $\pi^\star_\varepsilon(\cdot \mid \*x)$ collapse to $\delta_{T^\star(\*x)}$ as $\varepsilon \to 0$, and the conditional mean map $T_\varepsilon$ converges to $T^\star$. In this regime, GENOT reduces to learning a deterministic transport---recovering the setting of Chapters~\ref{chap:monge-gap} and~\ref{chap:unbalanced-monge}. In the Gromov--Wasserstein case, entropic GW couplings converge to GW-optimal couplings as $\varepsilon \to 0$~\citep{zhang2023gromovwasserstein}, but the limit need not be deterministic without additional uniqueness assumptions. See Appendix~\ref{app:deterministic-limit} for the formal statement.
\end{remark}

\subsection{U-GENOT: Extension to the Unbalanced Setting}
\label{subsec:extension-unbalanced}

\textbf{Re-Balancing the UOT Problems.} In its standard form, GENOT respects marginal constraints, so it cannot directly handle unbalanced formulations~\eqref{eq:bg-unbalanced-ot} or~\eqref{eq:bg-unbalanced-gw}. In Chapter~\ref{chap:unbalanced-monge}, we showed that the unbalanced Kantorovich problem can be reduced to a balanced one between optimally reweighted measures (Theorem~\ref{prop:rebalancing-monge-problem}), and leveraged this principle to learn unbalanced \emph{Monge maps} via a modular reweighting procedure (Algorithm~\ref{alg:unbalanced-monge-maps}). Here, we generalize this rebalancing principle beyond the Monge map setting: we extend it to \emph{entropic} OT couplings (linear), to \emph{quadratic} entropic OT (Gromov--Wasserstein), and, in Section~\ref{subsec:fused-genot}, to fused formulations. This allows U-GENOT to learn unbalanced stochastic couplings---not just deterministic maps---for all three families of OT problems.

\begin{restatable}
[Entropic rebalancing for linear and quadratic OT]
{proposition}{PropRebalance}
\label{prop:re-balance-eot-problems}
Let $\pi^\star_{\varepsilon, \tau}$ be an unbalanced EOT coupling, solution of~\eqref{eq:bg-unbalanced-ot} or~\eqref{eq:bg-unbalanced-gw} between $\mu \in \+M^+(\+X)$ and $\nu \in \+M^+(\+Y)$, and write $\tilde{\mu} = p_1 \sharp \pi^\star_{\varepsilon, \tau}$, $\tilde{\nu} = p_2 \sharp \pi^\star_{\varepsilon, \tau}$ for its marginals. As in Theorem~\ref{prop:rebalancing-monge-problem}, there exist reweighting functions $\eta : \+X \to \R^+$ and $\xi : \+Y \to \R^+$ such that $\tilde{\mu} = \eta \cdot \mu$ and $\tilde{\nu} = \xi \cdot \nu$, with $|\tilde{\mu}| = |\tilde{\nu}|$. The entropic extension states:
\begin{enumerate}
    \item \label{prop:re-balance-eot-problems-point-1} (Linear) $\pi^\star_{\varepsilon, \tau}$ solves the balanced entropic problem~\eqref{eq:bg-entropic-ot} between $\tilde{\mu}$ and $\tilde{\nu}$ with the same $\varepsilon$.
    \item \label{prop:re-balance-eot-problems-point-2} (Quadratic) Provided that $c_{\+X}$, $c_{\+Y}$ (or $- c_{\+X}$, $- c_{\+Y}$) are CPD kernels (see Def.~\ref{def:conditional-kernel}), $\pi^\star_{\varepsilon, \tau}$ solves the balanced entropic GW problem~\eqref{eq:bg-entropic-gw} between $\tilde{\mu}$ and $\tilde{\nu}$ with $\varepsilon' = m(\pi^\star_{\varepsilon, \tau})\,\varepsilon$, where $m(\pi^\star_{\varepsilon, \tau}) = \pi^\star_{\varepsilon, \tau}(\+X\times\+Y)$. 
\end{enumerate}
\end{restatable}

\begin{proof}[Proof sketch]
The linear case follows the same dual-potential argument as Theorem~\ref{prop:rebalancing-monge-problem}, adapted to the entropic setting via the Gibbs factorization of the optimal coupling.
The quadratic case additionally uses a linearization trick: the GW objective is linearized around the optimal coupling, reducing it to a linear entropic problem where the first point applies. This reduction requires the intra-domain costs to be conditionally positive definite kernels. See the appendix for the full proof.
\end{proof}

\textbf{Learning the Coupling and the Re-Weightings Simultaneously.} Thanks to Prop.~\ref{prop:re-balance-eot-problems}, we aim to [i] learn a balanced EOT coupling between $\tilde{\mu}$ and $\tilde{\nu}$ along with [ii] the re-weighting functions $\eta,\xi$. Learning them is desirable since they model the creation and destruction of mass. 
We do both simultaneously by adapting the GENOT procedure. Formally, we seek to optimize:
The unbalanced extension adds a KL reweighting fitting term to the GENOT loss (Definition~\ref{def:genot-loss}).
\begin{definition}[U-GENOT loss]
\label{def:u-genot-loss}
The \emph{U-GENOT loss} combines the flow matching objective [i] with a KL reweighting fitting term [ii]:
\begin{equation}
\label{eq:u-genot-matching-loss} 
\begin{split}
\mathcal{L}_\mathrm{U\textrm{-}GENOT}(\theta) 
& = \,
 \mathbb{E}_{t, Z \sim \rho, (X,Y) \sim \pi^\star_{\varepsilon,\tau}}
[\|v_{t,\theta}\left([Z,Y]_t | X \right) - (Y - Z)\|_2^2]
\,\,\textrm{[i]}
\\ 
& + \mathbb{E}_{X\sim\mu}[D_{\mathrm{KL}}(\eta(X)\|\eta_\theta(X))] 
+ \mathbb{E}_{Y\sim\nu}[D_{\mathrm{KL}}(\xi(Y)\|\xi_\theta(Y))], 
\,\,\,\,\,\,\,\,\,\,\,\quad \textrm{[ii]}
\end{split}
\end{equation}
\end{definition}

where $\eta_\theta,\xi_\theta$ are positive neural re-weighting functions and $D_{\mathrm{KL}}$ is the generalized scalar divergence in~\eqref{eq:reweighting-kl}, with the target weight as its first argument. Crucially, similar to (balanced) GENOT, we only need to estimate a discrete unbalanced EOT coupling $\pi_{\varepsilon, \tau}^n$ using samples $X_1, \dots, X_n \sim \mu$ and $Y_1, \dots, Y_n \sim \nu$ to compute the two components, [i] and [ii], of the U-GENOT loss. The discrete unbalanced solver provides a consistent estimate of the reweighting functions at each sample point.

\begin{restatable}
[Pointwise estimation of re-weighting functions.]
{proposition}{PropEstimate}
\label{prop:estimate-re-weightings}
Let $\pi_{\varepsilon,\tau}^n = \sum_{i,j}\*P_{\varepsilon, \tau}^{i,j}\delta_{(X_i, Y_j)}$, solution to~\eqref{eq:bg-unbalanced-ot} between empirical counterparts of $\mu$ and $\nu$. Let $\*a = \*P_{\varepsilon,\tau} \*1_n$ and $\*b = \*P_{\varepsilon,\tau}^\top\*1_n$ its marginals weights.
Then, almost surely, $n\,a_i \to \eta(X_i)$ and $n\,b_i \to \xi(Y_i)$.

\end{restatable}

\begin{proof}[Proof sketch]
The unbalanced Sinkhorn algorithm returns the coupling
\[
\*P_{\varepsilon,\tau} = \mathrm{diag}(\*u)\,\*K\,\mathrm{diag}(\*v), \qquad \*K = e^{-\*C/\varepsilon}.
\] Its marginal weights $a_i = \sum_j \*P^{i,j}_{\varepsilon,\tau}$ satisfy $a_i = u_i\,(\*K\*v)_i$, which discretizes the continuous reweighting $\eta(x) = \bar\phi(-f^\star(x)/\lambda)$ from \Cref{prop:re-balance-eot-problems}. As $n\to\infty$, the empirical coupling $\pi^n_{\varepsilon,\tau}$ converges to $\pi_{\varepsilon,\tau}$ (by~\citep{genevay2019sample} for entropic OT with fixed $\varepsilon > 0$), and its marginal densities converge pointwise to $\eta$ and $\xi$. Since the empirical measure assigns mass $1/n$ to each sample, rescaling by $n$ yields $n\,a_i \to \eta(X_i)$ and $n\,b_i \to \xi(Y_i)$ almost surely.
\end{proof}

Using Prop.~\ref{prop:re-balance-eot-problems}, $\hat{\pi}_{\varepsilon,\tau}^n$ is a balanced EOT coupling between its marginals, which are empirical approximations of $\tilde{\mu}$ and $\tilde{\nu}$. Hence, we estimate the first term [i] of the loss as we do in the balanced case by sampling from the discrete coupling. Furthermore, Prop.\ref{prop:estimate-re-weightings} highlights that the estimation of $\hat{\pi}_{\varepsilon,\tau}^n$ also provides a consistent estimate of the re-weighting function evaluations at each $X_i$ and $Y_i$. This enables estimating the second term [ii]. Therefore, switching from GENOT to U-GENOT simply involves using an unbalanced solver instead of a balanced one, and fitting the neural re-weighting functions to the marginal weights of the estimated discrete coupling with $D_{\mathrm{KL}}$, using the same target-first convention for linear, quadratic, and fused costs. 
We detail our procedure in Alg.~\ref{alg:u-genot-main}, showing the additional steps w.r.t.\ GENOT in \teal{teal}.

\subsection{Combining Linear and Quadratic OT}
\label{subsec:fused-genot}

We show in \S~\ref{subsec:neural-entropic-balanced} and \S~\ref{subsec:extension-unbalanced} how to use GENOT to solve OT problems within the same space or across incomparable spaces.
When the source and target are only \textit{partially} incomparable---sharing some features but differing in modality-specific structure---we use the Fused Gromov--Wasserstein (FGW) formulation introduced in \Cref{subsec:bg-fgw}.
The entropic FGW problem~\eqref{eq:bg-fgw} with regularization $\varepsilon > 0$ always admits a minimizer (see Appendix~\ref{app:existence}), including in the unbalanced setting with tensorized KL penalties (\Cref{def:bg-tensorized-kl}).
\label{eq:entropic-fused-gromov-wasserstein-problem}%
\label{prop:existence-fused-eot}%

 \textbf{(U-)GENOT for the Fused Setting.} Whether in the balanced or unbalanced setting, we can use our method to learn a specific coupling as soon as it can be estimated from samples. We stress that the discrete solvers introduced by \citet{peyre2016gromov} and \citet{sejourne2023the-unbalanced-gromov} we use for~\eqref{eq:bg-entropic-gw} and~\eqref{eq:bg-unbalanced-gw}, respectively, are still applicable in the fused setting. As a result, we can approximate 
 solutions of~\eqref{eq:entropic-fused-gromov-wasserstein-problem} and its unbalanced counterpart with (U-)GENOT. To illustrate the learning outcome, take a solution $\pi^\star_\alpha$ of~\eqref{eq:entropic-fused-gromov-wasserstein-problem}. Learning $\pi^\star_\alpha$ with our method amounts to training vector fields that are conditioned on pairs of modalities from the source domain $v_{t,\theta}(\cdot, |\*u, \*x)$, to sample pairs of modalities from the target domain via the flow: $Z\sim\rho$, $\phi_1(Z|\*u,\*x) = (V, Y) \sim \pi^\star_{\alpha}(\cdot|\*u,\*x)$. The sampled modalities $(V, Y)$ (i) minimize transport cost quantified by $c$ along the feature (ii) while minimizing the distortion along the structural information quantified by $c_{\tilde{\+X}}$ and $c_{\tilde{\+Y}}$. In \S~\ref{subsec:genot_gw}, we use fused couplings to enhance the translation between different modalities of cells.

\begin{figure}[tbp]
\centering
\visualcaptionstyle
\includegraphics[width=\linewidth]{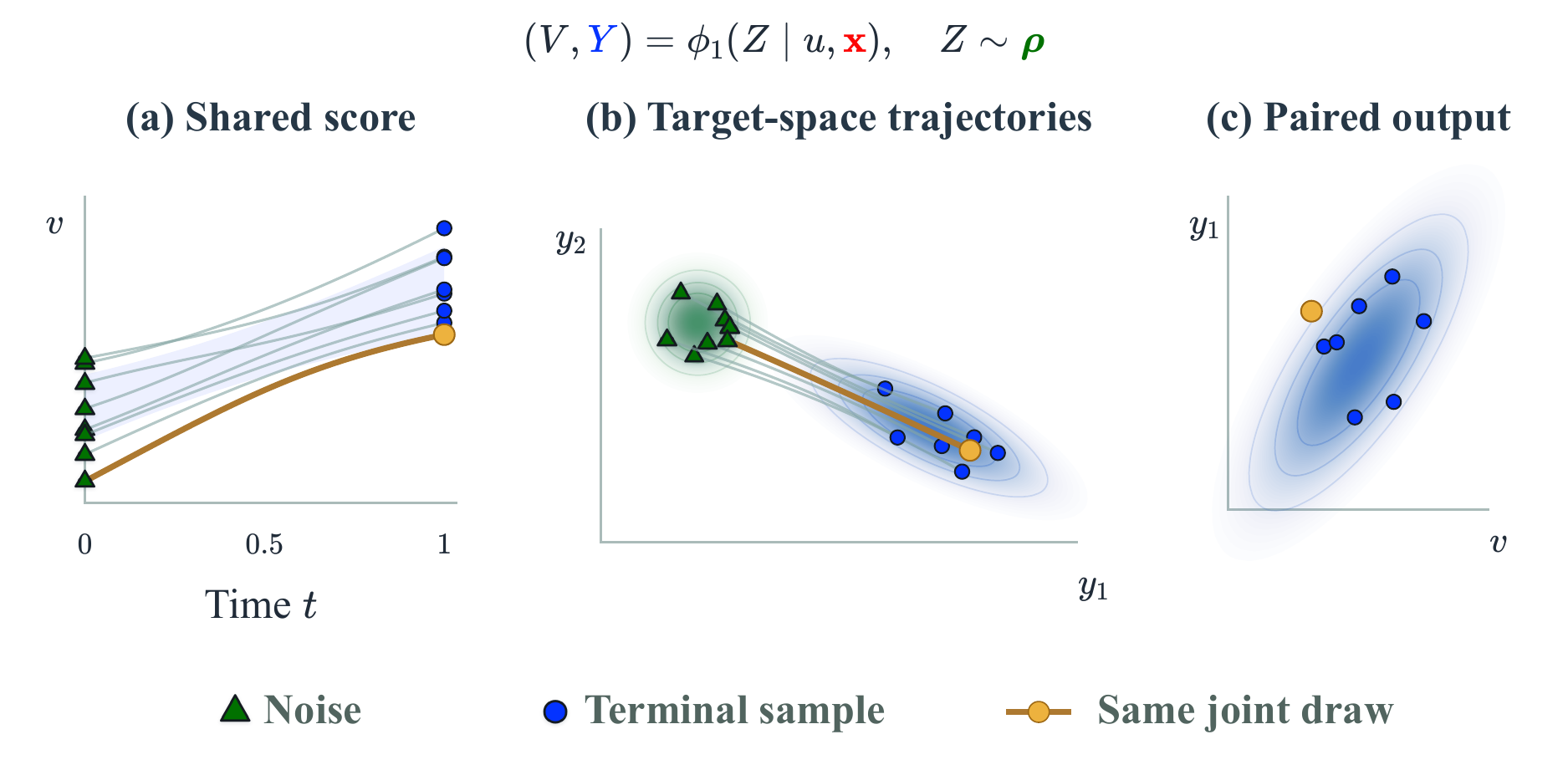}
\caption[Joint conditional generation of shared features and RNA profiles]{\textbf{Joint conditional flow in the fused setting.} For one fixed source pair $(u,\*x)$, a single noise vector $Z\sim\bm{\rho}$ generates $(V,Y)\in\R\times\R^2$. \textbf{(a)} The shared score as a function of flow time. \textbf{(b)} RNA projections of the same joint ODE paths. \textbf{(c)} Terminal pairs $(V,Y_1)$. Green marks the noise samples, blue the terminal samples, and gold the same draw throughout. Density shading and contours show the corresponding Gaussian marginals; the pale band in \textbf{(a)} spans one marginal standard deviation on either side of the mean at each time. The correlated Gaussian flow generates the two modalities jointly.}
\label{fig:visual-fused-flow}
\end{figure}

Figure~\ref{fig:visual-fused-flow} illustrates the joint sampling step: a single noise vector produces both $V$ and $Y$. Their separate visualizations are projections of the same conditional law, so independently sampling the two marginals would generally lose their dependence.

\begin{figure}[tbp]
\centering
\visualcaptionstyle
\includegraphics[width=\linewidth]{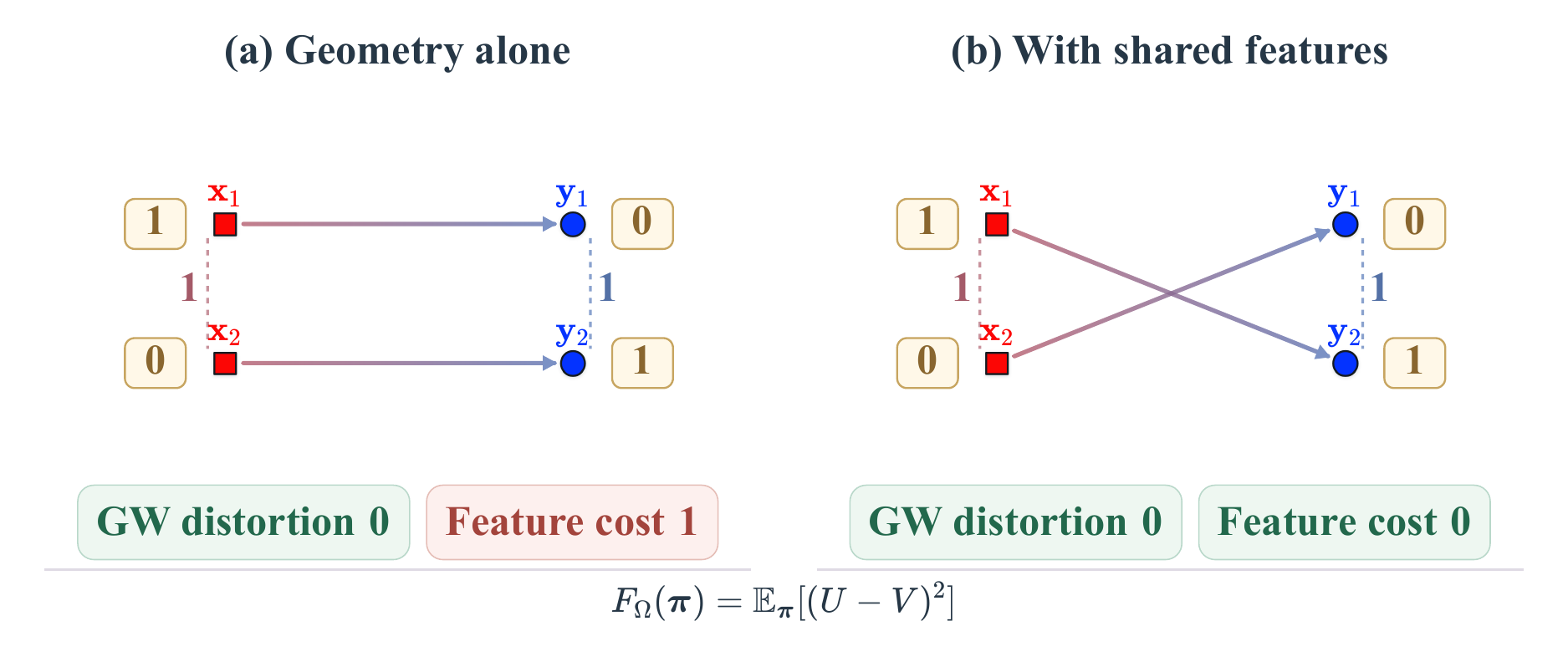}
\caption[Shared features distinguish structurally equivalent correspondences]{\textbf{Shared features resolve a geometric ambiguity.} Source and target each contain two equally weighted points with the same within-domain distance. Each point carries a binary shared score, $u_i$ in the source and $v_j$ in the target (gold labels). Both displayed deterministic couplings have zero structural distortion. The straight matching pairs unequal features and has mean squared feature cost $1$; the crossed matching pairs equal features and has cost $0$. A positive feature term therefore favors the latter among these two candidates.}
\label{fig:visual-fused-geometry}
\end{figure}

\begin{samepage}
The fused term serves as a tiebreaker when the pure GW objective admits multiple optimal couplings. Figure~\ref{fig:visual-fused-geometry} isolates this effect in a two-point example: two correspondences preserve the same structural distance, while the shared features distinguish them.\par
\end{samepage}

\begin{remark}[Benefits of the fused term]
\label{rem:fused-term-benefits}
Generally, unlike the linear EOT problem~\eqref{eq:bg-entropic-ot}, the solution $\pi^\star_\varepsilon$ to the quadratic EOT problem~\eqref{eq:bg-entropic-gw} is not unique (as discussed in \Cref{rem:bg-fgw-tiebreaker}). This is where adding a fused term helps, as it introduces more constraints. Intuitively, the fused term on additional features $\*u, \*v$ allows us to `select' an optimal GW coupling: we trade some GW optimality by choosing a coupling that not only minimizes the distortion of the structural information $\*x, \*y$, but also reduces the displacement cost, quantified by $c$, along the features $\*u, \*v$.
\end{remark}
Empirically, this significantly mitigates the issue of non-uniqueness in (pure) GW couplings. In \S~\ref{subsec:genot_gw}, we demonstrate that it enhances the stability of our procedure, particularly for single-cell data, as illustrated in Fig.~\ref{fig:joint_umap_both_spaces} and Fig.~\ref{fig:genot_variance}. On a related note, but independently of the addition of the fused term, we investigate in App.~\ref{app:genot_quadratic} other strategies to mitigate the non-uniqueness of the GW coupling. Notably, we show that using the geodesic distance on the data manifold as costs, instead of the squared Euclidean distance, helps address this issue on single-cell data. As an alternative, we also introduce an initialization scheme to bias the discrete GW solver to a specific solution based on the neural coupling obtained in the previous iteration (App.~\ref{app:genot_quadratic}). Yet, this approach renders GENOT non-simulation free.


\subsection{One algorithm to flexibly switch between neural OT problems}\label{subsec:genot-alg}
\begin{algorithm}[tbp]
\begin{algorithmic}[1]
\caption[U-GENOT algorithm]{\teal{U-}GENOT. Skip \teal{teal steps} for GENOT. \label{alg:u-genot-main}}
\STATE \textbf{Require parameters:} Batch size $n$; entropic regularization 
$\varepsilon$;  \textcolor{teal}{unbalancedness parameter $\tau$}; 
\textit{linear}, \textit{quadratic} or \textit{fused} discrete OT solver 
$\mathrm{Solver}_{\varepsilon,\teal{\tau}}$.
\STATE \textbf{Require network:} Time-dependent conditional velocity field $v_{t, 
\theta}(\cdot|\cdot) : \R^{q}\times \R^{p}\to\R^q$; 
\teal{re-weighting functions $\eta_\theta: \R^p\to (0,\infty)$, 
$\xi_\theta:\R^q \to (0,\infty)$.}
\FOR{$t = 1,\dots,T_\mathrm{iter}$}
    \STATE Sample $X_1,\dots,X_n\sim\mu$ and  $Y_1,\dots,Y_n \sim \nu$.
    \STATE \label{alg:call_to_discrete}
    $
    \*P_{\varepsilon,\teal{\tau}} \gets \mathrm{Solver}_{\varepsilon,\teal{\tau}} \left(
    \{X_i\}_{i=1}^n,
    \{Y_i\}_{i=1}^n
    \right) \in \R_+^{n \times n}$ (\Cref{alg:sinkhorn,alg:unbalanced-sinkhorn,alg:entropic-gw,alg:unbalanced-entropic-gw}). 
    \STATE \teal{$\*a \gets \*P_{\varepsilon,\tau}\mathrm{1}_n$ and $\*b \gets \*P_{\varepsilon,\tau}^\top\mathrm{1}_n$.}
    \STATE \label{alg:re_sampling} Sample $(i_1, j_1), ..., (i_n, j_n) \sim \*P_{\varepsilon,\tau}$.
    
    \STATE Sample $Z_1, ..., Z_n \sim \rho$ and  $T_1, ..., T_n \sim \mathcal{U}([0,1])$.
    \STATE $\begin{aligned}[t]
    \mathcal{L}(\theta) \gets{}&
    \sum_k\|v_{t,\theta}([Z_k,Y_{j_k}]_{T_k}|X_{i_k}) - (Y_{j_k} - Z_k)\|_2^2 \\
    &\teal{ {}+ \sum_{k=1}^n\bigl[D_{\mathrm{KL}}(n\*a_k\|\eta_\theta(X_k))+D_{\mathrm{KL}}(n\*b_k\|\xi_\theta(Y_k))\bigr]}.
    \end{aligned}$
    \STATE $\theta \gets \textrm{Update}(\theta, \tfrac{1}{n}\nabla\mathcal{L}(\theta))$.
\ENDFOR
\end{algorithmic}
\end{algorithm}

Single-cell genomics data is inherently noisy, due to biases incurred by sequencing protocols and the high sparsity of the measurements \citep{heumos2023best}. Thus, it is indispensable to flexibly switch between configurations of the problem setup. For example, it is often not clear whether the mass conservation constraint should be actually loosened (for example whether to allow for modeling cell death), or whether incorporating prior information for trajectory inference via the quadratic term (e.g. with spatial information \citep{klein2023mapping} or lineage barcoding \citep{lange2023mapping}) is beneficial. Similarly, trying different costs is crucial in single-cell genomics (\citep{demetci2022scot,huguet2022geodesic,klein2023mapping}). 
The GENOT formulation offers this flexibility by introducing only minor changes into the algorithm. We detail our procedure in Alg.~\ref{alg:u-genot-main}, showing the additional steps to switch from GENOT to  \teal{U-GENOT} in \teal{teal}. The stability of GW coupling selection and the effects of solver initialization are examined in Section~\ref{app:genot_quadratic}.

%% file: papers/genot_neurips/sections/related_work.tex
\section{Positioning within the literature}
\label{sec:genot-related-work}

The broader landscape of neural coupling methods, Schr\"odinger bridges, and flow matching is surveyed in the introduction.
Here we position GENOT relative to the most directly related approaches.

\textbf{Static vs.\ dynamic neural EOT.}
Existing methods for learning entropic OT couplings fall into two classes.
Static approaches solve the dual of~\eqref{eq:bg-entropic-ot} with neural networks~\citep{seguy2017large,genevay2018,daniels2021score,mokrov2023energy}, but can require costly Langevin sampling.
Dynamic approaches exploit the connection between EOT and Schr\"odinger bridges (see \Cref{rem:bg-schrodinger-bridge})~\citep{de2021diffusion,chen2021likelihood,vargas2021solving,gushchin2022entropic,shi2023diffusion,korotin2023light,tong2023simulation,tong2023conditional}, learning a stochastic process that bridges source and target.
GENOT differs fundamentally from both: it uses flow matching as a \emph{black box} to learn a flow from noise to each conditional $\pi^\star_\varepsilon(\cdot \mid x)$, rather than learning a single flow from $\mu$ to $\nu$.
This design has three key advantages:
it supports any cost function (not just the squared Euclidean),
it naturally handles different source and target dimensions ($p \ne q$),
and it directly approximates conditional distributions.
No prior neural method addresses the quadratic (Gromov--Wasserstein) or fused GW setting.

\textbf{Mini-batch bias.}
Training on mini-batches introduces estimation noise in the coupling.
The entropic setting mitigates this: for fixed $\varepsilon > 0$, statistical recovery rates for entropic costs, maps, and couplings~\citep{genevay2019sample,pooladian2021entropic,rigollet2022sample,wang2024neural} (see \Cref{thm:bg-entropic-sample,rem:bg-entropic-plan-sample}) have more favorable exponents in $n$ than their unregularized OT counterparts, even though the associated constants still depend on $\varepsilon$ and on the problem.
Computationally, larger $\varepsilon$ makes the GW problem more convex~\citep{rioux2023entropic}, improving solver reliability.

%% file: papers/genot_neurips/sections/metrics_general.tex

\section{Evaluation metrics}
\label{sec:genot-metrics}

Because GENOT learns stochastic maps, evaluation requires metrics that go beyond comparing point predictions.
We describe the general metrics used across experiments; single-cell specific metrics (TSI score, FOSCTTM) are detailed in \Cref{app:metrics_single_cell}.

Given labelled target samples $\{\*y_m\}_{m=1}^M$ partitioned into classes $\{\mathcal{T}_k\}_{k \in K}$, we classify each transported point by assigning it to its nearest neighbor's class via a 1-NN classifier $f_\textrm{1-NN}$, yielding a map $g = f_\textrm{1-NN} \circ T$ from source to target labels.
When the source admits a matching partition $\{\mathcal{S}_k\}_{k \in K}$, we form a confusion matrix and compute \emph{accuracy} as the fraction of correctly classified transitions.

To assess whether GENOT's uncertainty estimates are meaningful, we use a \emph{calibration score}: the Spearman rank correlation between per-class uncertainty and per-class error.
A score close to $1$ means the model is uncertain precisely where it makes mistakes.
Uncertainty is estimated via the \emph{cos-var} statistic~\citep{gayoso2022deep}:
$\textrm{cos-var}(\pi_\theta(\cdot | \mathbf{x})) = \operatorname{Var}_{Y \sim \pi_\theta(\cdot | \mathbf{x})}[\mathrm{cos}\text{-}\mathrm{sim}(Y, \mathbb{E}[Y])]$,
computed from $L$ samples of the learned conditional.

%% file: papers/genot_neurips/sections/experiements.tex
\section{Experiments}\label{sec:genot-experiments}

\begin{figure}[!htbp]
\centering
\visualcaptionstyle
\includegraphics[width=\linewidth]{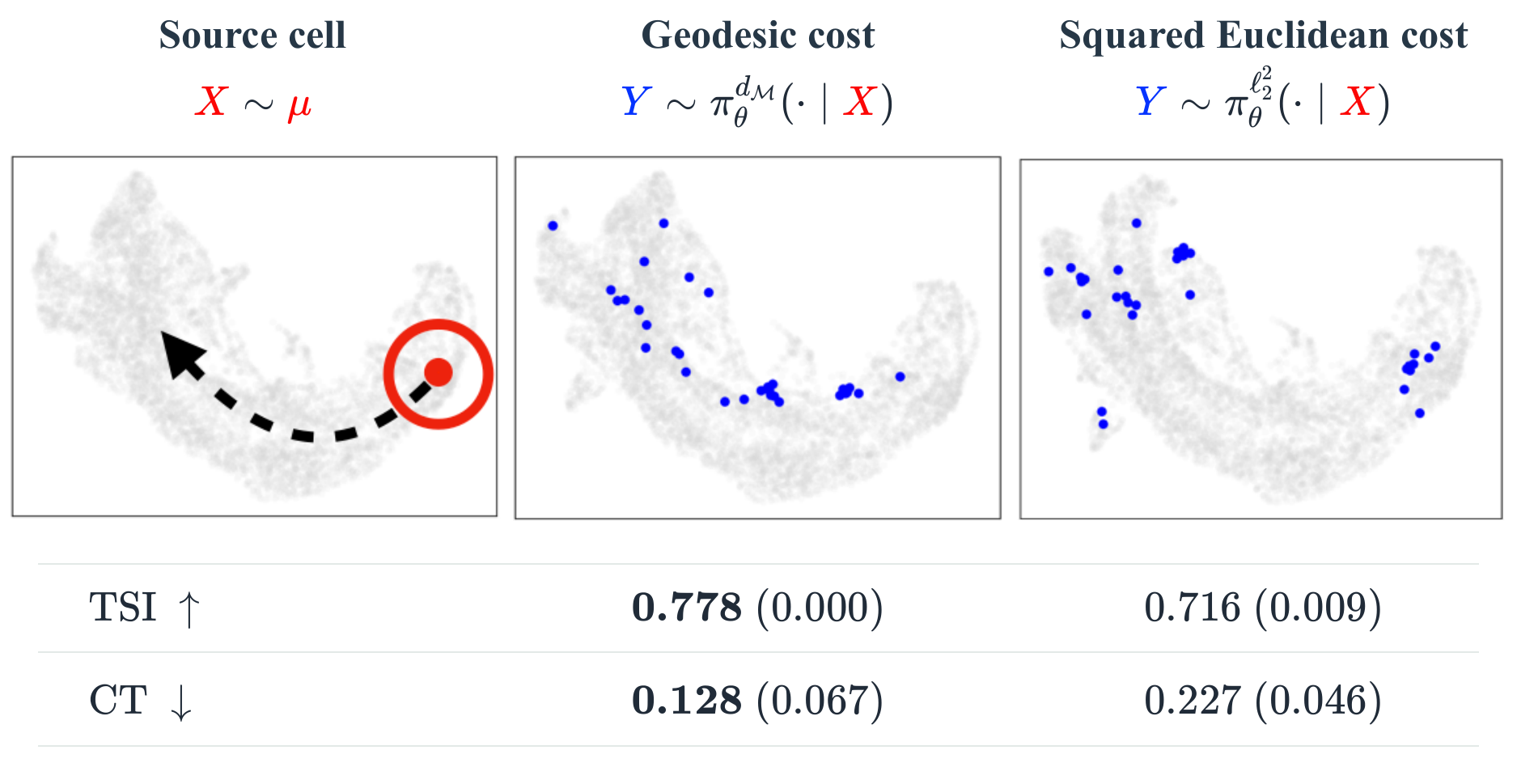}
\caption[Pancreas trajectories with geodesic and Euclidean costs]{\textbf{The transport cost changes the predicted pancreatic trajectories.} GENOT transports mouse pancreas cells from embryonic day 14.5 to day 15.5. The red source cell is highlighted over the UMAP of the observations. Blue points in the two following panels are generated from its conditional target distribution, using geodesic and squared Euclidean costs respectively. The terminal-state identification score (TSI, $\uparrow$) measures recovery of known terminal populations; the cell-transition error (CT, $\downarrow$) measures implausible direct transitions from early Ngn3 cells to terminal states. Arrows indicate the preferred direction of each metric. The values and parenthesized standard deviations reproduce the reported comparison.}
\label{fig:uncertainty_pancreas}
\end{figure}

\begin{figure}[!htbp]
\centering
\visualcaptionstyle
\includegraphics[width=.80\linewidth]{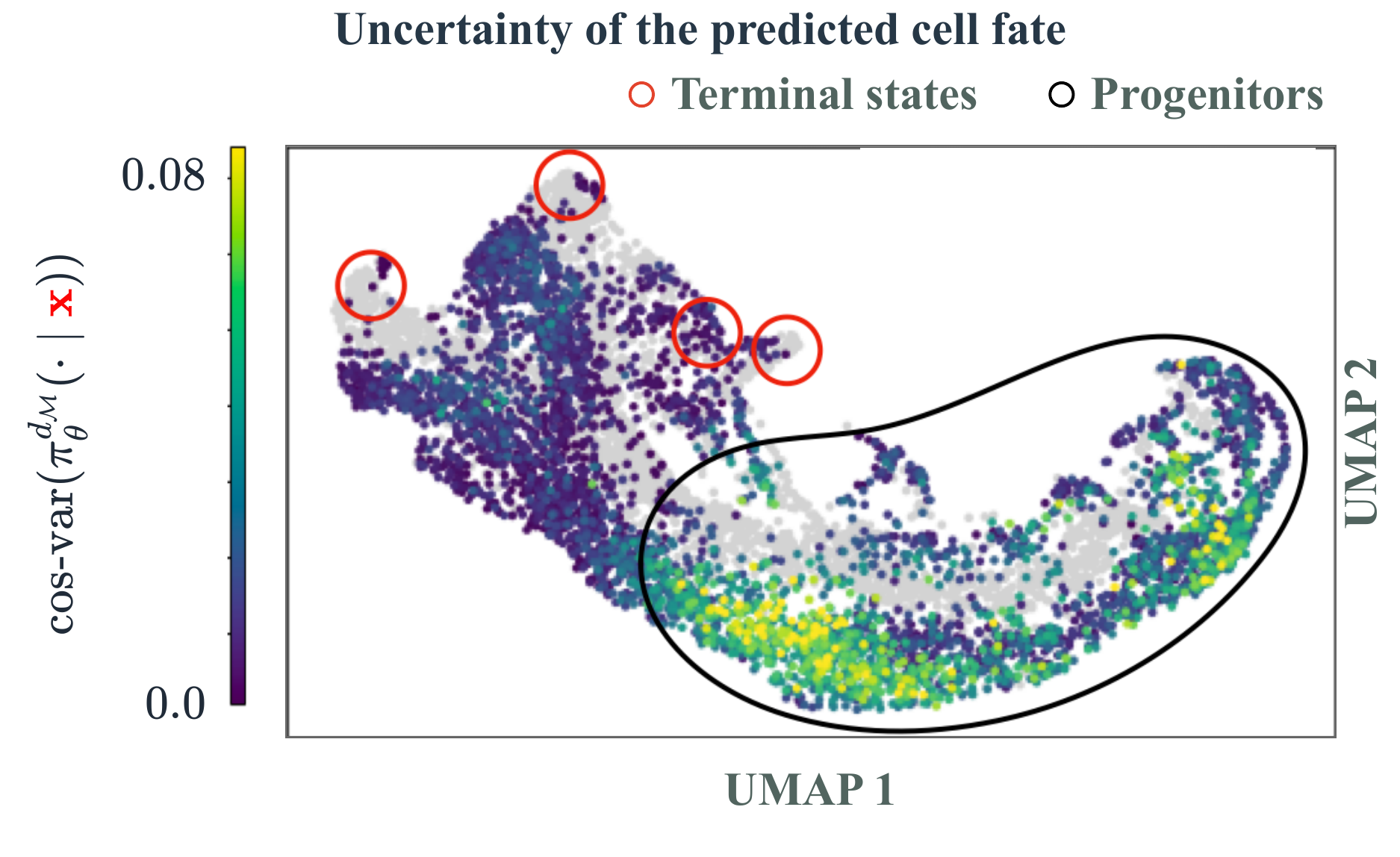}
\caption[Cell-level uncertainty in pancreatic trajectory prediction]{\textbf{Conditional uncertainty varies across developmental states.} GENOT predicts the day-15.5 target distribution for each day-14.5 pancreas cell using the geodesic cost. Source cells in this UMAP are colored by the variance of cosine similarity between conditional draws and their mean, estimated from 30 draws; target cells are gray. The color bar gives the uncertainty score, with larger values indicating more variable predicted outcomes. Red circles highlight terminal states and the black contour highlights progenitors, relating the predicted variability to developmental maturity.}
\label{fig:genot-pancreas-uncertainty}
\end{figure}

%
%

While there is no evidence that cells exactly evolve according to an entropic OT plan, leveraging OT is an established way to realign cells. We also evaluate the performance on simulated data in settings which closed-form solutions of the EOT coupling are available for.  Metrics and datasets are discussed in Section~\ref{app:metrics} and Section~\ref{app:datasets}, respectively. Further experimental details or results are reported in
Section~\ref{app:experiments}. Setups for baselines are listed in Section~\ref{app:competing_methods}. Implementation details can be found in Section~\ref{app:implementation}. We use \textbf{GENOT} for balanced transport and \textbf{U-GENOT} for its unbalanced extension. The transport formulation is specified by the task: OT~\eqref{eq:bg-entropic-ot}, GW~\eqref{eq:bg-entropic-gw}, or fused GW~\eqref{eq:entropic-fused-gromov-wasserstein-problem}.
Moreover, when using the \textbf{conditional mean} of a GENOT model, we add the 
\textbf{suffix CM}. 
We denote our learned neural couplings by $\pi_\theta$. 

\subsection{GENOT for modeling cell trajectories }\label{subsec:genot_k}


\textbf{GENOT on simulated data} We show that GENOT accurately computes EOT couplings using a recent benchmark \citep{gushchin2023building}.
Tab.~\ref{table:metrics_conditional_gaussian} shows that GENOT outperforms all baselines considered. These results are of particular significance since most of the baselines are tailored towards the specific task of solving (i) the linear EOT problem~\eqref{eq:bg-entropic-ot}, (ii) in the balanced setting (iii) with the $\ell_2^2$ cost. In contrast, GENOT applies more broadly: it supports flexible costs, unbalanced transport, and both linear and quadratic formulations (including across incomparable spaces). Going beyond the balanced problem, we show that U-GENOT learns meaningful unbalanced EOT couplings between Gaussians \citep{janati2020entropic} (Fig.~\ref{fig:unbalanced_eot}), which we visualize in Fig.~\ref{fig:1d_simulated_unbalanced_big}.

\textbf{GENOT learns the evolution of cells.}
Trajectory inference is a prominent task in single-cell biology. It is key to understand the development of cells from less mature to more mature cell states. In the following, we consider a dataset capturing gene expression of the developing mouse pancreas at embryonic days 14.5 (source) and 15.5 (target) \citep{bastidas2019comprehensive}. 
Using the geodesic distance on the data manifold $d_\+M$ as cost (\S~\ref{subsec:neural-entropic-balanced}) improves the learnt vector field compared to using the $\ell_2^2$ cost (TSI score in Fig.\ref{fig:uncertainty_pancreas}, \S~\ref{app:metrics_tsi}). The CT error measures to what extent cells follow the manifold (\S~\ref{app:metrics_cell_type_transition}, Fig.~\ref{fig:pancreas_transitions}), which is visually confirmed by samples of the conditional distribution (Fig.\ref{fig:uncertainty_pancreas}). These results support the need for a flexible choice of the cost function. As cells are known to evolve stochastically, we leverage GENOT's capability to generate samples from the conditional distribution to model non-deterministic trajectories.
We follow \citet{gayoso2022deep} for assessing the uncertainty of cell trajectories by computing 
$\mathrm{cos}\text{-}\mathrm{var}(\pi_\theta(\cdot | \mathbf{x})) = \operatorname{Var}_{Y \sim \pi_\theta(\cdot | \mathbf{x})}[\mathrm{cos}\text{-}\mathrm{sim}(Y, \mathbb{E}_{Y \sim \pi_\theta(\cdot | \mathbf{x})}[Y])]$ (\S~\ref{app:metrics_general}). We expect high uncertainty in cell types in early developmental stages and low variance in mature cell types. Indeed, Fig.~\ref{fig:genot-pancreas-uncertainty} and Fig.~\ref{fig:pancreas_uncertainty_suppl} show that the computed uncertainty is biologically meaningful.

\begin{figure}[!htbp]
\centering
\visualcaptionstyle
\includegraphics[width=.70\linewidth]{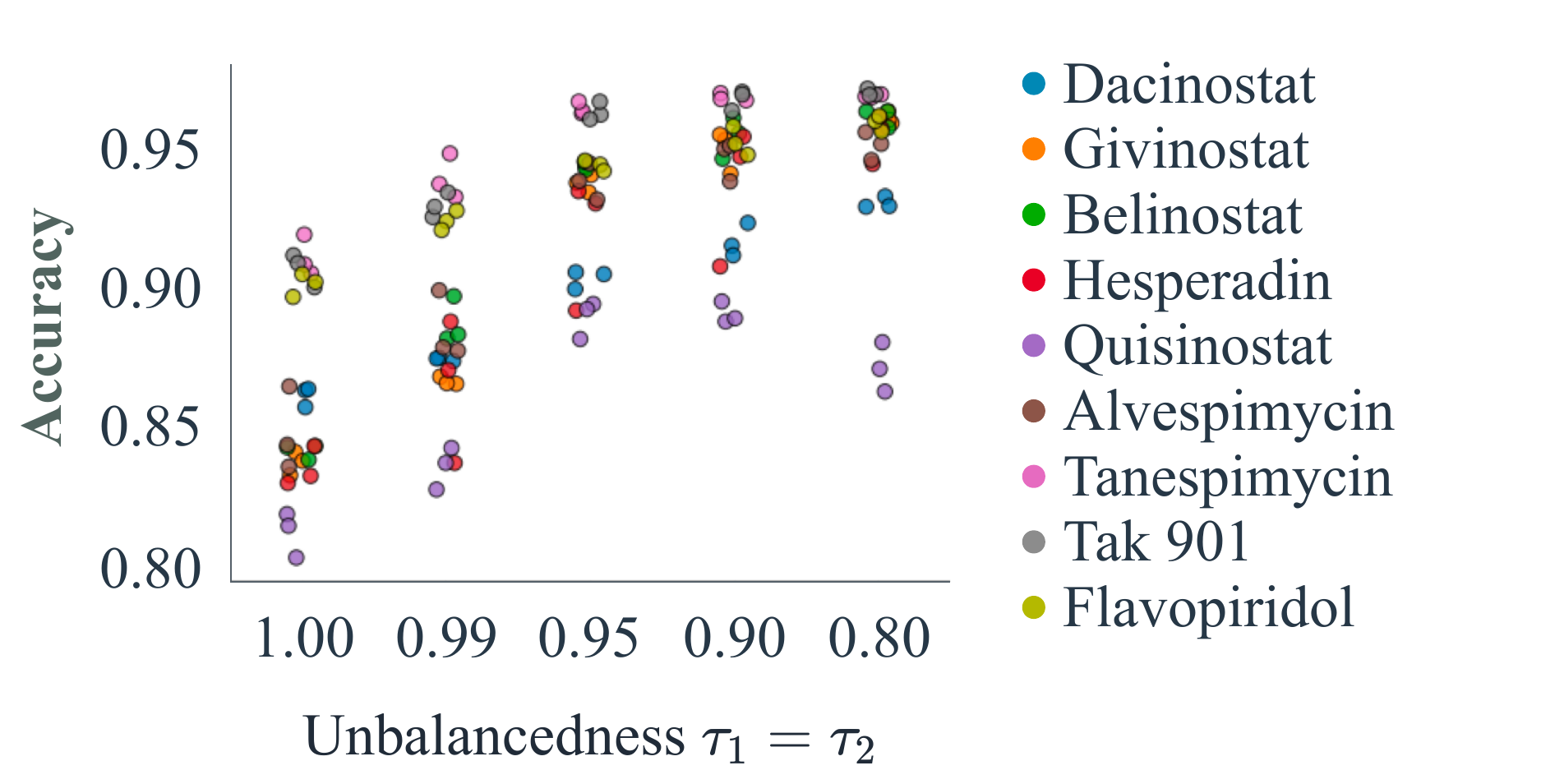}
\caption[Unbalanced GENOT perturbation accuracy across nine drugs]{\textbf{Relaxing mass balance improves cell-type consistency under perturbation.} U-GENOT predicts responses to nine cancer drugs while varying $\tau=\tau_1=\tau_2$. Accuracy measures preservation of the known cell-line identity in generated responses; higher values are better. Colors identify the drugs, and each setting is repeated three times. The horizontal axis runs from the balanced limit $\tau=1$ toward stronger marginal relaxation. Smaller $\tau$ allows the transport plan to reweight populations whose proportions differ before and after treatment.}
\label{fig:pert_gw_toy_combined}
\end{figure}

\textbf{U-GENOT predicts single-cell responses to perturbations.}
Neural OT has been successfully applied to 
model cellular responses to perturbations using deterministic maps 
\citep{bunne2021learning}. GENOT has the comparative advantage to model conditional distributions, allowing for uncertainty quantification. 
We consider single cell RNA-seq data measuring the response of cells to 163 cancer drugs \citep{srivatsan2020massively}. Each drug has been applied to a population of cells that can be partitioned into 3 different cell types. The source (resp.\ target) distribution consists of cells before (resp. after) drug application. While there is no ground truth in the matching between unperturbed and perturbed cells due to the destructive nature of sequencing technologies (hence the need for realignment), we know 
which unperturbed subset of cells is supposed to be mapped to which perturbed subset of cells. We 
use this to define an accuracy metric (see Section~\ref{app:metrics_cell_type_transition}), while we assess the uncertainty of the prediction using $\mathrm{cos}\text{-}\mathrm{var}$. Fig.~\ref{fig:perturbation_calibration} shows that for 117 out of 163 drugs, the model is perfectly
calibrated (see Section~\ref{app:calibration_score}), while it yields a negative correlation between error and uncertainty only for one drug.
We can improve the generation of cells by accounting for class imbalances between different cell types using U-GENOT. These imbalances might occur due to biases in the experimental setup or due to cell death \citep{srivatsan2020massively}. Indeed, Fig.~\ref{fig:pert_gw_toy_combined} shows that allowing for mass variation increases accuracy for nine different cancer drugs, selected as they are known to have a strong effect. Fig. \ref{fig:dacinostat} and \ref{fig:tanespimycin} confirm the benefit of unbalanced transport visually.

\begin{figure}[!htbp]
\centering
\visualcaptionstyle
\includegraphics[width=\linewidth]{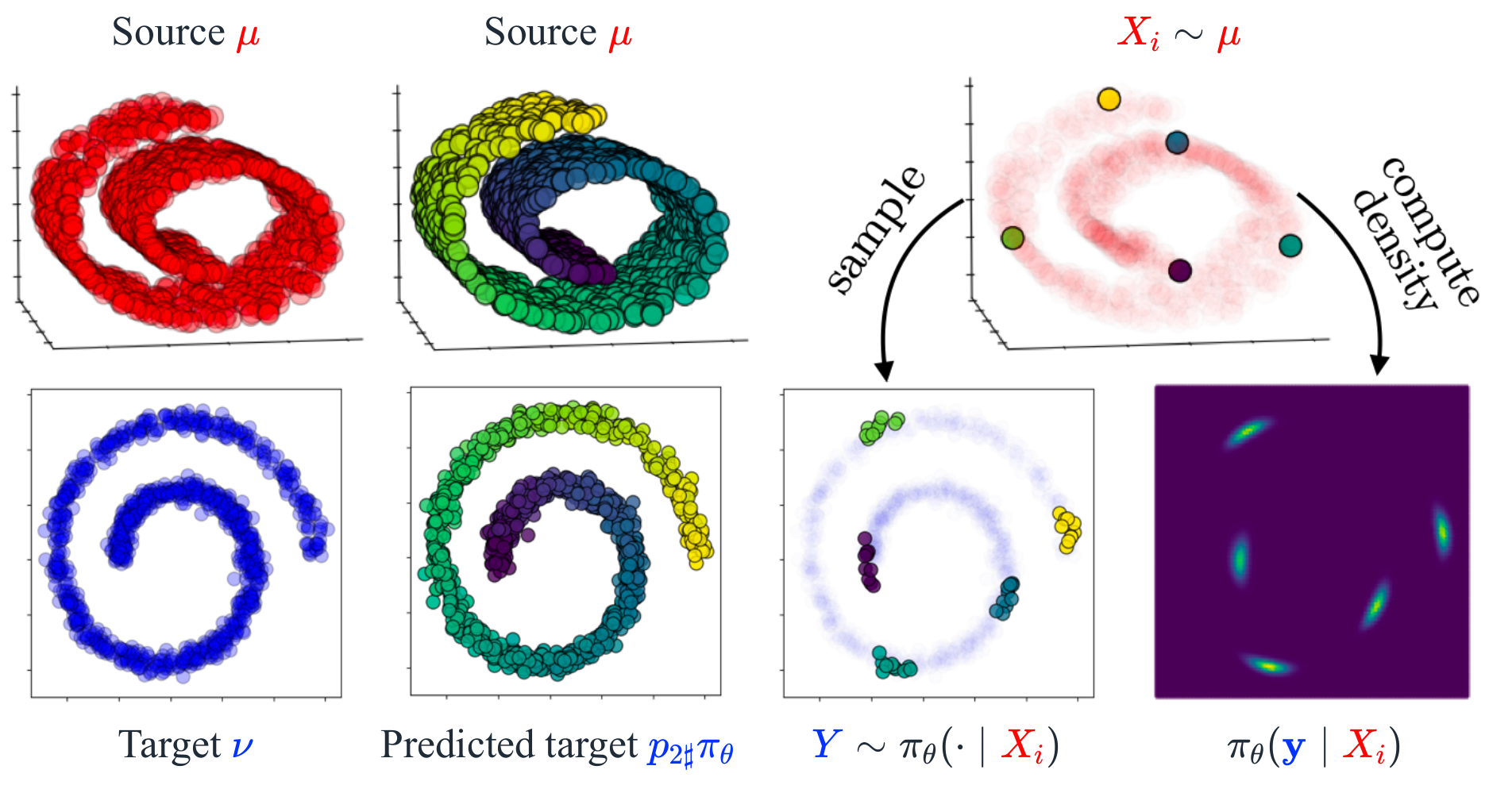}
\caption[GENOT transports a Swiss roll to a spiral]{\textbf{Learning transport across different ambient dimensions.} GENOT maps a three-dimensional Swiss roll to a two-dimensional spiral with $\varepsilon=0.01$. The left column shows the source and target observations. In the middle column, matching colors follow source regions into the predicted target distribution. On the right, selected source points and their generated conditional samples use corresponding colors; the adjacent density image displays the conditional target densities. The views distinguish population-level alignment from the conditional prediction associated with an individual source input.}
\label{fig:genot-swiss-roll}
\end{figure}

\subsection{GENOT for Quadratic EOT Problems}
\label{subsec:genot_gw}

As discussed earlier, quadratic OT problems are of particular interest in single-cell genomics. Here, we focus on the task of aligning different cellular modalities, which is necessary as most sequencing technologies are limited to measuring one modality \citep{heumos2023best}. Yet, there exist few protocols measuring two modalities simultaneously, thus allowing us to assess the alignment as the ground truth matching is known. We leverage this to assess the performance of GENOT with GW on the task of translating cells from ATAC-seq to RNA-seq, and also propose a novel way to improve the alignment using GENOT with fused GW. Before, we demonstrate the task of mapping across incomparable spaces on simulated data.

\textbf{GENOT and U-GENOT on simulated data.} To visualize the problem of quadratic OT, we transport a Swiss roll in $\R^3$ to a spiral in $\R^2$. Fig. \ref{fig:genot-swiss-roll} shows that GENOT successfully mimics an isometric alignment. Here, we set $\varepsilon=0.01$ and investigate its influence in more detail in Fig.~\ref{fig:gw_toy_data_eps}. To quantitatively assess the performance of GENOT and U-GENOT, we compute (unbalanced) entropic OT plans between Gaussian distributions, which the closed form EOT plan is known for \citep{le2022entropic}. Fig.\ref{fig:gromov_eot_gaussian} and Fig.\ref{fig:unbalanced_gw_eot_gaussians} show that GENOT is able to meaningfully learn (un-)balanced entropic EOT plans for lower dimensions, but its performance decreases with increasing dimensionality.

\begin{figure}[!htbp]
\centering
\visualcaptionstyle
\includegraphics[width=.84\linewidth]{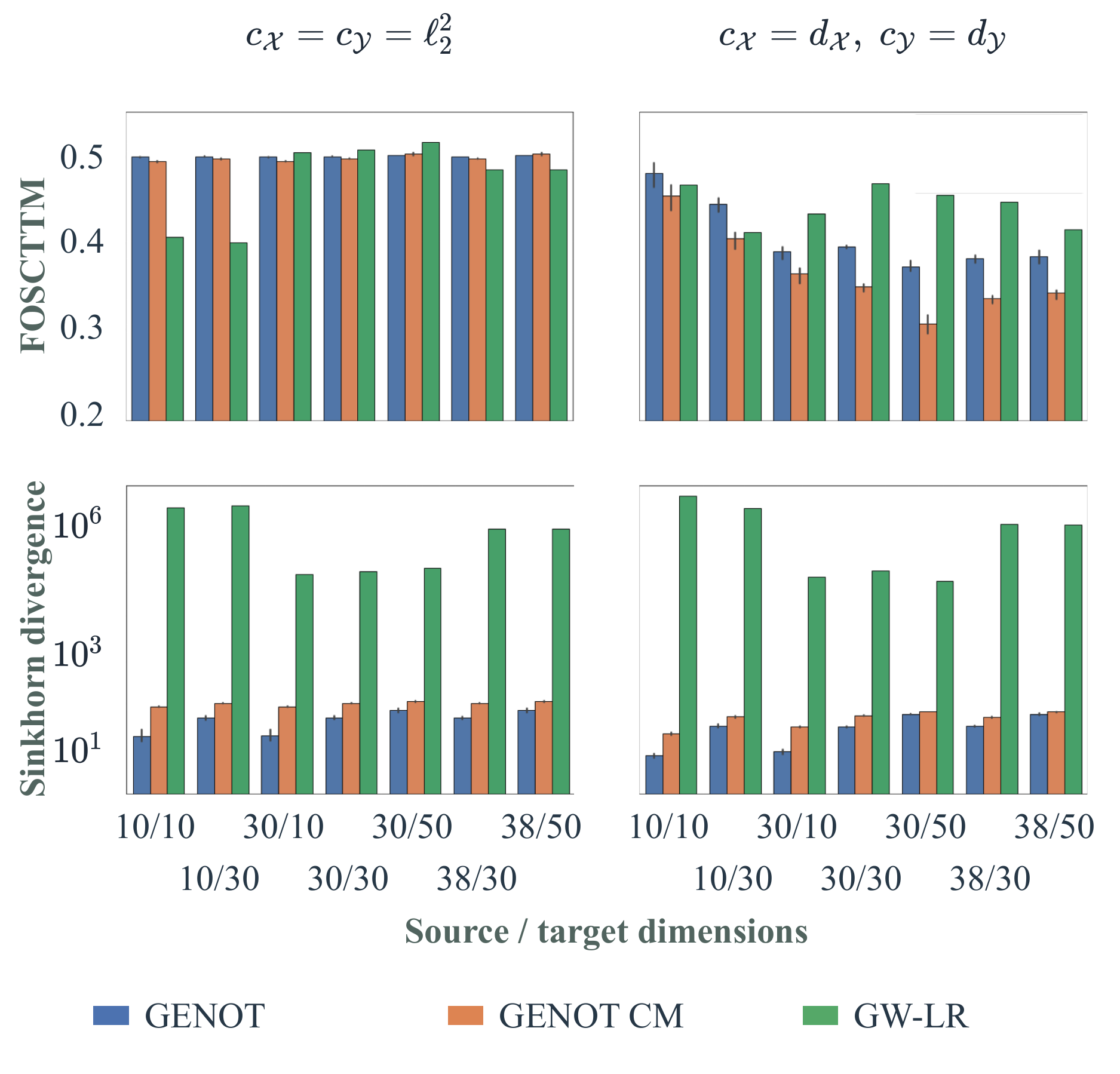}
\caption[GENOT modality translation across dimensions and costs]{\textbf{Distributional fit and cell-level alignment assess different aspects of modality translation.} GENOT and discrete Gromov--Wasserstein transport extended by linear regression (GW-LR) translate ATAC profiles into RNA profiles for the source/target dimension pairs indicated below the bars. GENOT CM uses the conditional mean as prediction. The top row reports FOSCTTM, which measures true-pair alignment; the bottom row reports Sinkhorn divergence from the observed target distribution, on a logarithmic scale. Lower values are better for both metrics. Columns compare squared Euclidean and geodesic within-domain costs. Bars and error bars report means and standard deviations over three runs.}
\label{fig:genot-modality-metrics}
\label{fig:GW_modality_translation}
\end{figure}

\textbf{GENOT translates modalities of single cells.}
We use GENOT to translate ATAC measurements (source) to gene expression space (target) on a bone marrow dataset \citep{luecken2021sandbox}. As both modalities were measured in the same cell, the true match of each cell is known for this specific dataset. We compare GENOT with discrete OT extended out-of-sample with linear regression (GW-LR, see Section~\ref{app:regression_discrete}). We assess the performance using (i) the FOSCTTM (``Fractions of Samples Closer to the True Match'', see Section~\ref{app:foscttm})
that measures the optimality of the learned coupling, and (ii) the Sinkhorn divergence~\citep{feydy2018interpolating} (\Cref{def:bg-sinkhorn-div}) between the predicted target and the target to assess distributional fitting. As in \S~\ref{subsec:genot_k}, we leverage GENOT's flexibility and use as intra-domains costs the geodesic distances on the source and target domain, namely $c_\+X=d_\+X$, $c_\+Y=d_\+Y$. 
We also estimate the EOT coupling for the $\ell_2^2$
cost for comparison. 
Results are shown in Fig.~\ref{fig:genot-modality-metrics}.
Regarding the FOSCTTM score, we see that (i) using geodesic costs is crucial in high dimensions and (ii) GW-LR is competitive in low dimensions but not for higher ones. 
Regarding distributional fitting, GENOT models outperform by orders of magnitude. 

\begin{figure}[!htbp]
\centering
\visualcaptionstyle
\includegraphics[width=\linewidth]{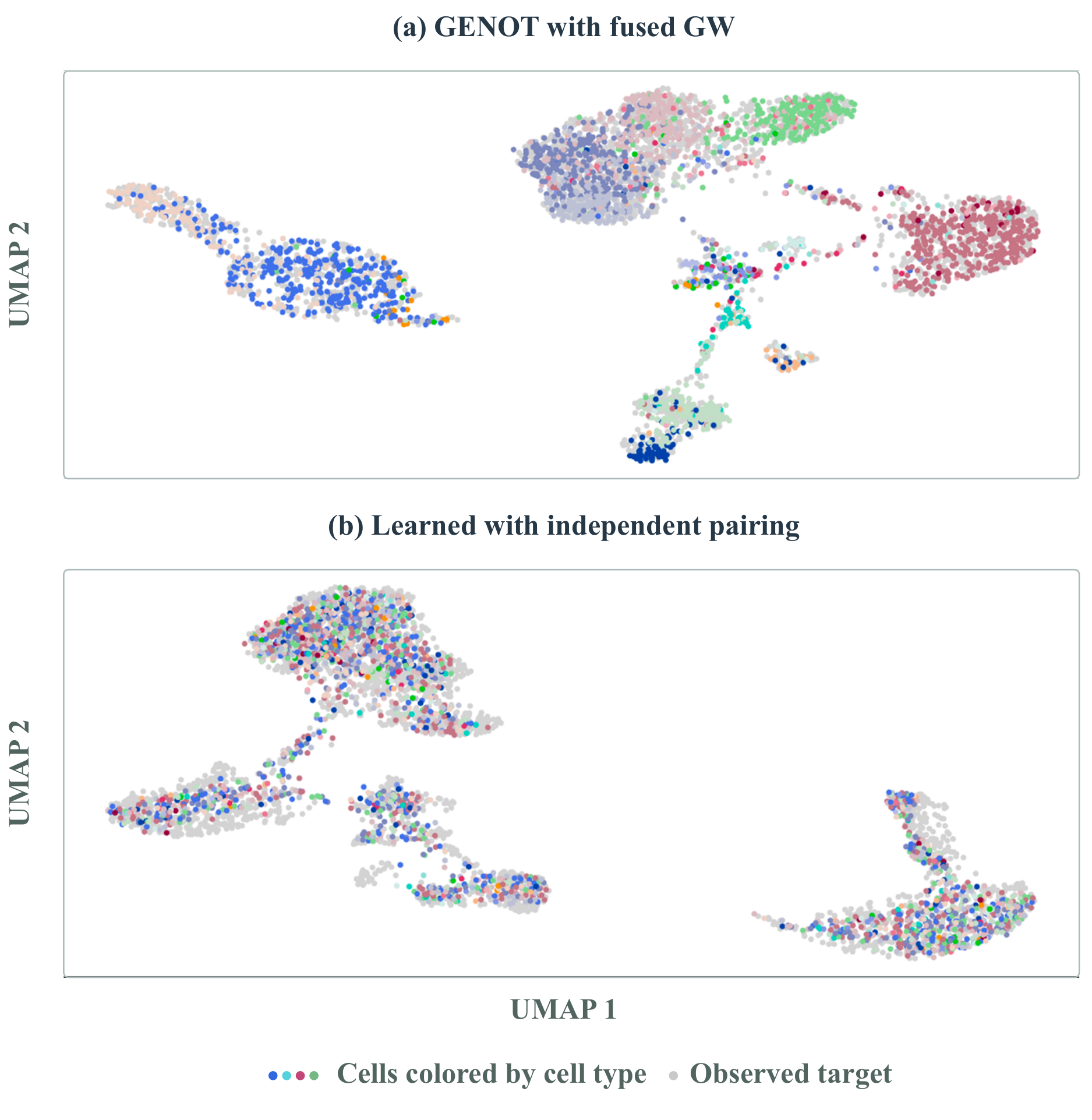}
\caption[Joint RNA-space UMAPs with fused and independent pairings]{\textbf{Shared features improve source-to-target correspondence.} Joint RNA-space UMAPs combine observed target cells in gray with generated cells colored by their source-cell type. The top panel uses GENOT trained with the fused coupling; the bottom panel uses independent batch-wise pairings. The same cell-type coloring is used in both panels. Coherent clusters in the top panel contrast with the mixing of cell types below: fitting the target marginal alone does not ensure that individual source populations are sent to the appropriate target populations.}
\label{fig:joint_umap_both_spaces}
\end{figure}

\textbf{GENOT with fused GW improves modality translation.} To enhance the performances attained by purely quadratic OT-based models, we introduce a novel method for translating between ATAC and RNA. We extend the idea of translating between cell modalitiies proposed by \citet{demetci2022scot} to the fused setting: We approximate RNA data from ATAC measurements using gene activity~\citep{stuart2021single}, and we further process the data using a conditional VAE~\citep{lopez2018deep} to reduce batch effects. This way, we construct a joint space $\Omega$. Following the notations in \S~\ref{subsec:fused-genot}, RNA (source $\*x \in \tilde{\+X}$) and ATAC (target $\*y \in \tilde{\+Y}$) carry the structural information, while features $\*u\in\Omega$ and $\*v\in\Omega$ are obtained from the VAE embedding. Fig.~\ref{fig:fgw_modality_translation_diff_alphas} shows that the additional linear penalty on the feature term helps to obtain a better alignment compared to GENOT with GW alone.
Fig.~\ref{fig:joint_umap_both_spaces} visualizes
the learned fused coupling compared to GENOT trained with batch-wise independent couplings. 
When aligning multiple cell modalities, the proportions of cell types in the two modalities often differ, which motivates unbalanced transport. We simulate this setting by removing cells belonging to certain cell types.
Tab.~\ref{table:unbalancedness_ugenot_fgw} shows that, in this unbalanced setting, U-GENOT with fused GW preserves high accuracy while learning meaningful rescaling functions.

%% file: chapters/06_gromov_monge_gap.tex
\chapter{Learning Disentangled Representations via Geometry Preservation}
\label{chap:gromov-monge-gap}

\begin{chapterattribution}
This chapter is based on: \citet{uscidda2025disentangledrepresentationlearninggromovmonge}, ``Disentangled Representation Learning with the Gromov--Monge Gap,'' ICLR 2025.
\end{chapterattribution}

\lettrine{T}{he preceding chapters} used optimal transport as a \emph{tool} for aligning and transporting distributions.
The Monge gap (Chapter~\ref{chap:monge-gap}) and its unbalanced extension (Chapter~\ref{chap:unbalanced-monge}) learn maps that transport one distribution to another; GENOT (Chapter~\ref{chap:genot}) learns stochastic couplings that align distributions across possibly incomparable spaces.
In each case, the OT formulation provides the objective, and the goal is a transport solution.

This chapter shifts perspective.
Rather than using OT to solve an alignment problem, we ask whether the \emph{geometry-preserving principle} that underlies Gromov--Wasserstein can serve as a stand-alone \emph{learning signal}---specifically, for unsupervised disentangled representation learning.

The motivation comes from a recent theoretical insight~\citep{horan2021when}: if an encoder mapping from data space to latent space is locally isometric (preserving distances and angles), then---under mild assumptions on the data-generative process---the learned representation is disentangled.
This suggests that \emph{geometry preservation is sufficient for disentanglement}, bypassing the need for supervision or explicit factor labels.

We address this by introducing the \emph{Gromov--Monge gap} (GMG), a regularizer that measures how far a map deviates from being \emph{optimally} geometry-preserving.
The key idea is to compare a map's pairwise-distance mismatch (its \emph{distortion}, formally defined in \Cref{sec:distortion-representation-learning}) against the best achievable mismatch for the same marginals (the Gromov--Wasserstein cost from \Cref{subsec:bg-gw}).
The GMG is zero when the map is as geometry-preserving as possible---not when it is perfectly isometric, but when no other map with the same output distribution does better.
This mirrors the structure of the Monge gap from Chapter~\ref{chap:monge-gap}: both gaps compare a map's cost against the optimal cost for the same marginals.

We prove that the GMG is weakly convex for common cost choices and can be efficiently estimated from samples using the entropic GW solver.
Integrated into VAE training as an encoder regularizer, the GMG consistently improves disentanglement metrics across four standard benchmarks, demonstrating that geometry preservation---formalized through the OT lens---provides a powerful inductive bias for representation learning.

\begin{remark}[Notation change]
\label{rem:gmg-notation}
To align with standard notation in the representation learning literature, this chapter uses $p$, $q$, $r$ for probability distributions (instead of $\mu$, $\nu$, $\rho$), $X$ for random data, $Z$ for latent variables, and $e_\phi$, $d_\theta$ for the encoder and decoder networks.
\end{remark}

\begin{remark}[Background on variational autoencoders]
\label{rem:gmg-vae}
A \emph{variational autoencoder} (VAE)~\citep{Kingma2014} defines a latent variable model $p_\theta(X, Z) = p(Z)\,p_\theta(X \mid Z)$, where $p(Z)$ is a prior (typically a standard Gaussian $\mathcal{N}(0, I)$), $p_\theta(X \mid Z)$ is a neural decoder that generates data from latent codes, and $q_\phi(Z \mid X)$ is a neural encoder that approximates the intractable posterior $p_\theta(Z \mid X)$.
Training maximizes the \emph{evidence lower bound} (ELBO) on the log-likelihood $\log p_\theta(X)$:
\begin{equation}
\label{eq:elbo}
\mathcal{L}_{\mathrm{ELBO}}(X; \theta, \phi) = \mathbb{E}_{Z \sim q_\phi(Z \mid X)}\bigl[\log p_\theta(X \mid Z)\bigr] - D_{\mathrm{KL}}\bigl(q_\phi(Z \mid X) \mid p(Z)\bigr).
\end{equation}
The first term is the \emph{reconstruction loss}: it encourages the decoder to faithfully reconstruct the input from the latent code.
The second term is the \emph{prior matching} (or regularization) loss: it pushes the encoder's approximate posterior toward the prior, ensuring the latent space has a regular structure.
In practice, the encoder outputs parameters of a Gaussian $q_\phi(Z \mid X) = \mathcal{N}(Z \mid \mu_\phi(X), \sigma_\phi^2(X))$, and the KL term admits a closed-form expression.
The $\beta$-VAE~\citep{higgins2017betavae} reweights the KL term by $\beta > 0$ to control the balance between reconstruction and prior matching.
\end{remark}

\begin{remark}[Disentangled representation learning]
\label{rem:gmg-disentanglement}
Disentangled representation learning~\citep{bengio2014representation,pmlr-v97-locatello19a,roth2023disentanglement} assumes data $X$ arises from independent latent factors $Z \sim p(Z)$ via a generative model $X \sim p(X \mid Z)$, where different coordinates of $Z$ correspond to interpretable factors of variation (e.g., shape, color, orientation).
The goal is to learn an encoder that recovers these factors from data.

The standard mechanism for achieving disentanglement in VAEs is \emph{prior matching}: using a factorized prior $p(Z) = \prod_k p(Z_k)$ and encouraging the aggregate posterior $q_\phi(Z) = \int q_\phi(Z \mid X)\,p_\textrm{data}(X)\,\diff X$ to match this prior via the KL term.
When $q_\phi(Z) \approx p(Z)$, the aggregate posterior inherits the independence structure of the prior, promoting disentanglement.
The $\beta$-VAE~\citep{higgins2017betavae} and $\beta$-TCVAE~\citep{chen2018betatcvae} strengthen this by upweighting the KL penalty.

While \citet{pmlr-v97-locatello19a} showed that unsupervised disentanglement is impossible in full generality, standard autoencoder architectures provide sufficient inductive bias to make it work in practice~\citep{rolinek2019vae_pca,zietlow2021demystifying}.
A key theoretical insight due to~\citet{horan2021when} explains why: if the encoder is a \emph{local isometry} (preserving distances and angles), the learned representation is disentangled under mild assumptions on the data-generative process.
This suggests that \emph{geometry preservation} can serve as a complementary signal to prior matching for encouraging disentanglement.
\end{remark}

\paragraph{From geometric regularization to the Gromov--Monge gap.}
Prior work has operationalized this geometric insight through Jacobian regularizers~\citep{lee2022regularized} or naive distortion penalties~\citep{nakagawa2023gromovwasserstein} that penalize the raw squared difference between pairwise distances before and after encoding.
However, this naive distortion (formally defined in \Cref{sec:distortion-representation-learning}) is problematic for two reasons.
First, it assumes that a perfectly geometry-preserving map exists, which is unrealistic when projecting from high-dimensional data space (e.g., $\R^{20{,}000}$) to a low-dimensional latent space (e.g., $\R^{10}$).
Second, when the distortion penalty is too strong, it directly conflicts with prior matching: the encoder cannot simultaneously match a factorized Gaussian prior \emph{and} preserve all pairwise distances from the data manifold.
The Gromov--Monge gap resolves this by \emph{debiasing} the distortion: it subtracts the best achievable distortion for the given marginals, penalizing only the \emph{excess} distortion above the optimal baseline.

\subimport{papers/gromov_monge_gap_iclr/}{sections/introduction.tex}
\subimport{papers/gromov_monge_gap_iclr/}{sections/background.tex}
\subimport{papers/gromov_monge_gap_iclr/}{sections/gromovgap.tex}
\subimport{papers/gromov_monge_gap_iclr/}{sections/dent.tex}
\subimport{papers/gromov_monge_gap_iclr/}{sections/related_work.tex}
\subimport{papers/gromov_monge_gap_iclr/}{sections/experiments.tex}

\par\medskip\noindent\textbf{Reproducibility and software.}
Appendix~\ref{app:gromov-monge-gap} provides proofs, weak-convexity analysis, and experimental details; \href{https://github.com/ExplainableML/GMG}{reproduction code is available online}.

%% file: papers/gromov_monge_gap_iclr/sections/introduction.tex

The key idea is to treat encoders or decoders as transport maps $T : \mathcal{X} \to \mathcal{Y}$ and leverage the Gromov--Monge paradigm to find mappings that preserve geometric features, such as scaled distances or angles, as much as possible.
Since fully preserving these features during the mapping from data to latent space is generally impossible, we introduce the Gromov--Monge gap (GMG), a regularizer that measures how far a map deviates from optimal geometry preservation and can be integrated into standard VAE training objectives.

The remainder of this chapter develops this framework.
We first introduce the notion of distortion and motivate why naive distortion regularization is insufficient, then define the GMG and analyze its properties (weak convexity, efficient estimation).
We describe how to integrate the GMG into disentangled representation learning and present experiments on four standard benchmarks, followed by results on scaling to higher resolutions and decoder-free disentanglement.

%% file: papers/gromov_monge_gap_iclr/sections/background.tex
\section{Distortion in representation learning}
\label{sec:gmg-background}
\label{sec:distortion-representation-learning}

We adopt the unified OT notation from \Cref{chap:ot-background} and the Gromov--Wasserstein and Gromov--Monge formulations introduced therein (\Cref{subsec:bg-gw}; see \Cref{def:bg-gromov-monge} and \Cref{def:bg-gw} in \Cref{chap:ot-background}).
This section introduces the notion of \emph{distortion} for a map, which is the key quantity that the Gromov--Monge gap regularizes.

\subsection{Formalizing distortion}
\label{sec:distortion}

Given an arbitrary map $T : \mathcal{X} \to \mathcal{Y}$, we consider how it can be learned to preserve predefined geometric features. In a VAE, $T$ may represent either the encoder $e_\phi$, which generates latent codes from the data, or the decoder $d_\theta$, which reconstructs the data from these codes. In the case of the encoder, $\mathcal{X}$ corresponds to the data, and $\mathcal{Y}$ is the latent space, while for the decoder, these roles are swapped.
A natural question is whether it suffices to regularize only one of these two maps.

\begin{proposition}[Equivalence of encoder and decoder geometry preservation]
\label{prop:encoder-decoder-equiv}
Assuming that $d_\theta$ perfectly reconstructs the data from the latents produced by $e_\phi$, i.e., $e_\phi \circ d_\theta = \mathrm{I}d$, the preservation of geometric features by either $e_\phi$ or $d_\theta$ becomes equivalent.
\end{proposition}

Therefore, in the following sections, we refer to $T$ as either the encoder or the decoder without loss of generality. 

We formalize the notion of a map that perfectly preserves the relational structure between points.

\begin{definition}[Geometry-preserving map]
\label{def:geom-preserving}
A map $T:\mathcal{X}\to\mathcal{Y}$ is \emph{geometry-preserving} with respect to cost functions $c_\mathcal{X} : \mathcal{X} \times \mathcal{X} \to \R$ and $c_\mathcal{Y} : \mathcal{Y} \times \mathcal{Y} \to \R$ if it preserves costs, that is, $c_\mathcal{X}(\mathbf{x}, \mathbf{x'}) = c_\mathcal{Y}(T(\mathbf{x}), T(\mathbf{x'}))$ for $\mathbf{x}, \mathbf{x'} \in \mathcal{X}$.
\end{definition}

In practice, two types of costs are often used:

\begin{itemize}

\item[\textbf{[i]}] \textbf{(Scaled) squared L2 distance}: $c_\+X(\*x, \*x') = \|\*x - \*x'\|_2^2$ and  $c_\+Y(\*y, \*y') = \alpha^2\| \*y - \*y' \|_2^2$, with $\alpha >0$. A map $T$ preserving $c_\+X,c_\+Y$ preserves the scaled distances between the points, i.e.\ it is a \textit{scaled isometry}. When $\alpha = 1$, we recover the standard definition of an \textit{isometry}.

\item[\textbf{[ii]}] \textbf{Cosine-Similarity}: $c_\+X(\*x, \*x') = \textrm{cos-sim}(\*x, \*x') \eqdef \langle \tfrac{\*x}{\|\*x\|_2}, \tfrac{\*x'}{\|\*x'\|_2} \rangle$ and $c_\+Y(\*y, \*y') = \textrm{cos-sim}(\*y, \*y')$ similarly. One has $\textrm{cos-sim}(\*x, \*x') = \cos(\theta_{\*x,\*x'})$ where $\theta_{\*x,\*x'}$ is the angle between $\*x$ and $\*x'$. A map $T$ preserving $c_\+X,c_\+Y$ then preserves the angles between the points, i.e.\ it is a \textit{conformal map}. Note that if $T$ is a (scaled) isometry, it is a conformal map.
\end{itemize}

We refer to these costs via $\mathbf{L2^2}$ for \textbf{[i]} with $\alpha=1$, $\mathbf{ScL2^2}$ for \textbf{[i]} with $\alpha\neq1$ and $\mathbf{Cos}$ for \textbf{[ii]}.
Introducing a reference distribution \( r \in \mathcal{P}(\mathcal{X}) \), weighting the areas of $\+X$ where we penalize deviations of $c_\+X(\*x, \*x')$ from $c_\+Y(T(\*x), T(\*x'))$, we can quantify this property using the following criterion:

\begin{definition}[Distortion]
The distortion (DST) of a map $T$, for cost functions $c_\+X,c_\+Y$ and reference distribution $r$, is defined as:
\begin{align}
\label{def:distortion}
\tag{\dst}
\mathcal{D}_r^{c_\+X,c_\+Y}(T) := \int_{\+X\times\+X} \tfrac{1}{2} (c_\+X(\*x,\*x') - c_\+Y(T(\*x), T(\*x')))^2 \diff r(\*x)\diff r(\*x')\,.
\end{align}
\end{definition}

$\mathcal{D}_r^{c_\+X,c_\+Y}(T)$ quantifies how much $T$ distorts geometric features encoded by $c_\+X,c_\+Y$ on the support of $r$, that is, when $\mathcal{D}_r^{c_\+X,c_\+Y}(T)=0$, one has $c_\+X(\*x, \*x') = c_\+Y(T(\*x), T(\*x'))$ for $\*x,\*x'\in\supp(r)$. 

\textbf{Distortion as a Loss for Representation Learning.} 
\citet{nakagawa2023gromovwasserstein} suggest promoting geometry preservation by regularizing the decoder $d_\theta$ using the \ref*{def:distortion}, with $\mathbf{ScL2^2}$ as costs, and the latent representation as reference distribution, namely $r = e_\phi \sharp p_\textrm{data}$. We translate their objective to the VAE setting adopted later in the paper. This results in:
\begin{equation}
\label{eq:beta-vae}
    \!\!\!\!\!\min_{\theta,\phi}\mathbb{E}_{X\sim p_\textrm{data}, Z\sim q_\phi(Z|X)}[\underbrace{-\log p_\theta(X|Z)}_{\textrm{(i) reconstruction}} + \underbrace{\beta D_{\text{KL}}(q_\phi(Z|X)||p(Z))}_{\textrm{(ii) prior matching}}] + \underbrace{\lambda\, \mathcal{D}_{r}^{c_\+X,c_\+Y}(d_\theta)}_{\textrm{(iii) geom.\ preservation}},  \quad\lambda > 0
\end{equation}
When the distortion of the decoder vanishes, the following characterization holds.

\begin{proposition}[Distortion-free condition]
\label{prop:distortion-free}
Given the choice of the costs ($\mathbf{ScL2^2}$), $d_\theta$ is distortion-free (i.e., $\mathcal{D}_{r}^{c_\+X,c_\+Y}(d_\theta) = 0$) if and only if it is a scaled isometry.
\end{proposition}

\begin{figure}[tbp]
\centering
\visualcaptionstyle
\includegraphics[width=\linewidth]{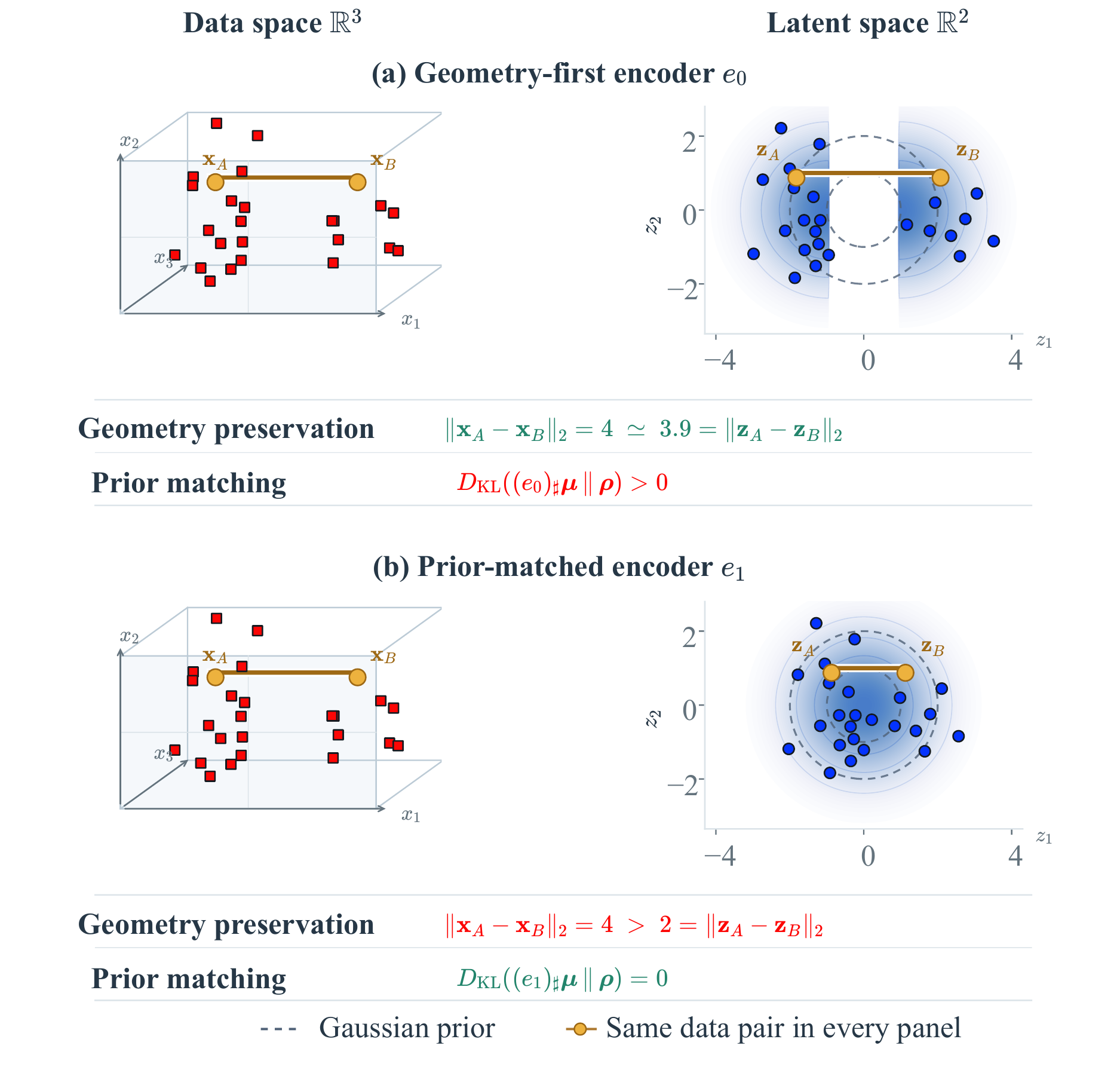}
\caption[Prior matching and distance preservation are distinct objectives]{\textbf{Matching a prior does not enforce distance preservation.} The two rows illustrate different mappings of the same three-dimensional data distribution $\bm{\mu}$ into a two-dimensional latent space with Gaussian prior $\bm{\rho}$. For readability, each panel displays the same subset of 24 samples. Gold points highlight the same data pair and its encoded images in every panel. \textbf{(a)} The mapping nearly preserves the highlighted distance, from $4$ to $3.9$, but the encoded distribution differs from the prior. \textbf{(b)} The encoded distribution matches the prior, while the highlighted distance contracts from $4$ to $2$. Blue shading represents the encoded density; dashed contours indicate the Gaussian prior. The tables contrast distance preservation with prior matching, using green for the nearly preserved distance or matched prior and red for the discrepancy. The displayed distances concern the highlighted pair. The KL divergence compares the aggregate encoded distribution $(e_i)_\sharp\bm{\mu}$ with $\bm{\rho}$.}
\label{fig:visual-prior-geometry}
\end{figure}

\textbf{Challenges arising from a mixed loss.}
Since a scaled isometry mapping the prior onto the data distribution may not exist, terms (ii) and (iii) cannot be simultaneously minimized to zero.
As discussed in the chapter introduction, a strong distortion penalty (iii) conflicts with prior matching (ii), degrading disentanglement.
Figure~\ref{fig:visual-prior-geometry} separates the two goals in a schematic example: approximately preserving a highlighted distance does not ensure a Gaussian encoded distribution, while exactly matching that distribution can contract distances between data points. Here prior matching refers to the aggregate encoded law, rather than the conditional KL penalty in Eq.~\ref{eq:beta-vae}.

The solution is to seek a map with \emph{minimal} distortion rather than zero distortion---a Gromov--Monge map (\Cref{def:bg-gromov-monge}).
The next section introduces the Gromov--Monge gap as a principled regularizer for this purpose.

%% file: papers/gromov_monge_gap_iclr/sections/gromovgap.tex
\section{Disentanglement with the Gromov-Monge gap}
\label{sec:method}

Building on these geometric preservation principles, we introduce in \S\ref{sec:to-the-gmg} the Gromov-Monge Gap (GMG), a regularizer that measures whether a map moves distributions while preserving geometric features as much as possible, i.e., minimizing distortion while fitting the marginal constraints.
\S\ref{subsec:gmg-estimation} then shows how the GMG can be efficiently computed from samples to be practically applicable in the VAE framework. This transitions into \S\ref{sec:properties} studying (weak) convexity properties of the GMG, as an operator. Finally, in \S\ref{sec:learning-with-the-gmg}, we describe how to integrate the GMG with disentangled representation learning objectives, effectively combining prior matching with geometric constraints. 





\subsection{An Efficient Gap Formulation for Distortion} 
\label{sec:to-the-gmg}

\begin{figure}[t]
    
   \includegraphics[width=1\linewidth]
   {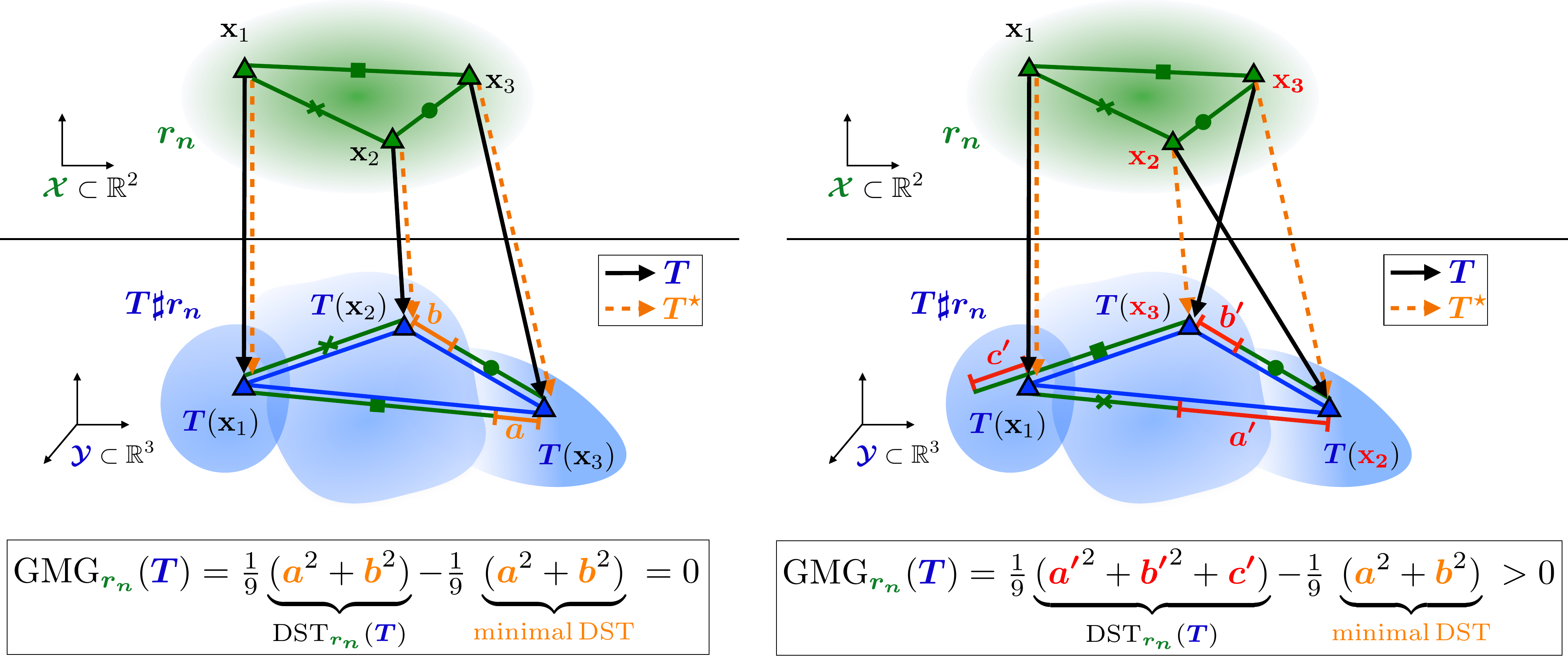}
   
   \caption[Sketch of the GMG for two maps]{Sketch of $\mathcal{GM}_{\EGGE{r_n}}^{c_\+X, c_\+Y}(\EBGE{T})$ for two different maps $\EBGE{T}$. We use a discrete reference distribution $\EGGE{r_n}$ on 3 points, and $c_\+X=c_\+Y=\|\cdot-\cdot\|_2$, hence measuring if $\EBGE{T}$ minimally distorts the distances. 
   On the left, $\EBGE{T}$ is the optimal map, $\EORG{T^\star}$, and maps the three points with minimal (yet non-zero) distortion, which is measured as the sum of the squared lengths of the orange segments. This results in $\mathcal{GM}_{\EGGE{r_n}}^{c_\+X, c_\+Y}(\EBGE{T}) = 0$. On the right, $\EBGE{T}$ swaps two points compared to $\EORG{T^\star}$—specifically, $\ERED{\*x_2}$ and $\ERED{\*x_3}$—causing a higher distortion than the minimal one, and measured as the sum of the squared lengths of the red segments. This results in $\mathcal{GM}_{\EGGE{r_n}}^{c_\+X, c_\+Y}(\EBGE{T}) > 0$, equal to the gap between these distortions.}
   
\label{fig:gmg-concept-figure}
\end{figure}

The Monge gap (Chapter~\ref{chap:monge-gap}) measures whether a map $T$ transports a reference distribution at the minimal displacement cost. Building on this concept, we replace ``displacement'' with ``distortion'' to introduce the Gromov-Monge gap, a regularizer that assesses whether a map $T$ transports a reference distribution at the minimal distortion cost.

\begin{definition}[Gromov-Monge gap]
The Gromov-Monge gap (GMG) of a map $T$, for cost functions $c_\+X,c_\+Y$ and reference distribution $r$, is defined as:
\vspace{1mm}
\begin{align}
\label{def:gromov-monge-gap}
\tag{\gmg}
\mathcal{GM}_r^{c_\+X, c_\+Y}(T) 
\eqdef \mathcal{D}_r^{c_\+X,c_\+Y}(T) - GW_{c_\+X, c_\+Y}(r, T\sharp r) 
\end{align}
\end{definition}
We recall from Eq.~\ref{eq:bg-gw} that $GW_{c_\+X, c_\+Y}(r, T\sharp r)$ represents the minimal distortion of $c_\+X,c_\+Y$ achievable when transporting $r$ to $T\sharp r$. Thus, the~\ref*{def:gromov-monge-gap} quantifies the difference between the distortion incurred when transporting $r$ to $T\sharp r$ via $T$, and this minimal distortion. Formally, when Prob.~\ref{eq:bg-gromov-monge} and  Prob.~\ref{eq:bg-gw} between $r$ and $T\sharp r$ are equivalent, the the~\ref*{def:gromov-monge-gap} is the suboptimality gap of $T$ in Prob.~\ref{eq:bg-gromov-monge}. This is the case, for example, when $r$ is a density and $c_\+X=c_\+Y=\langle\cdot,\cdot\rangle$~\citep{dumont2022existence} (see also \Cref{rem:bg-gm-existence}). Otherwise, the~\ref*{def:gromov-monge-gap} is the suboptimality gap of $\pi = (\mathrm{I}_d,T)\sharp r$ in Prob.~\ref{eq:bg-gw} between $r$ and $T\sharp r$. In light of this, it is a well-defined quantity and:

\begin{proposition}[Non-negativity and characterization of zero GMG]
\label{prop:gmg-nonneg}
$\mathcal{GM}_r^{c_\+X, c_\+Y}(T) \geq 0$ with equality if and only if $T$ is a Gromov-Monge map between $r$ and $T\sharp r$, i.e., $T$ moves $r$ with minimal (but possibly non-zero) distortion.
\end{proposition}
\begin{proof}[Proof sketch]
The coupling $\pi = (\mathrm{Id}, T)\sharp r$ is feasible for the GW problem between $r$ and $T\sharp r$, so $\mathcal{D}_r^{c_\+X,c_\+Y}(T) = \int D\,\diff(\pi\otimes\pi) \ge GW_{c_\+X,c_\+Y}(r, T\sharp r)$, giving $\mathcal{GM}_r^{c_\+X,c_\+Y}(T) \ge 0$.
Equality holds when $\pi$ is itself optimal for the GW problem, i.e., when $T$ is a Gromov--Monge map.
See Appendix~\ref{sec:gmg-equals-0} for details.
\end{proof}

In the special case where a zero-distortion map exists, the GMG reduces to the raw distortion.

\begin{proposition}[Equivalence of GMG and distortion]
\label{prop:gmg-equals-distortion}
When there exists a map \( U : \mathcal{X} \to \mathcal{Y} \) with \( U\sharp r = T\sharp r \) and \( \mathcal{D}_r^{c_\+X,c_\+Y}(U) = 0 \), then \( \mathcal{GM}_r^{c_\+X, c_\+Y}(T) = \mathcal{D}_r^{c_\+X,c_\+Y}(T) \).
\end{proposition}
\begin{proof}[Proof sketch]
The coupling $\pi = (\mathrm{Id}, U)\sharp r$ achieves zero GW cost between $r$ and $T\sharp r$, so $GW_{c_\+X,c_\+Y}(r, T\sharp r) = 0$.
The GMG then reduces to $\mathcal{D}_r^{c_\+X,c_\+Y}(T) - 0 = \mathcal{D}_r^{c_\+X,c_\+Y}(T)$.
\end{proof}

The following remark provides an intuitive interpretation of the GMG as a debiased version of the distortion.

\begin{remark}[GMG as debiased distortion]
\label{rem:gmg-debiased}
The~\ref*{def:gromov-monge-gap} functions as a \textit{debiased distortion}. It compares the distortion induced by \( T \) to a baseline distortion, defined as the minimal achievable distortion when transforming $r$ into $T\sharp r$. Thus, when transformation without distortion is achievable, this baseline becomes zero, and the \ref*{def:gromov-monge-gap} equals the distortion (Prop.~\ref{prop:gmg-equals-distortion}). Consequently, the \ref*{def:gromov-monge-gap} offers the optimal compromise: it avoids the over-penalization induced by the distortion when fully preserving \( c_{\+X}, c_{\+Y} \) is not feasible, yet it coincides with it when such full preservation is feasible. See Fig.~\ref{fig:gmg-concept-figure} for a simple illustration.
\end{remark}

\textbf{The Influence of the Reference Distribution.} 

Note that if $T$ transforms $r$ without distortion ($\mathcal{D}_r^{c_\+X,c_\+Y}(T) = 0$), it also applies distortion-free to any $s$ with $\supp(s) \subseteq \supp(r)$, since the distortion integrand is nonneg\-ative and the integral over a subset of the support can only be smaller.
\label{prop:dst-support-containment}%
This raises a question for the GMG: if $T$ maps $r$ with minimal distortion, does it similarly map $s$ with minimal distortion? We answer positively:

\begin{restatable}
{proposition}{PropMoreDoLess}
\label{prop:gmg-more-do-less}
    If $\mathcal{GM}_r^{c_\+X, c_\+Y}(T) = 0$, $\forall s \in \+P(\+X)$ s.t.\ $\supp(s) \subseteq \supp(r)$, one has $\mathcal{GM}_s^{c_\+X, c_\+Y}(T) = 0$.
\end{restatable}

\begin{proof}[Proof sketch]
The proof mirrors the Monge gap analogue (Prop.~\ref{prop:more-do-less}).
If $\mathcal{GM}_r^{c_\+X,c_\+Y}(T) = 0$, then $(\mathrm{Id}, T)\sharp r$ is an optimal GW coupling between $r$ and $T\sharp r$.
By \Cref{thm:bg-cyclical-monotonicity} (adapted to the linearized GW cost), its support is $\tilde{c}$-cyclically monotone.
Since $\supp(s) \subseteq \supp(r)$, the coupling $(\mathrm{Id}, T)\sharp s$ has support contained in that of $(\mathrm{Id}, T)\sharp r$, hence is also $\tilde{c}$-CM and therefore optimal for $s$.
See Appendix~\ref{sec:gmg-more-do-less} for the full proof.
\end{proof}

\subsection{Estimation and Computation from Samples}\label{subsec:gmg-estimation}

Having defined the GMG and established its theoretical properties at the population level, we now turn to the practical question: how to estimate and compute it from finite samples.
We use i.i.d.\ samples $X_1, \ldots, X_n \sim r$ and plug-in estimators.

\begin{definition}[Empirical Gromov--Monge gap]
\label{def:empirical-gmg}
In practice, we estimate Eq.~\eqref{def:distortion} and Eq.~\eqref{def:gromov-monge-gap} from samples $X_1, ..., X_n \sim r$. Given the empirical measure $\emp*r \eqdef \tfrac{1}{n} \sum_{i=1}^n \delta_{\*x_i}$, the plug-in estimators are
\begin{equation}
\begin{split}
\label{eq:distortion-estimator}
\mathcal{D}_{\emp*r}^{c_\+X,c_\+Y}(T) 
= 
\tfrac{1}{n^2}
\sum_{i,j=1}^n (c_\+X(\*x_i, \*x_j) - c_\+Y(T(\*x_i), T(\*x_j)))^2\,,
\end{split}
\end{equation}
and $\mathcal{GM}_{\emp*r}^{c_\+X, c_\+Y}(T) = \mathcal{D}_{\emp*r}^{c_\+X,c_\+Y}(T) - GW_{c_\+X, c_\+Y}(\emp*r, T \sharp \emp*r)$, where $T \sharp \emp*r = \frac{1}{n} \sum_{i=1}^n \delta_{T(\*x_i)}$.
\end{definition} 




\begin{algorithm}[tbp]
\caption[Computation of the entropic GMG]{\textsc{GMG}$(\*x_1,\dots,\*x_n, T, c_\+X, c_\+Y, \varepsilon)$.}
\label{algo:entropic-gmg}
\begin{algorithmic}[1]
    \State{\textbf{Require:} $\*x_1,\dots,\*x_n \sim r$; map $T$; intra-domain costs $c_\+X, c_\+Y$; entropic regularization $\varepsilon \geq 0$.}
    \State{$\*t_1,\dots,\*t_n \gets T(\*x_1),\dots,T(\*x_n)$. \Comment{\teal{$\mathcal{O}(n \cdot \mathrm{cost}(T))$}}}
    \State{$\*{C}_\+X\gets [c_\+X(\*x_i,\*x_{i'})]_{1\leq i,i'\leq n}$ \Comment{\teal{$\mathcal{O}(n^2 d_\+X)$}}}
    \State{$\*{C}_\+Y\gets [c_\+Y(\*t_j,\*t_{j'})]_{1\leq j,j'\leq n}$ \Comment{\teal{$\mathcal{O}(n^2 d_\+Y)$}}}
    \State{$\textsc{Dist} \gets \tfrac{1}{n^2}\sum_{i,i'} \tfrac{1}{2}(\*C_{\+X,ii'} - \*C_{\+Y,ii'})^2$ \Comment{distortion, \teal{$\mathcal{O}(n^2)$}}}
    \State{$\textsc{GW} \gets \texttt{EntropicGW}(\*C_\+X, \*C_\+Y, \varepsilon)$ (\Cref{alg:entropic-gw}) \Comment{\teal{$\mathcal{O}(n^3)$}; {\color{Teal}$\mathcal{O}(n^2(d_\+X+d_\+Y))$ for structured costs}}}
    \State{{\bfseries return}{ $\textsc{Dist} - \textsc{GW}$}}
\end{algorithmic}
\end{algorithm}

\subsubsection{Efficient and Stable Computation.} Computing the \ref*{def:gromov-monge-gap} requires solving a discrete GW problem between $r_n$ and $T\sharp r_n$ to get $GW_{c_\+X, c_\+Y}(\emp*r, T\sharp\emp*r)$. We compute this term using an entropic regularization $\varepsilon \geq 0$, as in \Cref{def:bg-entropic-gw}:

\begin{definition}[Entropic Gromov--Monge gap]
\label{def:entropic-gmg}
The \emph{entropic Gromov--Monge gap} replaces the exact GW term with its entropically regularized counterpart:
\begin{align}
\label{eq:entropic-gmg}
& \mathcal{GM}_{\emp*r,\varepsilon}^{c_\+X, c_\+Y}(T) \eqdef
 \mathcal{D}_{\emp*r}^{c_\+X,c_\+Y}(T)  - GW_{\varepsilon}(\emp*r, T \sharp \emp*r)\,.
\end{align}
Choosing $\varepsilon = 0$, we recover $\mathcal{GM}_{\emp*r,0}^{c_\+X, c_\+Y}(T) = \mathcal{GM}_{\emp*r}^{c_\+X, c_\+Y}(T)$. The entropic estimator preserves positivity: for $\varepsilon \geq 0$, $\mathcal{GM}_{r_n, \varepsilon}^{c_\+X, c_\+Y}(T) \geq 0$ (see~\ref{sec:positivity-entropic-estimator}).
\end{definition} We compute $GW_\varepsilon(\emp*r, T \sharp \emp*r)$ using \citet{peyre2016gromov}'s solver introduced in~\Cref{subsec:bg-entropic-gw}. We use the implementation provided by \texttt{ott-jax}~\citep{cuturi2022optimal}. 
In practice, we select \( \varepsilon \) based on (positive) statistics from the cost matrices \( \*C_\+X \),\( \*C_\+Y \). We define a scale \( \varepsilon_0 \) and set \( \varepsilon = \varepsilon_0 \cdot \texttt{stat}(\*C_\+X) \cdot \texttt{stat}(\*C_\+Y) \). Standard options for the statistic include \( \texttt{stat} \in \{\texttt{mean}, \texttt{max}, \texttt{std}\} \). This procedure is equivalent to running the entropic GW solver on the re-scaled cost matrices \( \*C_\+X/\texttt{stat}(\*C_\+X) \) and \( \*C_\+Y/\texttt{stat}(\*C_\+Y) \) with \( \varepsilon = \varepsilon_0 \); see App.~\ref{sec:rescaling-costs}. It is a common practical trick, initially suggested for stabilizing the Sinkhorn algorithm~\citep{cuturi2013sinkhorn}. 

\subsubsection{Computational Complexity.} For usual costs, including inner products, $\ell_p^q$ distances, and standard CPD kernels, the computation of $c_\+X(\*x, \*x')$ (resp.\ $c_\+Y(\*y,\*y')$) can be done in $\mathcal{O}(d_\+X)$ time (resp.\ $\mathcal{O}(d_\+Y)$). Consequently, the~\ref*{def:distortion} can be computed in $\mathcal{O}(n^2(d_\+X+d_\+Y))$ time. Furthermore, as discussed in \Cref{subsec:bg-entropic-gw}, the time complexity of the entropic GW solver is $\mathcal{O}(n^3)$ in general, but can be reduced to $\mathcal{O}(n^2(d_\+X+d_\+Y))$ when $c_\+X=c_\+Y=\langle\cdot,\cdot\rangle$, or $c_\+X=\|\cdot-\cdot\|_2^2, c_\+Y=\alpha\|\cdot-\cdot\|_2^2$. Therefore, since the cosine similarity is equivalent to the inner product, up to pre-normalization of $\*x_i$
and $T(\*x_i)$, this solver runs in $\mathcal{O}(n^2(d_\+X+d_\+Y))$ for the costs of interest $\mathbf{(Sc)L2^2}$ and $\mathbf{Cos}$. The complete algorithm, along with a time complexity analysis of each step, is described in Alg.~\ref{algo:entropic-gmg}. We stress that, in all cases and for any cost function, the time complexity depends linearly on the dimensions of the source and target spaces, $d_\mathcal{X}$ and $d_\mathcal{Y}$, making the GMG scalable to high-dimensional distributions.


\subsection{(Weak) Convexity of the Gromov-Monge gap}
\label{sec:properties}

Before using the GMG as a regularizer in gradient-based training, we study its convexity properties to understand the optimization landscape.
As laid out, the \ref*{def:gromov-monge-gap} can be used as a regularization loss to push any model $T$ to move distributions with minimal distortion. A natural question arises: is this regularizer convex? In the following, we study the convexity of $T \mapsto \mathcal{GM}_{r}^{c_\+X, c_\+Y}(T)$ and its finite-sample counterpart $T \mapsto \mathcal{GM}_{\emp*r}^{c_\+X, c_\+Y}(T)$. We focus on the costs $\mathbf{L2}$ and $\mathbf{Cos}$. For simplicity, we replace $\mathbf{Cos}$ with $\langle \cdot, \cdot \rangle$, as these costs are equivalent, up to normalization of $r$ and $T$. We respectively denote by $\mathcal{GM}_r^2$ and $\mathcal{GM}_r^{\langle \cdot, \cdot \rangle}$ the~\ref*{def:gromov-monge-gap} for these costs. 
We start by introducing a weaker notion of convexity, previously defined on $\R^d$~\citep{davis2018subgradient}, which we extend here to $L_2(r) \eqdef \{T \,|\, \|T\|_{L_2(r)}^2 \eqdef \int_\+X \|T(\*x)\|_2^2 \diff r(\*x) < +\infty\}$.

\begin{definition}[Weak convexity.] 
\label{def:weak-convexity}
With $\gamma > 0$, a functional $\mathcal{F} : L_2(r) \to \R$ is $\gamma$-weakly convex if $\mathcal{F}_\gamma : T \mapsto \mathcal{F}(T) + \tfrac{\gamma}{2} \|T\|_{L_2(r)}^2$ is convex.
\end{definition}

A weakly convex functional is convex up to an additive quadratic perturbation. The weak convexity constant $\gamma$ quantifies the magnitude of this perturbation and indicates a degree of non-convexity of $\mathcal{F}$. A lower $\gamma$ suggests that $\mathcal{F}$ is closer to being convex, while a higher $\gamma$ indicates greater non-convexity.

\begin{figure}[!hbp]
\centering
\includegraphics[width=\linewidth]{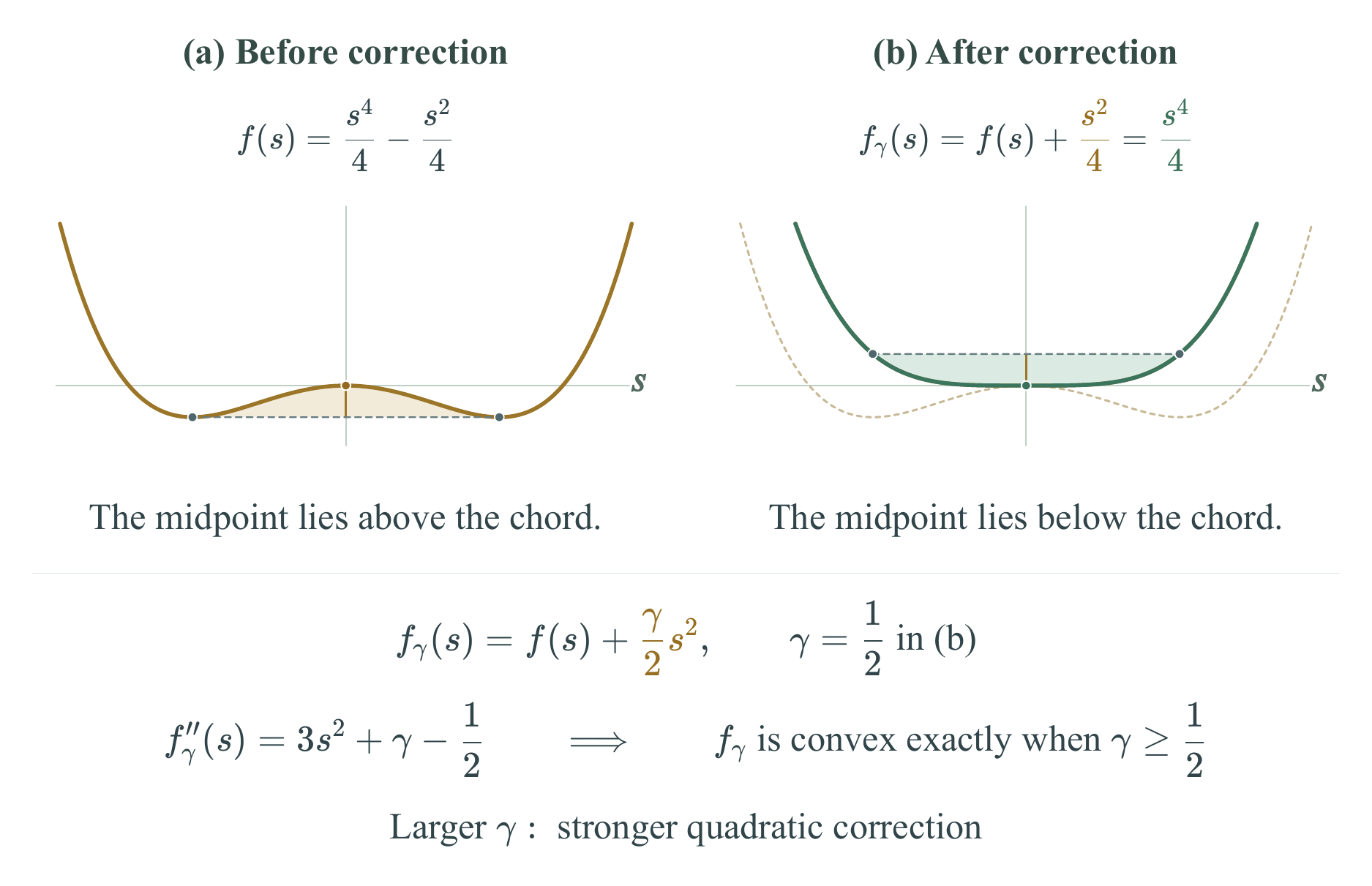}
\caption[Weak convexity through a quadratic correction]{\textbf{Compensating negative curvature with a quadratic correction.} This scalar example illustrates Definition~\ref{def:weak-convexity}. \textbf{(a)} The function $f(s)=s^4/4-s^2/4$ is nonconvex: its value at the midpoint $s=0$ lies above the dashed chord joining the two minima at $s=\pm 1/\sqrt{2}$. The gold region highlights this violation of the convexity inequality. \textbf{(b)} Adding $\gamma s^2/2$ with $\gamma=1/2$ gives the convex function $f_\gamma(s)=s^4/4$. The same two abscissae now define a chord above the curve, highlighted in green; the faint dashed profile recalls the original function. More generally, $f_\gamma''(s)=3s^2+\gamma-1/2$, so the correction is sufficient exactly when $\gamma\geq1/2$. Smaller values preserve more of the original profile but leave negative curvature near the origin; larger values impose a stronger quadratic penalty and yield stronger convexity. Thus $\gamma$ quantifies the strength of the correction.}
\label{fig:visual-weak-convexity}
\end{figure}

Figure~\ref{fig:visual-weak-convexity} visualizes this quadratic correction: the same pair of locations is compared before and after adding the penalty, making the role of $\gamma$ visible before we study the GMG.

\begin{restatable}
{theorem}{WeakConvexity}
\label{thm:weak-convexity}
Both $\mathcal{GM}_r^2$ and $\mathcal{GM}_r^{\langle \cdot, \cdot \rangle}$, as well as their finite sample versions, are  weakly convex.

\begin{itemize}

\item \textbf{Finite sample.} We note $\*X\in\R^{n\times d}$ the matrix that stores the $\*x_i$, i.e.\ the support of $r_n$, as rows. 
Then, (i) $\mathcal{GM}_{r_n}^2$ and (ii) $\mathcal{GM}_{r_n}^{\langle \cdot, \cdot \rangle}$ are respectively (i) $\gamma_{2,n}$ and (ii) $\gamma_{\textrm{inner},n}$-weakly convex, where: $\gamma_{\textrm{inner},n} = \lambda_{\max}(\tfrac{1}{n}\*X\*X^\top) - \lambda_{\min}(\tfrac{1}{n}\*X\*X^\top)$ and $\gamma_{2,n} = \gamma_{\textrm{inner},n} + 
\max_{i=1\dots n}\|\*x_i\|_2^2$. 

\item \textbf{Asymptotic.} (i) $\mathcal{GM}_{r}^2$ and (ii) $\mathcal{GM}_{r}^{\langle \cdot, \cdot \rangle}$ are respectively (i) $\gamma_{2}$ and (ii) $\gamma_{\textrm{inner}}$-weakly convex, where: $\gamma_{\textrm{inner}} = \lambda_{\max}(\mathbb{E}_{X\sim r}[XX^\top]) $ and $\gamma_{2} = \gamma_{\textrm{inner}} + \max_{\*x\in \supp(r)}\|\*x\|_2^2$.

\end{itemize}
\end{restatable}

\begin{proof}[Proof sketch]
A key preliminary is that for uniform empirical measures with CPD costs, GW couplings can be taken as permutation matrices (Prop.~\ref{prop:discrete-permutation}), enabling a reformulation of the empirical GMG as a maximum of quadratic forms.
The distortion term $\mathcal{D}_{r_n}^{c_\+X,c_\+Y}(T)$ is a quartic polynomial in the values $T(\*x_i)$; direct computation of its Hessian shows it is $\gamma_1$-weakly convex, where $\gamma_1$ depends on the spectral properties of $\frac{1}{n}\*X\*X^\top$.
The GW term $GW_{c_\+X, c_\+Y}(r_n, T\sharp r_n)$ is convex in $T$, because it is a maximum over couplings of a bilinear functional.
Since the difference of a $\gamma_1$-weakly convex function and a convex function is $\gamma_1$-weakly convex, the empirical GMG inherits this property.
The population-level result follows by consistency (Prop.~\ref{prop:gmg-consistency}).
See the appendix for the full proof with explicit constants.
\end{proof}

The explicit weak convexity constants provide three practical insights for practitioners.

\begin{remark}[Insights from weak convexity constants]
\label{rem:weak-convexity-insights}
From a practitioner's perspective, Thm.~\ref{thm:weak-convexity} provides three insights.
\begin{itemize}

\item \textit{(Distances vs.\ angles.)} We have \(\gamma_2 \geq \gamma_\textrm{inner}\). Therefore, \(\mathcal{GM}_{r}^2\) is less convex than \(\mathcal{GM}_{r}^{\langle \cdot, \cdot \rangle}\), making it harder to optimize, and the same argument holds for their estimator. In other words, we provably recover that, in practice, preserving the (scaled) distances is harder than simply preserving the angles.

\item \textit{(Trade-off with reference distribution.)} Since $\gamma_\textrm{inner} = \lambda_{\max}(\mathbb{E}_{X\sim r}[XX^\top]) \geq \lambda_{\max}(\mathrm{Cov}_{X\sim r}[X])$, this exhibits a trade-off w.r.t.\ Prop.~\ref{prop:gmg-more-do-less}: by choosing a bigger reference distribution $r$, we trade the convexity of the GMG. For $\gamma_2$, the dependency in $r$ is even worse. In practice, we then choose $r$ with support as small as possible, precisely where we want $T$ to move points with minimal distortion. 

\item \textit{(High-dimensional benefit.)} Most surprising, the finite sample \ref*{def:gromov-monge-gap} is more convex in high dimension. Indeed, $\gamma_{\textrm{inner},n}$ is the spectral width of $\tfrac{1}{n}\*X\*X^\top$, which contains the (rescaled) inner products between $X_i \sim r$. 
When \(n > d\), \(\lambda_{\min} (\mathbf{X}\mathbf{X}^\top) = 0\) as \(\mathrm{rank}(\mathbf{X}\mathbf{X}^\top) = d\). Then, \(\gamma_{\textrm{inner},n}\) increases, which in turn decreases the GMG's convexity. However, when $d >n$, $\lambda_{\min} (\*X\*X^\top) > 0$ if $\*X$ is full rank. Intuitively, \(\mathcal{GM}_{r_n}^{\langle \cdot, \cdot \rangle}\) is nearly convex when $\*X\*X^\top$ is well conditioned. Assuming that the $\*x_i$ are normalized, this might happen in high dimension, as they will be orthogonal with high probability. This suggests that, contrary to the insights provided by the statistical OT literature~\citep{weed2017sharp,zhang2023gromovwasserstein}, the \ref*{def:gromov-monge-gap} might not benefit a large sample size. 

\end{itemize}
\end{remark}

\begin{figure}[tbp]
\centering
\visualcaptionstyle
\includegraphics[width=\linewidth]{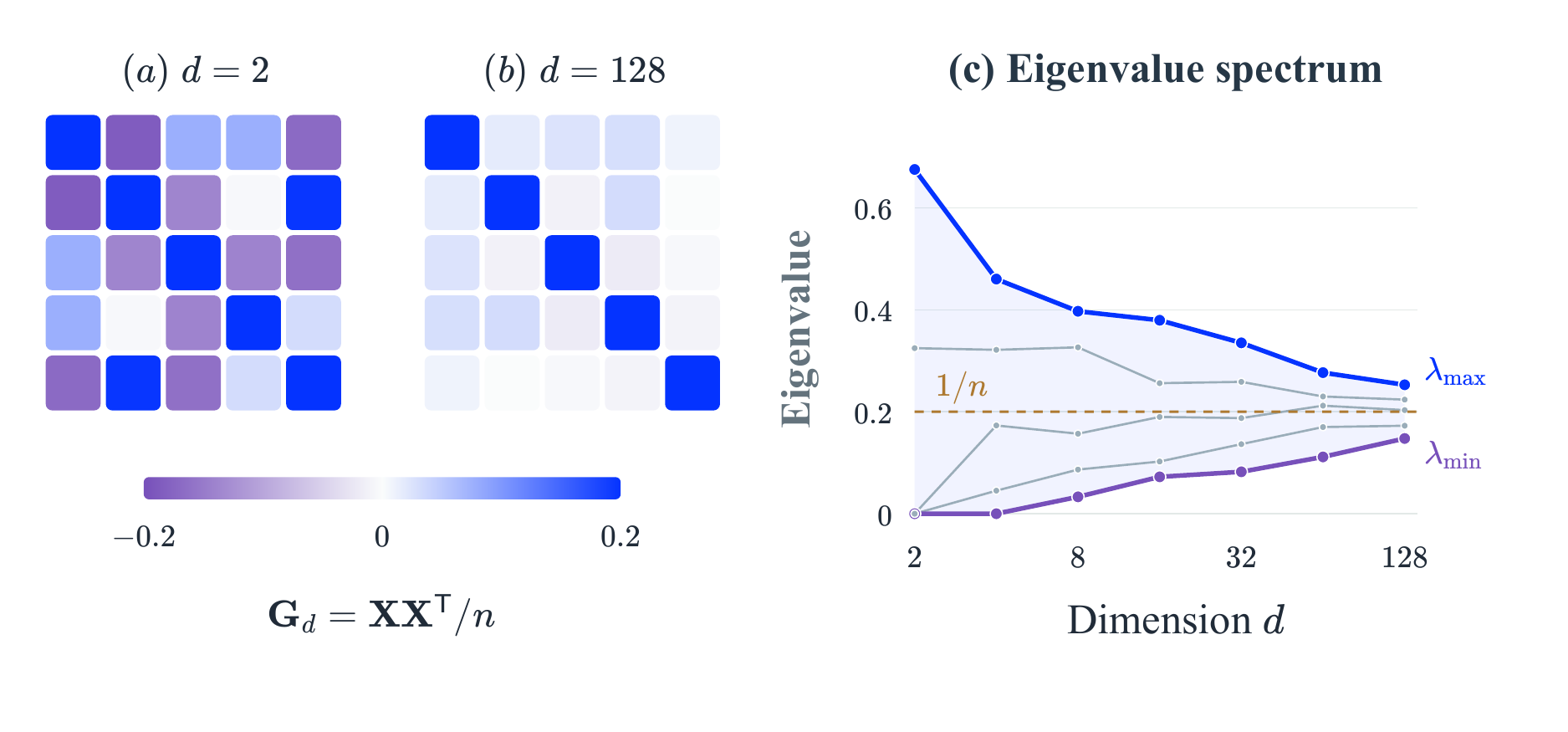}
\caption[Normalized Gram matrices and their spectrum across dimensions]{\textbf{A visual interpretation of the spectral width.} For $n=5$ unit directions, panels \textbf{(a,b)} show $XX^\top/n$ at $d=2$ and $d=128$ on the same signed color scale. Panel \textbf{(c)} plots all five eigenvalues at $d\in\{2,4,8,16,32,64,128\}$; shading marks the spectral width. The reference law is $\rho=\operatorname{Unif}(\mathbb S^{d-1})$. The five unit directions form one coupled realization across dimensions. Lines connect sampled dimensions. The normalization and fixed-$n$ setting follow Remark~\ref{rem:weak-convexity-insights}.}
\label{fig:visual-gram-spectrum}
\end{figure}

Figure~\ref{fig:visual-gram-spectrum} illustrates the spectral mechanism for a fixed number of normalized samples. As the directions become closer to orthogonal, the eigenvalues of their normalized Gram matrix cluster around $1/n$, reducing its spectral width.

\subsection{Learning with the Gromov-Monge gap}
\label{sec:learning-with-the-gmg}

We now show how to integrate the GMG into a practical learning pipeline, combining it with a fitting loss to learn approximately geometry-preserving maps.

\subsubsection{General Learning Procedure.} Given a source \( p \) and a target distribution \( q \), we use the \ref*{def:gromov-monge-gap} to guide a parameterized map \( T_\theta \) towards approximating a Gromov-Monge map between \( p \) and \( q \). We handle the marginal constraint $T_\theta\sharp p = q$ separately through a fitting loss \( \Delta(T_\theta, p, q) \), and combine it with the GMG regularizer.
\begin{definition}[GMG learning objective]
\label{def:gmg-learning}
Provided any reference $r$ such that $\supp(p) \subset \supp(r)$, the \emph{GMG learning objective} is
\begin{equation}
\label{eq:general-loss}
    \min_\theta \Delta(T_\theta, p, q) + \lambda\,\mathcal{GM}_r^{c_\+X, c_\+Y}(T_\theta)
\end{equation}
\end{definition}

$\Delta$ can operate on paired (e.g., in VAE, the reconstruction loss), or unpaired (e.g., in VAE, the KL loss in VAE), samples of $p$ and $q$. 
Note that, in theory and as stated in Prop.~\eqref{prop:gmg-more-do-less}, we can select any reference $r$ such that $\supp(p) \subset \supp(r)$. However, based on the insights from Thm.~\eqref{def:weak-convexity}, we typically choose $r$ with minimal support size and, in practice, set $r=p$. This learning procedure is illustrated in Fig.~\ref{fig:gmg}, where we also explore the effect of replacing $\mathcal{GM}_r^{c_\+X, c_\+Y}(T_\theta)$ by $\mathcal{D}_r^{c_\+X,c_\+Y}(T_\theta)$ in Eq.~\eqref{eq:general-loss}.

\subsubsection{VAE Learning Procedure.} In the VAE setting, we can use the \ref*{def:gromov-monge-gap} promote the (i) encoder $e_\phi$ or the (ii) decoder $d_\theta$ to mimic a Gromov-Monge map. In (i) we use $r_e = p_\textrm{data}$ the data distribution as reference $r$, while in (ii) we use the latent distribution $r_d = e_\phi\sharp p_\textrm{data}$. Introducing weightings $\lambda_e,\lambda_d \geq 0$, determining which mapping we regularize, this remains to minimize

The complete training objective combines reconstruction, prior matching, and geometry preservation into a single loss.
\begin{definition}[GMG-regularized VAE objective]
\label{def:gmg-vae}
The \emph{GMG-regularized VAE objective} balances reconstruction~(i), prior matching~(ii), and geometric preservation~(iii) via encoder and decoder GMG regularizers:
\begin{multline}
\label{eq:gmg-vae}
    \min_{\theta,\phi}\; \mathbb{E}_{X\sim p_\textrm{data}, Z\sim q_\phi(Z|X)}\bigl[\underbrace{-\log p_\theta(X|Z)}_{\textrm{(i) reconstruction}} + \underbrace{\beta D_{\text{KL}}(q_\phi(Z|X) \mid p(Z))}_{\textrm{(ii) prior matching}}\bigr] \\
    + \underbrace{\lambda_e \mathcal{GM}_{r_e}^{c_\+X, c_\+Y}(e_\phi) + \lambda_d\mathcal{GM}_{r_d}^{c_\+X, c_\+Y}(d_\theta)}_{\textrm{(iii) geom. preservation}},
\end{multline}
\end{definition}
With this loss, prior matching and geometric desiderata can be efficiently combined, as terms (ii) and (iii) can simultaneously be 0. Note that this loss can be easily extended to more advanced prior matching objectives, such as the \(\beta\)-TCVAE loss~\citep{chen2018betatcvae}, and can be combined with other regularizers, such as the HFS~\citep{roth2023disentanglement}. The complete training procedures for the general and VAE settings are detailed in Algorithms~\ref{alg:gmg-gen} and~\ref{alg:gmg-vae} respectively. We explore this strategy in experiments \S~\ref{sec:gmg-experiments}.

\begin{figure}[!hbp]
\centering
\visualcaptionstyle
\includegraphics[width=\linewidth]{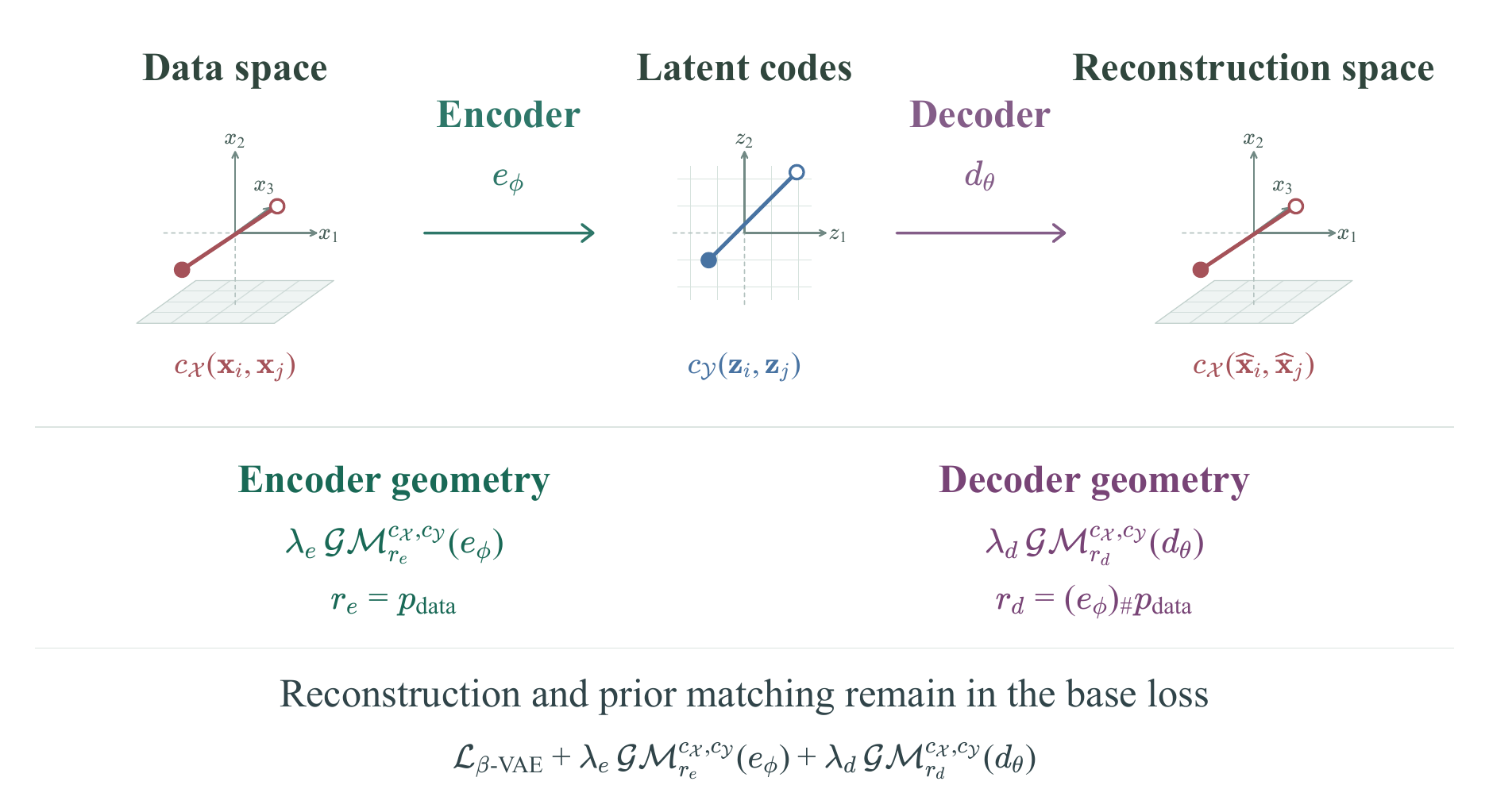}
\caption[Encoder and decoder reference distributions for GMG regularization]{\textbf{Two locations for geometric regularization in a VAE.} A representative pair of data points is encoded into latent codes and decoded into reconstructions. The segments within each space indicate the relations compared by the corresponding regularizer. The encoder term evaluates $e_\phi$ with reference distribution $r_e=p_{\mathrm{data}}$, whereas the decoder term evaluates $d_\theta$ with reference $r_d=(e_\phi)_\sharp p_{\mathrm{data}}$, the distribution of encoded observations. Weights $\lambda_e$ and $\lambda_d$ select the contributions of the two terms. The lower line summarizes their addition to the base VAE loss; reconstruction and prior matching remain part of that base objective. The two terms use the locations and reference measures specified in Eq.~\eqref{eq:gmg-vae}.}
\label{fig:visual-gmg-vae}
\end{figure}

Figure~\ref{fig:visual-gmg-vae} locates the encoder and decoder regularizers in this learning pipeline. It connects the prior-matching and geometry-preservation comparison in Figure~\ref{fig:visual-prior-geometry} to the two choices of reference distribution used here.

\begin{remark}[Equivalence of encoder and decoder regularization]
\label{rem:encoder-decoder-equivalence}
The GMG can be applied to either the encoder $e_\phi$ or the decoder $d_\theta$.
These two choices are theoretically equivalent in the following sense: if the VAE achieves perfect reconstruction ($d_\theta \circ e_\phi \approx \Id$ on $\supp(p_\textrm{data})$), then $e_\phi$ is approximately geometry-preserving if and only if $d_\theta$ is.
Indeed, if $e_\phi$ is a local isometry, its left-inverse $d_\theta$ must also preserve local distances; conversely, if $d_\theta$ is isometric, so is $e_\phi$ on the data manifold.
In practice, since reconstruction is never perfect, the two regularizers may have different optimization landscapes.
Our experiments (\Cref{sec:gmg-experiments}) compare both choices and their combination.
\end{remark}


%% file: papers/gromov_monge_gap_iclr/sections/dent.tex
\section{The Gromov-Monge Gap in Disentangled Representation Learning}
\label{sec:disentangled-representational-learning}

Having defined the Gromov--Monge gap and established its theoretical properties, we now apply it to disentangled representation learning (see \Cref{rem:gmg-vae,rem:gmg-disentanglement} for background on VAEs and disentanglement).

\subsection{GMG as a geometric regularizer for disentanglement}

The GMG provides a principled regularizer for all three levels of the geometry-preservation hierarchy:

\begin{definition}[Isometry, conformal map, scaled isometry]
\label{def:isometry-hierarchy}
A mapping is an \emph{isometry} if it preserves distances and angles; an \emph{angle-preserving} (or \emph{conformal}) map preserves angles but not necessarily distances; a \emph{scaled isometry} preserves angles and scaled distances.
These form a hierarchy: isometry $\subset$ scaled isometry $\subset$ conformal map.
\end{definition}

Through the choice of intra-domain costs $c_\+X, c_\+Y$, the GMG instantiates each level:

\begin{proposition}[GMG as isometric regularization]
\label{prop:gmg-isometric}
When $c_\+X, c_\+Y$ are chosen as the squared Euclidean distance, 
\ref{def:gromov-monge-gap} corresponds to a full isometric regularization \textbf{[i]}.
\end{proposition}

To relax the strict isometry requirement, we introduce a learnable scale parameter into the GMG.

\begin{definition}[Scaled Gromov-Monge gap]
\label{def:scaled-gmg}
A potentially learnable scale term $\lambda > 0$ can be introduced into the \ref{def:gromov-monge-gap} as follows:
\begin{equation}
\label{def:gmg-scaled}
\mathcal{GM}_r^{c_\+X, c_\+Y}(T) :=  \int_{\+X\times\+X} (\lambda c_\+X(\*x,\*x') - c_\+Y(T(\*x), T(\*x')))^2 \diff r(\*x)\diff r(\*x') - GW_{\lambda \cdot c_\+X, c_\+Y}(r, T\sharp r) \,,
\end{equation}
where $\lambda \cdot c_\+X$ corresponds to solving the \ref{eq:bg-gw} with a scaled cost in the space of $\+X$, resulting in a scaled isometric regularization (\textbf{[ii]}).
\end{definition}

Using cosine similarity as the intra-domain cost yields angle-preserving (conformal) regularization.

\begin{proposition}[GMG as conformal regularization]
\label{prop:gmg-conformal}
When $c_\+X, c_\+Y$ are chosen as the Cosine distance, \ref{def:gromov-monge-gap} corresponds to an angle-preserving regularization (\textbf{[iii]}).
\end{proposition}

Correspondingly, in the same fashion, \ref{def:distortion} can also be used with the Cosine distance and $\lambda=1$ to serve as a conformal regularization. Again, \ref{def:distortion} does not take the most conformal mapping possible into account while \ref{def:gromov-monge-gap} does.
Additionally, the \ref{def:gromov-monge-gap} can be used to regularize either the encoder $q_\phi(\*z|\*x)$ or decoder $d_\theta(z)$ in the standard Autoencoder setting. While previous work \citep{nakagawa2023gromovwasserstein,lee2022regularized} chooses to apply isometric regularizations to the decoder, we investigate regularizing both. Note that as the encoder and decoder are trained to be the inverse of each other, regularization of one to be isometric will also result in the other one being isometric, given that they are successfully trained to be the inverse of each other.

%% file: papers/gromov_monge_gap_iclr/sections/related_work.tex
\section{Positioning within the literature}
\label{sec:gmg-related-work}

The broader landscape of Gromov--Wasserstein methods and geometry-preserving representation learning is surveyed in the introduction.
Here we briefly position the Gromov--Monge gap relative to the most directly related approaches.

The connection between disentanglement and local isometry was established by~\citet{horan2021when}, who showed that isometric encoders recover factorial latent structure under mild assumptions.
\citet{lee2022regularized} operationalized this via Jacobian-based regularizers, while~\citet{nakagawa2023gromovwasserstein} proposed a distortion loss inspired by the Gromov--Wasserstein distance.
The GMG builds on this line of work but introduces a crucial correction: by subtracting the optimal achievable distortion (the GW distance), it avoids over-penalizing mappings that must distort geometry due to dimensionality reduction.
This yields a regularizer that is zero when the map is as geometry-preserving as possible, rather than when it is perfectly isometric---a distinction that matters in practice whenever the data manifold has higher intrinsic dimension than the latent space.
More broadly, the idea of geometry preservation connects to contrastive learning~\citep{chen2020simclr,oord2018representation}, which also encourages nearby points to remain nearby; the GMG provides a continuous, OT-grounded formalization of this principle.

%% file: papers/gromov_monge_gap_iclr/sections/experiments.tex
\begin{figure}[t]
    
    \centering
   \includegraphics[width=0.97\linewidth]
   {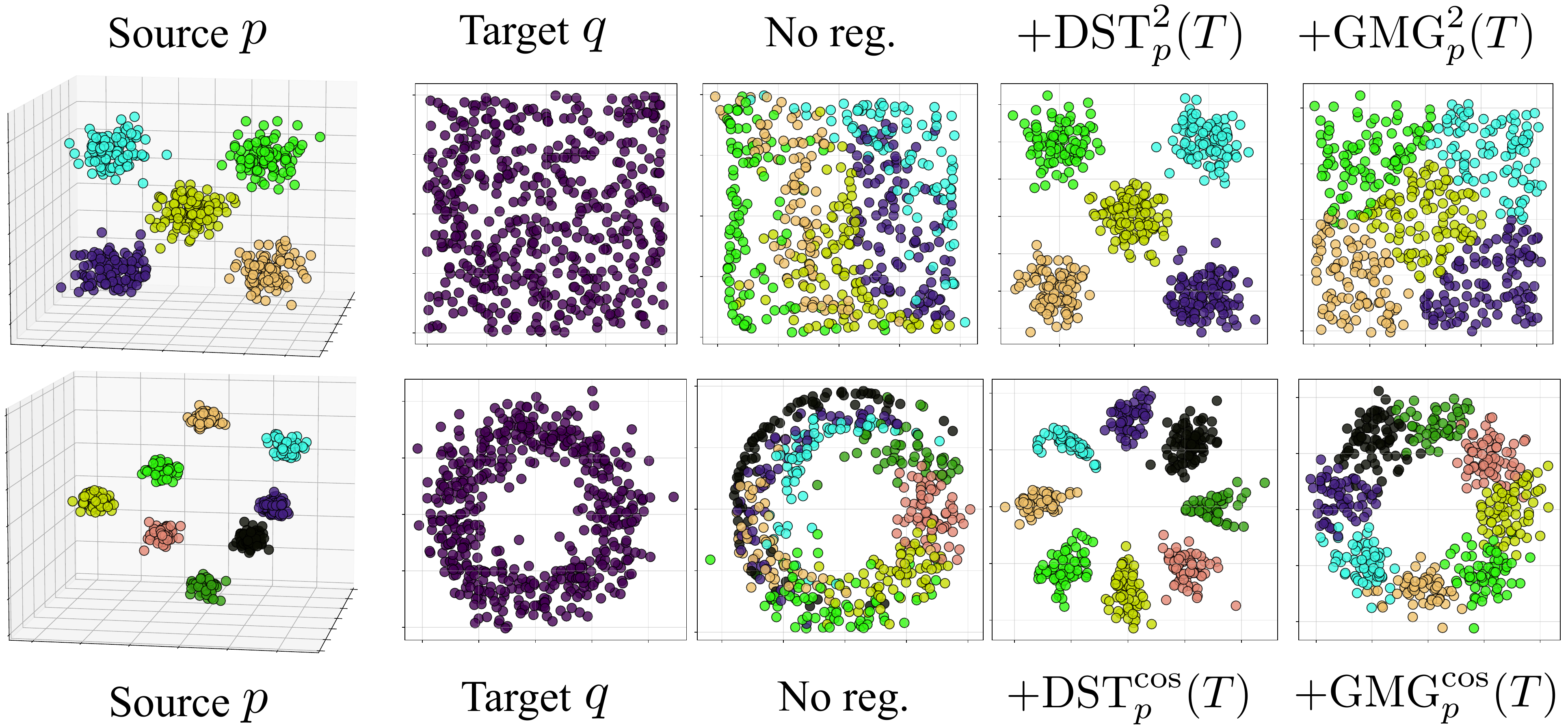}
   
   \caption[Geometry-preserving maps with distortion and GMG on toy data]{\textbf{Marginal fitting versus geometric distortion.} Each row maps a three-dimensional Gaussian-mixture source $p$ to a two-dimensional target $q$. The first two columns show source and target; the remaining columns show the learned pushforward without geometric regularization, with distortion (DST), and with the Gromov--Monge gap (GMG). Colors track source groups through the map. All methods use a Sinkhorn fitting loss. The top row uses squared Euclidean within-domain costs to compare distances; the bottom row uses cosine similarity to compare angles. Without regularization, fitting the target can destroy source structure; DST can retain structure at the expense of marginal fit. GMG penalizes excess distortion relative to the best coupling with the same output marginal, allowing a better compromise here.}
   
\label{fig:gmg}
\end{figure}

\section{Experiments}

\subsection{GMG vs. DST: Illustrative Example}
\label{sec:experiments-synthetic-data}

In Fig.~\ref{fig:gmg}, we start by illustrating the difference between the \ref*{def:distortion} and \ref*{def:gromov-monge-gap}. We train $T_\theta$ to map from a $3$D source $p$ to a $2$D target $q$ (first and second column) by minimizing $\mathcal{L}(\theta) \eqdef S_{\ell_2^2,\varepsilon}(T_\theta\sharp p, q) + \mathrm{R}(T_\theta)$, where $S_{\ell_2^2,\varepsilon}$ is the Sinkhorn divergence~\citep{feydy2018interpolating} (\Cref{def:bg-sinkhorn-div}). We compare three settings, [i] no regularization $\mathrm{R}=0$, [ii] $\mathrm{R} = \mathcal{D}_p^{c_\+X,c_\+Y}$ as regularizer , and [iii] $\mathrm{R} = \mathcal{GM}_p^{c_\+X, c_\+Y}$. For all cases, we plot the transported distribution $T_\theta\sharp p$ after training. Without regularization (third column), we fit the marginal constraint $T_\theta\sharp p= q$ but do not preserve the geometric features. With the~\ref*{def:distortion} (fourth column), we preserve geometric features but do not fit the marginal constraint, i.e., $T_\theta\sharp p\ne q$. On the other hand, with the~\ref*{def:gromov-monge-gap} (fifth column), we get the best compromise by approximating a Gromov-Monge map: we fit $T_\theta\sharp p= q$, while preserving the geometric features as fully as possible.

\subsection{Leveraging the Gromov-Monge Gap for Disentanglement}
\label{sec:gmg-experiments}

\subsubsection{Experimental setup.}
Having demonstrated how the \ref*{def:gromov-monge-gap} enables (i) fitting a marginal constraint while (ii) preserving geometric features as much as possible, we now apply it to disentangled representation learning. 
Our primary goal is to investigate whether the \ref*{def:gromov-monge-gap} results in enhanced disentanglement compared to the \ref*{def:distortion} by efficiently combining (i) prior matching with (ii) geometric constraints on the representation space. Moreover, we aim to determine which $c_\+X ,c_\+Y$ to choose and what part of the pipeline should be regularized, the encoder $e_\phi$, or the decoder $d_\theta$. 
\begin{itemize}
\item \textbf{Baselines.} We use the standard $\beta$-VAE and $\beta$-TCVAE as our starting models, with the option to apply the recent HFS regularization ~\citep{roth2023disentanglement} to each, resulting in a total of four base configurations. Note that the latter does not leverage geometric constraints; it is only used to enhance prior matching. We then investigate the effect of various geometry-preserving regularizations on disentanglement on top of these four base configurations. We consider \ref*{def:gromov-monge-gap}, \ref*{def:distortion} and the Jacobian-based (\texttt{Jac}) regularization~\citep{lee2022regularized} discussed in~\ref{sec:disentangled-representational-learning}. Given the inclusion of the \ref*{def:distortion}, we naturally consider~\citet{nakagawa2023gromovwasserstein} as a baseline.

\item \textbf{Metrics.} We evaluate the learned  representations using the \textbf{DCI-D}~\citep{eastwood2018a} as it was found that it is the metric most suitable for measuring the disentanglement~\citep{pmlr-v119-locatello20a,dittadi2021on}. We report mean and standard deviation over 5 seeds.

\item \textbf{Datasets.} We benchmark over four $64\times64$ image datasets: Shapes3D~\citep{kim2018factorvae}, DSprites~\citep{higgins2017betavae}, SmallNORB~\citep{lecun2004smallnorb}, and  Cars3D~\citep{reed2015cars3d}.

\item \textbf{Hyperparameters.} To ensure a fair experimental comparison, we follow recent works~\citep{pmlr-v97-locatello19a,pmlr-v119-locatello20a,roth2023disentanglement} by using the same architecture and hyperparameters. We perform a similar small grid search for the weighting terms: $\beta$ for the KL loss and $\gamma$ for HFS. Additionally, we include the weighting $\lambda$ for the geometry-preserving regularizer in the grid search. Note that we search over the same loss weightings $\lambda$ for \ref*{def:distortion}, \ref*{def:gromov-monge-gap}, and \texttt{Jac}. For all experiments with the GMG, we compute it with Alg.~\ref{algo:entropic-gmg}, and systematically use $\varepsilon_0 = 0.1$ and $\texttt{stat} = \texttt{mean}$. As a result, $\varepsilon_0$ is \textit{not} included in the grid search. We conduct an ablation study on $\varepsilon_0$ in App.~\ref{app:ablation-epsilon}. We use a batch size of $n=64$. At this scale, the computational cost of compute the GMG loss for a batch is negligible, about 3 milliseconds. See App.~\ref{app:experimental_details} for full details on hyperparameters.
\end{itemize}

\input{tabs/regularization_benchmark}

\subsubsection{Which costs $c_\+X ,c_\+Y$ should we choose?} The first question that naturally arises when using a geometry-preserving regularizer is: Which geometric features should be preserved? Previous works~\citep{nakagawa2023gromovwasserstein,lee2022regularized,huh2023isometric} focused on preserving scaled distances between points, with the scale being learnable. We follow and extend this approach by also investigating plain distances and angles. This leads to three choices for $c_\+X,c_\+Y$ ($\mathbf{L2^2}, \mathbf{ScL2^2}, \mathbf{Cos}$), as introduced in \S\ref{sec:distortion}, following the hierarchy of geometry-preserving mappings proposed in \citet{lee2022regularized}. We benchmark these on Shapes3D across various settings including \ref*{def:distortion}, \ref*{def:gromov-monge-gap}, and \texttt{Jac}. Table~\ref{tab:reg-benchmark} shows that angle preservation ($\mathbf{Cos}$), previously unconsidered for disentangled representation learning, consistently outperforms (scaled) distance preservation. This result is intuitive, as preserving angles imposes a weaker constraint, allowing for greater latent space expressiveness. In practice, preserving scaled distances seems to overly restrict the expressiveness of the latent space.

\subsubsection{Should we regularize the encoder $e_\phi$, or the decoder $d_\theta$?} The next question we aim to answer is whether the decoder or encoder should be regularized. Therefore, we follow the previous setup on Shapes3D and benchmark all geometry-preserving regularizers on $e_\phi$ and $d_\theta$ as reported in Table~\ref{tab:reg-benchmark}. We find that regularizing the decoder is beneficial over regularizing the encoder. We hypothesize this is due to the regularization of $d_\theta$ offering a stronger signal as its gradients impact both $\phi$ and $\theta$, as in this case, the reference $r=e_\phi\sharp p_\textrm{data}$ is the distribution of encoded images. Our findings align with prior works \citep{lee2022regularized,nakagawa2023gromovwasserstein}, which focus on regularizing $d_\theta$ yet do not offer this type of analysis. Additionally, we find that the~\ref*{def:gromov-monge-gap} consistently outperforms the~\ref*{def:distortion} over all costs. Overall, the \ref*{def:gromov-monge-gap} on $d_\theta$ with $\mathbf{Cos}$ achieves best DCI-D results over all baselines. Consequently, moving forward we regularize the decoder for angle preservation.

\input{tabs/decoder_benchmark}
\subsubsection{GMG consistently enhances disentanglement} To further validate our findings, we benchmark the \ref*{def:gromov-monge-gap} for decoder regularization with angle preservation ($\mathbf{Cos}$) against its distortion counterpart across three more datasets. We report full results in Table~\ref{table:decoder-benchmark}. Again we observe that the \ref*{def:gromov-monge-gap} outperforms or performs equally well to its distortion equivalent. Note that for SmallNORB and Cars3D, we found no benefits with respect to DCI-D in adding HFS and obtained the best results without it. We emphasize that using the \ref*{def:gromov-monge-gap} with $\mathbf{Cos}$ regularization significantly improves results for all datasets. This establishes the \ref*{def:gromov-monge-gap} as an effective tool for enhanced disentanglement.

\begin{figure}[t]
\centering
    \centering
    
    \includegraphics[width=0.64\linewidth]{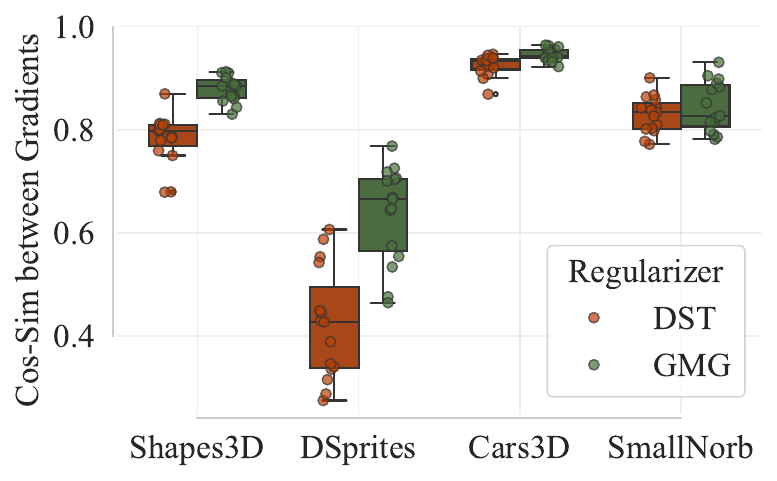}
    
    \caption[Gradient stability of distortion vs.\ GMG on the decoder]{\textbf{Mini-batch stability of decoder regularization.} For each dataset, a fixed decoder $d_\theta$ is regularized using either distortion (DST) or the Gromov--Monge gap (GMG), with cosine-similarity costs in both spaces. Five randomly sampled batches yield five parameter gradients per regularizer. The vertical axis summarizes their ten distinct pairwise cosine similarities: values close to $1$ mean that different batches suggest similar update directions. GMG produces more aligned gradients in the displayed settings. This measures the stability of the regularization signal at a fixed network.}
    \label{fig:stability-exp}
\end{figure}
\textbf{Stability of the GMG.} Furthermore, we investigate the stability of the \ref*{def:gromov-monge-gap} compared to the \ref*{def:distortion}. Computing the \ref*{def:gromov-monge-gap}  using Algorithm~\ref{algo:entropic-gmg} involves solving an optimization problem through a GW solver. We assess stability by measuring the alignment of \ref*{def:gromov-monge-gap}  gradients $\nabla_\theta\mathcal{GM}_{r_n}^{c_\+X, c_\+Y}(T_\theta)$ across 5 randomly sampled batches from each dataset, for a fixed neural map $T_\theta$. Figure~\ref{fig:stability-exp} shows that the \ref*{def:gromov-monge-gap}'s gradients exhibit significantly higher alignment than those of the \ref*{def:distortion}, demonstrating that accounting for the minimal achievable distortion effectively mitigates variability and leads to more stable gradient computations.

\subsection{Scaling to Higher Resolutions}
\label{sec:scaling-128}

The GMG computation scales linearly with data dimension (\Cref{subsec:gmg-estimation}), which suggests the method can handle higher-resolution images.
To test this, we benchmark on Shapes3D upscaled to $128 \times 128$ using the best configuration from the $64 \times 64$ experiments: \textbf{Cos} costs with the GMG applied to the decoder.
\Cref{table:128-benchmark} confirms that the performance gains of the GMG carry over to the higher resolution: the regularizer consistently improves DCI-D across all four base methods.

\begin{table}[t]
\centering
\begin{tabular}{lcccc}
\toprule
With $\mathbf{Cos}$ costs & {$\beta$-VAE} & {$\beta$-TCVAE} & $\beta$-VAE + HFS& $\beta$-TCVAE + HFS\\
\midrule
\multicolumn{5}{c}{\textbf{Shapes3D ($128 \times 128$)}~\citep{3dshapes18}} \\
\midrule
Base & $54.3$ \textcolor{gray}{$\pm 19.3$} & ${74.6}$ \textcolor{gray}{$\pm 17.3$} & $87.2$ \textcolor{gray}{$\pm 2.7$} & $88.6$ \textcolor{gray}{$\pm 11.4$} \\
+ \texttt{Dec}-\ref*{def:gromov-monge-gap} & \textbf{63.9} \textcolor{gray}{$\pm 8.2$} & \textbf{82.0} \textcolor{gray}{$\pm 12.8$} & \textbf{90.4} \textcolor{gray}{$\pm 3.7$} & \textbf{92.2} \textcolor{gray}{$\pm 8.2$}  \\
\bottomrule
\end{tabular}
\caption[GMG disentanglement on Shapes3D $128 \times 128$]{DCI-D on Shapes3D at $128 \times 128$ resolution with \textbf{Cos} costs and decoder regularization.}
\label{table:128-benchmark}
\end{table}

\subsection{Latent Traversals}
\label{sec:traversal}

\begin{figure}[!htbp]
    \centering
    \includegraphics[width=0.8\linewidth]{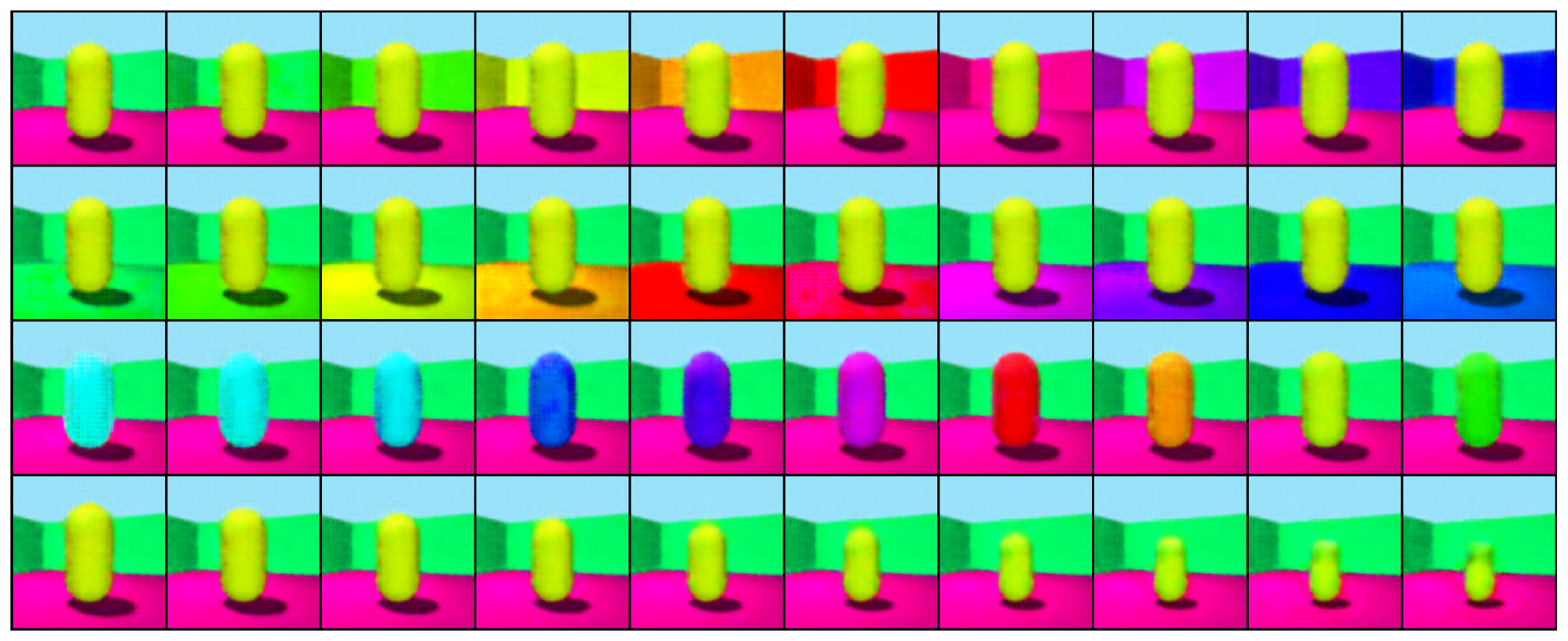}
    \caption[Latent traversal for Shapes3D $128 \times 128$ with GMG]{\textbf{Latent traversals at $128\times128$ resolution.} Images are decoded from a Shapes3D model trained with $\beta$-TCVAE, HFS, and decoder GMG regularization. Within each row, one latent coordinate varies from $-1$ to $1$ while all other coordinates stay fixed; rows explore different coordinates. The resulting changes in appearance show which visual factor a coordinate controls and whether unrelated factors remain stable. This is the best displayed training seed, with a DCI disentanglement score (DCI-D) of $99.4$ on the reported scale. Multi-seed performance is reported in Table~\ref{table:128-benchmark}.}
    \label{fig:latent-traversal-128}
\end{figure}

\begin{figure}[!htbp]
    \centering
    \includegraphics[width=0.6\linewidth]{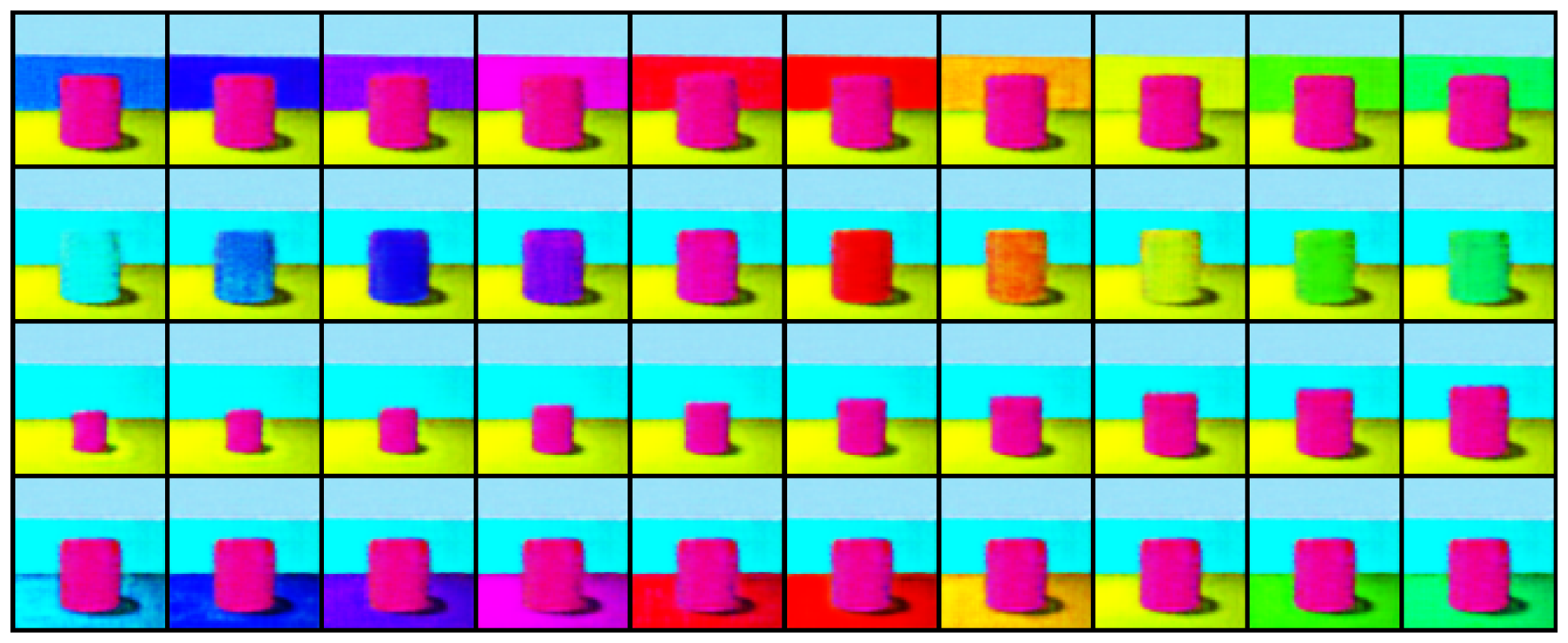}
    \caption[Latent traversal for Shapes3D $64 \times 64$ with GMG]{\textbf{Latent traversals at $64\times64$ resolution.} A Shapes3D model trained with $\beta$-TCVAE, HFS, and decoder GMG regularization generates each row by changing one latent coordinate while holding the others fixed. Reading across a row reveals the associated visual variation; comparing rows shows whether different coordinates control distinct factors such as object or background appearance. The displayed model is the best seed, with a DCI disentanglement score (DCI-D) of $100.0$ on the reported scale.}
    \label{fig:latent-traversal}
\end{figure}

Quantitative metrics confirm that the GMG improves disentanglement, but what does this mean visually?
Figures~\ref{fig:latent-traversal-128} and~\ref{fig:latent-traversal} show latent traversals for the best-performing configurations on Shapes3D at $128 \times 128$ and $64 \times 64$ resolutions, respectively.
In both cases, individual latent dimensions cleanly control single factors of variation---wall hue, object hue, scale, and floor hue---confirming that the learned representation is well-disentangled.

\subsection{Towards Decoder-free Disentanglement}
\label{sec:decoder-free}

\input{tabs/encoder_only} 

The preceding experiments all operate within the standard VAE framework, which requires a decoder and a reconstruction loss.
But the geometry-preservation signal provided by the GMG connects the data manifold to the latent space through a minimal-distortion objective that applies equally to the encoder.
This raises a natural question: \emph{can geometric regularization alone---without any reconstruction---drive disentanglement?}

\Cref{table:decoder-free-benchmark} provides preliminary evidence that it can.
When the decoder and reconstruction loss are removed entirely, standard approaches ($\beta$-VAE, $\beta$-TCVAE) collapse to DCI-D of $0.0$.
However, adding either the distortion loss or the GMG restores measurable disentanglement: combined with the $\beta$-TCVAE matching objective, the distortion loss achieves DCI-D scores up to $53.5$ without any decoder.

Interestingly, the distortion loss outperforms the GMG in this decoder-free setting.
This is expected: the GMG provides a \emph{softer} signal than the raw distortion loss.
In the presence of a reconstruction objective, this softness is an advantage---it avoids the trade-off between prior matching and geometry preservation.
Without a decoder, however, a stronger signal is needed to prevent collapse.
These preliminary results suggest a promising path toward scalable, encoder-only unsupervised disentanglement, potentially bridging to self-supervised methods~\citep{chen2020simclr,zbontar2021barlow,bardes2022vicreg}.

%% file: papers/gromov_monge_gap_iclr/tabs/regularization_benchmark.tex
\begin{table}[t]
\centering
\begin{tabular}{lcccc}
\toprule
& {$\beta$-VAE} & {$\beta$-TCVAE} & $\beta$-VAE + HFS& $\beta$-TCVAE + HFS\\
\midrule
Base & $65.8$ \textcolor{gray}{$\pm 15.6$} & $75.0$ \textcolor{gray}{$\pm 3.4$} & $88.1$ \textcolor{gray}{$\pm 7.4$} & $90.2$ \textcolor{gray}{$\pm 7.5$} \\
\midrule
\multicolumn{5}{c}{$\mathbf{L2^2}: c_\+X=c_\+Y= \|\cdot-\cdot\|_2^2$} \\
\midrule
+ \texttt{Enc}-\ref*{def:distortion} & {$59.6$} \textcolor{gray}{$\pm 6.9$}  & {$75.7$} \textcolor{gray}{$\pm 3.0$} & {$88.7$} \textcolor{gray}{$\pm 7.1$} & {$90.3$} \textcolor{gray}{$\pm 7.9$} \\
+ \texttt{Enc}-\ref*{def:gromov-monge-gap} & {$62.3$} \textcolor{gray}{$\pm 8.4$} & {$75.4$} \textcolor{gray}{$\pm 5.3$} & {$88.4$} \textcolor{gray}{$\pm 7.7$} & {$90.1$} \textcolor{gray}{$\pm 4.3$}\\
+ \texttt{Dec}-\ref*{def:distortion} & $71.5$ \textcolor{gray}{$\pm 3.6$} & $75.8$ \textcolor{gray}{$\pm 6.6$} & $92.1$ \textcolor{gray}{$\pm 9.7$} & $90.9$ \textcolor{gray}{$\pm 7.6$} \\
+ \texttt{Dec}-\ref*{def:gromov-monge-gap} & \textcolor{Periwinkle}{$72.0$} \textcolor{gray}{$\pm 8.5$} & \textcolor{Periwinkle}{$78.9$} \textcolor{gray}{$\pm 5.0$}  & \textcolor{Periwinkle}{$92.5$} \textcolor{gray}{$\pm 4.4$} & \textcolor{Periwinkle}{$91.7$} \textcolor{gray}{$\pm 6.0$}\\
\midrule
\multicolumn{5}{c}{$\mathbf{ScL2^2}:c_\+X=\|\cdot-\cdot\|_2^2, c_\+Y=\alpha\|\cdot-\cdot\|_2^2$, $\alpha>0$ learnable} \\
\midrule
+ \texttt{Jac} & $61.4$ \textcolor{gray}{$\pm 12.8$} & $76.7$ \textcolor{gray}{$\pm 4.5$} & $90.5$ \textcolor{gray}{$\pm 3.8$} & $91.5$ \textcolor{gray}{$\pm 5.6$} \\
+ \texttt{Enc}-\ref*{def:distortion} & {$65.8$} \textcolor{gray}{$\pm 11.9$} &  {$73.0$} \textcolor{gray}{$\pm 7.9$} & {$92.4$} \textcolor{gray}{$\pm 3.7$} & {$89.2$} \textcolor{gray}{$\pm 3.8$}\\
+ \texttt{Enc}-\ref*{def:gromov-monge-gap} & {$65.1$} \textcolor{gray}{$\pm 5.5$}& {$76.1$} \textcolor{gray}{$\pm 7.7$} & {$90.8$} \textcolor{gray}{$\pm 9.2$} & {$92.0$} \textcolor{gray}{$\pm 5.3$}\\
+ \texttt{Dec}-\ref*{def:distortion} & $67.4$ \textcolor{gray}{$\pm 7.1$} & $77.9$ \textcolor{gray}{$\pm 4.5$} & {$93.2$} \textcolor{gray}{$\pm 9.7$} & $94.5$ \textcolor{gray}{$\pm 6.9$}\\
+ \texttt{Dec}-\ref*{def:gromov-monge-gap} & \textcolor{Periwinkle}{70.0} \textcolor{gray}{$\pm 5.9$} & \textcolor{Periwinkle}{81.0} \textcolor{gray}{$\pm 3.2$} & \textcolor{Periwinkle}{\underline{93.3}} \textcolor{gray}{$\pm 8.6$} & \textcolor{Periwinkle}{\underline{96.1}} \textcolor{gray}{$\pm 3.8$}\\
\midrule
\multicolumn{5}{c}{$\mathbf{Cos}: c_\+X=c_\+Y=\textrm{cos-sim}(\cdot, \cdot)$} \\
\midrule
+ \texttt{Enc}-\ref*{def:distortion} & $69.2$ \textcolor{gray}{$\pm 9.1$} & $77.2$ \textcolor{gray}{$\pm 7.5$} & $87.7$ \textcolor{gray}{$\pm 7.7$} & $90.5$ \textcolor{gray}{$\pm 5.9$}\\
+ \texttt{Enc}-\ref*{def:gromov-monge-gap} & {$70.9$} \textcolor{gray}{$\pm 9.5$} & {$79.6$} \textcolor{gray}{$\pm 6.6$} & {$92.5$} \textcolor{gray}{$\pm 5.9$} & {$93.5$} \textcolor{gray}{$\pm 6.9$}\\
+ \texttt{Dec}-\ref*{def:distortion} & \underline{76.8} \textcolor{gray}{$\pm 4.1$} & \underline{81.3} \textcolor{gray}{$\pm 4.7$} & $87.5$ \textcolor{gray}{$\pm 3.3$} & $91.9$ \textcolor{gray}{$\pm 9.4$} \\
+ \texttt{Dec}-\ref*{def:gromov-monge-gap} & \textcolor{Periwinkle}{\textbf{82.1}} \textcolor{gray}{$\pm 4.5$} & \textcolor{Periwinkle}{\textbf{83.7}} \textcolor{gray}{$\pm 8.8$} & \textcolor{Periwinkle}{\textbf{95.7}} \textcolor{gray}{$\pm 5.8$} & \textcolor{Periwinkle}{\textbf{96.9}} \textcolor{gray}{$\pm 4.9$}\\
\bottomrule
\end{tabular}
\caption[Effect of regularization type and cost on disentanglement (Shapes3D)]{Effect of different regularization on disentanglement (DCI-D on Shapes3D). We \textcolor{Periwinkle}{highlight} the best method per regularization type ($\mathbf{L2^2}$, $\mathbf{ScL2^2}$, or $\mathbf{Cos}$), and the \textbf{best}/\underline{second best} per column.}
\label{tab:reg-benchmark}
\end{table}

%% file: papers/gromov_monge_gap_iclr/tabs/decoder_benchmark.tex
\begin{table}[t]
\centering
\begin{tabular}{lcccc}
\toprule
With $\mathbf{Cos}$ costs & {$\beta$-VAE} & {$\beta$-TCVAE} & $\beta$-VAE + HFS& $\beta$-TCVAE + HFS\\
\midrule
\multicolumn{5}{c}{\textbf{DSprites}~\citep{higgins2017betavae}} \\
\midrule
Base & $26.2$ \textcolor{gray}{$\pm 18.5$} & ${32.3}$ \textcolor{gray}{$\pm 19.3$} & $33.6$ \textcolor{gray}{$\pm 17.9$} & $48.7$ \textcolor{gray}{$\pm 10.2$} \\
+ \texttt{Dec}-\ref*{def:distortion} & $\underline{28.6}$ \textcolor{gray}{$\pm 19.3$} & \underline{$32.4$} \textcolor{gray}{$\pm 8.5$} & \underline{$39.3$} \textcolor{gray}{$\pm 18.1$} & \underline{$49.0$} \textcolor{gray}{$\pm 11.2$} \\
+ \texttt{Dec}-\ref*{def:gromov-monge-gap} & \textbf{39.5} \textcolor{gray}{$\pm 15.2$} & \textbf{42.2} \textcolor{gray}{$\pm 3.6$} & \textbf{46.7} \textcolor{gray}{$\pm 2.0$} & \textbf{50.1} \textcolor{gray}{$\pm 8.5$}  \\
\midrule
\multicolumn{5}{c}{\textbf{SmallNORB}~\citep{lecun2004smallnorb}} \\
\midrule
Base & $26.8$ \textcolor{gray}{$\pm 0.2$} & $29.8$ \textcolor{gray}{$\pm 0.4$} & $26.8$ \textcolor{gray}{$\pm 0.2$} & $29.8$ \textcolor{gray}{$\pm 0.4$} \\
+ \texttt{Dec}-\ref*{def:distortion} & \underline{$28.2$} \textcolor{gray}{$\pm 0.3$} & \textbf{29.9} \textcolor{gray}{$\pm 0.4$} & \underline{$28.2$} \textcolor{gray}{$\pm 0.3$} & \textbf{29.9} \textcolor{gray}{$\pm 0.4$} \\
+ \texttt{Dec}-\ref*{def:gromov-monge-gap} & \textbf{28.3} \textcolor{gray}{$\pm 0.6$} & \textbf{29.9} \textcolor{gray}{$\pm 0.5$} & \textbf{28.3} \textcolor{gray}{$\pm 0.6$} & \textbf{29.9} \textcolor{gray}{$\pm 0.5$} \\
\midrule
\multicolumn{5}{c}{\textbf{Cars3D}~\citep{reed2015cars3d}} \\
\midrule
Base & \underline{$29.6$} \textcolor{gray}{$\pm 5.7$} & $32.3$ \textcolor{gray}{$\pm 4.6$} & \underline{$29.6$} \textcolor{gray}{$\pm 5.7$} & $32.3$ \textcolor{gray}{$\pm 4.6$} \\
+ \texttt{Dec}-\ref*{def:distortion} & $26.8$ \textcolor{gray}{$\pm 3.6$} & \underline{$33.7$} \textcolor{gray}{$\pm 4.2$} & $26.8$ \textcolor{gray}{$\pm 3.6$} & \underline{$33.7$} \textcolor{gray}{$\pm 4.2$} \\
+ \texttt{Dec}-\ref*{def:gromov-monge-gap} & \textbf{30.1} \textcolor{gray}{$\pm 5.6$} & \textbf{36.4} \textcolor{gray}{$\pm 5.7$} & \textbf{30.1} \textcolor{gray}{$\pm 5.6$} & \textbf{36.4} \textcolor{gray}{$\pm 5.7$} \\
\bottomrule
\end{tabular}
\caption[GMG and distortion disentanglement with cosine cost across datasets]{Effect of \ref*{def:gromov-monge-gap} and \ref*{def:distortion} with $\mathbf{Cos}$ as costs on disentanglement, as measured by \textbf{DCI-D}, over three datasets. We highlight the \textbf{best}, and \underline{second best} result for each dataset and method.}
\label{table:decoder-benchmark}

\end{table}

%% file: papers/gromov_monge_gap_iclr/tabs/encoder_only.tex
\begin{table}[t]
\centering
\centering
\begin{tabular}{cccc}
    \toprule
    \textbf{Decoder-free}  & $\beta$-VAE & $\beta$-TCVAE\\
    \midrule
    Base &  $0.0$ \textcolor{gray}{$\pm 0.0$}  & $0.0$ \textcolor{gray}{$\pm 0.0$}\\
    \midrule
    \multicolumn{3}{l}{$\mathbf{L2^2}: \|\cdot-\cdot\|_2^2$} \\
    \midrule
    + \ref*{def:distortion} &  \underline{$38.2$} \textcolor{gray}{$\pm 0.8$}  & $42.7$ \textcolor{gray}{$\pm 1.6$}\\
    + \ref*{def:gromov-monge-gap} &  $13.9$ \textcolor{gray}{$\pm 0.4$}  & $20.5$ \textcolor{gray}{$\pm 0.5$}\\
    \midrule
    \multicolumn{3}{l}{$\mathbf{ScL2^2}: \alpha\|\cdot-\cdot\|_2^2$, $\alpha>0$ learnable} \\
    \midrule
    + \ref*{def:distortion} &  \textbf{45.6} \textcolor{gray}{$\pm 1.2$}  & \textbf{53.5} \textcolor{gray}{$\pm 1.0$}\\
    + \ref*{def:gromov-monge-gap} &  $15.2$ \textcolor{gray}{$\pm 0.3$}  & $25.2$ \textcolor{gray}{$\pm 0.6$}\\
    \midrule
    \multicolumn{3}{l}{$\mathbf{Cos}: \textrm{cos-sim}(\cdot, \cdot)$} \\
    \midrule
    + \ref*{def:distortion} &  $37.0$ \textcolor{gray}{$\pm 0.4$}  & \underline{$46.1$} \textcolor{gray}{$\pm 1.5$}\\
    + \ref*{def:gromov-monge-gap} &  $37.0$ \textcolor{gray}{$\pm 0.9$}  & $38.8$ \textcolor{gray}{$\pm 1.1$}\\
    \bottomrule
\end{tabular}
\caption[Decoder-free disentanglement with various costs (Shapes3D)]{Disentanglement (DCI-D) without a decoder trained with various regularizations on Shapes3D~\citep{3dshapes18}.}
\label{table:decoder-free-benchmark}
\end{table}

%% file: chapters/08_conclusion.tex
\chapter*{Conclusion}
\addcontentsline{toc}{chapter}{Conclusion}
\label{chap:conclusion}
\markboth{Conclusion}{}

Optimal transport provides not just a metric on distributions, but \emph{solutions}---transport maps and couplings that describe who is matched to whom.
Learning these solutions from data with neural networks is the central problem of this thesis.
The overarching principle that runs through all four contributions is to \emph{encode OT structure in the training objective rather than the network architecture}: instead of constraining the network (e.g., enforcing input-convexity to satisfy Brenier's theorem), we design loss functions that softly penalize deviation from OT optimality, leaving the architecture free.

\section*{Summary of contributions}
\phantomsection
\addcontentsline{toc}{section}{Summary of contributions}

The four contributions form a progressive sequence, each relaxing an assumption of the previous one.

\paragraph{The Monge gap (Chapter~\ref{chap:monge-gap}).}
We introduced a regularizer that measures how far a candidate map deviates from OT optimality for a given cost.
The Monge gap is nonnegative, vanishes exactly at Monge optimality, and can be estimated from samples using entropic OT---yielding a differentiable training signal compatible with any neural architecture and any ground cost.
Combined with a Sinkhorn-divergence fitting loss, this removes the dependency on input-convex networks and extends neural Monge-map learning beyond the squared Euclidean cost, with strong performance on high-dimensional benchmarks and single-cell perturbation prediction.

\paragraph{Unbalanced neural Monge maps (Chapter~\ref{chap:unbalanced-monge}).}
We proved that the unbalanced OT problem reduces to a balanced Monge problem between optimally reweighted measures, where the reweighting functions are derived from the dual potentials.
This is a modular result: it wraps around \emph{any} balanced neural OT method---the Monge gap, ICNNs, flow matching---without modifying its core algorithm.
The learned reweightings are interpretable, assigning low weights to outliers and high weights to well-matched populations, and the approach improves trajectory inference, perturbation prediction, and unpaired image translation under deliberate class imbalance.

\paragraph{GENOT (Chapter~\ref{chap:genot}).}
We moved from deterministic maps to stochastic couplings by learning the conditional distributions of entropic OT plans via conditional flow matching.
By swapping the discrete solver, GENOT instantiates neural versions of balanced and unbalanced entropic OT, Gromov--Wasserstein, and fused GW from a single codebase---providing, to our knowledge, the first neural estimator of Gromov--Wasserstein couplings.
The stochastic conditionals naturally capture multi-modal transport (e.g., branching cell fates) and provide built-in uncertainty quantification.
GENOT has had significant downstream impact: \citet{klein2025cellflow} extended it into CellFlow, published in \emph{Nature Methods} (2026), which models single-cell phenotypic responses to complex perturbations at scale.

\paragraph{The Gromov--Monge gap (Chapter~\ref{chap:gromov-monge-gap}).}
We shifted perspective from OT as an alignment \emph{tool} to OT-inspired geometry preservation as a \emph{learning signal}.
The Gromov--Monge gap measures excess distortion above the optimal baseline---a debiased regularizer that avoids the over-penalization of naive distortion losses when projecting to lower-dimensional latent spaces.
Integrated into VAE training, it consistently improves unsupervised disentanglement across standard benchmarks, demonstrating that the variational structure of Gromov--Wasserstein can guide representation learning independently of the reconstruction objective.

\section*{A common structure}
\phantomsection
\addcontentsline{toc}{section}{A common structure}

Despite addressing different problems, the four contributions share a common mathematical structure.
The Monge gap and the Gromov--Monge gap are both \emph{suboptimality gaps}: they compare the cost a map incurs against the best achievable cost for the same marginals.
Both are nonnegative by construction, vanish at optimality, admit entropic estimators, and enjoy (weak) convexity properties.
The unbalanced reduction and GENOT both leverage entropic OT solvers as subroutines---the former to compute reweighting functions from dual potentials, the latter to sample training pairs from the coupling.
In all cases, the discrete OT solver provides a per-mini-batch training signal, and the neural network amortizes the solution to generalize beyond the training data.

This loss-level approach has a practical consequence: because OT structure lives in the objective rather than the architecture, the methods compose naturally.
The unbalanced reduction wraps around the Monge gap (Chapter~\ref{chap:unbalanced-monge}) and also around GENOT's flow matching (U-GENOT, Chapter~\ref{chap:genot}).
The Monge gap and the GMG use the same Sinkhorn-based estimation pipeline with different cost structures.
This composability suggests that future extensions---new cost functions, new divergence penalties, new generative backbones---can be incorporated without redesigning the method from scratch.

\section*{Impact and software}
\phantomsection
\addcontentsline{toc}{section}{Impact and software}

The methods developed in this thesis are implemented in open-source libraries and have been adopted in downstream applications.
The Monge gap regularizer and the \texttt{MapEstimator} solver are part of OTT-JAX~\citep{cuturi2022optimal}.
GENOT is implemented in moscot~\citep{klein2023mapping} and has been extended into CellFlow~\citep{klein2025cellflow} for large-scale perturbation modeling.
Single-cell biology has served as the primary testbed throughout, providing a demanding application domain where data are high-dimensional, inherently unpaired, and subject to mass imbalance---a combination that exercises every OT formulation developed in this thesis.

\section*{Perspectives}
\phantomsection
\addcontentsline{toc}{section}{Perspectives}

Several directions could extend the contributions of this thesis.

\paragraph{Tighter estimation.}
The gap regularizers use mini-batch entropic estimates of the OT baseline, inheriting the finite-sample solver's bias--variance trade-off. Debiased Sinkhorn estimators or variance-reduction techniques could sharpen the regularizer and improve convergence, particularly at small regularization strengths, where estimates are most noisy.

\paragraph{Broader unbalanced formulations.}
The unbalanced reduction is currently limited to KL marginal penalties. Extending it to general $\varphi$-divergences or partial OT~\citep{chapel2020partial} would accommodate more mass-imbalance patterns and connect the framework to robust OT and distributionally robust optimization.

\paragraph{Dynamic and multi-marginal transport.}
Extending the Monge gap and GENOT to \emph{dynamic} transport along multi-time-point trajectories---building on connections to neural ODEs, Schr\"odinger bridges~\citep{leonard2013survey}, and multi-marginal OT---would be valuable for biological applications requiring temporal resolution, such as continuous-time trajectory inference from snapshot data.

\paragraph{Learning the cost.}
All four contributions treat the intra-domain or cross-domain cost as a fixed input.
\emph{Learning} the cost jointly with the transport---a metric-learning perspective on OT---could unify the geometry-preservation principle with data-driven feature selection, letting the method discover which aspects of the data geometry are most relevant for the task at hand.

\paragraph{Scaling to foundation models.}
The Monge gap and GMG operate on mini-batches and scale quadratically in batch size. As fine-tuning objectives for large pre-trained models, they could help preserve the geometry of pre-trained representations. This computationally demanding extension would require low-rank or sketching approximations of the GW solver.

\paragraph{Connections to causality.}
Transporting a cell from an untreated to a treated distribution can be viewed as estimating a counterfactual outcome~\citep{bunne2022proximal}. Establishing when OT maps recover causal quantities would strengthen the theoretical foundations of OT-based biological prediction and connect neural OT to causal inference.

\begin{figure}[p]
\centering
\includegraphics[width=\linewidth]{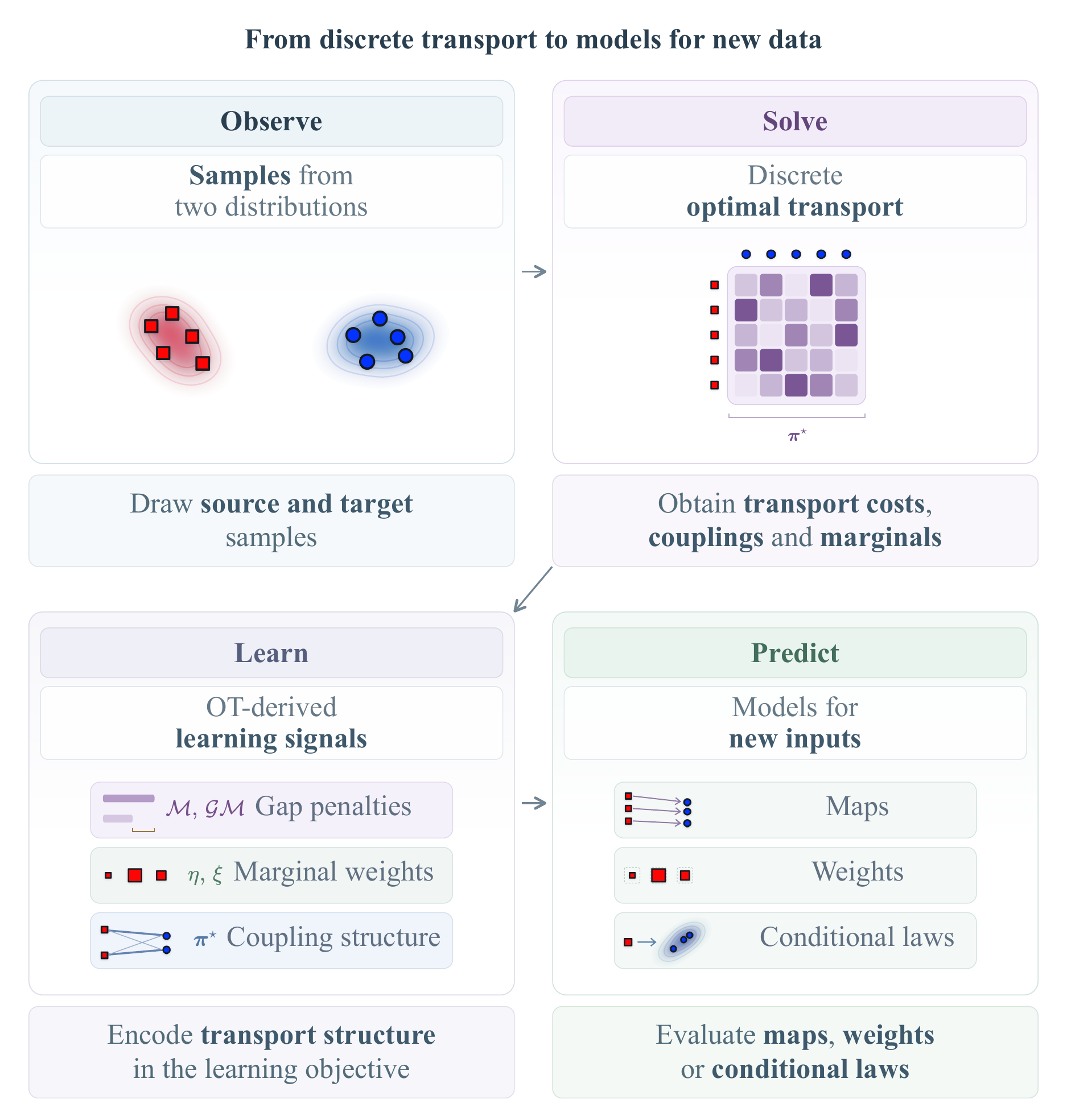}
\caption*{\textbf{From discrete transport computations to predictions beyond the observed batch.} Observations and a chosen cost or geometry define a finite transport problem. Its solver supplies optimal costs, coupling information or marginal weights, depending on the method. These quantities become a learning signal: the Monge and Gromov--Monge gaps compare a map's cost or distortion with an optimal baseline, the unbalanced construction learns reweightings, and GENOT learns conditional laws through flow matching. A neural model then evaluates maps, weights or conditional distributions at new inputs. The first panel shows source and target particles over smooth densities. The matrix depicts mass splitting away from the diagonal. The three learning tiles summarize OT-derived information: a gap compares a map cost or distortion with an optimal baseline (two bars and their difference), relative marginal weights encode reweighting, and weighted links encode coupling structure. Coupling information can support learning objectives beyond flow matching. These signals may be used separately or combined, depending on the method. The final panel distinguishes deterministic maps (point-to-point arrows), predicted weights (varying marker sizes), and conditional distributions (a point-to-density diagram). Models can combine these output types. The arrows summarize the shared computational pattern across the thesis.}
\phantomsection
\label{fig:visual-conclusion-pipeline}
\end{figure}

%% file: appendices/A_monge_gap.tex
\chapter{Additional material for Chapter~\ref{chap:monge-gap}}
\label{app:monge-gap}

This appendix develops the computational and theoretical details behind the Monge-gap approach of Chapter~\ref{chap:monge-gap}. It gives the training algorithms and proofs, then examines the conservativity regularizer used for structured costs and the experimental implementation. These details complement the chapter's central distinction between fitting the target distribution and enforcing transport optimality.

\subimport{papers/monge_gap_icml/}{sections/algorithms.tex}
\subimport{papers/monge_gap_icml/}{sections/proofs.tex}
\subimport{papers/monge_gap_icml/}{sections/conservativity.tex}

\subimport{papers/monge_gap_icml/}{sections/numerical_details.tex}

%% file: papers/monge_gap_icml/sections/algorithms.tex
\section{Algorithms}
\label{sec:monge-gap-algorithms}

We provide the algorithms corresponding to each proposed method. 

\begin{itemize}
    
    \item Algorithm~\ref{alg:gen} corresponds to the \texttt{vanilla-MLP}$+ \mathcal{M}_\rho^c$ method detailed in Section~\ref{subsec:gen}, that works for generic costs. It solves Problem~\eqref{eq:monge-gap-only}.
    
    \item  Algorithm~\ref{alg:struct} corresponds to the \texttt{struct-MLP}$+ \mathcal{M}_\rho^c+\mathcal{C}_\rho$ method detailed in Section~\ref{subsec:struc}, that works for strictly convex costs inducing structure in the OT map, and using the conservative regularizer. It solves Problem~\eqref{eq:optimization-problem-monge-gap-conservative-regularizer}.
\end{itemize}

\begin{algorithm}[hbt!]
\setstretch{1.2}
\SetAlgoLined
\caption[Vanilla-MLP with Monge gap for generic costs]{ The \texttt{vanilla-MLP}$+ \mathcal{M}_\rho^c$ method for OT map estimation with generic costs.}
\label{alg:gen}
\textbf{Data.} Source $\mu$, target $\nu$ and reference measure $\rho$; cost function $c$; regularization weight $\lambda_\mathrm{MG}$; entropic regularization strength $\varepsilon$; learning rate $\eta$; batch size $n$; number of iterations $K_\mathrm{iters}$; and an MLP $T_\theta$ to model the OT map.
\\
\textbf{Results.} Estimated OT map $\hat{T}_\theta$.
\\
\textbf{Initialization.} $T_{\theta_0} \gets \texttt{GaussianInit}$ \textbf{if} $c = \tfrac{1}{2}\|\cdot - \cdot\|_2^2$ \textbf{else} \texttt{IdentityInit} (see Section~\ref{sec:initializers}).
\\
\textbf{For} $k=1,...,K_\mathrm{iters}$ \textbf{do}: 
    \begin{itemize}
        \item Sample batches $\emp*\mu$, $\emp*\nu$, $\emp*\rho$.
        \item Compute $\Delta(T_\theta\sharp\emp*\mu, \emp*\nu)$.
        \item Compute $\mathcal{M}_{\emp*\rho, \varepsilon}^c(T_\theta)$ by running $\texttt{Sinkhorn}(\emp*\rho, T_\theta\sharp\emp*\rho, c, \varepsilon)$ (see Eq.~\eqref{eq:monge-gap-estimator}).
        \item $\hat{\mathcal{L}}_n (\theta) \gets 
        \Delta(T_\theta\sharp\emp*\mu, \emp*\nu) 
        + \lambda_\mathrm{MG} \,
        \mathcal{M}_{\emp*\rho, \varepsilon}^c(T_\theta)$ 
        \item Update $\theta$ to minimize $\hat{\mathcal{L}}_n (\theta)$.
    \end{itemize}
    
\end{algorithm}

\begin{algorithm}[hbt!]
\setstretch{1.2}
\SetAlgoLined
\caption[Structured-MLP with Monge gap for strictly convex costs]{ The \texttt{struct-MLP}$+ \mathcal{M}_\rho^c+\mathcal{C}_\rho$ method for OT map estimation with strictly convex costs.}
\label{alg:struct}
\textbf{Data.} Source $\mu$, target $\nu$ and reference measure $\rho$; cost function $c(\cdot, \cdot) = h(\cdot - \cdot)$ with $h$ strictly convex; regularization weights $\lambda_\mathrm{MG}$, $\lambda_\mathrm{cons}$; entropic regularization strength $\varepsilon$; number of Hutchinson vectors $m$; learning rate $\eta$; batch size $n$; number of iterations $K_\mathrm{iters}$; and an MLP $F_\theta$ to model the dual potential gradient, s.t. $T_\theta = \Id - \nabla h^* \circ F_\theta$.
\\
\textbf{Results.} Estimated OT map $\hat{T}_\theta = \Id - \nabla h^* \circ \hat{F_\theta}$.
\\
\textbf{Initialization.} Initialize $F_{\theta_0}$ s.t. $T_{\theta_0} \gets \texttt{GaussianInit}$ \textbf{if} $c = \tfrac{1}{2}\|\cdot - \cdot\|_2^2$ \textbf{else} \texttt{IdentityInit} (see Section~\ref{sec:initializers}).
\\
\textbf{For} $k=1,...,K_\mathrm{iters}$ \textbf{do}: 
    \begin{itemize}
        \item Sample batches $\emp*\mu$, $\emp*\nu$, $\emp*\rho$ and Hutchison vectors $\*v_1, ..., \*v_m \sim \mathcal{N}(0, \Id)$.
        \item Compute $\Delta((\Id - \nabla h^* \circ F_\theta)\sharp\emp*\mu, \emp*\nu)$.
        \item Compute $\mathcal{M}_{\emp*\rho, \varepsilon}^c(\Id - \nabla h^* \circ F_\theta)$ by running $\texttt{Sinkhorn}(\emp*\rho, (\Id - \nabla h^* \circ F_\theta)\sharp\emp*\rho, c, \varepsilon)$ (see Eq.~\eqref{eq:monge-gap-estimator}).
        \item Compute $\mathcal{C}_{\emp*\rho}(F_\theta)$ by computing the $\texttt{vjp}(F_\theta)(\*x_i, \*v_j)$ and $\texttt{jvp}(F_\theta)(\*x_i, \*v_j)$, for each point $\*x_i$ in the batch $\emp*\rho$ and each Hutchison vectors $\*v_j$ (see Eq.~\eqref{eq:empirical-conservative}). 
        \item $\hat{\mathcal{L}}_n (\theta) \gets 
        \Delta((\Id - \nabla h^* \circ F_\theta)\sharp\emp*\mu, \emp*\nu) 
        + \lambda_\mathrm{MG} \,
        \mathcal{M}_{\emp*\rho, \varepsilon}^c(\Id - \nabla h^* \circ F_\theta)
        + \lambda_\mathrm{cons} \,
        \mathcal{C}_{\emp*\rho}(F_\theta)
        .$
        \item Update $\theta$ to minimize $\hat{\mathcal{L}}_n (\theta)$.
    \end{itemize}
    
\end{algorithm}

%% file: papers/monge_gap_icml/sections/proofs.tex
\section{Proofs}
\label{proofs}

\subsection{Proof of Proposition~\ref{prop:consistency}.}
\label{sec:consistency}

\begin{restateresult}
\PropConsistencyMG*
\end{restateresult}

\begin{proof}
The proof decomposes the empirical Monge gap $\mathcal{M}^c_{\emp*\rho}(T) = \tfrac{1}{n}\sum_i c(\*x_i, T(\*x_i)) - W_c(\emp*\rho, T\sharp\emp*\rho)$ into two terms---the displacement cost (RHS) and the Wasserstein cost (LHS)---and shows that each converges almost surely to its population counterpart. The result then follows by taking the difference.

Let a continuous $T : \Omega \rightarrow \Omega$ and $\*x_1, ..., \*x_n \simiid \rho$.

\textbf{RHS (Displacement cost).} Since $\Omega$ is compact and $c$ is continuous, the map $\*x \mapsto c(\*x, T(\*x))$ is bounded on $\Omega$. In particular, for $X \sim \rho$, the random variable $c(X, T(X))$ is integrable. We can therefore apply the Strong Law of Large Numbers (SLLN) to the i.i.d.\ sequence $c(\*x_i, T(\*x_i))$, which yields
$$\tfrac{1}{n}\sum_{i=1}^n c(\*x_i, T(\*x_i)) \rightarrow \int c(\*x, T(\*x)) \diff \rho(\*x) \quad \text{almost surely.}$$

\textbf{LHS (Wasserstein cost).} We need to show that $W_c(\emp*\rho, T\sharp\emp*\rho) \rightarrow W_c(\rho, T\sharp\rho)$ almost surely. We proceed in two stages: first establish the weak convergence of the empirical measures, then invoke the continuity of the Wasserstein cost.

\textit{Stage 1: Weak convergence of empirical measures.} Recall that a sequence of probability measures $(\mu_n)$ converges weakly to $\mu$ if $\int f \diff\mu_n \rightarrow \int f \diff\mu$ for every bounded continuous test function $f$. Since $\Omega$ is compact and $T$ is continuous, for any bounded continuous $f : \Omega \rightarrow \R$, the composition $f \circ T$ is again bounded and continuous. Applying the almost sure weak convergence of empirical measures---see for instance \citep[Theorem 10.4.1]{legall2006integration}---to both the samples $\*x_i$ and the transformed samples $T(\*x_i)$ yields, almost surely, $\emp*\rho \rightarrow \rho$ and $T\sharp \emp*\rho \rightarrow T\sharp \rho$ weakly.

\textit{Stage 2: Continuity of the Wasserstein cost.} Having established that both $\emp*\rho \rightarrow \rho$ and $T \sharp \emp*\rho \rightarrow T \sharp \rho$ weakly almost surely, we invoke \citep[Theorem 1.51]{santambrogio2015optimal}, which states that on a compact metric space, if two sequences of measures converge weakly ($\mu_n \rightharpoonup \mu$ and $\nu_n \rightharpoonup \nu$) and the cost $c$ is continuous, then $W_c(\mu_n, \nu_n) \rightarrow W_c(\mu, \nu)$. Applying this theorem yields $W_c(\emp*\rho, T\sharp\emp*\rho) \rightarrow W_c(\rho, T\sharp\rho)$ almost surely.

\textbf{Conclusion.} Since both the displacement cost and the Wasserstein cost converge almost surely, their difference---the Monge gap---converges as well: $\mathcal{M}^c_{\emp*\rho}(T) \rightarrow \mathcal{M}^c_{\rho}(T)$ almost surely.
\end{proof}

\subsection{Proof of \ref{prop:more-do-less}.}
\label{sec:more-do-less}

\begin{restateresult}
\PropMoreDoLessMG*
\end{restateresult}

\begin{proof}
The proof proceeds in three steps: we first show that the zero Monge gap implies the optimality of the coupling induced by $T$ on $\rho$, then transfer this optimality to the measure $\mu$ under either of the two hypotheses, and finally conclude using the equivalence between cyclical monotonicity and coupling optimality on compact domains.

Let $T, \mu, \nu$ as described and suppose that $\mathcal{M}_\rho^c(T)=0$.

\textbf{Step 1: Optimality of $T$ on $\rho$.} Since $\mathcal{M}_\rho^c(T) = 0$, the map $T$ achieves the optimal transport cost between $\rho$ and $T\sharp\rho$, meaning that the induced coupling $(\mathrm{Id}, T)\sharp\rho$ is an optimal coupling between $\rho$ and $T \sharp \rho$. By \Cref{thm:bg-cyclical-monotonicity}---which states that the support of any optimal coupling is $c$-cyclically monotone ($c$-CM)---we conclude that $\supp\left( (\mathrm{Id}, T)\sharp\rho \right)$ is a $c$-CM set.

\textbf{Step 2: Transfer to $\mu$.} We now show that the coupling induced by $T$ on $\mu$ also has $c$-CM support.

\textit{Case 1:} Assume that $\supp(\mu)\subset\supp(\rho)$ and that $T$ is continuous. Then the map $G : \*x \mapsto (\*x, T(\*x))$ is continuous. Since $\supp(\mu)\subset\supp(\rho)$, we obtain
$$
G(\supp(\mu)) \subset G(\supp(\rho)).
$$
Moreover, for any Borel probability measure $\eta$ on the compact set $\Omega$, continuity of $G$ implies
$$
\supp(G\sharp\eta)=G(\supp(\eta)).
$$
Applying this identity to $\eta=\mu$ and $\eta=\rho$ therefore yields
$$
\supp\left( (\mathrm{Id}, T)\sharp\mu \right) \subset \supp\left( (\mathrm{Id}, T)\sharp\rho \right).
$$

\textit{Case 2:} Assume that $\mu \ll \rho$. Since pushforwards preserve absolute continuity, we have
$$
(\mathrm{Id}, T)\sharp\mu \ll (\mathrm{Id}, T)\sharp\rho.
$$
Indeed, if $A \subset \Omega \times \Omega$ satisfies $((\Id,T)\sharp\rho)(A)=0$, then
$$
\rho\!\left((\Id,T)^{-1}(A)\right)=0,
$$
and therefore $\mu\!\left((\Id,T)^{-1}(A)\right)=0$ by $\mu \ll \rho$, which implies $((\Id,T)\sharp\mu)(A)=0$. Hence,
$$
\supp\left( (\mathrm{Id}, T)\sharp\mu \right) \subset \supp\left( (\mathrm{Id}, T)\sharp\rho \right).
$$

In both cases, since $c$-cyclical monotonicity is a property of sets and any subset of a $c$-CM set is still $c$-CM, it follows that $\supp\left( (\mathrm{Id}, T)\sharp\mu \right)$ is also $c$-CM.

\textbf{Step 3: Conclusion.} Since $\Omega$ is compact and $c$ is continuous, $c$ is in particular uniformly continuous and bounded on $\Omega \times \Omega$. We can therefore apply \Cref{thm:bg-cyclical-monotonicity}, which states that a coupling whose support is $c$-CM is necessarily optimal between its marginals. Applying this to $(\mathrm{Id}, T)\sharp\mu$---whose marginals are $\mu$ and $T\sharp\mu = \nu$---yields the optimality of $T$ as a transport map from $\mu$ to $\nu$. Therefore, $T$ is a $c$-OT map from $\mu$ to $\nu$.
\end{proof}

\subsection{On the positivity of the empirical entropic Monge gap}
\label{sec:positivity}

Assume throughout this subsection that $n \geq 2$. The strict positivity of the entropic Monge gap follows from the fact that entropic regularization strictly decreases the OT cost below the unregularized value, thereby increasing the gap.

Recall that 
\begin{align*}
\begin{split}
\mathcal{M}^c_{\emp*\rho, \varepsilon}(T) 
& \eqdef \tfrac{1}{n} \sum_{i=1}^n c(\*x_i, T(\*x_i)) - W_{c, \varepsilon}(\emp*\rho, T \sharp \emp*\rho)\, \\
& = \tfrac{1}{n} \sum_{i=1}^n c(\*x_i, T(\*x_i)) - \min_{\*P \in U_n}\langle \*C, \*P \rangle - \varepsilon H(\*P)
\end{split}
\end{align*}
with $\*C = [c(\*x_i, T(\*x_i)]_{1\leq i,j\leq n}$ and where $H(\*P) = -\sum_{i,j=1}^n \*P_{ij}\log(\*P_{ij})$ denotes the discrete entropy. Note that for any $\*P \in U_n$ that is not a vertex of $U_n$ (i.e., not a rescaled permutation matrix), $H(\*P) > 0$ since the entries $\*P_{ij}$ are not all in $\{0, 1/n\}$. For any coupling $\*P \in U_n$, the entropy penalty satisfies $-\varepsilon H(\*P)  = \varepsilon \sum_{i,j=1}^n \*P_{ij} \log(\*P_{ij}) < 0$, so:
$$\langle \*P, \*C\rangle -\varepsilon H(\*P) < \langle \*P, \*C\rangle.$$
Since this strict inequality holds for every $\*P \in U_n$, applying minimization on both sides yields:
$$W_{c, \varepsilon}(\emp*\rho, T\sharp\emp*\rho) < W_{c, 0}(\emp*\rho, T\sharp\emp*\rho),$$
and therefore, subtracting from the displacement cost: 
$$
\mathcal{M}^c_{\emp*\rho, \varepsilon}(T) > \mathcal{M}^c_{\emp*\rho, 0}(T) = \mathcal{M}^c_{\emp*\rho}(T)\geq 0. 
$$
In other words, the entropic regularization introduces a controlled bias that makes the Monge gap strictly positive, which is beneficial for optimization as it eliminates flat regions near zero.

\subsection{Proof of Proposition~\ref{prop:gradient-entropic-mg}.}
\label{sec:gradient-entropic-mg}

\begin{proof}
We write the entropic Monge gap as the difference between a displacement term and an entropic OT value function:
\begin{align*}
\mathcal{M}^c_{\emp*\rho,\varepsilon}(T_\theta)
= \underbrace{\tfrac{1}{n}\sum_{i=1}^n c(\*x_i,T_\theta(\*x_i))}_{=:D(\theta)}
- \underbrace{W_{c,\varepsilon}(\emp*\rho,T_\theta\sharp\emp*\rho)}_{=:E(\theta)}.
\end{align*}
We compute the gradient of each term separately.

\textbf{Step 1: Gradient of the displacement term.} Since only the second argument depends on $\theta$, one has directly
\begin{align*}
\nabla_\theta D(\theta)
= \tfrac{1}{n}\sum_{i=1}^n \nabla_\theta c(\*x_i,T_\theta(\*x_i))
= \sum_{i,j=1}^n \tfrac{1}{n}\delta_{ij}\,\nabla_\theta c(\*x_i,T_\theta(\*x_j)).
\end{align*}

\textbf{Step 2: Gradient of the entropic OT term.} Let
\begin{align*}
F(\theta,\*P)
\eqdef \sum_{i,j=1}^n \*P_{ij}\,c(\*x_i,T_\theta(\*x_j)) - \varepsilon H(\*P),
\qquad \*P \in U_n.
\end{align*}
Then
\begin{align*}
E(\theta)=\min_{\*P\in U_n} F(\theta,\*P).
\end{align*}
Because $\varepsilon>0$, the function $\*P \mapsto F(\theta,\*P)$ is strongly convex on the compact convex set $U_n$, hence admits a unique minimizer, denoted $\*P^\varepsilon(\theta)$. Moreover, for fixed $\*P$, the map $\theta \mapsto F(\theta,\*P)$ is differentiable. We can therefore apply Danskin's theorem to obtain
\begin{align*}
\nabla_\theta E(\theta)
= \nabla_\theta F(\theta,\*P^\varepsilon(\theta))
= \sum_{i,j=1}^n \*P^\varepsilon_{ij}\,\nabla_\theta c(\*x_i,T_\theta(\*x_j)).
\end{align*}

\textbf{Step 3: Conclusion.} Combining the two expressions yields
\begin{align*}
\nabla_\theta \mathcal{M}^c_{\emp*\rho,\varepsilon}(T_\theta)
&= \nabla_\theta D(\theta)-\nabla_\theta E(\theta) \\
&= \sum_{i,j=1}^n \left(\tfrac{1}{n}\delta_{ij}-\*P^\varepsilon_{ij}\right)\nabla_\theta c(\*x_i,T_\theta(\*x_j)),
\end{align*}
which is the claimed formula.
\end{proof}

\subsection{Proof of Proposition~\ref{prop:monge-gap-affine}.}
\label{sec:monge-gap-affine}

\begin{proof}
Let $\rho = \mathcal{N}(0,\*I_d)$ and $T_{\*A,\*b}(\*x)=\*A\*x+\*b$ with $\*A \in S_d(\R)$, $\*b\in\R^d$. Since $\*A$ is symmetric, we have $\*A\*A^\top=\*A^2$, and therefore
\begin{align*}
T_{\*A,\*b}\sharp\rho = \mathcal{N}(\*b,\*A^2).
\end{align*}

We work with the quadratic cost $c(\*x,\*y)=\tfrac{1}{2}\|\*x-\*y\|_2^2$. The Brenier map from $\mathcal{N}(0,\*I_d)$ to $\mathcal{N}(\*b,\*A^2)$ is
\begin{align*}
T^\star(\*x)=|\*A|\*x+\*b,
\end{align*}
where $|\*A|=(\*A^2)^{1/2}$. Indeed, $|\*A|$ is symmetric positive semidefinite and satisfies
\begin{align*}
|\*A|\,|\*A|^\top = |\*A|^2 = \*A^2,
\end{align*}
so $T^\star\sharp\rho = \mathcal{N}(\*b,\*A^2)$, and Brenier's theorem identifies it as the optimal map.

By definition of the Monge gap,
\begin{align*}
\mathcal{M}^2_\rho(T_{\*A,\*b})
&= \int c(\*x,T_{\*A,\*b}(\*x))\,\diff\rho(\*x) - W_c(\rho,T_{\*A,\*b}\sharp\rho) \\
&= \tfrac{1}{2}\mathbb{E}_\rho\left[\|(I_d-\*A)\*x-\*b\|_2^2\right]
 - \tfrac{1}{2}\mathbb{E}_\rho\left[\|(I_d-|\*A|)\*x-\*b\|_2^2\right].
\end{align*}
Expanding the squared norms and using $\mathbb{E}_\rho[\*x]=0$ and $\mathbb{E}_\rho[\*x\*x^\top]=\*I_d$, the mixed terms vanish and the $\|\*b\|^2$ terms cancel, giving
\begin{align*}
\mathcal{M}^2_\rho(T_{\*A,\*b})
&= \tfrac{1}{2}\mathrm{tr}\!\left((I_d-\*A)^2\right)
 - \tfrac{1}{2}\mathrm{tr}\!\left((I_d-|\*A|)^2\right).
\end{align*}
Since $\*A$ and $|\*A|$ are symmetric, we expand:
\begin{align*}
\mathrm{tr}\!\left((I_d-\*A)^2\right)
&= \mathrm{tr}(I_d) - 2\mathrm{tr}(\*A) + \mathrm{tr}(\*A^2), \\
\mathrm{tr}\!\left((I_d-|\*A|)^2\right)
&= \mathrm{tr}(I_d) - 2\mathrm{tr}(|\*A|) + \mathrm{tr}(|\*A|^2).
\end{align*}
But $|\*A|^2=\*A^2$, so the quadratic terms cancel and we obtain
\begin{align*}
\mathcal{M}^2_\rho(T_{\*A,\*b})
= \mathrm{tr}(|\*A|)-\mathrm{tr}(\*A).
\end{align*}

Finally, if $\lambda_1,\ldots,\lambda_d$ are the eigenvalues of the symmetric matrix $\*A$, then the eigenvalues of $|\*A|$ are $|\lambda_1|,\ldots,|\lambda_d|$. Therefore,
\begin{align*}
\mathcal{M}^2_\rho(T_{\*A,\*b})
&= \sum_{i=1}^d (|\lambda_i|-\lambda_i)
 = 2\sum_{i=1}^d (\lambda_i)_-,
\end{align*}
which proves the formula. The independence from $\*b$ is immediate from the cancellation above, and
\begin{align*}
\mathcal{M}^2_\rho(T_{\*A,\*b})=0
\quad \Longleftrightarrow \quad
(\lambda_i)_-=0 \text{ for all } i
\quad \Longleftrightarrow \quad
\*A\in S_d^+(\R),
\end{align*}
which proves the characterization of the zero set.
\end{proof}

\subsection{Proof of \ref{prop:convexity}.}
\label{sec:details-convexity}

\begin{restateresult}
\PropConvexityMG*
\end{restateresult}

\begin{proof}
We prove convexity for the empirical (entropic) Monge gap $\mathcal{M}^2_{\emp*\rho, \varepsilon}$ by reformulating it as a matrix-input function and showing it is a maximum of affine functions. We then restrict to $\varepsilon = 0$ to obtain sub-additivity and positive homogeneity, and finally extend these properties to the population Monge gap $\mathcal{M}^2_\rho$ by pointwise convergence via Proposition~\ref{prop:consistency}.

\textbf{Step 1: Matrix reformulation.} We start by studying $\mathcal{M}_{\emp*\rho, \varepsilon}^2$ since it can be reformulated as a matrix input function. Indeed, it only depends on $T$ via its values on the support of $\emp*\rho$, namely $\*x_1, ..., \*x_n$. Therefore, we write $\*t_i \eqdef T(\*x_i)$ and study:
$$
r(\*T) :=\tfrac{1}{2n} \|\*X - \*T\|_F^2 - W_{\ell_2^2, \varepsilon}(\emp*\rho, \rho_{\*T})\,,
$$
where $\*X, \*T\in \R^{n\times d}$ contain observations $\*x_i$ and $\*t_i$ respectively, stored as rows, and $\rho_{\*T}$ is the discrete measure supported on the $\*t_i$. 

\textbf{Step 2: Expanding the OT cost.} We now expand the inner OT cost to isolate the dependence on $\*T$. Since $\*C = \left[\tfrac{1}{2}\| \*x_i - \*t_j\|_2^2\right]_{1 \leq i,j \leq n}$, for any $\*P \in U_n$:
\begin{align*}
\begin{split}
2\langle \*C, \*P \rangle 
& = \sum_{i,j=1}^n \*P_{ij} \|\*x_i - \*t_j\|_2^2 \\
& = \sum_{i,j=1}^n \*P_{ij} \|\*x_i\|_2^2 + \sum_{i,j=1}^n \*P_{ij} \|\*t_j\|_2^2 - 2 \sum_{i,j=1}^n \*P_{ij} \langle \*x_i, \*t_j \rangle \\
& = \sum_{i=1}^n \|\*x_i\|_2^2 \sum_{j=1}^n \*P_{ij} + \sum_{j=1}^n \|\*t_j\|_2^2 \sum_{i=1}^n \*P_{ij} - 2 \sum_{i,j=1}^n \sum_{k=1}^d \*P_{ij} \*X_{ik} \*T_{jk} \\
& = \tfrac{1}{n} \sum_{i=1}^n \|\*x_i\|_2^2 + \tfrac{1}{n} \sum_{j=1}^n \|\*t_j\|_2^2 - 2 \sum_{k=1}^d \sum_{j=1}^n \*T_{jk} \sum_{i=1}^n \*P_{ij} \*X_{ik} \\
& = \tfrac{1}{n} \|\*X\|_F^2 + \tfrac{1}{n} \|\*T\|_F^2 - 2 \langle \*T, \*P^\top \*X \rangle
\end{split}
\end{align*}
where in the fourth line we used the marginal constraint $\sum_j \*P_{ij} = \sum_i \*P_{ij} = \tfrac{1}{n}$.

\textbf{Step 3: Max-of-affine representation.} Substituting the expansion above and cancelling the terms that do not depend on $\*P$, we get:
\begin{align*}
\begin{split}
r(\*T) 
& = \tfrac{1}{2n} \|\*X - \*T\|_F^2 - W_{\ell_2^2, \varepsilon}(\emp*\rho, \rho_\*T) \\ 
& = \tfrac{1}{2n} \|\*X - \*T\|_F^2 - \min_{\*P \in U_n} \langle \*C, \*P \rangle - \varepsilon H(\*P) \\ 
& = - \tfrac{1}{n}\langle \*T, \*X \rangle - \min_{\*P \in U_n} - \langle \*T, \*P^\top \*X \rangle - \varepsilon H(\*P)\\
& = \max_{\*P \in U_n} \langle \*T, (\*P-\tfrac{1}{n}I_n)^\top \*X \rangle + \varepsilon H(\*P) \\
& = \max_{\*P \in U_n} r_\*P(\*T)
\end{split}
\end{align*}
where $r_\*P : \*T \mapsto \langle \*T, (\*P-\tfrac{1}{n}I_n)^\top \*X \rangle + \varepsilon H(\*P)$.

Each $r_\*P$ is an affine function of $\*T$ (the term $\varepsilon H(\*P)$ is a constant that does not depend on $\*T$). The function $r$ is therefore a pointwise maximum of affine functions, which implies convexity:
\begin{itemize}
\item \textit{Convexity}: the pointwise maximum of convex (in particular affine) functions is convex~\citep[\S 3.2.3]{boyd2004convex}.
\end{itemize}
By construction, for all vector fields $T$, $\mathcal{M}^2_{\emp*\rho, \varepsilon}(T) = r(\*T)$, so $\mathcal{M}^2_{\emp*\rho, \varepsilon}$ is convex for every $\varepsilon \geq 0$.

When $\varepsilon = 0$, the affine pieces reduce to $r_\*P(\*T) = \langle \*T, (\*P-\tfrac{1}{n}I_n)^\top \*X \rangle$, which are linear. Therefore:
\begin{itemize}
\item \textit{Sub-additivity}: for any $\*T, \*T'$, $r(\*T + \*T') = \max_\*P [r_\*P(\*T) + r_\*P(\*T')] \leq \max_\*P r_\*P(\*T) + \max_\*P r_\*P(\*T') = r(\*T) + r(\*T')$.
\item \textit{Positive homogeneity}: for any $\lambda > 0$, $r(\lambda \*T) = \max_\*P \lambda r_\*P(\*T) = \lambda \max_\*P r_\*P(\*T) = \lambda r(\*T)$.
\end{itemize}
Hence $\mathcal{M}^2_{\emp*\rho, 0}$ is convex, sub-additive and positively homogeneous.

\textbf{Step 4: Extension to the population Monge gap.} We now pass from the empirical functional to the population one by applying Proposition~\ref{prop:consistency} to finitely many maps at a time. Let $T, T' : \Omega \to \Omega$ be continuous and $\lambda \in [0,1]$. Since $\lambda T + (1-\lambda)T'$ is again continuous, Proposition~\ref{prop:consistency} applies simultaneously to the three maps $T$, $T'$, and $\lambda T + (1-\lambda)T'$. Therefore, almost surely,
\begin{align*}
\mathcal{M}^2_{\emp*\rho,0}(\lambda T + (1-\lambda)T')
&\leq \lambda \mathcal{M}^2_{\emp*\rho,0}(T) + (1-\lambda)\mathcal{M}^2_{\emp*\rho,0}(T').
\end{align*}
Passing to the limit yields
\begin{align*}
\mathcal{M}^2_{\rho}(\lambda T + (1-\lambda)T')
&\leq \lambda \mathcal{M}^2_{\rho}(T) + (1-\lambda)\mathcal{M}^2_{\rho}(T'),
\end{align*}
which proves convexity on the class of continuous maps. The same argument, now applied to the pairs $(T,T')$ and $(T+T')$ on the one hand, and $(T,\alpha T)$ on the other hand, transfers sub-additivity and positive homogeneity from $\mathcal{M}^2_{\emp*\rho,0}$ to $\mathcal{M}^2_\rho$.
\end{proof}

\subsection{Proof of \ref{prop:lipschitzness}.}
\label{sec:details-lipschitzness}

\begin{restateresult}
\PropLipschitznessMG*
\end{restateresult}

\begin{proof}
We proceed in four steps: (1) bound the Lipschitz constant of each affine piece $r_\*P$; (2) deduce the Lipschitz constant of $r$ as a pointwise maximum; (3) translate from matrix norms to $L_2$ norms; and (4) pass to the population limit via consistency.

\textbf{Step 1: Lipschitz constant of each $r_\*P$.} We first study the Lipschitz continuity of $\mathcal{M}^2_{\emp*\rho, \varepsilon}$ w.r.t. $\|\cdot\|_{L_2(\emp*\rho)}$, which reduces to studying the Lipschitz continuity of $r$ w.r.t. $\|\cdot \|_F$. Since $r = \max_\*P r_\*P$, we begin by bounding the Lipschitz constant of each $r_\*P$. Recall that $r_\*P(\*T) = \langle \*T, (\*P - \tfrac{1}{n}I_n)^\top \*X \rangle + \varepsilon H(\*P)$, so for any $\*T, \*T'$:
$$|r_\*P(\*T) - r_\*P(\*T')| = |\langle \*T - \*T', (\*P - \tfrac{1}{n}I_n)^\top \*X \rangle|.$$
As an affine map induced by the matrix $(\*P - \tfrac{1}{n}I_n)^\top \*X$, each $r_\*P$ is $\|(\*P - \tfrac{1}{n}I_n)^\top \*X\|_\op $-Lipschitz continuous w.r.t.\ the Frobenius norm. We now bound this operator norm. One has:
\begin{align}
\|(\*P - \tfrac{1}{n}I_n)^\top \*X \|_{\op} 
\label{ineq:sub-multiplicativity}
& \leq \|(\*P - \tfrac{1}{n}I_n)^\top \|_{\op} \| \*X \|_{\op} \\
\label{ineq:triangular-inequality}
& \leq (\|\*P \|_\op + \tfrac{1}{n} \|I_n\|_\op) \| \*X \|_{\op} \\
\label{ineq:eigenvalue}
& = \tfrac{2}{n} \| \*X \|_{\op}
\end{align}
where \ref{ineq:sub-multiplicativity} follows from the sub-multiplicativity of the operator norm, \ref{ineq:triangular-inequality} from the triangle inequality, and \ref{ineq:eigenvalue} from the fact that $\|\*P\|_\op = \tfrac{1}{n}$ since $\*P \in U_n$. To see why: write $\*P = \tfrac{1}{n} \*Q$ where $\*Q$ is a bi-stochastic matrix. The matrix $\*Q^\top\*Q$ is also bi-stochastic, so its largest eigenvalue is $1$ (the Perron--Frobenius eigenvector is the constant vector $\*1_n/\sqrt{n}$, with eigenvalue $1$). Therefore, $\|\*Q\|_\op = \sqrt{\lambda_{\max}(\*Q^\top\*Q)} = 1$ and $\|\*P\|_\op = \tfrac{1}{n}$ by homogeneity. 

\textbf{Step 2: Lipschitz constant of $r$.} Since each $r_\*P$ is $\tfrac{2}{n}\|\*X\|_\op$-Lipschitz continuous with the \textit{same} Lipschitz constant (independent of $\*P$), the pointwise maximum $r$ inherits this Lipschitz constant. Indeed, for any $\*T, \*T' \in \R^{n \times d}$, one has:
\begin{align}
\label{eq:lipschitzness-of-r}
\begin{split}
| r(\*T) - r(\*T') | 
& = | \max_{P\in U_n} r_\*P(\*T) - \max_{P\in U_n} r_\*P(\*T') | \\
& \leq \max_{P\in U_n} | r_\*P(\*T) - r_\*P(\*T') | \\
& \leq \tfrac{2}{n} \|\*X\|_\op \|\*T - \*T'\|_F
\end{split}
\end{align}

\textbf{Step 3: From matrix norms to $L_2$ norms.} We now reformulate the Frobenius and operator norms in terms of statistical quantities to express the Lipschitz constant in a more interpretable form.
Recalling that $\*X$ is the matrix containing the $\*x_i$ as rows, one has:
\begin{align}
\label{eq:reformulation-op-norm}
\begin{split}
\tfrac{1}{\sqrt{n}} \|\*X\|_\op 
= \tfrac{1}{\sqrt{n}} \left( \lambda_{\max}\left(\*X^\top \*X\right) \right)^{1/2}
=  \left(\lambda_{\max}\left(\tfrac{1}{n} \sum_{i=1}^n \*x_i\*x_i^\top\right)\right)^{1/2} 
= \left(\lambda_{\max}\left(\mathbb{E}_{\emp*\rho}[XX^\top]\right)\right)^{1/2}
\end{split}
\end{align}

Similarly, for two vector fields $T, T' : \Omega \rightarrow \Omega$, since $\*T$ is the matrix containing the $\*t_i = T(\*x_i)$ as rows and similarly for $\*T'$, one has:
\begin{align}
\label{eq:reformulation-frob-norm}
\begin{split}
\tfrac{1}{\sqrt{n}} \|\*T - \*T'\|_F 
= \left(
\tfrac{1}{n}
\sum_{i=1}^n \|T(\*x_i) - T'(\*x_i)\|_2^2
\right)^{1/2}
=  \|T - T'\|_{L_2(\emp*\rho)}
\end{split}
\end{align}

Therefore, combining Equations \eqref{eq:reformulation-op-norm} and \ref{eq:reformulation-frob-norm}, Equation~\eqref{eq:lipschitzness-of-r} can be reformulated as:
\begin{align}
\label{eq:empirical-lipschitzness}
\begin{split}
& | r(\*T) - r(\*T') | \leq \tfrac{2}{n} \|\*X\|_\op \|\*T - \*T'\|_F \\
\Leftrightarrow \quad 
& |\mathcal{M}^2_{\emp*\rho, \varepsilon}(T) - \mathcal{M}^2_{\emp*\rho, \varepsilon}(T') | \leq 
\underbrace{2 \left(\lambda_{\max}\left(\mathbb{E}_{\emp*\rho}[XX^\top]\right)\right)^{1/2}}_{C(\emp*\rho)}
\|T - T'\|_{L_2(\emp*\rho)}
\end{split}
\end{align}
which proves the $C(\emp*\rho)-$ Lipschitz continuity of of $\mathcal{M}^2_{\emp*\rho, \varepsilon}$.

\textbf{Step 4: Extension to the population Monge gap.} We now extend the result to $\mathcal{M}_\rho^2$. Let $T,T' : \Omega \to \Omega$ be continuous. By Proposition~\ref{prop:consistency}, $\mathcal{M}^2_{\emp*\rho,0}(T) \to \mathcal{M}^2_{\rho}(T)$ and $\mathcal{M}^2_{\emp*\rho,0}(T') \to \mathcal{M}^2_{\rho}(T')$ almost surely. Moreover, by the SLLN, the empirical $L_2$ norm converges almost surely: $\|T - T'\|_{L_2(\emp*\rho)} \rightarrow \|T - T'\|_{L_2(\rho)}$. For the Lipschitz constant, by the SLLN applied to the outer products $\*x_i\*x_i^\top$, the empirical second moment $\mathbb{E}_{\emp*\rho}[XX^\top] = \tfrac{1}{n}\sum_{i=1}^n \*x_i\*x_i^\top$ converges almost surely to $\mathbb{E}_{\rho}[XX^\top]$. Since $\*A \mapsto \lambda_{\max}(\*A)$ is continuous on $S_d^+(\R)$ (it is a norm on this cone), so is $\*A \mapsto \left(\lambda_{\max}(\*A)\right)^{1/2}$. Therefore, $C(\emp*\rho) \rightarrow C(\rho)$ almost surely. Passing to the limit in Equation~\eqref{eq:empirical-lipschitzness} with $\varepsilon=0$ yields:
\begin{align*}
|\mathcal{M}^2_{\rho}(T) - \mathcal{M}^2_{\rho}(T')| \leq \underbrace{2\left( \lambda_{\max}(\mathbb{E}_{\rho}[XX^\top]) \right)^{1/2}}_{C(\rho)} \|T - T'\|_{L_2(\rho)}
\end{align*}
which proves the $C(\rho)-$ Lipschitz continuity of $\mathcal{M}^2_{\rho}$ on the class of continuous maps.
\end{proof}

%% file: papers/monge_gap_icml/sections/conservativity.tex
\section{The Conservativity Regularizer}
\label{sec:conservativity}

This section provides the theoretical motivation, convexity analysis, and efficient estimation procedure for the conservativity regularizer $\mathcal{C}_\rho$ introduced in Definition~\ref{def:conservativity-regularizer}.

\subsection{Theoretical Motivation}

The conservativity regularizer is motivated by the Poincar\'e lemma. By the Poincar\'e lemma \citep[Theorem 4.1, Chap. V]{lang2001fundamental}, on a star-shaped domain $\Omega \subset \R^d$, any closed differential form is exact. Namely, any differentiable vector field whose Jacobian is symmetric on $\Omega$ is a gradient field, i.e., for any differentiable
$F : \Omega \rightarrow \Omega$:
\begin{align*}
\forall \*x \in \Omega, \, \jac_\*x F = \jac_\*x^\top F 
\,
\Leftrightarrow 
\, 
\exists f : \R^d \rightarrow \R, \text{ s.t. } F = \nabla f\,.
\end{align*}
Since the optimal dual potential gradient $\nabla\varphi^\star$ is by definition a conservative vector field, enforcing Jacobian symmetry on the parameterized vector field $F_\theta$ encourages it to be conservative---i.e., to be the gradient of some scalar potential. Rather than imposing this constraint exactly (which would require architectural constraints such as ICNNs), the regularizer $\mathcal{C}_\rho$ penalizes the degree of asymmetry in the Jacobian, providing a soft enforcement.

\subsection{Convexity}

\begin{proposition}[Convexity of the conservativity regularizer]
\label{prop:convexity-conservativity}
The regularizer $F\mapsto \mathcal{C}_\rho(F)$ is convex on differentiable vector fields.
\end{proposition}
\begin{proof}
For any $\*x \in \supp(\rho)$, the functional $F \mapsto \|\jac_\*x F - \jac_\*x^\top F\|_2^2$ is convex as the composition of a linear operator and a convex function, so the convexity of $\mathcal{C}_\rho$ follows from linearity of the expectation. 
\end{proof}

\subsection{Efficient Estimation via the Hutchinson Trace Estimator}

Similar to the Monge gap, we use an empirical estimator for $\mathcal{C}_{\emp*\rho}(F)$. However, for large dimension $d$, computing the full Jacobian $\jac_{\*x} F$ might be too costly. We use instead the \citet{hutchinson1990stochastic} trace estimator, which turns pointwise Jacobians to pointwise Jacobian vector products (JVPs) and vector Jacobian products (VJPs). Indeed, for any $\*A \in \R^{d \times d}$, using the fact that $\Id = \mathbb{E}_{V \sim \mathcal{N}(0, \Id)}[VV^\top]$, one has:
\begin{align*}
\begin{split}
\mathrm{Tr}(\*A) 
& = \mathrm{Tr}(\*A \, \Id) \\
& = \mathrm{Tr}(\*A \, \mathbb{E}_{V \sim \mathcal{N}(0, \Id)}[VV^\top]) \\
& = \mathrm{Tr}(\mathbb{E}_{V \sim \mathcal{N}(0, \Id)}[\*A \, VV^\top]) \\
& = \mathbb{E}_{V \sim \mathcal{N}(0, \Id)}[\mathrm{Tr}(\*A \, VV^\top)] \\
& = \mathbb{E}_{V \sim \mathcal{N}(0, \Id)}[\mathrm{Tr}(V^\top\, \*A \, V)] \\
& = \mathbb{E}_{V \sim \mathcal{N}(0, \Id)}[V^\top\, \*A \, V]
\end{split}
\end{align*}

Therefore, applying the above formula inside the expectation defining the conservative regularizer, one has:
\begin{align*}
\mathcal{C}_\rho(F) 
& = \mathbb{E}_{X \sim \rho} \left[\|\jac_X F - \jac_X^T F \|_F^2\right] \\
& = \mathbb{E}_{X \sim \rho} \left[\mathrm{Tr}\left((\jac_X F - \jac_X^T)^\top (\jac_X F - \jac_X^T)\right) \right] \\
& = \mathbb{E}_{X \sim \rho} \left[\mathbb{E}_{V \sim \mathcal{N}(0, \Id)}\left[V^\top(\jac_X F - \jac_X^T)^\top (\jac_X F - \jac_X^T)V\right] \right] \\
& = \mathbb{E}_{X \sim \rho} \left[\mathbb{E}_{V \sim \mathcal{N}(0, \Id)}\left[ \|\jac_X F V - \jac_X^T V\|_2^2 \right] \right] \\
& = \mathbb{E}_{(X, V) \sim \rho \otimes \mathcal{N}(0, \Id)} \left[ \|\jac_X F V - \jac_X^T V\|_2^2 \right] 
\end{align*}

Using samples $\*x_1, ..., \*x_n \simiid \rho$ and $\*y_1, ..., \*v_m \simiid \mathcal{N}(0, \Id)$, its empirical counterpart translates to
\begin{align}
\label{eq:empirical-conservative}
\begin{split}
\mathcal{C}_{\emp*\rho}(F) 
& = \frac{1}{nm}\sum_{i=1}^n \sum_{j=1}^m \|\jac_{\*x_i} F \*v_j - \jac_{\*x_i} F^\top \*v_j \|_2^2 \\
& = \frac{1}{nm}\sum_{i=1}^n \sum_{j=1}^m \|\texttt{jvp}(F)(\*x_i, \*v_j) - \texttt{vjp}(F)(\*x_i, \*v_j) \|_2^2\,,
\end{split}
\end{align}

where \texttt{jvp} and \texttt{vjp} denote respectively the Jacobian Vector Product and Vector Jacobian Product operators.
Using the JAX framework \cite{jax2018github}, these operations can be carried out using the \texttt{jax.vjp} and \texttt{jax.jvp} primitives. Consequently, the \citet{hutchinson1990stochastic} trace estimator replaces the calculation of the full jacobians $\jac_{\*x_i} F$ and $\jac_{\*x_i}^\top F$ in each $\*x_i$, by the calculation of $m$ \texttt{jvp} and \texttt{vjp}. We need to choose $m \ll d$ to gain computational efficiency. Indeed, computing the full Jacobians  $\jac_{\*x_i}F$ and $\jac_{\*x_i}F^\top$ requires the computation of respectively $d$ JVPs and VJPs, instantiated along the vectors of the canonical basis of $\R^d$.

%% file: papers/monge_gap_icml/sections/numerical_details.tex
\section{Implementation and experimental details}
\label{sec:numerical_details}

\subsection{Using the Monge gap in practice.}
\label{sec:reproucibility}
The \texttt{monge\_gap} function is implemented in the OTT-JAX \cite{cuturi2022optimal} package. We also provide a \texttt{MapEstimator} solver to fit $c$-OT maps, for an arbitrary cost function $c$. The user simply needs to instantiate the solver with a fitting loss $\Delta$ and a cost function $c$, then it approximates a $c$-OT map. 

\subsection{Initializer Schemes.}
\label{sec:initializers}
\begin{figure}[!htbp]
\centering
\includegraphics[width=\linewidth]{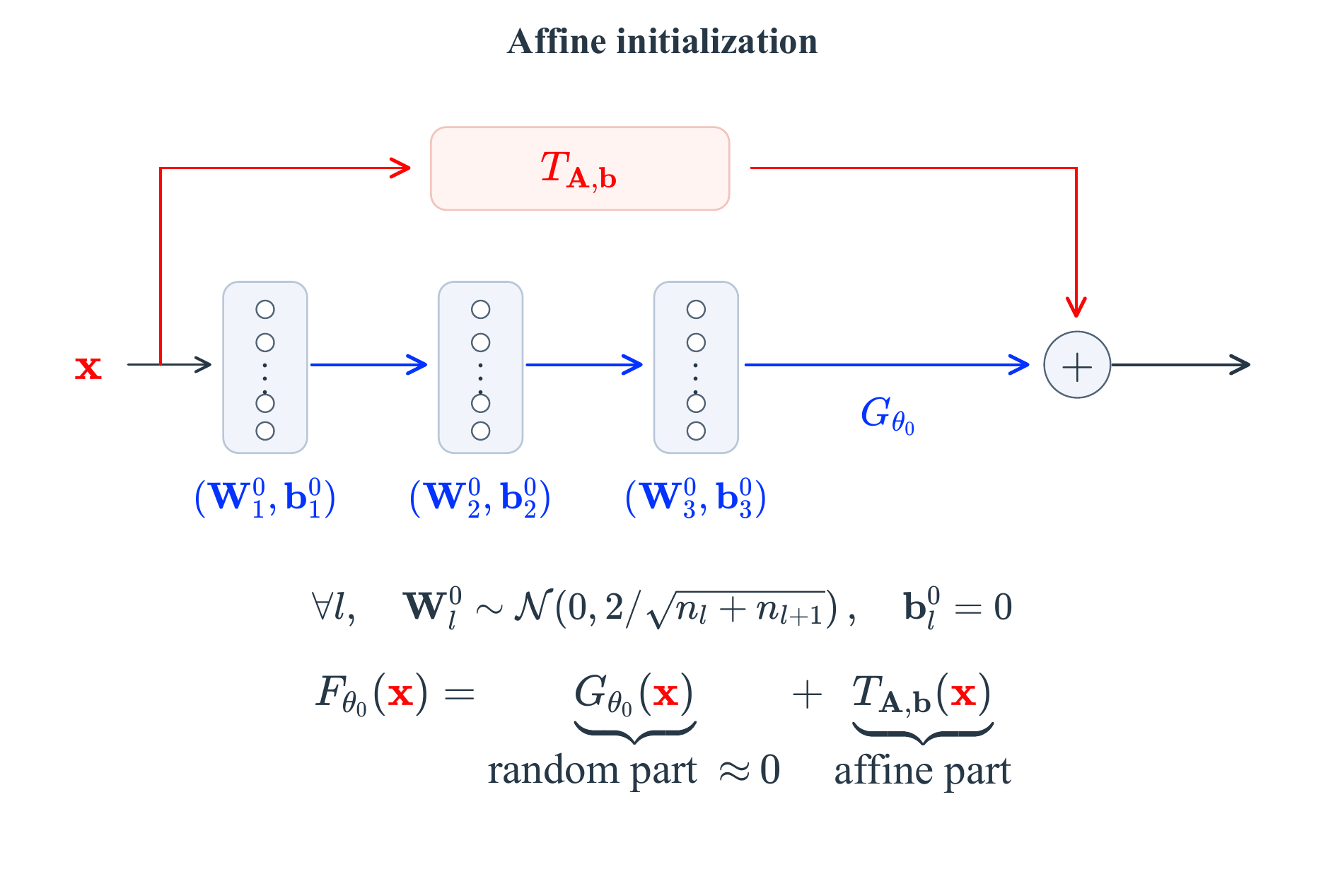}
\caption{\textbf{Initializing an MLP near a prescribed affine map.} The diagram shows a network with three hidden layers and a direct affine residual connection from input to output. The nonlinear feedforward weights are initialized using the Glorot scheme~\citep{Glorot2010UnderstandingTD} with small variance, while the residual branch implements $\*x\mapsto\*A\*x+\*b$. The initial network therefore approximates the chosen affine map. Choosing $(\*A,\*b)=(I,0)$ gives identity initialization; using the quadratic-cost optimal map between Gaussian approximations of the source and target gives Gaussian initialization. Subsequent optimization updates the network to fit non-affine transport structure.}
\label{fig:affine_init}
\end{figure}

Let $F_\theta : \R^d \rightarrow \R^d$, $\theta \in \R^p$, an MLP.
For any affine map $T_{\*A,\*b} : \*x \in \R^d \mapsto \*A\*x +\*b$ with $\*A \in \R^{d \times d}, \*b \in \R^d$, it is simple to choose $\theta_0$ such that $F_{\theta_0} \approx T_{\*A,\*b}$. One can initialize the feedforward weights randomly with relatively low variance and add a residual layer from the input layer to the output layer with parameters $(\*A, \*b)$. This approach is described in Figure \ref{fig:affine_init}. 

\begin{itemize}
\item \texttt{IdentityInit.} For generic costs, we directly parameterize $T_\theta$ as an MLP, so we initialize with a residual layer parameterizing the identity. For structured costs $c(\*x, \*y) = h(\*x - \*y)$, since we parameterize $T_\theta = \Id - \nabla h^* \circ F_\theta$ with $F_\theta$ an MLP, one typically has that for any $\*x_0 \in \R^d$ close to $0$, $\nabla h^* (\*x_0 ) \approx 0$. Thus, in this case, we don't need to use a residual layer but initializing the feedforward weights randomly with a low variance provides $F_{\theta_0} \approx 0$ so $T_{\theta_0} = \Id - \nabla h^\star \circ F_{\theta_0} \approx \Id$. 
\item \texttt{GaussianInit.} This initializer uses the closed form of the OT map between Gaussian measures for the quadratic cost, which is affine.  We denote $\hat{T}_{\mathcal{N}}$ the affine OT map between the Gaussian approximations of $\mu$ and $\nu$. First, we estimate $\hat{T}_{\mathcal{N}}$ from samples, forming empirical means and covariances $(m_{\emp*\mu}, \Sigma_{\emp*\mu})$ and $(m_{\emp*\nu}, \Sigma_{\emp*\nu})$:
\begin{equation}
\hat{T}_{\mathcal{N}} : \*x \mapsto \Sigma_{\emp*\mu}^{-1/2} \left( \Sigma_{\emp*\mu}^{1/2} \Sigma_{\emp*\nu} \Sigma_{\emp*\mu}^{1/2} \right)^{1/2} \Sigma_{\emp*\mu}^{-1/2} (\*x - m_{\emp*\mu}) + m_{\emp*\nu}\,. 
\end{equation}
Square roots and inverse square roots of PSD matrices are computed with the \texttt{OTT-JAX} \cite{cuturi2022optimal} implementation of the \citet{higham_stable_1997} algorithm.
If we parameterize the map directly with an MLP, we then initialize $T_{\theta_0} \approx \hat{T}_{\mathcal{N}}$.
If we use the parameterization trick, since we use the quadratic cost, one has $T_\theta = \Id - F_\theta$ because $\nabla h^* = \Id$. Then, we initialize  $F_{\theta_0} \approx \Id - \hat{T}_{\mathcal{N}}$, so that $T_{\theta_0} \approx \hat{T}_\mathcal{N}$.
\end{itemize}


\subsection{Fixed hyperparameters across experiments.}

\textbf{Entropic regularization.} Whenever we run the Sinkhorn algorithm on a cost matrix $\*C$, we set $\varepsilon = 0.01 \cdot \mathrm{mean}(\*C)$. The only case where we use a different $\varepsilon$ value is for evaluation, when we compute the Sinkhorn divergence $S_{\ell_2^2, \varepsilon}$, for which we set $\varepsilon=0.1$ across all experiments. We use the \texttt{OTT-JAX} \cite{cuturi2022optimal} implementation of the Sinkhorn algorithm.

\textbf{Number of Hutchinson vectors.} Whenever we use the conservative regularizer, the number of Hutchinson vectors $m$ is fixed to the upper integer part of 20\% of the dimension $d$.

\textbf{ICNNs.} All ICNNs are trained with the \texttt{NeuralDualSolver} of \texttt{OTT-JAX} which implements the \citet{bunne2022supervised}'s Gaussian initializer and hence the induced specific architecture, using quadratic potentials injected in the first hidden vector. Furthermore, as suggested by \citet{makkuva2020optimal} and used in \citet{bunne2021learning, bunne2022supervised}:
\begin{itemize}
\item To represent discontinuous transport maps, it uses $\mathrm{ReLu}$ as activation function. 
\item It relaxes the positivity constraint on the feedforward weights $W_k^z$ of the ICNN $g_\theta$ s.t.\ $T_\theta = \nabla g_\theta$ with the penalty:
\begin{equation}
    R(\theta) = \sum_{W_k^z \in \theta} \|\max(-W_k^z, 0) \|_F^2
\end{equation}
\end{itemize}

\textbf{MLPs.} All MLPs use vanilla fully connected layers. To train MLPs within the \citet{fan2020scalable} saddle point problem, we follow their choice of using the $\mathrm{PRelu}$ activation function for both the Lagrange multiplier $f$ and the map $T$. For all our MLPs, we use the $\mathrm{GeLu}$ activation \cite{hendrycks2020gelu}.

\paragraph{Calibration of NN sizes.} As the employed ICNN architecture uses (i) linear residual layers from the input layer to each hidden layer and (ii) specific layers designed for Gaussian and identity initializers scheme, if we fix the number of layers and hidden units, they naturally have more parameters than the MLP with same number of layers and hidden units. In particular, the  layers suited to the initializers scheme are quadratic in the input, so the difference in parameters explodes as the dimension increases. For instance, for data in dimension $d=64$, an ICNN with hidden layer sizes [128, 64, 64] has 33,345 parameters, while an MLP with same hidden layer sizes and a residual layer from input layer to output layer for Gaussian initialization (see \S~\ref{sec:initializers}) has 24,896 parameters. Thus, the ICNN has about 33\% more parameters than the MLP. To mitigate this difference, for each experiment where we use both an ICNN and an MLP, we first fix the ICNN size, then we use an MLP with the same number of layers but we adapt the number of hidden units on each of its layers to match the number of parameters up to $1\%$. In the previous example, this leads to an MLP with hidden layer sizes [146, 82, 82] which leads to 33,662 parameters.

\Needspace{8\baselineskip}
\subsection{Synthetic Data}

\paragraph{$\ell_p^q$ costs.} We train all MLPs with $W_{\ell_2^2, \varepsilon}$ as fitting loss. For $c(\*x, \*y) = \|\*x - \*y\|_2$, we parametrize $T_\theta$ as an MLP and use $\lambda_{\mathrm{MG}} = 5$. For $c(\*x, \*y) = \tfrac{1}{1.5}\|\*x - \*y\|_{1.5}^{1. 5}$ and $c(\*x, \*y) = \tfrac{1}{2}\|\*x - \*y\|_2^2$, we parametrize $T_\theta = \Id - \nabla h^* \circ F_\theta$ with an MLP $F_\theta$ and add conservativity regularizer $\mathcal{C}_\mu$. We use $\lambda_{\mathrm{MG}} = 1$ and $\lambda_{\mathrm{cons}} = 0.01$ in both cases. All MLPs are initialized with the Identity initializer and have hidden layer sizes [128, 64, 64]. They are trained with ADAM \cite{kingma2014adam} for $K_\mathrm{iters} = 10,000$ iterations with a learning rate $\eta=0.01$ and a batch size $n = 1024$.

\paragraph{Costs on the sphere.}  We parameterize the maps with $T_\theta = \frac{F_\theta} {\|F_\theta\|_2}$ where $F_\theta$ is an MLP. We train the MLPs with $W_{\ell_2^2, \varepsilon}$ as fitting loss and set $\lambda_\mathrm{MG} = 1$ for both $c(\*x, \*y) = \arccos(\*x^\top \*y)$ and $c(\*x, \*y) = - \log(\*x^\top \*y)$. All MLPs have hidden layer sizes [128, 64, 64] and are initialized with the Identity initializer. They are trained with ADAM for $K_\mathrm{iters} = 10,000$ iterations with a learning rate $\eta=0.01$ and a batch size $n = 1024$.

\subsection{Korotin Benchmark}

\paragraph{Evaluation.} We compute both the Sinkhorn divergence $S_{\ell_2^2, \varepsilon}(\hat{T}\sharp\mu, \nu)$ and the unexplained variance $\mathcal{L}_2^{\mathrm{UV}}(\hat{T})$ to evaluate the models on $8,192$ unseen samples from the source and the target measures.

\paragraph{ICNNs.} We initialize the ICNNs using the Gaussian initializer scheme instantiated on $4,096$ samples. We optimize them using ADAM for $_\mathrm{iters} = 100,000$ and $K_\mathrm{inner\_iters} = 10$, with a learning rate $\eta = 10^{-4}$ a batch size $n=1024$. For all experiments, we us ICNNs with hidden layer sizes [max(2$d$, 128), max($d$, 64), max($d$, 64)] where $d$ is the dimension of the data. Note that we use the ICNN architecture provided by \citep[Section 4]{bunne2022supervised}, which is not the one used for $\psi_1, \psi_2$. This slightly mitigates the bias favoring ICNN-based methods induced by the benchmark pair design.

\paragraph{Our MLPs.} We initialize the MLPs testing both Gaussian and Identity initializer scheme instantiated on $4,096$ samples. We also test the Identity initializer because it generalizes to generic costs. We train MLPs with $W_{\ell_2^2, \varepsilon}$ as fitting loss. When using regularization, we set $\lambda_\mathrm{MG}=1$ and $\lambda_\mathrm{cons}=0.01$ for $d \leq 64$, and $\lambda_\mathrm{MG}=10$ and  $\lambda_\mathrm{cons}=0.1$ for $d \geq 128$. With or without regularizations, we train the MLPs for $K_\mathrm{iters} = 100,000$ iterations with a batch size $n = 1024$ and the Adam optimizer. For $d \leq 64$  we use a learning rate $\eta = 0.01$, along with a polynomial schedule of power $p=1.5$ to decrease it to $10^{-5}$. For $d \geq 64$ we change the initial learning rate to $\eta = 0.001$ but keep the same polynomial schedule. When using the Gaussian initializer scheme, we instantiate it on $4,096$ samples. We set the hidden layer sizes size according to the size of the ICNNs.

\paragraph{Saddle Point Problem \citet{fan2020scalable} MLPs.} We train the saddle point problem \cite{fan2020scalable} with two MLPs of hidden layer sizes adapted to the ICNN ones. We optimize them using ADAM for $K_\mathrm{iters} = 100,000$ and $K_\mathrm{inner\_iters} = 10$, with a batch size $n=1024$ and a learning rate $\eta = 10^{-4}$, which is the learning rate mostly used in their experiments. For the dimensions $d \geq 64$, we did not succeed in tuning the learning rate to improve the performance.

\paragraph{Entropic map.} We train the entropic map using $8,192$ from the source and the target measures and using $\varepsilon = 0.01 \cdot \mathrm{mean}(\*C)$ where $\*C$ is the cost matrix.

\subsection{Single Cell Genomics}

\label{sec:numerical_details_single_cell_genomics} 

\paragraph{Evaluation.} For each dataset, we perform a 60\%-40\% train-test split on both control and treated cells, and evaluate the models on the 40\% of unseen control and treated cells. We perform such a strong train-test split because the datasets are unbalanced: they contain fewer treated cells than control cells. As we evaluate the performances with $S_{\ell_2^2, \varepsilon}$ which is a distributional metric, we need a number of test samples high enough to make this quantity meaningful. To counteract this unbalancedness, \citet{bunne2021learning} makes a 80\%-20\% train-test split but concatenates the training and treated cells for evaluation. We do not follow this strategy to evaluate the models only on unseen treated cells.

\paragraph{MLPs.} We train all MLPs with $W_{\ell_2^2, \varepsilon}$ as fitting loss. When using regularization, we set $\lambda_\mathrm{MG}=1$ and $\lambda_\mathrm{cons}=0.01$ for the 4i data, and $\lambda_\mathrm{MG}=10$ and  $\lambda_\mathrm{cons}=0.1$ for the scRNA data. With or without regularizations, we train the MLPs for $K_\mathrm{iters} = 10,000$ iterations with a batch size $n = 512$ and the ADAM optimizer \cite{kingma2014adam} using a learning rate $\eta = 0.001$, along with a polynomial schedule of power $p=1.5$ to decrease it to $10^{-5}$. When using regularization, we initialize with the Gaussian initializer scheme trained on half of the training set. We set the hidden layer sizes according to the ones of the ICNNs.

\paragraph{ICNNs.} We use the Gaussian initializer scheme trained on half of the training set. We train the ICNNs using ADAM and learning rate $\eta = 10^{-4}$. \citet{bunne2021learning} optimize the ICNNs on $K_\mathrm{iters} = 100,000$ and $K_{\mathrm{inner\_iters}} = 10$, with a batch size $n=256$. On the other hand, since we use a batch size $n=512$ for our models and it is a fundamental hyperparameter whose increase can drastically improve performances, especially in OT based models, we adapt the batch size while keeping the same number of epochs: we train the ICNNs on $K_\mathrm{iters} = 50,000$ and $K_{\mathrm{inner\_iters}} = 10$ with $B=512$. We initialize ICNNs with Gaussian initializer \cite{bunne2022supervised} using half of the training set. For all experiments, we use ICNNs with hidden layer sizes [$128$, $128$, $64$, $64$].

%% file: appendices/B_unbalanced_monge.tex
\chapter{Additional material for Chapter~\ref{chap:unbalanced-monge}}
\label{app:unbalanced-monge}

This appendix supports the extension from balanced transport maps to learned mass reweighting in Chapter~\ref{chap:unbalanced-monge}. The proofs and coupling computation are followed by additional experiments, the UOT-FM training procedure, and implementation details. The image and single-cell tasks examine how marginal relaxation accommodates unequal population proportions; Chapter~\ref{chap:genot} subsequently uses this reweighting principle to learn stochastic couplings.

\subimport{papers/unbalanced_monge_iclr/}{sections/appendix/proofs.tex}
\subimport{papers/unbalanced_monge_iclr/}{sections/appendix/entropic_regularization.tex}
\subimport{papers/unbalanced_monge_iclr/}{sections/appendix/additional_results.tex}
\subimport{papers/unbalanced_monge_iclr/}{sections/appendix/algorithms.tex}
\subimport{papers/unbalanced_monge_iclr/}{sections/appendix/related_work.tex}

\subimport{papers/unbalanced_monge_iclr/}{sections/appendix/implementation_details.tex}

%% file: papers/unbalanced_monge_iclr/sections/appendix/proofs.tex
\section{Proofs}
\label{app:ub-proofs}
In this section, we prove Proposition~\ref{prop:rebalancing-monge-problem}, which we repeat here.
\begin{restateresult}
\PropReBalance*
\end{restateresult}
\begin{proof}

\textbf{Proof of point \ref{prop:rebalancing-monge-problem-1}.}
The proof proceeds in three stages: (a) we show that the marginals of $\pi_{UW}$ are absolutely continuous w.r.t.\ $\mu$ and $\nu$, so that re-weighting functions $\eta, \xi$ exist; (b) we establish that the re-weighted marginals $\tilde{\mu}$ and $\tilde{\nu}$ have the same total mass; (c) we show that $\pi_{UW}$ satisfies the balanced optimality conditions between $\tilde{\mu}$ and $\tilde{\nu}$, and identify $\eta, \xi$ via the dual potentials.

\textit{Step (a): Absolute continuity of the marginals.}
We recall that
\begin{equation}
    \pi_{UW} \in \argmin_{\pi \in \+M(\+X,\+Y)} \int_{\Omega\times\Omega} c(\*x,\*y) \diff \pi(\*x,\*y) + \lambda_1\D_\phi(p_1\sharp \pi|\mu) +\lambda_2\D_\phi(p_2\sharp \pi|\nu)\,.
\end{equation}
Since we assume that $\phi'_\infty = +\infty$, the $\phi$-divergence penalty $\D_\phi(\alpha|\beta)$ is finite only if $\alpha$ is absolutely continuous w.r.t.\ $\beta$---any singular component would incur an infinite cost. Therefore, at the optimum, $p_1\sharp \pi_{UW}$ must have a density w.r.t.\ $\mu$ and $p_2\sharp \pi_{UW}$ must have a density w.r.t.\ $\nu$. In other words, there exist $\eta, \xi : \R^d \to \R^+$ such that $\tilde{\mu} = p_1 \sharp \pi_{UW} = \eta \cdot \mu$ and $\tilde{\nu} = p_2 \sharp \pi_{UW} = \xi \cdot \nu$.

\textit{Step (b): Equal mass of $\tilde{\mu}$ and $\tilde{\nu}$.}
Moreover, $\tilde{\mu}$ and $\tilde{\nu}$ have the same total mass. This follows from Fubini's theorem applied to the joint measure $\pi_{UW}$: integrating $\pi_{UW}$ over the first coordinate gives the total mass of $\tilde{\mu}$, and integrating over the second gives the total mass of $\tilde{\nu}$, and both equal the total mass of $\pi_{UW}$:
\begin{equation}
    \int_\Omega \diff \pi_{UW}(\*x, \*y) = \int_\Omega \diff \tilde{\mu}(\*x) = \int_\Omega \diff \tilde{\nu}(\*y)\,.
\end{equation}

\textit{Step (c): Balanced optimality of $\pi_{UW}$.}
We now show that the unbalanced dual potentials $(f^\star, g^\star)$ are also optimal for the balanced dual between $\tilde{\mu}$ and $\tilde{\nu}$, which implies the balanced optimality of $\pi_{UW}$.

From \citep[Corollary 4.16]{LieroMielkeSavareLong}---which characterizes the structure of optimal plans for unbalanced OT with $\phi$-divergences---there exist $(f^\star, g^\star) \in \Phi_c(\mu, \nu)$ solving the unbalanced Kantorovich dual~\ref{eq:bg-dual-uot} between $\mu$ and $\nu$ such that the complementary slackness condition $f^\star \oplus g^\star = c$ holds $\pi_{UW}$-a.e. Since $\pi_{UW}$ has $\tilde{\mu}$ and $\tilde{\nu}$ as marginals, integrating this equality yields the primal-dual equality for the balanced problem:
\begin{equation}
    \int_\Omega f^\star(\*x) \diff\tilde{\mu}(\*x) + \int_\Omega g^\star(\*y) \diff\tilde{\nu}(\*y) = \int_\Omega c(\*x,\*y) \diff\pi_{UW}(\*x, \*y)\,.
\end{equation}
Conversely, for any feasible balanced dual pair $(f, g) \in \Phi_c(\tilde{\mu}, \tilde{\nu})$ (i.e., satisfying $f \oplus g \leq c$), one has
\begin{equation}
    \int_\Omega f(\*x) \diff\tilde{\mu}(\*x) + \int_\Omega g(\*y) \diff\tilde{\nu}(\*y) = \int_\Omega f \oplus g (\*x,\*y)\diff\pi_{UW}(\*x, \*y) \leq \int_{\Omega\times\Omega} c (\*x,\*y)\diff\pi_{UW}(\*x, \*y)\,,
\end{equation}
where the inequality follows from $f \oplus g \leq c$. Taking the supremum over all feasible dual pairs:
\begin{equation}
    \sup_{(f, g) \in \Phi_c(\tilde{\mu}, \tilde{\nu})} \int_\Omega f(\*x) \diff\tilde{\mu}(\*x) + \int_\Omega g(\*y) \diff\tilde{\nu}(\*y)  \leq \int_{\Omega\times\Omega} c (\*x,\*y)\diff\pi_{UW}(\*x, \*y).
\end{equation}
Additionally, since $(f^\star, g^\star) \in \Phi_c(\mu, \nu)$ and we have established that $\tilde{\mu} \ll \mu$ and $\tilde{\nu} \ll \nu$, one has $(f^\star, g^\star) \in \Phi_c(\tilde{\mu}, \tilde{\nu})$, so the pair $(f^\star, g^\star)$ is feasible for the balanced dual and achieves the upper bound. Combining these two bounds yields strong duality for the balanced problem. Indeed, since $c$ is continuous and $\Omega$ is compact, strong duality holds by~\citep[Theorem 1.46]{santambrogio2015optimal}---which states that on compact spaces with continuous costs, there is no duality gap---and thus:
\begin{equation}
\begin{split}
\sup_{(f, g) \in \Phi_c(\tilde{\mu}, \tilde{\nu})} \int_\Omega f(\*x) \diff\tilde{\mu}(\*x) + \int_\Omega g(\*y) \diff\tilde{\nu}(\*y)  
& = \inf_{\pi\in\Pi(\tilde{\mu},\tilde{\nu})} \int_{\Omega\times\Omega} c (\*x,\*y)\diff\pi(\*x, \*y) \\
& = \int_{\Omega\times\Omega} c (\*x,\*y)\diff\pi_{UW}(\*x, \*y),
\end{split}
\end{equation}
which yields the optimality of $\pi_{UW}$ in the balanced problem~\eqref{eq:bg-kantorovich} between $\tilde{\mu}$ and $\tilde{\nu}$.

\textit{Step (d): Identification of the re-weighting functions.}
To conclude the proof of point~\ref{prop:rebalancing-monge-problem-1}, we identify the densities $\eta = \frac{\diff\tilde{\mu}}{\diff \mu}$ and $\xi = \frac{\diff\tilde{\nu}}{\diff \nu}$ in terms of $f^\star$ and $g^\star$. \citep[Corollary 4.16]{LieroMielkeSavareLong} also provides optimality conditions relating the dual potentials to the re-weighting functions: $f^\star = - \phi' \circ \eta$ holds $\mu$-a.e., and $g^\star = - \phi' \circ \xi$ holds $\nu$-a.e. Since $\phi$ is strictly convex, $\phi'$ is strictly monotone and hence invertible. Its inverse is $(\phi')^{-1} = (\phi^*)'= \bar{\phi}$ (see~\citep[Box 1.12]{santambrogio2015optimal}). Inverting the above relations explicitly:
$$\eta = (\phi')^{-1}(-f^\star) = \bar{\phi}(-f^\star) \quad \text{and} \quad \xi = (\phi')^{-1}(-g^\star) = \bar{\phi}(-g^\star),$$
which yields the desired characterization.

\textbf{Proof of point \ref{prop:rebalancing-monge-problem-2}.}
We now show that, under the additional assumptions, $\pi_{UW}$ is unique and deterministic. The argument proceeds in three sub-steps.

\textit{(a) Absolute continuity w.r.t.\ Lebesgue.}
Since $\tilde{\mu} \ll \mu$ (established in Step (a) above) and $\mu \ll \mathcal{L}_d$ by assumption, transitivity of absolute continuity gives $\tilde{\mu} \ll \mathcal{L}_d$. In particular, $\tilde{\mu}$ is atomless.

\textit{(b) Existence and uniqueness of the Monge map.}
Since the cost takes the form $c(\*x,\*y) = h(\*x - \*y)$ where $h$ is strictly convex, and the source measure $\tilde{\mu}$ is absolutely continuous w.r.t.\ $\mathcal{L}_d$, we can apply \citep[Theorem 1.17]{santambrogio2015optimal}---which guarantees that for strictly convex translation-invariant costs with an atomless source, the optimal transport map exists and is unique. The optimal map is given by $T^\star = \Id - \nabla h^* \circ \nabla f^\star$, where $(f^\star, g^\star)$ are the optimal balanced dual potentials between $\tilde{\mu}$ and $\tilde{\nu}$ identified in Step (c) above.

\textit{(c) The optimal coupling is deterministic.}
Since $c$ is continuous, $\Omega$ is compact, and $\tilde{\mu}$ is atomless, the Kantorovich and the Monge formulations coincide by \citep[Theorem 1.33]{santambrogio2015optimal}---which states that when the source measure has no atoms, any optimal coupling is induced by a transport map. Therefore, $\pi_{UW} = (\Id,T^\star)\sharp\tilde{\mu}$ and it is unique.

\end{proof}

%% file: papers/unbalanced_monge_iclr/sections/appendix/entropic_regularization.tex
\section{Coupling computation}
\label{app:coupling}
In this section, we lay out details w.r.t. the mini-batch coupling computation we leverage in our framework. In \ref{app:entropic-regularization} we detail entropy regularized OT, which we utilize as it offers a more efficient way of estimating couplings as opposed to computing the non-regularized one, which we lay out in \ref{app:comp-complex}. Moreover, we discuss limitations that might arise given the coupling computation and in general with our proposed framework (\ref{app:ub-limitations}).

\subsection{Entropic Regularization}
\label{app:entropic-regularization}
When the measures $\mu$ and $\nu$ are instantiated as samples, as usual in a machine learning context, the Kantorovich problem~\ref{eq:bg-unbalanced-ot-noeps} translates to a convex program whose objective function can be smoothed out using entropic regularization~\citep{cuturi2013sinkhorn} (see \Cref{subsec:bg-unbalanced-sinkhorn} for background on unbalanced Sinkhorn). For empirical measures $ \emp*\mu = \frac{1}{n} \sum_{i=1}^n \delta_{\*x_i}$, $\emp*\nu = \frac{1}{n} \sum_{j=1}^n \delta_{\*y_j}$ and $\varepsilon > 0$, we form the cost matrix $\*C = \left[ c(\*x_i, \*y_j) \right]_{ij}$ and consider:
\begin{equation}
\label{eq:empirical-unbalanced-kantorovich-problem}
\min_{\*P \geq 0} \,\,\, \langle \*P, \*C \rangle + \lambda_1 \D_\phi(\*P\*1_n | \tfrac{1}{n} \*1_n) + \lambda_2 \D_\phi(\*P^\top\*1_n | \tfrac{1}{n} \*1_n) - \varepsilon H(\*P)\,,
\end{equation}
where $H(\*P) = - \sum_{i,j=1}^n \*P_{ij} \log(\*P_{ij})$. With $\varepsilon \to 0$, we recover \ref{eq:bg-unbalanced-ot-noeps}. Using $\varepsilon > 0$, the above Eq.~(\ref{eq:empirical-unbalanced-kantorovich-problem}) admits a tractable dual representation that can be leveraged to derive a fast computational procedure which generalizes the Sinkhorn algorithm and is commonly used in computational OT~\citep{chizat2018scaling, peyre2019computational, séjourné2023unbalanced}. In practice, we follow~\citet{cuturi2022optimal} and define $\tau_i=\frac{\lambda_i}{\lambda_i+\varepsilon}$. This facilitates hyper-parameter selection: $\tau_i \in \left(0,1\right]$ and we recover the $i$-th hard marginal constraint with $\tau_i=1$, when $\lambda_i \to +\infty$. We use entropic regularization with a small enough regularization strength $\varepsilon$ to approximate UOT couplings. In all the experiments, we use $\varepsilon = 0.01 \cdot \bar{\*C}$, where $\bar{\*C}$ denotes the mean of the cost matrix $\*C$.

\subsection{Limitations}
\label{app:ub-limitations}
We consider the choice of the additional hyperparameter $\tau = (\tau_1, \tau_2)$ as the main challenge of our proposed framework. A way to make the choice of these hyperparameters independent of the scale of the data, and hence to some degree comparable across different tasks, is to scale the cost matrix of the discrete OT problem by its mean, which we leverage in all experiments as mentioned in Section~\ref{app:entropic-regularization}.

A second limitation is the implicit removal of outliers by UOT. This property is largely seen as a strength of UOT, e.g. \citet{choi2023generative} show UOT's robustness to outliers. However, what is considered an outlier with respect to UOT is again dependent on the hyperparameter $\tau$. As one lowers $\tau$, the data pairs with lower distance attain more relative mass, and as $\tau\rightarrow 0$ sampling from the coupling approaches almost solely sampling the lowest distance pair. Depending on the application, there might be data points in the dataset that are "far" away from the remaining data points but are considered to be relevant to the model training. When choosing a lower $\tau$, these points might get removed by UOT. Hence, the choice of $\tau$ can be very important, but as discussed in \citet{séjourné2023unbalanced} the optimal choice is not evident and thereby usually facilitates at least a small grid search. Lastly, our framework also adds computational complexity, although negligible in most cases, as discussed in \ref{app:comp-complex}.

\subsection{Computational Complexity}
\label{app:comp-complex}
We compute all mini-batch UOT couplings using entropic regularization, which allows the use of a generalization of Sinkhorn's algorithm~\citep{chizat2018scaling}, having the same $\mathcal{O}(n^2)$ time complexity, where $n$ depicts the batch size. The added computational overhead of our framework compared to using the balanced alternative depends on the estimator used. We distinguish between two types of estimators in the following.

\paragraph{Estimators that don't leverage OT couplings (e.g. OT-MG or OT-ICNNs).} These estimators require samples of the marginal distributions between which the Monge map is to be calculated. Thus, each of the training iterations for these models involves first calculating an unbalanced coupling $\hat{\pi}_{UW}$ using samples $\*x_1, \dots, \*x_n \sim \mu$ and $\*y_1, \dots, \*y_n \sim \nu$, then evaluate their respective training losses $\mathcal{L}_{\textrm{OT-MG}}$ or $\mathcal{L}_{\textrm{OT-ICNN}}$ on samples $\tilde{\*x}_1, \dots, \tilde{\*x}_n \sim \tilde{\mu}_n = p_1 \sharp\hat{\pi}_{UW}$ and $\tilde{\*y}_1, \dots, \tilde{\*y}_n \sim \tilde{\nu}_n = p_1 \sharp\hat{\pi}_{UW}$. Thus, for both these estimators, the additional computational cost lies in calculating $\hat{\pi}_{UW}$.

\paragraph{Estimators that already leverage OT couplings (like OT-FM).} Each iteration of OT-FM consists of sampling and calculating a coupling $\hat{\pi}_{W}$ from samples $\*x_1, \dots, \*x_n \sim \mu$ and $\*y_1, \dots, \*y_n \sim \nu$, then calculating the Flow Matching loss on samples of $\hat{\pi}_{W}$. For UOT-FM, we directly replace the calculation of a balanced plan $\hat{\pi}_{W}$ by an unbalanced plan $\hat{\pi}_{UW}$ from samples $\*x_1, \dots, \*x_n \sim \mu$ and $\*y_1, \dots, \*y_n \sim \nu$, then calculate the Flow Matching loss on $\hat{\pi}_{UW}$ samples in the same way. Since $\hat{\pi}_{W}$ and $\hat{\pi}_{UW}$ can be calculated with the same $\mathcal{O}(n^2)$ runtime complexity, using Sinkhorn's algorithm~\citep{cuturi2013sinkhorn} and its unbalanced generalization~\citep{chizat2018scaling}, UOT-FM has exactly the same runtime complexity as OT-FM. Therefore, since FM operates at a coupling level, incorporating unbalancedness via UOT-FM does not add any additional computational cost.

In the first case, the relative computational overhead depends on the cost of a gradient step. In \citet{pooladian2023multisample,tong2023improving} it was shown that even coupling computations of cost $\mathcal{O}(n^3)$ are negligible compared to the gradient step of the Flow Matching loss. In our setting, which involves computations scaling quadratically $\mathcal{O}(n^2)$ rather than cubically, this observation applies even more strongly. Hence, in most settings, our framework will not significantly impact training time.

%% file: papers/unbalanced_monge_iclr/sections/appendix/additional_results.tex
\section{Additional Empirical Results}
These experiments complement the class-imbalance and mass-reweighting examples in Chapter~\ref{chap:unbalanced-monge}. They examine image translation in pixel space, the number of flow evaluations, mini-batch size, entropy, and image-generation dynamics. The chapter presents the sensitivity analysis to $\tau$, trajectory-inference comparisons, and benchmarks of unbalancedness estimators.

\subsection{CelebA in Pixel-space}
\label{app:celeba-pixel-space}
\begin{table}[H]
\begin{center}
\begin{tabular}{lcccccc}
\toprule
&  &  & \multicolumn{4}{c}{\it attribute-wise FID}\\
\cmidrule(r){4-7}
\bf Method  & \bf FID & \bf T-Cost &Glasses  &Hat  &Gray hair & \bf Average
\\ \midrule
NOT             &\ \ 13.23\mbox{$^\ast$}                  &-                  &-                  &-                  &-              &-\\
CycleGAN        &\ \ 17.74\mbox{$^\ast$}                  &-                  &-                  &-                  &-              &-\\
OT-FM           &\underline{11.52}      &40.37       &47.40              &85.80              &49.53                &60.91\\
UOT-FM          &\textbf{11.09}         &\textbf{37.38}      &\textbf{47.13}     &\textbf{84.29}     &\textbf{46.73}              &\textbf{59.38}\\
\bottomrule
\end{tabular}
\end{center}
\caption[CelebA 64x64 Male to Female results]{CelebA 64x64 \textit{Male $\rightarrow$ Female}. Results denoted with $\ast$ are taken from \citet{korotin2022neural}.}
\label{tab:celeba64}
\end{table}

\subsection{CelebA with a Low-cost Solver}
\label{app:celeba-nfe}
\begin{table}[H]
\begin{center}
\begin{tabular}{ccccc}
    \toprule
     & \multicolumn{2}{c}{\bf FID}   &  \multicolumn{2}{c}{\bf T-Cost} \\
     \cmidrule(r){2-3}
     \cmidrule(r){4-5}
    \bf NFE & OT-FM & UOT-FM& OT-FM & UOT-FM \\
    \midrule
    Adaptive       &14.58      &\textbf{13.94}     &59.31      &\textbf{56.78}\\
    40      &14.53      &\textbf{14.02}       &57.00      &\textbf{54.84}\\
    20       &14.91      &\textbf{14.66}        &54.44      &\textbf{53.40}\\
    12       &16.40     &\textbf{16.08}        &53.69      &\textbf{51.82}\\
    8      &19.56      &\textbf{19.32}     &52.46      &\textbf{50.49}\\
    6          &24.14      &\textbf{24.08}        &51.77      &\textbf{46.66}\\
    4         &38.02      &\textbf{37.38}         &51.25      &\textbf{49.02}\\
    2       &88.47      &\textbf{87.85}     &55.08      &\textbf{53.22}\\
    \bottomrule
\end{tabular}
\end{center}
\caption[CelebA 256x256 Male to Female with varying function evaluations]{CelebA 256x256 \textit{Male $\rightarrow$ Female} with a low-cost Euler solver and a varying number of function evaluations.}
\label{appfig:celeba-nfe}
\end{table}


\subsection{Effect of Batch-size and Epsilon on EMNIST}
Here, we empirically evaluate the effect of changing the batch size and $\varepsilon$ in UOT-FM applied to the EMNIST dataset translating $digits \rightarrow letters$. We report the learned Transport Cost and attribute-wise average FID score as detailed in Section~\ref{app:image-metrics}. The results reported in Section~\ref{subsec:image-translation} are obtained with a batch size of $256$ and $\varepsilon=0.01$. Figure~\ref{subfig:bs-effect-emnist} shows the effect of changing the batch size. Our results align with previous studies~\citep{pooladian2023multisample, tong2023improving}, which show that already a fairly low batch size yields competitive results with OT mini-batch couplings, and increasing it over $128$ does not change results significantly. Only when we decrease the batch size below $32$, do we observe a significant drop in performance. For all batch size results, we keep the number of samples seen during training the same set to $256 \cdot 500k$.

Secondly, Figure~\ref{subfig:eps-effect-emnist} confirms empirically how the performance of UOT-FM approaches FM as we increase $\varepsilon$. Additionally, we find that lowering $\varepsilon$ further than $0.01$ does not improve the learned transport cost and average FID significantly while increasing the runtime of the coupling computation.

\begin{figure}[p]
\centering
\begin{subfigure}{\textwidth}
    \centering
    \includegraphics[width=\linewidth]{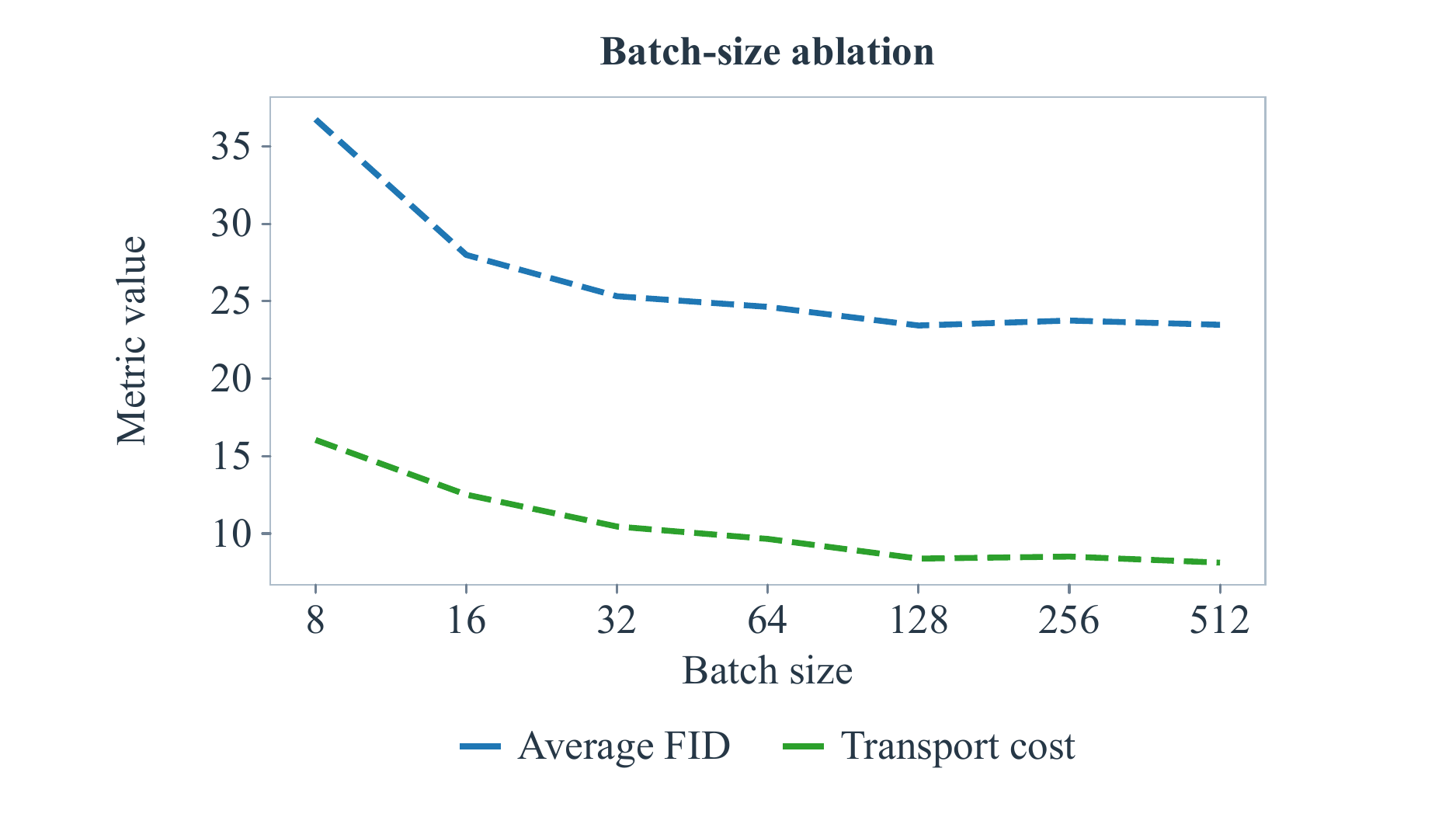}
    \caption[Effect of batch size]{Effect of different batch sizes}
   \label{subfig:bs-effect-emnist}
\end{subfigure}

\caption[UOT-FM results on EMNIST digits to letters]{\textbf{Batch size and entropy in unbalanced digit-to-letter translation.} UOT-FM maps EMNIST digits $\{0,1,8\}$ to letters $\{O,I,B\}$. Panel (a): varying mini-batch size while holding the total number of training samples seen fixed. Panel (b): varying the entropic coupling strength $\varepsilon$. Each panel reports mean attribute-wise Fr\'echet inception distance (FID), which measures class-specific image-distribution fit, and transport cost, which measures average input-to-output displacement; lower is better for both. The default experiment uses batch size $256$ and $\varepsilon=0.01$. The curves show diminishing gains beyond moderate batch sizes and small entropy strengths, while very large entropy makes the coupling approach independent pairing.}
\label{fig:bs-eps-effect-emnist}
\end{figure}

\begin{figure}[p]
\ContinuedFloat
\centering
\setcounter{subfigure}{1}
\begin{subfigure}{\textwidth}
  \centering
  \includegraphics[width=\linewidth]{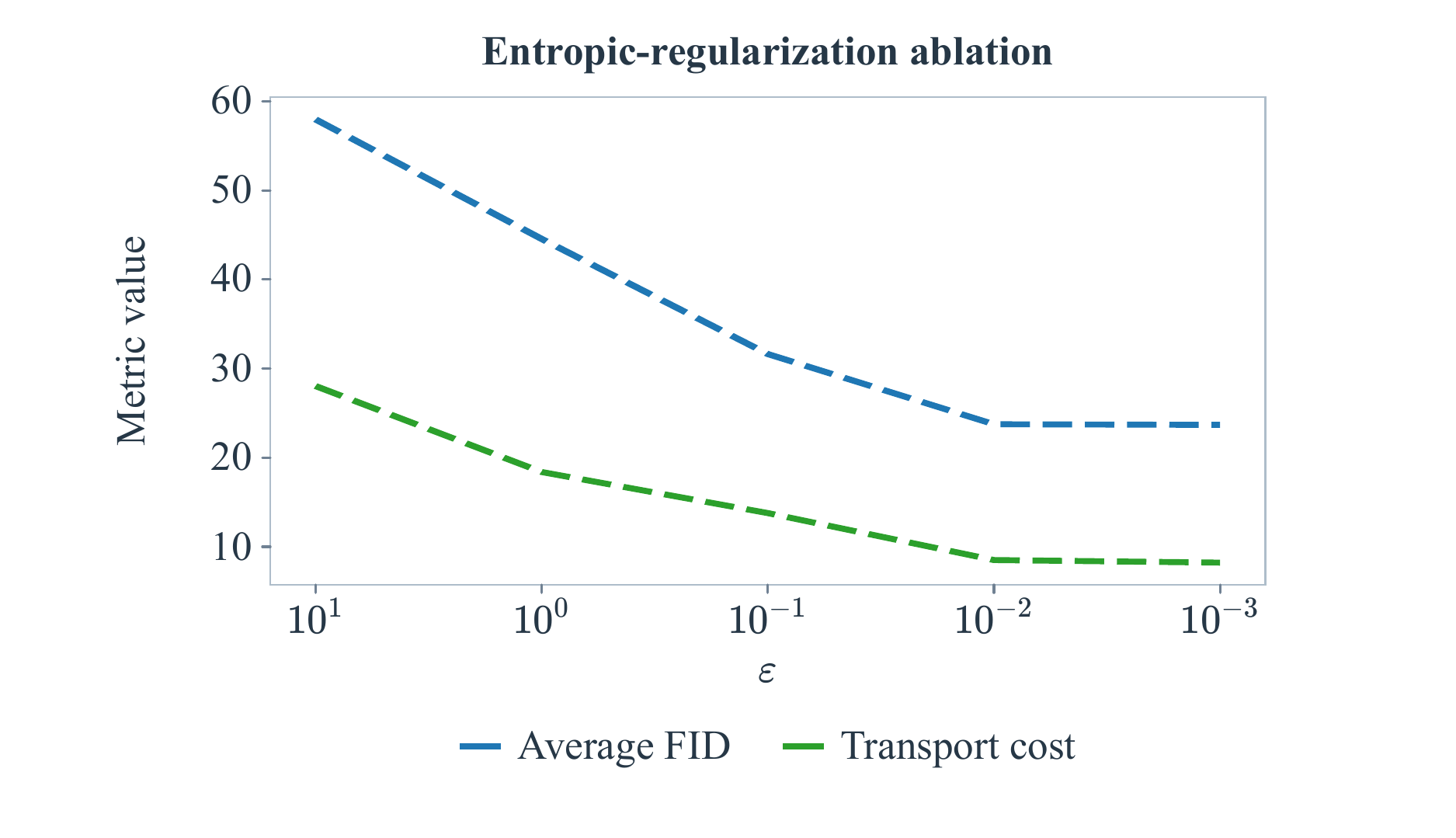}
  \caption[Effect of $\varepsilon$]{Effect of different $\varepsilon$}
  \label{subfig:eps-effect-emnist}
\end{subfigure}
\caption[UOT-FM entropy ablation on EMNIST]{\textbf{Batch size and entropy in unbalanced digit-to-letter translation (continued).} Panel (b) varies the entropic coupling strength $\varepsilon$ at the default batch size of $256$. The two curves report mean attribute-wise FID and transport cost; lower is better for both. Small entropy strengths yield similar performance, while very large entropy makes pairing approach the independent limit.}
\label{fig:emnist_batchsize_results-continued}
\end{figure}



\subsection{CIFAR-10 Convergence over Training}
\label{app:cifar-conv}

Here, we plot FID score and transport cost over training. As expected introducing more unbalancedness by lowering $\tau$ reduces the learned transport cost. Generative performance increases with the introduction of unbalancedness offering faster convergence up until a certain level.

\begin{figure}[p]
\centering
\begin{subfigure}{\textwidth}
    \centering
    \includegraphics[width=\linewidth]{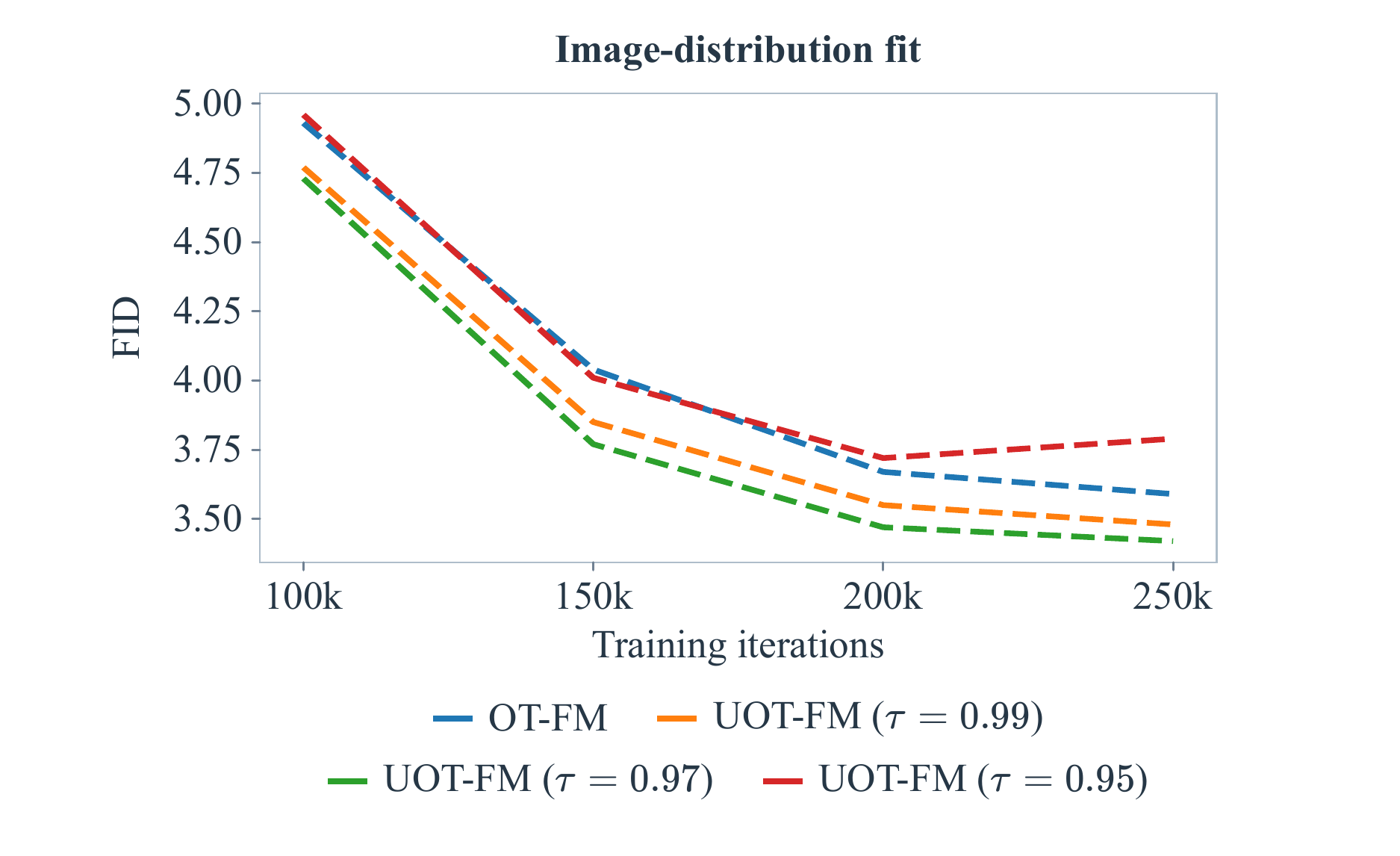}
    \caption[FID over training iterations]{FID score over training iterations.}
   \label{subfig:cifar10-fid}
\end{subfigure}

\caption[CIFAR-10 training convergence for OT-FM and UOT-FM]{\textbf{Training dynamics for CIFAR-10 generation.} OT-FM and UOT-FM generate images from a noise distribution, with the latter using marginal-relaxation parameters $\tau=0.99$, $0.97$, or $0.95$. The horizontal axis is the number of training iterations. Panel (a): Fr\'echet inception distance (FID) evaluates agreement with the image distribution. Panel (b): transport cost measures the learned input-to-output displacement. Lower values are better for each metric, although they measure different properties. Smaller $\tau$ permits stronger departures from the batch marginals and reduces transport cost; moderate relaxation also improves convergence of FID in the displayed runs.}
\label{fig:cifar10-convergence}
\end{figure}

\begin{figure}[p]
\ContinuedFloat
\centering
\setcounter{subfigure}{1}
\begin{subfigure}{\textwidth}
  \centering
  \includegraphics[width=\linewidth]{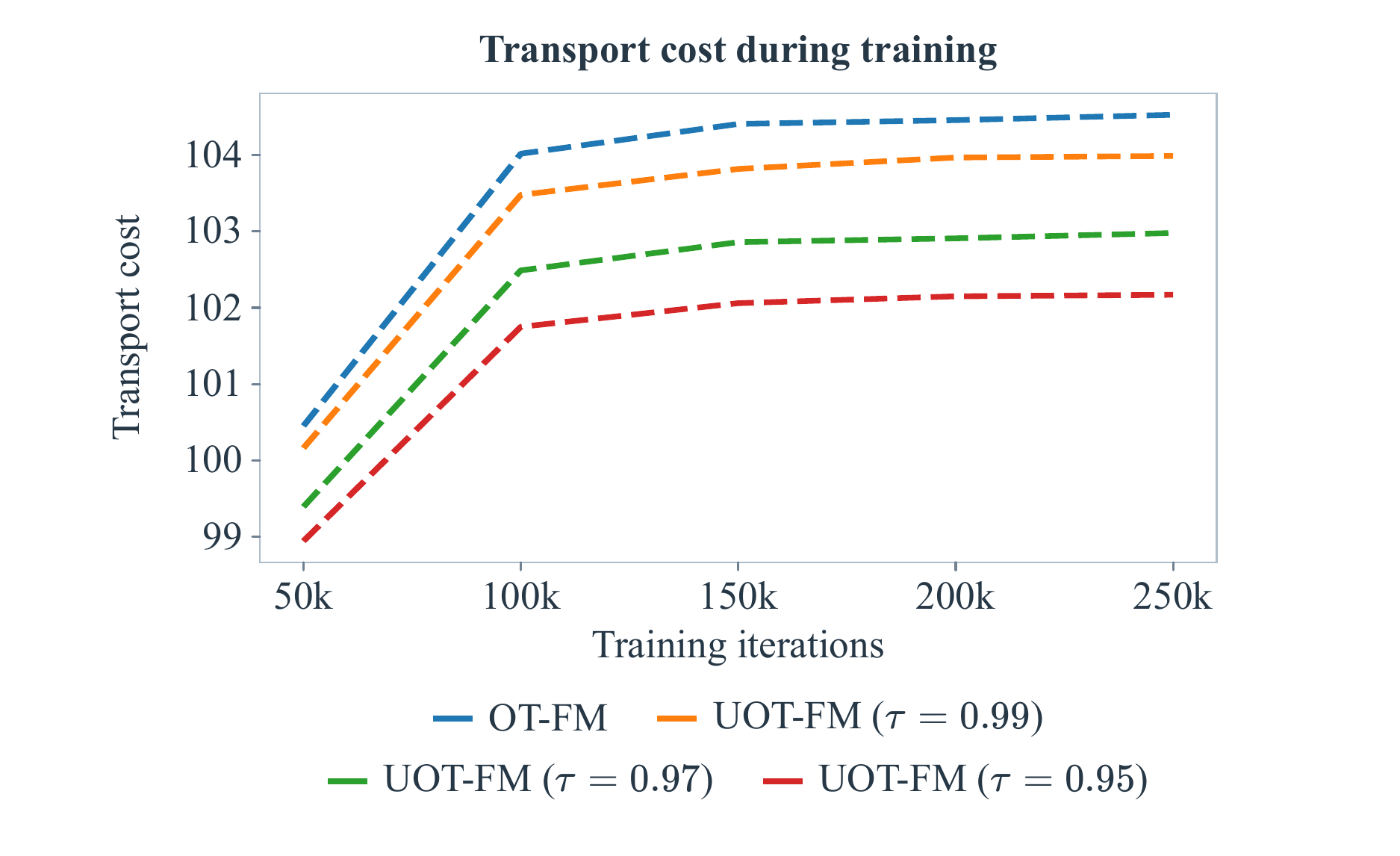}
  \caption[Transport cost over training iterations]{Learned transport cost over training iterations.}
  \label{subfig:cifar10-cost}
\end{subfigure}
\caption[CIFAR-10 transport cost over training]{\textbf{Training dynamics for CIFAR-10 generation (continued).} Panel (b) reports learned transport cost over training iterations for OT-FM and UOT-FM with $\tau=0.99$, $0.97$, or $0.95$. Lower values indicate smaller average input-to-output displacement. Smaller $\tau$ relaxes the batch marginal constraints and reduces transport cost; panel (a) gives the corresponding FID comparison.}
\label{fig:cifar_fid_results-continued}
\end{figure}

\FloatBarrier
\subsection{CIFAR-10 Generated Samples}
\label{app:cifar-generated}

\begin{figure}[!htbp]
\centering
\includegraphics[width=\linewidth]{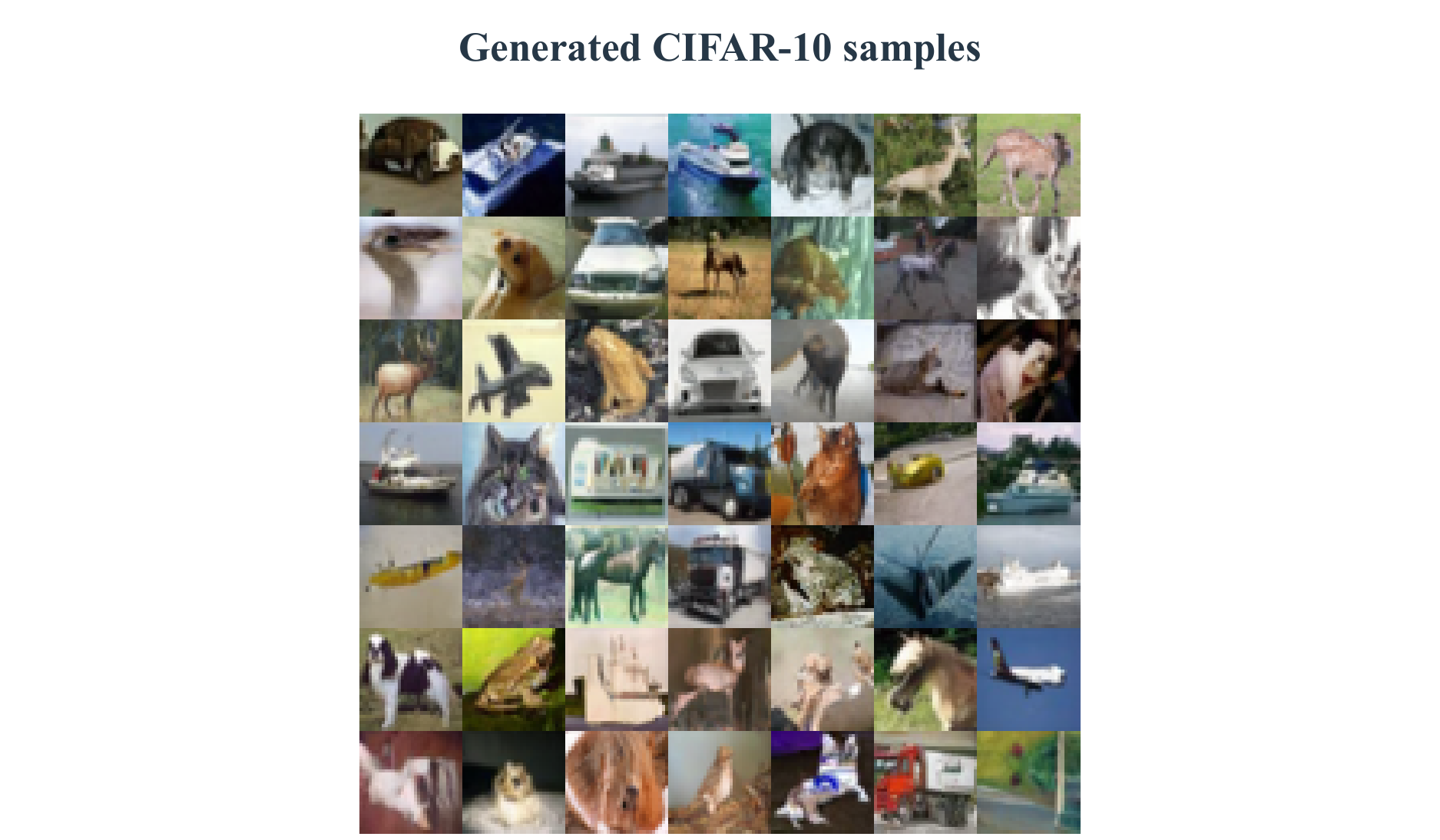}
\caption{\textbf{Unconditional CIFAR-10 samples from UOT-FM.} Each tile is a generated image obtained by transporting an independently sampled noise input through the learned flow. The model was trained on CIFAR-10 with marginal-relaxation parameter $\tau=0.97$. The grid shows the appearance and diversity of generated outputs. It complements the quantitative FID and transport-cost curves in Figure~\ref{fig:cifar10-convergence}.}
\label{fig:bs-eps-effect-emnist-2}
\end{figure}
\FloatBarrier

%% file: papers/unbalanced_monge_iclr/sections/appendix/algorithms.tex
\section{Algorithms}
\label{app:algorithms}
Algorithm~\ref{alg:unbalanced-monge-maps} in Chapter~\ref{chap:unbalanced-monge} gives the general reweighting procedure. The UOT-FM instantiation below fits a velocity field using pairs sampled from an unbalanced coupling. Its endpoint flow defines the transport map. By contrast, GENOT in Chapter~\ref{chap:genot} conditions a target-space flow on each source point to learn a conditional distribution.

\begin{algorithm}[H]
\caption[UOT-FM training procedure]{Unbalanced Optimal Transport Flow Matching (UOT-FM)}
\label{alg:uot-fm}
\begin{algorithmic}[1]
\REQUIRE Source and target distributions $\mu, \nu$, unbalancedness parameters 
 $\tau_1, \tau_2$, parameterized vector field $v_\theta$.

\WHILE{Training}
    \STATE Sample batches $\vx_0 \sim \mu$, $\vx_1 \sim \nu$, $t \sim \mathcal{U}(0, 1)$
    \STATE Compute coupling $\hat\pi_{UW} = UW(\vx_0, \vx_1, \tau_1, \tau_2)$
    \STATE Sample new batches $(\tilde{\vx}_0, \tilde{\vx}_1) \sim \hat\pi_{UW}$
    \STATE Compute flow $\tilde{\vx}_t = (1-t)\tilde{\vx}_0+t\tilde{\vx}_1$
    \STATE Compute loss $\mathcal{L}_{\mathrm{FM}}(\theta) = ||v_\theta(t, \tilde{\vx}_t) - u_t(\tilde{\vx}_t|\tilde{\vx}_1)||^2$
    \STATE Update $\theta$ with $\nabla_\theta\mathcal{L}_{\mathrm{FM}}(\theta)$
\ENDWHILE
\RETURN $v_\theta$
\end{algorithmic}
\end{algorithm}

%% file: papers/unbalanced_monge_iclr/sections/appendix/related_work.tex
\section{Related Work for Translation Tasks}
\label{app:related_work}
Here, we describe related work specific to the three different domain translation tasks.

\subsection{Related Work in Single-cell Trajectory Inference}
Optimal transport has been established as a trajectory inference method in single-cell genomics, spearheaded by \citet{schiebinger2019}. The high computational burden of discrete OT has led to the development of low-rank solvers, which have been studied in the context of single-cell trajectory inference methods in \citet{klein2023mapping}. Proofs of concept have also been conducted by \citet{tong2020trajectorynet,tong2023improving,tong2023simulation}. For developmental single-cell data, OT-based methods have been established as competitive methods in the field \citep{lange2022cellrank}.

\subsection{Related Work in Perturbational Predictions}
Studying the effect of different perturbations on a single-cell level is a recent field in single-cell biology enabled by the progress of machine learning \citep{ji2021machine}. First models were based on VAEs \citep{ji2021machine}, while recently, the community has focused on OT-based methods \citep{bunne2021learning,lubeck2022neural,uscidda2023monge}.

\subsection{Related Work in Unpaired Image Translation}
\label{app:related_work_imgtranslation}
One of the seminal works in unpaired image translation was CycleGAN~\citep{CycleGAN2017}, which introduced a cycle-consistency loss to encourage translations that can reconstruct the original image when run through a forward-backward cycle between domains. Several state-of-the-art methods have since built upon CycleGAN's foundational approach, seeking to improve the realism and variability of generated images. Notable examples include STARGAN~\citep{choi2018stargan}, which extended CycleGAN to handle multiple attributes simultaneously, as well as CUT~\citep{park2020contrastive}, and most recently UVCGAN~\citep{torbunov2022uvcgan}, which employs self-supervised pre-training and an optimized architecture, a UNet Vision Transformer~\citep{dosovitskiy2021image}. Note, that UOT-FM trains one network with one loss function and one hyperparameter $\tau$ while in contrast, CycleGAN-based approaches train at least four networks with four loss functions and hyperparameters.

Diffusion models (DMs)~\citep{song2020score} have achieved ground-breaking results in image generation. However, DMs were designed with only a Gaussian noise source distribution in mind and thus are not directly applicable to image translation. This sparked the development of the extension of DMs to the unpaired image translation task. UNIT-DDPM~\citep{sasaki2021unitddpm} extends the CycleGAN concept to DMs by leveraging two DMs between domains with a cycle-consistency loss. ILVR~\citep{choi2021ilvr} and SDEdit~\citep{meng2022sdedit} rely on a test source image during inference without leveraging information from the training source distribution. EDGSE~\citep{zhao2022egsde} suggests alleviating this constraint by pre-training two energy functions on the respective source and target domain. Very recently, a different approach was proposed based on the framework of Diffusion Schrödinger Bridges~\citep{debortoli2023diffusion} as applied in \citet{liu2023i2sb}.

In contrast to DMs, OT-FM offers a more natural framework for unpaired image translation out of the box. It has been applied to CelebA encoded in a 128-dimensional VAE embedding~\citep{tong2023improving}, but without comparison to any established methods and without reporting common metrics in image translation like FID. However, they show that OT-FM improves performance upon FM with the independent coupling, which we confirm with our results also holds in higher dimensional embeddings (Section~\ref{subsec:image-translation}) and pixel-space (Section~\ref{app:celeba-pixel-space}). Rectified flow~\citep{liu2022flow} can be interpreted as a version of FM that approximates OT-FM. It has been applied to high-quality image translation and reports results visually, but again without comparison to established methods and no numerical results.

%% file: papers/unbalanced_monge_iclr/sections/appendix/implementation_details.tex
\section{Experimental and Evaluation Details}
\label{app:implementation_details}
Our code is based on Jax~\citep{jax2018github} while utilizing parts of the DeepMind Jax ecosystem~\citep{deepmind2020jax}.

\subsection{Unbalanced Coupling Algorithm}
To compute the entropic unbalanced coupling we leverage the \texttt{ott-jax} library~\citep{cuturi2022optimal} with the Sinkhorn algorithm~\citep{cuturi2013sinkhorn}. We choose the entropic coupling with a small $\epsilon$ due to its computational benefits.

\begin{table}[ht]
    \centering
    \begin{tabular}{lccc}
    \toprule
        & CelebA-256 gender & CelebA-256 glasses & CelebA-64\\
     \midrule
     Channels &  128 &  128 &  192\\
     ResNet blocks&   4 & 4 & 3\\
     Channels multiple& 2, 2, 2 & 2, 2, 2 & 1, 2, 3, 4\\
     Heads &1 & 1 & 4\\
     Heads channels& 64 & 64 & 64\\
     Attention resolution& 16 & 16 & 32, 16, 8\\
     Dropout &0.1 & 0.1 & 0.1\\
     GPU batch size &64 & 64 & 32\\
     Effective Batch size& 256 & 256 & 256\\
     Iterations& 400k & 100k & 400k\\
     Learning rate & 1e-4 & 1e-4 & 1e-4\\
     Scheduler & constant & constant & constant\\
     EMA-decay & 0.9999 & 0.9999 & 0.9999\\
    \bottomrule
    \end{tabular}
    \caption[Hyperparameters for CelebA image translation]{Hyperparameters for unpaired image translation on CelebA.}
    \label{tab:architecture-hyperparameters}
\end{table}
\subsection{Unpaired Image translation}
For each of the CelebA image translation tasks, we use a very similar hyperparameter setup based upon the UNet architecture used in \citet{dhariwal2021diffusion}, where all FM models were trained with the exact same setup. We report these in Table~\ref{tab:architecture-hyperparameters}. For EMNIST we leverage the MLPMixer architecture~\citep{tolstikhin2021mlpmixer} with hyperparameters detailed in Table~\ref{apptab:mlpmixer}. Additionally, we use the Adam optimizer~\citep{kingma2014adam} with $\beta_1=0.9,\beta_2=0.999, \epsilon=1e-8$ and no weight decay for all image translation experiments.

\begin{table}[tbp]
    \centering
    \begin{tabular}{lc}
        \toprule
        Channels & 64\\
        Patch size &  4\\
        Token Mixer channels &  512\\
        Channel Mixer channels & 512\\
        Depth & 4\\
        Batch size & 256\\
        Iterations & 500k\\
        Learning rate & 3e-4\\
        Scheduler & constant\\
        EMA-decay & 0.9999\\
    \bottomrule
    \end{tabular}
    \caption[MLPMixer hyperparameters for EMNIST]{Hyperparameters for the MLPMixer used for the EMNIST experiments.}
    \label{apptab:mlpmixer}
\end{table}

During inference, we solve for $p_t$ at $t=1$ using the adaptive step-size solver \texttt{Tsit5} with \texttt{atol=rtol=1e-5} implemented in the \texttt{diffrax} library~\citep{kidger2021on}. For $\tau$ we employ a small grid search on the $Male \rightarrow Female$ task, where results are reported in \Cref{sec:celeba-tau}. $\tau=0.95$ achieves the best performance and subsequently, we choose $\tau=0.95$ for all other tasks, including in pixel-space. For the EMNIST experiment, we choose $\tau_1=0.9, \tau_2=1.0$.

\subsubsection{Datasets}
\label{app:img-datasets}
For all image translation experiments, we rescale images from $[0, 255]$ to $[-1.0, 1.0]$. In practice, it has been shown that data augmentation and regularization, e.g. random rotations or added noise, can be beneficial to achieve better generalization. We note that in our case, this entails learning a Monge map between adjusted distributions $\Bar{\mu}$ and $\Bar{\nu}$ instead of $\mu$ and $\nu$. In practice, we regularize source and target distribution with a small amount $\sigma$ of Gaussian noise such that we learn the Monge map between $\Bar{\mu} = \mu * \mathcal{N}(0, \sigma^2 \mI)$ and $\Bar{\nu} = \nu * \mathcal{N}(0, \sigma^2 \mI)$, where $*$ denotes the convolution operator. In the FM framework, this is equivalent to considering Gaussian probability paths $p_t(\*x|\*x_t) = \mathcal{N}(\*x|\*x_t,\sigma^2 \mI)$, which is implemented by adding a small amount of noise to the computation of $\vx_t$ such that $\vx_t = (1-t)\vx_0+t\vx_1 + \sigma\epsilon$, where $\epsilon\sim\mathcal{N}(0, \mI)$.  

\begin{figure}[!htbp]
\centering
\includegraphics[width=\linewidth]{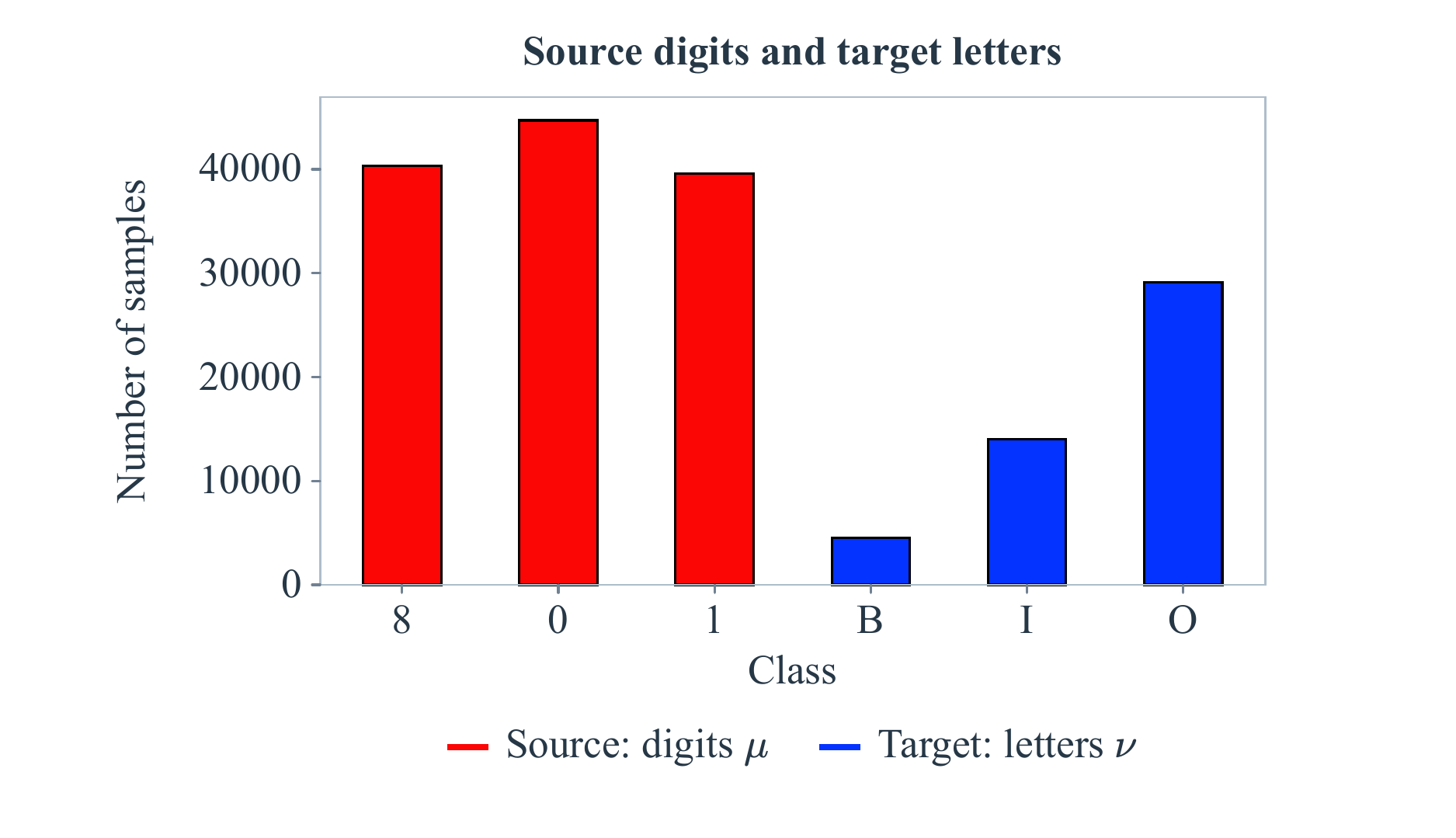}
\caption{\textbf{Class imbalance in the EMNIST translation task.} Bars show the number of available source digit images ($8$, $0$, $1$) and target letter images ($B$, $I$, $O$). The intended shape-preserving correspondences are $8\mapsto B$, $0\mapsto O$, and $1\mapsto I$, but the corresponding classes have different proportions in the two datasets. In particular, $B$ and $I$ are underrepresented in the target. A balanced coupling must respect these proportions and can therefore pair some digits with a different letter class. This mismatch motivates relaxing the marginal constraints before fitting the transport map.}
\label{fig:emnist-distribution}
\end{figure}

\paragraph{EMNIST.}
We leverage a subset of EMNIST, where we take $digits \ \{0, 1, 8\}$  as source and $letters \ \{O, I, B\}$ as target distribution. The grayscale images are of shape $28$x$28$. The resulting translation task contains a large distribution shift as visualized in Figure~\ref{fig:emnist-distribution}.

\paragraph{CelebA.}
CelebA contains images of size $218$x$178$. Following \citet{torbunov2022uvcgan, nizan2020breaking, zhao2021unpaired} we do not use the validation dataset for training, but instead add it to the test dataset. Then, the gender swap task contains about 68k males and 95k females while the glasses task entails 11k samples with and 152k without glasses. For CelebA-256 we again follow a similar setup to \citet{torbunov2022uvcgan} and upsize images to $313$x$256$. Then instead of random cropping we center crop all images to $256$x$256$. This is done to pre-compute all embeddings for the Stable Diffusion VAE. Note, that this is a disadvantage for the benchmarked FM methods as they cannot utilize the benefit of random cropping during training like \citet{torbunov2022uvcgan}. For Celeba-64 we resize all images to $64$x$64$.

\subsubsection{Metric computation details}
\label{app:image-metrics}
For general FID computation, we follow \citet{torbunov2022uvcgan, korotin2022neural} and compare translated test samples from the source distribution against the statistic from the test target distribution. For the attribute-wise computation, the number of test samples can be very low depending on the task and attribute. Thus, we compute the attribute-wise FID comparing translated test samples to the statistics of the whole dataset w.r.t.\ the given attribute. For all FID computations, we use the \texttt{jax-fid} library. The transport cost $||\psi_1(\*x_0) - \*x_0||_2$ is always computed and averaged over the hold-out test set. Note that we compute transport cost in pixel space, scaled back to $[0, 255]$. The transport cost between the rescaled measures $\mathrm{W}_c(\Tilde{\mu},\Tilde{\nu})$ is always less than or equal to the non-rescaled one $\mathrm{W}_c(\mu,\nu)$. With this metric, we aim to measure whether this also generalizes to unseen samples from the balanced source distribution $\vx_0\sim\mu$ when training UOT-FM.

\subsection{Image Generation}
For the CIFAR-10 experiments, we follow almost the exact setup reported in \citet{tong2023improving} except that we compute mini-batch couplings with entropy regularized OT as detailed in Section~\ref{app:entropic-regularization}. We report results at iteration $250k$ reproducing the OT-FM results from \citet{tong2023improving}.

\subsection{Single-cell perturbation responses}
For each drug, we model the neural map $T_\theta$ using an MLP with hidden layer widths
\[
[\max(128, 2d), \max(128, 2d), \max(64, d), \max(64, d)],
\]
where $d$ is the dimension of the data. We train it for $n_\mathrm{iter} = 10,000$ iterations with a batch size $n = 1,024$ and the Adam optimizer~\citep{kingma2014adam} using a learning rate $\eta = 0.001$, along with a polynomial schedule of power $p=1.5$ to decrease it to $10^{-5}$. Finally, we select the unbalancedness parameters using a grid search, imposing $\tau_1=\tau_2$ and selecting among three values $\tau_i \in \{0.99, 0.95, 0.9\}$.

\subsection{Single-cell trajectory inference}
\label{app:scti-hypparams}

\begin{figure}[!htbp]
\centering
\includegraphics[width=\linewidth]{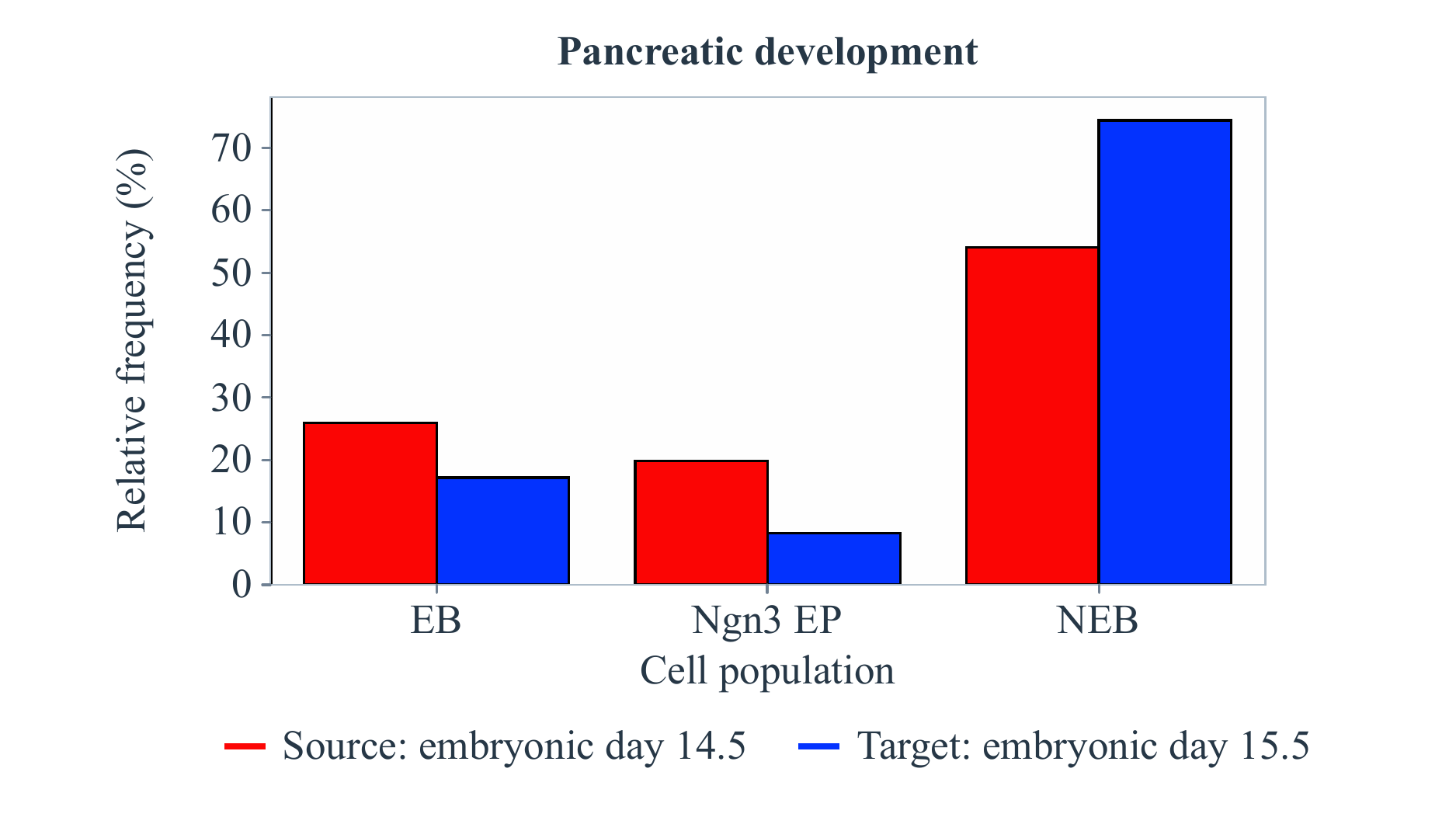}
\caption{\textbf{Population shift during pancreatic development.} The plot compares relative cell-type frequencies across the selected lineages at embryonic days 14.5 and 15.5, which serve as source and target for trajectory inference. The non-endocrine branch (NEB), including Acinar and Ductal cells, becomes much more abundant at the later time point, while the endocrine branch (EB) and Ngn3 endocrine progenitors have different growth patterns. These unequal changes in population proportions can force biologically implausible cross-lineage assignments under balanced OT. The figure describes the observed population composition; unbalanced transport uses mass reweighting to accommodate this shift.}
\label{appfig:dist_pancreas}
\end{figure}

\subsubsection{Pancreatic endocrinogenesis data}\label{app:pancreas_data}
The pancreatic endocrinogenesis data includes samples of embryonic days 14.5 and 15.5 \citep{bastidas2019comprehensive}. After standard preprocessing $16,206$ genes remained. The OT-ICNN-based algorithms and Waddington OT were run on the 50 principal components. Figure \ref{appfig:dist_pancreas} visualizes the distribution shift between the two time points. Note the increase in the NEB branch, which causes Ngn3 EP cells to be mapped to NEB without accounting for unbalancedness in OT-ICNN.

\subsubsection{Model architecture}\label{app:icnn}
An Input Convex Neural Network (ICNN) parameterizes a function $f$ such that $f$ is convex with respect to its input by imposing certain constraints \citep{amos2017input}.
Following Makkuva et al. we train two ICNNs, denoted by $f$ and $g$, with the following architecture \citep{makkuva2020optimal}:
\begin{itemize}
    \item $K$ \textit{dense} layers consisting of weights $A_0, \dots, A_K$ applied to the raw input $x$,
    \item $K-1$ \textit{positive dense} layers consisting of non-negative weights $W_1, \dots, W_K$ applied to intermediate outputs $z_{k-1}$ as defined below.
\end{itemize}
Then, layer $k$ is defined as
\begin{equation}
    z_{k} = \phi((W_k z_{k-1}) + (A_k x + b_k))
\end{equation}
where $\phi$ is a convex non-decreasing activation function, $b_k$ the bias term and $A_k$ the weight matrix.
In the last layer, we apply no activation function. Additionally, we use a quadratic first layer:
\begin{equation}
    z_0 = (\phi(A_0 x + b_0))^2
\end{equation}
We enforce the non-negativity constraint on of the weights $W$ by weight clipping, while we only use a penalization term for negative weights of $g$
\begin{equation}
    R(W^g) = \sum_{w \in W^g}||\max(0, -w)||^2_2
\end{equation}
where $W^g$ denotes the set of weight matrices in the positive dense layers of the ICNN parameterizing $g$. We train with the following hyperparameters:

\begin{itemize}
    \item learning rate: $0.001$
    \item optimizer: \textit{Adam($\beta_1=0.5, \beta_2=0.9$)}
    \item hidden layers: $[64, 64, 64, 64]$
    \item inner loop iterations: $10$
    \item outer loop iterations: $25000$
    \item batch size: $1024$
    \item activation function: \textit{Leaky ReLU($\beta=0.01$)}
    \item gradient clipping to norm: $1.0$
\end{itemize}

\begin{figure}[!htbp]
\centering
\includegraphics[width=\linewidth]{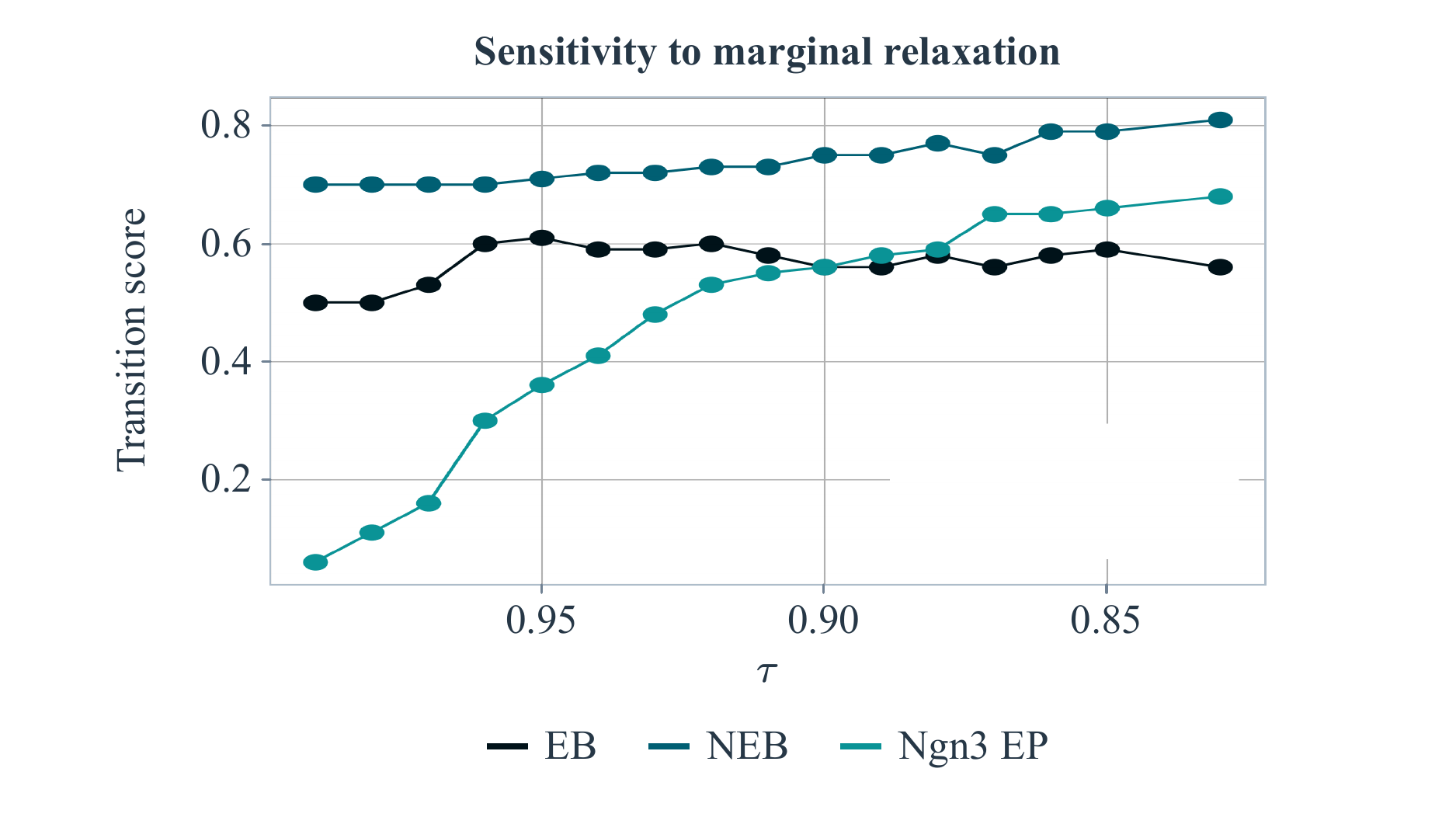}
\caption{\textbf{Sensitivity of pancreas trajectory inference to mass relaxation.} The horizontal axis varies the unbalancedness parameter $\tau$, with values closer to $1$ imposing stronger marginal constraints. The plotted transition scores aggregate biologically admissible cell-type transitions for the endocrine branch (EB), Ngn3 endocrine progenitors, and non-endocrine branch (NEB). Higher scores indicate a larger fraction of predicted transitions consistent with the known lineage structure. Moderate relaxation improves all three groups relative to the balanced setting in this experiment. Scores use the same evaluation as Table~\ref{table:transition_probs}; the main UOT-ICNN result uses $\tau=0.85$.}
\label{appfig:taueffect_pancreas}
\end{figure}

Additionally, we employ a grid search over different levels of unbalancedness $\tau$. Results are reported in Figure \ref{appfig:taueffect_pancreas}. Introducing unbalancedness gradually improves performance up to a certain level. The results reported in Section~\ref{subsec:trajectory} use $\tau=0.85$.

\subsubsection{Pretraining}\label{app:pretraining}
We pretrain the ICNN parameterizing $f$ on the identity map as suggested in \citet{korotin2020wasserstein, amos2023meta} such that $\nabla f(x) = x$ and then copy the weights to $g$ for them to be mutually inverse $\nabla f (\nabla g(x)) \approx x$ and $\nabla g (\nabla f(x)) \approx x$. Therefore, we train on $\mu \sim \mathcal{N}(0, 3)$ for $15,000$ iterations. 

Additionally, for the balanced settings, we perform best model selection based upon the lowest forward Sinkhorn divergence which is a debiased estimate of the Wasserstein distance. We also empirically observe better results using this stopping criterion for the unbalanced setting.

\subsubsection{Cell type transition metric}\label{app:cell_type_transitions}
We follow \cite{bastidas2019comprehensive} to obtain the ground truth of cell type transitions. We only consider cell type transitions where the target cell state is a terminal cell state $t\in T$, where
\[
T=\{\text{Acinar},\text{Ductal},\text{Alpha},\text{Beta},\text{Delta},\text{Epsilon}\},
\] or a union thereof. Let \textbf{ED} be the set of endocrine cell types (Alpha, Beta, Delta, Epsilon). We assume the following cell type transitions are exclusively correct (denoted by $\rightarrow$), i.e. there is no descending cell type (or set of cell types) other than the given one.
We partition all considered cell type transitions into three categories.

The first set of considered transitions are endocrine branch (\textbf{ED}) transitions:

\begin{itemize}
    \item Fev+ Alpha (\textbf{FA}) $\rightarrow$ Alpha (\textbf{A})
    \item Fev+ Beta (\textbf{FB}) $\rightarrow$ Beta (\textbf{B})
    \item Fev+ Delta (\textbf{FD}) $\rightarrow$ Delta (\textbf{D})
    \item Fev+ Epsilon (\textbf{FE}) $\rightarrow$ Epsilon (\textbf{E})
    \item \textbf{A} $\rightarrow$ \textbf{A}
    \item \textbf{B} $\rightarrow$ \textbf{B}
    \item \textbf{D} $\rightarrow$ \textbf{D}
    \item \textbf{E} $\rightarrow$ \textbf{E}
\end{itemize}

The second set of transitions are \textbf{Ngn3 EP} transitions:
\begin{itemize}
    \item Ngn3 high early (\textbf{NE}) $\rightarrow$ \textbf{ED}
    \item Ngn3 high late (\textbf{NL}) $\rightarrow$ \textbf{ED}
\end{itemize}
The third set of transitions is the non-endocrine branch (\textbf{NEB})
\begin{itemize}
    \item Ductal (\textbf{DU}) $\rightarrow$ \textbf{DU}
    \item Tip (\textbf{T}) $\rightarrow$ Acinar (\textbf{AC})
    \item \textbf{AC} $\rightarrow$ \textbf{AC}
\end{itemize}

In Table \ref{apptable:transitionprobs} we report the transition probabilities for all above-mentioned cell type transitions for OT-ICNN, UOT-ICNN, and established trajectory inference methods.

\subsubsection{Evaluation of competing methods}
\label{app:scti-competing-details}
For evaluating cell type transitions we use CellRank kernels. Here, kernels quantify transition probabilities based on vector fields. For all methods yielding velocity vectors (OT-ICNN, UOT-ICNN, scVelo, TrajectoryNet), we use the VelocityKernel. For evaluating Waddington OT (WOT), we use the WOTKernel. 

\paragraph{scVelo.}
To infer RNA velocity with scVelo, we first selected genes measured in at least $20$ cells in both unspliced and spliced transcripts. Next, cells are normalized by the median cell size, and the $2000$ highly variable genes are selected. For these preprocessing steps, we used scVelo's \texttt{filter\_and\_normalize} function. Following, moments were calculated by the \texttt{scvelo.pp.moments} function with the settings \texttt{n\_pcs=50} principal components, and \texttt{n\_neighbors=30} nearest neighbors. RNA velocity was inferred using the \texttt{recover\_dynamics} function implemented in scVelo.

\paragraph{TrajectoryNet.}
We run trajectory net with default parameters as suggested by the author's Jupyter notebooks. We use a PCA embedding with maximum dimension 10, 10,000 training iterations, and \texttt{vecint=1e-4}. We computed velocities by subtracting the inferred coordinates from the original coordinates in the embedding space. Since we were able to retrieve the inferred coordinates only for one time point, we set the velocities of the other time point to $\textbf{0}$.

\paragraph{Waddington OT.}
The Waddington OT results were calculated with CellRank's \texttt{WOTKernel}. For the corresponding transition matrix, we considered both inter and intra timepoint transitions. The intra timepoint transitions were quantified for each time point independently by the cell-cell nearest neighbor graph, and assigned a weight of $0.2$. Summarizing, \texttt{WOTKernel}'s \texttt{compute\_transition\_matrix} method was run with \texttt{growth\_iters=3}, \texttt{growth\_rate\_key="growth\_rate\_init"}, \texttt{self\_transitions="all"}, and \texttt{conn\_weight=0.2}.

\Needspace{20\baselineskip}
\subsubsection{Velocity Stream Embedding}\label{app:velstream}

Velocity vectors were projected onto the two-dimensional UMAP embedding using scVelo's \texttt{velocity\_embedding\_stream} function. To project the high-dimensional vectors, we consider the empirical displacement given by the difference of a cellular representation in the low-dimensional embedding. The displacement vector in UMAP coordinates is then defined as the expected empirical displacement under a transition matrix and corrected by the expected shift under a uniform distribution. To define the entry $(j, k)$ of the transition matrix, consider the reference cell $j$ and a neighbor $k$. The probability that cell $j$ transitions into cell $k$ is defined as the normalized Pearson correlation between the empirical displacement in the high dimensional f of the two cells, and the velocity vector of the reference cell.

\subsection{Simulated data}
\label{app:simulated_data}
The simulated data use four uniform distributions: $\mu_1=\mathcal{U}([-0.5,0.5]\times[-1.5,-0.5])$, $\mu_2=\mathcal{U}([4.5,5.5]\times[-1.5,-0.5])$, $\nu_1=\mathcal{U}([-0.5,0.5]\times[0.5,1.5])$, and $\nu_2=\mathcal{U}([4.5,5.5]\times[0.5,1.5])$. The source contains 180 samples from $\mu_1$ and 120 from $\mu_2$; the target contains 180 from $\nu_2$ and 120 from $\nu_1$. Couplings use $\epsilon=0.1$.

%% file: appendices/C_genot.tex
\chapter{Additional material for Chapter~\ref{chap:genot}}
\label{app:genot}

This appendix provides the proofs, evaluation metrics, datasets, and implementation details for the conditional transport framework of Chapter~\ref{chap:genot}. Its experiments follow the same progression from OT to GW and fused GW, with GENOT in the balanced setting and U-GENOT when mass reweighting is learned. The transport formulation is stated in each experiment. Conditional samples and conditional-mean predictions are distinguished explicitly, since they assess different aspects of the learned coupling.

\subimport{papers/genot_neurips/}{sections/appendix/proofs.tex}

\subimport{papers/genot_neurips/}{sections/appendix/metrics.tex}

\subimport{papers/genot_neurips/}{sections/appendix/datasets.tex}
\subimport{papers/genot_neurips/}{sections/appendix/experiment_results.tex}
\subimport{papers/genot_neurips/}{sections/appendix/baselines_and_setup.tex}
\subimport{papers/genot_neurips/}{sections/appendix/implementation.tex}

%% file: papers/genot_neurips/sections/appendix/proofs.tex
\section{Propositions and Proofs}
\label{app:proofs}

\subsection{Existence of EOT couplings}
\label{app:existence}

In this section, we show that a solution to the entropic fused GW problem~ \eqref{eq:entropic-fused-gromov-wasserstein-problem}, and its unbalanced counterpart, always exists. Note that for $\alpha = 0$, we recover the existence for the pure entropic GW~\eqref{eq:entropic-fused-gromov-wasserstein-problem} and its unbalanced counterpart~\eqref{eq:bg-unbalanced-gw} problems. In both cases, the argument follows the direct method of calculus of variations: we verify that (i) the objective functional is weakly lower semi-continuous, (ii) the feasible set is weakly compact, and (iii) apply Weierstrass' theorem. The arguments are adapted from~\citep[Prop. 2]{vayer2018optimal}.

\textbf{Balanced setting:} We first recall the fused Gromov-Wasserstein problem below. \begin{equation} \min_{\pi \in \Pi(\mu, \nu)} \int_{((\Omega\times\mathcal{X})\times(\Omega\times\mathcal{Y}))^2} D_{c_{\mathcal{X}}, c_{\mathcal{Y}}}^c \mathrm{d}(\pi \otimes \pi) + \varepsilon \mathrm{KL}(\pi | \mu \otimes \nu) \end{equation} where $D_{c_{\mathcal{X}}, c_{\mathcal{Y}}}^c \left((\mathbf{u}, \mathbf{x}), (\mathbf{v}, \mathbf{y}), \mathbf{x}', \mathbf{y}'\right) := (1-\alpha) c(\mathbf{u}, \mathbf{v}) + \alpha |c_{\mathcal{X}}(\mathbf{x}, \mathbf{x}') - c_\mathcal{Y}(\mathbf{y}, \mathbf{y}')|^2$. We show that a solution $\pi^\star_\varepsilon$ to this problem always exists. We assume that the intra-domain costs $c_\mathcal{X}$, $c_\mathcal{Y}$, and the inter-domain cost $c$ are l.s.c., an assumption that matches all our experimental settings.

\textit{(i) Weak l.s.c.\ of the objective.} From \citep[Lemma 3]{vayer2018optimal}---which shows that the quadratic GW cost functional is weakly l.s.c.\ whenever the underlying costs are l.s.c.---the transport cost functional: \begin{equation} \pi \in \Pi(\mu, \nu) \mapsto \int_{((\Omega\times\mathcal{X})\times(\Omega\times\mathcal{Y}))^2}
D_{c_{\mathcal{X}}, c_{\mathcal{Y}}}^c \mathrm{d}(\pi \otimes \pi) \end{equation} is weakly l.s.c., i.e., l.s.c.\ for the convergence in law. Moreover, from \citep[Prop. 8]{feydy2018interpolating}---which establishes the weak l.s.c.\ of the KL divergence---$\pi \mapsto \mathrm{KL}(\pi | \mu \otimes \nu)$ is also weakly l.s.c. Therefore, the full objective: \begin{equation} \mathcal{F} : \pi \in \Pi(\mu, \nu) \mapsto \int_{((\Omega\times\mathcal{X})\times(\Omega\times\mathcal{Y}))^2} D_{c_{\mathcal{X}}, c_{\mathcal{Y}}}^c \mathrm{d}(\pi \otimes \pi) + \varepsilon\mathrm{KL}(\pi | \mu \otimes \nu) \end{equation} is weakly l.s.c.\ as a sum of weakly l.s.c.\ functionals.

\textit{(ii) Compactness of the feasible set.} Since we assume that $\mathcal{X}$ and $\mathcal{Y}$ are compact, they are in particular Polish spaces, so from \Cref{thm:bg-kantorovich-existence}---which implies that $\Pi(\mu, \nu)$ is weakly compact on compact spaces---$\Pi(\mu, \nu)$ is weakly compact.

\textit{(iii) Conclusion.} By Weierstrass' theorem, a weakly l.s.c.\ function on a weakly compact set attains its minimum. Therefore, $\mathcal{F}$ attains its minimum on $\Pi(\mu, \nu)$, i.e., there exists $\pi^\star_\varepsilon$ solution to this problem. 

\textbf{Unbalanced setting:} The proof follows the same three-step strategy. We first recall the unbalanced fused Gromov-Wasserstein problem: \begin{equation} \min_{\pi \in \mathcal{M}^+(\mathcal{X}\times\mathcal{Y})} \int_{((\Omega\times\mathcal{X})\times(\Omega\times\mathcal{Y}))^2} D_{c_{\mathcal{X}}, c_{\mathcal{Y}}}^c \mathrm{d}(\pi \otimes \pi) + \varepsilon \mathrm{KL}(\pi | \mu \otimes \nu) + \lambda_1\mathrm{KL}^\otimes(\pi_1 | \mu) + \lambda_2\mathrm{KL}^\otimes(\pi_2 | \mu) \end{equation} where $\mathrm{KL}^\otimes(\alpha | \beta) = \mathrm{KL}(\alpha \otimes \alpha | \beta \otimes \beta)$.

\textit{(i) Weak l.s.c.\ of the objective.} From \citep[Prop. 8]{sejourne2023the-unbalanced-gromov}, $\mathrm{KL}^\otimes$ is weakly l.s.c., so is $\pi \mapsto \mathrm{KL}^\otimes(\pi_1 | \mu)$ and $\pi \mapsto \mathrm{KL}^\otimes(\pi_2 | \nu)$. Combined with the l.s.c.\ of the transport cost and the standard KL term (established above), the full objective is weakly l.s.c.\ as a sum of weakly l.s.c.\ functions.

\textit{(ii) Compactness of the sublevel sets.} The feasible set $\mathcal{M}^+(\mathcal{X}\times\mathcal{Y})$ is no longer compact in the weak topology (unlike $\Pi(\mu,\nu)$, it is unbounded in mass). However, the KL penalty $\varepsilon \mathrm{KL}(\pi | \mu \otimes \nu)$ ensures that any minimizing sequence has uniformly bounded mass: indeed, $\mathrm{KL}(\pi | \mu\otimes\nu) \geq m(\pi)\log(m(\pi)/m(\mu\otimes\nu)) + m(\mu\otimes\nu) - m(\pi)$ (where $m(\cdot)$ denotes total mass), which grows superlinearly in $m(\pi)$. Combined with the tightness inherited from the compact product space $\mathcal{X}\times\mathcal{Y}$, Prokhorov's theorem yields that any sublevel set of the objective is relatively compact in the weak topology.

\textit{(iii) Conclusion.} By the same Weierstrass argument as in the balanced case, the objective attains its minimum, and we get the existence of a solution $\pi^\star_{\varepsilon,\tau}$ to this problem.

\subsection{Proofs of \S~\ref{subsec:extension-unbalanced}}

\begin{restateresult}
\PropRebalance*
\end{restateresult}

We first recall the definition of a conditionally positive definite (CPD) kernel (\Cref{def:gmg-conditional-kernel}), which is involved in point 2 of Prop.~\ref{prop:re-balance-eot-problems}.
\label{def:conditional-kernel}%

\begin{proof}[Proof of \ref{prop:re-balance-eot-problems}] 
The proof consists of three steps. \textbf{Step~1} establishes that the marginals of $\pi^\star_{\varepsilon,\tau}$ are re-weighted versions of $\mu$ and $\nu$, for both the linear and quadratic settings. \textbf{Step~2} proves the balanced optimality in the linear case using the entropic dual decomposition. \textbf{Step~3} extends the result to the quadratic case using linearization and the conditionally positive kernel assumption.

\textbf{Step 1: Re-weightings.} We first show that for $\pi^\star_{\varepsilon,\tau}$ solution of \eqref{eq:bg-entropic-ot} or \eqref{eq:bg-entropic-gw}, there exist $\eta,\xi : \R^d \rightarrow \R^+$ s.t.\ $\tilde{\mu} = p_1 \sharp \pi^\star_{\varepsilon,\tau} = \eta \cdot \mu$ and $\tilde{\nu} = p_2 \sharp \pi^\star_{\varepsilon,\tau} = \xi \cdot \nu$. 

We start with the linear case and consider $\pi^\star_{\varepsilon,\tau}$ solution of~\eqref{eq:bg-entropic-ot}.
The result follows from duality. Indeed, from \citep[Prop. 2]{séjourné2023unbalanced}, one has the existence of the so-called entropic potentials $f^\star \in \+C(\+X)$ and $g^\star \in C(\+Y)$ s.t.
\begin{equation}
     \frac{\diff \pi^\star_{\varepsilon,\tau}}{\diff (\mu \otimes \nu)}(\*x, \*y) = \exp \left( \frac{f^\star(\*x) + g^\star(\*y) - c(\*x, \*y)}{\varepsilon} \right)
\end{equation}
Therefore, $\tilde{\mu} = \eta \cdot \mu$ and $\tilde{\nu} = \xi \cdot \nu$ where $\eta:\+X\to\R^+$ and $\xi:\+Y\to\R^+$ are defined by:
\begin{equation}
\begin{split}
    & \eta(\*x) = \int_\+Y \exp \left( \frac{f^\star(\*x) + g^\star(\*y) - c(\*x, \*y)}{\varepsilon} \right)\diff\nu(\*y) \\ \textrm{and} \quad & \xi(\*y) = \int_\+X \exp \left( \frac{f^\star(\*x) + g^\star(\*y) - c(\*x, \*y)}{\varepsilon} \right)\diff\mu(\*x) \,.
\end{split}
\end{equation}

Having established the re-weighting structure in the linear case, we now turn to the quadratic case, which requires a different argument based on the density of $\pi$ w.r.t.\ $\mu \otimes \nu$.

We consider $\pi^\star_{\varepsilon,\tau}$ solution of~\eqref{eq:bg-unbalanced-gw}. We recall that the~\eqref{eq:bg-unbalanced-gw} problem between $\mu$ and $\nu$ reads: 
\begin{equation*}
\begin{split}
\min_{\pi \in \+M^+(\+X\times\+Y)} \int_{(\+{X}\times\+{Y})^2}
& |c_\+{X}(\*x, \*x') - c_\+{Y}(\*y, \*y')|^2 \diff\pi(\*x, \*y )\diff\pi(\*x', \*y')\, \\
& + \varepsilon\kl^\otimes(\pi | \mu \otimes \nu) 
+ \lambda_1 \kl^\otimes(\pi_1 | \mu) + \lambda_2 \kl^\otimes(\pi_2 | \nu),
\end{split}
\end{equation*}
For $\pi \in \+{M}^+(\+X\times\+Y)$, the quadratic relative entropy $\kl^{\otimes}(\pi | \mu \otimes \mu) = \kl(\pi \otimes \pi| (\mu \otimes \nu) \otimes (\mu \otimes \nu))$ is finite i.f.f.\ $\pi \otimes \pi$ has a density w.r.t.\ $(\mu \otimes \nu) \otimes (\mu \otimes \nu)$, which implies that $\pi$ has a density w.r.t.\ $\mu \otimes \nu$. Therefore, one can reformulate~\eqref{eq:bg-unbalanced-gw} as:
\begin{equation}
\begin{split}
\min_{h \in L_1^+(\+X \times \+Y)} 
\int_{(\+X \times \+Y)^2} 
& \left(c_\+X(\*x, \*x) - c_\+Y(\*y, \*y)\right)^2 h(\*x, \*y) h(\*x', \*y') \diff \mu(\*x) \diff \mu(\*x') \diff \nu(\*y) \diff \nu(\*y') \\
& + \varepsilon \kl(h | \mu \otimes \nu) + \tau_1 \kl(h_1 | \mu) + \tau_2 \kl(h_2 | \nu)
\end{split}
\end{equation}
where we extend the KL divergence for densities: $\kl(r | \gamma) = \int (r\log(r) + r - 1) \diff \gamma$, and define the marginal densities $h_1 : \*x \in \+X \mapsto \int_\+Y h(\*x,\*y)\diff\nu(\*y)$ and $h_2 : \*y \in \+Y \mapsto \int_\+X h(\*x,\*y)\diff\nu(\*y)$. As a result, it exists $h^\star \in  L_1^+(\+X \times \+Y)$ s.t. $\pi^\star_{\varepsilon,\tau} = h^\star \cdot \mu \otimes \nu$. It follows that $\tilde{\mu} = \eta \cdot \mu$ and $\tilde{\nu} = \xi \cdot \nu$ with $\eta = h^\star_1$ and $\xi = h^\star_2$.


\remark{
Note that in both cases, since $\diff\tilde{\mu}(\*x) = \eta(\*x) \diff\mu(\*x)$ and $\diff\tilde{\nu}(\*y) = \xi(\*y) \diff\nu(\*y)$, the equality of mass of $\tilde{\mu}$ and $\tilde{\nu}$ yields
$\mathbb{E}_{X \sim \mu}[\eta(X)] = \mathbb{E}_{Y \sim \nu}[\xi(Y)]\,.$
}

\textbf{Step 2: Optimality in the balanced problem for the linear case.}
The above establishes that the marginals of $\pi^\star_{\varepsilon,\tau}$ are re-weighted versions of $\mu$ and $\nu$. It remains to show that $\pi^\star_{\varepsilon,\tau}$ is optimal for the \emph{balanced} entropic problem between these re-weighted marginals.

We now prove \textbf{point \ref{prop:re-balance-eot-problems-point-1}}, stating that if $\pi^\star_{\varepsilon,\tau}$ solves problem~\ref{eq:bg-unbalanced-ot} between $\mu$ and $\nu$, then it solves problem~\eqref{eq:bg-entropic-ot} between $\tilde{\mu}$ and $\tilde{\nu}$ for the same entropic regularization strength $\varepsilon$. The argument relies on the entropic dual decomposition. We recall that, thanks to \citep[Prop. 2]{séjourné2023unbalanced}, the optimal coupling admits the Gibbs factorization:
\begin{equation}
    \frac{\diff \pi^\star_{\varepsilon,\tau}}{\diff (\mu \otimes \nu)}(\*x, \*y) = \exp \left( \frac{f^\star(\*x) + g^\star(\*y) - c(\*x, \*y)}{\varepsilon} \right)
\end{equation}
with $f^\star \in \+C(\+X)$ and $g^\star \in C(\+Y)$. By~\citep[Theorem 4.2]{nutz2021introduction}---which characterizes entropic OT optimality: a coupling $\pi$ is optimal for the entropic problem if and only if its density w.r.t.\ the reference measure factorizes as $\exp((f+g-c)/\varepsilon)$ for some potentials $f, g$---such a decomposition is equivalent to the optimality in problem~\eqref{eq:bg-entropic-ot}. Therefore, $\pi^\star_{\varepsilon,\tau}$ solves problem~\eqref{eq:bg-entropic-ot} between its marginals $\tilde{\mu}$ and $\tilde{\nu}$, i.e.\ 
\begin{equation}
    \pi^\star_{\varepsilon,\tau} = \argmin_{\pi \in \Pi(\tilde{\mu}, \tilde{\nu})} \int_{\+X\times\+Y} c(\*x,\*y) \diff\pi(\*x,\*y) + \varepsilon \kl(\pi | \mu \otimes \nu)\,.
\end{equation}

\textbf{Step 3: Optimality in the balanced problem for the quadratic case.}
We now turn to the quadratic (Gromov--Wasserstein) setting. The quadratic case requires linearizing the GW objective around $\pi^\star_{\varepsilon,\tau}$, reducing it to a linear problem where Step~2 applies.

We prove \textbf{point \ref{prop:re-balance-eot-problems-point-2}}, stating that, provided that the costs $c_\+X$ and $c_\+Y$ are conditionally positive (or conditionally negative), if $\pi^\star_{\varepsilon,\tau}$ solves problem~\eqref{eq:bg-unbalanced-gw} between $\mu$ and $\nu$, then it actually solves problem~\eqref{eq:bg-entropic-gw} between $\tilde{\mu}$ and $\tilde{\nu}$ for the entropic regularization strength $\varepsilon' = m(\pi^\star_{\varepsilon,\tau}) \, \varepsilon$. We first define the functional:
\begin{equation}
\begin{split}
    & F : (\gamma, \pi) 
    \in \+M^+(\+X\times\+Y)^2 \mapsto 
 \int_{(\+{X}\times\+{Y})^2}
|c_\+{X}(\*x, \*x') - c_\+{Y}(\*y, \*y')|^2 \diff\pi(\*x, \*y )\diff\gamma(\*x', \*y')\, 
\\
& + \varepsilon\kl(\pi \otimes\gamma | (\mu \otimes \nu)^2) + \lambda_1 \kl(\pi_1 \otimes \gamma_1 | \mu \times \mu) + \lambda_2 \kl^\otimes(\pi_2 \otimes \gamma_2 | \nu \times \nu),
\end{split}
\end{equation}
s.t. $\pi^\star_{\varepsilon,\tau} \in \argmin_{\pi \in \+M(\+X\times\+Y)} F(\pi, \pi)$.
Then, if we define the linearized cost
\begin{equation}
\label{eq:optimality-first-oder}
c^\star_{\varepsilon,\tau} : (\*x, \*y) \in \+X \times \+Y \mapsto \int_{\+X\times\+Y} |c_\+{X}(\*x, \*x') - c_\+{Y}(\*y, \*y')|^2 \diff\pi^\star_{\varepsilon,\tau}(\*x', \*y')\,,
\end{equation}
we get from~\citep[Proposition 9]{séjourné2023unbalanced}, that $\pi^\star_{\varepsilon,\tau}$ solves:
\begin{equation}
\begin{split}
    \pi^\star_{\varepsilon,\tau} \in \argmin_{\pi \in \+M(\+\times\+Y)}  
    & \int_{\+X \times \+Y} c^\star_{\varepsilon,\tau}(\*x, \*y)
    \diff\pi(\*x, \*y ) 
    + \varepsilon m(\pi^\star_{\varepsilon,\tau}) \kl(\pi | \mu \otimes \nu) 
    \\
    & 
    + \lambda_1 m(\pi^\star_{\varepsilon,\tau}) \kl(\pi_1 | \mu) 
    + \lambda_2 m(\pi^\star_{\varepsilon,\tau})  \kl(\pi_2 | \nu)\,.
\end{split}
\end{equation}
In other words, the linearization reduces the quadratic unbalanced problem to a \emph{linear} unbalanced problem with cost $c^\star_{\varepsilon,\tau}$ and regularization strength $\varepsilon'=\varepsilon m(\pi^\star_{\varepsilon,\tau})$. It remains to lift this linear optimality back to the original quadratic problem.

We seek to apply point \ref{prop:re-balance-eot-problems-point-1} to get that $\pi^\star_{\varepsilon,\tau}$ solves problem~\eqref{eq:bg-entropic-ot} between $\tilde{\mu}=p_1\sharp\pi^\star_{\varepsilon,\tau}$ and  $\tilde{\nu}=p_2\sharp\pi^\star_{\varepsilon,\tau}$ for the same entropic regularization strength $\varepsilon'$. To apply Step~2, we first verify that $c^\star_{\varepsilon,\tau}$ is continuous. Since $c_\+X$ and $c_\+Y$ are continuous on $\+X\times\+X$ and $\+Y\times\+Y$, the function:
$$
(\*x, \*y, \*x', \*y') \in (\+X\times\+Y)^2 \mapsto |c_\+X(\*x, \*x') - c_\+Y(\*y, \*y')|^2
$$
is continuous. Therefore, it is bounded since $(\+X\times\+Y)^2$ is compact as a product of compact sets. Then, since $\pi^\star_{\varepsilon,\tau}$ has finite mass,  Lebesgue's dominated convergence yields the continuity of $c^\star_{\varepsilon,\tau}$. We then to apply point \ref{prop:re-balance-eot-problems-point-1} and get:
\begin{equation}
\label{eq:optimality-linearized}
    \pi^\star_{\varepsilon,\tau} \in \argmin_{\pi \in \Pi(\tilde{\mu},\tilde{\nu})} \int_{\+X \times \+Y} c^\star_{\varepsilon,\tau}(\*x,\*y) \diff\pi(\*x,\*y) + \varepsilon' \kl(\pi|\mu\otimes\nu)
\end{equation}

Since the costs are conditionally positive (or conditionally negative) kernels, we can apply~\citep[Theorem 3]{sejourne2023the-unbalanced-gromov}---which states that for CPD kernels, the optimizer of the linearized (Kantorovich-type) entropic problem is also the optimizer of the original quadratic (GW-type) entropic problem. Applying this theorem to~\eqref{eq:optimality-linearized} finally yields the desired result:
\begin{equation}
    \pi^\star_{\varepsilon,\tau} \in \argmin_{\pi \in \Pi(\tilde{\mu},\tilde{\nu})} \int_{\+X \times \+Y} |c_\+X(\*x,\*x') - c_\+Y(\*y,\*y')|
    \diff\pi(\*x',\*y')\diff\pi(\*x,\*y) + \varepsilon' \kl(\pi|\mu\otimes\nu)
\end{equation}

\remark{In the typical experimental setting where one marginal constraint is hard ($\tau_1=1$) and both measures have mass $1$, the mass correction factor $m(\pi^\star_{\varepsilon,\tau})=1$ is trivially satisfied, so the same $\varepsilon$ works for both the unbalanced and re-balanced problems. In other words, re-balancing does not alter the regularization strength in this common case.}

\end{proof}

\begin{restateresult}
\PropEstimate*
\end{restateresult}

\begin{proof}
The proof proceeds in three stages: (1) we identify the structure of the discrete and continuous re-weighting functions using the Sinkhorn factorization; (2) we show that the density kernel $h_n$ converges to $h$ in sup-norm, by leveraging the convergence of entropic potentials; (3) we deduce the pointwise convergence of the re-weighting functions $\eta_n \to \eta$ and $\xi_n \to \xi$.

\textbf{Stage 1: Identifying the re-weighting structure.} As we saw in the proof of Prop.\ref{prop:re-balance-eot-problems}, using \citet[Prop. 2]{séjourné2023unbalanced}, one has the existence of $f^\star \in C(\+X)$ and $g^\star \in C(\+Y)$ s.t. 
$$
\frac{\diff \pi^\star_{\varepsilon,\tau}}{\diff(\mu\otimes\nu)}(\*x,\*y) = \exp \left( \frac{f^\star(\*x) + g^\star(\*y) - c(\*x, \*y)}{\varepsilon} \right) := h(\*x, \*y)
$$
and the relative densities $\eta$ and $\xi$ s.t. $\tilde{\mu} = p_1\sharp\pi^\star_{\varepsilon,\tau} = \eta\cdot\mu$ and $\tilde{\nu} = p_2\sharp\pi^\star_{\varepsilon,\tau} = \xi\cdot\nu$ are given by
\begin{equation}
\begin{split}
    \eta : \*x \mapsto \int_\+Y h(\*x, \*y) \diff \nu(\*y) \quad \textrm{and} \quad
    \xi : \*y \mapsto \int_\+X h(\*x, \*y) \diff \mu(\*x) 
\end{split}
\end{equation}
Now, let consider $\hat{\pi}_{\varepsilon,\tau} = \sum_{i,j}\*P_{\varepsilon,\tau}^{i,j}\delta_{(X_i,Y_j)}$ the solution of problem~\eqref{eq:bg-entropic-ot} between $\hat{\mu}_n = \tfrac{1}{n}\sum_{i=1}^n\delta_{X_i}$ and $\hat{\nu}_n = \tfrac{1}{n}\sum_{i=1}^n\delta_{Y_i}$. Similarly, using \citet[Prop. 2]{séjourné2023unbalanced}, one has the existence of $f^\star_n \in C(\+X)$ and $g^\star_n \in C(\+Y)$ s.t. 
\begin{equation}
\label{eq:discrete-decomposition}
    \frac{\diff \hat{\pi}_{\varepsilon,\tau}}{\diff(\hat{\mu}_n\otimes\hat{\nu}_n)}(\*x,\*y) = \exp \left( \frac{f^\star_n(\*x) + g^\star_n(\*y) - c(\*x, \*y)}{\varepsilon} \right) := h_n(\*x, \*y)
\end{equation}
and the relative densities $\eta_n$ and $\xi_n$ s.t. $\tilde{\mu}_n = p_1\sharp\hat{\pi}^n_{\varepsilon,\tau} = \eta_n \cdot\hat{\mu}_n$ and $\tilde{\nu}_n = p_2\sharp\hat{\pi}^n_{\varepsilon,\tau} = \xi_n\cdot\hat{\nu}_n$ are given by
\begin{equation}
\begin{split}
\eta_{n} : \*x \mapsto \tfrac{1}{n} \sum_{j=1}^n h_n(\*x, \*y_j)
     \quad \textrm{and} \quad
\xi_{n} : \*y \mapsto \tfrac{1}{n} \sum_{j=1}^n h_n(\*x_i, \*y)
\end{split}
\end{equation}

From Eq.~\eqref{eq:discrete-decomposition}, we get that $\*P_{\varepsilon,\tau}^{ij} = \tfrac{1}{n^2} h(\*x_i, \*y_j)$,
so recalling that $\*a = \*P_{\varepsilon,\tau}\*1_n$ and $\*b = \*P_{\varepsilon,\tau}^\top\*1_n$, one has $n\,a_i=\eta_n(X_i)$ and $n\,b_i=\xi_n(Y_i)$. We have thus established the discrete-to-continuous correspondence: the rescaled marginal weights of the discrete coupling are evaluations of the re-weighting functions at the sample points. We now show that almost surely, $\eta_n \to \eta$ and $\xi_n \to \xi$ pointwise, which implies the desired result that, almost surely, $n\,a_i \to \eta(X_i)$ and $n\,b_i \to \xi(Y_i)$.

\textbf{Stage 2: Uniform convergence of the density kernel.} The key technical challenge is to show that $h_n \to h$ uniformly, which we address next. Almost surely, $\hat{\mu}_n \rightharpoonup \mu$ and $\hat{\nu}_n \rightharpoonup \nu$, so using \citep[Proposition 10]{sejourne2021unbalanced}---which establishes the stability of entropic potentials under weak convergence of the input measures---$f^\star_n \rightarrow f^\star$ and $g^\star_n \rightarrow g^\star$ in sup-norm. We now show that this implies $h_n \rightarrow h$ in sup-norm on $\+X \times \+Y$.

\textit{Sub-step 2a: Factor out the cost and bound by $M_{c,\varepsilon}$.} For $(\*x,\*y) \in (\+X \times \+Y)$, one has:
\begin{equation}
\label{eq:constant-M_c_eps}
\begin{split}
& |h_n(\*x, \*y) - h(\*x, \*y)| \\
= & \left|
\exp \left( \frac{f^\star_n(\*x) + g^\star_n(\*y) - c(\*x, \*y)}{\varepsilon} 
\right) -
\exp \left( \frac{f^\star(\*x) + g^\star(\*y) - c(\*x, \*y)}{\varepsilon} 
\right)
\right|\\
= & \exp\left(\frac{c(\*x, \*y)}{\varepsilon}\right)
\left|
\exp \left( \frac{f^\star_n(\*x) + g^\star_n(\*y)}{\varepsilon}\right) -
\exp \left( \frac{f^\star(\*x) + g^\star(\*y)}{\varepsilon} 
\right) 
\right|
\\
\leq  & M_{c,\varepsilon}
\left|
\exp \left( \frac{f^\star_n(\*x) + g^\star_n(\*y)}{\varepsilon}\right) -
\exp \left( \frac{f^\star(\*x) + g^\star(\*y)}{\varepsilon} 
\right) 
\right|
\end{split}    
\end{equation}
\label{eq:decomposition}
with $M_{c,\varepsilon} = \sup_{(\*x,\*y) \in \+X \times \+Y} \exp\left(\frac{c(\*x, \*y)}{\varepsilon}\right) < +\infty$, since $(\*x,\*y) \mapsto \exp\left(\frac{c(\*x, \*y)}{\varepsilon}\right)$ is continuous on the compact $\+X\times\+Y$, as $c$ is continuous.

\textit{Sub-step 2b: Bound the product difference via telescoping and the mean value theorem.} We now bound the remaining factor using a telescoping decomposition:
\begin{equation}
\begin{split}
& \left|
\exp \left( \frac{f^\star_n(\*x) + g^\star_n(\*y)}{\varepsilon}\right) -
\exp \left( \frac{f^\star(\*x) + g^\star(\*y)}{\varepsilon} 
\right) 
\right| \\
\leq & 
\left|
\exp \left(\frac{f^\star_n(\*x)}{\varepsilon} \right)
\exp \left(\frac{g^\star_n(\*x)}{\varepsilon} \right)
-
\exp \left(\frac{f^\star_n(\*x)}{\varepsilon} \right)
\exp \left(\frac{g^\star(\*x)}{\varepsilon} \right)\right| \\
+ & \left|
\exp \left(\frac{f^\star_n(\*x)}{\varepsilon} \right)
\exp \left(\frac{g^\star(\*x)}{\varepsilon} \right)
-
\exp \left(\frac{f^\star(\*x)}{\varepsilon} \right)
\exp \left(\frac{g^\star(\*x)}{\varepsilon} \right)
\right|
\end{split}    
\end{equation}
For the first term, one has:
\begin{equation}
\begin{split}
& 
\left|
\exp \left(\frac{f^\star_n(\*x)}{\varepsilon} \right)
\exp \left(\frac{g^\star_n(\*x)}{\varepsilon} \right)
-
\exp \left(\frac{f^\star_n(\*x)}{\varepsilon} \right)
\exp \left(\frac{g^\star(\*x)}{\varepsilon} \right)\right| \\
& \leq 
\exp \left(\frac{\|f^\star_n\|_\infty}{\varepsilon} \right) 
\left|
\exp \left(\frac{g^\star_n(\*x)}{\varepsilon} \right)
-
\exp \left(\frac{g^\star(\*x)}{\varepsilon} \right)\right| \\
\end{split}    
\end{equation}
First, we can bound uniformly $\exp \left(\|f^\star_n\|_\infty/\varepsilon\right)$ since $f_n$ converges in sup-norm, so $(\|f^\star_n\|_\infty)_{n\geq0}$ is bounded. Then, since $g^\star_n$ convergences in sup-norm, it is uniformly bounded, and since $g^\star$ is continuous on the compact $\+X$, it is bounded. Therefore, we can find a compact $K \subset \R$ s.t.\ $g^\star(\+X) \subset K$ and for each $n$, $g^\star_n(\+X) \subset K$. Then, applying the mean value theorem to the $C_1$ function $\*x \mapsto \exp(\*x/\varepsilon)$ on $K$, we can bound:
\begin{equation}
\begin{split}
\left|
\exp \left(\frac{g^\star_n(\*x)}{\varepsilon} \right)
-
\exp \left(\frac{g^\star(\*x)}{\varepsilon} \right)
\right|
\leq \, \sup_{\*z\in K}\tfrac{1}{\varepsilon}\exp(\tfrac{1}{\varepsilon}\*z) \,| g_n^\star(\*x) - g^\star(\*x)| 
\end{split}    
\end{equation}
This yields the existence of a constant $M_1>0$ s.t.
\begin{equation}
\label{eq:constant-M1}
\begin{split}
\left|
\exp \left(\frac{f^\star_n(\*x)}{\varepsilon} \right)
\exp \left(\frac{g^\star_n(\*x)}{\varepsilon} \right)
-
\exp \left(\frac{f^\star_n(\*x)}{\varepsilon} \right)
\exp \left(\frac{g^\star(\*x)}{\varepsilon} \right)\right| \leq M_1 \| g_n^\star - g^\star\|_{\infty}
\end{split}
\end{equation}
Using the same strategy, we get the existence of a constant $M_2 > 0$ s.t.
\begin{equation}
\label{eq:constant-M2}
\begin{split}
\left|
\exp \left(\frac{f^\star_n(\*x)}{\varepsilon} \right)
\exp \left(\frac{g^\star(\*x)}{\varepsilon} \right)
-
\exp \left(\frac{f^\star(\*x)}{\varepsilon} \right)
\exp \left(\frac{g^\star(\*x)}{\varepsilon} \right)\right| \leq M_2 \| f_n^\star - f^\star\|_{\infty}
\end{split}
\end{equation}

\textit{Sub-step 2c: Combine to get uniform convergence.} Combining \eqref{eq:constant-M1} and \eqref{eq:constant-M2} with \eqref{eq:constant-M_c_eps}, we get that:
\begin{equation}
    |h_n(\*x) - h(\*x)| \leq M_{c,\varepsilon}\left( M_1 \| g_n^\star - g^\star\|_{\infty} + M_2 \| f_n^\star - f^\star\|_{\infty}\right) 
\end{equation}
Since the right-hand side does not depend on $(\*x, \*y)$, taking the supremum over $\+X \times \+Y$ yields $\|h_n - h\|_\infty \to 0$, from the convergence of $f_n^\star \to f^\star$ and $g_n^\star \to g^\star$ in sup-norm.

\textbf{Stage 3: Pointwise convergence of the re-weighting functions.} Finally, the pointwise convergence of $\eta_n$ follows from the uniform convergence of $h_n$ (established in Stage~2) and the weak convergence of $\hat{\nu}_n \rightharpoonup \nu$. For any $\*x \in \+X$, one has:
\begin{equation}
\begin{split}
& |\hat{\eta}_{n}(\*x) - \eta(\*x)| \\
= & 
|\int h_n(\*x,\*y )\diff \hat{\nu}_n(\*y)
- 
\int h(\*x,\*y )\diff \nu(\*y)| \\
\leq & 
|\int h_n(\*x,\*y )\diff \hat{\nu}_n(\*y)
- 
\int h(\*x,\*y )\diff \hat{\nu}_n(\*y)| 
+ 
|\int h(\*x,\*y )\diff \hat{\nu}_n(\*y)
- 
\int h(\*x,\*y )\diff \nu(\*y)|  
\\
\leq & 
\int \|h_n- h\|_{\infty}\diff \hat{\nu}_n(\*y)
+
|\int h(\*x,\*y )\diff \hat{\nu}_n(\*y)- 
\int h(\*x,\*y )\diff \nu(\*y)| 
\\
= & 
\|h_n- h\|_{\infty}
+
|\int h(\*x,\*y )\diff \hat{\nu}_n(\*y)- 
\int h(\*x,\*y )\diff \nu(\*y)| 
\end{split}    
\end{equation}

Therefore, it almost surely holds that $\hat{\eta}_{n}(\*x) \to \eta(\*x)$. Indeed, $\|h_n- h\|_{\infty} \to 0$ since we have shown that $h_n \rightarrow h$ in sup-norm. Then, $h$ is continuous on the compact $\+X\times\+Y$, so it is bounded, so since $\mu_n \rightharpoonup \mu$, we get $\int h \diff\hat{\nu}_n \to \int h \diff\nu$. Next, we show similarly that, almost surely, $\xi_{n} \to \xi$ pointwise. 

\end{proof}

\subsection{Deterministic limit as \texorpdfstring{$\varepsilon \to 0$}{epsilon tends to zero}}
\label{app:deterministic-limit}

As the entropic regularization vanishes, the stochastic coupling learned by GENOT collapses to a deterministic transport, connecting GENOT to the Monge-map methods of Chapters~\ref{chap:monge-gap} and~\ref{chap:unbalanced-monge}.

\begin{proposition}[Deterministic limit---linear OT case]
\label{prop:deterministic-limit-linear}
Consider the balanced linear entropic OT setting~\eqref{eq:bg-entropic-ot}. Assume $\mu \ll \mathcal{L}_d$, $\+X$ and $\+Y$ are compact, $c$ is continuous, and the (unregularized) OT coupling $\pi^\star$ is unique and induced by a Monge map: $\pi^\star = (\mathrm{Id}, T^\star)\sharp\mu$. Then, as $\varepsilon \to 0$:
\begin{enumerate}
    \item The entropic couplings converge weakly: $\pi^\star_\varepsilon \rightharpoonup \pi^\star$.
    \item The conditional distributions collapse: $\pi^\star_\varepsilon(\cdot \mid \*x) \rightharpoonup \delta_{T^\star(\*x)}$ for $\mu$-a.e.\ $\*x$.
    \item The conditional mean map converges: $T_\varepsilon(\*x) = \mathbb{E}[Y \mid X = \*x] \to T^\star(\*x)$ for $\mu$-a.e.\ $\*x$.
\end{enumerate}
\end{proposition}

\begin{proof}
Point (1) is classical: on compact spaces with continuous costs, the entropic OT couplings converge weakly to the unregularized minimizer as $\varepsilon \to 0$~\citep{nutz2021introduction}. Since $\pi^\star$ is the unique OT coupling by assumption, the entire family $(\pi^\star_\varepsilon)_\varepsilon$ converges.

For point (2): weak convergence of the joint $\pi^\star_\varepsilon \rightharpoonup \pi^\star = (\mathrm{Id}, T^\star)\sharp\mu$ implies convergence of the disintegrations. More precisely, for any bounded continuous test function $\psi : \+Y \to \R$, the map $\*x \mapsto \int \psi(\*y)\,\diff\pi^\star_\varepsilon(\*y \mid \*x)$ converges in $L_1(\mu)$ to $\*x \mapsto \psi(T^\star(\*x))$, which is the disintegration of $\pi^\star$ at $\*x$. This implies $\pi^\star_\varepsilon(\cdot \mid \*x) \rightharpoonup \delta_{T^\star(\*x)}$ for $\mu$-a.e.\ $\*x$.

Point (3) follows immediately: if the conditionals converge weakly to a Dirac mass, the conditional mean converges to the atom.
\end{proof}

\begin{remark}[Quadratic / Gromov--Wasserstein case]
\label{rem:deterministic-limit-gw}
In the quadratic (GW) setting, \citet{zhang2023gromovwasserstein} proved that entropic GW costs and couplings are continuous in the regularization parameter $\varepsilon$, and that entropic GW couplings converge to GW-optimal couplings as $\varepsilon \to 0$ under appropriate assumptions. Therefore, GENOT interpolates between learning the conditional distributions of entropic GW couplings (at finite $\varepsilon$) and learning the conditional distributions of classical GW-optimal couplings (as $\varepsilon \to 0$). Unlike the linear case, we do not claim convergence to a deterministic \emph{map} in general, since GW couplings need not be Monge-type without additional uniqueness assumptions.
\end{remark}

%% file: papers/genot_neurips/sections/appendix/metrics.tex
\section{Metrics}\label{app:metrics}

The metrics distinguish marginal fit, source-to-target correspondence, and uncertainty in the conditional predictions of Chapter~\ref{chap:genot}. Section~\ref{app:metrics_general} describes classification and uncertainty scores, and Section~\ref{app:metrics_single_cell} specializes the evaluation to cell trajectories and modality alignment.

\subsection{General metrics}\label{app:metrics_general}

In the following, we discuss a way how to classify predictions in a generative model. We start with the setting where each mapped sample is to be assigned to a category based on labelled data in the target distribution. We then continue with the case where there are also labels for samples in the source distribution, and this way define a classifier $f_\textrm{class}$ mapping from the source distribution to labels in the target distribution with the possibility to compute accuracy. Building upon this, we assign the classifier $f_\textrm{class}$ an uncertainty score for each prediction. Finally, we define a calibration score assessing the quality of a given uncertainty score.

\paragraph{Turning a generative model into a classifier}
In the following, consider a finite set of samples in the target domain $\*y_1,\dots,\*y_M \in \+Y$. Assume $\{\*y_m\}_{m=1}^M$ allows for a partition $\{\*y_m\}_{m=1}^M =  \sqcup_{k \in K} \mathcal{T}_k$. Hence, each sample belongs to exactly one class, which we interchangeably refer to as the sample being labelled.
Let $T: \+X \rightarrow \+Y$ be a map (deterministic or stochastic), and let $f_\textrm{1-NN}: \+Y \rightarrow \{\mathcal{T}_k\}_{k=1}^K$ be the 1-nearest neighbor classifier. We obtain a map $g$ from $\+X$ to $\{\mathcal{T}_k\}_{k=1}^K$ by the concatenation of $f_\textrm{1-NN}$ and $T$. This map $g$ proves useful in settings when mapped cells are to be categorized, e.g. to assign mapped cells to a cell type.

\paragraph{A metric to assess the accuracy of a generative model}\label{app:cell_type_classification}
In the following, assume that the set of samples in the source domain $\*x_1, \dots \*x_N$ allows for a partition $\{\*x_n\}_{n=1}^N = \sqcup_{k \in K} \mathcal{S}_k$. We want to construct a classifier $f_\textrm{class}$ assigning each category in the source distribution $\{\mathcal{S}_k\}_{k=1}^K$ probabilistically to a category in the target distribution $\{\mathcal{T}_k\}_{k=1}^K$. Define $f_\textrm{class}: \{\mathcal{S}_k\}_{k=1}^K \rightarrow \mathbb{N}^K$ via $(f_\textrm{class}(\mathcal{S}_k))_j = \sum_{\*x_n \in \mathcal{S}_k} \mathrm{1}_{\{g(\*x_n)=\mathcal{T}_j\}}$ where $g: \+X \rightarrow \{\mathcal{T}_k\}_{k=1}^K$ was defined above.

Assume that there exists a known one-to-one (injective would be sufficient) match between elements in $\{\mathcal{S}_k\}_{k=1}^K$ and elements in $\{\mathcal{T}_k\}_{k=1}^K$. Then we can define a confusion matrix $\mathcal{A}$ with entries $\mathcal{A}_{ij} := \sum_{\*x_n \in \mathcal{T}_i} \mathrm{1}_{\{g(\*x_n) = \mathcal{S}_j\}}$. In the context of entropic OT the confusion matrix is element-wise defined as

\begin{equation}
    \mathcal{A}_{ij} := \sum_{\*x_n \in \mathcal{T}_i} \mathrm{1}_{\{f_\textrm{1-NN}(T(\*x_n)) = \mathcal{S}_j\}}
\end{equation}

This way we obtain an accuracy score of the classifier $f_\textrm{class}$ mapping a partition of one set of samples to a partition of another set of samples.

\paragraph{Calibration score}\label{app:calibration_score}
To assess the meaningfulness of an uncertainty score, we introduce the following calibration score. Assume we have a classifier which yields predictions along with uncertainty estimations. Let $\textbf{u} \in \R^K$ be a vector containing an uncertainty estimation for each element in $\{\mathcal{S}_k\}_{k=1}^K$. Moreover, let $\textbf{a} \in \R^K$ be a vector containing the accuracy for each element in $\{\mathcal{S}_k\}_{k=1}^K$. We then define our calibration score to be the Spearman rank correlation coefficient between $u$ and $\mathbf{1}_K-a$, where $\mathbf{1}_K$ denotes the $K-$dimensional vector containing $1$ in every entry. In effect, the calibration score is close to $1$ if the model assigns high uncertainty to wrong predictions and low uncertainty to true predictions, while the calibration score is close to $-1$ if the model assigns high uncertainty to correct predictions and low uncertainty to wrong predictions.

In the following, we consider a stochastic map $T$. Let $\*y_1, ..., \*y_L \sim \pi_\theta(\cdot|\*x)$ obtained from $T$.
To obtain a calibration score for $f_\textrm{class}$ we estimate a statistic $V(\pi_\theta(\cdot|\*x))$ from the samples  $\*y_1, ..., \*y_L$, reflecting an estimation of uncertainty. Then, we let the uncertainty of the prediction of $f_\textrm{class}$ for category $\mathcal{S}_i$ be the mean uncertainty statistic, i.e. $\sum_{\*x \in \mathcal{S}_i} \frac{V(\pi_\theta(\cdot|\*x))}{|\mathcal{S}_i|}$. In effect, for each prediction $f_\textrm{class}(\mathcal{S}_i)$ we get the uncertainty score
\begin{equation}
    u_i = \sum_{\*x \in \mathcal{S}_i} \frac{V(\pi_\theta(\cdot|\*x))}{|\mathcal{S}_i|}.
\end{equation}

\paragraph{Assessing the uncertainty with the \textit{cos-var} metric}
\citet{gayoso2022deep} introduce a statistic to assess the uncertainty of deep generative RNA velocity methods from samples of the posterior distribution, which we adapt to the OT paradigm to obtain
\begin{equation}
    \textrm{cos-var}(\pi_\theta(\cdot | \mathbf{x})) = \operatorname{Var}_{Y \sim \pi_\theta(\cdot | \mathbf{x})}[\mathrm{cos}\text{-}\mathrm{sim}(Y, \mathbb{E}_{Y \sim \pi_\theta(\cdot | \mathbf{x})}[Y])],
\end{equation}
where $\mathrm{cos}\text{-}\mathrm{sim}$ denotes the cosine similarity.
We refer to this metric as $\mathrm{cos}\text{-}\mathrm{var}$, as it computes the variance of the cosine similarity of samples following the conditional distribution and the conditional mean. We use 30 samples from the conditional distribution to compute this metric.

\subsection{Single-cell specific metrics}\label{app:metrics_single_cell}

\paragraph{TSI score for developmental systems}\label{app:metrics_tsi}

In the following, we describe TSI metric used in Fig.~\ref{fig:uncertainty_pancreas}.
The terminal state identification score (TSI) was introduced in \citet{weiler2023unified} and assesses to what extent the learnt vector field of a developmental system points towards the correct directions. In effect, we assume that terminal states of the biological developmental process are known. CellRank \citep{lange2023mapping} identifies macrostates using a Schur decomposition based on the transition matrix computed from the learnt vector field (using CellRank's \textit{VelocityKernel}). From these macrostates, CellRank infers a set of putative terminal states, loosely speaking by looking for sinks in the transition matrix. To define the TSI score, we consider a system containing $m$ terminal states and the function $f$ that assigns each number of macrostates $n$ the corresponding number of identified terminal states. In the case of a strategy that identifies terminal states optimally, $f_{\text{opt}}$ describes the step function

\begin{equation*}
    f_{\text{opt}}(n) = 
    \begin{cases}
        n, \;\; n < m\\
        m, \;\; n \geq m.
    \end{cases}
\end{equation*}

The TSI score of the learnt vector field $\theta$ is the area under the curve $f_{\theta}$ relative to the area under the curve $f_{\text{opt}}$, \textit{i.e.},

\begin{equation*}
    TSI(\theta) = \frac{\sum_{n=1}^{N_{\text{max}}} f_{\theta}(n) }{\sum_{n=1}^{N_{\text{max}}} f_{\text{opt}}} = \frac{2}{m (1 + N_{\text{max}}  - m)} \sum_{n=1}^{N_{\text{max}}} f_{\theta}(n).
\end{equation*}

Thus, the TSI score lies between $0$ and $1$, with $1$ being optimal. We compute the TSI score with the \href{https://cellrank.readthedocs.io/en/latest/api/_autosummary/estimators/cellrank.estimators.GPCCA.html#cellrank.estimators.GPCCA.tsi}{CellRank TSI implementation}.

In the specific dataset considered here, the terminal cell states are Alpha, Beta, Delta, and Epsilon cells \citep{bastidas2019comprehensive}. Hence, the TSI score measures to what extent the underlying vector field captures the dynamics such that cells develop into either of these cell states, while these cell states being a sink. In the CellRank API, we set $\text{n\_macrostates}$ to 15, i.e., the algorithm looks for 15 macrostates.

\paragraph{Cell type scores/errors}\label{app:metrics_cell_type_transition}

As in most single-cell tasks there is no ground truth of matches between cells, we rely on labels of clusters of the data, i.e. on cell types. We then assess the accuracy of a generative model by considering the accuracy of the corresponding classifier $f_\textrm{class}$ as described above. The correct matches between classes have to be considered task-specifically. 

In the developmental pancreas example considered in Figures \ref{fig:uncertainty_pancreas} and \ref{fig:pancreas_transitions}, we have $\{\mathcal{S}_k\}_{k=1}^K = \{\mathcal{T}_k\}_{k=1}^K = \{$Alpha, Beta, Delta, Epsilon, Fev+ Alpha, Fev+ Beta, Fev+ Delta, Fev+ Delta, Fev+ Pyy, Ngn3 High late, Ngn3 High early, Ngn3 low EP$\}$. Here, we do not look for a one-to-one match, as from a developmental biology perspective, it is reasonable (and even expected) that e.g. a Fev+ Alpha cell evolves into an Alpha cell. To measure to what extent the dynamics follow the manifold, we measure how many cells in one of the terminal cell states Alpha, Beta, Delta, Epsilon are derived directly from Ngn3 low EP cells. These transitions are biologically unlikely, as cells are known to evolve via the Ngn3 high cluster and either of Fev+ Alpha, Fev+ Beta, Fev+ Delta or Fev+ Epsilon. Hence, the direct transition from Ngn3 low EP cells to one of the terminal cell states is very unlikely. Thus, we denote this fraction as the cell transition error (\textit{CT error}).

In the following, we discuss the choice of the labels $\{\mathcal{S}_k\}_{k=1}^K$ and $\{\mathcal{T}_k\}_{k=1}^K$ for perturbation prediction in Fig.\ref{fig:pert_gw_toy_combined}, Fig.\ref{fig:perturbation_calibration}.
Each drug was applied to cells belonging to three different cell types/cell lines, namely A549, K562, and MCF7. Hence, we can define $\{\mathcal{S}_k\}_{k=1}^K = \{\mathcal{T}_k\}_{k=1}^K = \{A549, K562, MCF7\}$ as for each perturbed cell we know the cell type at the time of injecting the drug.

\paragraph{FOSCTTM score}\label{app:foscttm}
In the following, we consider a setting where the true match between \textit{samples} is known. The FOSCTTM score ("Fraction of Samples Closer than True Match") measures the fraction of cells which are closer to the true match than the predicted cell. Hence, a random match has a FOSCTTM score of $0.5$, while a perfect match has a FOSCTTM score of $0.0$. In the following we only consider discrete distributions. To define the FOSCTTM score for a map $T: \+X \rightarrow \+Y$, let $\*x_1,\dots\*x_K \in \+X$ be samples from the source distribution and $\*y_1,\dots\*y_K \in \+Y$ be samples from the target distribution, such that $\*x_k$ and $\*y_k$ form a true match. Moreover, let $\hat{\*y}_k = T(\*x_k)$. Let
\begin{equation}
    p_j = \frac{\sum_{k \in K} \mathbf{1}_{\|\*y_k - \hat{\*y}_j\|_2^2 \leq \|\*y_j - \hat{\*y}_j\|_2^2 }}{|K|}
\end{equation}
and 
\begin{equation}
    q_j = \frac{\sum_{k \in K} \mathbf{1}_{\|\*y_j - \hat{\*y}_k\|_2^2 \leq \|\*y_j - \hat{\*y}_k\|_2^2 }}{|K|}
\end{equation}
Then, the FOSCTTM score between the predicted target $\{\hat{\*y}_k\}_{k \in K}$ and the target $\{\*y_k\}_{k \in K}$ is obtained as
\begin{equation}
    \text{FOSCTMM}(\{\hat{\*y}_k\}_{k \in K}, \{\*y_k\}_{k \in K}) = \sum_{k \in K} \frac{p_j + q_j}{2}.
\end{equation}

%% file: papers/genot_neurips/sections/appendix/datasets.tex
\section{Datasets}\label{app:datasets} 

\subsection{Entropic optimal transport benchmark datasets}
We use the benchmark datasets of \citet{gushchin2023building}.\label{app:datasets_eot_benchmark}
We follow the notebook in \url{https://github.com/ngushchin/EntropicOTBenchmark/blob/main/notebooks/mixtures_benchmark_visualization_eot.ipynb}, which allows to download the data when instantiating the samplers by setting \verb|download=True| in the function \verb|get_guassian_mixture_benchmark_sampler()|.

\subsection{Pancreas single-cell dataset}\label{app:datasets_pancreas}
The developing mouse pancreas dataset, also used in Chapter~\ref{chap:unbalanced-monge}, was published in \citet{bastidas2019comprehensive} and can be downloaded following the guidelines on \url{https://www.ncbi.nlm.nih.gov/geo/query/acc.cgi?acc=GSE132188}. The full dataset contains measurements of embryonic days 12.5, 13.5, 14.5, and 15.5, while we only consider time points 14.5 and 15.5.

We filter the dataset such that we only keep cells belonging to the cell types of the endocrine branch to ensure that learnt transitions are biologically plausible. Moreover, cells annotated as \textit{Ngn3 high cycling} were removed due to its unknown stage in the developmental process \citep{bastidas2019comprehensive}. The removal is justified by the small number of cells belonging to this cell type and its outlying position in gene expression space. Experiments were performed on 30-dimensional PCA space of log-transformed gene expression counts.

\subsection{Drug perturbation single-cell dataset}\label{app:datasets_perturbation}
The dataset was published in \citep{srivatsan2020massively}.
We download the dataset following the instructions detailed on \url{https://github.com/bunnech/cellot/tree/main}. 

For all analyses we computed PCA embeddings (50 dimensions) on the filtered dataset including the control cells and the corresponding drug only. This ensures the capturing of relevant distributional shifts and hence prevents the model from near-constant predictions as the effect of numerous drugs is weak. 

The drugs in figure \ref{fig:pert_gw_toy_combined} were chosen as in \citet{hetzel2022predicting}.

\subsection{Human bone marrow single-cell dataset for modality translation}\label{app:datasets_bone_marrow}
This dataset contains paired measurements of single-cell RNA-seq readouts and single-nucleus ATAC-seq measurements \citep{luecken2021sandbox}. This means that we have a ground truth one-to-one matching for each cell. We use the processed data provided in moscot \citep{klein2023mapping}, which can be downloaded following the \href{https://moscot.readthedocs.io/en/stable/user/genapi/moscot.datasets.bone_marrow.html}{moscot bone-marrow dataset documentation}. This version of the dataset additionally contains a shared embedding for both the RNA and the ATAC data, which we use in the fused term. This embedding was created using a variational autoencoder (scVI \citep{lopez2018scvi}) by integrating the RNA counts of the gene expression dataset and gene activity \citep{stuart2021single} derived from the ATAC data, a commonly used approximation for gene expression estimation from ATAC data \citep{heumos2023best}.

In RNA space we use the PCA embedding (the dimension of which is detailed in the corresponding experiments), while the embedding used in ATAC space is the given LSI (latent semantic indexing) embedding, followed by a feature-wise L2-normalization as proposed in \citet{demetci2022scot}. The legend for the cell type labels is given in Fig.~\ref{fig:legend_cell_types}.

%% file: papers/genot_neurips/sections/appendix/experiment_results.tex
\section{Additional information and results for experiments}\label{app:experiments}

The experiments extend the progression in Chapter~\ref{chap:genot}: learning conditional OT couplings, aligning intrinsic geometry with GW, and adding shared features through fused GW. In each setting, U-GENOT relaxes the marginal constraints through the reweighting principle of Chapter~\ref{chap:unbalanced-monge}. Unless stated otherwise, the model configuration follows Section~\ref{app:implementation}.

%
%

\begin{figure}[!htbp]
\centering
\includegraphics[width=\linewidth]{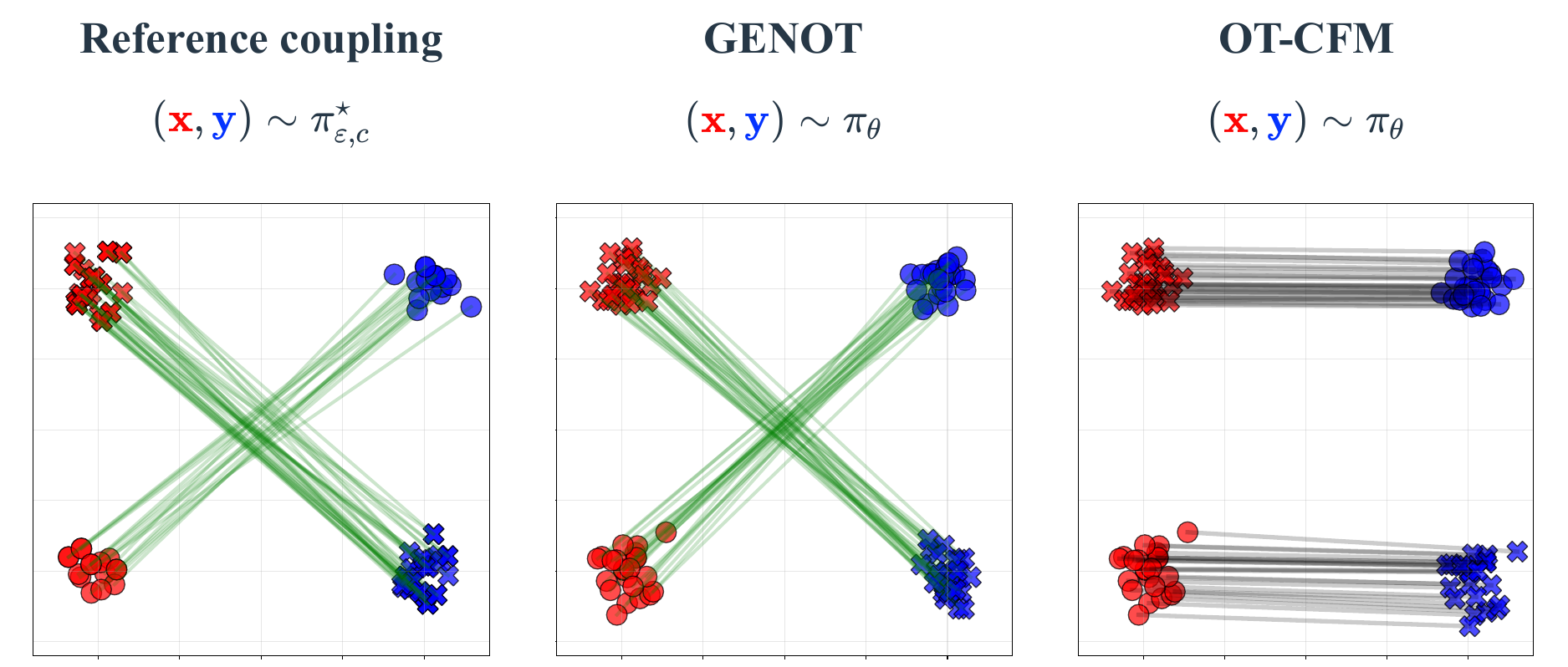}
\caption{\textbf{Preserving a repulsive transport coupling.} The task is to learn the entropic optimal transport (EOT) coupling between two Gaussian mixtures with Coulomb cost $c(\*x,\*y)=1/\|\*x-\*y\|_2$ and $\varepsilon=0.01$. Lines join paired source (red) and target or generated (blue) samples. Left: the reference EOT coupling favors distant, diagonally opposed points. Middle: GENOT reproduces this pairing pattern. Right: OT-CFM~\citep{tong2023conditional} does not retain it, although both methods use mini-batch couplings computed with the same cost. The comparison assesses the joint pairing. The setup follows \citet[Fig.~1]{debortoli2023augmented}.}
\label{fig:coulomb_cost}
\end{figure}

\subsection{OT couplings: benchmarks, trajectories, and perturbations}

\begin{figure}[!htbp]
\centering
\includegraphics[width=\linewidth]{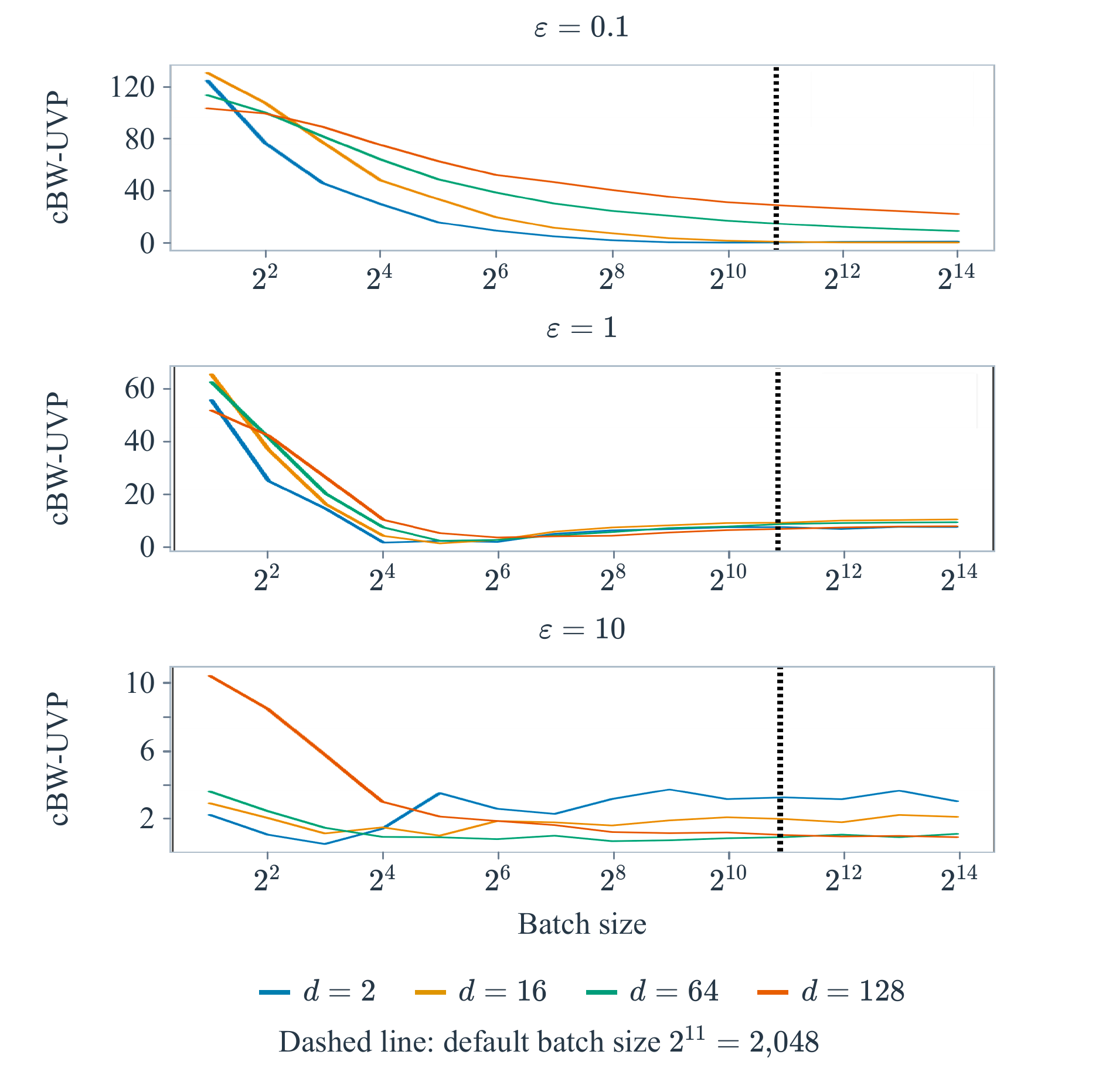}
\caption{\textbf{Effect of mini-batch size on conditional transport accuracy.} GENOT is evaluated on the Gaussian-mixture EOT benchmark of \citet{gushchin2023building}. The three panels use entropy strengths $\varepsilon=0.1$, $1$, and $10$; colors distinguish dimensions $d=2,16,64,128$. The horizontal axis is the training batch size. The vertical axis is conditional Bures--Wasserstein unexplained variance percentage (cBW-UVP), which compares the means and covariances of learned and reference conditional distributions, averaged over source points and normalized by target variance; lower is better. The dashed vertical line marks the default batch size $2{,}048$ used in Table~\ref{table:cbw_uvp}. Larger batches need not improve every entropy and dimension setting.}
\label{fig:eot_benchmark_all}
\end{figure}

\paragraph{Entropic OT benchmark by \citet{gushchin2023building}}\label{app:eot_benchmark}
We assess the performance of GENOT following the benchmark in \citet{gushchin2023building}. While the results reported in \citet{gushchin2023building} are the best ones across different configurations of hyperparameters for certain models, we choose \textit{a single hyperparameter configuration} across all dimensions and entropy regularisation parameters. In particular, GENOT is trained for 100,000 iterations and the learning rate is set to $10^{-5}$. The dimension of the layers in the vector field is set to 1024, and the entropy regularization parameter is set according to the task (i.e. $0.1$, $1.0$ or $10.0$.). The batch size is set to 2048, and its influence is further studied in figure~\ref{fig:eot_benchmark_all}. The number of layers per block is set to 3, and the embedding dimension of the time, condition, and noise is set to 1,024. All remaining parameters are chosen as described in Section~\ref{app:implementation}.

Following \citet{gushchin2023building}, we evaluate using two metrics that compare the learned coupling $\pi_\theta$ against the ground truth entropic coupling $\pi^\star_\varepsilon$ via Gaussian approximations.

\begin{definition}[Bures--Wasserstein distance]
\label{def:bures-wasserstein}
The \emph{Bures--Wasserstein distance} between two measures $\alpha$ and $\beta$ is the $W_2$ distance between their Gaussian approximations:
\begin{equation}
    \operatorname{B\mathbb{W}_2^2}(\alpha, \beta) = W_2^2\bigl(\mathcal{N}(\mathrm{m}_{\alpha}, \Sigma_{\alpha}),\; \mathcal{N}(\mathrm{m}_{\beta}, \Sigma_{\beta})\bigr),
\end{equation}
where $\mathrm{m}_\gamma$ and $\Sigma_\gamma$ denote the mean and covariance of measure $\gamma$.
\end{definition}

\begin{definition}[Bures--Wasserstein Unexplained Variance Percentage]
\label{def:bw-uvp}
The \emph{$\operatorname{B\mathbb{W}_2^2}$-UVP} measures the marginal fit, normalized by the target variance:
\begin{equation}\label{eq:bures_wasserstein}
    \operatorname{B\mathbb{W}_2^2\text{-}UVP}(p_2\sharp\pi_{\theta}, \nu) = \frac{100\%}{\tfrac{1}{2} \operatorname{Var}(\nu)} \;\operatorname{B\mathbb{W}_2^2}(p_2\sharp\pi_{\theta}, \nu).
\end{equation}
\end{definition}

Tab.~\ref{table:bw_uvp} reports $\operatorname{B\mathbb{W}_2^2}$-UVP.

\begin{definition}[Conditional Bures--Wasserstein UVP]
\label{def:cbw-uvp}
The \emph{$\operatorname{cB\mathbb{W}_2^2}$-UVP} evaluates the conditional fit by averaging over source points:
\begin{equation}\label{eq:conditional_bures_wasserstein}
     \operatorname{cB\mathbb{W}_2^2\text{-}UVP}(\pi_\theta, \pi^\star_\varepsilon) = \frac{100\%}{\tfrac{1}{2} \operatorname{Var}(\nu)}
     \int_{\mathcal{X}}
     \operatorname{B\mathbb{W}_2^2}\bigl(\pi_\theta(\cdot \mid \*x), \pi^\star_\varepsilon(\cdot \mid \*x)\bigr) \,\diff\mu(\*x).
\end{equation}
\end{definition}

Tab.~\ref{table:cbw_uvp} reports $\operatorname{cB\mathbb{W}_2^2}$-UVP.

\begin{algorithm}
\caption[U-GENOT with stratified conditional sampling]{\teal{U-}GENOT with stratified sampling of the discrete conditionals. Skip \teal{teal steps} for GENOT.}
\label{alg:genot_long}
\begin{algorithmic}[1]
\STATE \textbf{Require parameters:} Batch size $n$, number of (per $\*x$) conditional sample $k$, entropic regularization $\varepsilon$,  \textcolor{teal}{unbalancedness parameter $\tau$}, discrete solver $\mathrm{Solver}_{\varepsilon,\teal{\tau}}$.
\STATE \textbf{Require network:} Time-dependent conditional velocity field $v_{t, \theta}(\cdot|\cdot) : \R^{q}\times \R^{p}\to\R^q$, \teal{re-weighting functions $\eta_\theta: \R^p\to (0,\infty)$, $\xi_\theta:\R^q \to (0,\infty)$.}
\FOR{$t = 1,\dots,T_\mathrm{iter}$}
    \STATE $X_1,\dots,X_n\sim\mu$ and  $Y_1,\dots,Y_n \sim \nu$.
    \STATE 
    $
    \*P_{\varepsilon,\teal{\tau}} \gets \mathrm{Solver}_{\varepsilon,\teal{\tau}} \left(
    (X_i)_{i=1}^n,
    (Y_i)_{i=1}^n
    \right) \in \R_+^{n \times n}$. 
    \STATE \teal{$\*a \gets \*P_{\varepsilon,\tau}\mathrm{1}_n$ and $\*b \gets \*P_{\varepsilon,\tau}^\top\mathrm{1}_n$.} 
    \STATE \teal{$\mathcal L_{\mathrm{rw}}(\theta)\gets
    \tfrac1n\sum_{i=1}^n\bigl[D_{\mathrm{KL}}(n\*a_i\|\eta_\theta(X_i))
    +D_{\mathrm{KL}}(n\*b_i\|\xi_\theta(Y_i))\bigr]$.}
    \STATE \teal{Sample $i_1,\dots,i_n\sim\*a$ and set $(X_1,\dots,X_n) \gets (X_{i_1},\dots,X_{i_n})$.}
    \FOR{$i = 1,\dots,n$}\label{alg:genot_long_k_start}
        \STATE{Sample $i_1, ..., i_k \sim \*P_{\varepsilon,\teal{\tau}}[i, :]$.}
        \STATE{
            Sample noise vectors $Z_{i,1},\dots,Z_{i,k} \sim \rho$ and time-steps 
            $t_{i,1},\dots,t_{i,k} \sim \mathcal{U}([0,1])$.
        }
    \ENDFOR\label{alg:genot_long_k_end}
    \STATE $\begin{aligned}[t]
    \mathcal{L}(\theta) \gets{}&
    \tfrac{1}{n}\sum_{i=1}^n \tfrac{1}{k} \sum_{l=1}^k\|v_{t,\theta}([Z_{i, l},Y_{i_l}]_t|X_{i}) - (Y_{i_l} - Z_{i, l})\|_2^2 \\
    &\teal{ {}+\mathcal L_{\mathrm{rw}}(\theta)}.
    \end{aligned}$\label{alg:genot_long_loss}
    \STATE $\theta \gets \textrm{Update}(\theta, \nabla\mathcal{L}(\theta))$.
\ENDFOR
\end{algorithmic}
\end{algorithm}

Hence, $\operatorname{B\mathbb{W}_2^2-UVP}\left(p_2\sharp\pi_{\theta}, \nu\right)$ measures the fitting property of the push-forward distribution while $\operatorname{cB\mathbb{W}_2^2-UVP}\left(\pi_\theta, \pi^\star_\varepsilon\right)$ measures the fitting property of the joint distribution.

The values for the competing methods are taken from the original manuscript \citet{gushchin2023building}. Competing methods are \citet{seguy2017large} (LSOT), \citet{daniels2021score} (SCONES), \citet{korotin2022neural} (NOT), \citet{mokrov2023energy}  (EgNOT), \citet{gushchin2022entropic} (ENOT), \citet{vargas2021solving} (MLE-SB), \citet{de2021diffusion} (DiffSB), \citet{chen2021likelihood} (FB-SDE-A, FB-SDE-J).

To make the results of the benchmark more interpretable, we rank the methods for each experimental setup. If multiple methods yield the same result, we assign the methods the mean of the ranks. Tab.~\ref{table:metrics_conditional_gaussian} reports the average rank across the twelve different experimental setups.

\begin{table}[t]
  \centering
  \begin{tabular}{lcc}
    \toprule
    Model & rank $\operatorname{B\mathbb{W}_2^2-UVP}$ & rank $\operatorname{cB\mathbb{W}_2^2-UVP}\downarrow$ \\
    \midrule
    LSOT & 11.33 & 11.33 \\
    SCONES  & 8.67    & 9.33   \\
    DiffSB  & 8.92 & 9.50 \\
    FB-SDE-J& 6.04 & 9.33  \\
    FB-SDE-A& 8.08 & 8.66  \\
    EgNOT   & 3.04 & 7.08   \\
    DSBM & 8.83 & 6.0 \\
    NOT     & 5.42 & 3.66 \\
    ENOT    & 6.92  & 3.58   \\
    CFM-SB & 5.54 & 3.42 \\
    MLE-SB  & 3.33  & 3.25 \\
    \midrule
    GENOT   & \textbf{1.88}     & \textbf{2.83}  \\
    \bottomrule
  \end{tabular}
  \caption[Average method ranks on EOT benchmark]{Average ranks of each method across experiments, on estimating the ground-truth EOT coupling $\pi^\star_\varepsilon$ between each pair of measures $\mu,\nu$, in dimension $d \in \{2, 16, 64, 128\}$ and $\varepsilon \in \{0.1, 1, 10\}$ of \citet{gushchin2023building}’s benchmark. As proposed by the authors of the benchmark, we measure performances with both $\operatorname{B\mathbb{W}_2^2-UVP}$ \eqref{eq:bures_wasserstein} and $\operatorname{cB\mathbb{W}_2^2-UVP}$ \eqref{eq:conditional_bures_wasserstein} metrics. See Table \ref{table:bw_uvp} and Table \ref{table:cbw_uvp} for detailed results.}
  \label{table:metrics_conditional_gaussian}
\end{table}

\begin{table}[t]
  \centering
  \resizebox{\textwidth}{!}{%
  \begin{tabular}{lcccccccccccc}
    \toprule
    \multicolumn{1}{l}{Model} & \multicolumn{4}{c}{$\epsilon=0.1$} & \multicolumn{4}{c}{$\epsilon=1$} & \multicolumn{4}{c}{$\epsilon=10$} \\
    \cmidrule(r){2-5} \cmidrule(lr){6-9} \cmidrule(l){10-13}
    & $2$ & $16$ & $64$ & $128$ & $2$ & $16$ & $64$ & $128$ & $2$ & $16$ & $64$ & $128$ \\
    \midrule
    LSOT & - (11.5) & - (11.5) & - (11.5) & - (11.5) & - (12) & - (12) & - (12)& - (12)& - (10.5) & - (10.5) & - (10.5) & - (10.5) \\
    SCONES  & - (11.5)    & - (11.5)   & -  (11.5)    & - (11.5)  & 1.06 (10) & 4.24 (10)  & 6.67 (9) & 11.54 (9)  & 1.11 (7) & 2.98 (6) & 1.33 (3) & 7.89 (4)  \\
    NOT     & 0.016 (3) & 0.63 (6) & 1.53 (6)   & 2.62 (6)  & 0.08 (3) & 1.13 (9)  & 1.62 (8) & 2.62 (7)   & 0.225 (5) & 2.603 (5)  & 1.872 (4) & 6.12 (3)  \\
    EgNOT   & 0.09 (6) & 0.31 (5) & 0.88 (4)  & 0.22 (1)  & 0.46 (7) & 0.3 (4)   & 0.85 (4) & 0.12 (1)  & 0.077 (1) & 0.02 (1.5)  & 0.15 (1) & 0.23 (1)  \\
    ENOT    & 0.2 (7)  & 2.9 (9) & 1.8 (7)   & 1.4 (4)   & 0.22 (6) & 0.4 (6)   & 7.8 (10)  & 29 (10)    & 1.2 (8) & 2  (4)    & 18.9 (6) & 28 (6)     \\
    MLE-SB  & 0.01 (2)  & 0.14 (3) & 0.97 (5)  & 2.08 (5)  & 0.005 (1) & 0.09 (2)  & 0.56 (2) & 1.46 (5) & 0.01 (2) & 1.02 (3)   & 6.65 (5)  & 23.4 (5)   \\
    DiffSB  & 2.88 (9) & 2.81 (8) & 153.22 (10) & 232.67 (10) & 0.87 (9) & 0.99 (8)  & 1.12 (5) & 1.56 (6) & - (10.5) & - (10.5) & - (10.5) & - (10.5) \\
    FB-SDE-A& 2.37 (8) & 2.55 (7) & 68.19 (9) & 27.11 (9) & 0.6 (8) & 0.63 (7)   & 0.65 (3)  & 0.71 (4)  & - (10.5) & - (10.5) & - (10.5) & - (10.5) \\
    FB-SDE-J& 0.03 (4.5) & 0.05 (2) & 0.25 (2)  & 2.96 (7)  & 0.07 (2) & 0.13 (3)   & 1.52 (7)  & 0.48 (3)  & - (10.5) & - (10.5) & - (10.5) & - (10.5)   \\
    CFM-SB  & 0.03 (4.5) & 0.30 (4) & 0.55 (3) & 0.81 (3) & 0.09 (5) & 0.36 (5) & 1.24 (6) & 2.76 (8) & 0.31 (6) & 89.84 (8) & 37.50 (7) & 97.44 (7) \\
    DSBM & 13.85 (10) & 34.22 (10) & 16.54 (8) & 20.90 (8) & 2.12 (11) & 11.38 (11) & 19.27 (11) & 39.19 (11) & 0.07 (3) & 34.75 (7) & 227.80 (8) & 632.58 (8) \\
    
    \\ \hline \\
    GENOT   & 0.003 (1)     & 0.015 (1)   & 0.13 (1)     & 0.33 (2)     & 0.085 (4)  & 0.06 (1)     & 0.08 (1)     & 0.18 (2)    & 0.10 (4)   & 0.02 (1.5)     & 0.30 (2)   & 0.47  (2)    \\
    \bottomrule
  \end{tabular}}
  \caption[BW-UVP scores on EOT benchmark]{$\operatorname{B\mathbb{W}_2^2-UVP}$ (equation \eqref{eq:bures_wasserstein}) between $\pi_2$ and $p_2\sharp\pi_{\theta}$ between the distributions defined in \citet{gushchin2023building}, with numbers in parentheses denoting the rank within the experimental configuration defined by the dimension of the space and the entropy regularization parameter $\varepsilon$.}
  \label{table:bw_uvp}
\end{table}

\begin{table}[t]
  \centering
  \resizebox{\textwidth}{!}{%
  \begin{tabular}{lcccccccccccc}
    \toprule
    \multicolumn{1}{l}{Model} & \multicolumn{4}{c}{$\epsilon=0.1$} & \multicolumn{4}{c}{$\epsilon=1$} & \multicolumn{4}{c}{$\epsilon=10$} \\
    \cmidrule(r){2-5} \cmidrule(lr){6-9} \cmidrule(l){10-13}
    & $2$ & $16$ & $64$ & $128$ & $2$ & $16$ & $64$ & $128$ & $2$ & $16$ & $64$ & $128$ \\
    \midrule
    LSOT & - (11.5) & - (11.5) & (11.5) & - (11.5) & - (12) & - (12) & - (12)& - (12)& - (10.5) & - (10.5) & - (10.5) & - (10.5) \\
    SCONES & - (11.5) & - (11.5) & (11.5) & - (11.5) & 34.88 (10) & 71.34 (10) & 59.12 (9) & 136.44 (9) & 32.9 (8) & 50.84 (7) & 60.44 (7) & 52.11 (6) \\
    NOT & 1.94 (3) & 13.67 (3) & 11.74 (2) & 11.4 (2) & 4.77 (3) & 23.27 (6) & 41.75 (7) & 26.56 (4) & 2.86 (3) & 4.57 (5) & 3.41 (3) & 6.56 (3) \\
    EgNOT & 129.8 (10) & 75.2 (9) & 60.4 (7) & 43.2 (7) & 80.4 (11) & 74.4 (11) & 63.8 (10) & 53.2 (6) & 4.14 (6) & 2.64 (4) & 2.36 (2) & 1.31 (2) \\
    ENOT & 3.64 (4) & 22 (5) & 13.6 (3) & 12.6 (3) & 1.04 (1) & 9.4 (4) & 21.6 (4) & 48 (5) & 1.4 (1) & 2.4 (3) & 19.6 (5) & 30 (5) \\
    MLE-SB & 4.57 (5) & 16.12 (4) & 16.1 (5) & 17.81 (4) & 4.13 (2) & 9.08 (2) & 18.05 (3) & 15.226 (3) & 1.61 (2) & 1.27 (1) & 3.9 (4) & 12.9 (4) \\
    DiffSB & 73.54 (8) & 59.7 (8) & 1386.4 (10) & 1683.6 (10) & 33.76 (9) & 70.86 (9) & 53.42 (8) & 156.46 (10) & - (10.5) & - (10.5) & - (10.5) & - (10.5) \\
    FB-SDE-A & 86.4 (9) & 53.2 (7) & 1156.82 (9) & 1566.44 (9) & 30.62 (8)  & 63.48 (7) & 34.84 (5) & 131.72 (8) & - (10.5) & - (10.5) & - (10.5) & - (10.5) \\
    FB-SDE-J & 51.34 (7) & 89.16 (10) & 119.32 (8) & 173.96 (8) & 29.34 (7) & 69.2 (8) & 155.14 (11) & 177.52 (11) & - (10.5) & - (10.5) & - (10.5) & - (10.5) \\
    CFM-SB & 0.45 (1) & 4.09 (2) & 4.94 (1) & 7.17 (1) &6.31 (5) & 5.99 (1) & 4.76 (1) & 5.26 (1) & 10.18 (7) & 90.85 (8) & 43.45 (6) & 103.59 (7) \\
    DSBM & 28.84 (6) & 49.33 (6) & 37.39 (6) & 41.52 (6) & 5.78 (4) & 17.12 (5) & 36.81 (6) & 60.51 (7) & 2.95 (4) & 35.89 (6) & 229.96 (8) & 642.51 (8) \\
    \midrule
    Independent & 166.0 & 152.0 & 126.0 & 110.0 & 86.0 & 80.0 & 72.0 & 60.0 & 4.2 & 2.52 & 2.26 & 2.4 \\
    \\ \hline \\
    GENOT   & 0.46 (2)     & 0.91 (1)  & 14.48 (4)      & 28.52  (5)    & 7.43 (6)   & 9.10 (3)     & 8.61  (2)   & 6.76 (2)     & 3.24 (5)   & 1.97 (2)     & 0.91 (1)    & 1.03  (1)    \\
    \bottomrule
  \end{tabular}}
  \caption[Conditional BW-UVP scores on EOT benchmark]{$\operatorname{cB\mathbb{W}_2^2-UVP}$ \eqref{eq:conditional_bures_wasserstein} between $\pi^\star_\varepsilon$ and $\pi_\theta$
  between the distributions defined in \citet{gushchin2023building}, with numbers in parentheses denoting the
  rank within the experimental configuration defined by the dimension of the space and the entropy 
  regularization parameter $\varepsilon$.}
  \label{table:cbw_uvp}
\end{table}

\begin{figure}[!htbp]
\centering
\includegraphics[width=\linewidth]{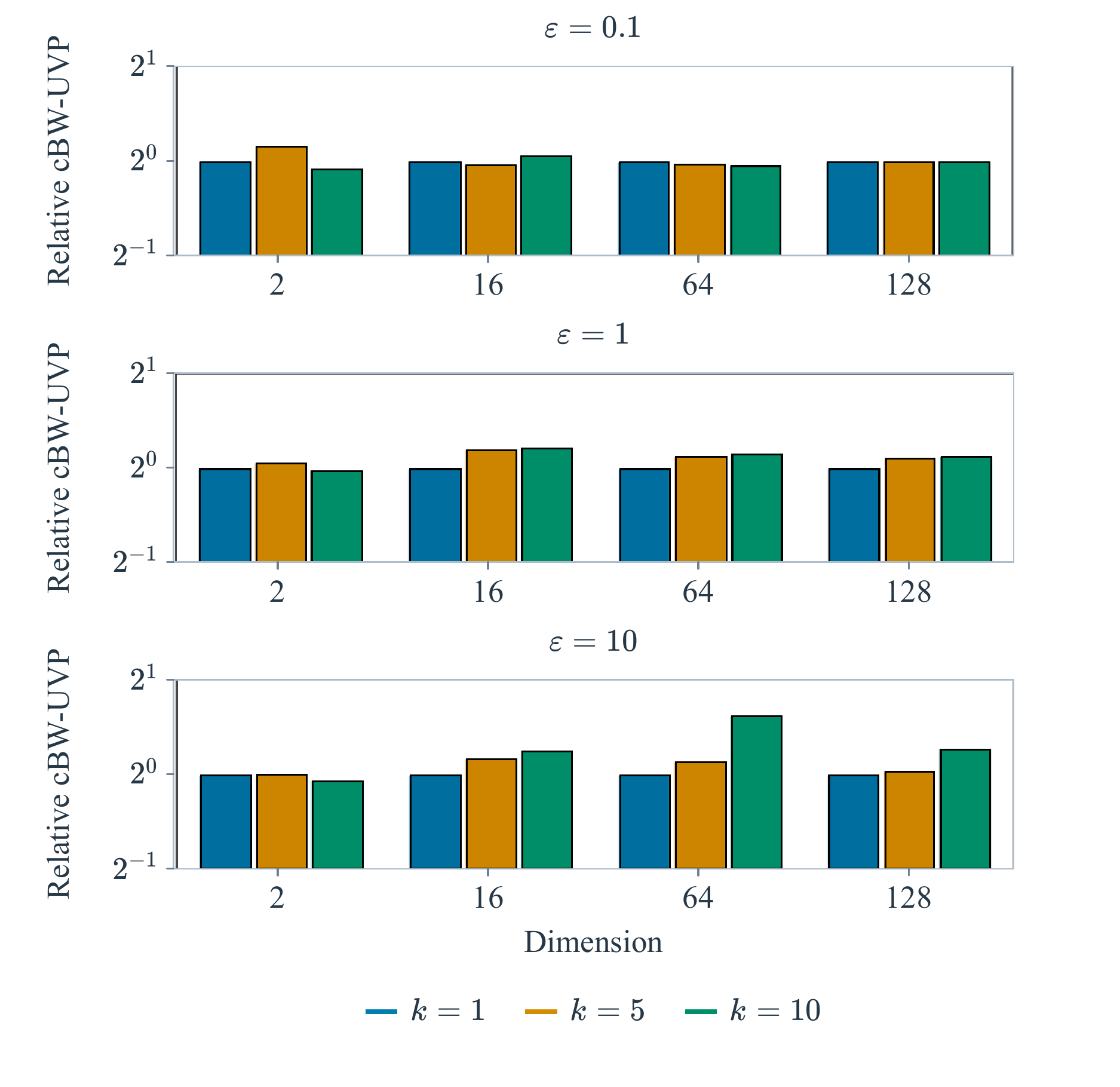}
\caption{\textbf{Sampling several targets for each conditioning input.} On the Gaussian-mixture EOT benchmark, GENOT is trained with $k=1,5,10$ target draws per source point and an additional optimal coupling between the corresponding noise and target draws. Panels vary the entropy strength $\varepsilon$; groups on the horizontal axis vary the dimension. The vertical axis reports conditional Bures--Wasserstein error relative to the standard $k=1$ configuration, so values below $1$ indicate an improvement and values above $1$ a deterioration. The conditional error compares Gaussian approximations of the learned and reference conditionals. Increasing $k$ does not consistently improve this benchmark; Algorithm~\ref{alg:genot_long} gives the sampling procedure.}
\label{fig:cont_eot_benchmark_k_noise_per_x}
\end{figure}

\paragraph{Ablation study of GENOT}
A natural way to extend the GENOT algorithm is to sample $k>1$ instances from the conditional distribution. Alg.~\ref{alg:genot_long} describes this procedure in lines \ref{alg:genot_long_k_start} to \ref{alg:genot_long_k_end}, resulting only in an additional sum in the loss in line \ref{alg:genot_long_loss}. As for each condition $X_i$ we then have multiple samples $\{Z_{i_l}\}_{l=1}^k$ and $\{Y_{i_l}\}_{l=1}^k$(in the unbalanced case $k$ depends on $i$), we can then couple the noise samples with the samples from the conditional distribution using a discrete Sinkhorn solver (note that the noise and the conditional distribution always live in the same space). This corresponds to using the approach introduced in \citet{tong2023conditional,pooladian2023multisample} for each single conditional generator $T_\theta(\cdot|\*x)$. We study this natural extension of the GENOT model in Fig~\ref{fig:cont_eot_benchmark_k_noise_per_x}. While in a few cases this extensions helps, in the majority of experiments using $k>1$ decreases the performance.

\paragraph{GENOT for trajectory inference}\label{par:app_uncertainty_pancreas}

Discrete optimal transport is an established method for trajectory inference in single-cell genomics \citep{schiebinger2019optimal}. 
Due to the ever increasing size of these datasets \citep{haniffa2021roadmap}, neural OT solvers are of particular interest and deterministic Monge map estimators have been successfully applied to millions of cells \citep{he2023integrated}.

Obtaining samples from the conditional distribution allows for an assessment of the uncertainty of the trajectory of a cell. We use the metric $\operatorname{Var}_{Y \sim \pi_\theta(\cdot | \mathbf{x})}[\mathrm{cos}\text{-}\mathrm{sim}(Y, \mathbb{E}_{Y \sim \pi_\theta(\cdot | \mathbf{x})}[Y])]$ suggested in \citet{gayoso2022deep} for generative RNA velocity models (Section~\ref{app:metrics_general}). Therefore, we use 30 samples from the conditional distribution.

Fig.~\ref{fig:pancreas_uncertainty_suppl} visualizes the pancreatic endocrinogenesis dataset (\ref{app:datasets_pancreas}) according to source (embryonic day 14.5) and target distribution (15.5) as well as according to cell type. To quantitatively confirm the visual results from Fig.~\ref{fig:genot-pancreas-uncertainty}, we aggregate the uncertainty to cell type level. Indeed, we observe a higher uncertainty in cells which have not committed to a certain lineage (Ngn3 low, Ngn3 High early, Ngn3 High late), while more mature cell types indicate lower variances.

\begin{figure}[!htbp]
\centering
\includegraphics[width=\linewidth]{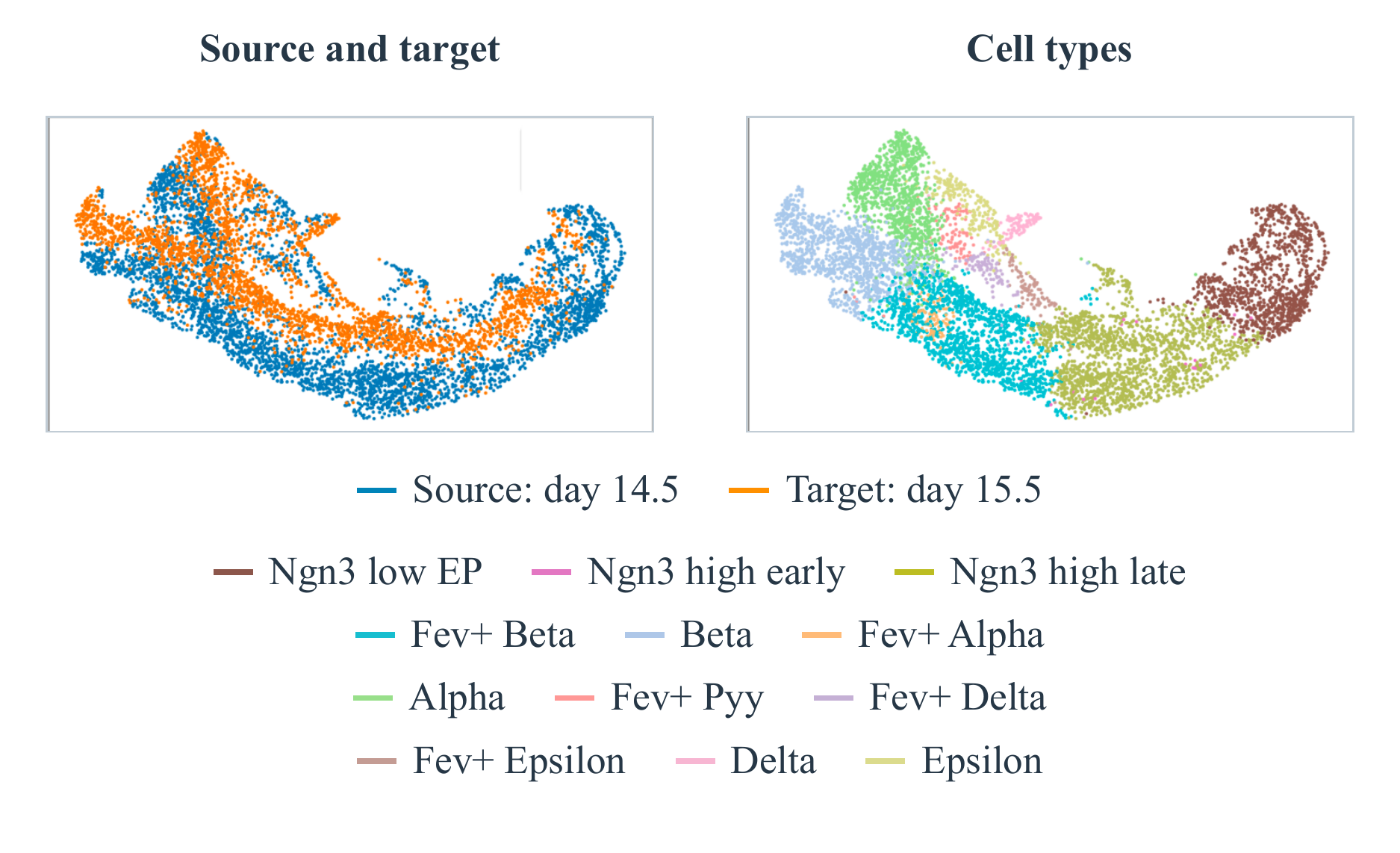}
\caption{\textbf{Developmental state in the mouse pancreas.} Left: source cells at embryonic day 14.5 and target cells at day 15.5, jointly embedded in UMAP coordinates. Right: the same cells colored by their annotated type. The shared coordinates place early endocrine progenitors and mature populations along the observed developmental branches. The key identifies the populations used for the uncertainty comparison on the following page.}
\label{fig:pancreas_uncertainty_suppl}
\end{figure}

\begin{figure}[!htbp]
\ContinuedFloat
\centering
\includegraphics[width=\linewidth]{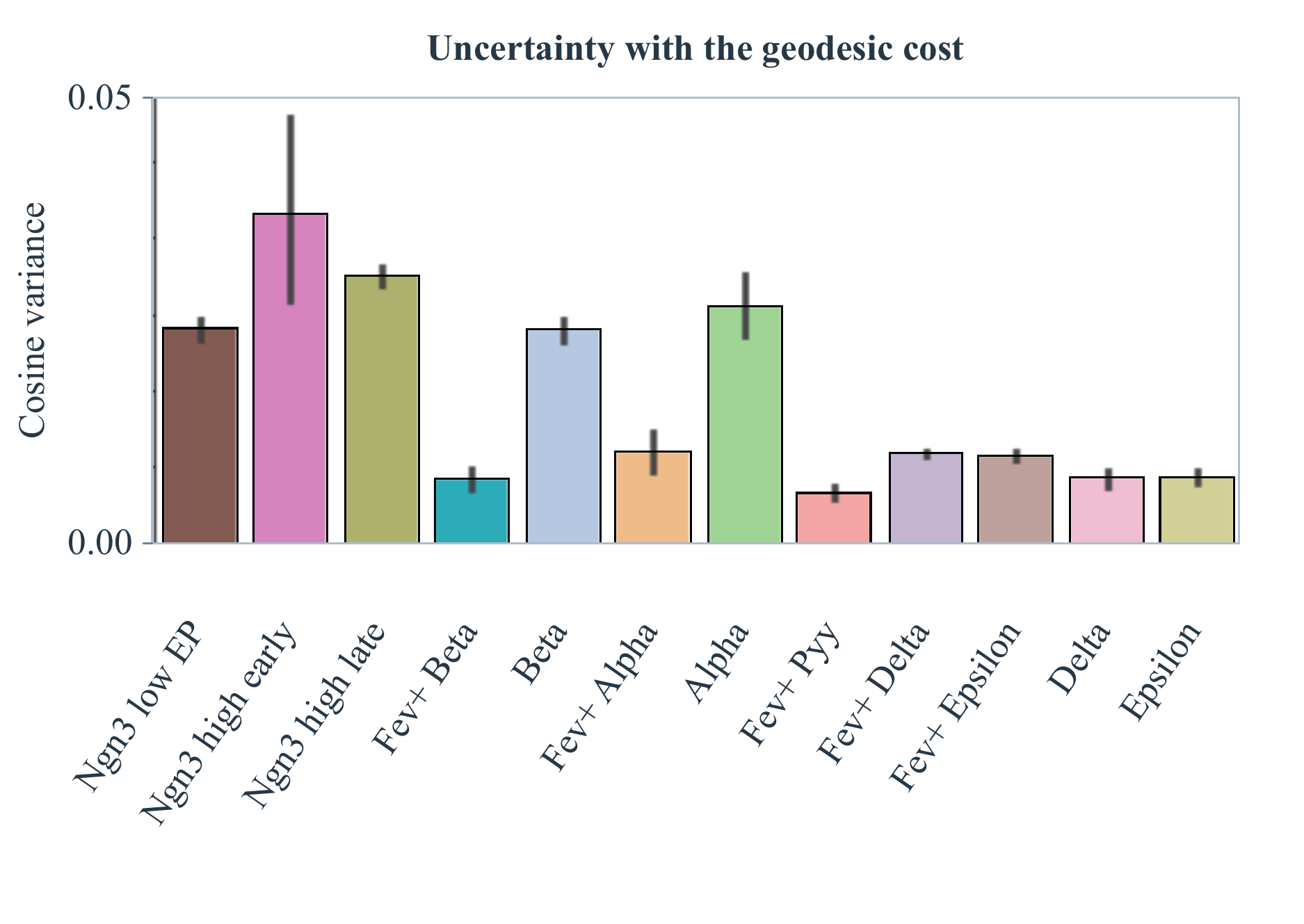}
\caption[]{\textbf{Predictive uncertainty by pancreatic cell type.} GENOT predicts target cells at embryonic day 15.5 from source cells at day 14.5 using the geodesic transport cost. For each source cell, uncertainty is the variance of the cosine similarity between 30 generated conditional samples and their conditional mean. The plot summarizes these values within each annotated source population. Larger values indicate more variable predicted outcomes. Early Ngn3 populations show greater uncertainty than mature populations, complementing the cell-level view in Figure~\ref{fig:genot-pancreas-uncertainty}.}
\label{fig:pancreas_uncertainty_suppl-part-2}
\end{figure}

\begin{figure}[!htbp]
\centering
\includegraphics[width=\linewidth]{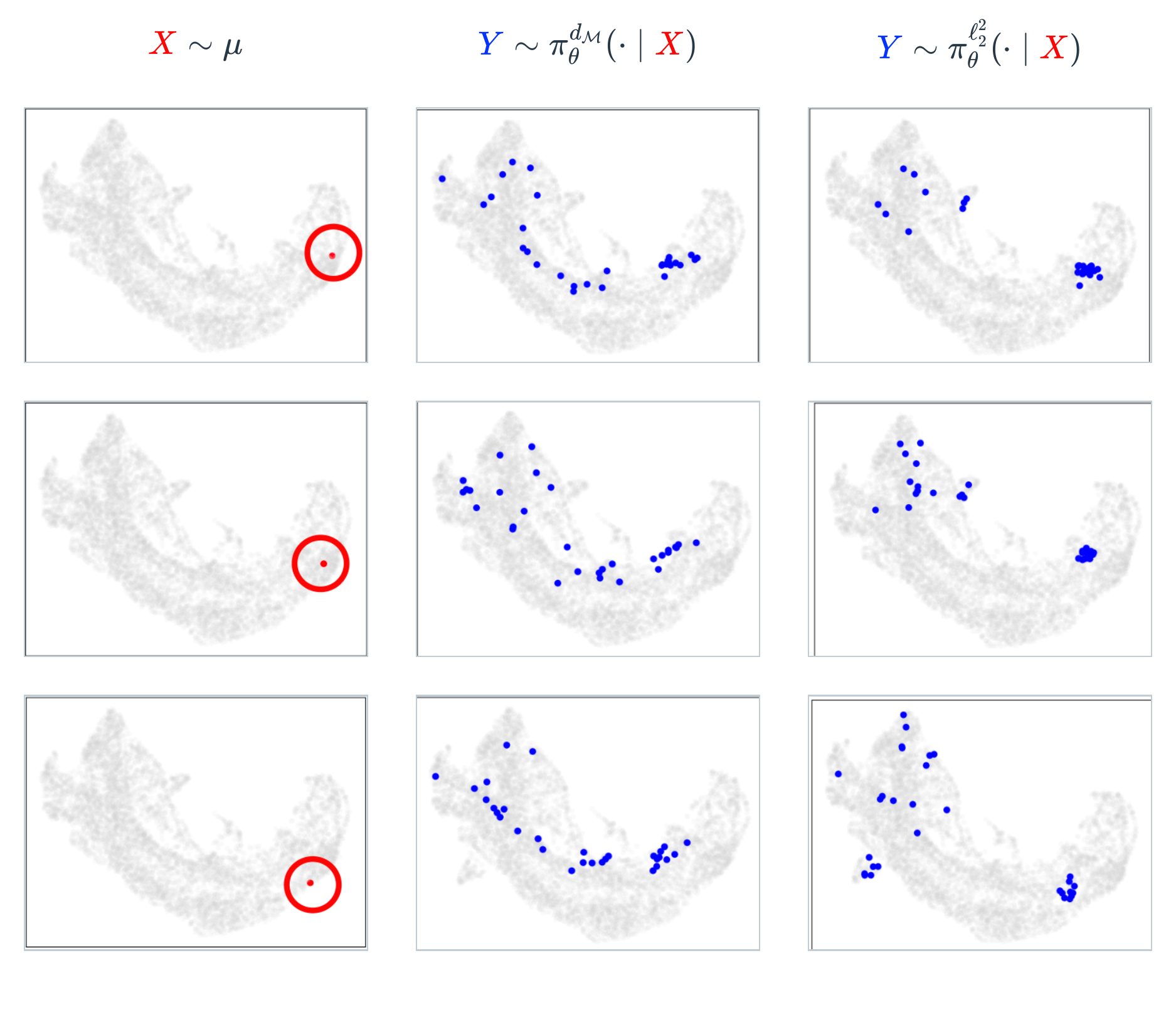}
\caption{\textbf{Cost-dependent conditional predictions of pancreatic cell fates.} GENOT transports cells from embryonic day 14.5 to day 15.5 with either a geodesic cost or the squared Euclidean cost, using $\varepsilon=0.01$. Each row starts with a selected Ngn3 Low EP source cell, followed by 30 generated conditional samples under the two costs, all shown in UMAP coordinates. The highlighted samples show how the cost changes the plausible destinations of the same conditioning cell.}
\label{fig:pancreas_transitions}
\end{figure}

\begin{figure}[!htbp]
\ContinuedFloat
\centering
\includegraphics[width=\linewidth]{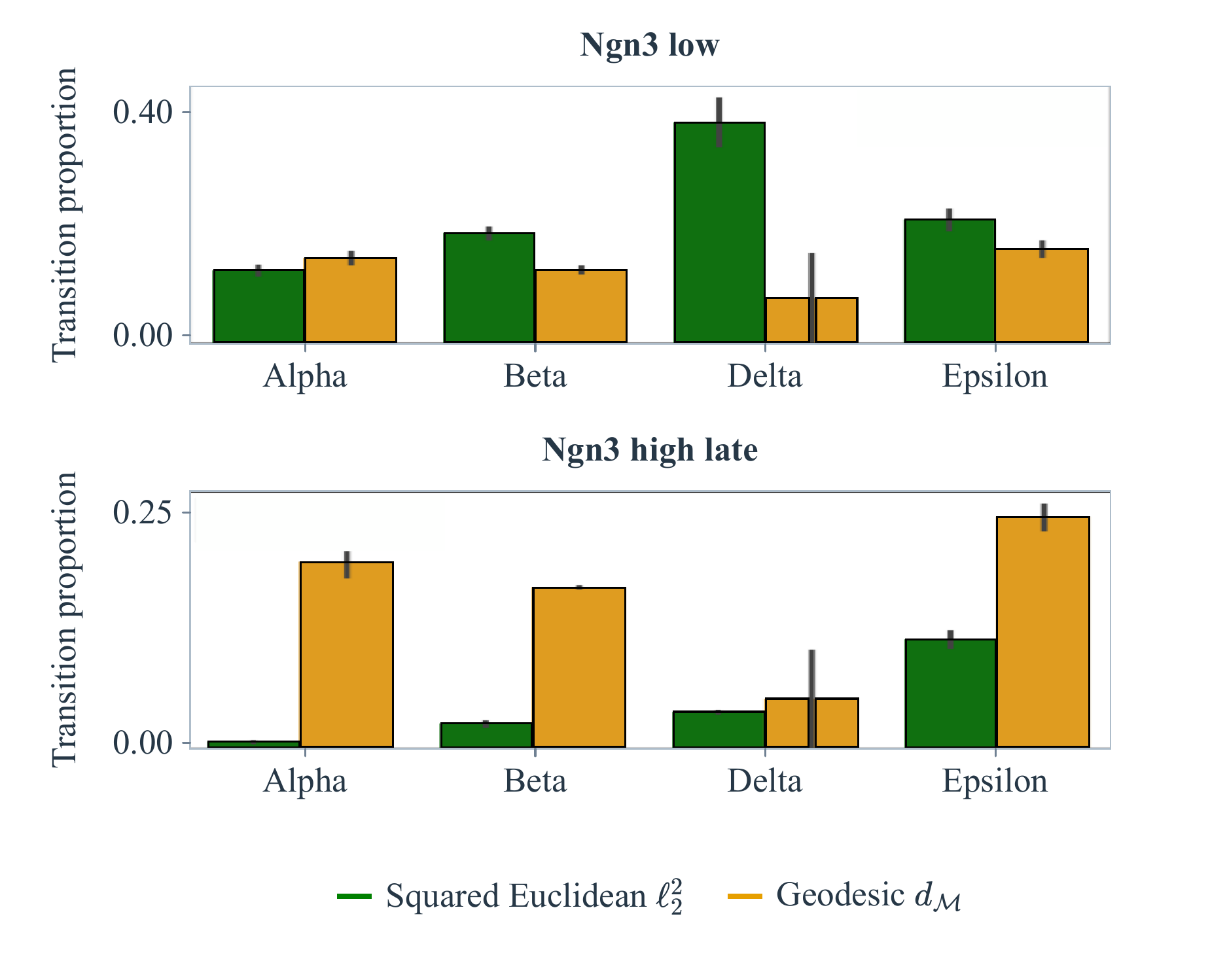}
\caption[]{\textbf{Cost-dependent pancreatic transition proportions.} For each terminal type (alpha, beta, delta, epsilon), bars report the fraction of generated cells originating from Ngn3 Low EP (top) or Ngn3 High EP (bottom). GENOT is trained with a geodesic or squared Euclidean transport cost and $\varepsilon=0.01$. Ancestor fractions are normalized within each terminal type. Bars and error bars show means and standard deviations over three runs; the preceding conditional examples show the corresponding cell-level predictions.}
\label{fig:pancreas_transitions-part-2}
\end{figure}

A cell is expected to have an uncertain trajectory when it can still develop into different cell lineages. In contrast, cells are expected to have a less uncertain trajectory when their descending population is homogeneous or they belong to a terminal cell state, and hence have committed to a certain lineage.

GENOT produces meaningful uncertainty assessments as can be seen from Fig.~\ref{fig:genot-pancreas-uncertainty} and Fig.~\ref{fig:pancreas_uncertainty_suppl-part-2}. Indeed, the Ngn3 low EP population and the Ngn3 high EP populations have a higher uncertainty than later cell types. The uncertainty is particularly high for Ngn3 high EP late cells, a state where cells commit to a fate towards alpha, beta, delta, or epsilon cells \citep{bastidas2019comprehensive}.

We now focus on the conditional distributions of cells from the Ngn3 low population, i.e. the least mature cell population in the dataset. Fig. \ref{fig:pancreas_transitions} shows more examples of selecting one Ngn3 low cell and generating 30 samples from its conditional distribution as displayed in Fig~\ref{fig:uncertainty_pancreas}. It is important to note that the UMAP has to be recomputed to include the generated samples and hence the UMAPs change slightly. The three instances in Fig.\ref{fig:pancreas_transitions} support the hypothesis that the conditional distribution follows the data manifold when using the geodesic cost (here we assume that the UMAP represents the manifold well). In contrast, choosing the squared Euclidean distance results in samples of the conditional distribution being either very close on the UMAP or very far away, while the intermediate stage (i.e. Ngn3 High late) is skipped. Biologically, this result is not plausible as all cells are known to evolve from Ngn3 Low EP cells to Ngn3 High EP cells, before they finally commit to a lineage (towards alpha, beta, delta, or epsilon cells). It is important to note that both GENOT models are trained with the same entropy regularization parameter $\varepsilon=0.01$.

Based on the examples, we hence hypothesize that when using the squared Euclidean cost, generated cells in the terminal cell states (alpha, beta, delta, epsilon) are much more likely to be derived from Ngn3 low EP cells than Ngn3 High EP cells (in the following we focus on Ngn3 High Late cells and neglect Ngn3 High EP early cells as their number is very low, see Fig.\ref{fig:pancreas_uncertainty_suppl}). As outlined above, this is biologically not plausible. The impression conveyed by the UMAP plots are confirmed numerically on the quantitative panels of Fig.~\ref{fig:pancreas_transitions}. For each generated cell, we compute its nearest neighbor in the target distribution, and this way assign it a label (cell type), see Section~\ref{app:metrics_single_cell}. We then obtain a cell type to cell type transition matrix, which we column-normalise (with columns containing the cell types of the generated cells), such that for each cell type, we obtain the distribution of ancestor cell types. Figure \ref{fig:pancreas_transitions} shows that for the Euclidean cost, around $30\%$ of all delta cells are derived from Ngn3 Low EP cells, while only $5\%$ are derived from Ngn3 High EP cells. In contrast, the proportion of progenitors in Ngn3 low EP cells and Ngn3 high EP cells when using the geodesic cost is much more comparable. Similar results can be observed for alpha, beta, and epsilon cells.

\paragraph{1d simulated data}\label{app:exp_1d_simulated}

\begin{figure}[!htbp]
\centering
\includegraphics[width=\linewidth]{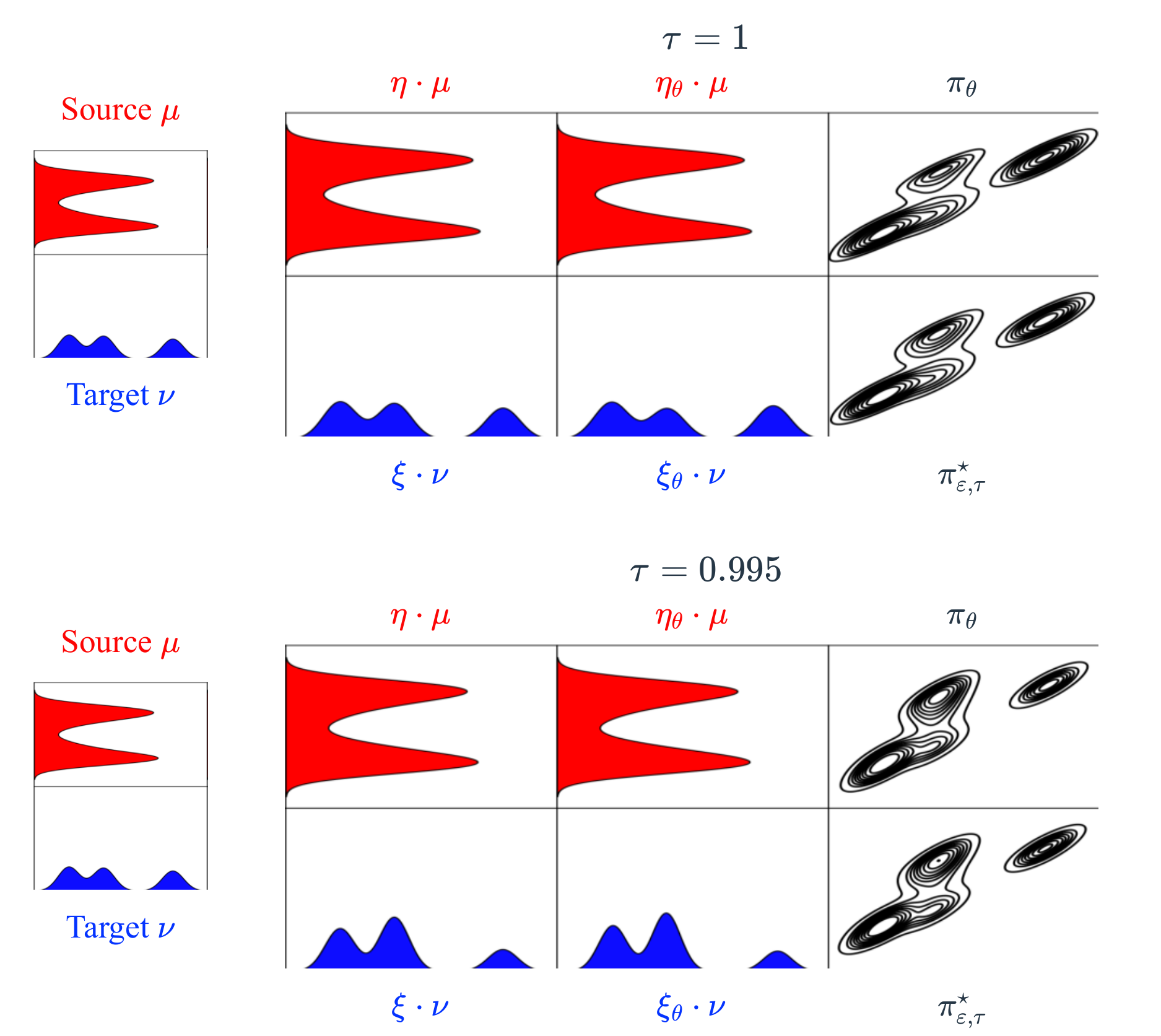}
\caption{\textbf{Mass reweighting in one-dimensional unbalanced EOT.} The left-hand plots show the original Gaussian-mixture source $\mu$ (red) and target $\nu$ (blue). Each row fixes $\varepsilon=0.05$ and a common marginal-relaxation parameter $\tau=\tau_1=\tau_2$. Within a row, the first two columns compare reference reweighted marginals with the marginals learned by U-GENOT; the last column compares the learned joint density (top) with the reference joint density (bottom). The reference is obtained with a discrete entropic OT solver and kernel density estimation. Decreasing $\tau$ from the balanced value $1$ allows stronger mass changes; at $\tau=0.97$, one target mode is effectively discarded.}
\label{fig:1d_simulated_unbalanced_big}
\end{figure}

\begin{figure}[!htbp]
\ContinuedFloat
\centering
\includegraphics[width=\linewidth]{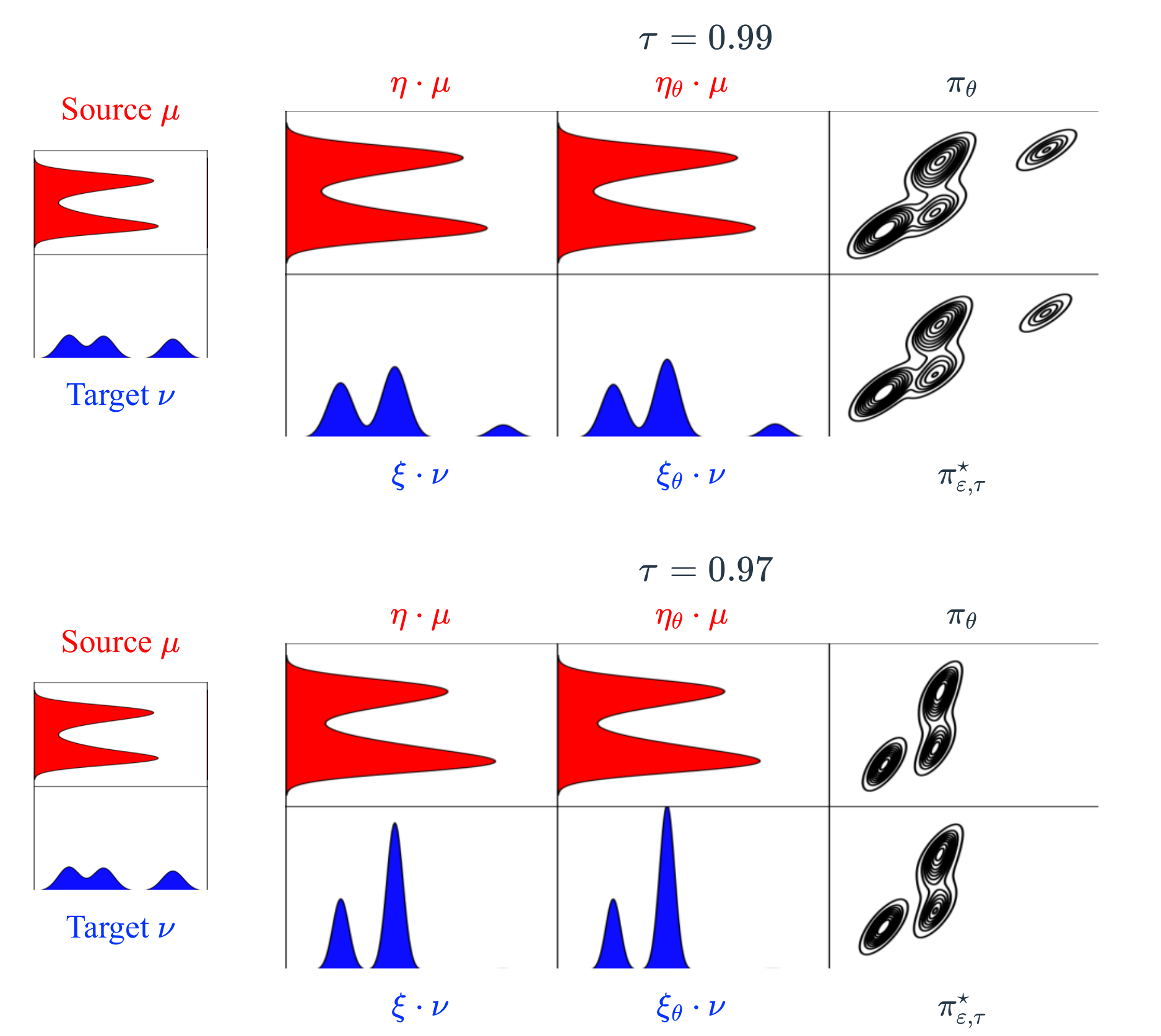}
\caption[]{\textbf{Mass reweighting in one-dimensional unbalanced EOT.} The left-hand plots show the original Gaussian-mixture source $\mu$ (red) and target $\nu$ (blue). Each row fixes $\varepsilon=0.05$ and a common marginal-relaxation parameter $\tau=\tau_1=\tau_2$. Within a row, the first two columns compare reference reweighted marginals with the marginals learned by U-GENOT; the last column compares the learned joint density (top) with the reference joint density (bottom). The reference is obtained with a discrete entropic OT solver and kernel density estimation. Decreasing $\tau$ from the balanced value $1$ allows stronger mass changes; at $\tau=0.97$, one target mode is effectively discarded.}
\label{fig:1d_simulated_unbalanced_big-part-2}
\end{figure}

Figure \ref{fig:1d_simulated_unbalanced_big} visualizes the influence of $\tau$ on a simple setting between mixtures of Gaussians. While $\tau = 1.0$ corresponds to the fully balanced case, setting $\tau=0.97$ results in a complete discardment of one mode in the target distribution. The ground truth is computed with a discrete entropy-regularized OT solver \citep{cuturi2022optimal}, with kernel density estimation to create the plot. This figure is meant to visualize the task, while in the following, we assess the results quantitatively.

\begin{figure}[!htbp]
\centering
\includegraphics[width=\linewidth]{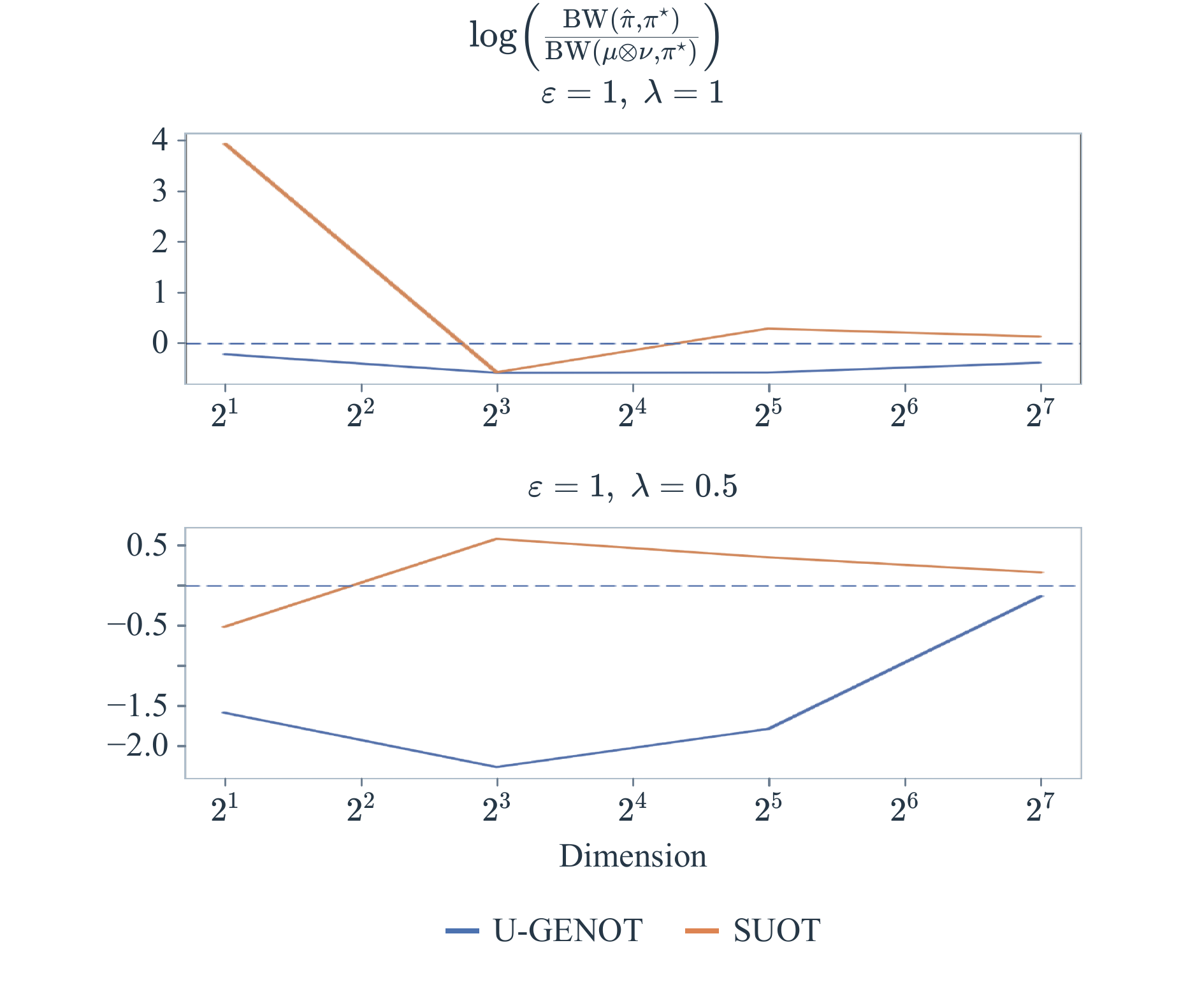}
\caption{\textbf{Unbalanced entropic transport between Gaussian distributions.} U-GENOT (blue) is compared with scalable unbalanced OT (SUOT, orange) across dimensions $d=2,8,32,128$, using the analytical Gaussian reference of \citet{janati2020entropic}. The four panels combine entropy strengths $\varepsilon=1$ and $0.1$ with marginal-penalty weights $\lambda=1$ and $0.5$. The vertical axis is the logarithm of the Bures--Wasserstein discrepancy from the reference coupling, normalized by the discrepancy of the independent coupling $\mu\otimes\nu$. The dashed zero line is therefore the independent-coupling baseline; negative values improve on it, and lower values are better. This evaluates the joint transport distribution.}
\label{fig:unbalanced_eot}
\end{figure}

\begin{figure}[!htbp]
\ContinuedFloat
\centering
\includegraphics[width=\linewidth]{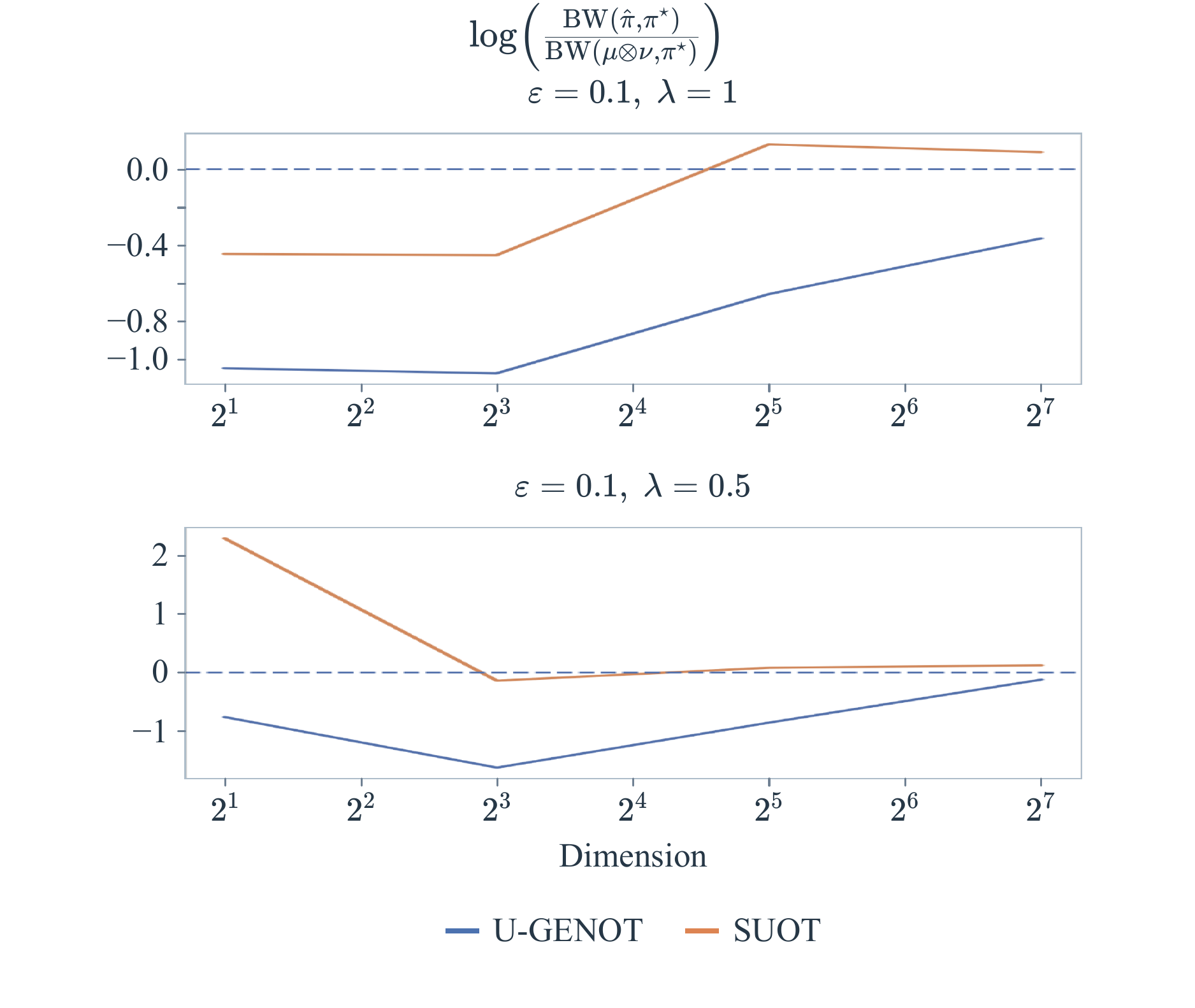}
\caption[]{\textbf{Unbalanced entropic transport between Gaussian distributions.} U-GENOT (blue) is compared with scalable unbalanced OT (SUOT, orange) across dimensions $d=2,8,32,128$, using the analytical Gaussian reference of \citet{janati2020entropic}. The four panels combine entropy strengths $\varepsilon=1$ and $0.1$ with marginal-penalty weights $\lambda=1$ and $0.5$. The vertical axis is the logarithm of the Bures--Wasserstein discrepancy from the reference coupling, normalized by the discrepancy of the independent coupling $\mu\otimes\nu$. The dashed zero line is therefore the independent-coupling baseline; negative values improve on it, and lower values are better. This evaluates the joint transport distribution.}
\label{fig:unbalanced_eot-part-2}
\end{figure}

\paragraph{Benchmark of U-GENOT between Gaussian distributions}\label{app:ugenot_eot_linear}
Therefore, we leverage the closed-form solutions of the unbalanced EOT coupling between Gaussian distributions for the squared Euclidean cost \citep{janati2020entropic}. We follow the data generation process described by \citet{janati2020entropic}, and evaluate the results for different entropy-regularisation parameters $\varepsilon$ and different unbalancedness parameters $\lambda=\frac{\varepsilon \tau}{1-\tau}$, and across different dimensions. 

\citet{yang2018scalable} propose a method (scalable unbalanced optimal transport, SUOT) to learn unbalanced EOT plans, but their implementation only supports unbalanced deterministic Monge maps. We visualize the results in Fig.\ref{fig:unbalanced_eot}. Besides the simple switch to learning unbalanced EOT plans, U-GENOT was run with the same setup as in the balanced linear EOT benchmark.

\paragraph{Perturbation modeling with GENOT and U-GENOT}
For each drug, we project the single-cell RNA-seq readout of the unperturbed and perturbed cells to a 50-dimensional PCA embedding. 
Subsequently, we split the data randomly to obtain a train and test set with a ratio of 60\%/40\%. This preprocessing step holds for both the calibration score experiments and the experiments conducted with U-GENOT to assess the influence of unbalancedness to the accuracy score.

The uncertainty score for the calibration study is computed based on 30 samples from the conditional distribution, see Section~\ref{app:metrics_single_cell}.

\begin{figure}[!htbp]
\centering
\includegraphics[width=\linewidth]{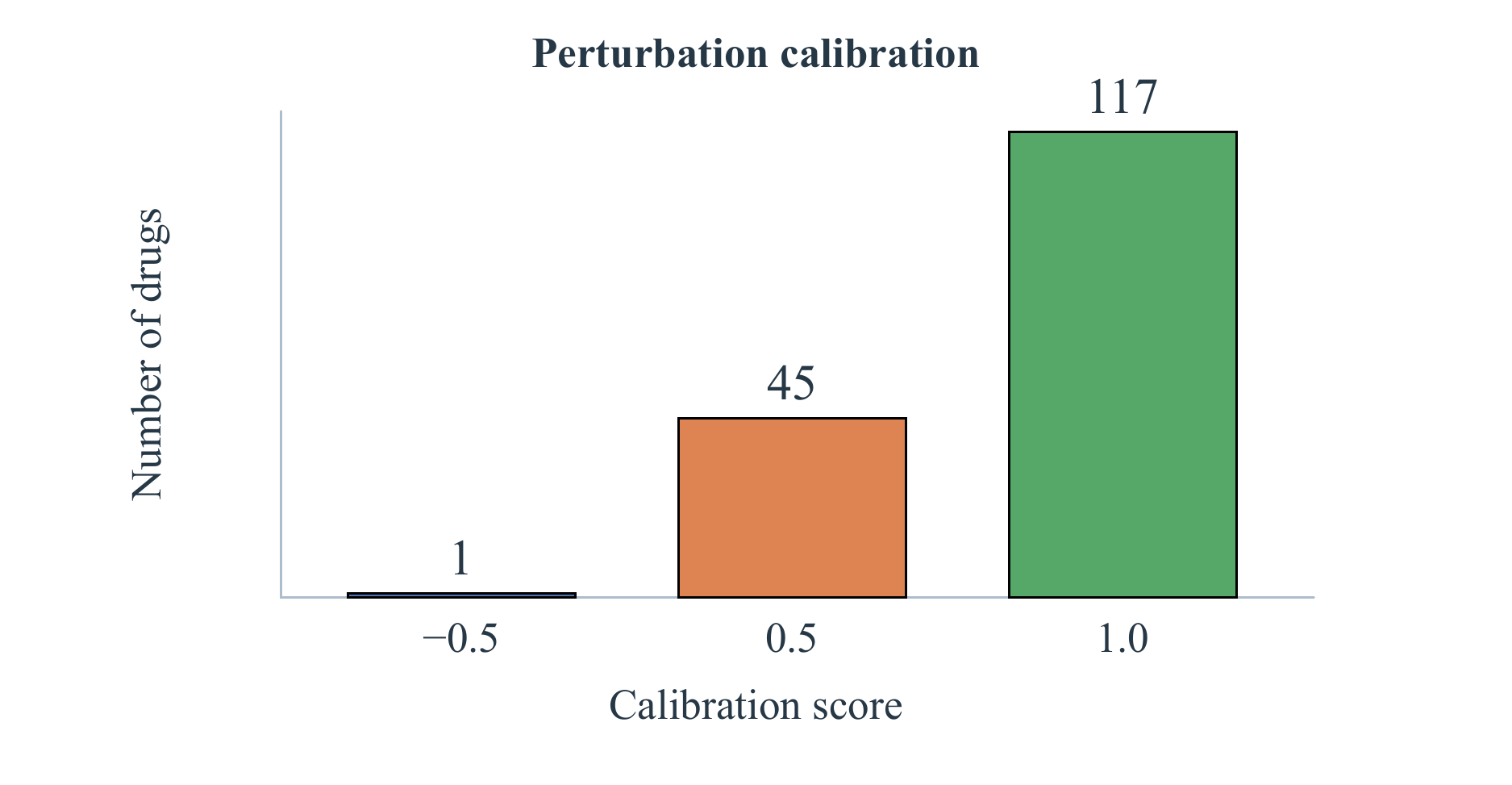}
\caption{\textbf{Does predicted uncertainty track cell-type errors?} GENOT predicts responses to 163 cancer drugs, with each drug evaluated separately on the three cell lines A549, K562, and MCF7. The histogram summarizes the Spearman rank correlation between cell-type prediction error and mean uncertainty across the three cell lines. Uncertainty is estimated from 30 conditional samples using the variance of cosine similarity to their conditional mean. A score of $1$ means that uncertainty and error have the same ordering; a negative score means that their orderings disagree. The score is $1$ for 117 drugs and negative for one. It measures rank agreement.}
\label{fig:perturbation_calibration}
\end{figure}

In Figure \ref{fig:dacinostat} and Figure \ref{fig:tanespimycin}, we visualize the influence of unbalancedness for perturbation modeling with Dacinostat and Tanespimycin, respectively. These experiments were conducted on the full dataset for visualization reasons. While the fitting property seems to be little affected by incorporating unbalancedness (population-comparison panels), the cell type clusters are better separated for U-GENOT transport plans than for GENOT transport plans.

\begin{figure}[!htbp]
\centering
\includegraphics[width=\linewidth]{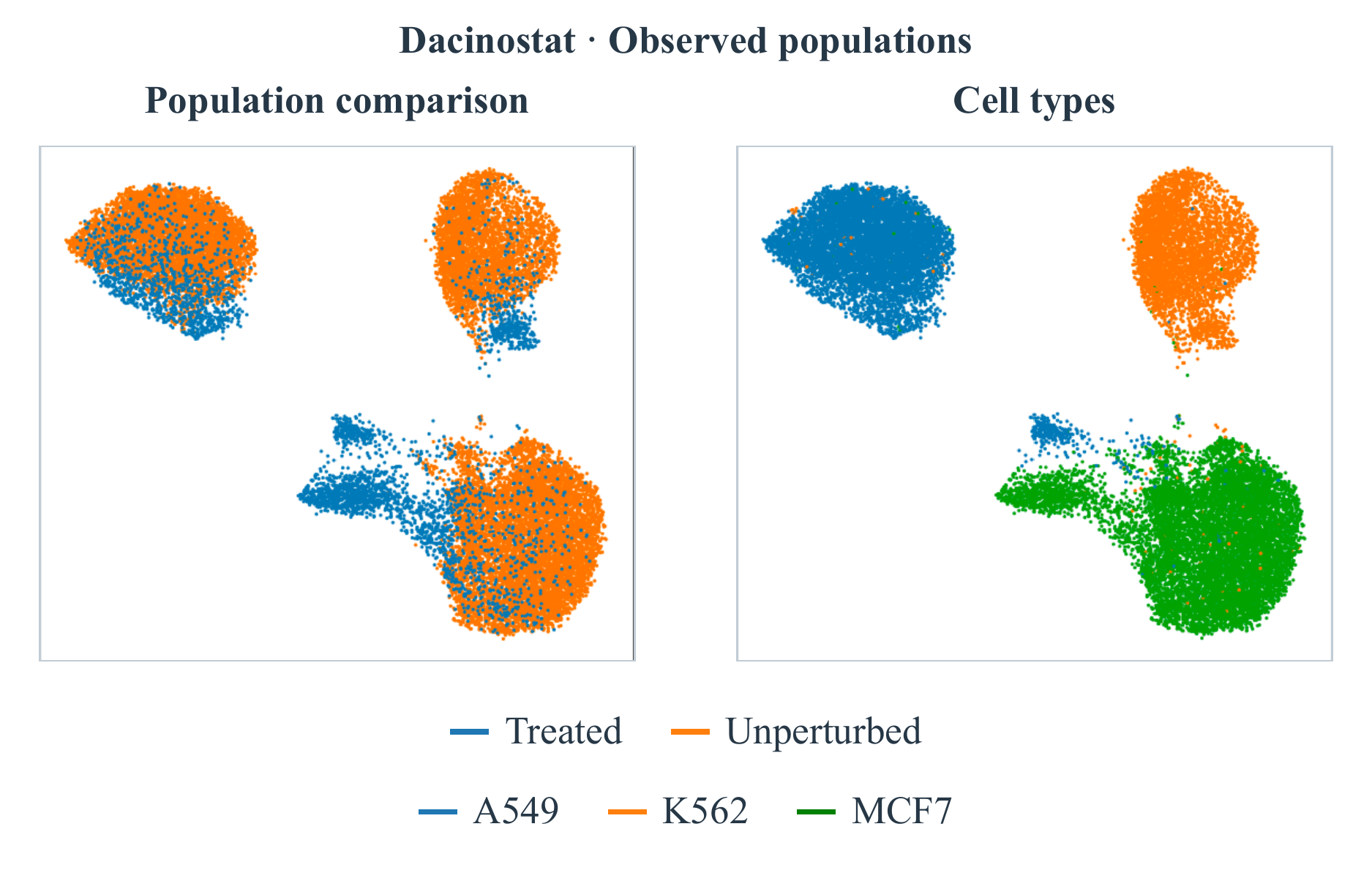}
\caption{\textbf{Observed Dacinostat perturbation data.} UMAP projections show unperturbed source and drug-treated target cells. The left view distinguishes sample origin, and the right view shows cell types. Both views use the same expression profiles and coordinates. The populations provide the reference for the balanced and unbalanced transport predictions on the following pages; changes in cluster proportions motivate marginal relaxation.}
\label{fig:dacinostat}
\end{figure}

\begin{figure}[!htbp]
\ContinuedFloat
\centering
\includegraphics[width=\linewidth]{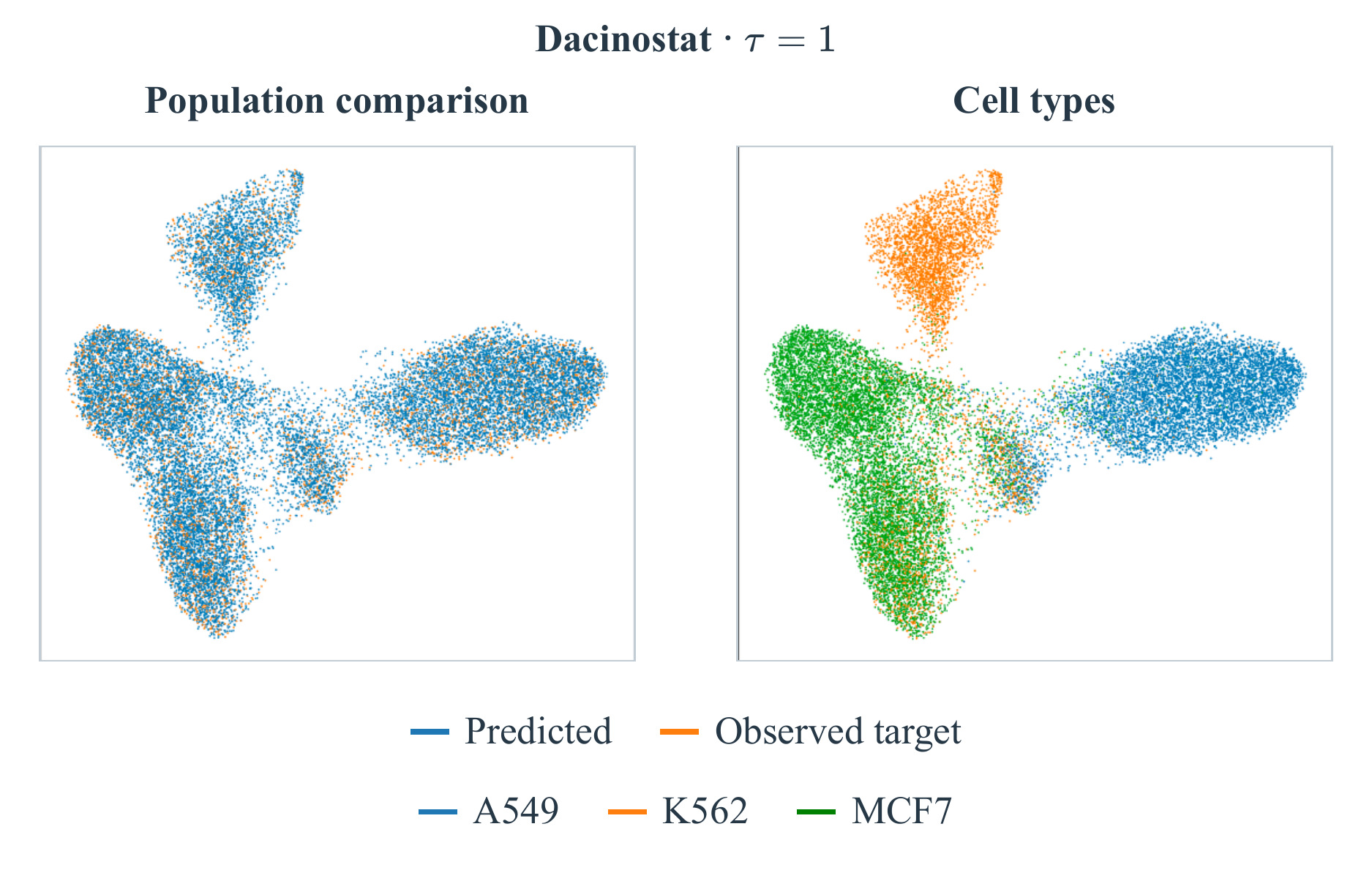}
\caption[]{\textbf{Balanced prediction of Dacinostat response.} The left UMAP jointly embeds observed targets and GENOT predictions. The right view colors generated cells by the type of their source cell. Mixing of observed and generated samples assesses marginal fit, while agreement of cell-type clusters assesses whether the learned transport preserves cell identity. Cell colors are shared with the observed-data panel.}
\label{fig:dacinostat-part-2}
\end{figure}

\begin{figure}[!htbp]
\ContinuedFloat
\centering
\includegraphics[width=\linewidth]{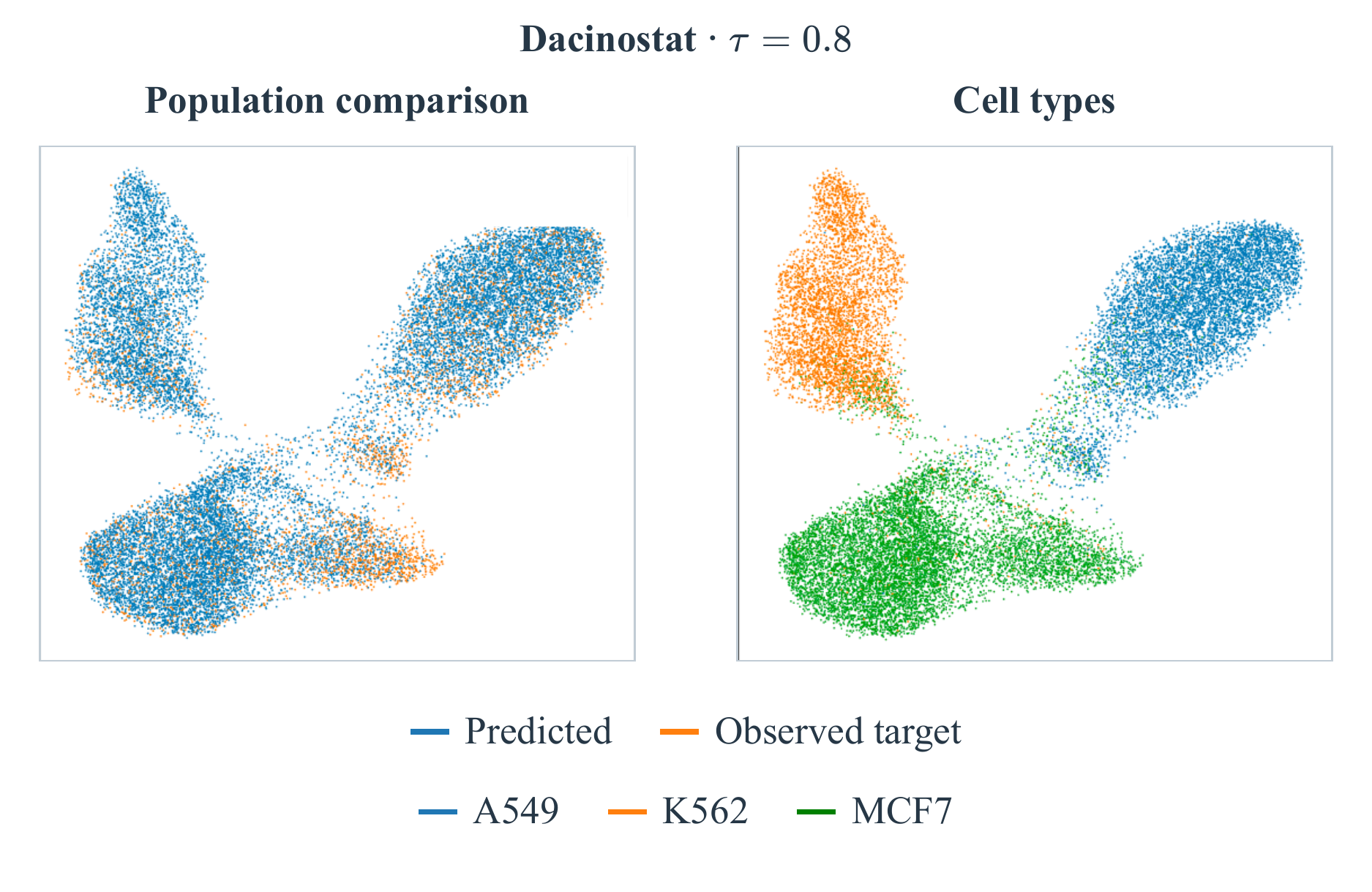}
\caption[]{\textbf{Unbalanced prediction of Dacinostat response.} The left UMAP jointly embeds observed targets and U-GENOT with $\tau_1=\tau_2=0.8$ predictions. The right view colors generated cells by the type of their source cell. Mixing of observed and generated samples assesses marginal fit, while agreement of cell-type clusters assesses whether the learned transport preserves cell identity. Cell colors are shared with the observed-data panel.}
\label{fig:dacinostat-part-3}
\end{figure}

\begin{figure}[!htbp]
\centering
\includegraphics[width=\linewidth]{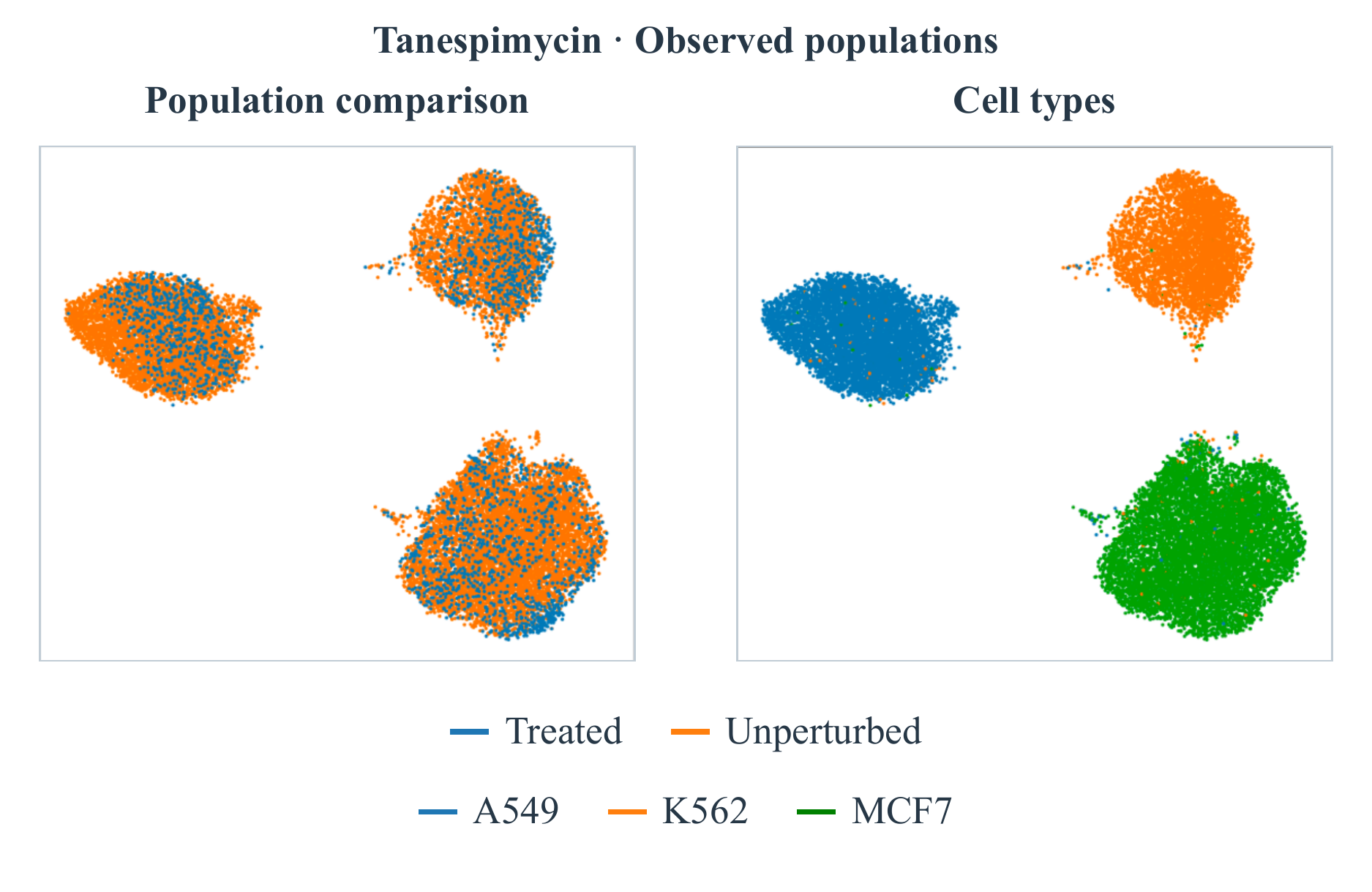}
\caption{\textbf{Observed Tanespimycin perturbation data.} UMAP projections show unperturbed source and drug-treated target cells. The left view distinguishes sample origin, and the right view shows cell types. Both views use the same expression profiles and coordinates. The populations provide the reference for the balanced and unbalanced transport predictions on the following pages; changes in cluster proportions motivate marginal relaxation.}
\label{fig:tanespimycin}
\end{figure}

\begin{figure}[!htbp]
\ContinuedFloat
\centering
\includegraphics[width=\linewidth]{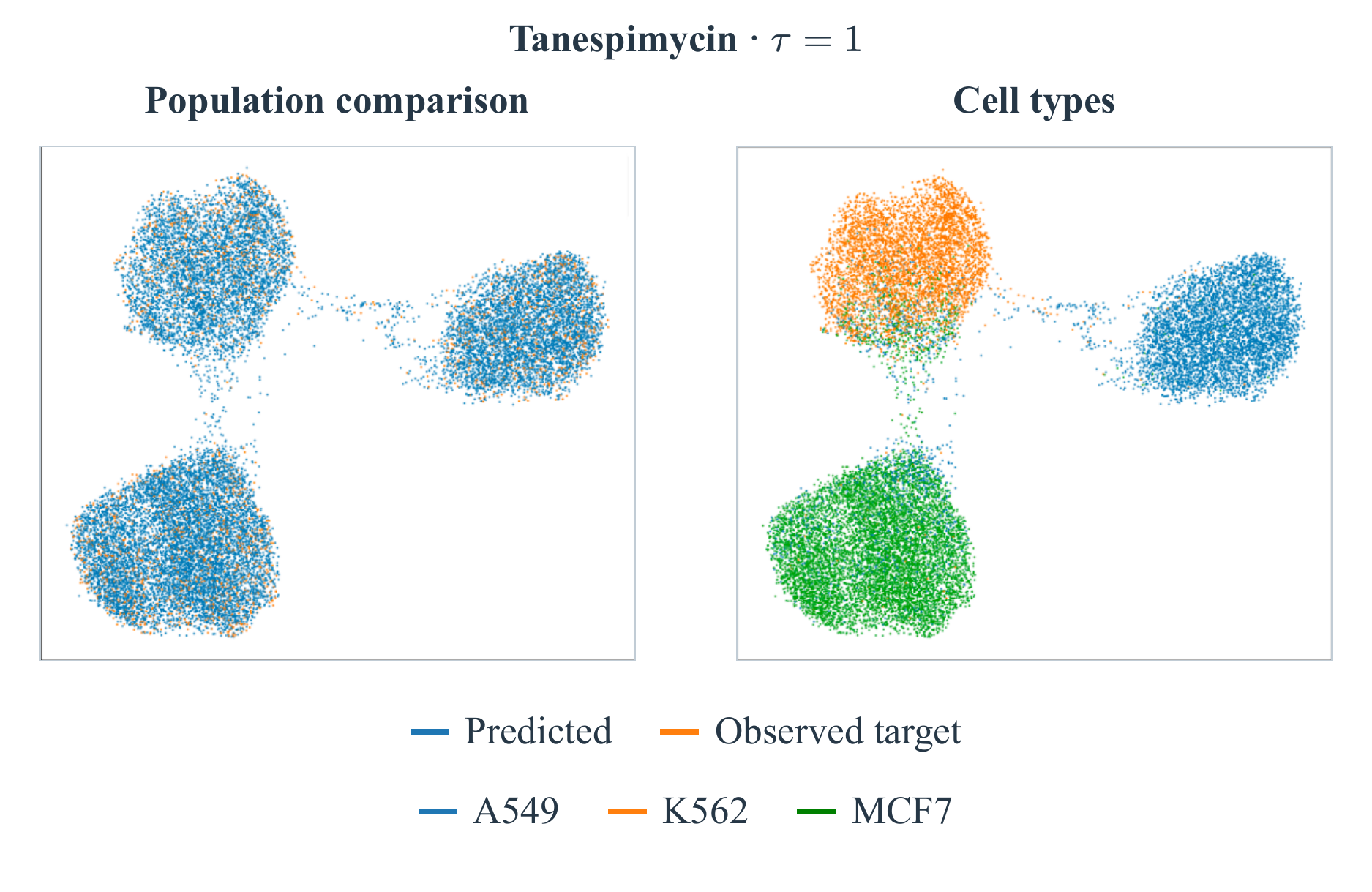}
\caption[]{\textbf{Balanced prediction of Tanespimycin response.} The left UMAP jointly embeds observed targets and GENOT predictions. The right view colors generated cells by the type of their source cell. Mixing of observed and generated samples assesses marginal fit, while agreement of cell-type clusters assesses whether the learned transport preserves cell identity. Cell colors are shared with the observed-data panel.}
\label{fig:tanespimycin-part-2}
\end{figure}

\begin{figure}[!htbp]
\ContinuedFloat
\centering
\includegraphics[width=\linewidth]{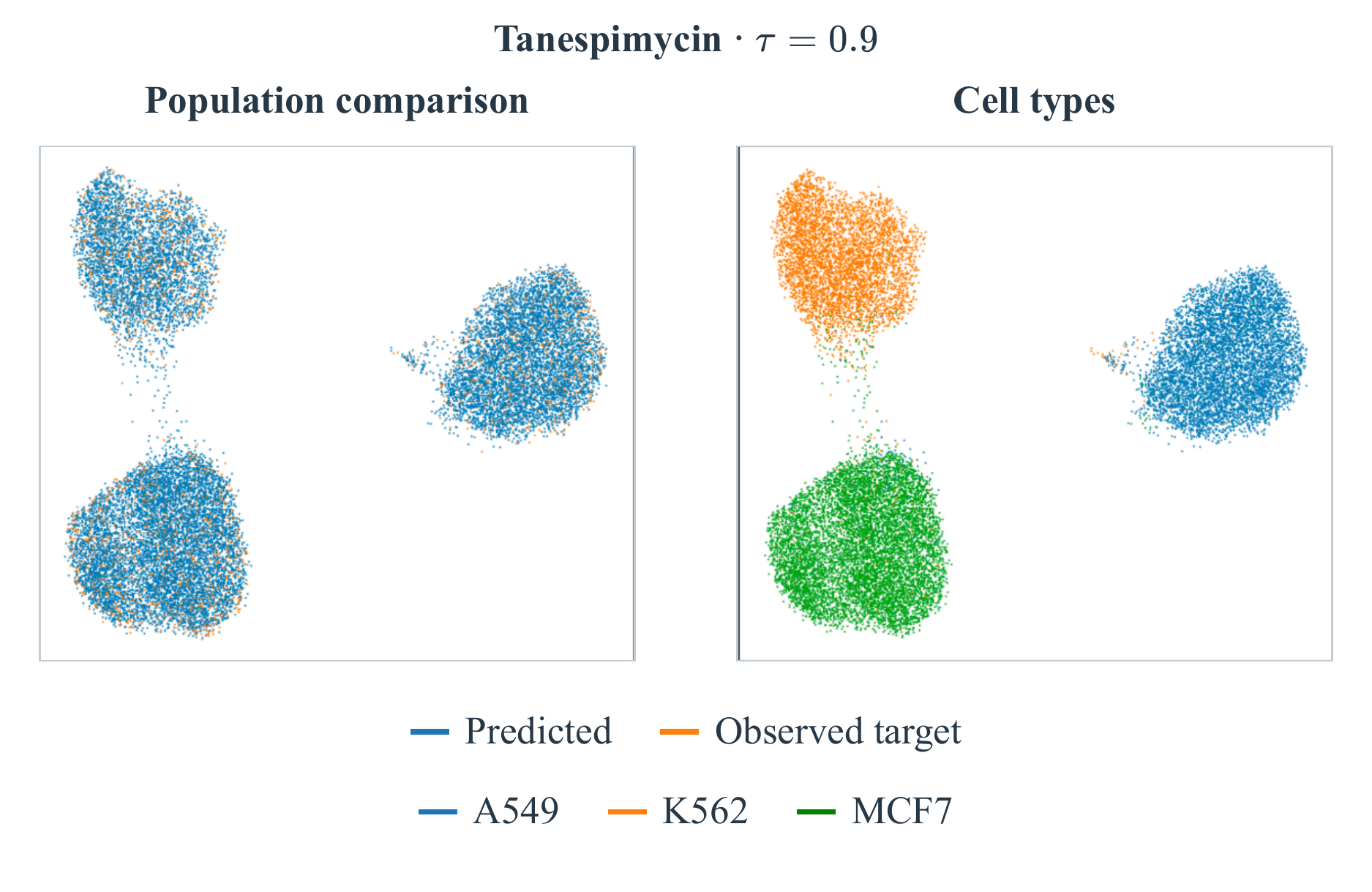}
\caption[]{\textbf{Unbalanced prediction of Tanespimycin response.} The left UMAP jointly embeds observed targets and U-GENOT with $\tau_1=\tau_2=0.9$ predictions. The right view colors generated cells by the type of their source cell. Mixing of observed and generated samples assesses marginal fit, while agreement of cell-type clusters assesses whether the learned transport preserves cell identity. Cell colors are shared with the observed-data panel.}
\label{fig:tanespimycin-part-3}
\end{figure}

\FloatBarrier
\subsection{GW and fused-GW couplings: geometry and shared features}\label{app:genot_quadratic}
\begin{figure}[!htbp]
\centering
\includegraphics[width=\linewidth]{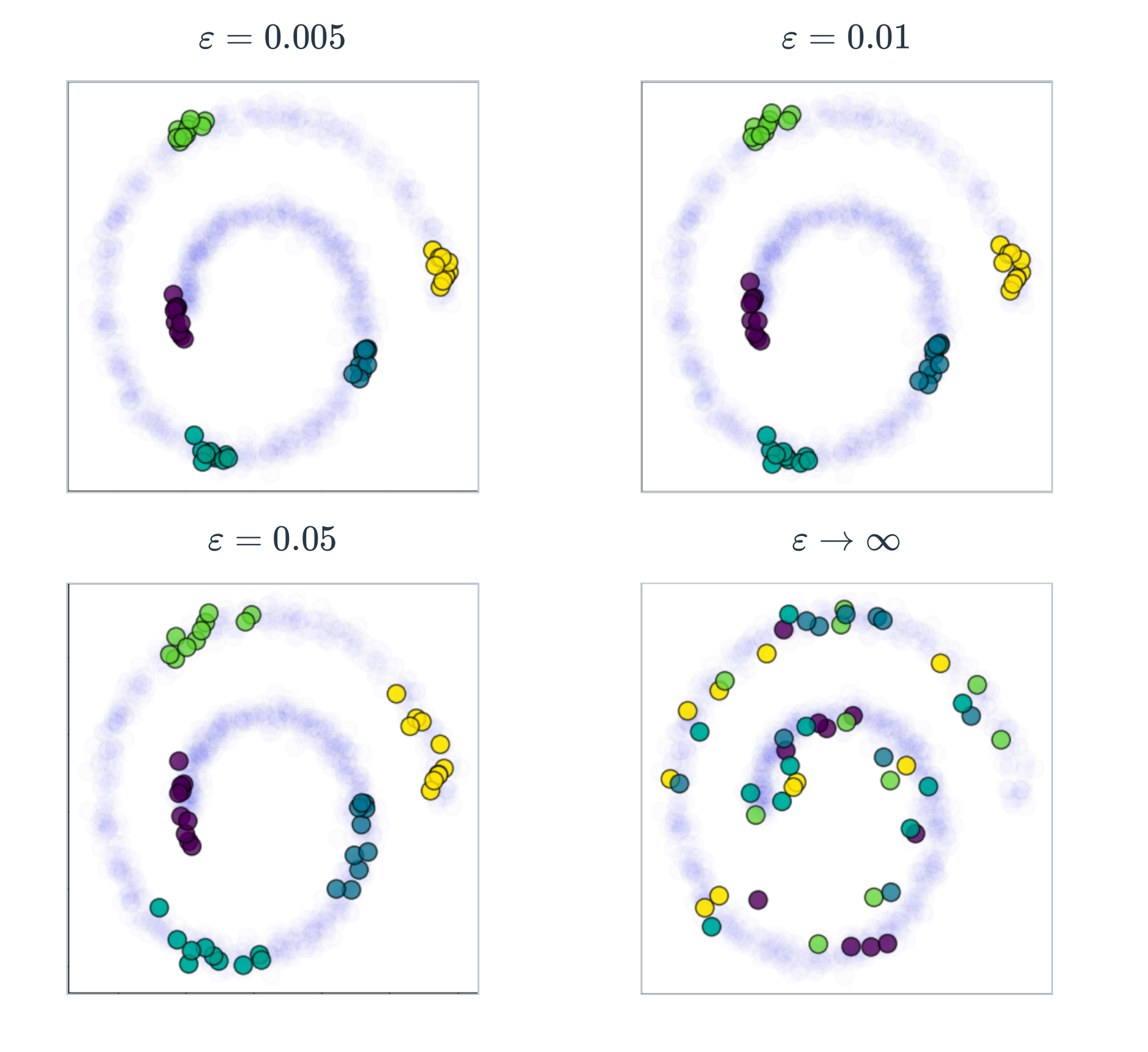}
\caption{\textbf{Entropy controls the spread of conditional destinations.} GENOT maps a three-dimensional Swiss-roll distribution to a two-dimensional spiral by learning an entropic Gromov--Wasserstein coupling. Each panel shows generated samples conditional on the same selected source points, with colors identifying the conditioning point; the pale blue spiral is the target distribution. Panels compare the entropy strengths indicated above them. The lower-right panel instead uses the independent outer coupling $\mu\otimes\nu$, for which the target is independent of the source. It therefore provides a reference with no geometric correspondence. The source points and their color code are shown in Figure~\ref{fig:genot-swiss-roll}.}
\label{fig:gw_toy_data_eps}
\end{figure}

\paragraph{GENOT for mapping a Swiss roll to a spiral}
Fig.~\ref{fig:gw_toy_data_eps} visualizes the dependence of the conditional distribution on the entropy regularization parameter $\varepsilon$ with the same setup as in Figure \ref{fig:genot-swiss-roll}. In particular, we display what happens when we consider the outer coupling. Fig.~\ref{fig:gw_toy_data_densities} visualizes the density in the target space, evolving from a 2-dimensional Gaussian distribution at $t=0$ to conditional distributions at $t=1$. Analogously to Fig.\ref{fig:gw_toy_data_eps}, we visualize the influence of the entropy regularization parameter $\varepsilon$.

\begin{figure}[!htbp]
\centering
\includegraphics[width=\linewidth]{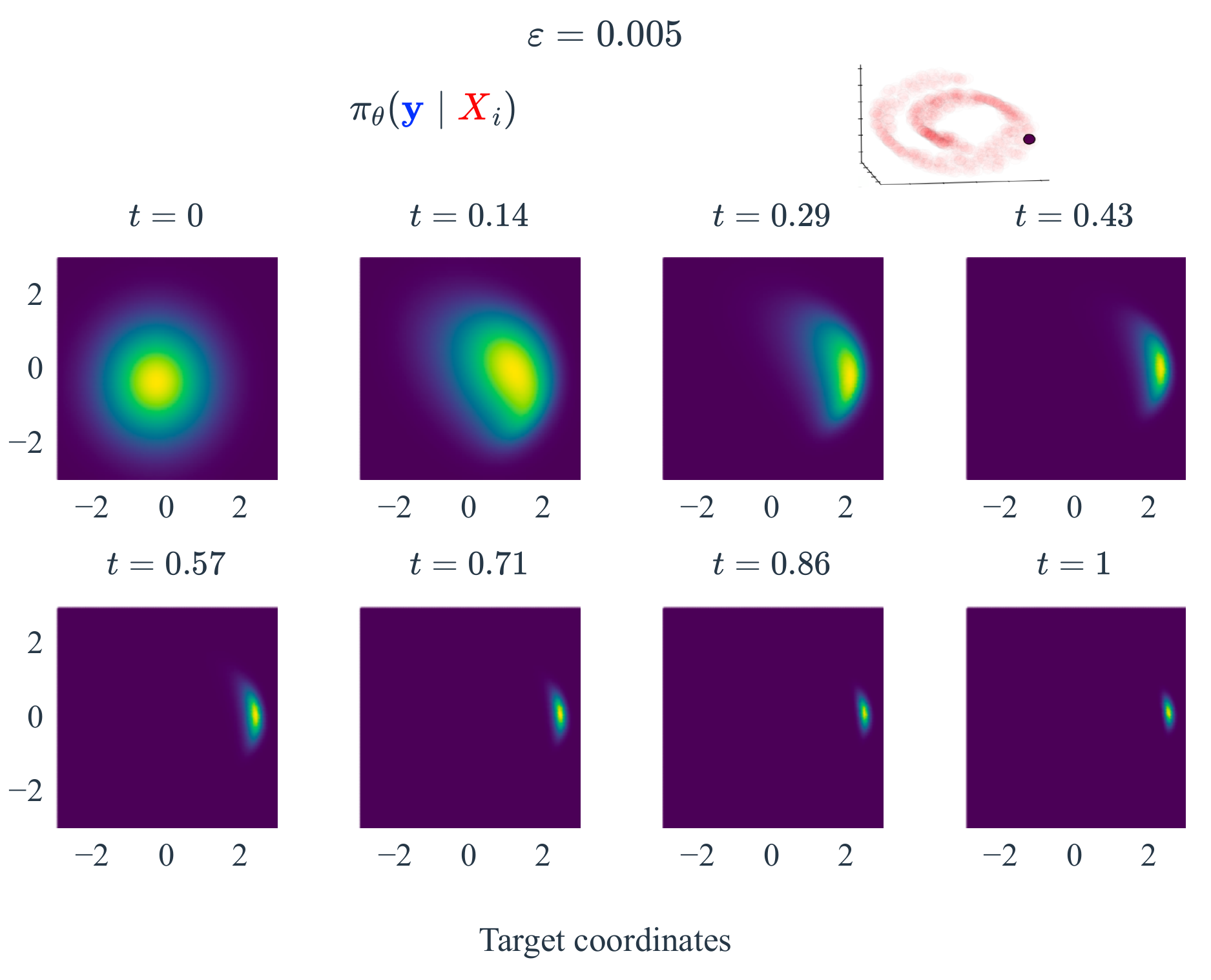}
\caption{\textbf{Conditional density evolution along a GENOT flow.} In the Swiss-roll-to-spiral example, the eight panels follow the target-space density from standard Gaussian noise at $t=0$ to the generated conditional distribution at $t=1$, read left to right and then top to bottom. This sequence uses $\varepsilon=0.005$ and conditions on one highlighted source point. Color intensity indicates density in target coordinates; the displayed times describe the flow within the trained generator. Source points and their colors are given in Figure~\ref{fig:genot-swiss-roll}.}
\label{fig:gw_toy_data_densities}
\end{figure}

\begin{figure}[!htbp]
\ContinuedFloat
\centering
\includegraphics[width=\linewidth]{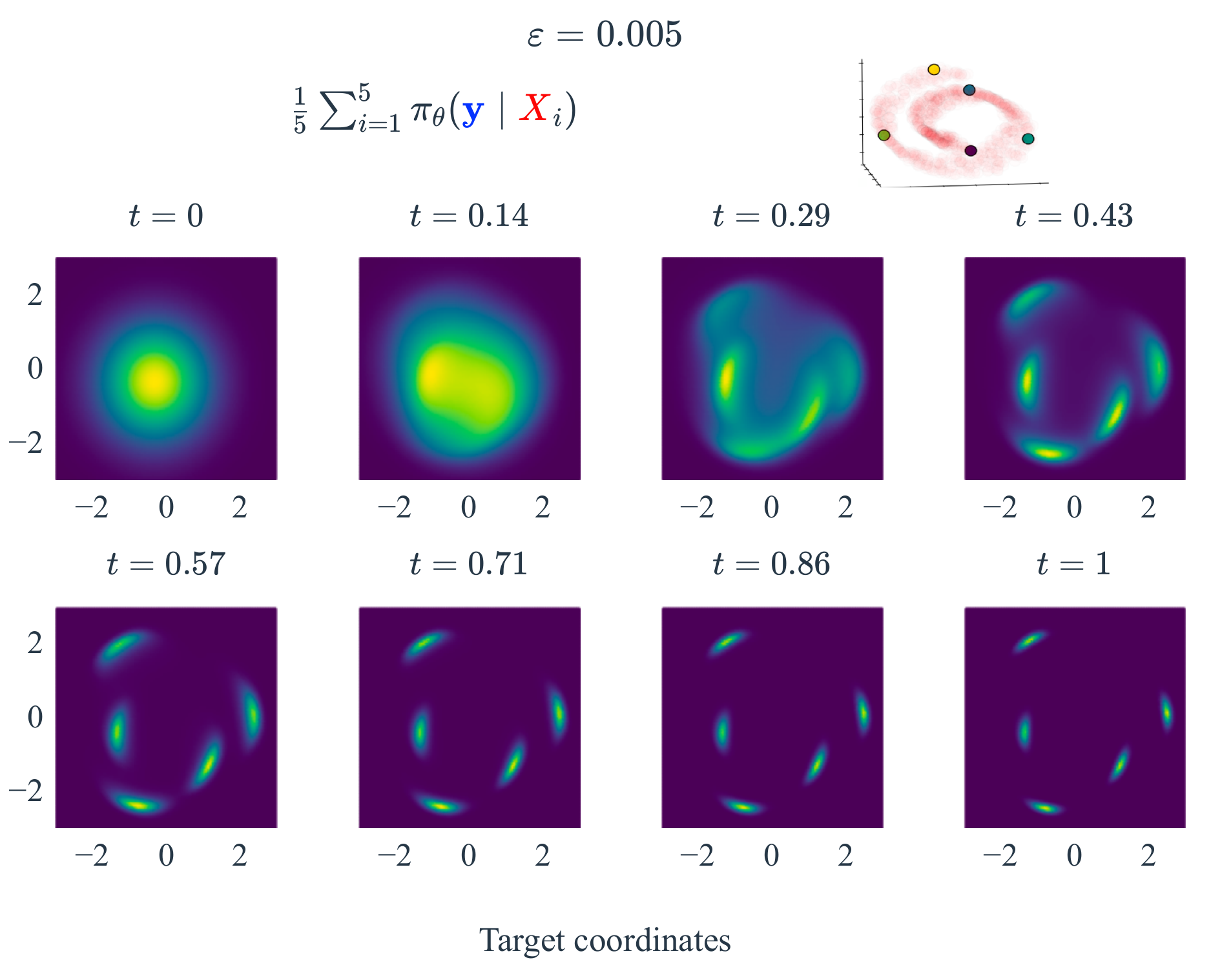}
\caption[]{\textbf{Conditional density evolution along a GENOT flow.} In the Swiss-roll-to-spiral example, the eight panels follow the target-space density from standard Gaussian noise at $t=0$ to the generated conditional distribution at $t=1$, read left to right and then top to bottom. This sequence uses $\varepsilon=0.005$ and conditions on five highlighted source points, averaged with equal weights. Color intensity indicates density in target coordinates; the displayed times describe the flow within the trained generator. Source points and their colors are given in Figure~\ref{fig:genot-swiss-roll}.}
\label{fig:gw_toy_data_densities-part-2}
\end{figure}

\begin{figure}[!htbp]
\ContinuedFloat
\centering
\includegraphics[width=\linewidth]{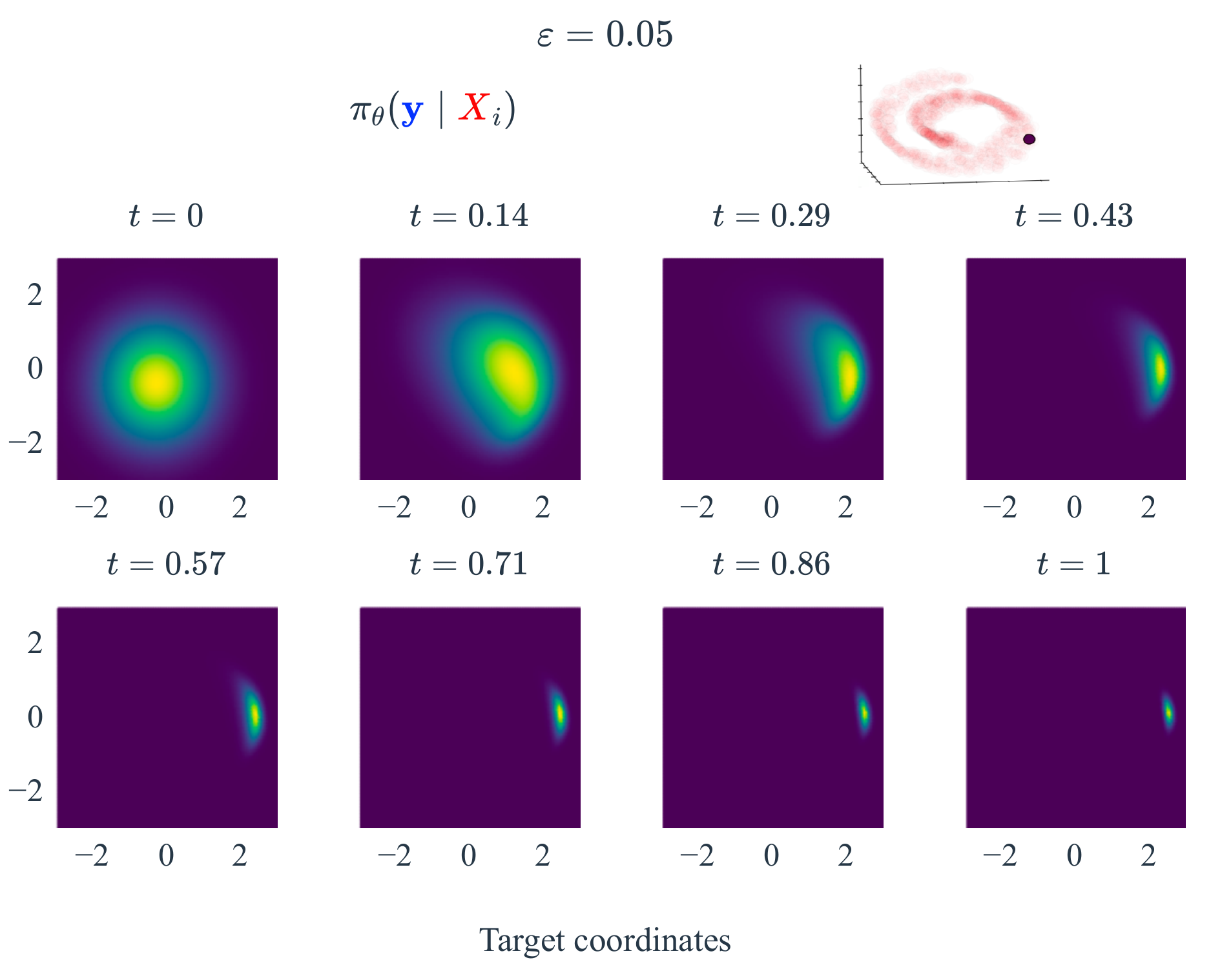}
\caption[]{\textbf{Conditional density evolution along a GENOT flow.} In the Swiss-roll-to-spiral example, the eight panels follow the target-space density from standard Gaussian noise at $t=0$ to the generated conditional distribution at $t=1$, read left to right and then top to bottom. This sequence uses $\varepsilon=0.05$ and conditions on one highlighted source point. Color intensity indicates density in target coordinates; the displayed times describe the flow within the trained generator. Source points and their colors are given in Figure~\ref{fig:genot-swiss-roll}.}
\label{fig:gw_toy_data_densities-part-3}
\end{figure}

\begin{figure}[!htbp]
\ContinuedFloat
\centering
\includegraphics[width=\linewidth]{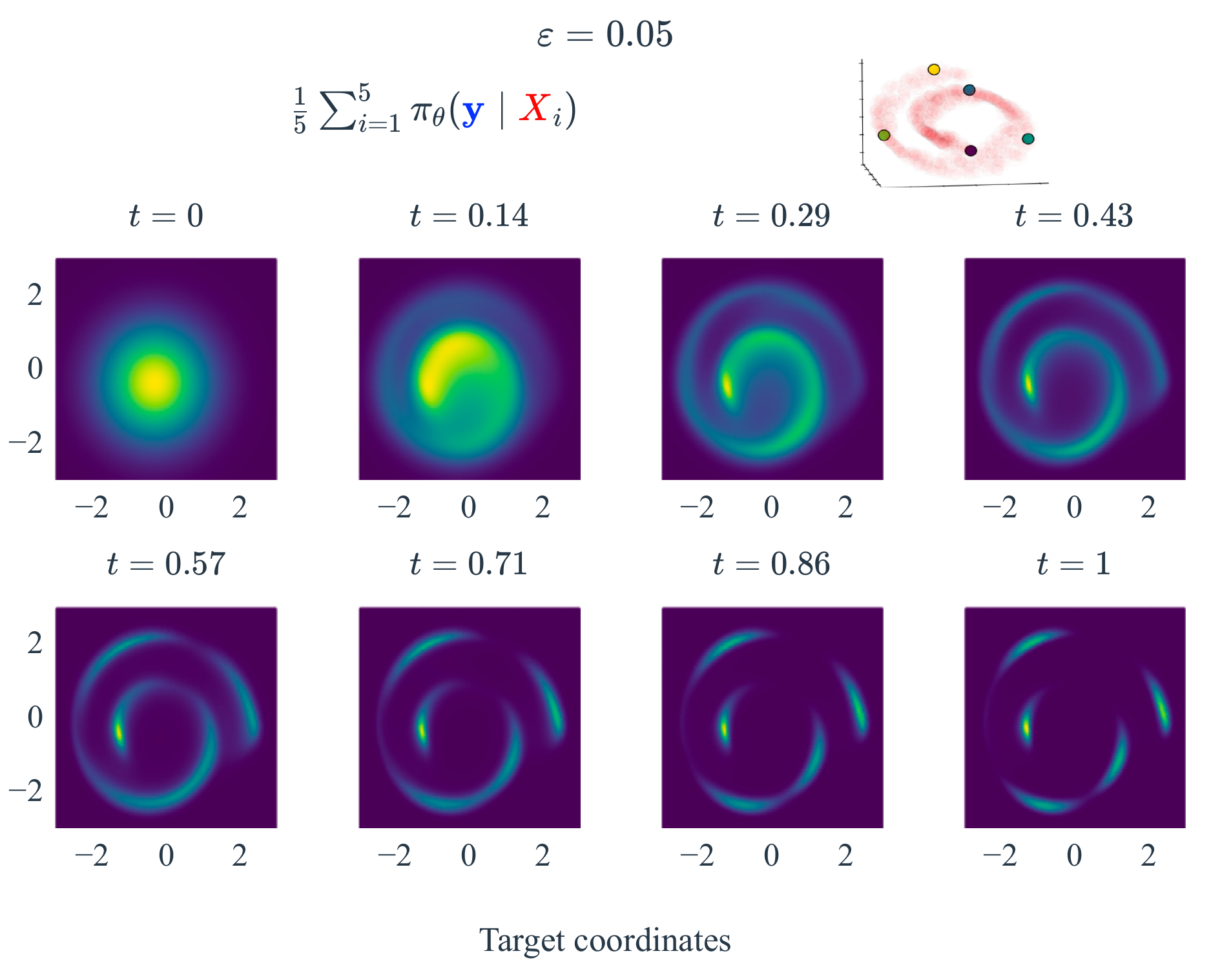}
\caption[]{\textbf{Conditional density evolution along a GENOT flow.} In the Swiss-roll-to-spiral example, the eight panels follow the target-space density from standard Gaussian noise at $t=0$ to the generated conditional distribution at $t=1$, read left to right and then top to bottom. This sequence uses $\varepsilon=0.05$ and conditions on five highlighted source points, averaged with equal weights. Color intensity indicates density in target coordinates; the displayed times describe the flow within the trained generator. Source points and their colors are given in Figure~\ref{fig:genot-swiss-roll}.}
\label{fig:gw_toy_data_densities-part-4}
\end{figure}

\begin{figure}[!htbp]
\ContinuedFloat
\centering
\includegraphics[width=\linewidth]{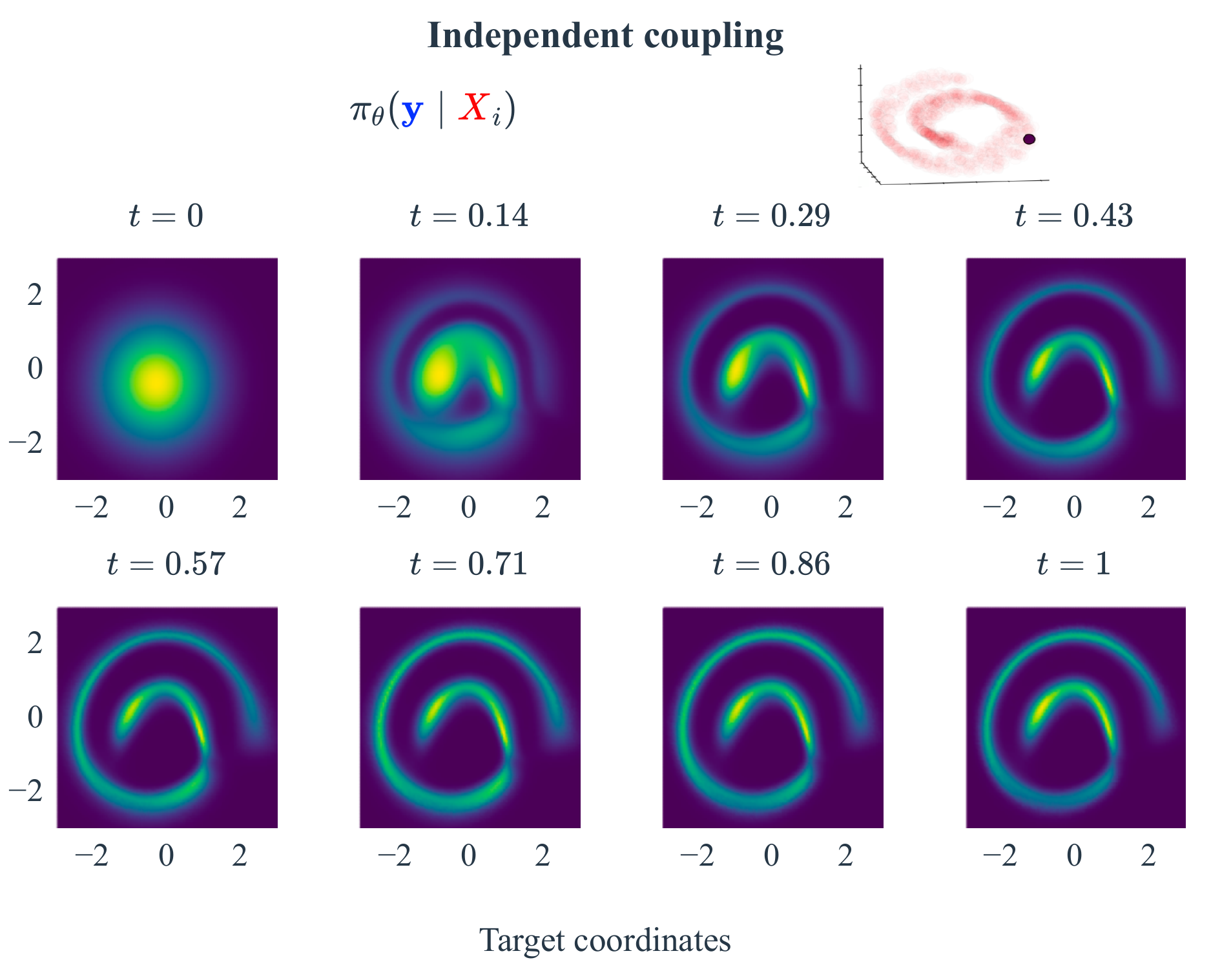}
\caption[]{\textbf{Conditional density evolution along a GENOT flow.} In the Swiss-roll-to-spiral example, the eight panels follow the target-space density from standard Gaussian noise at $t=0$ to the generated conditional distribution at $t=1$, read left to right and then top to bottom. This sequence uses the independent outer coupling and conditions on one highlighted source point. Color intensity indicates density in target coordinates; the displayed times describe the flow within the trained generator. Source points and their colors are given in Figure~\ref{fig:genot-swiss-roll}. With the independent coupling, the endpoint distribution no longer depends on the conditioning point.}
\label{fig:gw_toy_data_densities-part-5}
\end{figure}

\begin{figure}[!htbp]
\ContinuedFloat
\centering
\includegraphics[width=\linewidth]{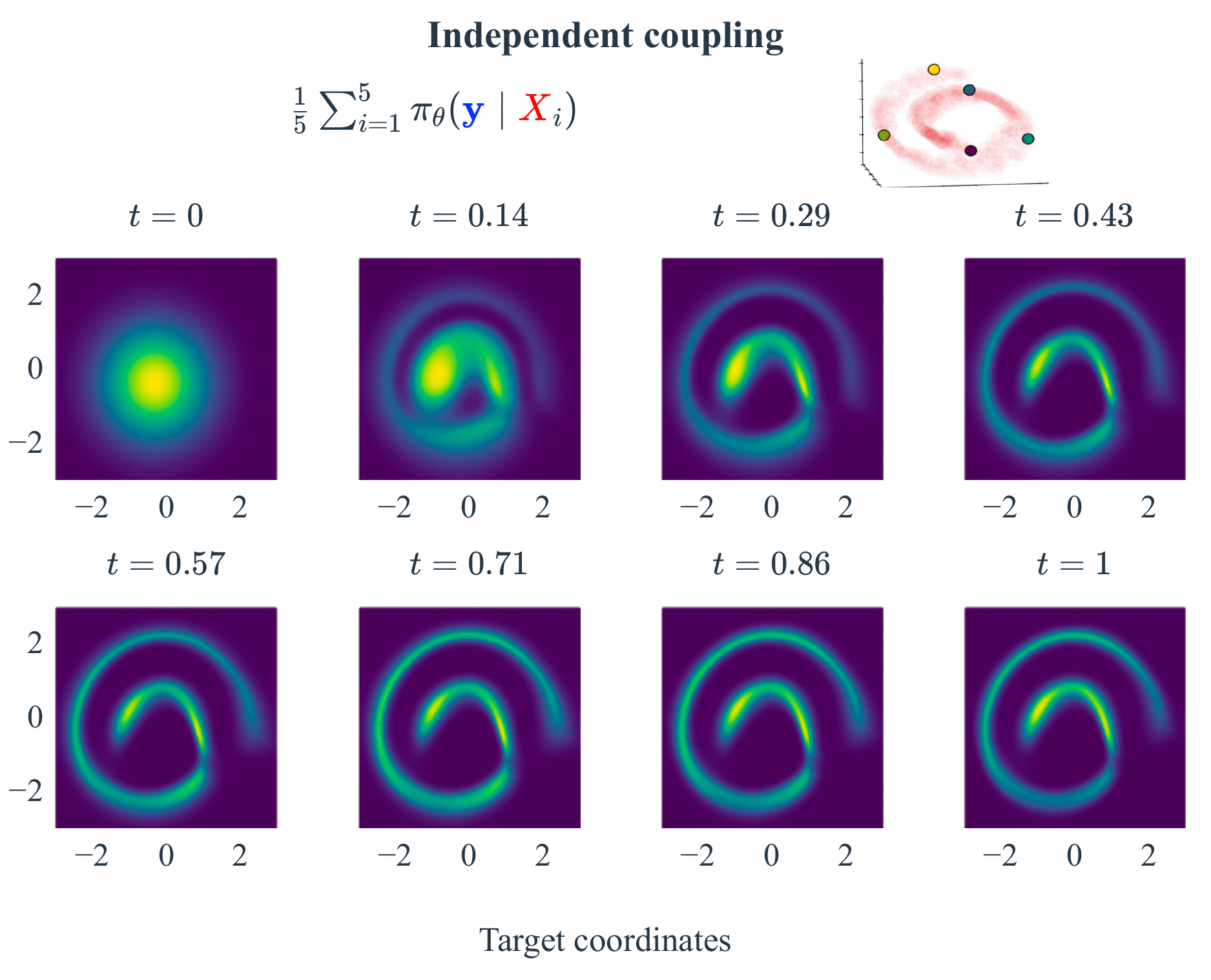}
\caption[]{\textbf{Conditional density evolution along a GENOT flow.} In the Swiss-roll-to-spiral example, the eight panels follow the target-space density from standard Gaussian noise at $t=0$ to the generated conditional distribution at $t=1$, read left to right and then top to bottom. This sequence uses the independent outer coupling and conditions on five highlighted source points, averaged with equal weights. Color intensity indicates density in target coordinates; the displayed times describe the flow within the trained generator. Source points and their colors are given in Figure~\ref{fig:genot-swiss-roll}. With the independent coupling, the endpoint distribution no longer depends on the conditioning point.}
\label{fig:gw_toy_data_densities-part-6}
\end{figure}

\paragraph{How to handle non-uniqueness of quadratic EOT couplings}

\begin{figure}[!htbp]
\centering
\includegraphics[width=\linewidth]{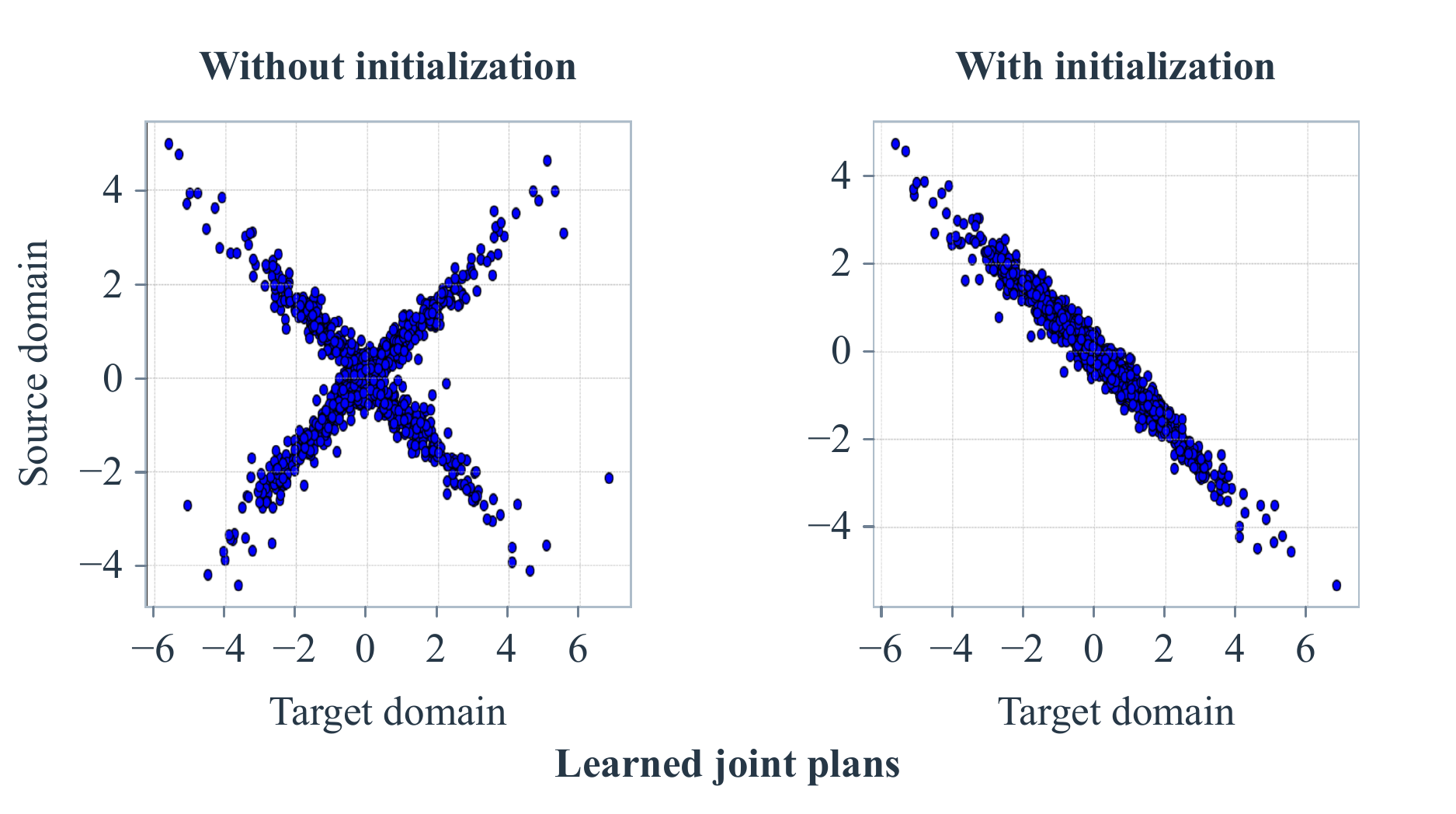}
\caption{\textbf{Consistent initialization selects a coherent GW correspondence.} GENOT learns an entropic Gromov--Wasserstein coupling between two one-dimensional Gaussian distributions. The panels display the learned joint plans without initialization (left) and with initialization of the discrete GW solver from the current model prediction (right). Different mini-batches can otherwise select different geometrically valid correspondences, producing a mixture in the learned conditional distribution. The initialized solver yields a more coherent branch in this example.}
\label{fig:init}
\end{figure}

In the following, we show how to empirically overcome the non-uniqueness of solutions to \eqref{eq:bg-entropic-gw}. The left hand side of Fig. \ref{fig:init} visualizes the solutions to an entropic GW coupling between two Gaussian distributions learnt by GENOT without any modification. It becomes evident that the learned solution is not close to a valid solution, but rather resembles a mixture of solutions.

We discuss three ways to overcome the limitations of non-uniqueness of quadratic OT couplings:
\begin{itemize}
    \item Incorporation of a fused term: Whenever the data allows, using a fused term empirically helps to stabilize the solution.
    \item Changing the cost function: The set of solutions to \eqref{eq:bg-entropic-gw} depends on the cost function. Thus, finding a cost with a small set of solutions overcomes the limitation to a certain extent. Empirically, the geodesic cost helps to do so for single-cell data.
    \item Initialisation of the discrete solver: We initialize the discrete GW solver at iteration $i+1$ using the solution to the linear EOT problem between $p_2 \hat{\pi}^{i}_{\theta}$ and $\nu$, with $\hat{\pi}^{i}_{\theta}$ denoting the learnt coupling at step $i$.
\end{itemize}

Visually, the initialisation scheme helps for learning the GW-EOT coupling between Gaussian distributions (Fig.~\ref{fig:init}).

We now quantify to what extent we can reduce the diversity of the solutions by considering the variance of the conditional distribution of a single data point. Therefore, we consider two datasets:
\begin{enumerate}
    \item 30 dimensional Gaussian distributions (20 dimensions in the quadratic term and 10 dimensions in the additional fused term): For both the source ($\mu$) and the target ($\nu$) distribution we sample mean vectors from $\mathcal{U}([-1,1])$
    and construct the covariance matrices by sampling each entry of their square roots from $\mathcal{U}([0,3])$
    \item  30 dimensional single-cell data (as in \ref{fig:joint_umap_both_spaces}): 20-dimensional PCA of the normalized ATAC data, 20-dimensional PCA projection of the gene expression data, and 10-dimensional PCA of the VAE embedding (shared space).
\end{enumerate}
 
To assess the stability of the solution of discrete EOT, we fix one sample from the source distribution, and compute the variance of $\hat{\pi}(\cdot | X_{0}[10:])$, i.e. of the incomparable space 
only, which is obtained from a discrete EOT solver with different samples in source and target. We do this for $\varepsilon=0.01$ and $\varepsilon=0.001$
with the squared Euclidean cost. 

We consider the following couplings:
\begin{enumerate}
    \item outer coupling, supposed to serve as a baseline.
    \item Gromov-Wasserstein (GW): We use $\Tilde{\mathcal{X}}$ and $\Tilde{\mathcal{Y}}$, i.e., we use the last 20 dimensions of both the source and the target distribution.
    \item Fused Gromov-Wasserstein (FGW): We use $\Omega \times \Tilde{X}$ and $\Omega \times \Tilde{Y}$ with $\alpha=\frac{1}{11}$.
    \item Gromov-Wasserstein with geodesic cost (Geodesic): We use $\Tilde{\mathcal{X}}$ and $\Tilde{\mathcal{Y}}$ with the geodesic cost.
    \item Gromov-Wasserstein with initialization as described above. 

\end{enumerate}

Fig.\ref{fig:genot_variance} shows that both the fused term and the initialization scheme empirically help to preserve the variance of the conditional distributions. Moreover, the geodesic cost helps for small $\varepsilon$ to reduce the conditional variance, suggesting a less diverse set of solutions to \eqref{eq:bg-entropic-gw}.

\begin{figure}[!htbp]
\centering
\includegraphics[width=\linewidth]{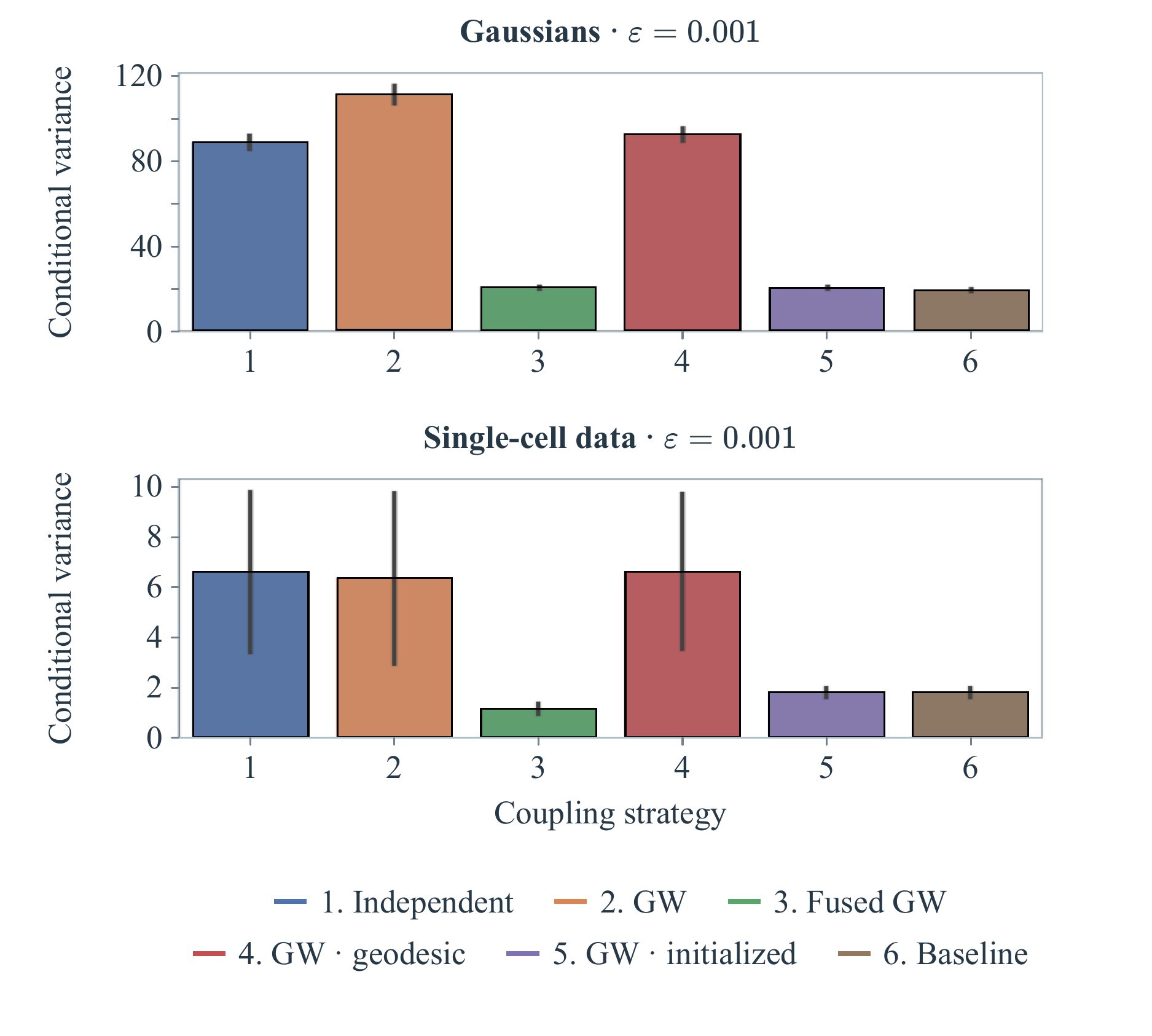}
\caption{\textbf{Conditional variability under alternative coupling strategies.} Bars compare the independent outer coupling, GW, fused GW, geodesic-cost GW, initialized GW, and the baseline indicated in the plots. The upper panel uses Gaussian data and the lower panel uses single-cell modality data; this page uses $\varepsilon=0.001$. For a fixed source point, the vertical axis summarizes the variance of its conditional target distribution in the 20-dimensional modality-specific space. Error bars denote standard errors across those dimensions. The comparison tests whether shared features, intrinsic geometry, or consistent solver initialization reduce the variability associated with alternative GW correspondences.}
\label{fig:genot_variance}
\end{figure}

\begin{figure}[!htbp]
\ContinuedFloat
\centering
\includegraphics[width=\linewidth]{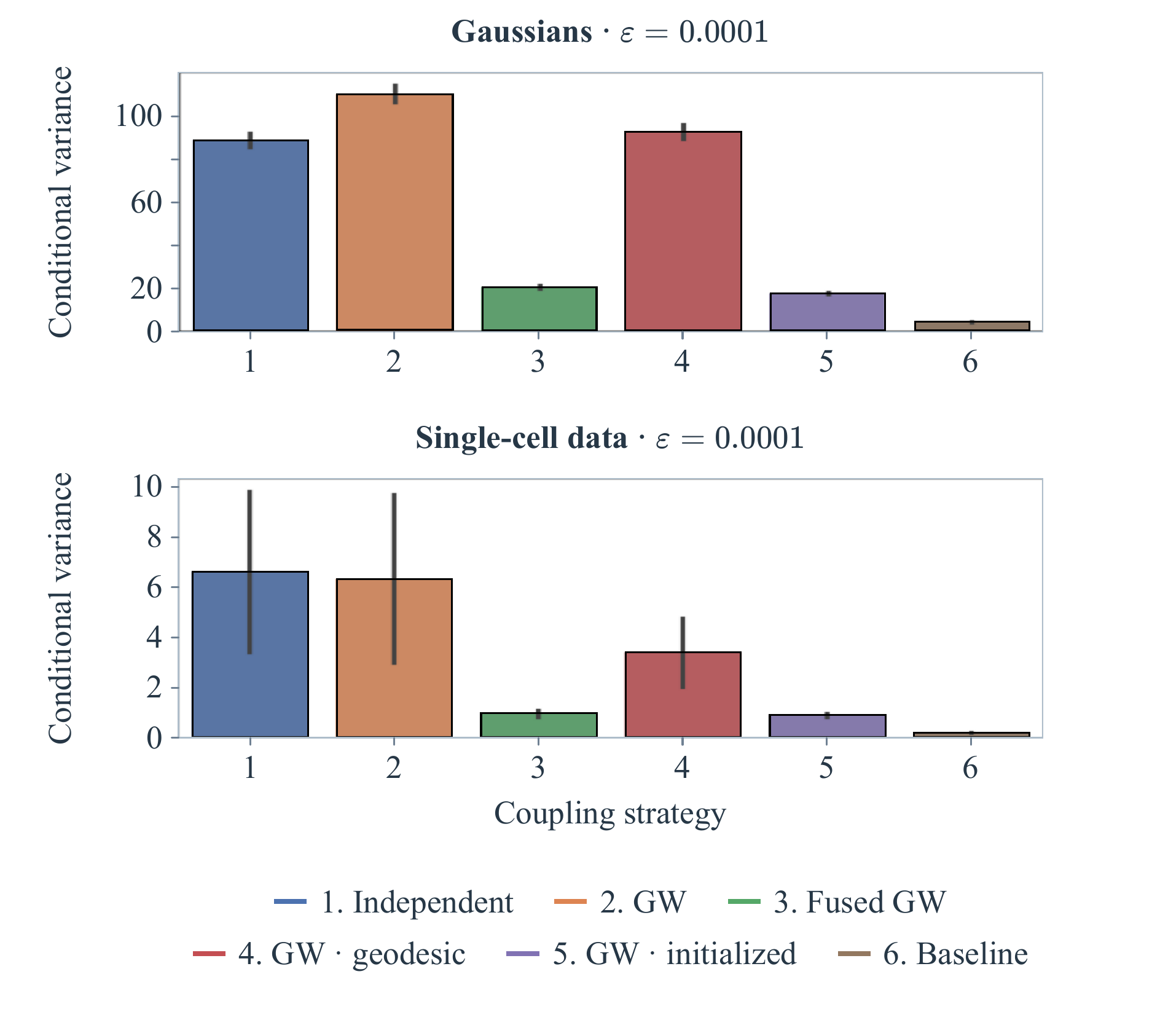}
\caption[]{\textbf{Conditional variability under alternative coupling strategies.} Bars compare the independent outer coupling, GW, fused GW, geodesic-cost GW, initialized GW, and the baseline indicated in the plots. The upper panel uses Gaussian data and the lower panel uses single-cell modality data; this page uses $\varepsilon=0.0001$. For a fixed source point, the vertical axis summarizes the variance of its conditional target distribution in the 20-dimensional modality-specific space. Error bars denote standard errors across those dimensions. The comparison tests whether shared features, intrinsic geometry, or consistent solver initialization reduce the variability associated with alternative GW correspondences.}
\label{fig:genot_variance-part-2}
\end{figure}

\paragraph{GENOT and U-GENOT for learning EOT plans between Gaussians}

\begin{figure}[!htbp]
\centering
\includegraphics[width=\linewidth]{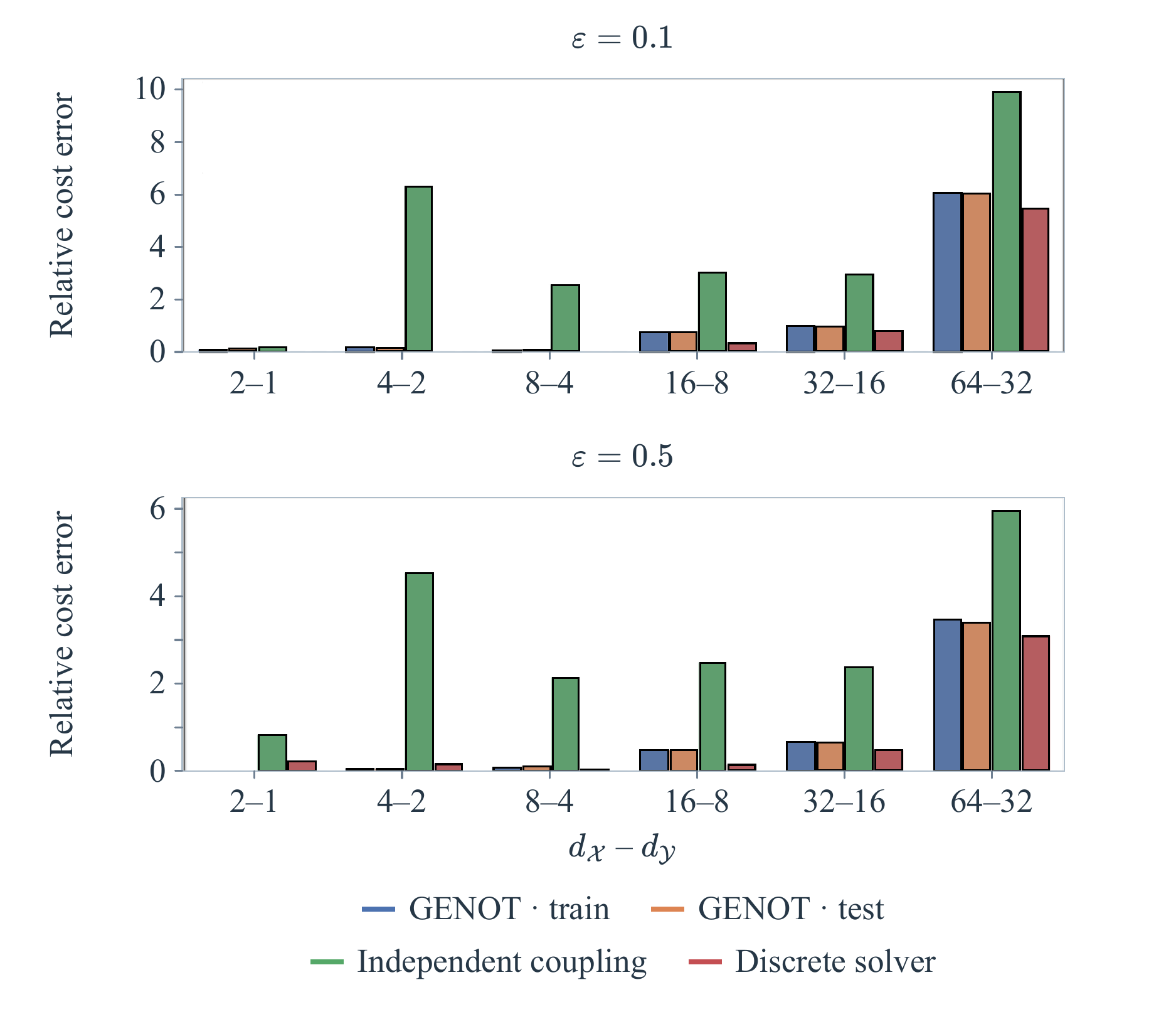}
\caption{\textbf{Recovering balanced entropic GW couplings between Gaussians.} The source and target dimensions $d_{\mathcal X}$--$d_{\mathcal Y}$ are listed on the horizontal axis; panels vary the entropy strength $\varepsilon$. Bars compare GENOT on training and test samples, the independent outer coupling, and a discrete GW solver. The vertical axis is the absolute error of the induced cost relative to the analytical reference cost from \citet{le2022entropic}, divided by that reference cost; lower is better. Comparing training and test bars distinguishes approximation on observed samples from generalization, while the independent coupling provides a reference without geometric alignment.}
\label{fig:gromov_eot_gaussian}
\end{figure}

\begin{figure}[!htbp]
\ContinuedFloat
\centering
\includegraphics[width=\linewidth]{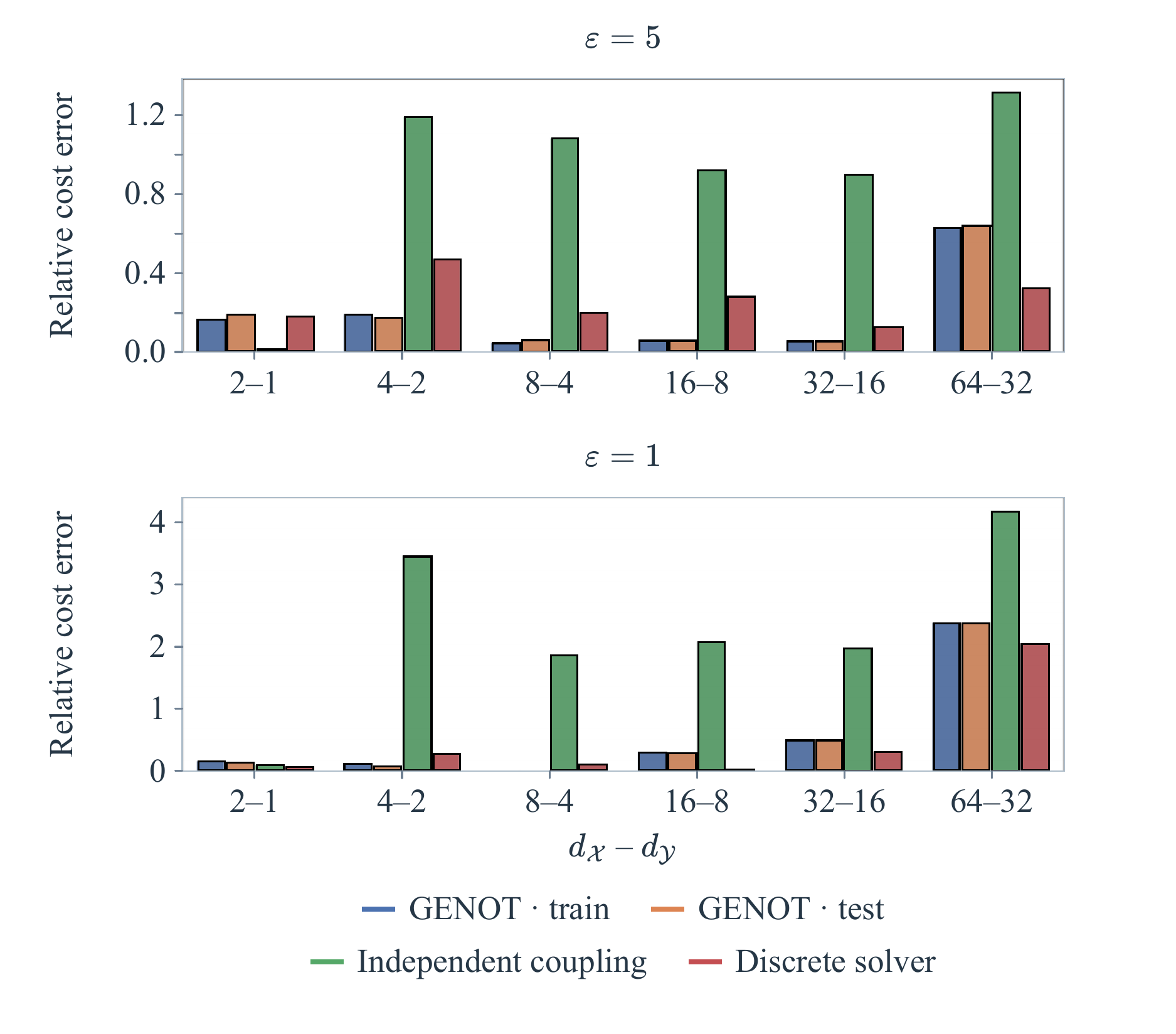}
\caption[]{\textbf{Recovering balanced entropic GW couplings between Gaussians.} The source and target dimensions $d_{\mathcal X}$--$d_{\mathcal Y}$ are listed on the horizontal axis; panels vary the entropy strength $\varepsilon$. Bars compare GENOT on training and test samples, the independent outer coupling, and a discrete GW solver. The vertical axis is the absolute error of the induced cost relative to the analytical reference cost from \citet{le2022entropic}, divided by that reference cost; lower is better. Comparing training and test bars distinguishes approximation on observed samples from generalization, while the independent coupling provides a reference without geometric alignment.}
\label{fig:gromov_eot_gaussian-part-2}
\end{figure}

\begin{figure}[!htbp]
\centering
\includegraphics[width=\linewidth]{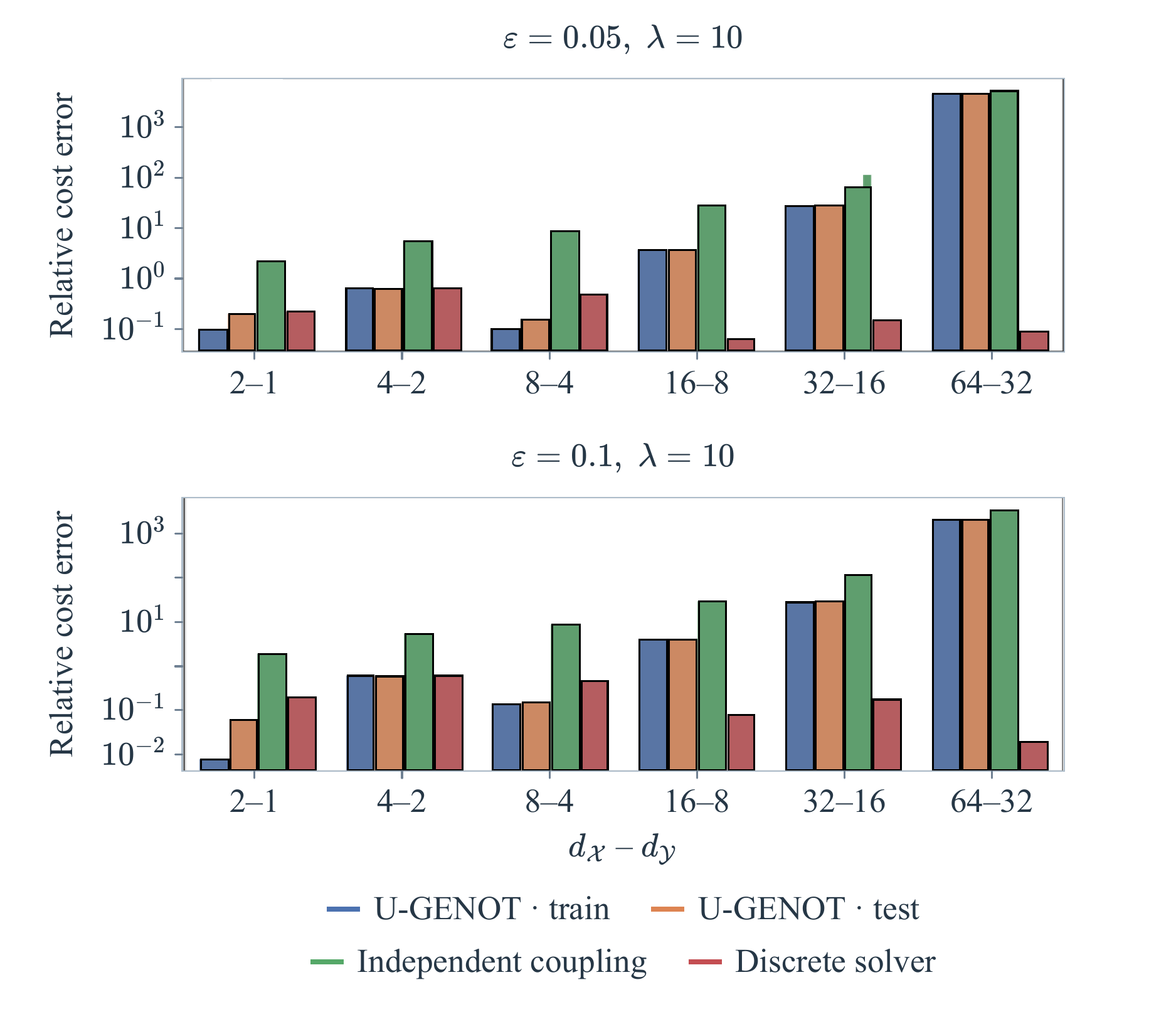}
\caption{\textbf{Recovering unbalanced entropic GW couplings between Gaussians.} Horizontal labels give the source and target dimensions $d_{\mathcal X}$--$d_{\mathcal Y}$. Panels vary the entropy strength $\varepsilon$ at marginal-penalty weight $\lambda=10$. Bars compare the neural coupling on training and test samples, the independent outer coupling, and a discrete solver against the analytical reference of \citet{le2022entropic}. The logarithmic vertical axis reports absolute relative error in the induced cost; lower is better. The comparison exposes the increasing difficulty of the higher-dimensional settings.}
\label{fig:unbalanced_gw_eot_gaussians}
\end{figure}

\begin{figure}[!htbp]
\ContinuedFloat
\centering
\includegraphics[width=\linewidth]{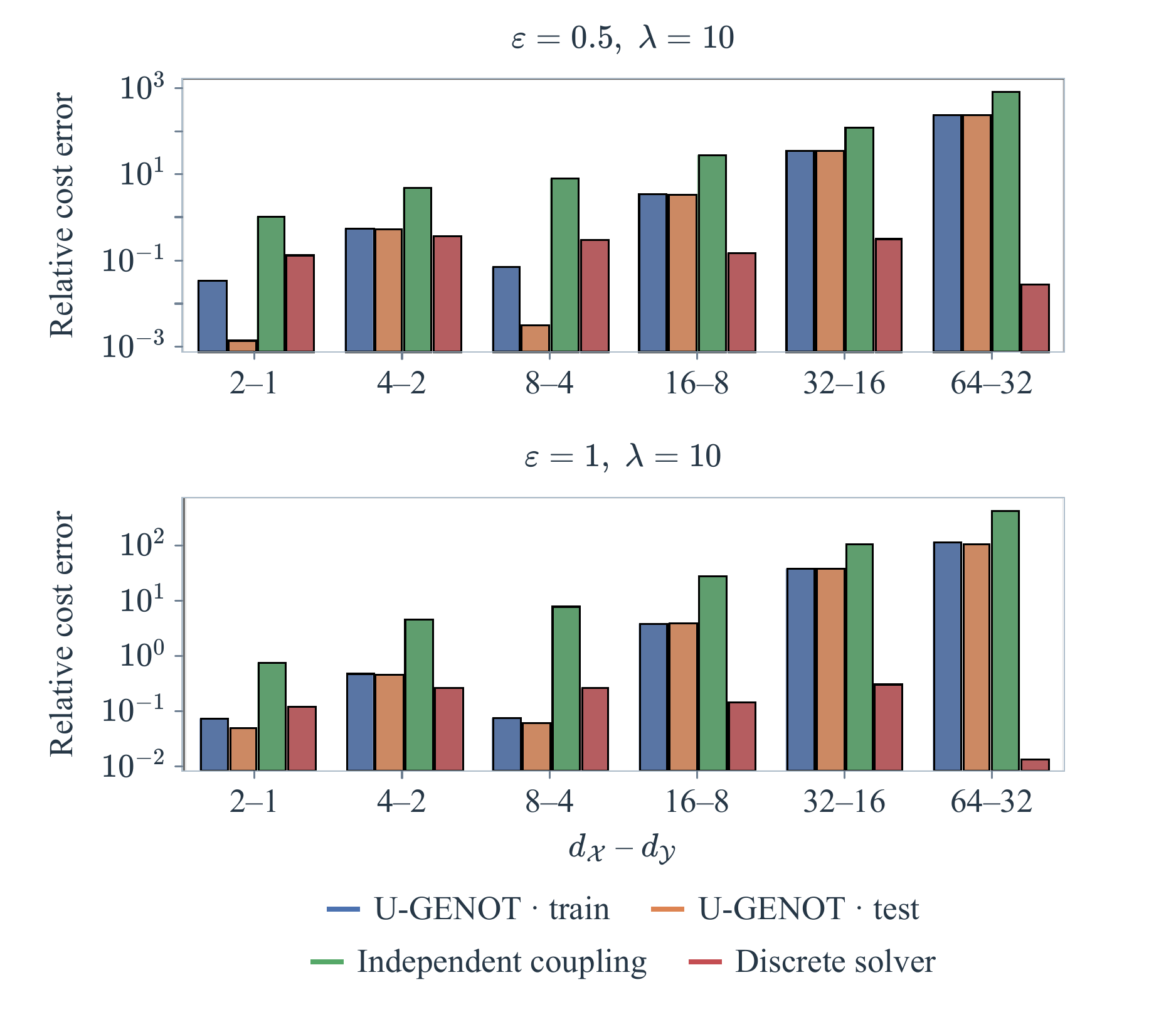}
\caption[]{\textbf{Recovering unbalanced entropic GW couplings between Gaussians.} Horizontal labels give the source and target dimensions $d_{\mathcal X}$--$d_{\mathcal Y}$. Panels vary the entropy strength $\varepsilon$ at marginal-penalty weight $\lambda=10$. Bars compare the neural coupling on training and test samples, the independent outer coupling, and a discrete solver against the analytical reference of \citet{le2022entropic}. The logarithmic vertical axis reports absolute relative error in the induced cost; lower is better. The comparison exposes the increasing difficulty of the higher-dimensional settings.}
\label{fig:unbalanced_gw_eot_gaussians-part-2}
\end{figure}

To quantitatively assess the performance of GENOT, we evaluate its performance by learning quadratic EOT couplings between Gaussian distributions \citep{le2022entropic}. We follow the authors' data generation process and computations for the closed-form solution and the computation of the discrete GW solver. Note that we can only evaluate the cost of the learnt transport plan as the solution of the EOT plan is not unique. Thus, we use the initialisation scheme suggested above. The discrete solution calculated based on the discrete coupling (1000 samples), while we report results from GENOT on both training data (30k samples) and test data (5k samples). GENOT is trained with batch size 1024 and for 5k iterations, with the same network architecture as used for the benchmark for balanced, linear EOT for the squared Euclidean cost (\S~\ref{app:eot_benchmark}). As a baseline, we report the cost induced by the outer coupling. To keep the results on a similar scale across different dimensions, we report the L1-distance between the predicted cost and the true cost, divided by the true cost.

We continue with the evaluation in the unbalanced setting in Fig. \ref{fig:unbalanced_gw_eot_gaussians}. Here, we compare only the costs induced by the distortion, i.e. not the one induced by the KL penalisation, as for the latter one requires access to the densities. As demonstrated, GENOT can estimate the densities, but it comes at the cost of an estimation error. As the purpose of this benchmark is to show the accuracy of the learnt couplings (and not the estimation of the density), we compare based on the distortion cost. As done by the authors in \citet{le2022entropic}, we set the total mass of both distributions to 1.0.

\paragraph{Modality translation with GW}
For all experiments, we perform a random 60/40 split for training and test data. All results are reported on the test dataset. The cost matrices of all models were scaled by its mean and the entropy regularization parameter $\varepsilon$ was set to $0.0001$. Moreover, the models were trained for 5,000 iterations.

\paragraph{Modality translation with fused GW}\label{app:experiments_FGW_modality_translation}
For all experiments, we perform a random 60-40 split for training and test data. All results are reported on the test dataset. The cost matrices of all models were scaled by its mean and the entropy regularization parameter $\varepsilon$ was set to $0.001$. Moreover, the models were trained for 20,000 iterations.

Figure~\ref{fig:fgw_modality_translation_diff_alphas} reports GENOT results with fused GW for interpolation parameters $\alpha=0.3$ and $\alpha=0.7$. The Sinkhorn divergences cannot be compared directly with the GW-only experiment because the target representations differ; FOSCTTM compares the cell-level correspondences in both settings. Adding shared features improves FOSCTTM relative to GW alone. The geometric term also contributes to alignment: at $\alpha=0.3$, the greater relative weight on shared features yields worse overall performance than at $\alpha=0.7$.

\begin{figure}[!htbp]
\centering
\includegraphics[width=\linewidth]{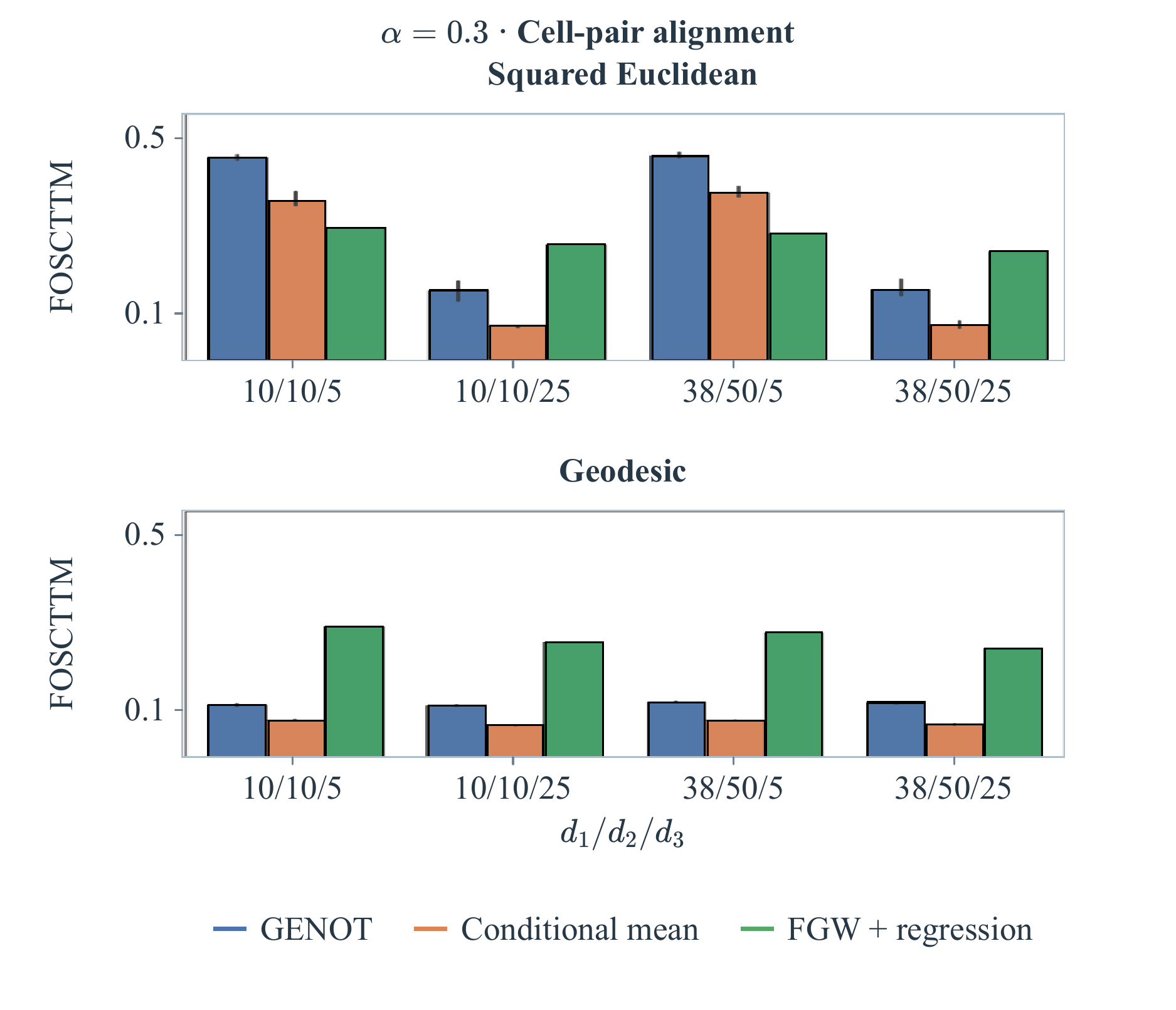}
\caption{\textbf{Shared information in ATAC-to-RNA translation.} GENOT is compared with discrete fused GW extended to unseen cells by linear regression. Both panels report the fraction of samples closer than the true match (FOSCTTM), a cell-pair alignment error; lower is better. The upper panel uses squared Euclidean geometry and the lower panel uses geodesic geometry. Labels $d_1/d_2/d_3$ give the dimensions of the source-specific, target-specific, and shared feature spaces. This page uses structural weight $\alpha=0.3$; increasing it gives more weight to geometry relative to shared features. Results show means and 95\% confidence intervals over three runs on held-out cells.}
\label{fig:fgw_modality_translation_diff_alphas}
\end{figure}

\begin{figure}[!htbp]
\ContinuedFloat
\centering
\includegraphics[width=\linewidth]{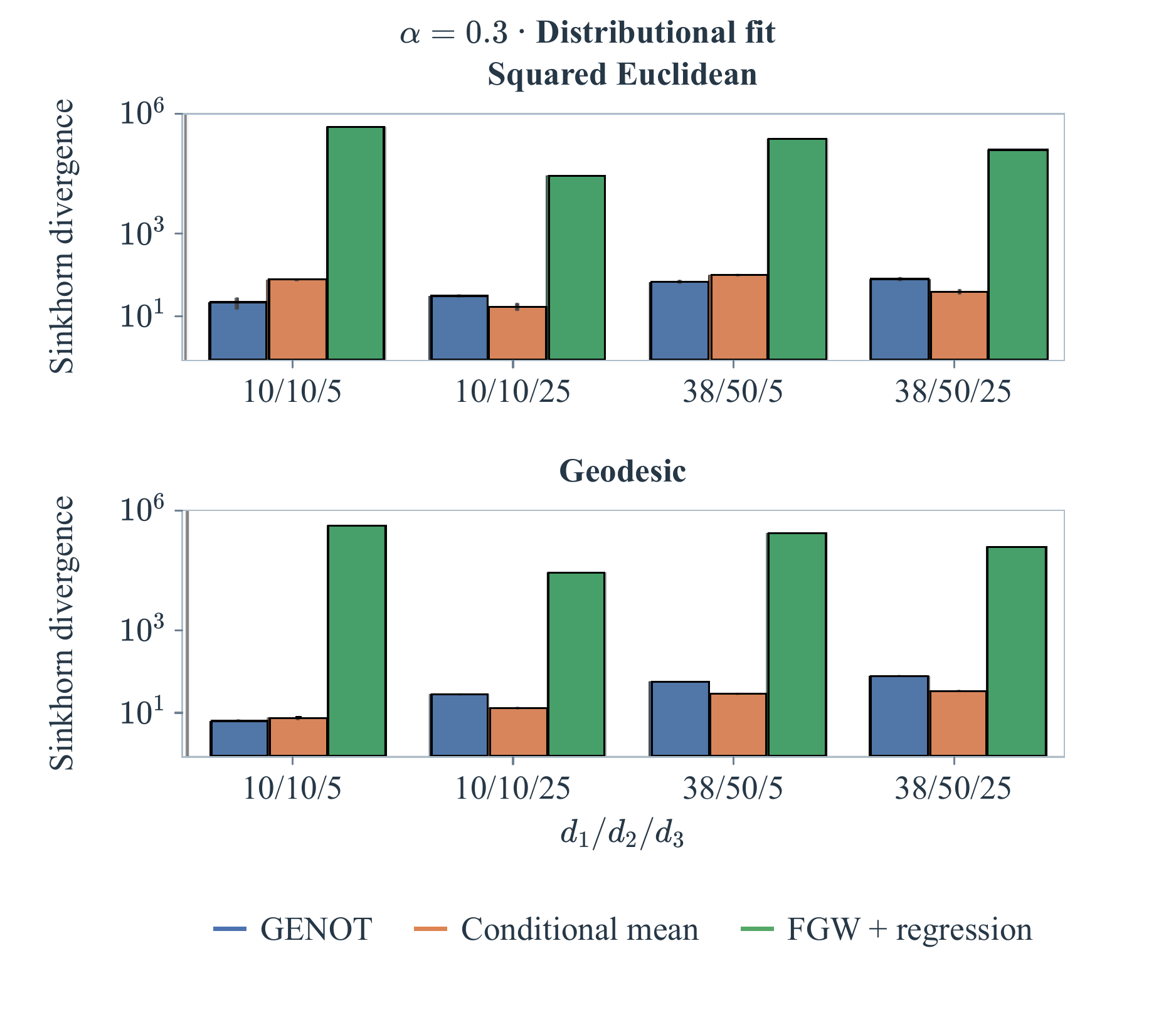}
\caption[]{\textbf{Shared information in ATAC-to-RNA translation.} GENOT is compared with discrete fused GW extended to unseen cells by linear regression. Both panels report Sinkhorn divergence between generated and observed RNA distributions; lower is better. The upper panel uses squared Euclidean geometry and the lower panel uses geodesic geometry. Labels $d_1/d_2/d_3$ give the dimensions of the source-specific, target-specific, and shared feature spaces. This page uses structural weight $\alpha=0.3$; increasing it gives more weight to geometry relative to shared features. Results show means and 95\% confidence intervals over three runs on held-out cells.}
\label{fig:fgw_modality_translation_diff_alphas-part-2}
\end{figure}

\begin{figure}[!htbp]
\ContinuedFloat
\centering
\includegraphics[width=\linewidth]{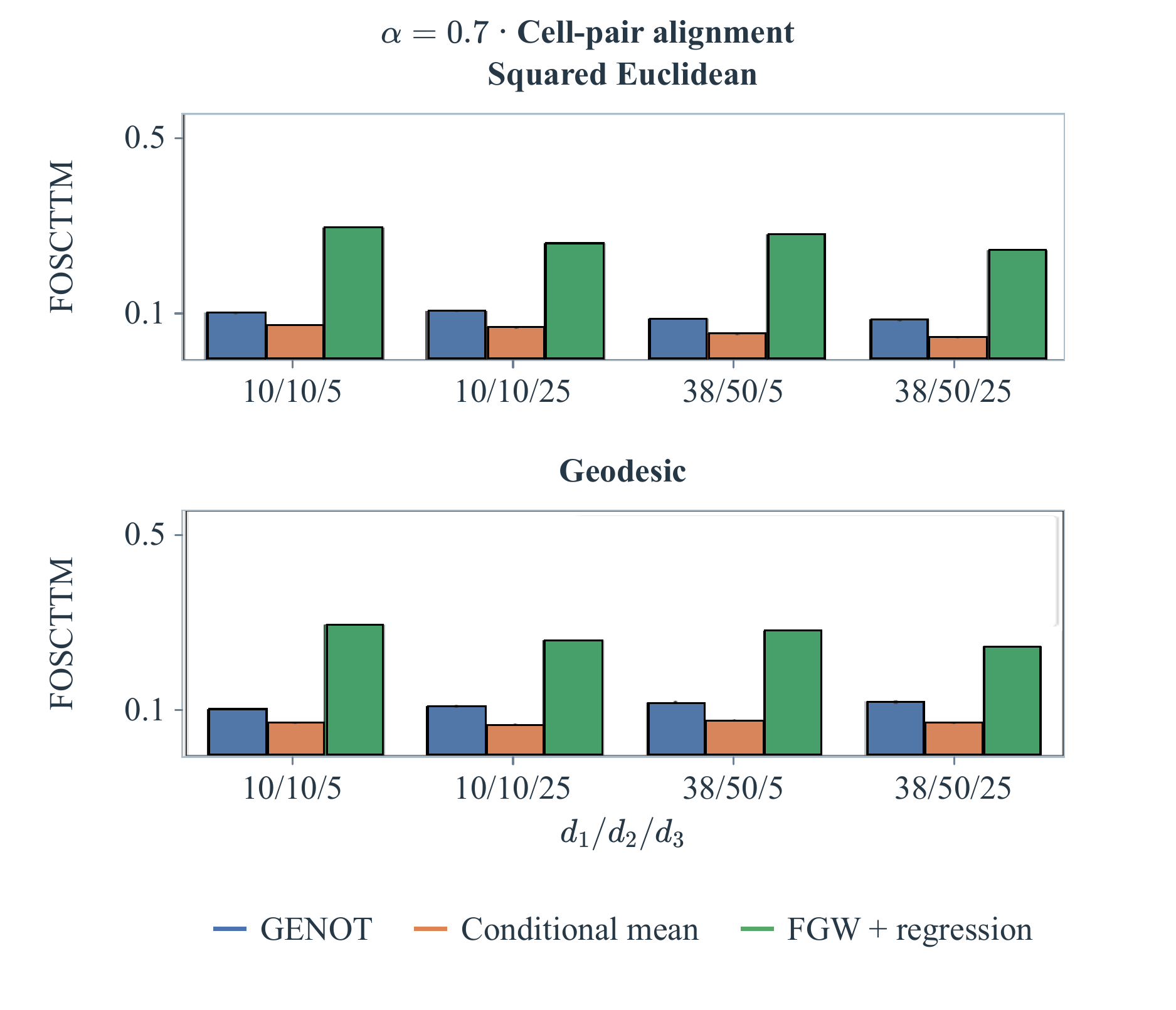}
\caption[]{\textbf{Shared information in ATAC-to-RNA translation.} GENOT is compared with discrete fused GW extended to unseen cells by linear regression. Both panels report the fraction of samples closer than the true match (FOSCTTM), a cell-pair alignment error; lower is better. The upper panel uses squared Euclidean geometry and the lower panel uses geodesic geometry. Labels $d_1/d_2/d_3$ give the dimensions of the source-specific, target-specific, and shared feature spaces. This page uses structural weight $\alpha=0.7$; increasing it gives more weight to geometry relative to shared features. Results show means and 95\% confidence intervals over three runs on held-out cells.}
\label{fig:fgw_modality_translation_diff_alphas-part-3}
\end{figure}

\begin{figure}[!htbp]
\ContinuedFloat
\centering
\includegraphics[width=\linewidth]{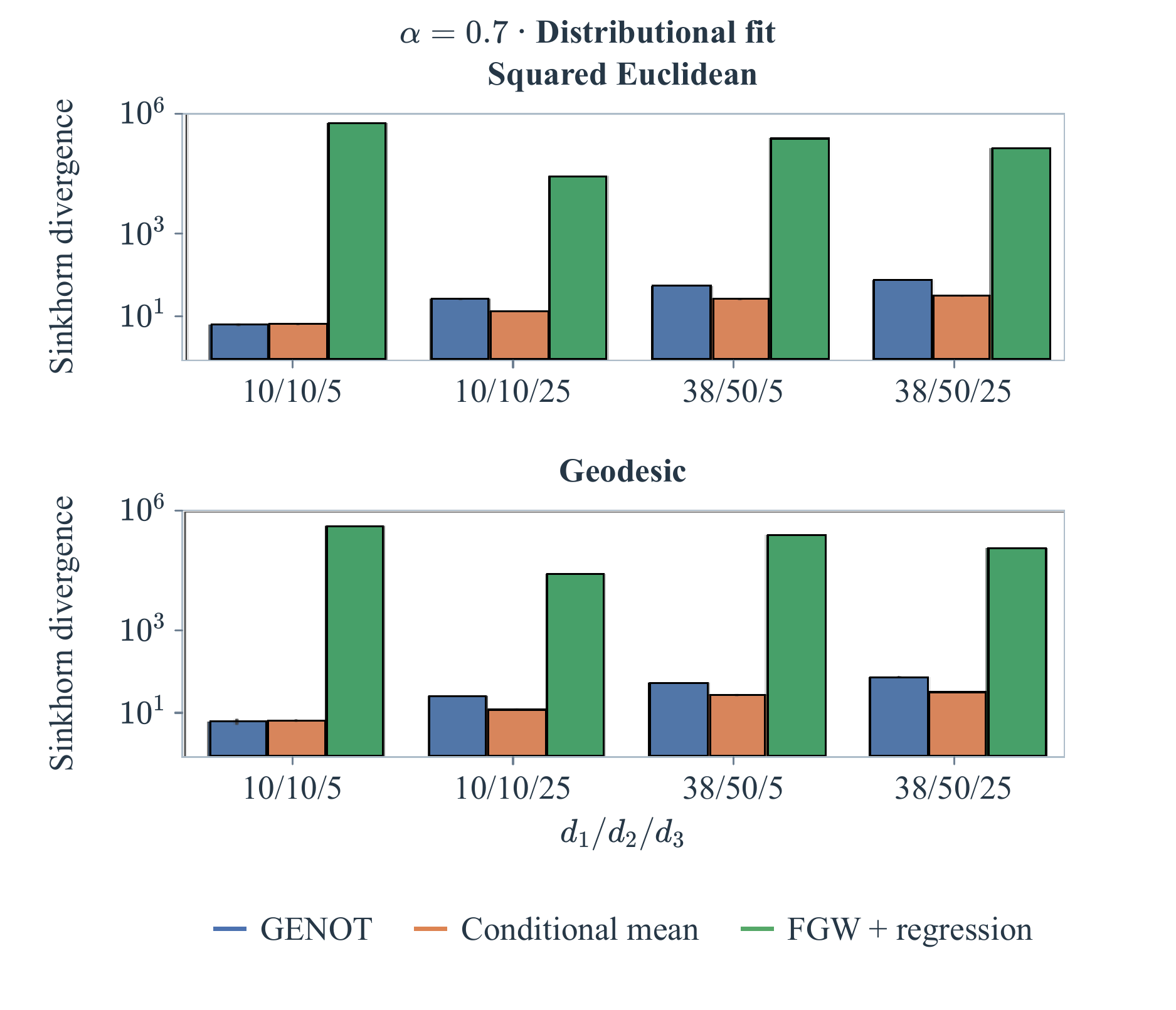}
\caption[]{\textbf{Shared information in ATAC-to-RNA translation.} GENOT is compared with discrete fused GW extended to unseen cells by linear regression. Both panels report Sinkhorn divergence between generated and observed RNA distributions; lower is better. The upper panel uses squared Euclidean geometry and the lower panel uses geodesic geometry. Labels $d_1/d_2/d_3$ give the dimensions of the source-specific, target-specific, and shared feature spaces. This page uses structural weight $\alpha=0.7$; increasing it gives more weight to geometry relative to shared features. Results show means and 95\% confidence intervals over three runs on held-out cells.}
\label{fig:fgw_modality_translation_diff_alphas-part-4}
\end{figure}

Moreover, we can visualize the optimality and fitting term in a UMAP embedding \citep{mcinnes2018umap}. To demonstrate the robustness of our model, we train a GENOT model with $\varepsilon = 0.01$, $\alpha=0.5$ and the Euclidean distance on 60\% of the dataset (38 dimensions for the ATAC LSI embedding, 50 dimensions for the RNA PCA embedding, and 28 dimensions for the VAE embedding in the fused term) and evaluate the learnt transport plan visually. Figure \ref{fig:FGW_modality_translation_summarized} shows joint UMAP embeddings of predicted target and target distributions, the full legend of cell types can be found in Figure \ref{fig:legend_cell_types}. Qualitatively, a good mix between data points of the predicted target and the target distribution suggests a good fitting term. Optimality of the mapping can be visually assessed by considering to what extent cell types are mixed (low optimality) or separated from other cluster (high optimality).

We observed that taking the conditional mean improves results on the FOSCTTM score, but can impair the fitting property. Indeed, the mixing rate between data points belonging to the target and data points belonging to the predicted target seems to be slightly worse when considered in the joint embedding as well as when considering only the fused space and only considering the quadratic space (Fig.~\ref{fig:FGW_modality_translation_summarized}).


\begin{figure}[!htbp]
\centering
\includegraphics[width=\linewidth]{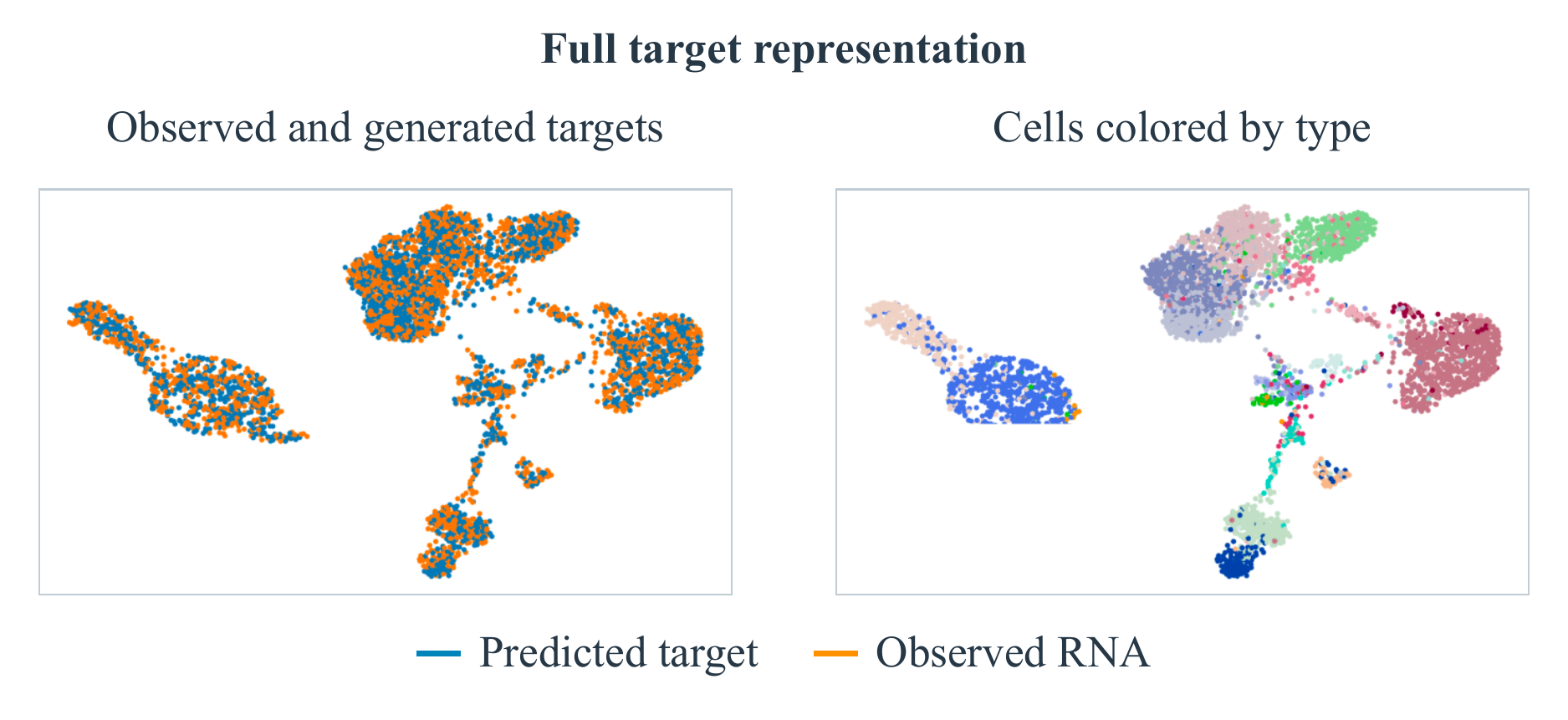}
\caption{\textbf{GENOT modality translation in the full target representation.} The two UMAPs jointly embed observed RNA targets and ATAC-to-RNA predictions. The left view distinguishes observed from generated cells, while the right view colors cells by type; generated cells inherit the type of their source cell. Mixing assesses distributional fit and coherent cell-type clusters assess alignment. Both views use the held-out 40\% of the dataset. The complete color key is given in Figure~\ref{fig:legend_cell_types}.}
\label{fig:FGW_modality_translation_summarized}
\end{figure}

\begin{figure}[!htbp]
\ContinuedFloat
\centering
\includegraphics[width=\linewidth]{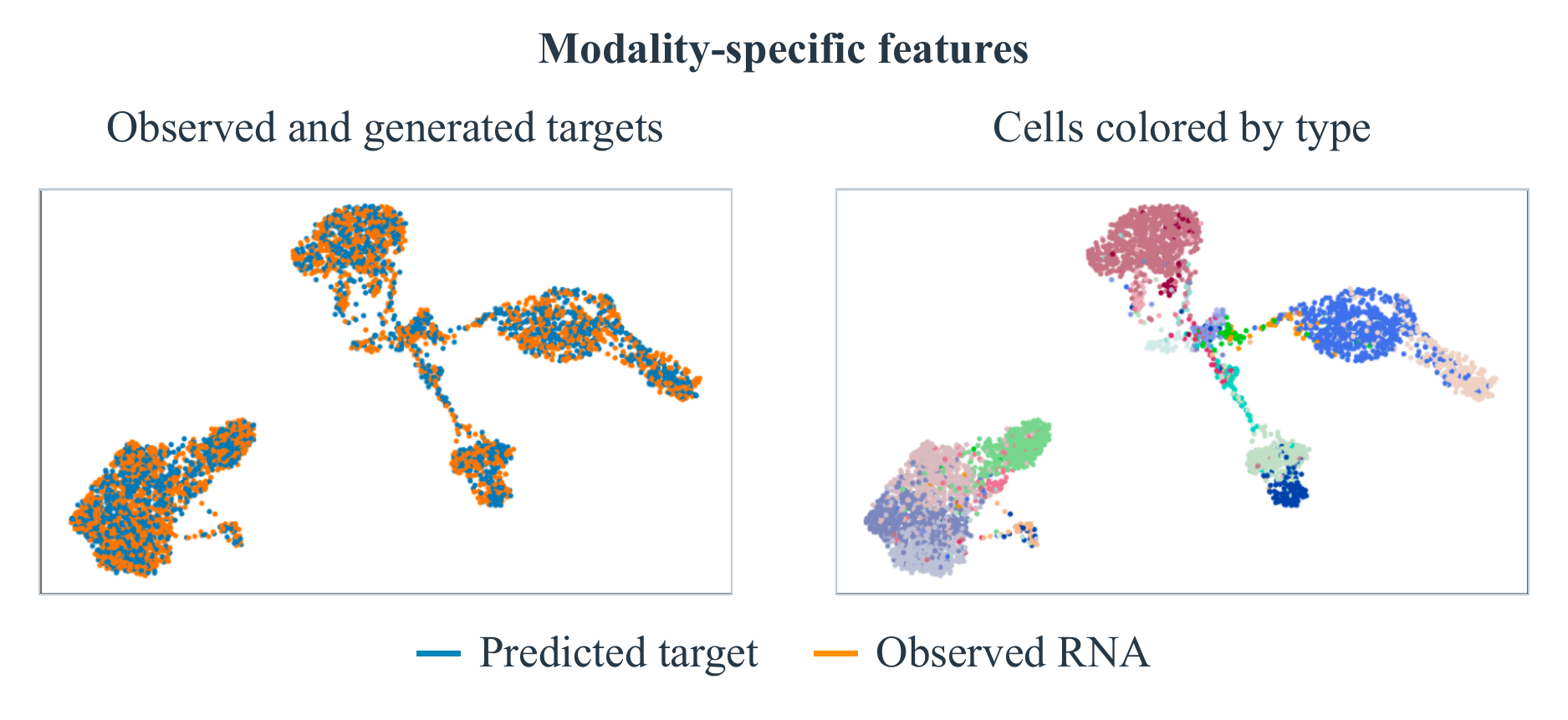}
\caption[]{\textbf{GENOT modality translation in modality-specific features alone.} The two UMAPs jointly embed observed RNA targets and ATAC-to-RNA predictions. The left view distinguishes observed from generated cells, while the right view colors cells by type; generated cells inherit the type of their source cell. Mixing assesses distributional fit and coherent cell-type clusters assess alignment. Both views use the held-out 40\% of the dataset. The complete color key is given in Figure~\ref{fig:legend_cell_types}.}
\label{fig:FGW_modality_translation_summarized-part-2}
\end{figure}

\begin{figure}[!htbp]
\ContinuedFloat
\centering
\includegraphics[width=\linewidth]{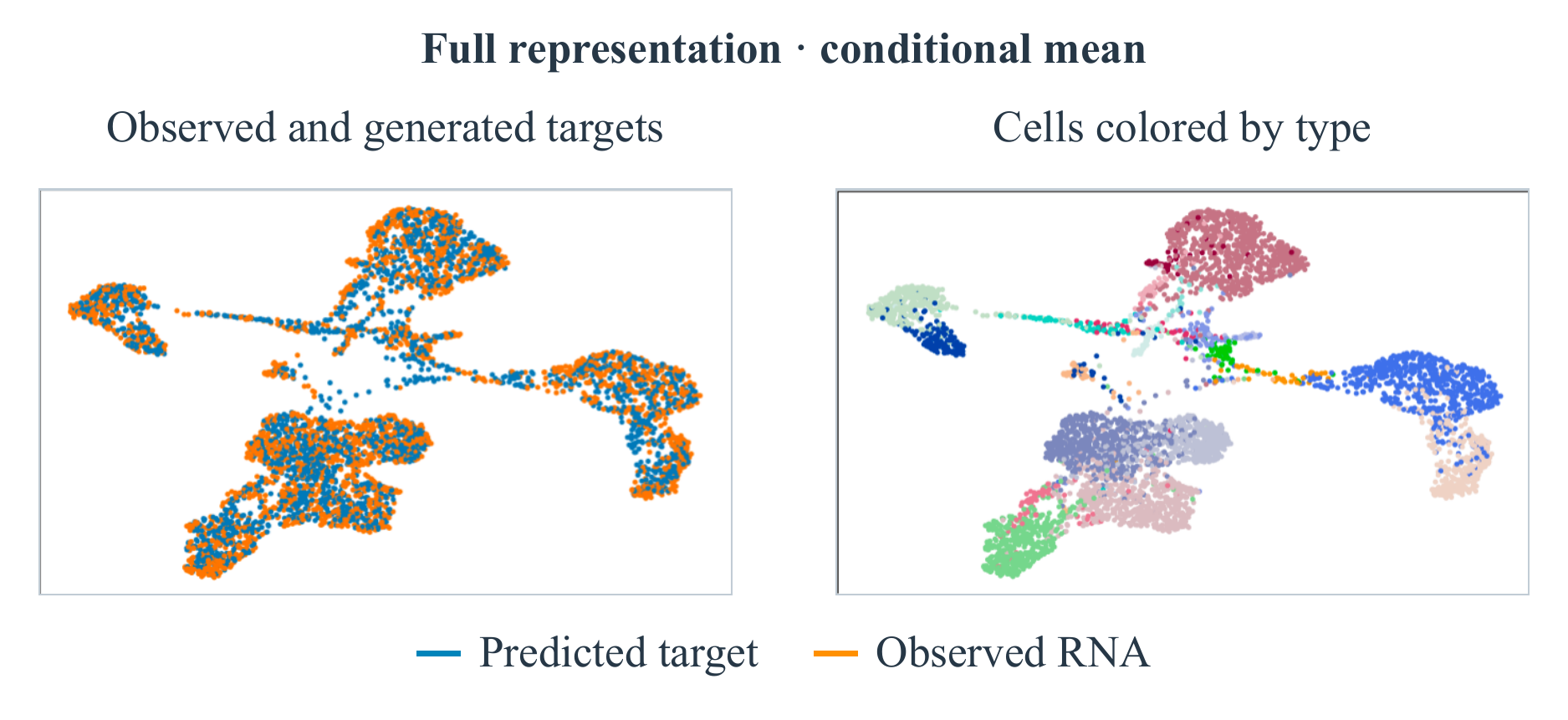}
\caption[]{\textbf{GENOT modality translation in the full representation with conditional-mean predictions.} The two UMAPs jointly embed observed RNA targets and ATAC-to-RNA predictions. The left view distinguishes observed from generated cells, while the right view colors cells by type; generated cells inherit the type of their source cell. Mixing assesses distributional fit and coherent cell-type clusters assess alignment. Both views use the held-out 40\% of the dataset. The complete color key is given in Figure~\ref{fig:legend_cell_types}.}
\label{fig:FGW_modality_translation_summarized-part-3}
\end{figure}

\begin{figure}[!htbp]
\ContinuedFloat
\centering
\includegraphics[width=\linewidth]{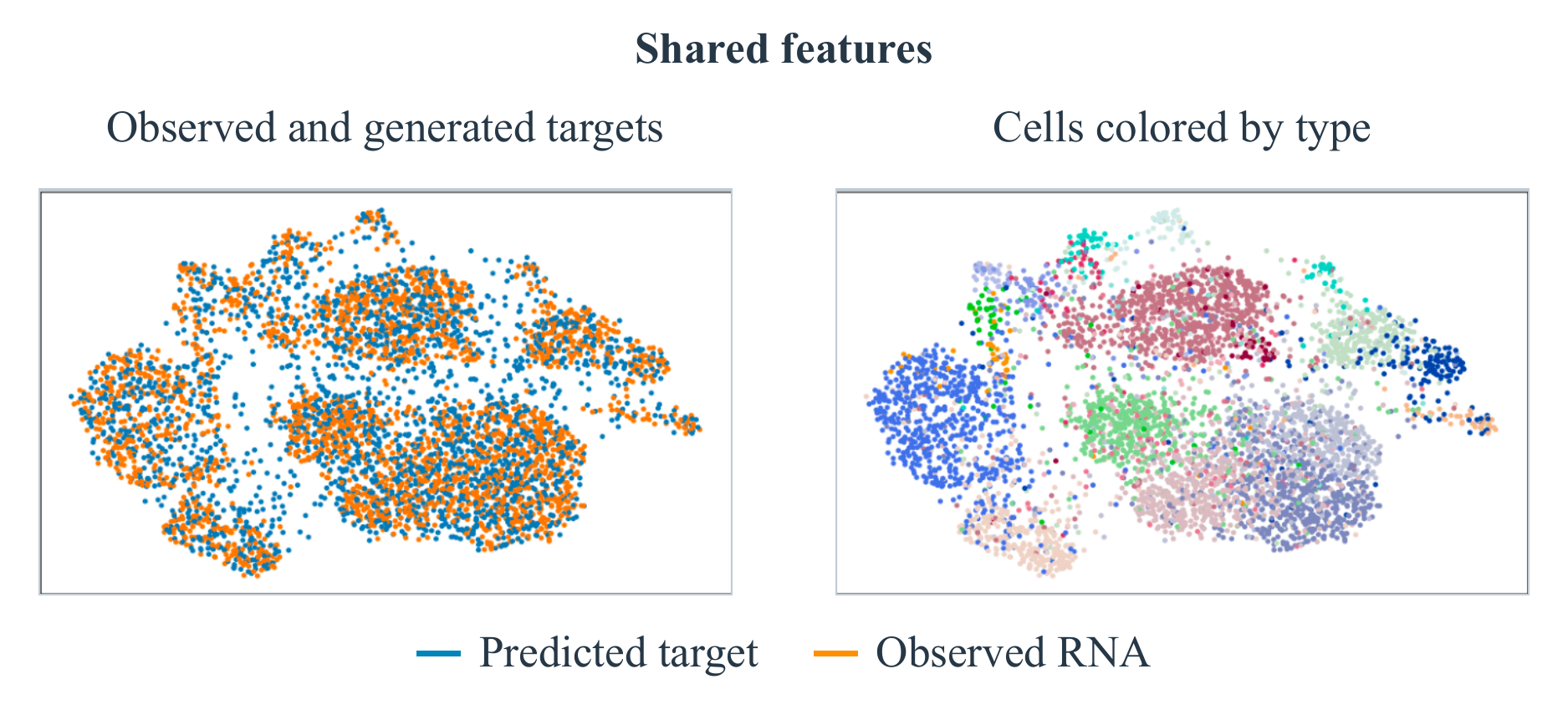}
\caption[]{\textbf{GENOT modality translation in shared features alone.} The two UMAPs jointly embed observed RNA targets and ATAC-to-RNA predictions. The left view distinguishes observed from generated cells, while the right view colors cells by type; generated cells inherit the type of their source cell. Mixing assesses distributional fit and coherent cell-type clusters assess alignment. Both views use the held-out 40\% of the dataset. The complete color key is given in Figure~\ref{fig:legend_cell_types}.}
\label{fig:FGW_modality_translation_summarized-part-4}
\end{figure}

\begin{figure}[!htbp]
\centering
\includegraphics[width=\linewidth]{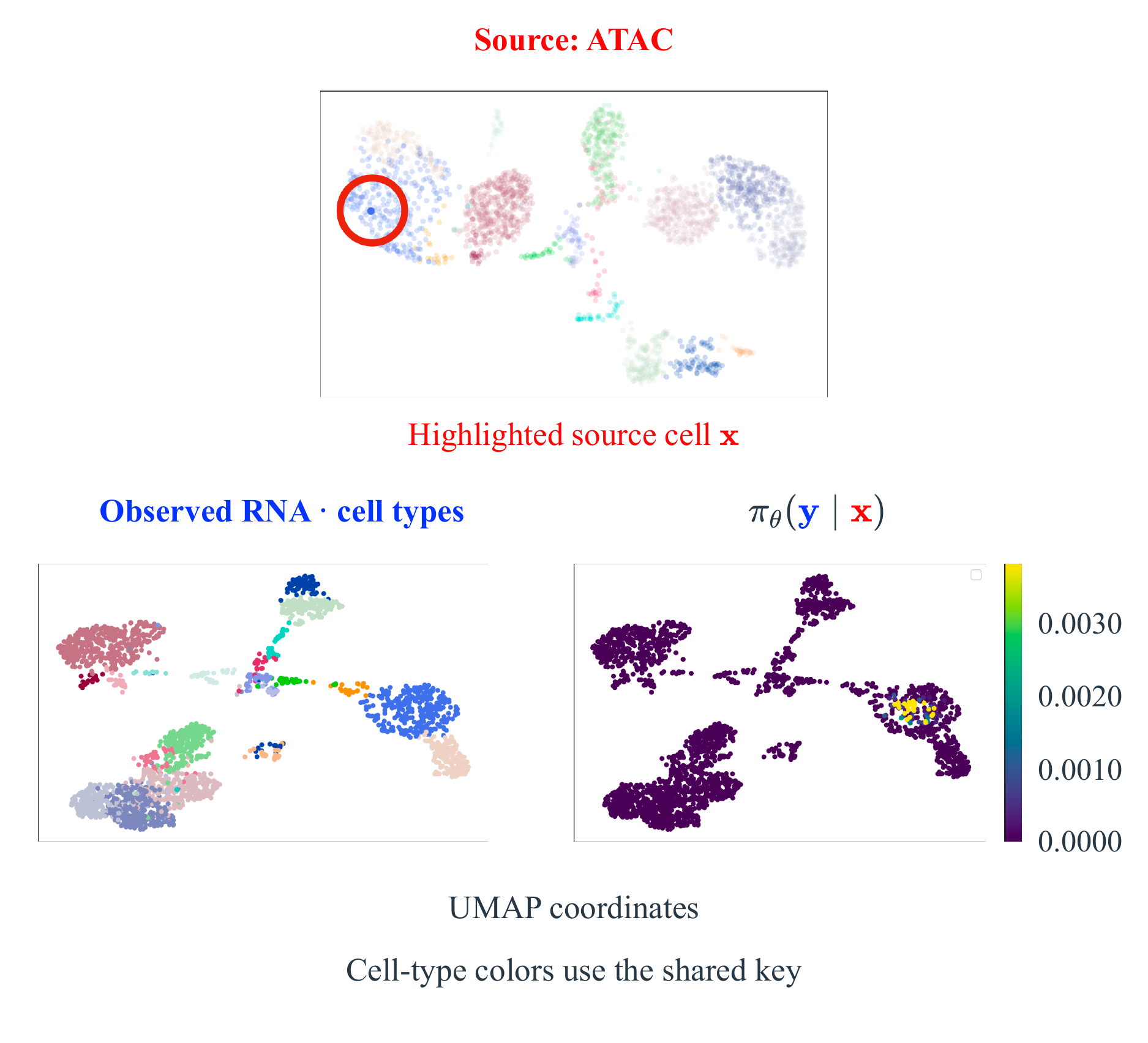}
\caption{\textbf{A cell-specific conditional distribution across modalities.} The top UMAP highlights one Erythroblast in the ATAC source space, with other cells faded for context. The lower-left UMAP shows observed RNA target cells colored by cell type. The lower-right view evaluates the GENOT conditional density, given the highlighted source cell, at each target cell. High-density regions concentrate in the Erythroblast cluster, illustrating how one source measurement gives a distribution of plausible target profiles rather than a single predicted point. Color intensity encodes the conditional density. Figure~\ref{fig:legend_cell_types} provides the cell-type color key.}
\label{fig:FGW_modality_translation_cond_density}
\end{figure}


\paragraph{Unbalanced modality translation with fused GW}\label{app:experiments_unbalancedness_FGW}

To simulate a setting where there is not a match for certain cells in the target space (RNA), we remove the cells labelled as Proerythroblasts, Erythroblasts, and Normoblasts as these cells form a lineage, developing into mature Reticulocytes (not present in the dataset). Thus, they are similar in their cellular profile while being clearly distinguishable from the remaining cells. Note that this simulates an extreme setting of class imbalances, as these cells make up for more than $20\%$ of the dataset.

While we keep the right marginals constant, as we have a true match for each cell in the target distribution, we introduce unbalancedness in the source marginals. It is important to note that the influence of the unbalancedness parameters are affected by the number of samples, as well as the entropy regularization parameter $\epsilon$. To demonstrate the robustness of GENOT with respect to hyperparameters, we still choose $\alpha=0.7$, but this time set $\varepsilon=5\cdot 10^{-3}$. We use 50-dimensional PCA-space for the Gromov term in the RNA space, 38-dimensional LSI-space for the Gromov term in the ATAC space, and a 30-dimensional VAE-embedding for the shared space.

The computation of the reweighting factors for the discrete setting is described in Section~\ref{app:regression_discrete}. We perform a random 60-40 split to divide the data into training and test set. The FOSCTTM score only considers those cells which have a true match, i.e. cells in the source distribution belonging to the Normoblast, Erythroblast, and Proerythroblast cell types are not taken into account as their true match was removed from the target distribution.

We assess the performance w.r.t. the FOSCTTM score to ensure that the model still learns meaningful results, and consider the average reweighting function $\hat{\eta}$ per cell type (Section~\ref{app:experiments_unbalancedness_FGW}). We consider two values ($\tau_1 = 0.8$ and $\tau_1=0.3$) of the left unbalancedness parameter, while $\tau_2=1.0$ as for every cell in the target distribution there exists the true match in the source distribution. Tab.~\ref{table:unbalancedness_ugenot_fgw} shows that U-GENOT learns more meaningful reweighting functions than discrete UFGW as the average reweighting function on the left-out cell types is closer to $0$, while the mean value of the reweighting function on all remaining cell types ("other") is closer to 1. At the same time, U-GENOT yields lower FOSCTTM scores and hence learns more optimal couplings.

Tab.~\ref{table:unbalancedness_ugenot_fgw_variances} shows the variance across three runs, demonstrating the stability of both the learnt reweighting function as well as the performance with respect to the FOSCTTM score.

\begin{table}[t]
\begin{center}
\begin{adjustbox}{max width=\linewidth}
\begin{tabular}{llllll}
\multicolumn{1}{c}{model ($\tau_1$)}  &\multicolumn{1}{c}{Normoblast} &\multicolumn{1}{c}{Erythroblast} &\multicolumn{1}{c}{Proerythroblast}  &\multicolumn{1}{c}{other} &\multicolumn{1}{c}{FOSCTTM} 
\\ \hline \\[-1.8ex]

Discrete UFGW (0.8)  & 0.788   & 0.820  & \textbf{0.842}  & \textbf{0.945}  & 0.258  \\
U-GENOT (0.8) & \textbf{0.622}   & \textbf{0.733} & 0.894 & 1.077 & \textbf{0.131} \\[-1.8ex]
\\ \hline \\[-1.8ex]
Discrete UFGW (0.3)  & 0.591   & 0.586  & 0.734  & 0.761  & 0.311  \\
U-GENOT (0.3) & \textbf{0.295}  & \textbf{0.430} & \textbf{0.554} & \textbf{1.186} & \textbf{0.162} \\

\end{tabular}
\end{adjustbox}
\end{center}
\caption[U-GENOT reweighting functions and FOSCTTM scores]{Mean value of the reweighting function per cluster for U-GENOT and discrete unbalanced FGW together with the FOSCTTM scores across three runs. Tab.~\ref{table:unbalancedness_ugenot_fgw_variances} reports the variances for these U-GENOT models.}
\label{table:unbalancedness_ugenot_fgw}
\end{table}

\begin{table}[t]
\begin{center}
\begin{adjustbox}{max width=\linewidth}
\begin{tabular}{llllll}
\multicolumn{1}{c}{model ($\tau_1$)}  &\multicolumn{1}{c}{Normoblast} &\multicolumn{1}{c}{Erythroblast} &\multicolumn{1}{c}{Proerythroblast}  &\multicolumn{1}{c}{other} &\multicolumn{1}{c}{FOSCTTM}  
\\ \hline \\

U-GENOT (0.8) & $3\cdot 10^{-6} $  & $2\cdot 10^{-5} $& $1\cdot 10^{-4} $ & $5\cdot 10^{-5}$ & $3\cdot 10^{-5}$ \\
U-GENOT (0.3) & $2\cdot 10^{-6} $  & $9\cdot 10^{-6} $& $5\cdot 10^{-4} $ & $8\cdot 10^{-4}$ & $9\cdot 10^{-5}$ \\
\end{tabular}
\end{adjustbox}
\end{center}
\caption[Variance of U-GENOT reweighting functions]{Variance across three runs of the cell-type mean reweighting factors and FOSCTTM scores for U-GENOT with fused GW. The corresponding means and the discrete baseline are reported in Table~\ref{table:unbalancedness_ugenot_fgw}.}
\label{table:unbalancedness_ugenot_fgw_variances}
\end{table}

Fig.~\ref{fig:fgw_modality_translation_eta} shows the mean and the 95\% confidence interval of the learnt reweighting factors per cell type. First, it is interesting to see that Normoblasts have the lowest mean of reweighting function evaluations (for both discrete UFGW and U-GENOT), which is due to them being most mature among the left out cell types and hence being furthest away in gene expression space / ATAC space from the common origin of all cells, the HSC cluster. Moreover, it is obvious that the 95\% confidence interval of the reweighting function (across cells in one cell type) is much smaller for U-GENOT than for discrete UFGW. This is desirable as cells within one cell type are very similar in their ATAC profile.

\begin{figure}[!htbp]
\centering
\includegraphics[width=\linewidth]{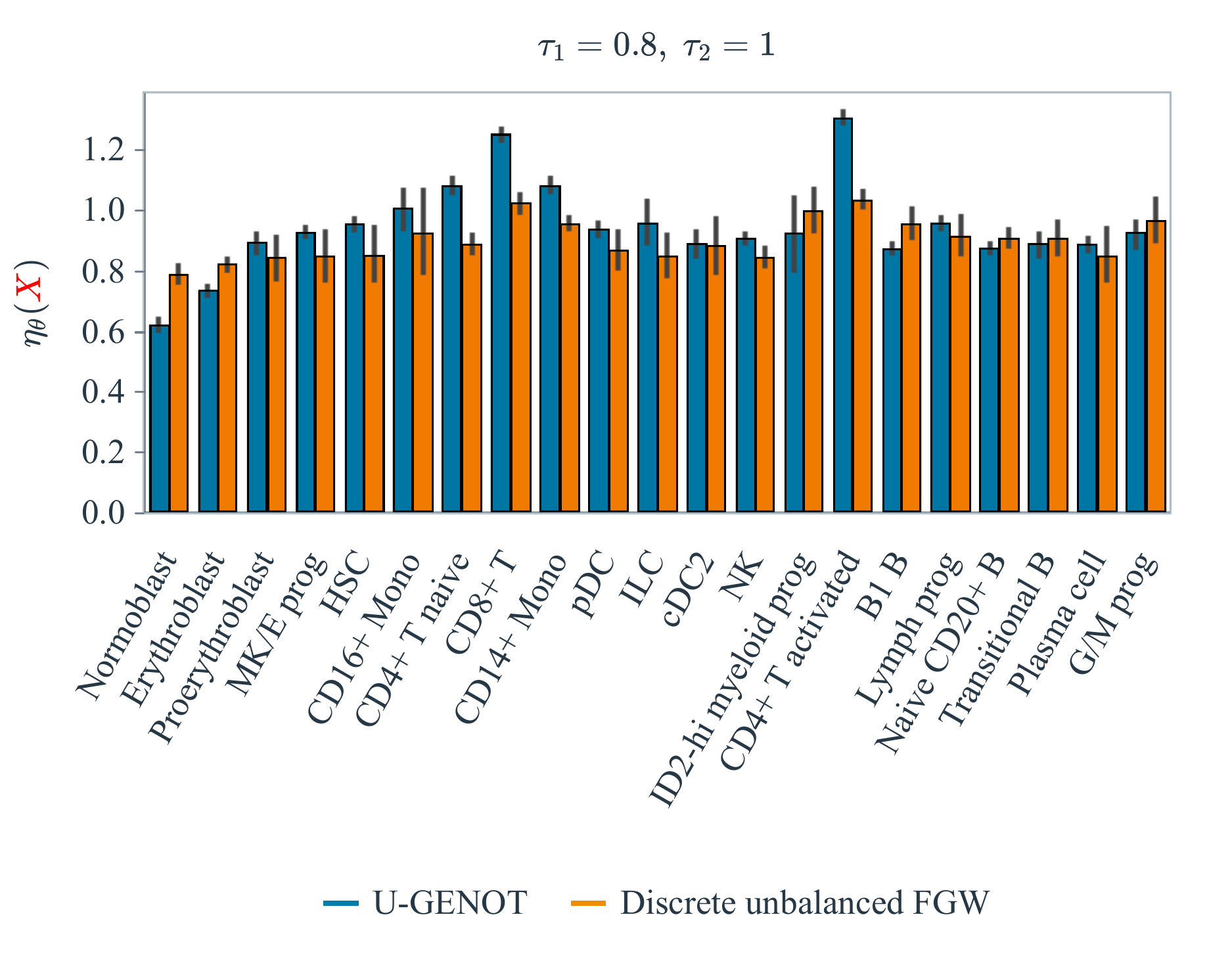}
\caption{\textbf{Cell-type-specific mass reweighting in unbalanced modality translation.} Bars compare the source reweighting function $\eta$ learned by U-GENOT with the corresponding discrete unbalanced fused-GW solution, averaged within each cell type. Values below $1$ downweight a population relative to its original mass. The target marginal is fixed ($\tau_2=1$), and this page uses source relaxation $\tau_1=0.8$. Smaller source relaxation permits stronger reweighting. Error bars show the reported 95\% confidence intervals across cells within each type. The factors encode changes in transported mass.}
\label{fig:fgw_modality_translation_eta}
\end{figure}

\begin{figure}[!htbp]
\ContinuedFloat
\centering
\includegraphics[width=\linewidth]{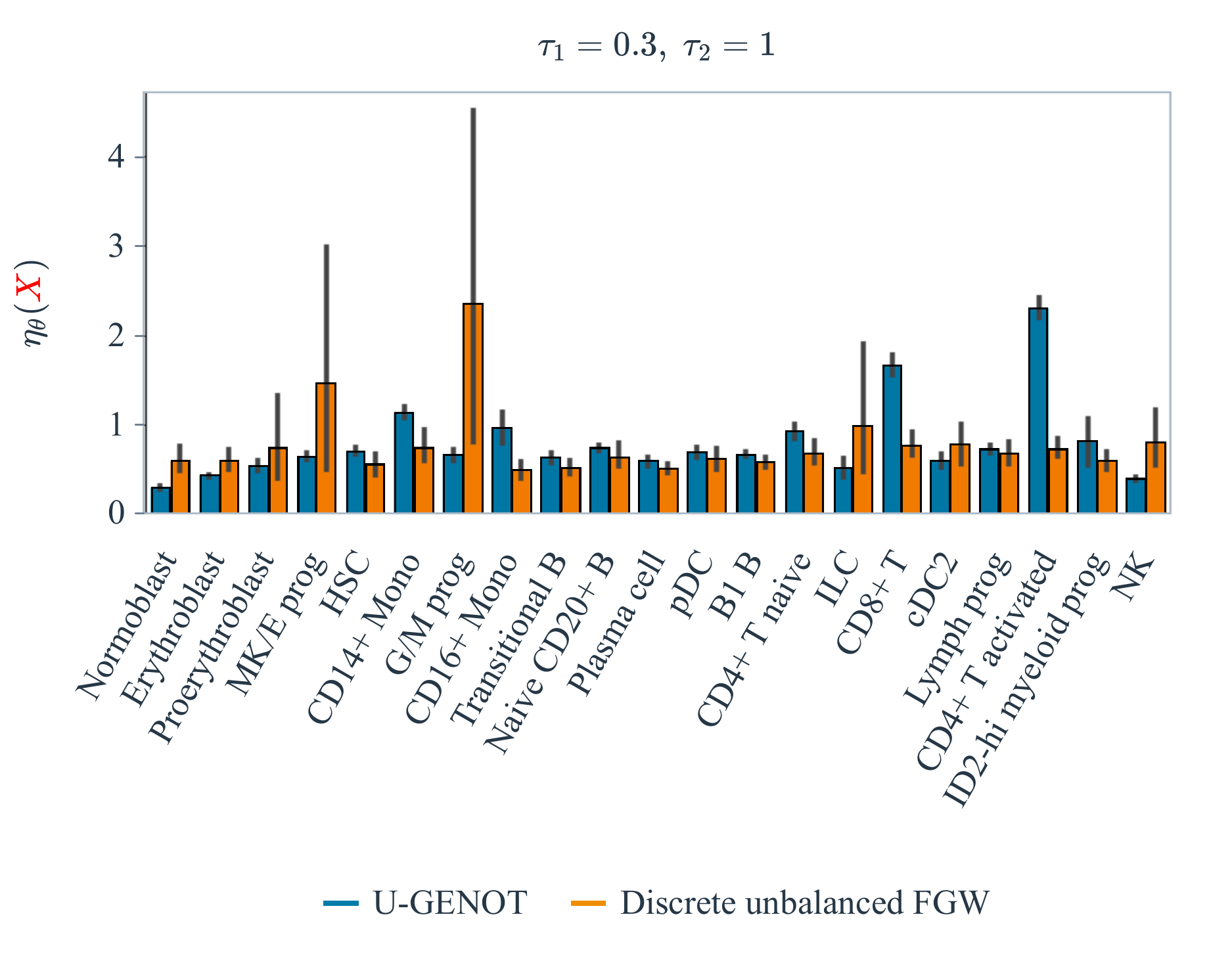}
\caption[]{\textbf{Cell-type-specific mass reweighting in unbalanced modality translation.} Bars compare the source reweighting function $\eta$ learned by U-GENOT with the corresponding discrete unbalanced fused-GW solution, averaged within each cell type. Values below $1$ downweight a population relative to its original mass. The target marginal is fixed ($\tau_2=1$), and this page uses source relaxation $\tau_1=0.3$. Smaller source relaxation permits stronger reweighting. Error bars show the reported 95\% confidence intervals across cells within each type. The factors encode changes in transported mass.}
\label{fig:fgw_modality_translation_eta-part-2}
\end{figure}

\begin{figure}[!htbp]
\centering
\includegraphics[width=\linewidth]{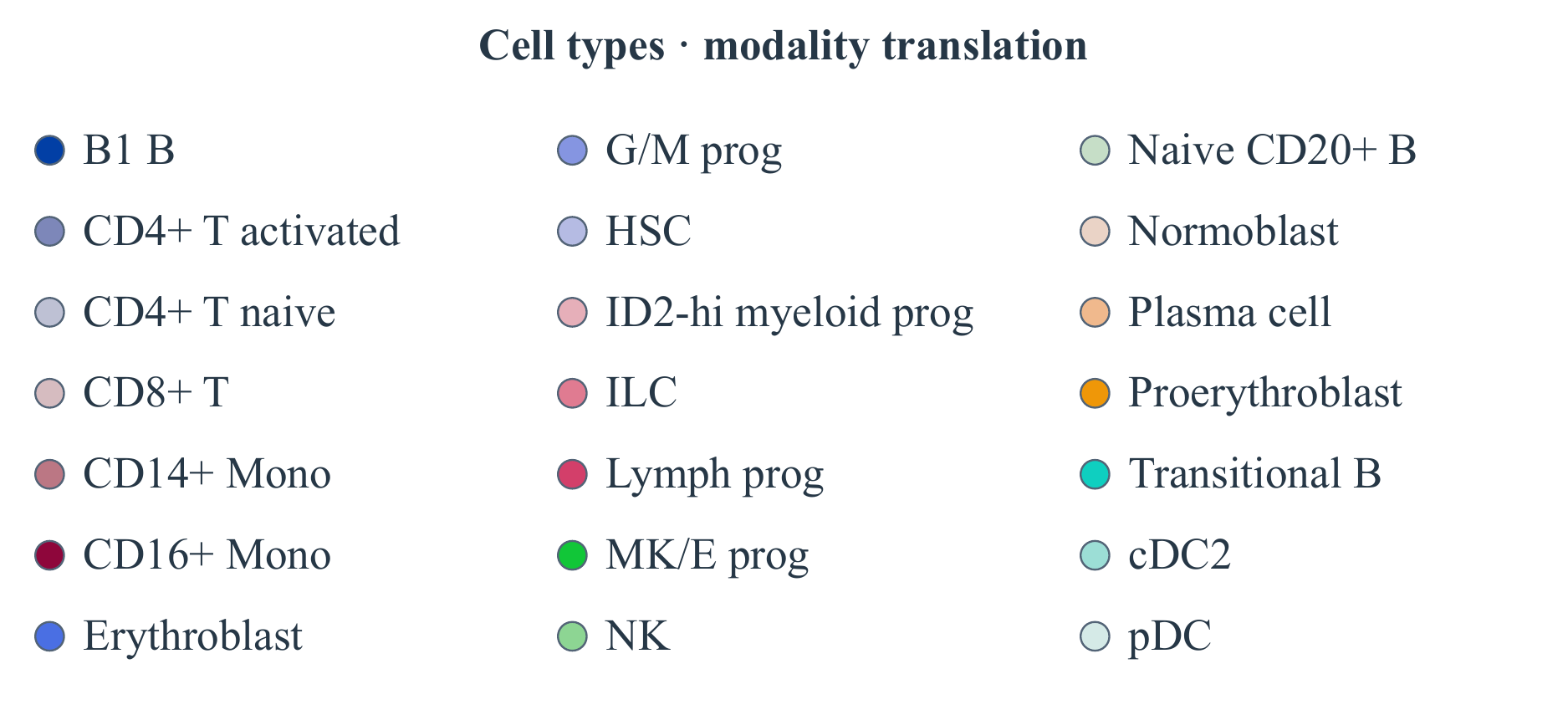}
\caption{\textbf{Cell-type color key for modality translation.} Each swatch identifies the annotated cell population used in the ATAC-to-RNA UMAPs of Figures~\ref{fig:joint_umap_both_spaces}, \ref{fig:FGW_modality_translation_summarized}, and \ref{fig:FGW_modality_translation_cond_density}. Observed cells use their dataset annotation; generated cells are colored by the annotation of the source cell on which generation was conditioned. Matching colors therefore allow the reader to follow a population across modalities and assess whether generated samples reach the corresponding target cluster.}
\label{fig:legend_cell_types}
\end{figure}

\FloatBarrier

%% file: papers/genot_neurips/sections/appendix/baselines_and_setup.tex
\section{Competing methods}\label{app:competing_methods}

\subsection{EOT benchmark in the balanced, linear case}\label{app:baselines_setup}
As results for competing methods were taken from \citet{gushchin2023building}, we refer to the original publication for details on the competing methods. For SB-CFM we follow the authors' \href{https://github.com/atong01/conditional-flow-matching/blob/main/examples/single_cell/single-cell_example.ipynb}{single-cell tutorial}. For DSBM, we follow the \href{https://github.com/yuyang-shi/dsbm-pytorch/blob/main/DSBM-Gaussian.py}{Gaussian benchmark implementation}, but increase the number of inner iterations from 10 to 50, the number of outer iterations from 40 to 80, and the batch size from 128 to 2048 to account for higher dimensionality.

\subsection{Regression for out-of-sample data points}\label{app:regression_discrete}

Out-of-sample prediction for GW has been considered in \cite{alvarez2018gromov}. Yet, their methods 
rely on an orthogonal projection, which only works if both the sample size and the feature 
dimensions are the same in both spaces. Hence, we rely on a barycentric projection for in-sample 
data points. For out-of-sample data points we project a data point onto the training set and apply 
the barycentric projection to the linear combination of points in the in-sample distribution. Let 
$\textbf{X} \in \R^{n \times d}$ 
be the matrix containing $n$ in-sample data points. 

Then, for a data point in the source distribution $\*x \in \R^d$, let
\begin{equation}
    \hat{\beta}_{\*x} = \mathrm{arg}\min_{\beta \in \R^n} \|\hat{\*x} - \textbf{X}^T \beta\|^2_2 
\end{equation}
where the sum is taken over the $n$ in-sample data points.
Moreover, let $p_i = \sum_{j=1}^m \Pi_{ij}$.
Then, the barycentric projection of a point in the source distribution is given as 
\begin{equation}
    \hat{\*y} = \sum_{i=1}^n  \frac{\hat{\beta}_i}{p_i} \sum_{j=1}^m \Pi_{ij} \*y_j \in \mathcal{Y}.
\end{equation}

Similarly, we can apply this procedure to estimate reweighting factors in the unbalanced setting. To ensure non-negativity of the reweighting function, we perform regression with non-negative weights:
\begin{equation}
\hat{\alpha}
= \mathrm{arg}\min_{\alpha \in \R_{\geq 0}^n} \|\hat{\*x} - \*X^T \alpha\|^2_2
\end{equation}
To estimate the reweighting function for a data point $\hat{x}$, the estimated left reweighting function is given as
\begin{equation}
    \hat{\eta} = \sum_{i=1}^n  \hat{\alpha}_i \eta_i \in \R
\end{equation}
where $\{\eta_i\}_{i=1}^n$ is the set of reweighting function evaluations of in-sample data points.

%% file: papers/genot_neurips/sections/appendix/implementation.tex
\section{Implementation}\label{app:implementation}

The GENOT framework is implemented in \texttt{JAX} \cite{jax2018github}. We use the discrete OT solvers provided by \texttt{OTT-JAX} \cite{cuturi2022optimal}. 

The \href{https://github.com/MUCDK/genot}{GENOT implementation and experiment code} are available online, with a modular version in \href{https://ott-jax.readthedocs.io/}{OTT-JAX} and applications in \href{https://moscot.readthedocs.io/en/stable/}{moscot}~\citep{klein2023mapping}.

\subsection{Parameterization of the vector field}
The vector field is a feed-forward neural network with three inputs: time (cyclically encoded with frequency 128), the conditioning sample, and latent noise. Each input passes through a separate block; their embeddings are concatenated and passed through another block and an output layer. Unless stated otherwise, each block has 8 layers of width 256 with \textit{silu} activations.

\subsection{Parameterization of the reweighting functions}
Reweighting functions are parameterized as feed-forward neural networks with 5 layers of width 128, followed by a final \textit{softplus} activation function to ensure strictly positive predictions for the KL fitting loss~\eqref{eq:reweighting-kl}.

\subsection{Training details}
Unless stated otherwise, experiments use the following defaults for Algorithm~\ref{alg:u-genot-main}. Parameters specific to \teal{U-GENOT} are shown in \teal{teal}.

\begin{itemize}

    \item \textbf{Batch size}: $n=1024$.
    
    \item \textbf{Entropic regularization strength}: $\varepsilon = 10^{-2}$. By default, we do not scale the cost matrices passed to discrete OT solvers.
    \teal{\item \textbf{Unbalancedness parameter}: $\tau = (1, 1)$. This means that by default, we impose the hard marginal constraints.}
    \item \textbf{Number of training iterations}: $T_\textrm{iter} = 10,000$.
    \item \textbf{Optimizer}: $\textrm{AdamW}$ with \textbf{learning rate} $\textrm{lr} = 10^{-4}$, and \textbf{weight decay} $\lambda=10^{-10}$. This is used for both, the vector field $v_{t,\theta}$, and \teal{the re-weighting functions $\eta_\theta,\xi_\theta$.}
\end{itemize}

For graph costs, we build a k-nearest-neighbor graph with \texttt{batch\_size} edges and convert distances to connectivities using a negative exponential kernel. We approximate the heat kernel using OTT-JAX's default parameters~\citep{cuturi2022optimal}.






%% file: appendices/D_gromov_monge_gap.tex
\chapter{Additional material for Chapter~\ref{chap:gromov-monge-gap}}
\label{app:gromov-monge-gap}

This appendix develops the algorithms, proofs, and experimental details for the geometry-based learning signal introduced in Chapter~\ref{chap:gromov-monge-gap}. It complements the transition from learning couplings in Chapter~\ref{chap:genot} to regularizing representation maps with the Gromov--Monge gap. The additional experiments examine encoder-gradient stability and the effect of entropic regularization. The notation for data, latent variables, and reference distributions follows Remark~\ref{rem:gmg-notation}.

\subimport{papers/gromov_monge_gap_iclr/}{sections/appendix/algorithms.tex}
\subimport{papers/gromov_monge_gap_iclr/}{sections/appendix/proofs.tex}

\subimport{papers/gromov_monge_gap_iclr/}{sections/appendix/experimental_details.tex}
\subimport{papers/gromov_monge_gap_iclr/}{sections/appendix/additional_experiments.tex}

%% file: papers/gromov_monge_gap_iclr/sections/appendix/algorithms.tex
\section{Learning Algorithms}
\label{sec:gmg-algorithms}

We provide the algorithms corresponding to each proposed learning procedure.

\begin{itemize}
    
    \item Algorithm~\ref{alg:gmg-gen} corresponds to the general GMG learning procedure detailed in Section~\ref{sec:learning-with-the-gmg}. It solves Problem~\eqref{eq:general-loss}.
    
    \item Algorithm~\ref{alg:gmg-vae} corresponds to the GMG-regularized VAE learning procedure. It solves Problem~\eqref{eq:gmg-vae}.
\end{itemize}

\begin{algorithm}[hbt!]
\setstretch{1.2}
\SetAlgoLined
\caption[General learning with the GMG]{General learning with the Gromov-Monge gap.}
\label{alg:gmg-gen}
\textbf{Data.} Source $p$, target $q$ and reference measure $r$; cost functions $c_\+X, c_\+Y$; regularization weight $\lambda$; entropic regularization scale $\varepsilon_0$; learning rate $\eta$; batch size $n$; number of iterations $K_\mathrm{iters}$; and a neural network $T_\theta$ to model the map.
\\
\textbf{Results.} Estimated Gromov-Monge map $\hat{T}_\theta$.
\\
\textbf{For} $k=1,...,K_\mathrm{iters}$ \textbf{do}: 
    \begin{itemize}
        \item Sample batches $\emp*p$, $\emp*q$, $\emp*r$.
        \item Compute the fitting loss $\Delta(T_\theta, \emp*p, \emp*q)$.
        \item Compute $\mathcal{GM}_{\emp*r, \varepsilon}^{c_\+X, c_\+Y}(T_\theta)$ using Algorithm~\ref{algo:entropic-gmg}.
        \item $\hat{\mathcal{L}}_n (\theta) \gets 
        \Delta(T_\theta, \emp*p, \emp*q) 
        + \lambda \,
        \mathcal{GM}_{\emp*r, \varepsilon}^{c_\+X, c_\+Y}(T_\theta)$ 
        \item Update $\theta$ to minimize $\hat{\mathcal{L}}_n (\theta)$.
    \end{itemize}
    
\end{algorithm}

\begin{algorithm}[hbt!]
\setstretch{1.2}
\SetAlgoLined
\caption[GMG-regularized VAE training]{GMG-regularized VAE training.}
\label{alg:gmg-vae}
\textbf{Data.} Data distribution $p_\textrm{data}$; prior $p(Z)$; cost functions $c_\+X, c_\+Y$; weights $\beta, \lambda_e, \lambda_d$; entropic regularization scale $\varepsilon_0$; learning rate $\eta$; batch size $n$; number of iterations $K_\mathrm{iters}$; encoder $e_\phi$ and decoder $d_\theta$.
\\
\textbf{Results.} Trained encoder $\hat{e}_\phi$ and decoder $\hat{d}_\theta$.
\\
\textbf{For} $k=1,...,K_\mathrm{iters}$ \textbf{do}: 
    \begin{itemize}
        \item Sample a batch $\*x_1, \ldots, \*x_n \sim p_\textrm{data}$.
        \item Encode: $\*z_i \sim q_\phi(\*z | \*x_i)$ for each $i$.
        \item Decode: $\hat{\*x}_i = d_\theta(\*z_i)$ for each $i$.
        \item Compute reconstruction: $\mathcal{L}_\textrm{rec} \gets -\tfrac{1}{n}\sum_{i=1}^n \log p_\theta(\*x_i | \*z_i)$.
        \item Compute prior matching: $\mathcal{L}_\textrm{KL} \gets \tfrac{1}{n}\sum_{i=1}^n D_\textrm{KL}(q_\phi(\*z|\*x_i) \| p(\*z))$.
        \item If $\lambda_e > 0$: compute $\mathcal{GM}_{\emp*{r_e}, \varepsilon}^{c_\+X, c_\+Y}(e_\phi)$ with $r_e = p_\textrm{data}$ using Algorithm~\ref{algo:entropic-gmg}.
        \item If $\lambda_d > 0$: compute $\mathcal{GM}_{\emp*{r_d}, \varepsilon}^{c_\+X, c_\+Y}(d_\theta)$ with $r_d = e_\phi \sharp p_\textrm{data}$ using Algorithm~\ref{algo:entropic-gmg}.
        \item $\hat{\mathcal{L}}_n(\theta, \phi) \gets 
        \mathcal{L}_\textrm{rec}
        + \beta \, \mathcal{L}_\textrm{KL}
        + \lambda_e \, \mathcal{GM}_{\emp*{r_e}, \varepsilon}^{c_\+X, c_\+Y}(e_\phi)
        + \lambda_d \, \mathcal{GM}_{\emp*{r_d}, \varepsilon}^{c_\+X, c_\+Y}(d_\theta)$.
        \item Update $(\theta, \phi)$ to minimize $\hat{\mathcal{L}}_n(\theta, \phi)$.
    \end{itemize}
    
\end{algorithm}

%% file: papers/gromov_monge_gap_iclr/sections/appendix/proofs.tex

\section{Additional Background}
\label{app:background}
\subsection{Reminders on Monge and Kantorovich OT}

This section recalls the Monge and Kantorovich formulations introduced in Chapter~\ref{chap:ot-background}, using the notation of Chapter~\ref{chap:gromov-monge-gap}. These formulations provide the comparison problems used in the Gromov--Monge gap proofs below. The conditional-positivity definitions that follow also support the rebalancing arguments of Chapter~\ref{chap:genot}.

\paragraph{Monge Formulation.} Instead of intra-domain cost functions, we consider here an \textit{inter-domain} continuous cost function \(c : \mathcal{X} \times \mathcal{Y} \to \R\). This assumes that we have a meaningful way to compare elements \(\*x, \*y\) from the source and target domains. The \citet{Monge1781} problem~\ref{eq:bg-monge} between \( p \in \mathcal{P}(\mathcal{X})\) and \( p \in \mathcal{P}(\mathcal{Y})\) consists of finding a map \(T: \mathcal{X} \to \mathcal{Y}\) that push-forwards \( p\) onto \( p\), while minimizing the average displacement cost quantified by $c$
\begin{equation}
\tag*{(MP)}
\inf_{T:T\sharp p= p} \int_\+X c(\*x, T(\*x)) \diff p(\*x)\,.
\end{equation}
We call any solution $T^\star$ to this problem a Monge map between $ p$ and $ q$ for cost $c$. 
Similarly to the Gromov-Monge Problem~\ref{eq:bg-gromov-monge}, solving the Monge Problem~\ref{eq:bg-monge} is difficult, as the constraint set is not convex and might be empty, especially when $ p, q$ are discrete. 

\paragraph{Kantorovich Formulation.} Instead of transport maps, the \citeauthor{kantorovich1942transfer} problem~\ref{eq:kantorovich-problem} seeks a couplings $\pi \in \Pi( p,  q)$:
\begin{equation}
\label{eq:kantorovich-problem}
\tag*{(KP)}
\mathrm{W}( p, q) := \min_{\pi \in \Pi( p,  q)} \int_{\+X\times\+Y} c(\*x, \*y) \diff\pi(\*x, \*y)\,.
\end{equation}
An optimal coupling $\pi^\star$ solution of~\ref{eq:kantorovich-problem}, always exists. Studying the equivalence between~\ref{eq:bg-monge} and \ref{eq:kantorovich-problem} is easier than in the Gromov-Monge and Gromov-Wasserstein cases. Indeed,
when~\ref{eq:bg-monge} is feasible, the Monge and Kantorovich formulations coincide and $\pi^\star = (\Id, T^\star)\sharp p$. 

\subsection{Conditionally Positive Kernels}

In this section, we recall the definition of a conditionally positive kernel, which is involved in multiple proofs relying on the linearization of the Gromov-Wasserstein problem as a Kantorovich problem. 

\begin{definition}[Conditionally positive definite kernel]
\label{def:gmg-conditional-kernel}
A kernel $k : \R^d \times \R^d \rightarrow \R$ is CPD, i.e., conditionally positive, if it is symmetric and for any $\*x_1, ..., \*x_n \in \R^d$ and $\*a \in \R^n$ s.t.\ $\*a^\top\*1_n = 0$, one has 
$$
\sum_{i,j=1}^n \*a_i \*a_j \, k(\*x_i, \*x_j) \geq 0 
$$
\end{definition}

CPD include all positive kernels, such as the inner-product $k(\*x, \*x') = \langle \*x , \*x'\rangle$, or the cosine similarity $k(\*x, \*x') = \textrm{cos-sim}(\*x, \*x') = \langle \tfrac{\*x}{\|\*x\|_2} , \tfrac{\*x'}{\|\*x'\|_2} \rangle$, but also the (scaled) negative squared Euclidean distance $k(\*x, \*x') = - \alpha \| \*x -\*x'\|_2^2$, $\alpha > 0$. Therefore, each of the costs of interest is either a conditionally positive kernel - for the inner product and the cosine distance - or its opposite is - for the squared Euclidean distance. Additionally, CPD kernels also include more exotic cost functions, such as:

\begin{itemize}
\item The RBF kernel $k(\*x, \*x') = \exp(-\|\*x - \*y\|_2^2/\gamma), \gamma >0$.
\item The power kernel $k(\*x, \*x') = - \|\*x - \*x'\|_2^p, 0 < p < 2$. 
\item The thin plate spline kernel $k(\*x, \*x') = \|\*x - \*x'\|_2^2\log(\|\*x-\*x')$
\item The inverse multi-quadratic kernel $k(\*x, \*x') = 1 / \sqrt{\|\*x - \*x'\|_2^2 + c^2}, c\in \R$. 
\end{itemize}

As a result, the family of CPD kernels includes a large variety of cost functions, which can be used to define various~\ref{def:gromov-monge-gap}s.

\section{Proofs}
\label{app:gmg-proofs}

\subsection{The GMG characterizes Gromov-Monge Optimality}
\label{sec:gmg-equals-0}

We show here that if $\mathcal{GM}_r^{c_\+X, c_\+Y}(T) = 0$, then $T$ is a Gromov-Monge map between $r$ and $T\sharp r$ for costs $c_\+X,c_\+Y$. The argument exploits the fact that deterministic couplings (induced by maps) are a subset of all couplings, giving a lower bound on the Gromov--Monge cost, and $\mathcal{GM}_r^{c_\+X, c_\+Y}(T)=0$ provides the matching upper bound.

\textbf{Lower bound.} As the set of deterministic couplings $\{\pi_F \eqdef (\mathrm{I}_d, F)\sharp r \mid F:\+X\to\+Y\,, F\sharp r = T \sharp r\} \subset \Pi(r, T\sharp r)$, minimizing over all couplings is at most as costly as minimizing over maps alone. Therefore:
\begin{equation}
\label{eq:gmg-equals-0-eq-1}
    \inf_{F\sharp r = T\sharp r}\int_{\+X\times\+X} (c_\+X(\*x,\*x')-c_\+Y(F(\*x),F(\*x')))^2 \diff r(\*x)\diff r(\*x') \geq GW_{c_\+X, c_\+Y}(r, T\sharp r)
\end{equation}

\textbf{Matching upper bound.} On the other hand, if $\mathcal{GM}_r^{c_\+X, c_\+Y}(T) = 0$, the distortion of $T$ equals the Gromov--Wasserstein cost:
\begin{equation}
\label{eq:gmg-equals-0-eq-2}
    GW_{c_\+X, c_\+Y}(r, T\sharp r) = \int_{\+X\times\+X} (c_\+X(\*x,\*x')-c_\+Y(T(\*x),T(\*x')))^2 \diff r(\*x)\diff r(\*x')
\end{equation}
In words, the distortion achieved by $T$ equals the GW cost, meaning no coupling---deterministic or not---can achieve lower distortion.

\textbf{Conclusion.} Combining Eq.~\eqref{eq:gmg-equals-0-eq-1} and Eq.~\eqref{eq:gmg-equals-0-eq-2}, we get 
\begin{equation}
\begin{split}
    & \inf_{F\sharp r = T\sharp r}\int_{\+X\times\+X} (c_\+X(\*x,\*x')-c_\+Y(F(\*x),F(\*x')))^2 \diff r(\*x)\diff r(\*x') \\
    = & \int_{\+X\times\+X} (c_\+X(\*x,\*x')-c_\+Y(T(\*x),T(\*x')))^2 \diff r(\*x)\diff r(\*x')
\end{split}
\end{equation}
As $T$ naturally satisfies the marginal constraint $T\sharp r = T\sharp r$, it achieves the infimum. We conclude that $T$ is a Gromov-Monge map between $r$ and $T\sharp r$ for costs $c_\+X,c_\+Y$. 

\subsection{On rescaling the costs matrices in the entropic GW solver}
\label{sec:rescaling-costs}

In practice, the intra-domain costs $c_\+X$ and $c_\+Y$ may have very different scales. We show that rescaling the cost matrices is equivalent to adjusting the entropic regularization strength, which provides a principled way to handle scale mismatches.

We recall, from \eqref{eq:bg-entropic-gw}, that
\begin{equation}
GW_\varepsilon(\emp*p, \emp*q) = \min_{\*P \in U_n} \sum_{i,j,i',j'=1}^n (\*C_{\+X_{i,i'}}-\*C_{\+Y_{j,j'}})^2 \, \*P_{i,j}\*P_{i',j'}  - \varepsilon H(\*P)\,.
\end{equation}
By developping each terms, and using the fact that $\*P\in U_n$, we get

\begin{equation}
\begin{split}
GW_\varepsilon(\emp*p, \emp*q) 
& = 
\min_{\*P \in U_n}
\tfrac{1}{n^2} \langle \*C_\+X^{\odot 2} \*1_n, \*1_n \rangle + \tfrac{1}{n^2} \langle \*C_\+Y^{\odot 2} \*1_n, \*1_n \rangle - 2 \langle \*C_\+X\*P\*C_\+Y , \*P \rangle
- \varepsilon H(\*P) \\
& = 
\tfrac{1}{n^2} \langle \*C_\+X^{\odot 2} \*1_n, \*1_n \rangle + \tfrac{1}{n^2} \langle \*C_\+Y^{\odot 2} \*1_n, \*1_n \rangle + 
\min_{\*P \in U_n}
- 2 \langle \*C_\+X\*P\*C_\+Y , \*P \rangle
- \varepsilon H(\*P)\,
\end{split}
\end{equation}
where $ \*C_\+X^{\odot 2} = \*C_\+X \odot \*C_\+X$, with $\odot$ the Hadamard (i.e., elementwise) product, and similarly for $\*C_\+Y^{\odot 2}$.
As we can see that the two terms on the left do not depend on $\*P$, they do not impact the minimization, an OT coupling $\*P^\star$ solving the problem satisfies:
\begin{equation}
\begin{split}
\*P^\star \in \argmin_{\*P \in U_n} \, 
- 2 \langle \*C_\+X\*P\*C_\+Y , \*P \rangle
- \varepsilon H(\*P)\,.
\end{split}
\end{equation}
As a result, if we now replace $\*C_\+X$ and $\*C_\+Y$ by $\*C_\+X/\texttt{stat}(\*C_\+X)$ and $\*C_\+Y/\texttt{stat}(\*C_\+Y)$, respectively, the new OT coupling $\tilde{\*P}^\star$ solving the problem satisfies
\begin{equation}
\begin{split}
& \tilde{\*P}^\star \in \argmin_{\*P \in U_n} \,
- 2 \langle \frac{\*C_\+X}{\texttt{stat}(\*C_\+X)}\*P\frac{\*C_\+Y}{\texttt{stat}(\*C_\+Y)} , \*P \rangle
- \varepsilon H(\*P)\, \\
\Leftrightarrow \quad
& \tilde{\*P}^\star \in \argmin_{\*P \in U_n} \,
- \frac{2}{{\texttt{stat}(\*C_\+X)}\cdot\texttt{stat}(\*C_\+Y)} \langle \*C_\+X\*P\*C_\+Y , \*P \rangle
- \varepsilon H(\*P)\, \\
\Leftrightarrow \quad
& \tilde{\*P}^\star \in \argmin_{\*P \in U_n} \,
- 2 \langle \*C_\+X\*P\*C_\+Y , \*P \rangle
- \texttt{stat}(\*C_\+X)\cdot\texttt{stat}(\*C_\+Y) \cdot \varepsilon H(\*P)\,,
\end{split}
\end{equation}
where in the last line, we use the fact that $\texttt{stat}(\*C_\+X),\texttt{stat}(\*C_\+Y)>0$. This yields the desired equivalence on scaling the cost matrix and adapting the entropic regularization strength. This result is practically useful: rather than manually tuning $\varepsilon$ for each pair of cost matrices, one can normalize the costs and keep $\varepsilon$ fixed.

\subsection{Positivity of the Entropic GMG estimator}
\label{sec:positivity-entropic-estimator}

The strict positivity of the entropic GMG follows from the fact that entropic regularization strictly decreases the GW cost below the unregularized value, thereby increasing the gap.

Recall that 
\begin{align*}
\begin{split}
\mathcal{GM}_{\emp*r, \varepsilon}^{c_\+X, c_\+Y}(T) 
& = \mathcal{D}_{r_n}^{c_\+X,c_\+Y}(T) - GW_{\varepsilon}(\emp*r, T \sharp \emp*r)\, \\
& = \mathcal{D}_{r_n}^{c_\+X,c_\+Y}(T) - \min_{\*P \in U_n} \sum_{i,j,i',j'=1}^n (c_\+X(\*x_i,\*x_j) - c_\+Y(\*y_i,\*y_j))^2 \*P_{ij}\*P_{i'j'}  - \varepsilon H(\*P)\,,
\end{split}
\end{align*}
 For any coupling $\*P \in U_n$, since $-\varepsilon H(\*P)  = -\varepsilon \sum_{i,j=1}^n \*P_{ij} \log(\*P_{ij}) < 0$, one has:
$$\sum_{i,j,i',j'=1}^n (c_\+X(\*x_i,\*x_j) - c_\+Y(\*y_i,\*y_j))^2 \*P_{ij}\*P_{i'j'} -\varepsilon H(\*P) < \sum_{i,j,i',j'=1}^n (c_\+X(\*x_i,\*x_j) - c_\+Y(\*y_i,\*y_j))^2 \*P_{ij}\*P_{i'j'}$$
As a result, applying minimization on both sides yields
\[
GW_{\varepsilon}(\emp*r, T \sharp \emp*r) < GW_{0}(\emp*r, T \sharp \emp*r) = GW_{c_\+X, c_\+Y}(\emp*r, T \sharp \emp*r).
\]
Therefore,
$$
\mathcal{GM}_{r_n, \varepsilon}^{c_\+X, c_\+Y}(T) > \mathcal{GM}_{r_n, 0}^{c_\+X, c_\+Y}(T) = \mathcal{GM}_{r_n}^{c_\+X, c_\+Y}(T)\geq 0. 
$$
As with the Monge gap (Appendix~\ref{sec:positivity}), the entropic regularization introduces a controlled bias that makes the GMG strictly positive, which is beneficial for gradient-based optimization as it eliminates flat regions near zero.

\subsection{Proofs of Prop.~\ref{prop:gmg-more-do-less}}
\label{sec:gmg-more-do-less}

\begin{restateresult}
\PropMoreDoLess*
\end{restateresult}

\begin{proof}
The proof mirrors the Monge gap analogue (Prop.~\ref{prop:more-do-less} in the Monge gap chapter), but uses the linearization of the GW problem to reduce it to a classical OT setting where cyclical monotonicity arguments apply. We proceed in four steps.

Let $T,  r,  s$ as described and suppose that $\mathcal{GM}_r^{c_\+X, c_\+Y}(T)=0$.

\textbf{Step 1: GW-optimality implies Kantorovich-optimality for the linearized cost.} Since $\mathcal{GM}_r^{c_\+X, c_\+Y}(T)=0$, the coupling $\pi^r := (\mathrm{Id}, T)\sharp r$ is an optimal Gromov-Wasserstein coupling, solution of Problem~\ref{eq:gromov-wasserstein-problem} between $r$ and $T \sharp r$ for costs $c_\+X$ and $c_\+Y$. By \citep[Theorem~3]{sejourne2023the-unbalanced-gromov}---which states that for CPD kernels, a GW-optimal coupling is also Kantorovich-optimal for the linearized cost obtained by fixing one copy of $\pi$ in the quadratic objective---$\pi^r$ is an optimal Kantorovich coupling, solution of Problem~\ref{eq:kantorovich-problem} between $r$ and $T\sharp r$ for the linearized cost:
\begin{equation}
    \tilde{c} : (\*x, \*y) \in \+X \times \+Y \mapsto \int_{\+X\times\+Y} \tfrac{1}{2} |c_\+X(\*x,\*x') - c_\+Y(\*y,\*y')|^2 \diff\pi^r(\*x',\*y')
\end{equation}

\textbf{Step 2: Continuity of the linearized cost.} The linearized cost $\tilde{c}$ is continuous (hence uniformly continuous on the compact $\+X \times \+Y$) by Lebesgue's dominated convergence theorem: the integrand $(\*x, \*y, \*x', \*y') \mapsto |c_\+X(\*x, \*x') - c_\+Y(\*y,\*y')|^2$ is continuous (as $c_\+X$ and $c_\+Y$ are continuous) and bounded on the compact $(\+X \times \+Y)^2$, and $\pi^r$ has finite mass.

\textbf{Step 3: $\tilde{c}$-cyclical monotonicity transfers to subsets.} By \Cref{thm:bg-cyclical-monotonicity}---which states that the support of an optimal coupling is $c$-cyclically monotone---$\supp\left(\pi^r \right)$ is a $\tilde{c}$-CM set. Now, defining $\pi^s = (\Id, T)\sharp s$, since $\supp(s) \subset \supp(r)$, for any $\*x \in \supp(s)$ the pair $(\*x, T(\*x))$ also belongs to $\supp(\pi^r)$, so $\supp(\pi^s) \subset \supp(\pi^r)$. Since $\tilde{c}$-cyclical monotonicity is a set property that transfers to subsets, $\supp(\pi^s)$ is also $\tilde{c}$-CM.

\textbf{Step 4: Conclusion.} Since $\+X \times \+Y$ is compact and $\tilde{c}$ is uniformly continuous, by \Cref{thm:bg-cyclical-monotonicity}---which states that $\tilde{c}$-CM support implies coupling optimality---the coupling $\pi^s$ is Kantorovich-optimal between its marginals $s$ and $T\sharp s$ for cost $\tilde{c}$. By re-applying \citep[Theorem~3]{sejourne2023the-unbalanced-gromov} in the reverse direction (linear optimality implies quadratic optimality for CPD kernels), $\pi^s$ solves the Gromov-Wasserstein problem between $s$ and $T\sharp s$ for costs $c_\+X$ and $c_\+Y$. Therefore, $T$ is a Gromov-Monge map between $s$ and $T\sharp s$, and $\mathcal{GM}_s^{c_\+X, c_\+Y}(T)=0$.
\end{proof}


\subsection{Proofs of Thm.~\ref{thm:weak-convexity}}

\begin{restateresult}
\WeakConvexity*
\end{restateresult}

Before proving Thm.~\ref{thm:weak-convexity}, we first demonstrate some \textbf{technical results} that will be useful later.

\paragraph{Reformulation of the empirical GMG using permutations.} We first prove a general result showing that GW couplings between same-size uniform empirical measures are always permutation matrices when costs are CPD; the discrete-permutation reformulation of the GMG then follows immediately.

We start by showing that $\mathcal{GM}_{\emp*r}^{c_\+X, c_\+Y}(T)$ is always the sub-optimality gap of $T$ in Prob.~\ref{eq:bg-gromov-monge} between $r_n$ and $T\sharp r_n$. This occurs because Prob.~\ref{eq:bg-gromov-monge} and Prob.~\ref{eq:gromov-wasserstein-problem} coincide when applied between empirical measures on the same number of points. In other words, we can reformulate Prob.~\ref{eq:gromov-wasserstein-problem} between $r_n$ and $T\sharp r_n$ using permutation matrices, instead of (plain) couplings.

\begin{restatable}{proposition}{Permutation}
\label{prop:discrete-permutation}
The empirical GMG reads
\begin{align}
\label{eq:gromov-gap-estimator}
\begin{split} 
\mathcal{GM}_{\emp*r}^{c_\+X, c_\+Y}(T) =
 \mathcal{D}_{\emp*r}^{c_\+X,c_\+Y}(T) - 
 \min_{\sigma \in \mathcal{S}_n} \tfrac{1}{n^2} \sum_{i,j=1}^n \left(c_\+X(\*x_i, \*x_j) - c_\+Y(T(\*x_{\sigma(i)}), T(\*x_{\sigma(j)}))\right)^2
\end{split}
\end{align}
\end{restatable}

\begin{proof}

We first show a more general results, stating that when $c_\+X, c_\+Y$ are conditionally positive kernels (see~\ref{def:gmg-conditional-kernel}), the discrete GW couplings between uniform, empirical distributions supported on the same number of points, ae permutation matrices. 

\begin{proposition}[Equivalence between Gromov-Monge and Gromov-Wasserstein problems in the discrete case.]
\label{prop:equivalence-gm-gw}
    Let $\emp* p = \tfrac{1}{n} \sum_{i=1}^n \delta_{\*x_i}$ and $\emp* q = \tfrac{1}{n} \sum_{i=1}^n \delta_{\*y_i}$ two uniform, empirical measures, supported on the same number of points.  We denote by $P_n = \{ \*P \in \R^{n\times n}, \exists \sigma \in \mathcal{S}_n, \*P_{ij} := \delta_{j, \sigma(i)}\}$ the set set of permutation matrices.  
    Assume that $c_\+X$ and $c_\+Y$ (or $- c_\+X$ and $- c_\+Y$) are conditionally positive kernels (see~\ref{def:gmg-conditional-kernel}). 
    Then, the GM and GW formulations coincide, in the sense that we can restrict the GW problem to permutations, namely
\begin{equation}
\begin{split}
    GW_{c_\+X, c_\+Y}(\emp* p, \emp* p) 
    & = \min_{\*P\in U_n} \sum_{i,j,i',j'=1}^n (c_\+X(\*x_i, \*x_{i'}) - c_\+Y(\*y_j, \*y_{j'}))^2\*P_{ij}\*P_{i'j'} \\
    & = \tfrac{1}{n^2} \min_{\*P\in P_n} \sum_{i,j,i',j'=1}^n (c_\+X(\*x_i, \*x_{i'}) - c_\+Y(\*y_j, \*y_{j'}))^2\*P_{ij}\*P_{i'j'} \\
    & = \tfrac{1}{n^2} \min_{\sigma \in \mathcal{S}_n}
    \sum_{i,j=1}^n (c_\+X(\*x_i, \*x_{j}) - c_\+Y(\*y_{\sigma(i)}, \*y_{\sigma(j)}))^2
\end{split}
\end{equation}
\end{proposition}


\begin{proof} 

Let $\*P^\star \in U_n$ solution of the Gromov-Wasserstein between $\emp* p$ and $\emp* p$, i.e.
$$
\*P^\star \in \argmin_{\*P\in U_n} \sum_{i,j,i',j'=1}^n (c_\+X(\*x_i, \*x_{i'}) - c_\+Y(\*y_j, \*y_{j'}))^2\*P_{ij}\*P_{i'j'}
$$
that always exists by continuity of the GW objective function on the compact $U_n$. We show that $\*P^\star$ can be chosen as a (rescaled) permutation matrix without loss of generality. 

As we assume that $c_\+X$ and $c_\+Y$ (or $- c_\+X$ and $- c_\+Y$) are conditionally positive kernels, from \citep[Theorem.\ 3]{sejourne2023the-unbalanced-gromov}, $\*P^\star$ also solves:
\begin{equation}
\label{eq:linearized-problem}
\*P^\star \in \argmin_{\*Q\in U_n} \sum_{i,j,i',j'=1}^n (c_\+X(\*x_i, \*x_{i'}) - c_\+Y(\*y_j, \*y_{j'}))^2\*P^\star_{ij}\*Q_{i'j'}
\end{equation}

We then define the linearized cost matrix $\tilde{C} \in \R^{n\times n}$, s.t.
\begin{equation*}
\tilde{\*C}_{ij} = \sum_{i',j'=1}^n (c_\+X(\*x_i, \*x_{i'}) - c_\+Y(\*y_j, \*y_{j'}))^2\*P^\star_{ij}
\end{equation*}

which allows us to reformulate Eq.~\eqref{eq:linearized-problem} as
\begin{equation}
\label{eq:linearized-problem-2}
\*P^\star \in \argmin_{\*Q\in U_n} \langle \tilde{\*C}, \*Q \rangle 
\end{equation}

By \citeauthor{birkhoff1946tres}'s theorem, the set of doubly-stochastic matrices $U_n$ is a convex polytope whose extreme points are exactly the (rescaled) permutation matrices $P_n$. Since $\*P^\star$ minimizes a linear function $\*Q \mapsto \langle \tilde{\*C}, \*Q \rangle$ over $U_n$ (Eq.~\eqref{eq:linearized-problem-2}), by the fundamental theorem of linear programming~\citep[Theorem 2.7]{bertsimas-LPbook}---which states that the minimum of a linear objective on a bounded polytope is attained at an extreme point---$\*P^\star$ can always be chosen as a (rescaled) permutation matrix. Therefore, the equivalence between GW and GM follows. 

\end{proof}

To conclude the proof of Prop.~\ref{prop:discrete-permutation}, we note that $r_n = \tfrac{1}{n}\sum_{i=1}^n\delta_{\*x_i}$ and $T\sharp r_n = \tfrac{1}{n}\sum_{i=1}^n\delta_{T(\*x_i)}$ are both uniform empirical measures supported on $n$ points, so Prop.~\ref{prop:equivalence-gm-gw} applies directly: the GW coupling between them can be taken as a permutation matrix, yielding the desired reformulation of $\mathcal{GM}_{r_n}^{c_\+X, c_\+Y}(T)$ in terms of permutations.

\end{proof}

\paragraph{Consistency of the empirical GMG.} We continue by proving a consistency result for the empirical GMG, which we will later use to deduce the asymptotic weak convexity constant from the finite-sample case.

\begin{restatable}{proposition}{Consistency}
\label{prop:gmg-consistency}
For both $c_\+X=c_\+Y=\|\cdot-\cdot\|_2^2$ and $c_\+X=c_\+Y=\langle\cdot,\cdot\rangle$, one has
 $\mathcal{GM}_{\emp*r}^{c_\+X, c_\+Y}(T) \rightarrow \mathcal{GM}_{r}^{c_\+X, c_\+Y}(T)$ almost surely.
\end{restatable}

\begin{proof}
The proof handles the squared Euclidean and inner product costs separately. In both cases, we first establish the almost sure weak convergence of the empirical measures, then show the convergence of $GW$ using cost-specific tools.

\textbf{Preliminary: weak convergence.} We first note that the empirical estimator of the distortion is consistent, as both costs are continuous and $\+X$ is compact. We then need to study, in both cases, the convergence of $GW_{c_\+X, c_\+Y}(r_n, T\sharp r_n)$ to $GW_{c_\+X, c_\+Y}(r, T\sharp r)$.

To that end, we observe that, almost surely, $r_n \to r$ weakly (by the standard SLLN argument). Moreover, $T\sharp r_n \to T\sharp r$ weakly almost surely. Indeed, since $\+Y$ is compact, $T$ is bounded, so for any bounded and continuous $f : \+Y \rightarrow \R$ and $X \sim r$, $f \circ T(X)$ is well defined, bounded, and integrable. One can then adapt the proof of the almost sure weak convergence of empirical measures based on the strong law of large numbers to show that, almost surely, $T\sharp \emp*r \rightarrow T\sharp r$ weakly. See for instance \citep[Theorem 10.4.1]{legall2006integration}. 

\textbf{Squared Euclidean distance.} As, almost surely, both $r_n \to r$ and  $T\sharp \emp*r \to T\sharp r$ weakly, the result follows from \citep[Thm 5.1, (e)]{memoli2011gromov}---which establishes the continuity of the GW distance for squared Euclidean costs under weak convergence.

\textbf{Inner product.} The inner product case is more delicate. We leverage a reformulation of GW for inner product costs due to~\citet[Lemma 2]{rioux2023entropic} (first version of the paper), which decouples the problem into a linear OT problem and marginal-only terms:
\begin{equation}
\begin{split}
    GW_{\langle\cdot,\cdot\rangle}(p, q) = &\int_{\+X\times\+X} \langle\*x,\*x'\rangle\diff p(\*x)\diff p(\*x') + \int_{\+Y\times\+Y} \langle\*y,\*y'\rangle\diff q(\*y)\diff q(\*y') \\
    + & \min_{\*M\in \mathcal{M}}\min_{\pi \in \Pi(p, q)} \int_{\+X\times\+Y} - 4 \langle\*M\*x, \*y\rangle \diff\pi(\*x,\*y) + 4 \|\*M\|_2^2\,,
\end{split}
\end{equation}
where we define $\mathcal{M} = [-M/2, M/2]^{d_\+X\times d_\+Y}$ with $M = \sqrt{\int_\+X\|\*x\|_2^2\diff p(\*x) \int_\+Y\|\*y\|_2^2\diff q(\*y)}$. 
In particular, they show this result for the entropic GW problem with $\varepsilon > 0$, but their proof is also valid for $\varepsilon=0$. The above terms only involving the marginal, i.e., not involved in the minimization, are naturally stable under convergence in distribution, as $\+X$ and $\+Y$ are compact, so as $\+X\times\+X$ and $\+Y\times\+Y$.
As a result, we only need to study the stability of this quantity under the convergence in distribution of the following functional:
\begin{equation}
    \mathcal{F}(p, q) = \min_{\*M\in \mathcal{M}}\min_{\pi \in \Pi(p, q)} \int_{\+X\times\+Y} - 4 \langle\*M\*x, \*y\rangle \diff\pi(\*x,\*y) + 4 \|\*M\|_2^2\,,
\end{equation}
We first remark that:

\begin{equation}
\begin{split}
    & |\mathcal{F}(p, q) - \mathcal{F}(p_n, q_n)| \\
    \leq & \sup_{M\in\mathcal{M}}
    | \min_{\pi \in \Pi(p, q)} \int_{\+X\times\+Y} - 4 \langle\*M\*x, \*y\rangle \diff\pi(\*x,\*y)
    -
    \min_{\pi \in \Pi(p_n, q_n)} \int_{\+X\times\+Y} - 4 \langle\*M\*x, \*y\rangle \diff\pi(\*x,\*y)
    | \\
    \leq &
    \sup_{M\in\mathcal{M}} | \min_{\pi \in \Pi(p, q)} \int_{\+X\times\+Y} 2\|\*M\*x-\*y\|_2^2 \diff\pi(\*x,\*y)
    -
    \min_{\pi \in \Pi(p_n, q_n)} \int_{\+X\times\+Y}  2\|\*M\*x-\*y\|_2^2 \diff\pi(\*x,\*y)
    | \\
    + &
    2\cdot\,\sup_{M\in\mathcal{M}} |\int_\+X\|\*M\*x\|_2^2 \diff p(\*x) - \int_\+X\|\*M\*x\|_2^2 \diff p_n(\*x) | \\
    + &
    2\cdot\,|\int_\+Y\|\*y\|_2^2 \diff q(\*y) - \int_\+Y\|\*y\|_2^2 \diff q_n(\*y) |
\end{split}
\end{equation}

We then show the convergence of each of the three terms separately. 

\begin{itemize}

\item \textbf{First term (OT cost):} This term captures the linear OT component. Up to a constant factor, it can be reformulated as:
$$
\sup_{M\in\mathcal{M}} | \mathrm{W}_2^2(\*M\sharp p, q) - \mathrm{W}_2^2(\*M\sharp p_n, q_n) |
$$
where $\mathrm{W}_2^2$ is the squared Wasserstein distance induced by $c(\*x, \*y) = \|\*x - \*y\|_2^2$. By~\citep[Theorem 2]{Manole_2024}---which provides uniform convergence rates for the Wasserstein distance---there exists a constant $C > 0$ such that:
$$
\sup_{M\in\mathcal{M}} | \mathrm{W}_2^2(\*M\sharp p, q) - \mathrm{W}_2^2(\*M\sharp p_n, q_n) | \leq C n^{-1/d}
$$
and the convergence follows. 

\item \textbf{Second term (source moments):} This term involves only the source measure $p$ through the family of quadratic functions $\{f_\*M : \*x \mapsto \|\*M\*x\|_2^2\}_{M \in \mathcal{M}}$. Its convergence follows from the weak convergence of $p_n$ to $p$ combined with the Ascoli--Arzel\`a theorem: since both $\mathcal{M}$ and $\+X$ are compact, the family $\{f_\*M\}$ is uniformly bounded and equi-continuous, so $\sup_{M} |\int f_\*M \diff p_n - \int f_\*M \diff p| \to 0$.

\item \textbf{Third term (target moments):} This term involves only the target measure $q$ through the bounded continuous function $\*y \mapsto \|\*y\|_2^2$. Its convergence follows directly from the weak convergence of $q_n$ to $q$.

\end{itemize}

\textbf{Conclusion.} Combining both cases, the empirical GMG converges almost surely to the population GMG for the two cost families of interest: $GW_{\langle\cdot,\cdot\rangle}(p_n, q_n) \to GW_{\langle\cdot,\cdot\rangle}(p, q)$.


\end{proof}

\paragraph{Weak convexity.} Finally, we demonstrate some useful results on weakly convex functions on $\R^d$. 

\begin{definition}[Weak convexity on $\R^d$]
    A function $f : \R^d \to \R$ is $\gamma$-weakly convex if $f + \gamma\|\cdot\|_2^2$ is convex.
\end{definition}

From the definition, we see that if $f$ is $\gamma$-weakly convex, than $f$ is also $\gamma'$ weakly convex for any $\gamma' \geq \gamma$. This naturally extends to weakly convex functionals $\mathcal{F}$ on $L_2(r)$.

\begin{lemma}[Weak convexity of quadratic forms]
\label{prop:quadratic-form-weakly-convex}
Let $\*A \in S_d(\R)$ a symmetric matrix and define the quadratic form $f_\*A : \*x \in \R^d \mapsto \*x^\top \*A \*x$. Then, $f_\*A$ is $\max(0, -\lambda_{\min} (\*A))$-weakly convex.
\end{lemma}
\begin{proof}
We use the fact that a twice continuously differentiable function is convex i.f.f.\ its hessian is positive semi-definite~\citep[\S (3.1.4)]{boyd2004convex}. Therefore, $f_\*A$ is convex i.f.f.\ $\nabla^2 f_\*A = \*A \geq 0$. If $\lambda_{\min}(\*A) \geq 0$, then $\*A \geq 0$ so $f_\*A$ is convex, i.e.\ $0$-weakly convex. Otherwise, $f_\*A - \tfrac{1}{2}\lambda_{\min}(\*A)\|\cdot\|_2^2$ has hessian $A - \lambda_{\min}(\*A) \geq 0$, so it is convex, which yields that $f_\*A$ is $-\lambda_{\min}(\*A)$-weakly convex.
\end{proof}

\begin{lemma}[Weak convexity preserved under suprema]
\label{prop:maximum-weakly-convex}
Let $(f_i)_{i\in I}$ a family of $\gamma$-weakly convex functions, with potentially infinite $I$. Then, $f : \*x \in \R^d \mapsto \sup_{i\in I} f_i(\*x)$ is $\gamma$-weakly convex.
\end{lemma}
\begin{proof}
As the $f_i$ are $\gamma$-weakly convex, $f_i + \tfrac{1}{2}\gamma$ is convex, so $\*x \mapsto \sup_{i\in I}f_i(\*x) + \tfrac{1}{2}\gamma\|x\|_2^2 = (\sup_{i\in I}f_i(\*x)) + \tfrac{1}{2}\gamma\|x\|_2^2$ is convex~\citep[Eq.\ (3.7)]{boyd2004convex}. Therefore, the $\gamma$-weak convexity of $f$ follows
\end{proof}

Let’s now proceed to prove the main Thm.~\eqref{thm:weak-convexity}.

\begin{proof}[Proof of Thm.~\eqref{thm:weak-convexity}.]
The proof is organized as follows. We first treat the finite-sample case for the inner-product GMG, then extend it to the squared Euclidean GMG. In both cases, we (i)~reformulate the GMG as a max of quadratic forms using the permutation reformulation of Prop.~\ref{prop:discrete-permutation}, (ii)~bound the minimal eigenvalue of each quadratic form to establish weak convexity via Lemma~\ref{prop:quadratic-form-weakly-convex}, and (iii)~take the max to get uniform weak convexity via Lemma~\ref{prop:maximum-weakly-convex}. Finally, the population-level result follows from consistency.

\textbf{Finite sample: inner product.} We first study the weak convexity of $\mathcal{GM}^{\langle \cdot, \cdot \rangle}_{\emp*r}$, i.e., the Gromov-Monge gap for the inner product. For a map $T \in L_2(r)$, it reads

\begin{equation*}
\begin{split}
    \mathcal{GM}^{\langle \cdot, \cdot \rangle}_{\emp*r}(T)  
    & = \tfrac{1}{n^2}\sum_{i,j=1}^n \tfrac{1}{2}| \langle \*x_i, \*x_j \rangle - \langle T(\*x_i), T(\*x_j) \rangle |^2 \\
    & - \min_{\*P \in U_n}\sum_{i,j,i',j'=1}^n \tfrac{1}{2}| \langle \*x_i, \*x_{i'} \rangle - \langle T(\*x_j), T(\*x_{j'}) \rangle |^2 \*P_{ij}\*P_{i'j'}
\end{split}
\end{equation*}

As $\emp*r$ and $T\sharp\emp*r$ are uniform empirical supported on the same number of points, using Prop.~\ref{prop:equivalence-gm-gw}, we can reformulate the RHS with permutation matrices, which yields

\begin{equation*}
\begin{split}
    \mathcal{GM}^{\langle \cdot, \cdot \rangle}_{\emp*r}(T)  
    & = \tfrac{1}{n^2}\sum_{i,j=1}^n \tfrac{1}{2}| \langle \*x_i, \*x_j \rangle - \langle T(\*x_i), T(\*x_j) \rangle |^2 \\
    & - \tfrac{1}{n^2}\min_{\*P \in P_n}\sum_{i,j,i',j'=1}^n \tfrac{1}{2}| \langle \*x_i, \*x_{i'} \rangle - \langle T(\*x_j), T(\*x_{j'}) \rangle |^2 \*P_{ij}\*P_{i'j'}
\end{split}
\end{equation*}

From this expression, $\mathcal{GM}^{\langle \cdot, \cdot \rangle}_{\emp*r}$ can be reformulated as a matrix input function. Indeed, it only depends on the map $T$ via its values on the support of $\emp*r$, namely $\*x_1, ..., \*x_n$. Therefore, we write $\*t_i \eqdef T(\*x_i)$, and define $\*X, \*T\in \R^{n\times d}$ which contain observations $\*x_i$ and $\*t_i$ respectively, stored as rows. Then, studying $\mathcal{GM}^{\langle \cdot, \cdot \rangle}_{\emp*r}$ remains to study 

\begin{equation*}
    f(\*T) \eqdef \tfrac{1}{n^2}\sum_{i,j=1}^n \tfrac{1}{2} | \langle \*x_i, \*x_j \rangle - \langle \*t_i, \*t_j \rangle |^2 
    - \tfrac{1}{n^2}\min_{\*P \in P_n}\sum_{i,j,i',j'=1}^n \tfrac{1}{2} | \langle \*x_i, \*x_{i'} \rangle - \langle \*t_j, \*t_{j'} \rangle |^2 \*P_{ij}\*P_{i'j'}
\end{equation*}

By developing each term and exploiting that for any $\*P \in P_n$, $\*P\mathrm{1}_n = \*P^\top\mathrm{1}_n = \tfrac{1}{n}\mathrm{1}_n$, we derive 

\begin{equation*}
\begin{split}
    f(\*T) 
    & = \tfrac{1}{n^2}\sum_{i,j=1}^n  - \langle \*x_i, \*x_j \rangle \cdot \langle \*t_i, \*t_j \rangle 
     - \min_{\*P \in P_n} \tfrac{1}{n^2} \sum_{i,j,i',j'=1}^n - \langle \*x_i, \*x_{i'} \rangle \cdot \langle \*t_j, \*t_{j'} \rangle \*P_{ij}\*P_{i'j'} \\
     & = \max_{\*P\in P_n} 
     \tfrac{1}{n^2} \sum_{i,j,i',j'=1}^n \langle \*x_i, \*x_{i'} \rangle \cdot \langle \*t_j, \*t_{j'} \rangle \*P_{ij}\*P_{i'j'}
     - 
     \tfrac{1}{n^2} \sum_{i,j=1}^n \langle \*x_i, \*x_j \rangle \cdot \langle \*t_i, \*t_j \rangle 
     \\
     & = \max_{\*P\in P_n} 
     \langle \tfrac{1}{n^2}  \*P^\top \*X\*X^\top \*P, \*T\*T^\top\rangle 
     - \langle \tfrac{1}{n^2} \*X\*X^\top, \*T\*T^\top \rangle \\
     & = \max_{\*P\in P_n} 
     \langle 
     \tfrac{1}{n^2}(\*P^\top\*X\*X^\top \*P - \*X\*X^\top),  \*T\*T^\top
     \rangle \\
     & = \max_{\*P\in P_n} 
     \langle 
     \tfrac{1}{n^2}(\*P^\top\*X\*X^\top \*P - \*X\*X^\top) \*T,  \*T
     \rangle \\
     & = \max_{\*P\in P_n} 
     \langle 
     \*A_{\*X, \*P} \*T,
     \*T
     \rangle
\end{split}
\end{equation*}
where we define $\*A_{\*X, \*P} \eqdef \tfrac{1}{n^2}(\*P^\top\*X\*X^\top \*P - \*X\*X^\top) \in \R^{n \times n}$. To analyze the convexity of this matrix-input function, we vectorize it: for a symmetric matrix $\*M$, the quadratic form $\langle \*M\*T, \*T\rangle$ can be written as $\mathrm{vec}(\*T)^\top (\*M \otimes I_d)\,\mathrm{vec}(\*T)$, where $\otimes$ denotes the Kronecker product. This reduces the problem to studying the eigenvalues of a standard matrix. Formally, from \citep[Eq.\ (520)]{Petersen2008}, for any $\*M \in \R^{n\times n}$:

\begin{equation*}
\begin{split}
    \langle \*M \*T, \*T \rangle =  \*{vec}(\*T)^\top \*{vec}(\*M\*T) = \*{vec}(\*T)^\top (\*M \otimes I_n) \*{vec}(\*T)
\end{split}
\end{equation*}

where $\*{vec}$ is the vectorization operator, raveling a matrix along its rows, and $\otimes$ is the Kronecker product. Applying this identity, we reformulate:

\begin{equation}
    f(\*T) = \max_{\*P\in U_n} 
     \*{vec}(\*T)^\top (\*A_{\*X, \*P} \otimes I_n) \*{vec}(\*T)
\end{equation}

To study the convexity of $r$, we study the convexity of each $r_{\*A_{\*X, \*P}}(\*T) \eqdef \*{vec}(\*T)^\top (\*A_{\*X, \*P} \otimes I_n) \*{vec}(\*T)$, which are quadratic forms induced by the $\*A_{\*X, \*P} \otimes I_n$. This remains to study the (semi-) positive definiteness of the matrices $\*A_{\*X, \*P} \otimes I_n$. As each $\*A_{\*X, \*P} \in \R^{n\times n}$ is symmetric and square, $\*A_{\*X, \*P} \otimes I_n$ is also symmetric and from \citep[Eq.\ (519)]{Petersen2008} its eigenvalues are the outer products of the eigenvalues of $\*A_{\*X, \*P}$ and $I_n$, namely 
\begin{equation}
\begin{split}
    \*{eig}(\*A_{\*X, \*P} \otimes I_n) 
    & = \{\lambda_i(\*A_{\*X, \*P}) \cdot \lambda_j(I_n)\}_{1\leq i,j \leq n} \\
    & = \{
    \underbrace{\lambda_1(\*A_{\*X, \*P}), \dots, \lambda_1(\*A_{\*X, \*P})}_{\textrm{n times}}, \dots, 
    \underbrace{\lambda_n(\*A_{\*X, \*P}), \dots, \lambda_n(\*A_{\*X, \*P})}_{\textrm{n times}}
    \}
\end{split}
\end{equation}

It follows that the minimal eigenvalue of $\*A_{\*X, \*P} \otimes I_n$ is $\lambda_{\min}(\*A_{\*X, \*P} \otimes I_n) = \lambda_{\min}(\*A_{\*X, \*P})$. Utilizing the expression of $\*A_{\*X, \*P}$ 
\begin{equation}
\begin{split}
\lambda_{\min}(\*A_{\*X, \*P}) 
& = \tfrac{1}{n^2}\lambda_{\min}(\*P^\top\*X\*X^\top \*P - \*X\*X^\top) \\
& \geq \tfrac{1}{n^2} (\lambda_{\min}(\*P^\top\*X\*X^\top \*P) + \lambda_{\min}(- \*X\*X^\top)) \\
& = \tfrac{1}{n^2} (\lambda_{\min}(\*P^\top\*X\*X^\top \*P) - \lambda_{\max}(\*X\*X^\top))
\end{split}
\end{equation}

Since $\*P$ is a (rescaled) permutation matrix in $P_n$, $\*P^\top\*X\*X^\top \*P$ and $\*X\*X^\top$ are related by a permutation of rows and columns, so they are similar and share the same eigenvalues. In particular $\lambda_{\min}(\*P^\top\*X\*X^\top \*P) = \lambda_{\min}(\*X\*X^\top)$. Combining these results, it follows that

\begin{equation}
\label{prop:bound-eigenvalues}
    \lambda_{\min}(\*A_{\*X, \*P}\otimes I_n) = \lambda_{\min}(\*A_{\*X, \*P}) 
    \geq \tfrac{1}{n^2} (\lambda_{\min}(\*X\*X^\top) - \lambda_{\max}(\*X\*X^\top)) 
\end{equation}
In words, the minimal eigenvalue of the quadratic form is bounded below by the negative spectral width of $\tfrac{1}{n}\*X\*X^\top$. This spectral width controls how far from convex the GMG can be.

We then recall that each $r_{\*A_{\*X,\*P}}$ is the quadratic form defined by $\*A_{\*X, \*P}\otimes I_n$, so by applying Lemma~\ref{prop:quadratic-form-weakly-convex}, it is $\max(0, -\lambda_{\min}(\*A_{\*X, \*P}\otimes I_n))$-weakly convex, and hence $\tfrac{1}{n^2} (\lambda_{\max}(\*X\*X^\top) - \lambda_{\min}(\*X\*X^\top))$-weakly convex. Therefore, applying Lemma~\ref{prop:maximum-weakly-convex}---which states that the maximum of uniformly $\gamma$-weakly convex functions is also $\gamma$-weakly convex---$f$ is $\tfrac{1}{n^2}(\lambda_{\max}(\*X\*X^\top) - \lambda_{\min}(\*X\*X^\top))$-weakly convex in $\R^d$. Recalling that  $\gamma_\mathrm{inner} = \tfrac{1}{n}(\lambda_{\max}(\*X\*X^\top) - \lambda_{\min}(\*X\*X^\top))$, $f$ is $\tfrac{1}{n}\gamma_\mathrm{inner}$-weakly convex. 
This implies that $\*T \mapsto f(\*T) + \tfrac{1}{n}\gamma_\mathrm{inner} \|\*T\|_2^2$ is convex. By reminding that $\*T$ stores the $T(\*x_i)$ as rows, $\tfrac{1}{n}\|\*T\|_2^2 = \|T\|_{L_2(r_n)}$. Consequently, $\mathcal{GM}_{r_n}^{\langle\cdot,\cdot\rangle}$ is $\gamma_\mathrm{inner}$ in $L_2(r_n)$.


\textbf{Finite sample: squared Euclidean distance.} We now extend the analysis to the squared Euclidean cost. The overall approach is the same---reformulate as a max of quadratic forms and bound the minimal eigenvalue---but the main difference is the appearance of additional diagonal terms involving the norms $\|\*x_i\|_2^2$, which require separate eigenvalue bounds. One has:

\begin{equation*}
\begin{split}
    \mathcal{GM}^{2}_{\emp*r}(T)  
    & = \tfrac{1}{n^2}\sum_{i,j=1}^n \tfrac{1}{2}| \| \*x_i - \*x_j \|_2^2 - \| T(\*x_i) - T(\*x_j) \|_2^2 |^2 \\
    & - \tfrac{1}{n^2}\min_{\*P \in P_n}\sum_{i,j,i',j'=1}^n \tfrac{1}{2}| \| \*x_i - \*x_j \|_2^2 - \| T(\*x_i) - T(\*x_j) \|_2^2 |^2 |^2 \*P_{ij}\*P_{i'j'}
\end{split}
\end{equation*}

Similarly, studying the convexity of $\mathcal{GM}^{2}_{\emp*r}(T)$ remains to study the convexity of the matrix input function:

\begin{equation*}
\begin{split}
    g(\*T) 
    & \eqdef \tfrac{1}{n^2}\sum_{i,j=1}^n \tfrac{1}{2}| \| \*x_i - \*x_j \|_2^2 - \| \*t_i - \*t_j \|_2^2 |^2 \\
    & - \tfrac{1}{n^2}\min_{\*P \in P_n}\sum_{i,j,i',j'=1}^n \tfrac{1}{2}| \| \*x_i - \*x_j \|_2^2 - \| \*t_i - \*t_j \|_2^2 |^2 \*P_{ij}\*P_{i'j'}
\end{split}
\end{equation*}

As before, by developing each term, one has:
\begin{equation*}
\begin{split}
    g(\*T) 
    = \max_{\*P\in P_n} 
    &
     \tfrac{1}{n^2} \sum_{i,j,i',j'=1}^n \langle \*x_i, \*x_{i'} \rangle \cdot \langle \*t_j, \*t_{j'} \rangle \*P_{ij}\*P_{i'j'}
     + \tfrac{1}{2n} \sum_{i,j=1}^n \*P_{ij} \|\*x_i\|_2^2 \|\*t_i\|_2^2 
     \\ - 
     & \left(\tfrac{1}{n^2} \sum_{i,j=1}^n \langle \*x_i, \*x_j \rangle \cdot \langle \*t_i, \*t_j 
     \rangle 
     + \tfrac{1}{2n}\sum_{i,j=1}^n \|\*x_i\|_2^2 \|\*t_i\|_2^2 
     \right)
\end{split}
\end{equation*}

The quadratic terms in $\*P$ can be factorized as before using $\*A_{\*X,\*P}$. The squared Euclidean distance introduces cross-terms involving the norms $\|\*x_i\|_2^2$, which we collect into a diagonal matrix. Specifically, we introduce $\*D_{\*X} \eqdef \mathrm{diag}(\|\*x_1\|_2^2, \dots, \|\*x_n\|_2^2)$, and remark that we can rewrite:

\begin{equation*}
\begin{split}
    \tfrac{1}{2n} \sum_{i,j=1}^n \*P_{ij} \|\*x_i\|_2^2 \|\*t_i\|_2^2 -
     \tfrac{1}{2n}\sum_{i,j=1}^n \|\*x_i\|_2^2 \|\*t_i\|_2^2 
     = \*{vec}(T)^\top \left( \tfrac{1}{2n}(\*P^\top - I_n) \otimes \*D_{\*X} \right) \*{vec}(T)
\end{split}
\end{equation*}

As we can always symetrize the matrix when considering its associated quadratic form, we have: 

\begin{equation*}
\begin{split}
    \tfrac{1}{2n} \sum_{i,j=1}^n \*P_{ij} \|\*x_i\|_2^2 \|\*t_i\|_2^2 -
     \tfrac{1}{2n}\sum_{i,j=1}^n \|\*x_i\|_2^2 \|\*t_i\|_2^2 
     = \*{vec}(T)^\top \left( \tfrac{1}{2}(\tfrac{1}{2n} (\*P^\top + \*P) - I_n) \otimes \*D_{\*X} \right) \*{vec}(T)
\end{split}
\end{equation*}

As a result, we denote $\*B_{\*X, \*P} = \tfrac{1}{n}(\tfrac{1}{2}(\*P^\top + \*P) - I_n) \otimes \*D_{\*X}$ and finally get:
\begin{equation*}
\begin{split}
g(\*T) 
 & = \max_{\*P\in P_n} 
 \*{vec}(T)^\top \left(\*A_{\*X,\*P} \otimes I_n + \*B_{\*X, \*P}\right)\*{vec}(T)
\end{split}
\end{equation*}

As we did for $f$, studying the weak convexity of $f$ remains to lower bound the minimal eigenvalue of $\*A_{\*X,\*P} \otimes I_n + \*B_{\*X,\*P}$. First, one remark that:
$$
\lambda_{\min}(\*A_{\*X,\*P} \otimes I_n + \*B_{\*X,\*P}) \geq \lambda_{\min}(\*A_{\*X,\*P} \otimes I_n) + \lambda_{\min}(\*B_{\*X,\*P})
$$

As we we have already lower bounded $\lambda_{\min}(\*A_{\*X,\*P} \otimes I_n)\geq \tfrac{1}{n^2}(\lambda_{\min}(\*X\*X^\top) - \lambda_{\max}(\*X\*X^\top))$, we focus on the RHS. Similarly, one has:
\begin{equation}
\begin{split}
    \lambda_{\min}(\*B_{\*X,\*P}) 
    & = \lambda_{\min} \left( \tfrac{1}{2n}(\tfrac{1}{2} (\*P^\top + \*P) - I_n) \otimes \*D_{\*X} \right) \\
    & \geq 
    \lambda_{\min} \left( \tfrac{1}{4n}(\*P^\top + \*P) \otimes \*D_{\*X} \right) 
    + 
    \lambda_{\min} \left( - \tfrac{1}{2n} I_n \otimes \*D_{\*X} \right) \\
    & \geq 
    \lambda_{\min} \left( \tfrac{1}{4n}(\*P^\top + \*P) \otimes \*D_{\*X} \right) 
    - 
    \lambda_{\max} \left( \tfrac{1}{2n} I_n \otimes \*D_{\*X} \right)
\end{split}
\end{equation}

For both terms, we apply again~\citep[Eq.\ (519)]{Petersen2008}. For the LHS, one has:
\begin{equation}
    \*{eig}\left( \tfrac{1}{4n}(\*P^\top + \*P) \otimes \*D_{\*X} \right) = \{ \lambda_i(\tfrac{1}{4n}(\*P^\top + \*P)) \lambda_j(\*D_{\*X})\}_{1\leq i,j\leq n}
\end{equation}

We remark that $\tfrac{1}{2}(\*P^\top + \*P)$ is a symetric bi-stochastic matrix, so $\lambda_{\min}(\tfrac{1}{2}(\*P^\top + \*P)) \geq -1$. Therefore, $\lambda_{\min}(\tfrac{1}{4n}(\*P^\top + \*P))\geq - \tfrac{1}{2n}$. As a result, since the eigenvalues of $\*D_{\*X}$ are the $\|\*x_i\|_2^2$, this yields:
$$
\lambda_{\min} \left( \tfrac{1}{4n}(\*P^\top + \*P) \otimes \*D_{\*X} \right) \geq -\tfrac{1}{2n}\max_{i=1,\dots, n}\|\*x_i\|_2^2
$$

Similarly, we have:
$$
- \lambda_{\max} \left( \tfrac{1}{2n}I_n \otimes \*D_{\*X} \right) \geq -\tfrac{1}{2n}\max_{i=1,\dots, n}\|\*x_i\|_2^2
$$
from which we deduce that:
$$
\lambda_{\min}(\*B_{\*X,\*P}) \geq -\tfrac{1}{n}\max_{i=1,\dots, n}\|\*x_i\|_2^2
$$

We can then lower bound:
\begin{equation}
\begin{split}
    \lambda_{\min}(\*A_{\*X,\*P} \otimes I_n + \*B_{\*X,\*P}) 
    & \geq \tfrac{1}{n^2}(\lambda_{\min}(\*X\*X^\top) - \lambda_{\max}(\*X\*X^\top)) -\tfrac{1}{n}\max_{i=1,\dots, n}\|\*x_i\|_2^2 \\
    & = - \tfrac{1}{n}\gamma_{2, n}
\end{split}
\end{equation}

which yields the $\tfrac{1}{n}\gamma_{2, n}$-weak convexity of $g$, and finally the $\gamma_{2, n}$-weak convexity of $\mathcal{GM}^{2}_{\emp*r}$.

\textbf{Asymptotic.} We now pass from finite-sample to population-level weak convexity. For any $T$, we note that, almost surely, $\|T\|^2_{L_2(r_n)} \to \|T\|^2_{L_2(r)}$. Since weak convexity is preserved under pointwise convergence (by virtue of Prop.~\ref{prop:gmg-consistency}), it suffices to study the (almost sure) convergence of the weak convexity constants $\gamma_{\textrm{inner}, n}$ and $\gamma_{2, n}$.

\textit{Inner product.} The spectral width converges because $\lambda_{\max}$ of the empirical second moment converges to $\lambda_{\max}$ of the population second moment. Formally, $\lambda_{\max}(\tfrac{1}{n}\*X\*X^\top) = \lambda_{\max}(\tfrac{1}{n}\*X^\top\*X)$. By the SLLN, $\tfrac{1}{n}\*X^\top\*X \to \mathbb{E}_{X\sim r}[XX^\top]$ almost surely. Since $\*A \in S_d^+(\R) \mapsto \lambda_{\max}(\*A)$ is continuous, $\lambda_{\max}(\tfrac{1}{n}\*X\*X^\top) \to \lambda_{\max}(\mathbb{E}_{X\sim r}[XX^\top])$ almost surely. Moreover, for $n > d$, $\lambda_{\min}(\tfrac{1}{n}\*X\*X^\top) = 0$ since $\mathrm{rank}(\*X\*X^\top) \leq d < n$. As a result, $\gamma_{\textrm{inner}, n} \to \lambda_{\max}(\mathbb{E}_{X\sim r}[XX^\top]) = \gamma_\mathrm{inner}$ almost surely.

\textit{Squared Euclidean.} By compactness of $\supp(r)$, the additional term satisfies
\[
\max_{i=1,\dots,n}\|\*x_i\|_2^2 \leq \sup_{\*x\in\supp(r)}\|\*x\|_2^2 < +\infty,
\]
which gives a deterministic bound independent of $n$. By defining $\tilde{\gamma}_{2, n} = \gamma_{\textrm{inner}, n} + \sup_{\*x\in\supp(r)}\|\*x\|_2^2$, $\mathcal{GM}^{2}_{\emp*r}$ is also $\tilde{\gamma}_{2, n}$-weakly convex. Since $\sup_{\*x\in\supp(r)}\|\*x\|_2^2$ does not depend on $n$, $\tilde{\gamma}_{2, n} \to \lambda_{\max}(\mathbb{E}_{X\sim r}[XX^\top]) + \sup_{\*x\in\supp(r)}\|\*x\|_2^2 = \gamma_2$ almost surely.

\textit{Conclusion.} Passing to the limit in the finite-sample weak convexity inequalities yields the population-level result: $\mathcal{GM}_r^{\langle\cdot,\cdot\rangle}$ is $\gamma_\mathrm{inner}$-weakly convex and $\mathcal{GM}_r^2$ is $\gamma_2$-weakly convex.

\end{proof}

%% file: papers/gromov_monge_gap_iclr/sections/appendix/experimental_details.tex
\section{Experimental Details}
\label{app:experimental_details}
All our experiments build on \texttt{python} and the \texttt{jax}-framework~\citep{deepmind2020jax}, alongside \texttt{ott-jax} for optimal transport utilities.

\subsection{Details on Disentanglement Benchmark}
To effectively conduct comprehensive and representative research on disentangled representation learning, we convert the public PyTorch framework proposed in ~\cite{roth2023disentanglement} to an equivalent \texttt{jax} variant. We verify our implementation through replications of baseline and HFS results in \citet{roth2023disentanglement}, mainting relative performance orderings and close absolute disentanglement scores (as measured using DCI-D, whose implementation directly follows from \cite{pmlr-v97-locatello19a} and leverages gradient boosted tree implementations from \texttt{scikit-learn}).

For exact and fair comparison, we utilize standard hyperparamater choices from \citet{roth2023disentanglement} (which leverages hyerparameters directly from \cite{pmlr-v97-locatello19a}, \cite{pmlr-v119-locatello20a} and \url{https://github.com/google-research/disentanglement_lib}).
Consequently, the base VAE architecture utilized across all experiment is the same as the one utilized in \cite{roth2023disentanglement} and \cite{pmlr-v119-locatello20a}: With image input sizes of $64 \times 64 \times N_c$ (with $N_c$ the number of input image channels, usually 3). The latent dimensionality, if not otherwise specified, is set to 10. The exact VAE model architecture is as follows:
\begin{itemize}
\item \textbf{Encoder}: [conv($32, 4\times 4$, stride 2) + ReLU] $\times$ 2, [conv($64, 4\times 4$, stride 2) + ReLU] $\times$ 2, MLP(256), MLP(2 $\times$ 10)
\item \textbf{Decoder}: MLP(256), [upconv($64, 4\times 4$, stride 2) + ReLU] $\times$ 2, [upconv($32, 4\times 4$, stride 2) + ReLU], [upconv($n_c, 4\times 4$, stride 2) + ReLU] 
\end{itemize}

Similar, we retain all training hyperparameters from \citep{roth2023disentanglement} and \citep{pmlr-v119-locatello20a}: Using an Adam optimizer (\citep{kingma2014adam}, $\beta_1 = 0.9, \beta_2=0.999, \epsilon=10^{-8}$) and a learning rate of $10^{-4}$. Following \citet{pmlr-v119-locatello20a,roth2023disentanglement} we utilize a batch-size of $64$, for which we also ablate all baseline methods. The total number of training steps is set to $300000$.

\begin{table}[t]
\centering
\begin{tabular}{c|c|c}
\toprule
\textbf{Method} & \textbf{Parameter} & \textbf{Values} \\
\midrule
$\beta$-VAE & $\beta$ & [2, 4, 6, 8, 10, 16] \\ 
$\beta$-TCVAE & $\beta$ & [2, 4, 6, 8, 10, 16]  \\
+ HFS & $\gamma$ & [1, 10] \\
+ \ref*{def:distortion} & $\lambda$ & [0.1, 1, 5, 10, 20] \\
+ \ref*{def:gromov-monge-gap} & $\lambda$ & [0.1, 1, 5, 10, 20] \\
+ \texttt{Jac} & $\lambda$ & [0.1, 1, 5, 10, 20] \\
\bottomrule
\end{tabular}
\caption[Hyperparameter grid for baseline and proposed methods]{Hyperparameter grid searches for different baseline and proposed methods.}
\label{tab:hyperparameters}
\end{table}

As commonly done for this setting \citep{pmlr-v97-locatello19a,pmlr-v119-locatello20a,roth2023disentanglement}, we also perform a small grid search over all the hyperparameters. We report the full details in Tab.~\ref{tab:hyperparameters}. 

For $\lambda_{e}$ and $\lambda_{d}$, we set $\lambda_{e}=0$ for the Decoder setting and $\lambda_{d}=0$ for the Encoder setting while altering the weighting for the other $\lambda$. All experiments run on a single RTX 2080TI GPU.

\subsection{Stability Analysis}
For the gradient stability analysis experiment, we repeat the following experiment for each of the four image datasets $\mathcal{D}$ that we consider. We first considered a fixed neural map $T_\theta$, which we choose to be a randomly initialized neural network, consisting of encoder and decoder, before any training. For $k=1,\dots,5$, we sample a batch $\*x_1^{k},\dots,\*x_n^{k} \sim \mathcal{D}$ and let $r_n^{k}=\tfrac{1}{n}\sum_{i=1}^n\delta_{\*x_i^{k}}$. We report the pariwise cosine similarity between the gradients of the~\ref*{def:distortion} and the~\ref*{def:gromov-monge-gap}. Formally, we compute $\textrm{cos-sim}(\nabla_\theta \mathcal{D}_{r_{n}^{k}}^{c_\+X,c_\+Y}(T_\theta), \nabla_\theta \mathcal{D}_{r_{n}^{l}}^{c_\+X,c_\+Y}(T_\theta))$, and $\textrm{cos-sim}(\nabla_\theta \mathcal{GM}_{r_{n}^k}^{c_\+X, c_\+Y}(T_\theta), \nabla_\theta \mathcal{GM}_{r_{n}^l}^{c_\+X, c_\+Y}(T_\theta))$, for $k,l=1,\dots,5$.

%% file: papers/gromov_monge_gap_iclr/sections/appendix/additional_experiments.tex
\section{Additional Empirical Results}
\label{app:additional-results}

These experiments complement the scaling, latent-traversal, and decoder-free results in \Cref{sec:scaling-128,sec:traversal,sec:decoder-free}. They examine the stability of the encoder regularization signal and the accuracy--computation trade-off in the entropic GMG approximation.

\subsection{Encoder Stability Analysis}
\label{app:encoder-stability}
We repeat the following experiment for each of the four image datasets $\mathcal{D}$ that we consider. We first considered a fixed neural map $T_\theta$. For $i=1,\dots,5$, we sample a batch $\*x_1^{i},\dots,\*x_n^{i} \sim \mathcal{D}$ and let $r_n^{i}=\tfrac{1}{n}\sum_{i=1}^n\delta_{\*x_n^{i}}$. We report the pairwise cosine similarity between the gradients of the~\ref*{def:distortion}. Namely, for $i,j=1,\dots,5$, we compute $\textrm{cos-sim}(\nabla_\theta \mathcal{D}_{r_{n}^{i}}^{c_\+X,c_\+Y}(T_\theta), \nabla_\theta \mathcal{D}_{r_{n}^{j}}^{c_\+X,c_\+Y}(T_\theta))$, and the~\ref*{def:gromov-monge-gap}, $\textrm{cos-sim}(\nabla_\theta \mathcal{GM}_{r_{n}^i}^{c_\+X, c_\+Y}(T_\theta), \nabla_\theta \mathcal{GM}_{r_{n}^j}^{c_\+X, c_\+Y}(T_\theta))$.

\begin{figure}[!htbp]
\centering
\includegraphics[width=\linewidth]{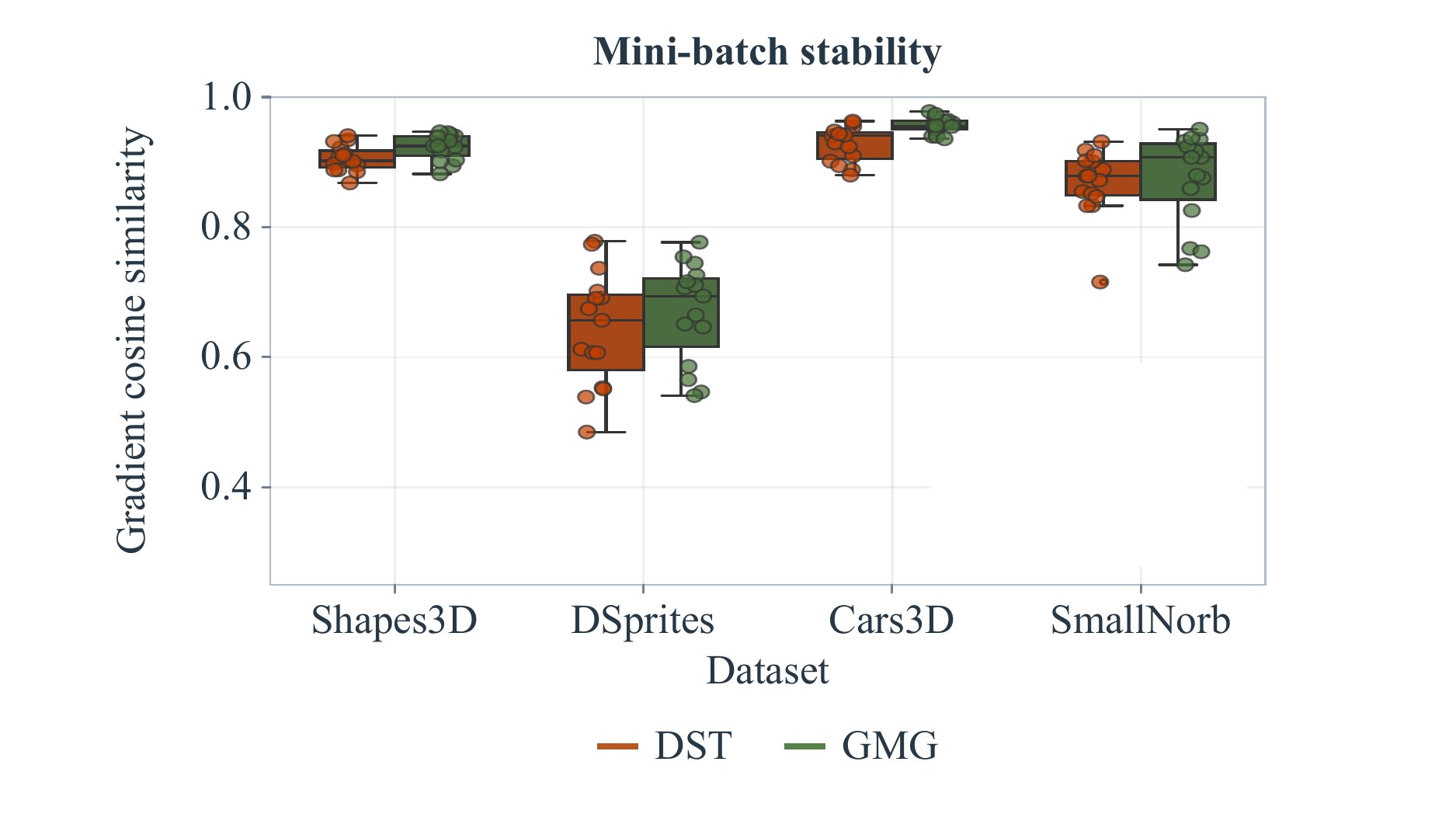}
\caption{\textbf{Mini-batch stability of encoder regularization.} For each displayed dataset, the encoder network is held fixed and the distortion (DST) and Gromov--Monge gap (GMG) gradients are evaluated on five independently sampled batches. The vertical axis summarizes cosine similarities between all distinct pairs of parameter gradients, giving ten pairwise comparisons per regularizer and dataset. Values near $1$ indicate aligned update directions; smaller values indicate greater sensitivity to batch composition. The comparison measures variability in the geometric regularization signal. The same decoder-side analysis is shown in Figure~\ref{fig:stability-exp}.}
\label{fig:stability-exp-appendix}
\end{figure}

\subsection{Encoder Analysis on DSprites}
\input{tabs/encoder_benchmark}

\subsection{Ablation on the Entropic Regularization Strength}
\label{app:ablation-epsilon}

\paragraph{Effect of $\varepsilon$ on the entropic GW solver.} 
In this section, we remind some insights about the entropic GW solver~\citep{peyre2016gromov} introduced in \Cref{subsec:bg-entropic-gw} and used to compute the~\ref*{def:gromov-monge-gap} in Alg.~\ref{algo:entropic-gmg}. We provide its algorithmic details in Alg.~\ref{alg:entropic-gw}. This solver naturally provides a trade-off between (i) the approximation of the true GW distance $GW_{c_\+X, c_\+Y}(p, q)$ and (ii) the optimization speed (i.e., convergence rate). This trade-off is controlled by the entropic regularization strength $\varepsilon$.

\begin{itemize}
\item[(i)] \textbf{Optimization.} The solver employs a mirror descent scheme that iteratively linearizes the entropic GW problem~\eqref{eq:bg-entropic-gw} and applies the Sinkhorn algorithm. Each mirror descent step corresponds to a projection with respect to the KL divergence. The solver is initialized with $\mathbf{P}_0 = \tfrac{1}{n^2}\mathbf{1}\mathbf{1}^\top$ and iterates as $\mathbf{P}_{t+1} \gets \textsc{Sinkhorn}\left(-\mathbf{C}_{\mathcal{X}} \mathbf{P}_t \mathbf{C}_{\mathcal{Y}}, \varepsilon\right)$. Since a larger $\varepsilon$ in Sinkhorn leads to faster convergence~\citep{cuturi2013sinkhorn, altschuler2018nearlineartimeapproximationalgorithms}, this subsequently accelerates each mirror descent step. Furthermore, \citet{rioux2023entropic} recently demonstrated that increasing $\varepsilon$ enhances the convexity of the entropic GW problem, thereby improving the convergence rate of the mirror descent scheme.

\item[(ii)] \textbf{Approximation.} \citet{zhang2023gromovwasserstein} show that when using inner products and squared Euclidean distances as costs, and for $\varepsilon \in (0, 1]$, the approximation error scales as:
\[
|GW_\varepsilon(p, q) - GW_{c_\+X, c_\+Y}(p, q)| \lesssim \varepsilon \log(1/\varepsilon),
\]
where the constants depend on the dimensions and fourth-order moments of $p$ and $q$.
\end{itemize}
Given this trade-off, the practical goal is to select an $\varepsilon$ value that is sufficiently large to ensure fast convergence while avoiding any degradation in performance. Across all our experiments, we found that $\varepsilon = 0.1$ struck the right balance.

The entropic GW solver used throughout this chapter is described in \Cref{alg:entropic-gw} (Chapter~\ref{chap:ot-background}).

\paragraph{Effect of $\varepsilon$ in disentanglement.} We investigate the effect of the entropic regularization strength $\varepsilon$ used to compute \ref*{def:gromov-monge-gap} on the disentanglement performances. The results are presented in Fig.~\ref{fig:eps-ablation} and show that performance is robust to the choice of entropic regularization scale $\varepsilon_0$. This validates our choice to use a single reasonable value for all our experiments, namely $\varepsilon_0 = 0.1$.

\begin{figure}[!htbp]
\centering
\includegraphics[width=\linewidth]{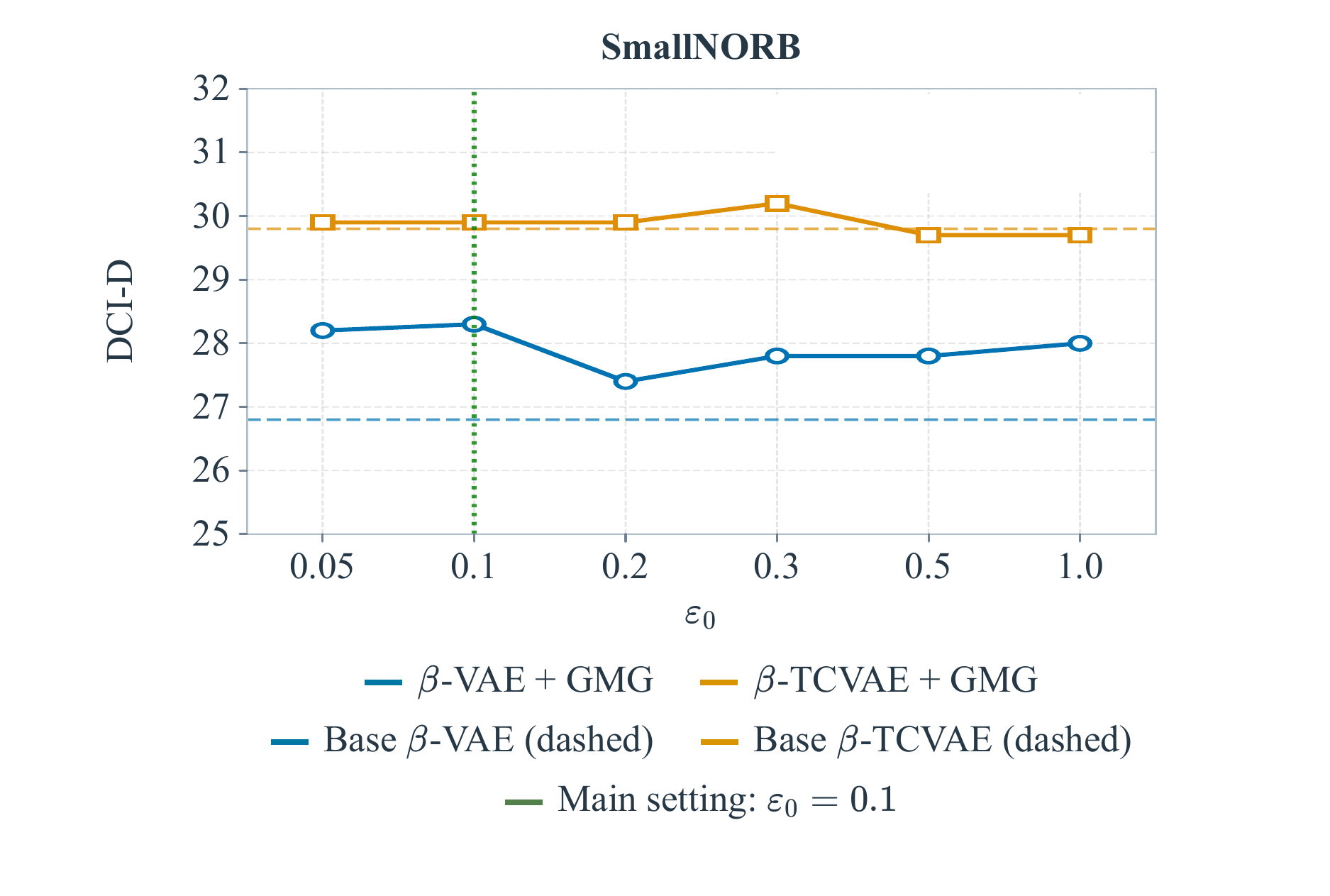}
\caption{\textbf{Accuracy--computation trade-off in the entropic GMG approximation.} (a) SmallNORB disentanglement scores (DCI-D; higher is better) for $\beta$-VAE and $\beta$-TCVAE with GMG as the entropy scale $\varepsilon_0$ varies. Horizontal references show the corresponding base models, and the marked setting is $\varepsilon_0=0.1$, used in the main experiments.}
\label{fig:eps-ablation}
\end{figure}

\begin{figure}[!htbp]
\ContinuedFloat
\centering
\includegraphics[width=\linewidth]{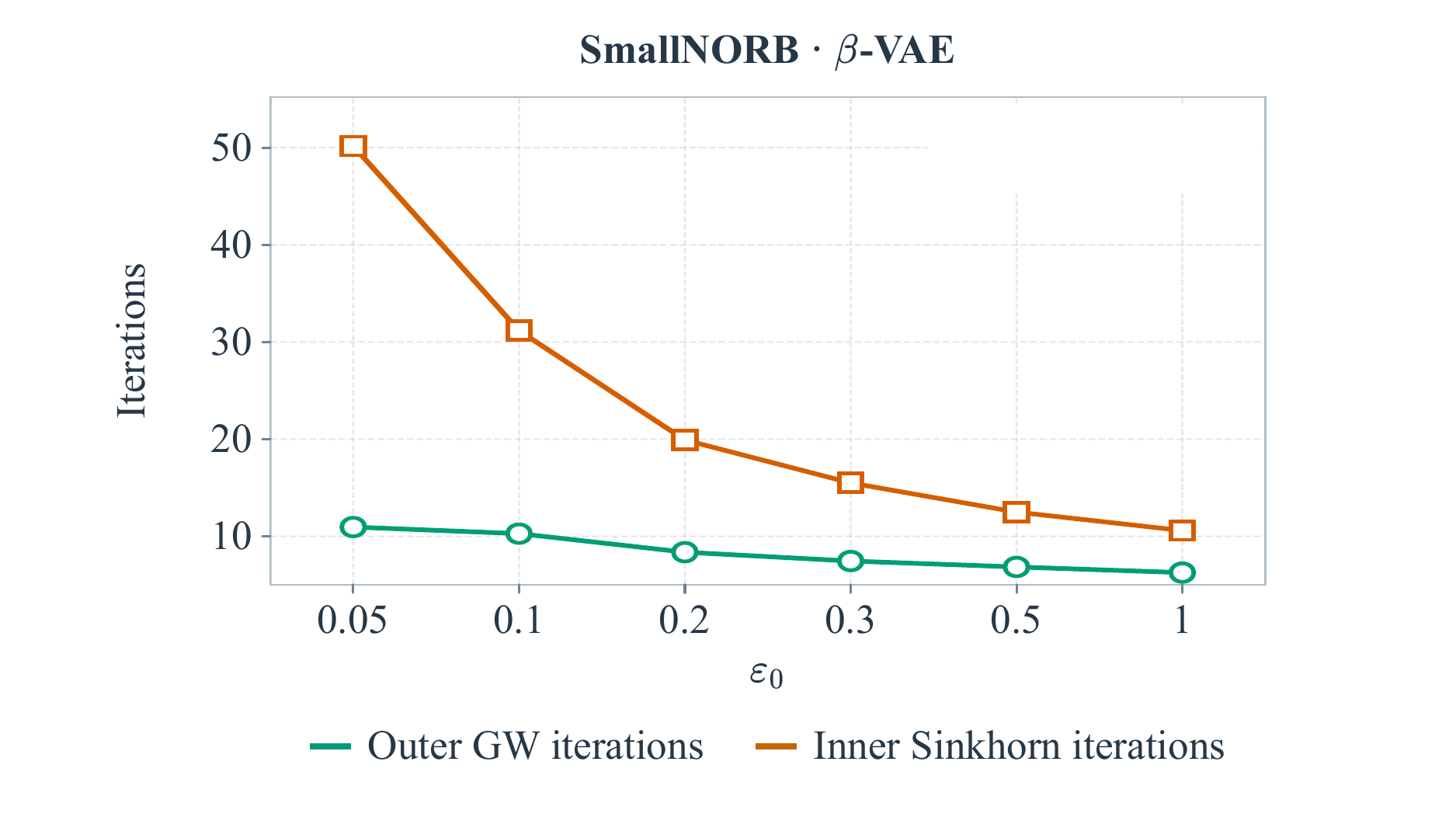}
\caption[]{\textbf{Accuracy--computation trade-off in the entropic GMG approximation (continued).} (b) the numbers of outer GW iterations and inner Sinkhorn iterations for the $\beta$-VAE setting. The iteration counts measure solver effort. The panels jointly show why a moderate entropy scale can reduce computation while retaining the disentanglement benefit in this experiment.}
\label{fig:gmg-runtime-ablation}
\end{figure}

%% file: papers/gromov_monge_gap_iclr/tabs/encoder_benchmark.tex
\begin{table}[H]
\begin{center}
\begin{tabular}{lcccc}
\toprule
\textbf{DCI-D} & $\beta$-VAE & $\beta$-TCVAE & $\beta$-VAE + HFS & $\beta$-TCVAE + HFS\\
\midrule
\multicolumn{5}{l}{\textbf{DSprites}~\citep{higgins2017betavae}} \\
\midrule
Base & $27.6$ \textcolor{gray}{$\pm 13.4$} & $36.0$ \textcolor{gray}{$\pm 5.3$} & \textit{38.7} \textcolor{gray}{$\pm 15.7$} & $48.1$ \textcolor{gray}{$\pm 10.8$}\\
+ Enc-\ref*{def:distortion} & \textit{32.8} \textcolor{gray}{$\pm 15.0$} & $36.5$ \textcolor{gray}{$\pm 5.9$} & $33.9$ \textcolor{gray}{$\pm 15.9$} & \textit{$48.9$} \textcolor{gray}{$\pm 11.1$}\\
+ Enc-\ref*{def:gromov-monge-gap} & $27.5$ \textcolor{gray}{$\pm 14.3$} & \textit{37.4} \textcolor{gray}{$\pm 5.8$} & $31.0$ \textcolor{gray}{$\pm 14.3$} & $45.9$ \textcolor{gray}{$\pm 10.9$}\\
+ Dec-\ref*{def:distortion} & $28.6$ \textcolor{gray}{$\pm 19.3$} & {$32.4$} \textcolor{gray}{$\pm 8.5$} & \underline{$39.3$} \textcolor{gray}{$\pm 18.1$} & \underline{$49.0$} \textcolor{gray}{$\pm 11.2$} \\
+ Dec-\ref*{def:gromov-monge-gap} & \textbf{39.5} \textcolor{gray}{$\pm 15.2$} & \textbf{42.2} \textcolor{gray}{$\pm 3.6$} & \textbf{46.7} \textcolor{gray}{$\pm 2.0$} & \textbf{50.1} \textcolor{gray}{$\pm 8.5$}  \\
\bottomrule
\end{tabular}
\caption[Encoder and decoder regularization disentanglement on DSprites]{Disentanglement of regularizing the Encoder and the Encoder and Decoder as measured by \textbf{DCI-D} on DSprites. We highlight \textbf{best}, \underline{second best}, and \textit{third best} results for each method and dataset.}
\label{table:encoder-benchmark}
\end{center}
\end{table}